\PassOptionsToPackage{table}{xcolor}
\documentclass{survey}
\usepackage{mathpazo,fontspec,xeCJK,amsmath,amssymb,longtable,array,ragged2e}
\setCJKsansfont[BoldFont=FandolHei-Bold.otf]{FandolHei-Regular.otf}
\setCJKmonofont{FandolFang-Regular.otf}
\newfontfamily\surveyLatinDisplay[Scale=0.97,BoldFont=texgyreheros-bold.otf]{texgyreheros-bold.otf}
\newCJKfontfamily\surveyCJKDisplay[BoldFont=FandolHei-Bold.otf]{FandolHei-Bold.otf}
\renewcommand\tencentsanswseven[1]{{\surveyLatinDisplay\surveyCJKDisplay #1}}
\newfontfamily\surveyPinyin[BoldFont=lmroman10-bold.otf]{lmroman10-regular.otf}
\newcommand{\surveyTitleFirst}{The Data Foundations of Multimodal Intelligence: Part 2}
\newcommand{\surveyTitleSecond}{Constructing Speech, Audio-Visual, and Embodied Data}
\newcommand{\surveyShortTitle}{Data Foundations of MLLMs: Part 2}
\definecolor{surveytablehead}{HTML}{EAF2F8}

\newcommand{\surveyTableType}{\FloatBarrier\fontsize{9.05}{11.2}\selectfont\setlength{\tabcolsep}{5pt}\setlength{\LTpre}{7pt}\setlength{\LTpost}{8pt}\setlength{\aboverulesep}{2pt}\setlength{\belowrulesep}{2.7pt}}

\AtBeginEnvironment{thebibliography}{}

\newfontfamily\pIIEthio[Path=fonts/]{PartTwoEthiopic.ttf}

\newcommand{\pIICarry}[4]{\label{#2}\ifnum\getpagerefnumber{#1}=\getpagerefnumber{#2}\relax\else{\itshape #3\par #4}\fi}
\newcommand{\pIICircled}[1]{\raisebox{.05ex}{\textcircled{\fontsize{5.8}{6}\selectfont #1}}}
\newlength{\pIIAvailable}
\definecolor{pIIrule}{HTML}{B8C4CF}
\newcommand{\pIIrowrule}{\noalign{\nobreak\vskip1.1pt{\color{pIIrule}\hrule height .3pt}\penalty0\vskip1.1pt}}
\newcommand{\pIIendguard}{\noalign{\nobreak\hrule height 0pt width 0pt\relax}}
\newcommand{\pIIcaption}[3]{\multicolumn{#1}{@{}p{\linewidth}@{}}{\centering\normalsize\textbf{#2}\enspace #3\par}}
\newcommand{\pIIsummary}[1]{\par\begin{tcolorbox}[colback=surveytablehead,colframe=pIIrule,boxrule=.35pt,arc=2pt,left=6pt,right=6pt,top=4pt,bottom=4pt]#1\end{tcolorbox}\par}

\renewcommand{\surveyTitleSecond}{Constructing Speech, Audio-Visual, and Embodied Data for Pretraining and Mid-training}
\renewcommand{\surveyShortTitle}{Data Foundations of MLLMs}
\newcommand{\pIICoverTitle}{\begingroup\setlength{\parindent}{0pt}\setlength{\parskip}{0pt}\setlength{\topsep}{0pt}\setlength{\partopsep}{0pt}\titlelist\par\addvspace{6pt}\authorlist\par\addvspace{4pt}\affiliationlist\par\addvspace{8pt}\begin{tcolorbox}[enhanced,frame hidden,boxrule=0pt,colback=youtuLightBlue,
    width=\linewidth,arc=8pt,boxsep=0pt,left=10pt,right=10pt,top=6pt,bottom=6pt,
    before skip=0pt,after skip=0pt]
  \setlength{\parskip}{2pt}\abstractlist\par
  \end{tcolorbox}\endgroup}
\newsavebox{\pIICoverCaptionBox}
\newlength{\pIICoverImageHeight}
\newcommand{\pIICoverOverview}[3]{\par\begingroup\setlength{\parskip}{0pt}\setlength{\parindent}{0pt}\sbox{\pIICoverCaptionBox}{\parbox{\linewidth}{\centering\small\textbf{#2}\enspace #3\par}}\vspace{6pt}\par\penalty0
  \setlength{\pIICoverImageHeight}{\dimexpr\pagegoal-\pagetotal-\pagedepth-\ht\pIICoverCaptionBox-\dp\pIICoverCaptionBox-12pt\relax}\nointerlineskip\hbox to \linewidth{\hfil\includegraphics[width=\linewidth,keepaspectratio]{#1}\hfil}\nobreak\vskip3pt\nointerlineskip\hbox{\usebox{\pIICoverCaptionBox}}\par\endgroup}

\renewcommand{\refname}{References}
\hypersetup{pdftitle={\surveyTitleFirst\space\surveyTitleSecond}}
\renewcommand{\pIIsummary}[1]{\par\begin{tcolorbox}[enhanced,breakable,colback=surveytablehead,colframe=pIIrule,boxrule=.35pt,arc=2pt,left=6pt,right=6pt,top=4pt,bottom=4pt]#1\end{tcolorbox}\par}
\definecolor{pIIPairLine}{HTML}{C8D0D7}
\renewcommand{\pIIrowrule}{\noalign{\nobreak\vskip0.75pt{\color{pIIrule}\hrule height .3pt}\penalty0\vskip0.75pt}}
\newcommand{\pIIPairDivider}[3]{\ifnum\getpagerefnumber{#2}=\getpagerefnumber{#3}\relax
    \leavevmode\smash{\rlap{\kern\dimexpr#1\pIIAvailable+2\tabcolsep\relax
      \raise8.45pt\hbox to \dimexpr\pIIAvailable-#1\pIIAvailable+2\tabcolsep\relax{\color{pIIPairLine}\xleaders\hbox{\vrule width 2.1pt height .27pt depth 0pt\kern2.1pt}\hfill\kern0pt}}}\fi\ignorespaces}
\newcommand{\pIIMethodRow}[4]{\ifnum\getpagerefnumber{#3}=\getpagerefnumber{#4}\relax
    \leavevmode\smash{\rlap{\kern\dimexpr#1\pIIAvailable+2\tabcolsep\relax
      \raise8.45pt\hbox to \dimexpr#2\pIIAvailable\relax{\color{pIIPairLine}\xleaders\hbox{\vrule width 2.1pt height .27pt depth 0pt\kern2.1pt}\hfill\kern0pt}}}\fi\ignorespaces}
\newcommand{\pIIInsideMethod}{\leavevmode\smash{\rlap{\raise8.45pt\hbox to \linewidth{\color{pIIPairLine}\xleaders\hbox{\vrule width 2.1pt height .27pt depth 0pt\kern2.1pt}\hfill\kern0pt}}}\ignorespaces}
\newcommand{\pIILead}[1]{\par\addvspace{3.2pt plus .6pt minus .6pt}\noindent\textbf{#1}\nobreak\hspace{.28em}\ignorespaces}
\newcommand{\pIITableNote}[1]{\par\nobreak\vspace{-4pt}\begingroup\footnotesize\setlength{\parskip}{0pt}\noindent\textbf{Note:}\enspace #1\par\endgroup\addvspace{6pt}}
\newenvironment{pIIBranches}{\begin{list}{\normalfont\textbullet}{\setlength{\leftmargin}{1.45em}\setlength{\labelwidth}{.85em}\setlength{\labelsep}{.45em}\setlength{\itemindent}{0pt}\setlength{\listparindent}{0pt}\setlength{\topsep}{1.5pt}\setlength{\partopsep}{0pt}\setlength{\parsep}{0pt}\setlength{\itemsep}{1pt}}}{\end{list}}
\makeatletter
\let\pIIOriginalContents\tableofcontents
\renewcommand{\tableofcontents}{\begingroup
  \let\pIIContentsSubsection\l@subsection
  \def\l@subsection##1##2{\vskip7pt\relax\pIIContentsSubsection{##1}{##2}}\pIIOriginalContents\endgroup}
\makeatother
\begin{document}
\title{\surveyTitleFirst\\{\large\surveyTitleSecond}}

\newcommand{\surveyAuthorRoster}[2]{#1{Di Yin}{1,*}, #1{Junru Lu}{1,*}, #1{Xinyi Dai}{1,*}, #1{Lingfeng Qiao}{1,*}#2#1{Yunjia Xi}{1}, #1{Qinglong Zhang}{1}, #1{Yun Liu}{1}, #1{Haoyu Cao}{1}, #1{Zhijun Chen}{2}}
\newcommand{\surveyPlainName}[2]{#1}
\DeclareRobustCommand{\surveyMarkedName}[2]{\mbox{#1\textsuperscript{#2}}}
\DeclareRobustCommand{\surveyBylineBreak}{\\}
\author{\surveyAuthorRoster{\surveyMarkedName}{\surveyBylineBreak}}
\affiliation{\textsuperscript{1}Tencent\qquad\textsuperscript{2}Independent Researcher}
\hypersetup{pdfauthor={\surveyAuthorRoster{\surveyPlainName}{, }}}

\abstract{A transcript records what was said but may not identify the speaker. A robot action can be ambiguous without its coordinate frame. This survey compares speech, audio-visual and embodied data for pretraining and mid-training by asking what each sample retains, what the model predicts and how the target can be checked. Fifteen overview tables list 287 resource entries, counting a resource once in each category where it appears. A caption may identify a sound without locating its source. A simulator can check a spatial answer against saved state without showing that a physical robot can execute the action. The comparison traces which recordings and annotations pass between datasets: new labels do not remove overlap with a test recording, and common tools do not imply shared audio. These distinctions guide the choice of evaluation splits, the interpretation of redistribution terms and comparisons of training exposure across recordings and trajectories.}

\pIICoverTitle

\begingroup
 \renewcommand{\thefootnote}{*}\interfootnotelinepenalty=10000
 \footnotetext{Di Yin, Junru Lu, Xinyi Dai, and Lingfeng Qiao contributed equally and share first authorship.}\endgroup

\pIICoverOverview{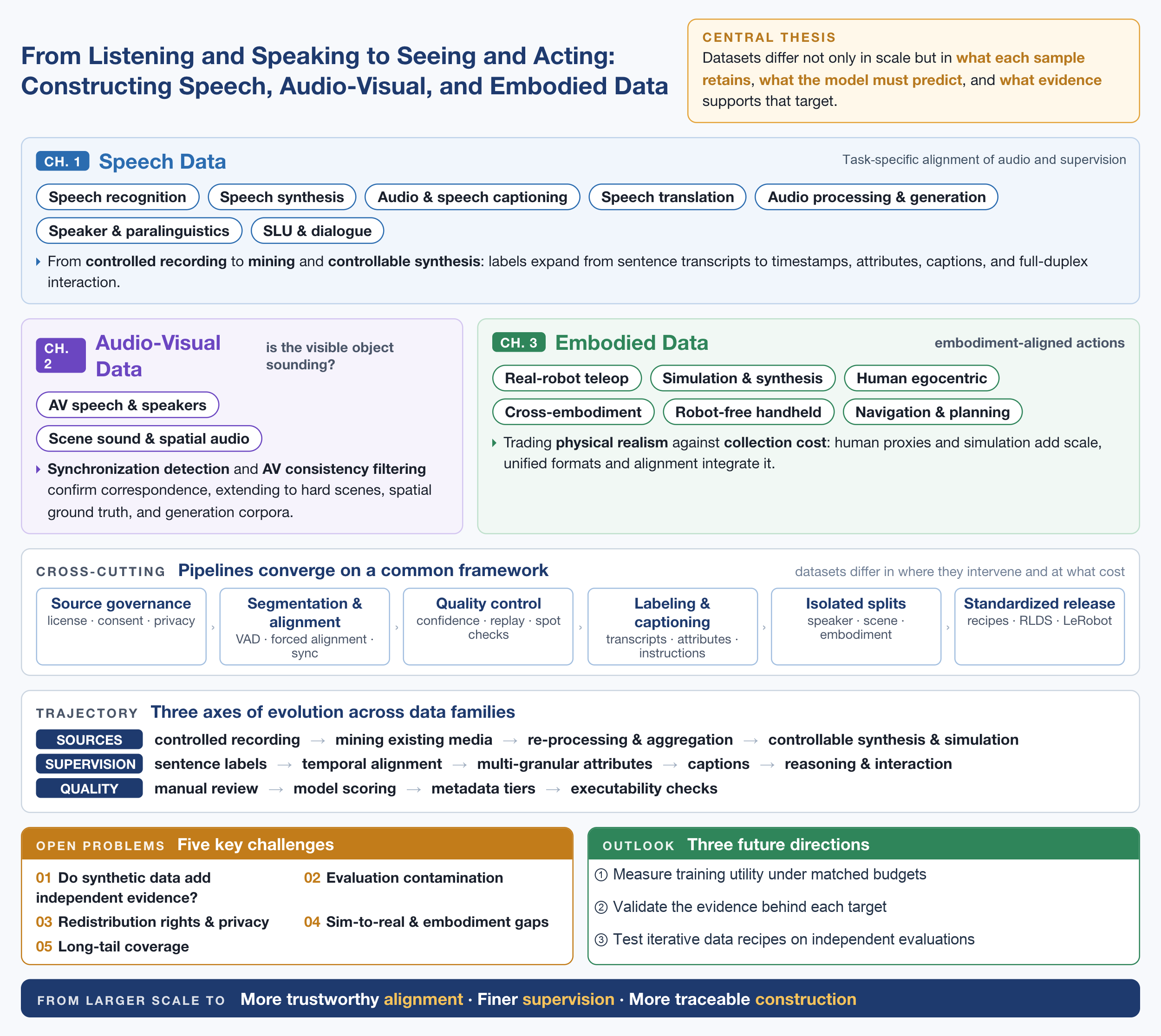}{Figure 1.}{Overview of Part 2: three data families, the common construction framework, evolution axes, and open problems}

\clearpage\tableofcontents

\newpage
\section*{Introduction}\phantomsection\addcontentsline{toc}{section}{Introduction}

A recording can preserve an utterance, the speaker's emotion, the acoustics of a room and the timing of visible lip movements. A robot episode can preserve observations, joint state and the command sent to a controller. Different training targets make different uses of the same record. Yin et al.~\cite{r1} examined this distinction for text and visual data in Part 1. An et al.~\cite{r289} organized native multimodal systems around understanding, generation and interaction. The present survey instead takes individual speech, audio-visual and embodied samples as its unit of comparison.

The required alignment depends on the task. A caption can describe an entire clip, whereas lip synchronization, event boundaries and action-observation pairs require finer timing. A transcript can be checked against recorded speech. Other targets require an anechoic measurement, a known mixing operation, motion capture, a force sensor or privileged simulator state. Controlled acquisition preserves some of these signals at considerable cost. Web media offer more varied conditions but rarely supply the same ground truth. Simulation can vary conditions systematically, within the limits of the assets and dynamics model.

Figure 1 groups the resources by the role of a training sample. Chapter 1 covers recognition, synthesis, captioning, translation, audio processing and generation, speaker and paralinguistic attributes, and spoken dialogue. Chapter 2 distinguishes audio-visual speech from scene sound and spatial audio. Chapter 3 covers real-robot demonstrations, simulation, egocentric hand-object interaction, cross-embodiment aggregation, handheld collection and navigation. As of December 2026, the corresponding overview tables contain 117, 47 and 123 entries. Their sum, 287, counts table rows rather than unique datasets: a series can occupy one row, and a resource used in two categories appears in both.

Each category begins with the sample and its prediction target. The overview table records sources, dates and scale. The accompanying figures distinguish chronology from actual reuse and identify where collection routes diverge. The final comparison links the choices made by individual projects to the errors they are intended to prevent.

The timelines identify the release or report used to date each entry. Source diagrams distinguish recordings and annotations from tools, evaluation sets and earlier versions. The upstream material matters: a shared label vocabulary is not a shared waveform, and using the same platform does not establish that two collections contain the same episodes. Figures 9 and 12 make those distinctions for captioning and translation.

Dates refer to the cited public record, usually the first release of the data or paper. A later repository or proceedings date is identified where it differs. Scales retain their original units. An unreported quantity is marked NR, not zero. Chapter 4 examines the implications for verification, reuse and evaluation across the three families.

\FloatBarrier
\section{Speech Data}\label{sec:1}

Speech and audio data fall into seven task families. Recognition maps speech to text. Synthesis maps text to speech. Captioning describes what is heard, and translation supplies a cross-language target. Audio processing and generation may pair a mixture directly with clean waveforms. Speaker and paralinguistic data label identity or delivery, while spoken understanding and dialogue label intents, slots or interactions. The common question is how the audio supports the target: not every target is text or requires word- or frame-level timestamps. ASR and TTS can share recordings. Their suitability depends on transcript quality, fidelity and the intended setting (Section 1.2).

\FloatBarrier
\subsection{Speech Recognition Data}\label{sec:1.1}

\FloatBarrier
\subsubsection{Form of ASR data and its roles in training}\label{sec:1.1.1}

Automatic speech recognition (ASR) pairs an utterance with its transcript. Optional labels record timing, identity, accent, setting and nonspeech events. The 23 entries report different units: TIMIT~\cite{r2} contains 6,300 read sentences, Switchboard~\cite{r3} about 260 hours of telephone conversation, LibriSpeech~\cite{r4} roughly 1,000 hours, \mbox{WenetSpeech}~\cite{r5} more than 22,400 hours, and YODAS V3~\cite{r6,r7} 1.1 million hours. TIMIT and AISHELL-1~\cite{r8} use close microphones for read speech, whereas Switchboard records telephone calls. Common Voice~\cite{r9} and KeSpeech~\cite{r10} use crowdsourced phone recordings. AISHELL-4~\cite{r11} records far-field meetings. People's Speech~\cite{r12} and \mbox{GigaSpeech}~\cite{r13} retain web audio and video with music, applause and crowds. Rates range from 8~kHz telephone audio to \mbox{48 kHz multichannel recordings}.

TIMIT provides phone boundaries checked by experts. AISHELL, MAGICDATA~\cite{r14} and KeSpeech use repeated manual review of sentence transcripts. WenetSpeech, People's Speech and YODAS retain weaker labels from captions, OCR or ASR and distinguish them by confidence. Libri-Light~\cite{r15} and the WenetSpeech Others subset illustrate what can be trained without text labels. Speaker and sentence splits answer different questions: an unknown voice can still read a sentence seen during training. Demographic metadata permit comparisons by age, gender and dialect within the \mbox{groups actually recorded}.

Paired speech and transcripts supervise both hybrid HMM recognizers and end-to-end models. Differences in speakers, accents, devices, noise and reverberation expose the recognizer to conditions it will encounter outside the training set. Weakly labeled and unlabeled audio can also support semi-supervised learning and self-supervised pretraining, as in wav2vec 2.0 and HuBERT. Long, multilingual, high-bandwidth recordings support models that use more context. For evaluation, carefully re-transcribed development and test sets with held-out speakers provide \mbox{a common basis for comparison}.

\FloatBarrier
\subsubsection{From manual recording to million-hour corpora: evolution and reuse}\label{sec:1.1.2}

\begingroup\surveyTableType
\setlength{\tabcolsep}{3.4pt}\setlength{\pIIAvailable}{\dimexpr\linewidth-10\tabcolsep\relax}
\setlength{\emergencystretch}{2em}\renewcommand{\arraystretch}{1.10}
\begin{longtable}{@{}>{\RaggedRight\arraybackslash}p{0.2\pIIAvailable}>{\RaggedRight\arraybackslash}p{0.15\pIIAvailable}>{\RaggedRight\arraybackslash}p{0.15\pIIAvailable}>{\RaggedRight\arraybackslash}p{0.15\pIIAvailable}>{\RaggedRight\arraybackslash}p{0.15\pIIAvailable}>{\RaggedRight\arraybackslash}p{0.20\pIIAvailable}@{}}
\pIIcaption{6}{Table 1.}{Speech recognition: sources and scale}\\[3pt]
\toprule\rowcolor{surveytablehead}
{\bfseries \textbf{Dataset / date}} & {\bfseries \textbf{Language}} & {\bfseries \textbf{Scale}} & {\bfseries \textbf{Style / scenario}} & {\bfseries \textbf{Acquisition}} & {\bfseries \textbf{Supervision}} \\
\midrule\endfirsthead
\pIIcaption{6}{Table 1.}{Speech recognition: sources and scale (continued)}\\[2pt]
\toprule\rowcolor{surveytablehead}
{\bfseries \textbf{Dataset / date}} & {\bfseries \textbf{Language}} & {\bfseries \textbf{Scale}} & {\bfseries \textbf{Style / scenario}} & {\bfseries \textbf{Acquisition}} & {\bfseries \textbf{Supervision}} \\
\midrule\endhead
\endfoot\bottomrule\endlastfoot
\textbf{Switchboard}\par 1992.03 \cite{r3} & US English & \textasciitilde{}2,400 conversations, \textasciitilde{}260 \mbox{h, 543 speakers} & Unscripted speech in calls & Automated recording \mbox{at the switchboard} & Verbatim human transcripts with word times \\
\pIIrowrule
\textbf{TIMIT}\par 1993.02 \cite{r2} & US English & 630 speakers read 6,300 utterances & Sentences read in a sound booth & Booth capture & Word and phone boundaries checked by hand \\
\pIIrowrule
\textbf{LibriSpeech}\par 2015 \cite{r4} & English & \textasciitilde{}1,000 h & Read audiobooks & Gutenberg books read on LibriVox & Uses two passes to align the text and audio \\
\pIIrowrule
\textbf{AISHELL-1}\par 2017.09 \cite{r8} & Mandarin & 400 speakers, about 178 h & Quiet indoor reading with \mbox{a close mic} & Controlled recording with \mbox{a hi-fi mic} & Correct text for over \mbox{95\% of sentences} \\
\pIIrowrule
\textbf{Google Speech \mbox{Commands}}\par 2018.04 (v0.02) \cite{r16} & English & 35 target words in 105,829 clips & One-second recordings \mbox{of isolated words} & Web volunteers & Word-class labels \\
\pIIrowrule
\textbf{TED-LIUM 3}\par 2018.05 \cite{r17} & English & 452 h, 2,351 talks & Public talks & Mining TED recordings \mbox{and their captions} & Captions aligned to \mbox{the speech signal} \\
\pIIrowrule
\textbf{AISHELL-2}\par 2018.08 \cite{r18} & Mandarin & 1,000 hours from 1,991 speakers & Quiet indoor reading with \mbox{a close mic} & Controlled recording \mbox{on iOS phones} & Correct text for over \mbox{96\% of sentences} \\
\pIIrowrule
\textbf{MAGICDATA family}\par READ: 2019.05\par RAMC: 2022.03 \cite{r14,r37} & Mandarin & READ: 1,080 speakers, 755 h\par RAMC: 663 \mbox{speakers, 180 h} & Read \mbox{or free speech} & Mobile capture \mbox{in indoor settings} & READ: more than 98\% correct at sentence level\par RAMC: transcripts and timestamps \mbox{for each speaker} \\
\pIIrowrule
\textbf{Common Voice}\par 2019.12 \cite{r9} & 100+ languages & Varies by release & Prompted readings by the crowd & Crowdsourcing through the web and mobile apps & Community voting \\
\pIIrowrule
\textbf{Libri-Light}\par 2019.12 \cite{r15} & English & \textasciitilde{}60,000 h & Read audiobooks & LibriVox audio & No labels except \mbox{in small subsets} \\
\pIIrowrule
\textbf{MLS}\par 2020.12 \cite{r19} & Languages of Europe, with English \mbox{among the eight} & \textasciitilde{}50,500 h of which about 44,500 h \mbox{are in English} & Read audiobooks & LibriVox narration and \mbox{Gutenberg text} & Aligns speech to text and \mbox{filters by score} \\
\pIIrowrule
\textbf{AISHELL-4}\par 2021.04 \cite{r11} & Mandarin & \textasciitilde{}120 h, 211 meetings, 60 speakers & Multi-party meetings recorded \mbox{at a distance} & Controlled capture with lapel mics and \mbox{an 8-channel array} & Timed \mbox{text with speaker turns} \\
\pIIrowrule
\textbf{SPGISpeech}\par 2021.04 \cite{r20} & English & About 5,000 training hours, 100 validation hours \mbox{and 2M clips} & Unscripted speech \mbox{on earnings calls} & Aligns speech to professional transcripts \mbox{from S\&P Global} & Case, punctuation and denormalization \mbox{in the transcript} \\
\pIIrowrule
\textbf{GigaSpeech}\par 2021.06 \cite{r13} & English & Labels cover 10,000 of 33,000-40,000 raw hours & YouTube, podcasts and \mbox{books read aloud} & Internet mining & Forced alignment with tiers based \mbox{on held-out WER} \\
\pIIrowrule
\textbf{WenetSpeech}\par 2021.10 \cite{r5} & Mandarin & 22,435 h & Ten domains \mbox{of web audio} & Podcast and \mbox{YouTube audio} & Strong labels, weak labels \mbox{or no labels} \\
\pIIrowrule
\textbf{KeSpeech}\par 2021.10 \cite{r10} & Mandarin and \mbox{8 local varieties} & 27,237 speakers in 34 cities, totaling 1,542 h & Phone recordings of read speech & App volunteers & Three manual checks, with dialect \mbox{and setting tags} \\
\pIIrowrule
\textbf{People's Speech}\par 2021.11 \cite{r12} & English: >98\% & \textasciitilde{}31,400 h & Audio from varied real settings & Internet Archive & Align \mbox{captions, filter by CER} \\
\pIIrowrule
\textbf{YODAS (V1/V2/V3)}\par 2023.12 (V1) / 2024.04 (V2) \cite{r6,r7} & V3 searches in 147 \mbox{languages in all} & V1: about 370k labeled hours. V3: 1.1M h & YouTube videos & Retrieves video with CC licenses & Manual \mbox{or auto captions} \\
\pIIrowrule
\textbf{Loquacious\allowbreak{}Set}\par 2025.05 \cite{r21} & English & about 25,000 h, 9.4M utterances & Crowdsourced, read and parliamentary speech plus web audio & Six open corpora permit commercial reuse \mbox{of the pooled data} & One normalization scheme for \mbox{the source text} \\
\pIIrowrule
\textbf{Omnilingual ASR Corpus}\par 2025.11 \cite{r22} & 348 languages, with over 300 \mbox{in the release} & \textasciitilde{}3,350 h or about 10 h per language & Natural speech \mbox{on topic prompts} & Recordings made with local \mbox{partners for pay} & People transcribe words and \mbox{tag other sounds} \\
\pIIrowrule
\textbf{WAXAL-ASR}\par 2026.02 \cite{r23} & 19 languages of Africa south \mbox{of the Sahara} & 5,021 speakers recorded about 2,340 h with text and about 11,760 h without text & Images \mbox{elicit free speech} & Partner institutions record speech \mbox{in the field} & Local experts transcribe part of the data. Some clips are labeled twice \\
\pIIrowrule
\textbf{WorldSpeech}\par 2026.05 \cite{r24} & 76 languages & 24 kHz, about 64,970 h & Parliamentary and court speech, broadcasts at home and abroad, and \mbox{books read aloud} & Recordings from public archives around the world & Sliding windows align human transcripts at CER < 0.3 \\
\pIIrowrule
\textbf{Voices-\allowbreak{}in-\allowbreak{}the-\allowbreak{}Wild-\allowbreak{}2M}\par 2026.05 \cite{r25} & Mandarin Chinese \mbox{as well as English} & Of 2.4M simulated clips, 645,925 are public. Evaluation uses 5,000 clips & Seven basic acoustic phenomena combined \mbox{in 54 ways} & Acoustic simulation \mbox{on clean speech} & Original transcripts retained with the audio \\
\pIIendguard
\end{longtable}\endgroup

\pIITableNote{Dates follow the first public paper or data release. The LibriSpeech paper appeared at ICASSP 2015, GigaSpeech at Interspeech 2021 and YODAS V1 at ASRU 2023. The Omnilingual ASR Corpus count excludes other data used to train the model. For Voices-\allowbreak{}in-\allowbreak{}the-\allowbreak{}Wild-\allowbreak{}2M, the table distinguishes the paper's full count from the \mbox{public Hugging Face release}.}

\begin{figure}[!htbp]
\centering
\includegraphics[width=\linewidth,height=.72\textheight,keepaspectratio]{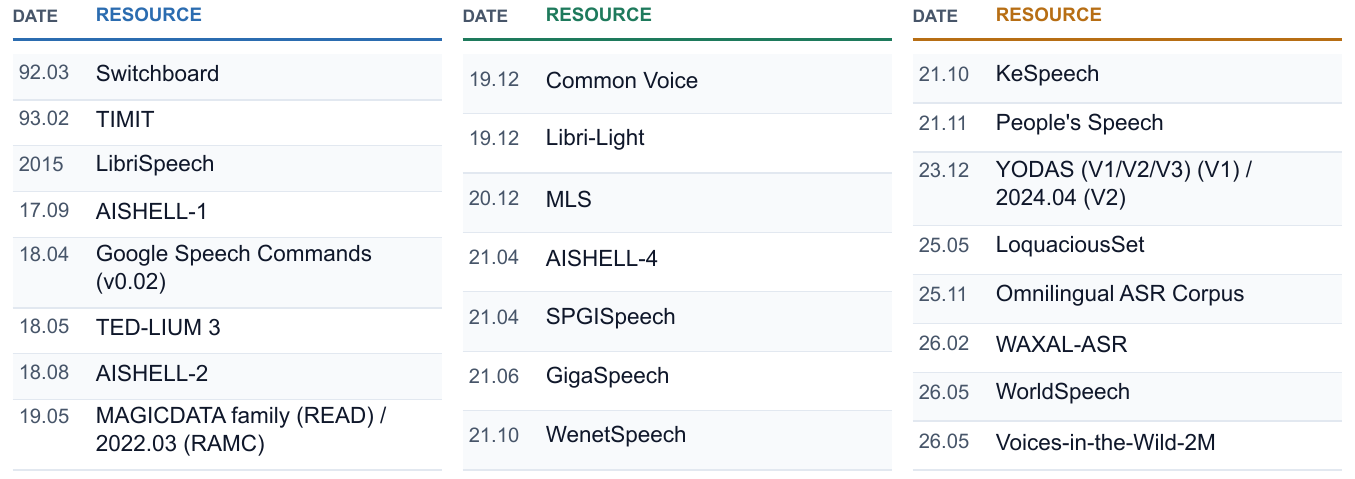}
\caption*{\textbf{Figure 2.}\enspace Speech recognition: release chronology.}
\end{figure}

\noindent Figure 2 dates the ASR releases. The six periods below distinguish changes in collection and supervision.

\pIILead{(1) Manual collection (1990s):} Switchboard and TIMIT were both built with the participation of Texas Instruments and established two classic paradigms, ``spontaneous telephone conversation + two-channel separation'' and ``phonetically balanced prompts + manual phone-level alignment'', respectively. The literature records no data or method dependency between them. They are parallel starting points.

\pIILead{(2) Open benchmarks (2015-2018):} LibriSpeech pioneered a low-cost route of ``audiobooks + public-domain e-books + automatic forced alignment'' and became the widely used reference for English ASR. For Chinese, AISHELL-1/2 provided industrial-grade open Mandarin benchmarks. TED-LIUM 3~\cite{r17} and Google Speech Commands~\cite{r16} are, respectively, a re-aligned expansion and an incremental extension of earlier versions.

\pIILead{(3) Crowdsourcing, multilinguality, and self-supervision (2019-2020):} Common Voice broke the language-coverage bottleneck through community crowdsourcing. Libri-Light used LibriSpeech as a reference to remove overlap and dropped the text-alignment constraint, pushing the scale to 60,000 hours specifically for self-supervised pretraining. MLS~\cite{r19} transferred the LibriSpeech alignment pipeline to multiple European languages and can use corpora such as Common Voice to train seed acoustic models.

\pIILead{(4) Web-scale weak supervision (2021-2022):} WenetSpeech, People's Speech, and GigaSpeech all mine Internet audio and video automatically, replacing manual transcription with ``automatic transcripts/\allowbreak{}captions + alignment + confidence stratification'' and reaching tens of thousands of hours. In the same period, AISHELL-4 and KeSpeech continued the controlled-recording route, targeting far-field multi-party meetings and Mandarin subdialects, respectively. Because People's Speech lacks speaker IDs, it provides no fixed split and recommends external benchmarks such as LibriSpeech for evaluation. GigaSpeech also supports translation (Section 1.4): GigaST~\cite{r271} adds German and Chinese targets to English transcripts. Likewise, MOSEL~\cite{r274} automatic transcription hours must be kept separate from the hours that later received English translations.

\begin{figure}[!htb]
\centering
\includegraphics[width=\linewidth,height=.72\textheight,keepaspectratio]{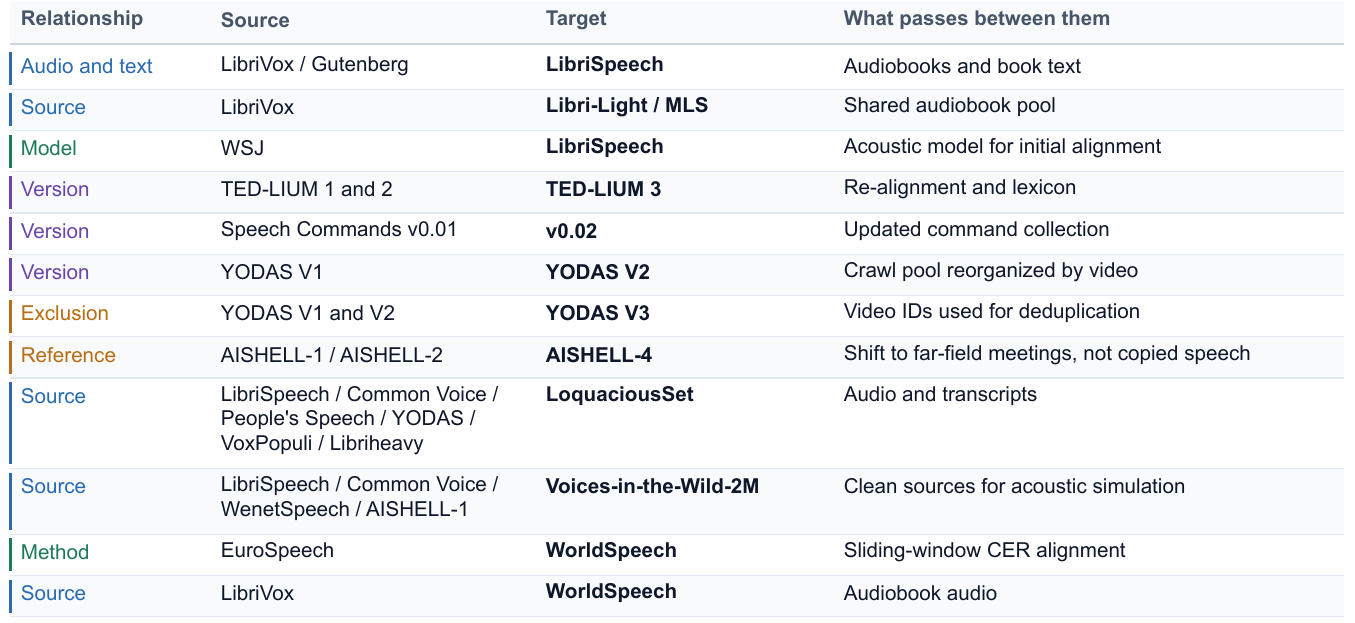}
\caption*{\textbf{Figure 3.}\enspace Speech recognition: source and method relationships.}
\end{figure}

\pIILead{(5) Million-hour multilingual corpora (2023 onward):} YODAS V1 appeared at ASRU 2023. V2 reuses the crawl pool of V1 and reorganizes the data as video-level long-form audio. V3 is strictly deduplicated against the earlier versions by video ID, scales to 1.1 million hours, and keeps the original 48 kHz multichannel audio.

\pIILead{(6) Long-tail languages, compliant re-aggregation, and acoustic robustness (2025-2026):} after million-hour corpora, the focus shifts to whom the data cover and whether they can be used safely. The Omnilingual ASR Corpus~\cite{r22} and WAXAL-ASR~\cite{r23} collect natural speech through compensated partnerships with local communities, extending coverage to long-tail and African languages that previously lacked ASR support. WorldSpeech~\cite{r24} generalizes parliamentary alignment to broadcasts, audiobooks, and court archives worldwide, covering 76 languages. LoquaciousSet~\cite{r21} records nothing new but re-aggregates about 25,000 hours of English from 6 open corpora that permit commercial use, and Voices-in-the-Wild-2M~\cite{r25} builds 54 compound distortion scenarios by controllable acoustic simulation specifically for robustness training. In addition, SPGISpeech~\cite{r20} (2021.04) provides fully formatted labels from professionally transcribed earnings calls and belongs to the 2021-2022 period of weakly supervised expansion. Its successor SPGISpeech 2.0 is covered in Section 1.6.

Figure 3 distinguishes common sources, tools and versions. LibriSpeech, Libri-Light and MLS draw on LibriVox. The WSJ connection concerns initial acoustic alignment, not audiobook content. The three YODAS releases, the TED-LIUM editions and Speech Commands v0.01 and v0.02 illustrate version changes. The AISHELL series illustrates a change in recording conditions: near-field corpora and far-field meetings are not interchangeable. A shared collection paradigm is not evidence that the newer release contains the older waveforms.

The dependencies of the newly added datasets are also marked in Figure 3: LoquaciousSet directly reuses audio and transcripts from LibriSpeech, Common Voice, People's Speech, and YODAS, as well as VoxPopuli and Libriheavy. Voices-in-the-Wild-2M uses clean speech from LibriSpeech, Common Voice, WenetSpeech, and AISHELL-1 as its simulation base, and WorldSpeech adopts EuroSpeech's sliding-window CER alignment and draws partly on LibriVox audiobooks. Figure 3 does not attribute the recordings in the Omnilingual ASR Corpus, WAXAL-ASR or SPGISpeech to another entry in this ASR table.

\FloatBarrier
\subsubsection{Construction under the recording and mining routes}\label{sec:1.1.3}

Table 1 lists 23 ASR entries. Figure 4 traces the recorded and mined routes from acquisition to release. Both routes require text checks, alignment and a choice of what to hold out.

\pIILead{(1) Requirements and scenario design.} The target may be continuous recognition, keyword spotting, far-field speech or speaker diarization. Languages, dialects, domains, collection size and license constrain the acquisition route. Google Speech Commands limits the vocabulary for on-device recognition. People's Speech requires sources \mbox{that permit commercial reuse}.

\pIILead{(2) Data acquisition.} Speech can be recorded to order or retrieved from existing media.

\begin{pIIBranches}
\item \textbf{Active recording.} Switchboard, TIMIT, the AISHELL series, Google Speech Commands, MAGICDATA, Common Voice and KeSpeech recruit participants specifically to record speech. TIMIT selects phonetically compact sentences, while KeSpeech uses 12-18-character news excerpts. Speaker recruitment sets the mix of dialect regions, genders and ages. The room, reverberation limit and device determine the recording conditions, whether collection takes place in a booth or through crowdsourcing.
\item \textbf{Mining existing media.} TED-LIUM 3, LibriSpeech, Libri-Light, MLS, WenetSpeech, People's Speech, GigaSpeech and YODAS start from existing talks, audiobooks, podcasts, videos or archives. E-books and human captions can supply reference text. Where text is missing, OCR or ASR can propose a transcript. Public-\allowbreak{}domain status and the terms of Creative Commons licenses are separate criteria for retaining source material.
\end{pIIBranches}

\begin{figure}[!htbp]
\centering
\includegraphics[width=\linewidth,height=.72\textheight,keepaspectratio]{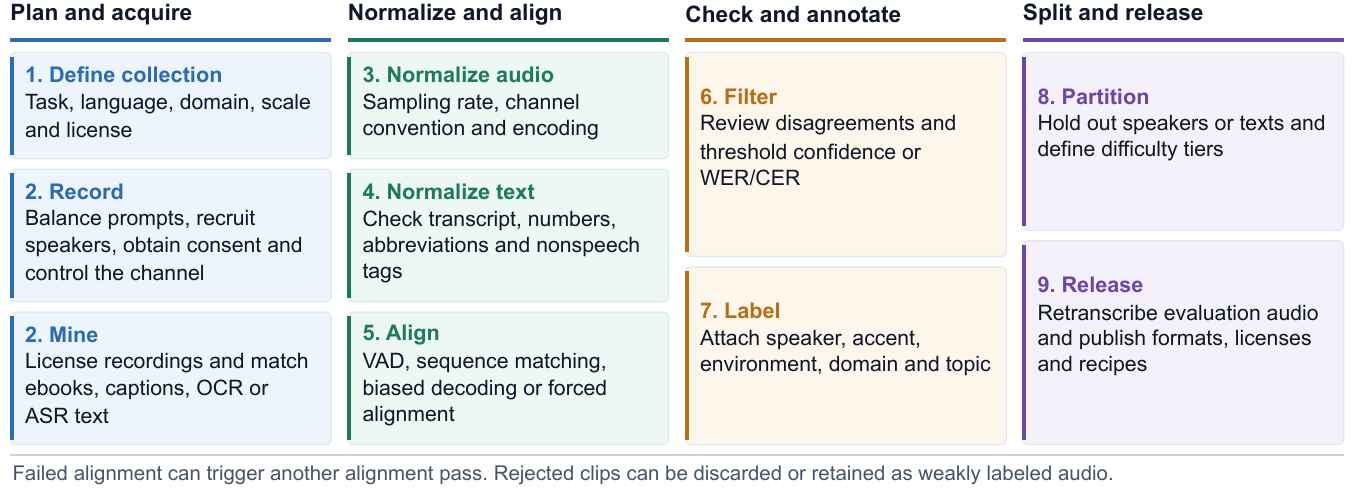}
\caption*{\textbf{Figure 4.}\enspace Speech recognition: construction workflow.}
\end{figure}

\pIILead{(3) Audio normalization.} Many ASR releases resample to 16 kHz mono, using 16-bit PCM for uncompressed audio. Storage formats include WAV, NIST SPHERE and Opus. YODAS V2 and V3 retain the original multichannel audio rather than downsampling it for a single recognition task.

\pIILead{(4) Transcription and text normalization.} For new recordings, annotators transcribe sentences or verify that a speaker read the prompt. Mined captions and e-books also need markup and unrelated metadata removed. Normalization fixes conventions for case, spoken numbers, dates and abbreviations. Tags distinguish laughter, coughs and music \mbox{from the words spoken}.

\pIILead{(5) Segmentation and alignment.} VAD or silence detection supplies approximate speech boundaries. A language model biased toward the book or recording produces time-stamped hypotheses. Sequence matching, for example Smith-Waterman alignment, locates the passage, and forced alignment estimates word or phone boundaries. LibriSpeech, TED-LIUM 3 and MLS use preliminary alignments to retrain the acoustic model before a finer pass.

\pIILead{(6) Quality control and filtering.} For new recordings, annotators can label, cross-listen and spot-check one another's work, or contributors can vote on a clip. Mined speech is often screened by an alignment score, WER or CER, CTC loss or normalized edit distance. A rejected transcript need not disqualify the waveform. WenetSpeech distinguishes strongly labeled, weakly labeled and unlabeled speech.

\pIILead{(7) Metadata and labels.} Speaker IDs support recognition and diarization. Accent, dialect, recording environment, domain and topic labels allow users to select or evaluate particular speech conditions.

\pIILead{(8) Data splits.} Holding out voices tests \textbf{speaker disjointness}. Testing \textbf{text disjointness} also requires tracking repeated prompts, as in TIMIT and Common Voice. GigaSpeech XS-XL and WenetSpeech S/M/L vary the amount of training data. LibriSpeech clean and other distinguish difficulty instead.

\pIILead{(9) Test-set relabeling and release.} GigaSpeech and WenetSpeech use professional transcriptions for evaluation rather than reusing the automatically cleaned training labels. A release can include a prescribed directory layout, Kaldi or ESPnet recipes and license terms. The recipes document the baseline, and the license sets the terms \mbox{for sharing recordings}.

Manual transcription and web mining solve different acquisition problems. An audiobook can be aligned to an existing edition, while a broadcast caption may only paraphrase speech. Biased decoding, local matching and confidence tiers allow a collection to retain more audio without treating every transcript as equally reliable. Manual checks of evaluation data remain useful at either scale.

Different projects intervene at different stages: the Omnilingual ASR Corpus and WAXAL-ASR turn steps (1) and (2) into targeted collection co-designed with local communities, eliciting spontaneous speech with topic or image prompts. SPGISpeech uses professional fully formatted transcripts directly as targets in step (4). WorldSpeech adds iterative refinement in step (5) by fine-tuning ASR on first-pass alignments and re-aligning. LoquaciousSet achieves compliant re-aggregation in steps (4) and (8) through unified text normalization and tiered subsets, and Voices-in-the-Wild-2M skips collection, constructing training samples by hierarchical acoustic simulation on clean speech and calibrating the difficulty distribution by severity.

\FloatBarrier
\subsubsection{Where ASR corpora differ in collection, alignment and evaluation}\label{sec:1.1.4}

\begingroup\surveyTableType
\setlength{\tabcolsep}{3.4pt}\setlength{\pIIAvailable}{\dimexpr\linewidth-4\tabcolsep\relax}
\setlength{\emergencystretch}{2em}\renewcommand{\arraystretch}{1.10}
\begin{longtable}{@{}>{\RaggedRight\arraybackslash}p{0.15\pIIAvailable}>{\RaggedRight\arraybackslash}p{0.50\pIIAvailable}>{\RaggedRight\arraybackslash}p{0.35\pIIAvailable}@{}}
\pIIcaption{3}{Table 2.}{Speech recognition: construction choices and trade-offs}\\[3pt]
\toprule\rowcolor{surveytablehead}
{\bfseries \textbf{Dataset / date}} & {\bfseries \textbf{Specific modifications}} & {\bfseries \textbf{Problems addressed}} \\
\midrule\endfirsthead
\pIIcaption{3}{Table 2.}{Speech recognition: construction choices and trade-offs (continued)}\\[2pt]
\toprule\rowcolor{surveytablehead}
{\bfseries \textbf{Dataset / date}} & {\bfseries \textbf{Specific modifications}} & {\bfseries \textbf{Problems addressed}} \\
\midrule\endhead
\endfoot\bottomrule\endlastfoot
\textbf{Switchboard}\par 1992.03 \cite{r3}\label{pair-en-2-1-0} & \pIICircled{1} Callers dialed a toll-free 800 number and entered an ID and PIN. The switchboard computer paired speakers, issued prompts and recorded the calls & \pIICircled{1} High organizational cost of collecting spontaneous conversation at scale \\
\pIIPairDivider{0.15}{pair-en-2-1-0}{pair-en-2-1-1}
\pIICarry{pair-en-2-1-0}{pair-en-2-1-1}{\textbf{Switchboard}}{(continued)} & \pIICircled{2} Never pairs the same two callers twice. Draws a topic randomly from approximately 70 presets that neither has discussed. Where possible, pairs callers from \mbox{different dialect regions} & \pIICircled{2} Private jokes between acquaintances may depend on context missing from the recording. Pairing unfamiliar speakers and assigning a fresh topic limits repetition without requiring a script or leaving the \mbox{conversation entirely unconstrained} \\
\pIIPairDivider{0.15}{pair-en-2-1-1}{pair-en-2-1-2}
\pIICarry{pair-en-2-1-1}{pair-en-2-1-2}{\textbf{Switchboard}}{(continued)} & \pIICircled{3} PCM signals captured directly from a T1 digital line, with the two speakers stored in separate left/right channels at 8 kHz in 8-bit $\mu$-law format & \pIICircled{3} Overlapping speech supplies examples of interruptions, barge-in and back-channels for separation models \\
\pIIPairDivider{0.15}{pair-en-2-1-2}{pair-en-2-1-3}
\pIICarry{pair-en-2-1-2}{pair-en-2-1-3}{\textbf{Switchboard}}{(continued)} & \pIICircled{4} Verbatim transcription faithfully recording fillers, stutters, word fragments, and non-speech tags such as [laughter], followed by multiple rounds of cross-\allowbreak{}checking & \pIICircled{4} Disfluencies in spontaneous speech are hard to model \\
\pIIPairDivider{0.15}{pair-en-2-1-3}{pair-en-2-1-4}
\pIICarry{pair-en-2-1-3}{pair-en-2-1-4}{\textbf{Switchboard}}{(continued)} & \pIICircled{5} Turn segmentation by two-channel energy detection plus manual correction. Word-level forced alignment with an HMM recognizer and pronunciation lexicon, with manual adjustment of low-\allowbreak{}confidence segments & \pIICircled{5} Acoustic-\allowbreak{}model training requires \mbox{precise time alignment} \\
\pIIPairDivider{0.15}{pair-en-2-1-4}{pair-en-2-1-5}
\pIICarry{pair-en-2-1-4}{pair-en-2-1-5}{\textbf{Switchboard}}{(continued)} & \pIICircled{6} LDC and later contributors added Penn Treebank parses with the spoken-\allowbreak{}language EDITED tag, SWBD-DAMSL dialogue acts and about 70 hours of phone-level \mbox{and prosodic annotations} & \pIICircled{6} Extends a single ASR corpus into a multi-task benchmark for parsing, dialogue \mbox{systems, and phonetics} \\
\pIIPairDivider{0.15}{pair-en-2-1-5}{pair-en-2-1-6}
\pIICarry{pair-en-2-1-5}{pair-en-2-1-6}{\textbf{Switchboard}}{(continued)} & \pIICircled{7} Metadata on gender, birth year, education, residence, and dialect region of upbringing, anonymized \mbox{with numeric IDs} & \pIICircled{7} Supports phonetic and sociolinguistic research while protecting participant privacy \\
\pIIrowrule
\textbf{TIMIT}\par 1993.02 \cite{r2}\label{pair-en-2-2-0} & \pIICircled{1} All speakers read the same 2 SA dialect sentences. Each of the 450 phonetically compact SX sentences has 7 readers. The 1,890 phonetically diverse SI sentences come from the Brown Corpus and playwright dialogue & \pIICircled{1} Maximizes coverage of phone combinations and coarticulation within limited recording time, while exposing dialect differences and balancing naturalness \mbox{with lexical diversity} \\
\pIIPairDivider{0.15}{pair-en-2-2-0}{pair-en-2-2-1}
\pIICarry{pair-en-2-2-0}{pair-en-2-2-1}{\textbf{TIMIT}}{(continued)} & \pIICircled{2} 630 speakers recruited across 8 dialect regions from DR1 to DR8, each reading 10 sentences & \pIICircled{2} Includes speakers from each of the \mbox{eight dialect regions} \\
\pIIPairDivider{0.15}{pair-en-2-2-1}{pair-en-2-2-2}
\pIICarry{pair-en-2-2-1}{pair-en-2-2-2}{\textbf{TIMIT}}{(continued)} & \pIICircled{3} Recording in a professional sound booth with a close-\allowbreak{}talking noise-\allowbreak{}cancelling microphone at 20 kHz, anti-alias filtered and downsampled to 16 kHz & \pIICircled{3} Low-noise recordings provide clean signals for acoustic and phonetic analysis \\
\pIIPairDivider{0.15}{pair-en-2-2-2}{pair-en-2-2-3}
\pIICarry{pair-en-2-2-2}{pair-en-2-2-3}{\textbf{TIMIT}}{(continued)} & \pIICircled{4} Distributes text in .txt files, word boundaries in .wrd and phone boundaries in .phn. Phoneticians check coarse automatic alignments against the audio and spectrogram frame by frame, using 61 extended ARPAbet phones & \pIICircled{4} Precise phone boundaries supply timing targets for acoustic models \\
\pIIPairDivider{0.15}{pair-en-2-2-3}{pair-en-2-2-4}
\pIICarry{pair-en-2-2-3}{pair-en-2-2-4}{\textbf{TIMIT}}{(continued)} & \pIICircled{5} The train and test sets hold out speakers. The Core Test selects 2 male speakers and 1 female speaker per dialect region and excludes the shared SA sentences & \pIICircled{5} The smaller Core Test evaluates unfamiliar speakers. Excluding the shared SA prompts also limits overlap in test text \\
\pIIrowrule
\textbf{AISHELL-1}\par 2017.09 \cite{r8}\label{pair-en-2-3-0} & \pIICircled{1} The commercial AISHELL-ASR0009 corpus supplies the recordings for the open subset & \pIICircled{1} Lack of a clean, standard open-source benchmark for Mandarin \\
\pIIPairDivider{0.15}{pair-en-2-3-0}{pair-en-2-3-1}
\pIICarry{pair-en-2-3-0}{pair-en-2-3-1}{\textbf{AISHELL-1}}{(continued)} & \pIICircled{2} Prompts cover 11 domains, including smart homes, driving and industrial production & \pIICircled{2} Includes utterances drawn from \mbox{the intended applications} \\
\pIIPairDivider{0.15}{pair-en-2-3-1}{pair-en-2-3-2}
\pIICarry{pair-en-2-3-1}{pair-en-2-3-2}{\textbf{AISHELL-1}}{(continued)} & \pIICircled{3} Simultaneous recording with a hi-fi microphone at 44.1 kHz, an Android phone, and an iOS phone. The open version keeps only the hi-fi track, downsampled to 16 kHz & \pIICircled{3} The benchmark uses the same microphone channel rather than mixing phone \mbox{and microphone recordings} \\
\pIIPairDivider{0.15}{pair-en-2-3-2}{pair-en-2-3-3}
\pIICarry{pair-en-2-3-2}{pair-en-2-3-3}{\textbf{AISHELL-1}}{(continued)} & \pIICircled{4} Training, development and test have 340, 40 and 20 speakers, respectively, with no speaker shared across splits & \pIICircled{4} Tests recognition on voices not used to train the model \\
\pIIrowrule
\textbf{AISHELL-2}\par 2018.08 \cite{r18}\label{pair-en-2-4-0} & \pIICircled{1} Combines AISHELL-\allowbreak{}ASR0009 at 718 h and ASR0010 at 282 h into 1,000 hours & \pIICircled{1} Records a broader range of speakers than the smaller academic collections \mbox{used for comparison} \\
\pIIPairDivider{0.15}{pair-en-2-4-0}{pair-en-2-4-1}
\pIICarry{pair-en-2-4-0}{pair-en-2-4-1}{\textbf{AISHELL-2}}{(continued)} & \pIICircled{2} Expands to 12 domains, adding short interactive utterances such as wake words and voice-\allowbreak{}control commands & \pIICircled{2} Covers real voice-\allowbreak{}interaction scenarios \\
\pIIPairDivider{0.15}{pair-en-2-4-1}{pair-en-2-4-2}
\pIICarry{pair-en-2-4-1}{pair-en-2-4-2}{\textbf{AISHELL-2}}{(continued)} & \pIICircled{3} Three devices record simultaneously. The release supplies the iOS track & \pIICircled{3} Channel mismatch between lab microphones and real mobile devices, while avoiding the audio-\allowbreak{}quality variance caused by fragmented Android hardware \\
\pIIPairDivider{0.15}{pair-en-2-4-2}{pair-en-2-4-3}
\pIICarry{pair-en-2-4-2}{pair-en-2-4-3}{\textbf{AISHELL-2}}{(continued)} & \pIICircled{4} Recruitment balances age, gender and regional accent across 1,991 speakers & \pIICircled{4} Allows comparisons across the speaker groups represented in the corpus \\
\pIIPairDivider{0.15}{pair-en-2-4-3}{pair-en-2-4-4}
\pIICarry{pair-en-2-4-3}{pair-en-2-4-4}{\textbf{AISHELL-2}}{(continued)} & \pIICircled{5} Repeated listening checks yield reported transcript accuracy above 96\%. The release includes a Chinese word-segmentation lexicon and Kaldi recipes & \pIICircled{5} The lexicon and recipes make the published baseline easier to reproduce \\
\pIIrowrule
\textbf{AISHELL-4}\par 2021.04 \cite{r11}\label{pair-en-2-5-0} & \pIICircled{1} Abandons read speech and uses 10 real meeting rooms differing in size, reverberation time (RT\textsubscript{6}\textsubscript{0}), \mbox{and background noise} & \pIICircled{1} Reverberation and environmental noise \mbox{in far-field conditions} \\
\pIIPairDivider{0.15}{pair-en-2-5-0}{pair-en-2-5-1}
\pIICarry{pair-en-2-5-0}{pair-en-2-5-1}{\textbf{AISHELL-4}}{(continued)} & \pIICircled{2} An 8-channel circular microphone array at the center of the table captures far-field signals, while each participant wears a close-\allowbreak{}talking lapel microphone as reference & \pIICircled{2} Far-field mixtures lack a clean reference and are hard to annotate precisely \\
\pIIPairDivider{0.15}{pair-en-2-5-1}{pair-en-2-5-2}
\pIICarry{pair-en-2-5-1}{pair-en-2-5-2}{\textbf{AISHELL-4}}{(continued)} & \pIICircled{3} Records 211 unscripted meetings. Groups of 4-8 discuss an assigned topic freely for about 30 \mbox{minutes per meeting} & \pIICircled{3} Records the pauses, interruptions, overlapping voices and rapid changes of speaker that occur in real meetings \\
\pIIPairDivider{0.15}{pair-en-2-5-2}{pair-en-2-5-3}
\pIICarry{pair-en-2-5-2}{pair-en-2-5-3}{\textbf{AISHELL-4}}{(continued)} & \pIICircled{4} Using both close-talk and array tracks, start/end timestamps of each speaker are manually segmented in Praat, overlapping regions are annotated per channel, \mbox{and non-speech events are recorded} & \pIICircled{4} Provides precise boundaries for speaker diarization and speech separation \\
\pIIPairDivider{0.15}{pair-en-2-5-3}{pair-en-2-5-4}
\pIICarry{pair-en-2-5-3}{pair-en-2-5-4}{\textbf{AISHELL-4}}{(continued)} & \pIICircled{5} Room- and speaker-\allowbreak{}disjoint train/test split, with an open-source PyTorch baseline for joint speech \mbox{separation and recognition} & \pIICircled{5} Supports joint research and evaluation of front-end enhancement/\allowbreak{}separation \mbox{and back-end recognition} \\
\pIIrowrule
\textbf{Google Speech Commands}\par 2018.04 \mbox{(v0.02) \cite{r16}}\label{pair-en-2-6-0} & \pIICircled{1} Separates core commands, including digits, from distractor words. Distractors map to \_unknown\_ at evaluation. Silence has its own \_silence\_ class & \pIICircled{1} Traditional LVCSR datasets cannot train small on-device keyword-\allowbreak{}spotting models and do not address false accepts \\
\pIIPairDivider{0.15}{pair-en-2-6-0}{pair-en-2-6-1}
\pIICarry{pair-en-2-6-0}{pair-en-2-6-1}{\textbf{Google Speech Commands}}{(continued)} & \pIICircled{2} Contributors agree to CC BY 4.0 without registering. The Web Audio API records prompted words in succession, about 1.5-2 s per word & \pIICircled{2} Captures real device noise, reverberation, accents, and age diversity outside the lab at a natural \mbox{speaking rate, avoiding stilted reading} \\
\pIIPairDivider{0.15}{pair-en-2-6-1}{pair-en-2-6-2}
\pIICarry{pair-en-2-6-1}{pair-en-2-6-2}{\textbf{Google Speech Commands}}{(continued)} & \pIICircled{3} Collects separate background recordings lasting several minutes, including running water and white and pink noise & \pIICircled{3} Supports dynamic noise augmentation and silence detection during training \\
\pIIPairDivider{0.15}{pair-en-2-6-2}{pair-en-2-6-3}
\pIICarry{pair-en-2-6-2}{pair-en-2-6-3}{\textbf{Google Speech Commands}}{(continued)} & \pIICircled{4} The energy envelope locates the utterance peak, which anchors a strict 1.0-s crop with a small random offset & \pIICircled{4} Utterance position and length vary \mbox{in crowdsourced recordings} \\
\pIIPairDivider{0.15}{pair-en-2-6-3}{pair-en-2-6-4}
\pIICarry{pair-en-2-6-3}{pair-en-2-6-4}{\textbf{Google Speech Commands}}{(continued)} & \pIICircled{5} Model-\allowbreak{}assisted cleaning: a CNN trained on preliminary data cross-\allowbreak{}predicts the full set, flagging mismatched or low-\allowbreak{}confidence samples for manual review & \pIICircled{5} Screens misread prompts, silence and severe noise without sending \mbox{every clip to a reviewer} \\
\pIIPairDivider{0.15}{pair-en-2-6-4}{pair-en-2-6-5}
\pIICarry{pair-en-2-6-4}{pair-en-2-6-5}{\textbf{Google Speech Commands}}{(continued)} & \pIICircled{6} The browser generates an anonymous speaker ID, and SHA-1 hashing deterministically maps speakers to an 80\%/10\%/10\% train/\allowbreak{}validation/\allowbreak{}test split & \pIICircled{6} Speakers stay in the same partition from v0.01 to v0.02, so changes in results need not reflect a new speaker split \\
\pIIrowrule
\textbf{TED-LIUM 3}\par 2018.05 \cite{r17}\label{pair-en-2-7-0} & \pIICircled{1} Retains the 1,495 talks of TED-LIUM 1/2 with re-\allowbreak{}processed audio and adds 856 new talks, for 2,351 in total & \pIICircled{1} Expands the available training audio from 207 to 452 hours \\
\pIIPairDivider{0.15}{pair-en-2-7-0}{pair-en-2-7-1}
\pIICarry{pair-en-2-7-0}{pair-en-2-7-1}{\textbf{TED-LIUM 3}}{(continued)} & \pIICircled{2} Starts from the best TED-LIUM 2 acoustic model, which reports 9.2\% WER on development and test data. Uses each talk's captions to bias the language model and adapts Kaldi's segment\_long\_utterances.sh to decode \mbox{the entire recording} & \pIICircled{2} In TED-LIUM v2, only 58.9\% of the raw audio duration was aligned to captions. Unmatched speech was discarded \\
\pIIPairDivider{0.15}{pair-en-2-7-1}{pair-en-2-7-2}
\pIICarry{pair-en-2-7-1}{pair-en-2-7-2}{\textbf{TED-LIUM 3}}{(continued)} & \pIICircled{3} Matches the decoded.ctm sequences against.stm captions with dynamic programming, keeping consistent segments and removing applause, music, \mbox{and misaligned captions} & \pIICircled{3} For the original 1,495 talks alone, usable speech grows from 207 to 290 hours, raising coverage to 83.0\% \\
\pIIPairDivider{0.15}{pair-en-2-7-2}{pair-en-2-7-3}
\pIICarry{pair-en-2-7-2}{pair-en-2-7-3}{\textbf{TED-LIUM 3}}{(continued)} & \pIICircled{4} Two splits: a Legacy split that keeps the old dev/test sets, and a speaker-\allowbreak{}adaptation split . The development and test sets have disjoint speakers. Each contains 10 male and 6 female speakers, with about 14 minutes per speaker & \pIICircled{4} Balances comparability with historical benchmarks and the needs of speaker-\allowbreak{}adaptation research, removing gender and duration confounds from evaluation \\
\pIIPairDivider{0.15}{pair-en-2-7-3}{pair-en-2-7-4}
\pIICarry{pair-en-2-7-3}{pair-en-2-7-4}{\textbf{TED-LIUM 3}}{(continued)} & \pIICircled{5} Corrects the English tokenization used to prepare text for the language model & \pIICircled{5} Aligns language-\allowbreak{}model text with \mbox{ASR text conventions} \\
\pIIrowrule
\textbf{MAGICDATA family (RAMC as example)}\par RAMC: \mbox{2022.03 \cite{r37}}\label{pair-en-2-8-0} & \pIICircled{1} Participants choose a topic and converse without a script. The collection covers 15 domains & \pIICircled{1} Unscripted conversations retain hesitations, repetitions and overlapping turns \\
\pIIPairDivider{0.15}{pair-en-2-8-0}{pair-en-2-8-1}
\pIICarry{pair-en-2-8-0}{pair-en-2-8-1}{\textbf{MAGICDATA family (RAMC as example)}}{(continued)} & \pIICircled{2} Of 663 speakers, 334 are from northern China and 329 from southern China & \pIICircled{2} Region and speaker metadata allow comparisons across accents \\
\pIIPairDivider{0.15}{pair-en-2-8-1}{pair-en-2-8-2}
\pIICarry{pair-en-2-8-1}{pair-en-2-8-2}{\textbf{MAGICDATA family (RAMC as example)}}{(continued)} & \pIICircled{3} Recordings use Android phones and iPhones in rooms below 20 m\textsuperscript{2}, with RT60 below 0.4 s and \mbox{ambient noise below 40 dBA} & \pIICircled{3} The recording conditions limit reverberation and background noise \\
\pIIPairDivider{0.15}{pair-en-2-8-2}{pair-en-2-8-3}
\pIICarry{pair-en-2-8-2}{pair-en-2-8-3}{\textbf{MAGICDATA family (RAMC as example)}}{(continued)} & \pIICircled{4} Annotators transcribe spontaneous speech, mark nonspeech events and timestamp each speaker & \pIICircled{4} Transcripts identify what was said and activity times identify who was speaking \\
\pIIPairDivider{0.15}{pair-en-2-8-3}{pair-en-2-8-4}
\pIICarry{pair-en-2-8-3}{pair-en-2-8-4}{\textbf{MAGICDATA family (RAMC as example)}}{(continued)} & \pIICircled{5} Professional inspectors proofread transcripts \mbox{and check segmentation} & \pIICircled{5} RAMC reports manual review of labels and segments, not a measured \mbox{sentence transcription accuracy} \\
\pIIPairDivider{0.15}{pair-en-2-8-4}{pair-en-2-8-5}
\pIICarry{pair-en-2-8-4}{pair-en-2-8-5}{\textbf{MAGICDATA family (RAMC as example)}}{(continued)} & \pIICircled{6} The paper reports baselines for speech recognition, speaker diarization and keyword search & \pIICircled{6} Each benchmark tests a different use \mbox{of the annotations} \\
\pIIrowrule
\textbf{Common Voice}\par 2019.12 \cite{r9}\label{pair-en-2-9-0} & \pIICircled{1} Uses only public-\allowbreak{}domain (CC0) sentences as prompts, limits length, removes digits, abbreviations, and rare loanwords. New sentences enter the recording pool only \mbox{after community voting} & \pIICircled{1} Copyright compliance and reading ambiguity caused by digits and abbreviations \\
\pIIPairDivider{0.15}{pair-en-2-9-0}{pair-en-2-9-1}
\pIICarry{pair-en-2-9-0}{pair-en-2-9-1}{\textbf{Common Voice}}{(continued)} & \pIICircled{2} Volunteers record via browser or app and can listen and re-record before uploading & \pIICircled{2} Breaks down barriers to speech data and covers as many languages and \mbox{accents as possible} \\
\pIIPairDivider{0.15}{pair-en-2-9-1}{pair-en-2-9-2}
\pIICarry{pair-en-2-9-1}{pair-en-2-9-2}{\textbf{Common Voice}}{(continued)} & \pIICircled{3} Contributors may report their age group, gender and accent, but none of the fields is required & \pIICircled{3} Optional attributes permit comparisons among speakers who supply them. Missing attributes limit coverage \\
\pIIPairDivider{0.15}{pair-en-2-9-2}{pair-en-2-9-3}
\pIICarry{pair-en-2-9-2}{pair-en-2-9-3}{\textbf{Common Voice}}{(continued)} & \pIICircled{4} Binary community validation: at least 2 up-votes with more up- than down-votes marks a clip Validated. 2 down-votes mark it Invalidated and it is discarded & \pIICircled{4} Contributors share the work of checking clips rather \mbox{than relying on professional reviewers} \\
\pIIPairDivider{0.15}{pair-en-2-9-3}{pair-en-2-9-4}
\pIICarry{pair-en-2-9-3}{pair-en-2-9-4}{\textbf{Common Voice}}{(continued)} & \pIICircled{5} Uses client\_id to separate contributors. Check sentence overlap independently before treating evaluation \mbox{text as unseen} & \pIICircled{5} Holding out an account tests recognition on a different contributor. It does not by itself establish that the sentences are unseen \\
\pIIPairDivider{0.15}{pair-en-2-9-4}{pair-en-2-9-5}
\pIICarry{pair-en-2-9-4}{pair-en-2-9-5}{\textbf{Common Voice}}{(continued)} & \pIICircled{6} Covers more than 100 languages, including languages with little recorded speech & \pIICircled{6} Adds training speech in languages for which few recordings are available \\
\pIIrowrule
\textbf{MLS}\par 2020.12 \cite{r19}\label{pair-en-2-10-0} & \pIICircled{1} Extends the English LibriSpeech pipeline to German, Dutch, French, Spanish, Italian, Portuguese, Polish, \mbox{and other languages} & \pIICircled{1} Many languages lack large-scale supervised speech data \\
\pIIPairDivider{0.15}{pair-en-2-10-0}{pair-en-2-10-1}
\pIICarry{pair-en-2-10-0}{pair-en-2-10-1}{\textbf{MLS}}{(continued)} & \pIICircled{2} Removes covers, tables of contents, copyright notices, and footnotes from e-books and converts digits and abbreviations into spoken forms of each language & \pIICircled{2} E-book text does not match the \mbox{actual reading order} \\
\pIIPairDivider{0.15}{pair-en-2-10-1}{pair-en-2-10-2}
\pIICarry{pair-en-2-10-1}{pair-en-2-10-2}{\textbf{MLS}}{(continued)} & \pIICircled{3} Trains initial acoustic models and lexicons with a small amount of multilingual seed data such as Common Voice & \pIICircled{3} No initial alignment model exists for \mbox{the target language} \\
\pIIPairDivider{0.15}{pair-en-2-10-2}{pair-en-2-10-3}
\pIICarry{pair-en-2-10-2}{pair-en-2-10-3}{\textbf{MLS}}{(continued)} & \pIICircled{4} Coarse VAD segmentation, decoding with a biased n-gram LM built from the whole book, paragraph localization, then forced alignment into 10-20-s segments & \pIICircled{4} Chapter-\allowbreak{}length audio cannot be trained on directly, and longer segments suit \mbox{long-\allowbreak{}context end-to-end models} \\
\pIIPairDivider{0.15}{pair-en-2-10-3}{pair-en-2-10-4}
\pIICarry{pair-en-2-10-3}{pair-en-2-10-4}{\textbf{MLS}}{(continued)} & \pIICircled{5} Filters by alignment acoustic score and second-pass WER/CER, and removes segments that are too short, too long, silent, or low-SNR & \pIICircled{5} Skipped passages, reading errors and different editions can \mbox{all misalign text and speech} \\
\pIIPairDivider{0.15}{pair-en-2-10-4}{pair-en-2-10-5}
\pIICarry{pair-en-2-10-4}{pair-en-2-10-5}{\textbf{MLS}}{(continued)} & \pIICircled{6} Caps each speaker's total training duration, splits by speaker, and keeps dev/test \mbox{gender-\allowbreak{}balanced where possible} & \pIICircled{6} A few ``prolific readers'' dominate \mbox{the training set} \\
\pIIrowrule
\textbf{LibriSpeech}\par 2015 \cite{r4}\label{pair-en-2-11-0} & \pIICircled{1} Pairs LibriVox public-\allowbreak{}domain audiobooks with Project Gutenberg e-books by metadata and removes non-body content such as opening disclaimers and closing credits & \pIICircled{1} Matches published text to existing narration without commissioning transcripts \\
\pIIPairDivider{0.15}{pair-en-2-11-0}{pair-en-2-11-1}
\pIICarry{pair-en-2-11-0}{pair-en-2-11-1}{\textbf{LibriSpeech}}{(continued)} & \pIICircled{2} Two-stage coarse-\allowbreak{}to-\allowbreak{}fine alignment: stage 1 decodes whole chapters with a WSJ acoustic model and a book-\allowbreak{}specific bigram LM, then locates and segments text by Smith-\allowbreak{}Waterman local alignment. Stage 2 retrains the acoustic model on stage-1 data, force-\allowbreak{}aligns short \mbox{segments, and discards low-scoring ones} & \pIICircled{2} Chapter-\allowbreak{}long recordings of tens of minutes cannot be aligned directly \mbox{with HMM-GMM models} \\
\pIIPairDivider{0.15}{pair-en-2-11-1}{pair-en-2-11-2}
\pIICarry{pair-en-2-11-1}{pair-en-2-11-2}{\textbf{LibriSpeech}}{(continued)} & \pIICircled{3} Uses aligned silence boundaries to cut 10-15-s utterances so that cut points fall in inter-word silence & \pIICircled{3} Avoids truncating words \\
\pIIPairDivider{0.15}{pair-en-2-11-2}{pair-en-2-11-3}
\pIICarry{pair-en-2-11-2}{pair-en-2-11-3}{\textbf{LibriSpeech}}{(continued)} & \pIICircled{4} An initial recognizer flags high-WER clips for removal & \pIICircled{4} Removes noisy, heavily accented, \mbox{or still-\allowbreak{}mismatched samples} \\
\pIIPairDivider{0.15}{pair-en-2-11-3}{pair-en-2-11-4}
\pIICarry{pair-en-2-11-3}{pair-en-2-11-4}{\textbf{LibriSpeech}}{(continued)} & \pIICircled{5} Ranks speakers by average WER: the lower-error half forms the clean subset and the rest the other subset, with no speaker overlap across sets & \pIICircled{5} Provides a difficulty-\allowbreak{}tiered benchmark \\
\pIIrowrule
\textbf{Libri-Light}\par 2019.12 \cite{r15}\label{pair-en-2-12-0} & \pIICircled{1} Compares audio fingerprints and metadata to remove all books and recordings included \mbox{in LibriSpeech train/\allowbreak{}dev/\allowbreak{}test} & \pIICircled{1} Prevents evaluation leakage \\
\pIIPairDivider{0.15}{pair-en-2-12-0}{pair-en-2-12-1}
\pIICarry{pair-en-2-12-0}{pair-en-2-12-1}{\textbf{Libri-Light}}{(continued)} & \pIICircled{2} Requires no text alignment. A pretrained neural VAD cuts 10-30-s chunks at silences & \pIICircled{2} Speech without matching text remains usable for self-supervised pretraining \\
\pIIPairDivider{0.15}{pair-en-2-12-1}{pair-en-2-12-2}
\pIICarry{pair-en-2-12-1}{pair-en-2-12-2}{\textbf{Libri-Light}}{(continued)} & \pIICircled{3} Clusters poorly identified recordings by speaker embedding, checks the groups and totals the duration \mbox{for each speaker} & \pIICircled{3} Missing speaker IDs and over-\allowbreak{}representation of single readers \\
\pIIPairDivider{0.15}{pair-en-2-12-2}{pair-en-2-12-3}
\pIICarry{pair-en-2-12-2}{pair-en-2-12-3}{\textbf{Libri-Light}}{(continued)} & \pIICircled{4} Filters by audio quality and SNR. The small, medium and large tiers retain 600 h, 6,000 h and about \mbox{60,000 h, respectively} & \pIICircled{4} Supports comparisons across data scales \\
\pIIPairDivider{0.15}{pair-en-2-12-3}{pair-en-2-12-4}
\pIICarry{pair-en-2-12-3}{pair-en-2-12-4}{\textbf{Libri-Light}}{(continued)} & \pIICircled{5} Extracts 10-min, 1-h, and 10-h labeled subsets from LibriSpeech train-clean as companion benchmarks & \pIICircled{5} Evaluates self-\allowbreak{}supervised models under extremely limited labels \\
\pIIrowrule
\textbf{WenetSpeech}\par 2021.10 \cite{r5}\label{pair-en-2-13-0} & \pIICircled{1} Collects YouTube and podcast audio in 10 categories: audiobook, commentary, documentary, drama, interview, news, reading, talk, variety show and other & \pIICircled{1} Existing open Chinese data are limited to quiet read speech and lack \mbox{real complex environments} \\
\pIIPairDivider{0.15}{pair-en-2-13-0}{pair-en-2-13-1}
\pIICarry{pair-en-2-13-0}{pair-en-2-13-1}{\textbf{WenetSpeech}}{(continued)} & \pIICircled{2} Audio unified to 16 kHz and stored as Opus at 32 kbps & \pIICircled{2} Opus compression reduces the bytes stored per hour of speech \\
\pIIPairDivider{0.15}{pair-en-2-13-1}{pair-en-2-13-2}
\pIICarry{pair-en-2-13-1}{pair-en-2-13-2}{\textbf{WenetSpeech}}{(continued)} & \pIICircled{3} Detects hard subtitles with CTPN and filters boxes by their position near the bottom of a frame. SSIM changes define caption times. CRNN-CTC recognizes the text with 98\% accuracy in a spot check. Adjacent short captions are merged until the segment exceeds 8 s & \pIICircled{3} Videos have no separate text track. Automation replaces costly manual transcription and fixes audio-text desynchronization caused by over-\allowbreak{}fragmented captions \\
\pIIPairDivider{0.15}{pair-en-2-13-2}{pair-en-2-13-3}
\pIICarry{pair-en-2-13-2}{pair-en-2-13-3}{\textbf{WenetSpeech}}{(continued)} & \pIICircled{4} Podcast audio is segmented by VAD and bootstrapped with a top third-party commercial ASR & \pIICircled{4} Audio without captions lacks text \\
\pIIPairDivider{0.15}{pair-en-2-13-3}{pair-en-2-13-4}
\pIICarry{pair-en-2-13-3}{pair-en-2-13-4}{\textbf{WenetSpeech}}{(continued)} & \pIICircled{5} Chinese text normalization of all candidate text & \pIICircled{5} Written forms of digits and symbols \mbox{differ from pronunciation} \\
\pIIPairDivider{0.15}{pair-en-2-13-4}{pair-en-2-13-5}
\pIICarry{pair-en-2-13-4}{pair-en-2-13-5}{\textbf{WenetSpeech}}{(continued)} & \pIICircled{6} The alignment graph L assigns a deletion penalty of 2.3 to <del>. Insertions and substitutions use <is> and </is> to reach a <gbg> filler state with penalty 4.6. A model independent of the bootstrap system decodes the composed CTC graph $F=T\circ L$. Normalized edit distance supplies \mbox{the confidence score} & \pIICircled{6} Caption typos, timeline offsets, OCR and ASR errors, while avoiding confirmation bias from sharing a source with \mbox{the bootstrap system} \\
\pIIPairDivider{0.15}{pair-en-2-13-5}{pair-en-2-13-6}
\pIICarry{pair-en-2-13-5}{pair-en-2-13-6}{\textbf{WenetSpeech}}{(continued)} & \pIICircled{7} The Strong tier contains 10,005 h at confidence of at least 0.95. S and M use only confidence 1.0. Weak covers 2,478 h at 0.60-0.95, and Others contains 9,952 h & \pIICircled{7} Lets data of different reliability serve supervised training, semi-\allowbreak{}supervised learning, and unsupervised pretraining, \mbox{maximizing data utilization} \\
\pIIPairDivider{0.15}{pair-en-2-13-6}{pair-en-2-13-7}
\pIICarry{pair-en-2-13-6}{pair-en-2-13-7}{\textbf{WenetSpeech}}{(continued)} & \pIICircled{8} Three manually labeled test sets: Dev, Test\_Net, and the far-field meeting set Test\_\allowbreak{}Meeting & \pIICircled{8} Tests recognition on \mbox{web audio and far-field meetings} \\
\pIIrowrule
\textbf{KeSpeech}\par 2021.10 \cite{r10}\label{pair-en-2-14-0} & \pIICircled{1} Randomly samples 1.4 million candidate texts from the news section of CLUECorpus2020-\allowbreak{}small, limited to 12-18 characters, keeping 729,972 after \mbox{deduplication and filtering} & \pIICircled{1} Prompts vary in topic but remain short enough to read naturally from \mbox{a phone in one take} \\
\pIIPairDivider{0.15}{pair-en-2-14-0}{pair-en-2-14-1}
\pIICarry{pair-en-2-14-0}{pair-en-2-14-1}{\textbf{KeSpeech}}{(continued)} & \pIICircled{2} Recruits by birth city through the Beike (Ke.com) real-estate agent network, covering 34 representative cities across 8 Mandarin subdialect regions & \pIICircled{2} Birthplace guides recruitment across the targeted Mandarin subdialects \\
\pIIPairDivider{0.15}{pair-en-2-14-1}{pair-en-2-14-2}
\pIICarry{pair-en-2-14-1}{pair-en-2-14-2}{\textbf{KeSpeech}}{(continued)} & \pIICircled{3} Recording via crowdsourcing tasks built into the agents' everyday mobile app, with online consent and in-platform virtual currency as incentive & \pIICircled{3} Obtains large-scale data at low cost while retaining the acoustics of real phone hardware and diverse backgrounds \\
\pIIPairDivider{0.15}{pair-en-2-14-2}{pair-en-2-14-3}
\pIICarry{pair-en-2-14-2}{pair-en-2-14-3}{\textbf{KeSpeech}}{(continued)} & \pIICircled{4} Speakers first read in their local dialect and, at least two weeks later, read the same text in standard Mandarin. Both phases were completed by 17,558 speakers & \pIICircled{4} Builds a parallel corpus of ``same speaker + same text + dialect/\allowbreak{}Mandarin versions'' for dialect style conversion and cross-\allowbreak{}dialect speaker verification. The time gap also supports research on temporal channel variation in speaker recognition \\
\pIIPairDivider{0.15}{pair-en-2-14-3}{pair-en-2-14-4}
\pIICarry{pair-en-2-14-3}{pair-en-2-14-4}{\textbf{KeSpeech}}{(continued)} & \pIICircled{5} Two annotation companies run a three-pass process of labeling + full check + spot check & \pIICircled{5} A second review can catch errors left by the initial transcriber \\
\pIIPairDivider{0.15}{pair-en-2-14-4}{pair-en-2-14-5}
\pIICarry{pair-en-2-14-4}{pair-en-2-14-5}{\textbf{KeSpeech}}{(continued)} & \pIICircled{6} Native-\allowbreak{}speaker reviewers from each speaker's city label phase-1 recordings as Mandarin/\allowbreak{}Dialect with the specific subdialect, and phase-2 recordings as clean/noisy & \pIICircled{6} Light accents mix dialect and Mandarin speech, requiring reliable dialect \mbox{and environment labels} \\
\pIIPairDivider{0.15}{pair-en-2-14-5}{pair-en-2-14-6}
\pIICarry{pair-en-2-14-5}{pair-en-2-14-6}{\textbf{KeSpeech}}{(continued)} & \pIICircled{7} Platform account information is stripped and anonymous IDs regenerated. Data are organized in Kaldi format with official splits for ASR, speaker verification, \mbox{and subdialect identification} & \pIICircled{7} Allows evaluation of several tasks on common splits without distributing \mbox{identifying speaker details} \\
\pIIrowrule
\textbf{People's Speech}\par 2021.11 \cite{r12}\label{pair-en-2-15-0} & \pIICircled{1} Uses only the Internet Archive and explicitly excludes YouTube, whose terms prohibit automated scraping. Keeps public-\allowbreak{}domain, U.S. government, CC-BY, and CC-BY-SA content and excludes CC-BY-NC and CC-BY-ND. The CC-BY-SA subset is separated with an attribution CSV & \pIICircled{1} Commercial licensing limits of traditional datasets, platform-\allowbreak{}terms compliance risks, and concerns about the share-alike \mbox{clause of CC-BY-SA} \\
\pIIPairDivider{0.15}{pair-en-2-15-0}{pair-en-2-15-1}
\pIICarry{pair-en-2-15-0}{pair-en-2-15-1}{\textbf{People's Speech}}{(continued)} & \pIICircled{2} Covers court hearings, government meetings, news broadcasts, sermons, sports commentary, old \mbox{radio, and more} & \pIICircled{2} Traditional datasets are scenario-\allowbreak{}limited and lack real background noise. Improves robustness in noisy commercial settings \\
\pIIPairDivider{0.15}{pair-en-2-15-1}{pair-en-2-15-2}
\pIICarry{pair-en-2-15-1}{pair-en-2-15-2}{\textbf{People's Speech}}{(continued)} & \pIICircled{3} An Apache Spark pipeline runs Kaldi acoustic inference and language-\allowbreak{}model search on GPUs and returns word timestamps. One T4 decodes at 250× real time & \pIICircled{3} I/O bottlenecks and cost of large-scale cleaning: about 3 days on 4 T4 GPUs for about US\$3,000, versus an estimated US\$5 million for manual annotation \\
\pIIPairDivider{0.15}{pair-en-2-15-2}{pair-en-2-15-3}
\pIICarry{pair-en-2-15-2}{pair-en-2-15-3}{\textbf{People's Speech}}{(continued)} & \pIICircled{4} Word timestamps cut audio up to 13.4 hours long into segments of about 15 s & \pIICircled{4} Very long recordings cannot be \mbox{trained on directly} \\
\pIIPairDivider{0.15}{pair-en-2-15-3}{pair-en-2-15-4}
\pIICarry{pair-en-2-15-3}{pair-en-2-15-4}{\textbf{People's Speech}}{(continued)} & \pIICircled{5} DSAlign matches local hypotheses to the original captions. A 200-s timeout per source file filters out about \mbox{10\% of files} & \pIICircled{5} When captions are translations or scene descriptions, alignment falls into \mbox{long fruitless searches} \\
\pIIPairDivider{0.15}{pair-en-2-15-4}{pair-en-2-15-5}
\pIICarry{pair-en-2-15-4}{pair-en-2-15-5}{\textbf{People's Speech}}{(continued)} & \pIICircled{6} Retains alignments with CER at most 50\%. CER, not WER, sets the threshold. Alignment quality distinguishes the clean and dirty subsets & \pIICircled{6} Proper nouns and OOV words inflate WER and cause excessive false rejection \\
\pIIPairDivider{0.15}{pair-en-2-15-5}{pair-en-2-15-6}
\pIICarry{pair-en-2-15-5}{pair-en-2-15-6}{\textbf{People's Speech}}{(continued)} & \pIICircled{7} Professional transcribers review a sample of 100 segments. YAMNet estimates which \mbox{background sounds occur} & \pIICircled{7} Quantifies the true quality of automatic alignment and characterizes the acoustics \mbox{of the data} \\
\pIIPairDivider{0.15}{pair-en-2-15-6}{pair-en-2-15-7}
\pIICarry{pair-en-2-15-6}{pair-en-2-15-7}{\textbf{People's Speech}}{(continued)} & \pIICircled{8} No fixed train/\allowbreak{}dev/\allowbreak{}test split. External benchmarks are recommended for evaluation & \pIICircled{8} Internet audio lacks speaker IDs and contains duplicate uploads, so a fixed split \mbox{risks speaker leakage} \\
\pIIrowrule
\textbf{SPGISpeech}\par 2021.04 \cite{r20}\label{pair-en-2-16-0} & \pIICircled{1} Uses earnings calls manually transcribed by S\&P Global under a professional style guide, taking fully formatted text, including with casing, punctuation, denormalized numbers and abbreviations, and spoken disfluencies, directly as labels & \pIICircled{1} Conventional ASR targets uncased characters and relies on separate post-\allowbreak{}processing for formatting, which adds complexity and cannot use semantic cues in the audio \\
\pIIPairDivider{0.15}{pair-en-2-16-0}{pair-en-2-16-1}
\pIICarry{pair-en-2-16-0}{pair-en-2-16-1}{\textbf{SPGISpeech}}{(continued)} & \pIICircled{2} Whole 30-60-minute calls without internal timestamps are aligned with the double-pass forced aligner Gentle, with slice boundaries set by py-webrtc VAD, yielding \mbox{5-15-s 16 kHz mono slices} & \pIICircled{2} Whole-call transcripts have no segment times. Only about 40\%-70\% of each call can be aligned to \mbox{provide shorter training examples} \\
\pIIPairDivider{0.15}{pair-en-2-16-1}{pair-en-2-16-2}
\pIICarry{pair-en-2-16-1}{pair-en-2-16-2}{\textbf{SPGISpeech}}{(continued)} & \pIICircled{3} At most 4 consecutive slices are sampled from any call & \pIICircled{3} Avoids over-\allowbreak{}concentration of content from a single call \\
\pIIPairDivider{0.15}{pair-en-2-16-2}{pair-en-2-16-3}
\pIICarry{pair-en-2-16-2}{pair-en-2-16-3}{\textbf{SPGISpeech}}{(continued)} & \pIICircled{4} Full names are detected with spaCy. Slices containing names that appear fewer than 10 times, about 7\% of slices, are withheld, complemented by random \mbox{manual spot checks} & \pIICircled{4} Protects the privacy of non-public figures in public calls \\
\pIIPairDivider{0.15}{pair-en-2-16-3}{pair-en-2-16-4}
\pIICarry{pair-en-2-16-3}{pair-en-2-16-4}{\textbf{SPGISpeech}}{(continued)} & \pIICircled{5} Slices with currency information, about 8\% of slices, and transcripts with non-ASCII characters are excluded & \pIICircled{5} A currency expression such as ``one twenty three'' needs context to recover its written form. A transcript that corrects a misquotation also differs \mbox{from the words actually spoken} \\
\pIIPairDivider{0.15}{pair-en-2-16-4}{pair-en-2-16-5}
\pIICarry{pair-en-2-16-4}{pair-en-2-16-5}{\textbf{SPGISpeech}}{(continued)} & \pIICircled{6} Train and validation splits share no call events, and a private test split defined the same way is held back & \pIICircled{6} Keeps the same call from contributing material to both training and evaluation \\
\pIIrowrule
\textbf{GigaSpeech}\par 2021.06 \cite{r13}\label{pair-en-2-17-0} & \pIICircled{1} Collects raw audio from audiobooks, podcasts, and YouTube, keeping only human captions/\allowbreak{}manuscripts and excluding YouTube auto-\allowbreak{}captions & \pIICircled{1} Traditional datasets are single-\allowbreak{}domain and overly quiet, and machine-\allowbreak{}generated \mbox{captions are unreliable} \\
\pIIPairDivider{0.15}{pair-en-2-17-0}{pair-en-2-17-1}
\pIICarry{pair-en-2-17-0}{pair-en-2-17-1}{\textbf{GigaSpeech}}{(continued)} & \pIICircled{2} Standard tags mark events such as <LAUGHTER> and <MUSIC>. Normalization retains sentence-\allowbreak{}final punctuation for subsequent segmentation & \pIICircled{2} Internet text is format-\allowbreak{}noisy and non-speech events lack unified representation \\
\pIIPairDivider{0.15}{pair-en-2-17-1}{pair-en-2-17-2}
\pIICarry{pair-en-2-17-1}{pair-en-2-17-2}{\textbf{GigaSpeech}}{(continued)} & \pIICircled{3} Decodes long audio with a biased LM, then performs locally optimal matching with a modified Smith-\allowbreak{}Waterman algorithm incorporating punctuation and silence rules & \pIICircled{3} Long-form text has local gaps, errors, or inaccurate timelines, so direct forced alignment often fails. This method skips large uncaptioned or badly captioned regions \\
\pIIPairDivider{0.15}{pair-en-2-17-2}{pair-en-2-17-3}
\pIICarry{pair-en-2-17-2}{pair-en-2-17-3}{\textbf{GigaSpeech}}{(continued)} & \pIICircled{4} Rule-based segmentation: cut first at silences over 1 s, otherwise at sentence-\allowbreak{}final punctuation with at least 0.2 s of silence. Discard segments over 20 s or with preliminary WER \ensuremath{\geq} 75\%. Trim leading/\allowbreak{}trailing silence to 0.15 s & \pIICircled{4} Unreasonable segment boundaries and lengths unsuited to training \\
\pIIPairDivider{0.15}{pair-en-2-17-3}{pair-en-2-17-4}
\pIICarry{pair-en-2-17-3}{pair-en-2-17-4}{\textbf{GigaSpeech}}{(continued)} & \pIICircled{5} Uses a ``leaky'' graph with a garbage-word loop and arcs for insertions, deletions and substitutions. Rejects a segment when its validation WER exceeds 4\% & \pIICircled{5} Low-quality segments with transcription errors, omissions, or heavy interference \\
\pIIPairDivider{0.15}{pair-en-2-17-4}{pair-en-2-17-5}
\pIICarry{pair-en-2-17-4}{pair-en-2-17-5}{\textbf{GigaSpeech}}{(continued)} & \pIICircled{6} The nested XS, S, M, L and XL subsets span 10 h to 10,000 h. Validation WER is 0\% for XS through L and at most 4\% for XL & \pIICircled{6} Subset size can vary without changing the corpus or the evaluation setup \\
\pIIPairDivider{0.15}{pair-en-2-17-5}{pair-en-2-17-6}
\pIICarry{pair-en-2-17-5}{pair-en-2-17-6}{\textbf{GigaSpeech}}{(continued)} & \pIICircled{7} Professional transcribers retranscribe the 12 h development set and 40 h test set verbatim & \pIICircled{7} Professional transcribers provide verbatim evaluation references independent of \mbox{the training labels} \\
\pIIrowrule
\textbf{YODAS (V1 / V2 / V3)}\par 2023.12 (V1) / 2024.04 \mbox{(V2) \cite{r6,r7}}\label{pair-en-2-18-0} & \textbf{V1}: \pIICircled{1} Queries use a shared vocabulary from multilingual Wikipedia. Words from \mbox{low-resource languages are searched first} & \textbf{V1}: \pIICircled{1} Search results favor English over languages with fewer resources \\
\pIIPairDivider{0.15}{pair-en-2-18-0}{pair-en-2-18-1}
\pIICarry{pair-en-2-18-0}{pair-en-2-18-1}{\textbf{YODAS (V1 / V2 / V3)}}{(continued)} & \pIICircled{2} Two-way video discovery: a keyword client searches with CC-license and caption filters and simulates AJAX scrolling to reach long-tail results. A channel client traverses all videos of channels found in search results & \pIICircled{2} Popular search \mbox{results omit less common content} \\
\pIIPairDivider{0.15}{pair-en-2-18-1}{pair-en-2-18-2}
\pIICarry{pair-en-2-18-1}{pair-en-2-18-2}{\textbf{YODAS (V1 / V2 / V3)}}{(continued)} & \pIICircled{3} Master-worker distributed crawler with a PostgreSQL state machine scheduling three types of workers & \pIICircled{3} Tracks download jobs and their \mbox{status across workers} \\
\pIIPairDivider{0.15}{pair-en-2-18-2}{pair-en-2-18-3}
\pIICarry{pair-en-2-18-2}{pair-en-2-18-3}{\textbf{YODAS (V1 / V2 / V3)}}{(continued)} & \pIICircled{4} Caption-\allowbreak{}language heuristic: with a single caption track its language serves as the language ID, with multiple tracks in different languages, captions are dropped and the audio goes to the unlabeled subset & \pIICircled{4} Automatic language identification was not accurate enough, and multilingual captions cause wrong language labels \\
\pIIPairDivider{0.15}{pair-en-2-18-3}{pair-en-2-18-4}
\pIICarry{pair-en-2-18-3}{pair-en-2-18-4}{\textbf{YODAS (V1 / V2 / V3)}}{(continued)} & \pIICircled{5} Short utterances cut by caption timestamps and downsampled to 16 kHz. Before training, XLSR CTC loss can filter samples at a threshold of 2.0 & \pIICircled{5} Long videos cannot be trained on directly, and noisy samples with caption-audio misalignment must be removed \\
\pIIPairDivider{0.15}{pair-en-2-18-4}{pair-en-2-18-5}
\pIICarry{pair-en-2-18-4}{pair-en-2-18-5}{\textbf{YODAS (V1 / V2 / V3)}}{(continued)} & \textbf{V2}: \pIICircled{6} No longer cuts utterances. Keeps video-level long-form audio encoded at 24 kHz, each video stored as one record with a time-\allowbreak{}ordered utterances array & \textbf{V2}: \pIICircled{6} Fragmented utterances lose context, and downsampling sacrifices audio fidelity \\
\pIIPairDivider{0.15}{pair-en-2-18-5}{pair-en-2-18-6}
\pIICarry{pair-en-2-18-5}{pair-en-2-18-6}{\textbf{YODAS (V1 / V2 / V3)}}{(continued)} & \textbf{V3}: \pIICircled{7} Downloads Wikipedia dumps for each of 147 languages, trains a Unigram tokenizer after rule-based filtering, and truncates by likelihood to obtain a separate query vocabulary per language & \textbf{V3}: \pIICircled{7} One shared vocabulary can overrepresent words from languages with \mbox{more source material} \\
\pIIPairDivider{0.15}{pair-en-2-18-6}{pair-en-2-18-7}
\pIICarry{pair-en-2-18-6}{pair-en-2-18-7}{\textbf{YODAS (V1 / V2 / V3)}}{(continued)} & \pIICircled{8} Prioritizes the most recently uploaded videos and deduplicates against V1/V2 video IDs & \pIICircled{8} Relevance-ranked searches favor popular videos. After deduplication, the project reports 100\% non-overlap with earlier versions by video ID \\
\pIIPairDivider{0.15}{pair-en-2-18-7}{pair-en-2-18-8}
\pIICarry{pair-en-2-18-7}{pair-en-2-18-8}{\textbf{YODAS (V1 / V2 / V3)}}{(continued)} & \pIICircled{9} Retains the original 48 kHz multichannel WebM/Opus recordings, human and automatic captions, English captions for non-English videos, and video descriptions. About 95\% of automatic captions include \mbox{word-level time labels} & \pIICircled{9} Supports high-\allowbreak{}bandwidth and stereo speech research and provides annotations for word alignment and speech translation \\
\pIIPairDivider{0.15}{pair-en-2-18-8}{pair-en-2-18-9}
\pIICarry{pair-en-2-18-8}{pair-en-2-18-9}{\textbf{YODAS (V1 / V2 / V3)}}{(continued)} & \pIICircled{10} An 8192-point Hann-window STFT skips silent frames and finds the highest frequency above 0.5\% of the frame peak. The result determines the sampling-rate tier. A normalized RMS below $10^{-3}$ for pairwise \mbox{channel residuals indicates duplicated mono} & \pIICircled{10} Opus decoding reports 48 kHz even when the source has less usable bandwidth or duplicates a mono signal. The release reports that 92.5\% exceed the 32 kHz bandwidth tier and over 71\% are multichannel \\
\pIIPairDivider{0.15}{pair-en-2-18-9}{pair-en-2-18-10}
\pIICarry{pair-en-2-18-9}{pair-en-2-18-10}{\textbf{YODAS (V1 / V2 / V3)}}{(continued)} & \pIICircled{11} Puts clips in 102 directories by caption language, with matching shard numbers in WebDataset and Parquet & \pIICircled{11} Storing 1.1 million hours takes 55.7-60 TB. Users can \mbox{retrieve the recordings by language} \\
\pIIrowrule
\textbf{Loquacious\allowbreak{}Set}\par 2025.05 \cite{r21}\label{pair-en-2-19-0} & \pIICircled{1} Records nothing new but curates from six sources: VoxPopuli, Common Voice 18.0, People's Speech, YODAS, Libriheavy, LibriSpeech, keeping their CC0 / CC BY 3.0 / CC BY 4.0 licenses, all of which permit commercial use & \pIICircled{1} Licenses of large English corpora such as GigaSpeech, SpeechStew, and OWSM \mbox{restrict commercial use} \\
\pIIPairDivider{0.15}{pair-en-2-19-0}{pair-en-2-19-1}
\pIICarry{pair-en-2-19-0}{pair-en-2-19-1}{\textbf{Loquacious\allowbreak{}Set}}{(continued)} & \pIICircled{2} Language identification on YODAS en000/\allowbreak{}en001/\allowbreak{}en003 keeps only about 9,200 valid English hours out of 16,500 & \pIICircled{2} About half of YODAS is non-English \\
\pIIPairDivider{0.15}{pair-en-2-19-1}{pair-en-2-19-2}
\pIICarry{pair-en-2-19-1}{pair-en-2-19-2}{\textbf{Loquacious\allowbreak{}Set}}{(continued)} & \pIICircled{3} Resamples audio to 16 kHz and keeps segments from 1 to 40 s. YODAS uses the same upper limit but a \mbox{3 s minimum} & \pIICircled{3} Duration bounds exclude clips that are too short for context or too long for \mbox{the training window} \\
\pIIPairDivider{0.15}{pair-en-2-19-2}{pair-en-2-19-3}
\pIICarry{pair-en-2-19-2}{pair-en-2-19-3}{\textbf{Loquacious\allowbreak{}Set}}{(continued)} & \pIICircled{4} Normalizes numerals with NeMo WFST, removes accented and non-English characters, and strips punctuation and misencoded letters. Replaces \$ with ``dollar'' and \& with ``and'', discarding sentences with more than 4 symbols. Removing descriptors such as [explosion] leaves the 26 uppercase letters and the apostrophe & \pIICircled{4} Transcripts from YODAS, People's Speech, and similar sources are noisy \mbox{and inconsistently formatted} \\
\pIIPairDivider{0.15}{pair-en-2-19-3}{pair-en-2-19-4}
\pIICarry{pair-en-2-19-3}{pair-en-2-19-4}{\textbf{Loquacious\allowbreak{}Set}}{(continued)} & \pIICircled{5} The small, medium and large subsets contain 250 h, 2,500 h and 25,150 h, respectively. The 13,150 h clean subset excludes People's Speech and YODAS & \pIICircled{5} Users with limited storage and compute cannot use the full data \\
\pIIPairDivider{0.15}{pair-en-2-19-4}{pair-en-2-19-5}
\pIICarry{pair-en-2-19-4}{pair-en-2-19-5}{\textbf{Loquacious\allowbreak{}Set}}{(continued)} & \pIICircled{6} Dev and test sets of 16.5 h each, with reproducible scripts and SpeechBrain recipes & \pIICircled{6} Most large existing corpora lack unified dev and test sets \\
\pIIrowrule
\textbf{Omnilingual ASR Corpus}\par 2025.11 \cite{r22}\label{pair-en-2-20-0} & \pIICircled{1} Commissioned collection targeting long-tail languages without ASR support: about 350-400 languages, about 10 native speakers per language, 1 hour each & \pIICircled{1} The vast majority of the world's 7,000+ languages have no ASR training data \\
\pIIPairDivider{0.15}{pair-en-2-20-0}{pair-en-2-20-1}
\pIICarry{pair-en-2-20-0}{pair-en-2-20-1}{\textbf{Omnilingual ASR Corpus}}{(continued)} & \pIICircled{2} Offers more than 1,500 survey prompts in English and 6 pivot languages. Speakers may skip a prompt or depart from the suggested topic & \pIICircled{2} Read scripts lack naturalness, and prompts may be irrelevant to speakers or \mbox{raise consent issues} \\
\pIIPairDivider{0.15}{pair-en-2-20-1}{pair-en-2-20-2}
\pIICarry{pair-en-2-20-1}{pair-en-2-20-2}{\textbf{Omnilingual ASR Corpus}}{(continued)} & \pIICircled{3} Native speakers recruited and compensated through local vendors, in collaboration with community programs such as African Next Voices and the Common Voice Open Multilingual Speech Fund & \pIICircled{3} Avoids extractive collection from communities and mitigates data scarcity \\
\pIIPairDivider{0.15}{pair-en-2-20-2}{pair-en-2-20-3}
\pIICarry{pair-en-2-20-2}{pair-en-2-20-3}{\textbf{Omnilingual ASR Corpus}}{(continued)} & \pIICircled{4} Text split into units under 200 characters with a SAT model, then forced-\allowbreak{}aligned into 2-50-s segments & \pIICircled{4} Divides a long recording into shorter inputs for the training model \\
\pIIPairDivider{0.15}{pair-en-2-20-3}{pair-en-2-20-4}
\pIICarry{pair-en-2-20-3}{pair-en-2-20-4}{\textbf{Omnilingual ASR Corpus}}{(continued)} & \pIICircled{5} Deliberately minimal filtering: source-\allowbreak{}specific WER thresholds from a 7B CTC model, dropping only transcripts with \ensuremath{\geq}15\% unknown characters & \pIICircled{5} Low-\allowbreak{}resource data are scarce, and strict filtering would discard valuable samples \\
\pIIPairDivider{0.15}{pair-en-2-20-4}{pair-en-2-20-5}
\pIICarry{pair-en-2-20-4}{pair-en-2-20-5}{\textbf{Omnilingual ASR Corpus}}{(continued)} & \pIICircled{6} Automated screening, linguist spot checks and technician review cover 279 languages on a dedicated QA platform. Cross-vendor checks found misattributed codes \mbox{in 20 of 206 languages} & \pIICircled{6} Multi-\allowbreak{}vendor crowdsourcing leads to uneven quality and language-\allowbreak{}code confusion \\
\pIIPairDivider{0.15}{pair-en-2-20-5}{pair-en-2-20-6}
\pIICarry{pair-en-2-20-5}{pair-en-2-20-6}{\textbf{Omnilingual ASR Corpus}}{(continued)} & \pIICircled{7} Languages identified jointly by ISO 639-3, Glottolog, and ISO 15924 script codes, with <laugh>, <hesitation>, <unintelligible>, and <noise> marking non-speech events & \pIICircled{7} Language codes are ambiguous, and a language may be written in several scripts \\
\pIIrowrule
\textbf{WAXAL-ASR}\par 2026.02 \cite{r23}\label{pair-en-2-21-0} & \pIICircled{1} Led by African universities and institutions and collected in speakers' natural environments from January 2021 to March 2024, with ASR configurations \mbox{for 19 Sub-Saharan African languages} & \pIICircled{1} African-\allowbreak{}language speech data are scarce, and data ownership often lies \mbox{outside local communities} \\
\pIIPairDivider{0.15}{pair-en-2-21-0}{pair-en-2-21-1}
\pIICarry{pair-en-2-21-0}{pair-en-2-21-1}{\textbf{WAXAL-ASR}}{(continued)} & \pIICircled{2} Spontaneous speech elicited with images covering 50+ culturally grounded topics rather than read scripts & \pIICircled{2} Reading religious texts, as in MMS, covers a narrow range of speaking \mbox{styles} \\
\pIIPairDivider{0.15}{pair-en-2-21-1}{pair-en-2-21-2}
\pIICarry{pair-en-2-21-1}{pair-en-2-21-2}{\textbf{WAXAL-ASR}}{(continued)} & \pIICircled{3} Part of the data transcribed by paid local experts, with about 11,760 untranscribed hours also released & \pIICircled{3} Untranscribed recordings can still train a self-supervised model or be combined with the transcribed subset \\
\pIIPairDivider{0.15}{pair-en-2-21-2}{pair-en-2-21-3}
\pIICarry{pair-en-2-21-2}{pair-en-2-21-3}{\textbf{WAXAL-ASR}}{(continued)} & \pIICircled{4} QC rejects 5.1\% of raw segments for noise, truncation or prompt mismatch. Over 30\% of the data are double-\allowbreak{}annotated with 4.8\% inter-\allowbreak{}annotator CER. PII is removed & \pIICircled{4} Double annotation measures disagreement. Removing personal identifiers is a \mbox{separate privacy measure} \\
\pIIPairDivider{0.15}{pair-en-2-21-3}{pair-en-2-21-4}
\pIICarry{pair-en-2-21-3}{pair-en-2-21-4}{\textbf{WAXAL-ASR}}{(continued)} & \pIICircled{5} Lowercases text, removes ASCII punctuation, replaces the Ge'ez word separator {\pIIEthio ፡} with a space and splits \mbox{tokens at whitespace} & \pIICircled{5} Different writing systems require different transcription and normalization rules \\
\pIIPairDivider{0.15}{pair-en-2-21-4}{pair-en-2-21-5}
\pIICarry{pair-en-2-21-4}{pair-en-2-21-5}{\textbf{WAXAL-ASR}}{(continued)} & \pIICircled{6} Roughly 80/10/10 speaker-disjoint splits, plus an ablation on speaker leakage & \pIICircled{6} Tests speech from a held-out speaker rather than recognition of a familiar voice \\
\pIIPairDivider{0.15}{pair-en-2-21-5}{pair-en-2-21-6}
\pIICarry{pair-en-2-21-5}{pair-en-2-21-6}{\textbf{WAXAL-ASR}}{(continued)} & \pIICircled{7} The LLM-based semantic score complements WER and CER. Its reported correlation with native-speaker judgments is $r=0.71$ & \pIICircled{7} WER counts word errors rather than meaning. Agglutinative languages \mbox{also complicate word-level scoring} \\
\pIIrowrule
\textbf{WorldSpeech}\par 2026.05 \cite{r24}\label{pair-en-2-22-0} & \pIICircled{1} Extends parliamentary alignment to national public broadcasters, international broadcasters such as RFA/\allowbreak{}VOA/\allowbreak{}RFE/\allowbreak{}RL, public-\allowbreak{}domain audiobooks, International Criminal Court hearings, and UN meetings, covering 82 countries and 79 sources & \pIICircled{1} Existing parliamentary corpora such as EuroSpeech mainly cover Europe \\
\pIIPairDivider{0.15}{pair-en-2-22-0}{pair-en-2-22-1}
\pIICarry{pair-en-2-22-0}{pair-en-2-22-1}{\textbf{WorldSpeech}}{(continued)} & \pIICircled{2} Human transcripts extracted from HTML/XML APIs, DOCX, SRT, and PDF, handling two-column PDF layouts with Tesseract/\allowbreak{}Surya OCR as fallback & \pIICircled{2} Text formats are diverse, and PDF extraction suffers interleaved text \mbox{and Unicode errors} \\
\pIIPairDivider{0.15}{pair-en-2-22-1}{pair-en-2-22-2}
\pIICarry{pair-en-2-22-1}{pair-en-2-22-2}{\textbf{WorldSpeech}}{(continued)} & \pIICircled{3} Silero VAD plus a sliding window cuts 3-30-s segments at natural pauses with a target of 10-20 s & \pIICircled{3} Divides long recordings into shorter examples for ASR training \\
\pIIPairDivider{0.15}{pair-en-2-22-2}{pair-en-2-22-3}
\pIICarry{pair-en-2-22-2}{pair-en-2-22-3}{\textbf{WorldSpeech}}{(continued)} & \pIICircled{4} ASR models are compared per language on 10 hours of target-\allowbreak{}language audio, then EuroSpeech's coarse-\allowbreak{}to-\allowbreak{}fine sliding-\allowbreak{}window CER matching is applied with a CER cutoff below 0.3. ASR output is used only for \mbox{alignment, never as ground truth} & \pIICircled{4} Whisper produces script errors or hallucinations for some languages, so ASR output should not serve as labels \\
\pIIPairDivider{0.15}{pair-en-2-22-3}{pair-en-2-22-4}
\pIICarry{pair-en-2-22-3}{pair-en-2-22-4}{\textbf{WorldSpeech}}{(continued)} & \pIICircled{5} Iterative alignment refinement: ASR fine-tuned on first-pass alignments and re-run, increasing usable data by 19.5\%-201.1\% relative & \pIICircled{5} Alignment yield is low when the initial ASR is weak \\
\pIIPairDivider{0.15}{pair-en-2-22-4}{pair-en-2-22-5}
\pIICarry{pair-en-2-22-4}{pair-en-2-22-5}{\textbf{WorldSpeech}}{(continued)} & \pIICircled{6} In its corpus-wide GlotLID audit, the language identified from human transcripts agrees with the label for 98.5\% of hours. The figure is 98.2\% using ASR transcripts. The check is especially relevant to \mbox{multilingual parliamentary sessions} & \pIICircled{6} Code-\allowbreak{}switching in multilingual parliaments may cause wrong language labels \\
\pIIPairDivider{0.15}{pair-en-2-22-5}{pair-en-2-22-6}
\pIICarry{pair-en-2-22-5}{pair-en-2-22-6}{\textbf{WorldSpeech}}{(continued)} & \pIICircled{7} Covers dialects and national varieties such as Quebec French and 6 Latin American Spanish varieties, with metadata such as per-segment CER, DNSMOS, SNR, \mbox{and session date} & \pIICircled{7} Retaining dialect and national-variety labels lets users select recordings for \mbox{a particular evaluation} \\
\pIIrowrule
\textbf{Voices-\allowbreak{}in-\allowbreak{}the-\allowbreak{}Wild-\allowbreak{}2M}\par 2026.05 \cite{r25}\label{pair-en-2-23-0} & \pIICircled{1} Rather than collecting web video, performs spectrogram-\allowbreak{}level, code-based acoustic simulation on clean speech from LibriSpeech, Common \mbox{Voice, WenetSpeech, AISHELL-1, and others} & \pIICircled{1} Curating web video is costly and \mbox{does not scale} \\
\pIIPairDivider{0.15}{pair-en-2-23-0}{pair-en-2-23-1}
\pIICarry{pair-en-2-23-0}{pair-en-2-23-1}{\textbf{Voices-\allowbreak{}in-\allowbreak{}the-\allowbreak{}Wild-\allowbreak{}2M}}{(continued)} & \pIICircled{2} A hierarchy of 8 primitive effects \ensuremath{\rightarrow} 7 atomic effects \ensuremath{\rightarrow} 54 compound scenarios. Atomic effects cover noise, far field, obstruction, echo and reverberation, recording devices, electronic distortion, and transmission dropout, each \mbox{an ordered chain of primitives} & \pIICircled{2} Models omit words and hallucinate under stacked distortions, and compositional robustness data are lacking \\
\pIIPairDivider{0.15}{pair-en-2-23-1}{pair-en-2-23-2}
\pIICarry{pair-en-2-23-1}{pair-en-2-23-2}{\textbf{Voices-\allowbreak{}in-\allowbreak{}the-\allowbreak{}Wild-\allowbreak{}2M}}{(continued)} & \pIICircled{3} Compound scenarios combine 2-5 atomic effects, checked by an agent for physical plausibility & \pIICircled{3} Arbitrary stacking produces physically impossible acoustic chains \\
\pIIPairDivider{0.15}{pair-en-2-23-2}{pair-en-2-23-3}
\pIICarry{pair-en-2-23-2}{pair-en-2-23-3}{\textbf{Voices-\allowbreak{}in-\allowbreak{}the-\allowbreak{}Wild-\allowbreak{}2M}}{(continued)} & \pIICircled{4} MUSAN, DNS Challenge, ESC-50 and Urban\allowbreak{}Sound8K supply about 42k noise clips totaling 129 h & \pIICircled{4} Noise types must be sufficiently diverse \\
\pIIPairDivider{0.15}{pair-en-2-23-3}{pair-en-2-23-4}
\pIICarry{pair-en-2-23-3}{pair-en-2-23-4}{\textbf{Voices-\allowbreak{}in-\allowbreak{}the-\allowbreak{}Wild-\allowbreak{}2M}}{(continued)} & \pIICircled{5} A unified severity k \ensuremath{\in} [0, 1] controls difficulty, 50k probe samples compare 4 distributions and a linear one is adopted, with parameters calibrated iteratively \mbox{against real recordings} & \pIICircled{5} Earlier noise conditions produced WERs of only 4\%-10\%, leaving few \mbox{difficult test cases} \\
\pIIPairDivider{0.15}{pair-en-2-23-4}{pair-en-2-23-5}
\pIICarry{pair-en-2-23-4}{pair-en-2-23-5}{\textbf{Voices-\allowbreak{}in-\allowbreak{}the-\allowbreak{}Wild-\allowbreak{}2M}}{(continued)} & \pIICircled{6} Samples with WER > 70\% are discarded, and \mbox{loudness is normalized} & \pIICircled{6} Extreme samples destabilize training \\
\pIIPairDivider{0.15}{pair-en-2-23-5}{pair-en-2-23-6}
\pIICarry{pair-en-2-23-5}{pair-en-2-23-6}{\textbf{Voices-\allowbreak{}in-\allowbreak{}the-\allowbreak{}Wild-\allowbreak{}2M}}{(continued)} & \pIICircled{7} A companion 5,000-clip benchmark, 1,500 of which \mbox{are real recordings} & \pIICircled{7} Evaluating only on simulated data does not reflect real conditions \\
\pIIendguard
\end{longtable}\endgroup

\pIIsummary{\textbf{Summary.} For ASR, the relevant quantity is not just how many hours were collected, but how much speech has a usable transcript. A confidence tier can separate a close text match from a weak caption without discarding the recording. A professionally retranscribed test set checks recognition accuracy. Holding out speakers or sentences determines which kind of memorization the test can expose.}

\FloatBarrier
\subsection{Speech Synthesis Data}\label{sec:1.2}

\FloatBarrier
\subsubsection{Four quality criteria of TTS data and their roles in training}\label{sec:1.2.1}

TTS transcripts must match what was spoken. How numerals and abbreviations are expanded, and whether pronunciation is marked, depends on the language and the text front end. A high sampling rate alone does not establish that the recording has the usable bandwidth, noise level and fidelity the target requires.

A single-speaker clip normally excludes cross-talk. A dialogue recording can retain several voices if it identifies their turns. In either case, sentence or phrase boundaries should preserve prosody together with any context, punctuation or style labels that the target task requires.

ASR and TTS requirements overlap. Human recordings with accurate transcripts can train ASR even if collected for TTS, but studio readings alone do not cover telephone channels, far-field noise, accents or overlap. Conversely, transcripts adequate for ASR can omit pauses or spoken forms needed for synthesis. Different projects address these limits differently: LibriTTS~\cite{r26} and HiFiTTS-2~\cite{r29} recover higher-bandwidth audiobook originals. CML-TTS~\cite{r27} also uses multilingual audiobook material. WenetSpeech4TTS~\cite{r28} resegments, enhances and checks transcripts. Human TTS training recordings are not synthetic speech. Model-generated speech can augment ASR training but cannot replace independent evaluation under real recording conditions.

Several collection routes coexist. LJSpeech~\cite{r30} uses audiobooks read by one person. DataBaker~\cite{r31} is a single-speaker recording project, whereas the controlled recordings in VCTK~\cite{r32} and AISHELL-3~\cite{r33} cover 110 and 218 speakers, respectively. LibriTTS and the HiFiTTS~\cite{r34} family broaden speaker coverage through audiobooks. Web-speech processing produced both the Chinese WenetSpeech4TTS corpus (12,800 h) and multilingual Emilia~\cite{r35} (101,654 h). The latter scale and language coverage do not apply to both.

Paired text and speech teach acoustic models pronunciation, duration and prosody. Neural vocoders and audio codecs also depend on the bandwidth and noise floor of their training audio. Variation in speakers and accents supports speaker representations for zero-shot voice cloning. Speaker-disjoint test sets measure transfer to voices \mbox{not seen during training}.

Large, multi-domain collections of natural conversation supply examples for in-context TTS. A training curriculum can start with the full collection and introduce higher-quality subsets selected by a metric such as DNSMOS. Emotional and stylistic labels, contrastive emphasis, long recordings and speaker turns support different targets: emotion synthesis or conversion, control over delivery, prosodic coherence over long passages, and multi-speaker dialogue. FLEURS-R~\cite{r62} illustrates a separate evaluation issue (Section 1.4). Original and restored waveforms can be compared against the same text. A comparison of translation quality also requires scoring both outputs against the same reference translation.

For style conditioning (Section 1.3), LibriTTS-P separates speaker traits from sentence-level rate and loudness. SpeechCraft covers Chinese and English, ParaSpeechCaps offers fine-grained tags, and CapSpeech distinguishes accent, emotion, sound effects and assistant speech. Hold the script constant when judging whether the requested style was followed without sacrificing intelligibility.

\FloatBarrier
\subsubsection{From studios to in-the-wild speech: evolution and lineages}\label{sec:1.2.2}

\begingroup\surveyTableType
\setlength{\tabcolsep}{3.4pt}\setlength{\pIIAvailable}{\dimexpr\linewidth-10\tabcolsep\relax}
\setlength{\emergencystretch}{2em}\renewcommand{\arraystretch}{1.10}
\begin{longtable}{@{}>{\RaggedRight\arraybackslash}p{0.26739\pIIAvailable}>{\RaggedRight\arraybackslash}p{0.14848\pIIAvailable}>{\RaggedRight\arraybackslash}p{0.11880\pIIAvailable}>{\RaggedRight\arraybackslash}p{0.18815\pIIAvailable}>{\RaggedRight\arraybackslash}p{0.13859\pIIAvailable}>{\RaggedRight\arraybackslash}p{0.13859\pIIAvailable}@{}}
\pIIcaption{6}{Table 3.}{Speech synthesis: sources and scale}\\[3pt]
\toprule\rowcolor{surveytablehead}
{\bfseries \textbf{Dataset / date}} & {\bfseries \textbf{Builder}} & {\bfseries \textbf{Language}} & {\bfseries \textbf{Scale}} & {\bfseries \textbf{Speakers}} & {\bfseries \textbf{Sampling rate}} \\
\midrule\endfirsthead
\pIIcaption{6}{Table 3.}{Speech synthesis: sources and scale (continued)}\\[2pt]
\toprule\rowcolor{surveytablehead}
{\bfseries \textbf{Dataset / date}} & {\bfseries \textbf{Builder}} & {\bfseries \textbf{Language}} & {\bfseries \textbf{Scale}} & {\bfseries \textbf{Speakers}} & {\bfseries \textbf{Sampling rate}} \\
\midrule\endhead
\endfoot\bottomrule\endlastfoot
\textbf{LJSpeech}\par 2017.07 \cite{r30} & Keith Ito & EN & \textasciitilde{}24 h / 13,100 clips & 1 & 22.05 kHz \\
\pIIrowrule
\textbf{DataBaker (BZNSYP)}\par 2019 \cite{r31} & DataBaker & ZH & Not disclosed & A professional female announcer reads in a standard voice & 48 kHz \\
\pIIrowrule
\textbf{LibriTTS}\par 2019.04 \cite{r26} & Google & EN & \textasciitilde{}585 h & 2,456 & 24 kHz \\
\pIIrowrule
\textbf{VCTK}\par 2019.11 (v0.92) \cite{r32} & CSTR, Univ. of Edinburgh & EN & about 400 sentences for each speaker & 110 & Recorded at 96 kHz, released \mbox{at 48 kHz} \\
\pIIrowrule
\textbf{AISHELL-3}\par 2020.10 \cite{r33} & AISHELL & ZH & \textasciitilde{}85 h / 88,035 clips & 218 & 44.1 kHz \\
\pIIrowrule
\textbf{HiFiTTS}\par 2021.04 \cite{r34} & NVIDIA & EN & \textasciitilde{}292 h & 10 & 44.1 kHz \\
\pIIrowrule
\textbf{ESD}\par 2021.05 \cite{r36} & NUS, SUTD & ZH, EN & > 29 h / 35,000 clips & 20 & 16 kHz \\
\pIIrowrule
\textbf{Magic\allowbreak{}Data-\allowbreak{}RAMC}\par 2022.03 \cite{r37} & Magic Data et al. & ZH & 351 conversations spanning 180 h & 663 & 16 kHz \\
\pIIrowrule
\textbf{LibriTTS-R}\par 2023.05 \cite{r38} & Google & EN & \textasciitilde{}585 h & 2,456 & 24 kHz \\
\pIIrowrule
\textbf{CML-TTS}\par 2023.06 \cite{r27} & CEIA, Federal University of Goiás & Seven European languages \mbox{in the release} & \textasciitilde{}3,233 h & 613 & 24 kHz \\
\pIIrowrule
\textbf{Expresso}\par 2023.08 \cite{r39} & Meta AI & EN & \textasciitilde{}40-47 h & 4 & 48 kHz \\
\pIIrowrule
\textbf{Wenet\allowbreak{}Speech4TTS}\par 2024.06 \cite{r28} & NWPU et al. & ZH & 12,800 h & Not disclosed & Not disclosed \\
\pIIrowrule
\textbf{BibleMMS}\par 2024.06 \cite{r40} & University of Stuttgart et al. & 371 languages & 736,272 utterances, with a target of \mbox{2,000 per language} & Via MMS-TTS & NR \\
\pIIrowrule
\textbf{Emilia}\par 2024.07 \cite{r35} & CUHK-\allowbreak{}Shenzhen Amphion & 6 languages & 101,654 h & Not disclosed & 24 kHz \\
\pIIrowrule
\textbf{Emilia-\allowbreak{}Large}\par 2025.01 \cite{r41} & CUHK-\allowbreak{}Shenzhen Amphion & 6 languages & 216,313 h & Not disclosed & 24 kHz \\
\pIIrowrule
\textbf{HiFiTTS-2}\par 2025.06 \cite{r29} & NVIDIA & EN & 36.7k h at 22.05 kHz + 31.7k h at 44.1 kHz & \textasciitilde{}5,000 & 22.05/44.1 kHz \\
\pIIrowrule
\textbf{CSEMOTIONS}\par 2025.08 \cite{r42} & AIDC-AI & ZH & \textasciitilde{}10 h, 7 emotions, 4,160 utterances & 10 & 48 kHz \\
\pIIrowrule
\textbf{WAXAL-TTS}\par 2026.02 \cite{r23} & Google Research and its \mbox{partners in Africa} & 15 African-\allowbreak{}language configurations & 25,536 utterances, about 247 h in all & 103 & NR \\
\pIIrowrule
\textbf{Emilia2}\par 2026.11 \cite{r43} & CUHK-\allowbreak{}Shenzhen Amphion & 41 languages & 229,000 h of deduplicated source audio & Not disclosed & Not disclosed \\
\pIIendguard
\end{longtable}\endgroup

\pIITableNote{VCTK is dated by the release of v0.92 on Edinburgh DataShare. The dates of AISHELL-3, WenetSpeech4TTS, Emilia-Large, and HiFiTTS-2 follow the first public release of their papers. The CML-TTS paper appeared at TSD 2022, with the arXiv version released in June 2023. The BibleMMS language count follows the ISO 639-3 codes listed on its data card. CSEMOTIONS was released with the Marco-Voice technical report in August 2025, whose abstract lists 10 hours from ten professional voice actors.}

Figure 5 lists the 19 datasets of this section by release date. Figure 6 shows only the dependencies explicitly documented in the cited sources.

\par\addvspace{5pt}\noindent\begin{minipage}{\linewidth}
\centering
\includegraphics[width=\linewidth,height=.72\textheight,keepaspectratio]{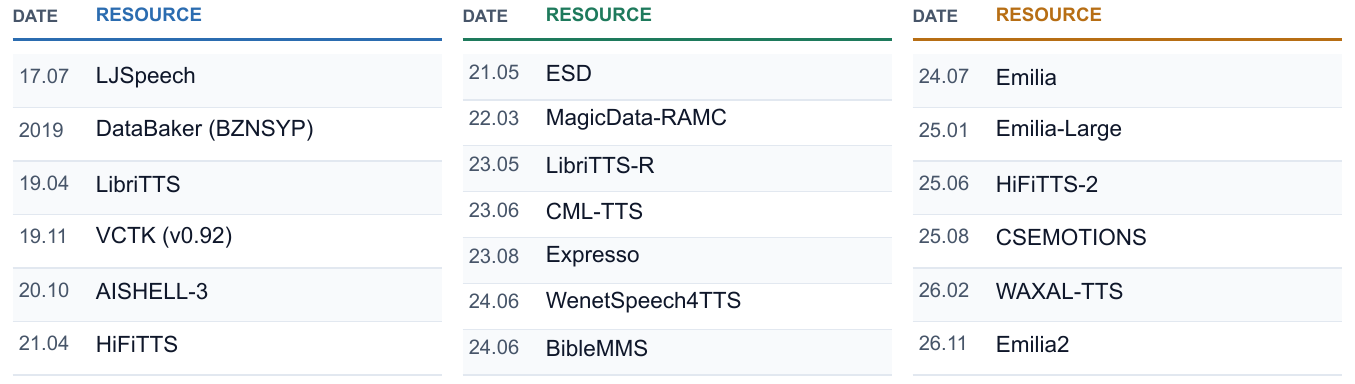}
\captionof*{figure}{\textbf{Figure 5.}\enspace Speech synthesis: release chronology.}
\end{minipage}\par\addvspace{5pt}

\pIILead{The LibriVox ecosystem.} LJSpeech, LibriTTS, HiFiTTS, and HiFiTTS-2 all draw directly or indirectly on LibriVox public-domain audiobooks, which are openly licensed, offer long single-reader recordings, and can be matched with the original book text. The four datasets use this source differently: LJSpeech uses a single reader to obtain a consistent voice. LibriTTS does not reuse LibriSpeech's processed 16 kHz audio and all-caps text but returns to its raw sources. HiFiTTS bypasses the packaged 22.05 kHz audio on the website and fetches 44.1 kHz chapter-level originals. HiFiTTS-2 uses the MLS English subset as an index, re-fetches 48 kHz originals from LibriVox, and reuses the HiFiTTS bandwidth estimator.

\pIILead{In-place upgrade.} LibriTTS-R~\cite{r38} is the only dataset built entirely on an existing TTS dataset: splits, speakers, and texts are identical to LibriTTS, and only the audio is restored. Restoration changes the waveform rather \mbox{than discarding the recording}.

Figure 6 does not connect DataBaker, ESD, VCTK, MagicData-RAMC, Expresso, AISHELL-3, CSEMOTIONS or WAXAL-TTS solely because they used controlled recordings.

\par\addvspace{5pt}\noindent\begin{minipage}{\linewidth}
\centering
\includegraphics[width=\linewidth,height=.72\textheight,keepaspectratio]{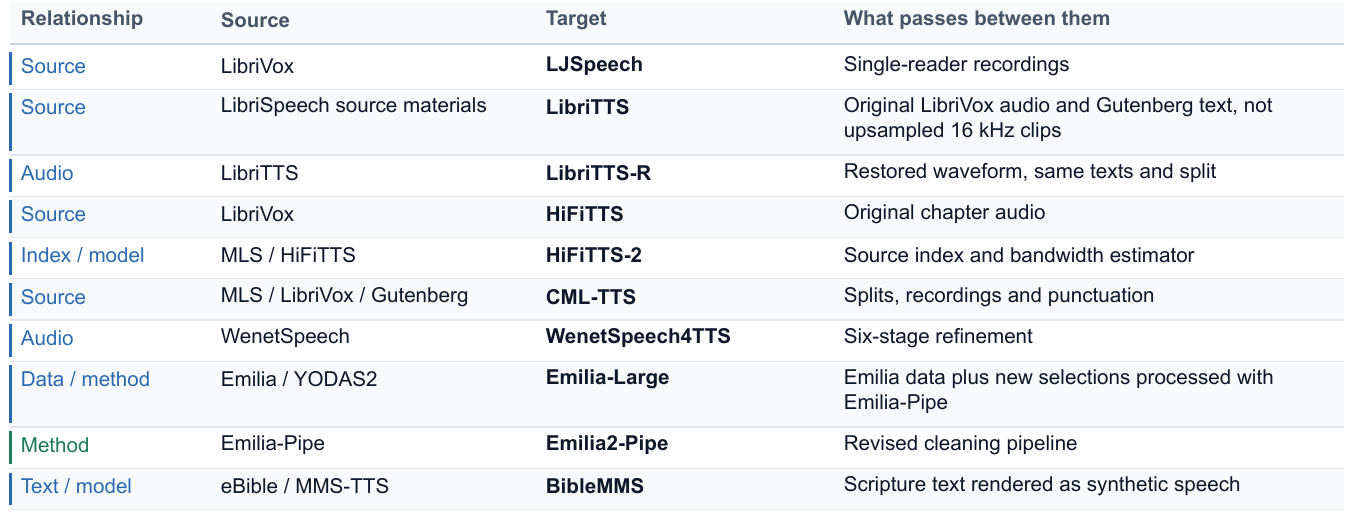}
\captionof*{figure}{\textbf{Figure 6.}\enspace Speech synthesis: source and method relationships.}
\end{minipage}\par\addvspace{5pt}

\pIILead{Adapting ASR corpora for synthesis.} WenetSpeech4TTS resegments WenetSpeech recordings, enhances the speech and transcribes it again. LibriTTS instead returns to the original audiobooks for 24 kHz audio and restores punctuation and casing in the book text. CML-TTS and HiFiTTS-2 use MLS to identify source material and retrieve higher-rate recordings from LibriVox. Sharing an index or a recording does not imply reuse of the released ASR waveform.

\pIILead{Evolution of the Emilia family.} Emilia-Large~\cite{r41} merges all of Emilia and expands it by cleaning YODAS2 with the same Emilia-Pipe. Emilia2~\cite{r43} inherits and upgrades the pipeline (Emilia2-Pipe) and extends the data to long-form speech and multi-party dialogue.

\pIILead{Independently recorded datasets.} DataBaker, ESD~\cite{r36}, VCTK, MagicData-RAMC~\cite{r37}, Expresso~\cite{r39}, AISHELL-3, and WAXAL-TTS~\cite{r23} each designed their own prompts, recruited speakers, and recorded in controlled environments. The literature shows no data or method dependency on other datasets, so no links are drawn.

Across these releases, scale grows from tens of hours to more than 200,000 hours. Web recordings extend coverage beyond studios and audiobooks. Alongside plain transcripts, some collections now annotate prosody, emotion, style instructions or non-verbal vocalizations.

\pIILead{Low-resource and multilingual expansion.} CML-TTS keeps MLS's languages and splits, re-fetches 24 kHz audio from LibriVox, and restores punctuation from Gutenberg originals, turning MLS into a TTS corpus for 7 European languages. BibleMMS~\cite{r40} uses free-licensed scripture from eBible as text and synthesizes 2,000 utterances for each of 371 languages with MMS-TTS, the only fully synthetic dataset in this section. WAXAL-TTS shares its origin with WAXAL-ASR and was recorded by African partner institutions from phonetically balanced scripts for 15 African-language configurations. All three extend TTS data to many and low-resource languages, but represent three different approaches: adapting ASR corpora, model synthesis, and targeted recording.

\FloatBarrier
\subsubsection{S1-S8: the shared pipeline of recorded and mined corpora}\label{sec:1.2.3}

Figure 7 follows a TTS sample through eight stages. Recording a speaker and retrieving an audiobook require different acquisition steps. Both routes must segment the audio, align text and check what was said.

\pIILead{S1. Requirements.} The task determines the language, sampling rate, number of speakers, styles and license. LJSpeech and LibriVox-based corpora draw on public-domain material. AISHELL-3 and VCTK target multi-speaker synthesis and voice cloning. ESD and Expresso target emotional and expressive synthesis.

\pIILead{S2. Data sources.} New recordings and mined audio obtain their reference text differently.
\begin{pIIBranches}
\item \textbf{Record new speech.} DataBaker and VCTK select prompts for initials, finals, tones, diphones and triphones, accounting for domain balance and identifying information. Recruitment controls age, gender and accent coverage. VCTK stores attributes in speaker-info.txt and AISHELL-3 in spk-info.txt. Studios, semi-anechoic chambers and low-reverberation rooms limit channel variation. DataBaker requires an SNR above 35 dB. VCTK uses \mbox{24-bit audio at 96 kHz}.
\item \textbf{Mine existing recordings.} Metadata and signal checks screen LibriVox, ASR or web audio. LibriTTS excludes files below 24 kHz. HiFiTTS rejects effective bandwidth below 13 kHz even if the declared sampling rate is high. Text processing locates the chapter, removes unrelated material, splits sentences and normalizes the text.
\end{pIIBranches}

\begin{figure}[!htbp]
\centering
\includegraphics[width=\linewidth,height=.72\textheight,keepaspectratio]{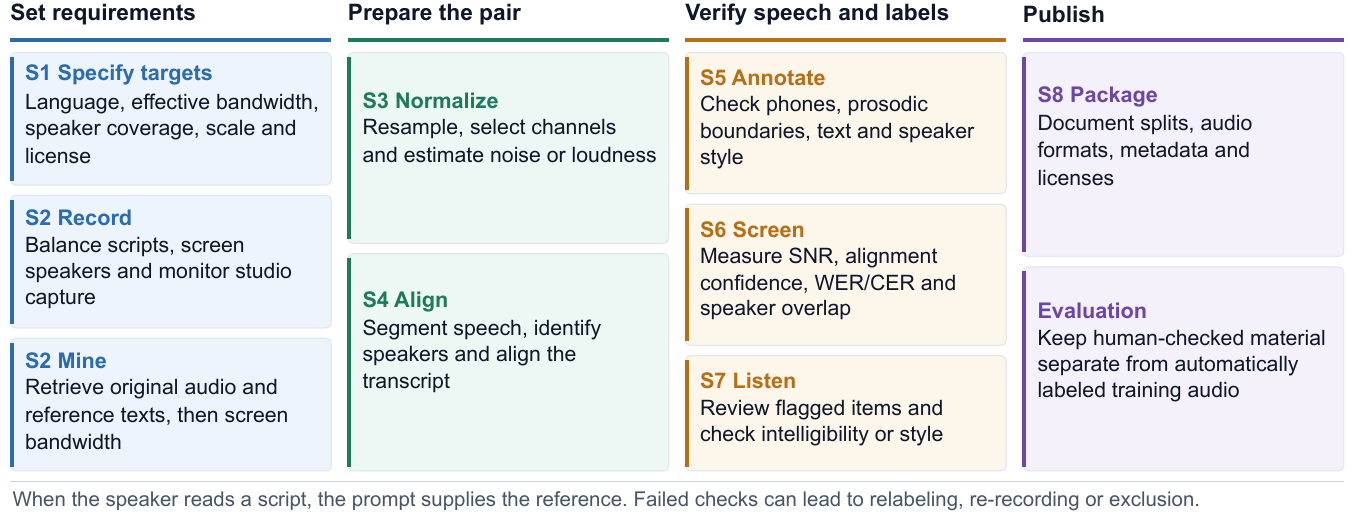}
\caption*{\textbf{Figure 7.}\enspace Speech synthesis: construction workflow.}
\end{figure}

\pIILead{S3. Audio normalization.} The target format fixes the channel count, sampling rate, bit depth and loudness convention, often using lossless mono. Some web recordings are enhanced before conversion. Emilia uses UVR-MDX-NET, while Wenet\allowbreak{}Speech4TTS uses MBTFNet.

\pIILead{S4. Segmentation and alignment.} In mined audio, silence detection or voice activity detection can locate candidate segments. Speaker diarization can identify a change of speaker within a segment, and ASR can supply a transcript. Edit-distance matching can locate a passage in the source text. CTC-Segmentation or the NeMo Forced Aligner can then align the text with the recording.

For scripted recordings, the script already supplies the reference text. The remaining work is to locate segment boundaries and proofread the transcript, usually by hand or with semi-automatic tools.

\pIILead{S5. Annotation.} The transcript should reflect what the speaker actually said. Mandarin corpora often mark tones in pinyin, including tone sandhi and erhua, as well as prosodic boundaries and phone timestamps. Some also record speaker attributes, emotion, speaking style or conversation topics.

\pIILead{S6. Automatic quality filtering.} WADA-SNR and multiband SNR estimate the signal-to-noise ratio. DNSMOS instead estimates perceived speech quality. Alignment confidence can flag uncertain time boundaries, while ASR-derived WER or CER can flag disagreement with the reference text. Other filters identify unusual durations or speaking rates and clips with multiple speakers. Which clips to reject depends on the target recording conditions.

HiFiTTS kept clips with WER = 0. HiFiTTS-2 instead removes severely garbled clips and records WER and CER so that users can select a threshold. WenetSpeech4TTS uses DNSMOS to define quality subsets. A clip can sound clean even when its transcript is wrong.

\pIILead{S7. Manual QC and subjective evaluation.} Native listeners can check transcripts, rate naturalness or judge whether a performance conveys the requested emotion. Some projects use three rounds of review. A failed check can prompt re-recording, exclusion or a return to segmentation and labeling at S4 or S5.

\pIILead{S8. Organization and release.} LJSpeech links audio in wavs/ to entries in metadata.\allowbreak{}csv. Releases specify the train, validation and test partitions, often holding out speakers as well as utterances. A separate license specifies which recordings users may redistribute.

ASR and TTS can share source recordings without sharing the same training pairs. Recovering higher-rate audiobook audio and restoring punctuation, as in CML-TTS, is one route. WenetSpeech4TTS instead revises clip boundaries and transcripts and enhances the sound. In the other direction, synthetic speech can augment ASR training, but performance on generated speech alone does not establish accuracy on real recordings.

Emilia and WenetSpeech4TTS automate much of the work that studio collections perform during recording. Automatic scores complement rather than replace listening.

BibleMMS follows a route different from S1-S8 above: instead of recording, alignment, and manual QC, it synthesizes speech in bulk with existing multilingual TTS models, trading limited audio quality for uniform coverage of hundreds of languages, mainly to support multilingual meta-learning and zero-shot language transfer.

\FloatBarrier
\subsubsection{Speaker control, recording quality and prosody across TTS corpora}\label{sec:1.2.4}

\begingroup\surveyTableType
\setlength{\tabcolsep}{3.4pt}\setlength{\pIIAvailable}{\dimexpr\linewidth-4\tabcolsep\relax}
\setlength{\emergencystretch}{2em}\renewcommand{\arraystretch}{1.10}
\begin{longtable}{@{}>{\RaggedRight\arraybackslash}p{0.15994\pIIAvailable}>{\RaggedRight\arraybackslash}p{0.47003\pIIAvailable}>{\RaggedRight\arraybackslash}p{0.37003\pIIAvailable}@{}}
\pIIcaption{3}{Table 4.}{Speech synthesis: construction choices and trade-offs}\\[3pt]
\toprule\rowcolor{surveytablehead}
{\bfseries \textbf{Dataset / date}} & {\bfseries \textbf{Specific modifications}} & {\bfseries \textbf{Problems addressed}} \\
\midrule\endfirsthead
\pIIcaption{3}{Table 4.}{Speech synthesis: construction choices and trade-offs (continued)}\\[2pt]
\toprule\rowcolor{surveytablehead}
{\bfseries \textbf{Dataset / date}} & {\bfseries \textbf{Specific modifications}} & {\bfseries \textbf{Problems addressed}} \\
\midrule\endhead
\endfoot\bottomrule\endlastfoot
\textbf{LJSpeech}\par 2017.07 \cite{r30}\label{pair-en-4-1-0} & \pIICircled{1} Selects only seven public-\allowbreak{}domain non-fiction books read on LibriVox by a single volunteer, Linda Johnson & \pIICircled{1} Public-domain source books limit text-rights constraints. A single reader reduces variation in voice and accent \\
\pIIPairDivider{0.15994}{pair-en-4-1-0}{pair-en-4-1-1}
\pIICarry{pair-en-4-1-0}{pair-en-4-1-1}{\textbf{LJSpeech}}{(continued)} & \pIICircled{2} Coarsely transcribes segmented clips with ASR, then globally aligns them with the book text by dynamic programming using edit distance to locate each \mbox{clip's source sentence} & \pIICircled{2} Slips, swallowed sounds, and added or skipped words in audiobook reading make e-book text mismatch the audio \\
\pIIPairDivider{0.15994}{pair-en-4-1-1}{pair-en-4-1-2}
\pIICarry{pair-en-4-1-1}{pair-en-4-1-2}{\textbf{LJSpeech}}{(continued)} & \pIICircled{3} Rejects clips when the ASR hypothesis differs too far from the book text & \pIICircled{3} Removes misread, skipped, or incompletely segmented clips to keep training data clean \\
\pIIPairDivider{0.15994}{pair-en-4-1-2}{pair-en-4-1-3}
\pIICarry{pair-en-4-1-2}{pair-en-4-1-3}{\textbf{LJSpeech}}{(continued)} & \pIICircled{4} Limits clip length to 1.11-10.10 s, breaking at phrase boundaries where possible & \pIICircled{4} Avoids memory overflow and alignment difficulty from long audio while \mbox{avoiding truncated words} \\
\pIIPairDivider{0.15994}{pair-en-4-1-3}{pair-en-4-1-4}
\pIICarry{pair-en-4-1-3}{pair-en-4-1-4}{\textbf{LJSpeech}}{(continued)} & \pIICircled{5} metadata.\allowbreak{}csv keeps both raw and normalized transcripts, with numbers, years, and currency expanded \mbox{into English words} & \pIICircled{5} Removes ambiguity between written symbols and pronunciation for end-to-end character-\allowbreak{}to-\allowbreak{}acoustic modeling. Two versions suit different front ends \\
\pIIPairDivider{0.15994}{pair-en-4-1-4}{pair-en-4-1-5}
\pIICarry{pair-en-4-1-4}{pair-en-4-1-5}{\textbf{LJSpeech}}{(continued)} & \pIICircled{6} Deliberately keeps common title abbreviations including Mr. and Dr. for the text front end of training frameworks to handle & \pIICircled{6} Leaves abbreviation ambiguity to a configurable front end and keeps text close \mbox{to the original} \\
\pIIPairDivider{0.15994}{pair-en-4-1-5}{pair-en-4-1-6}
\pIICarry{pair-en-4-1-5}{pair-en-4-1-6}{\textbf{LJSpeech}}{(continued)} & \pIICircled{7} Links the wavs/ directory to a pipe-delimited metadata.csv file & \pIICircled{7} A single metadata file links each waveform to its corresponding text \\
\pIIrowrule
\textbf{DataBaker (BZNSYP)}\par 2019 \cite{r31}\label{pair-en-4-2-0} & \pIICircled{1} Selects sentences from a large text pool to cover initials, finals, syllables, tone combinations, triphones and tone sandhi within a fixed script & \pIICircled{1} Insufficient coverage of Chinese phonetic units and sandhi with a limited \mbox{number of sentences} \\
\pIIPairDivider{0.15994}{pair-en-4-2-0}{pair-en-4-2-1}
\pIICarry{pair-en-4-2-0}{pair-en-4-2-1}{\textbf{DataBaker (BZNSYP)}}{(continued)} & \pIICircled{2} Studio-\allowbreak{}grade recording by a professional announcer with fixed equipment settings, SNR > \mbox{35 dB, 48 kHz/16-bit} & \pIICircled{2} A fixed studio setup reduces variation in background noise and recording level \\
\pIIPairDivider{0.15994}{pair-en-4-2-1}{pair-en-4-2-2}
\pIICarry{pair-en-4-2-1}{pair-en-4-2-2}{\textbf{DataBaker (BZNSYP)}}{(continued)} & \pIICircled{3} Standard-\allowbreak{}length silence padding kept at the start and end of each segmented sentence & \pIICircled{3} Inconsistent sentence boundaries would affect duration modeling \\
\pIIPairDivider{0.15994}{pair-en-4-2-2}{pair-en-4-2-3}
\pIICarry{pair-en-4-2-2}{pair-en-4-2-3}{\textbf{DataBaker (BZNSYP)}}{(continued)} & \pIICircled{4} Strict transcript-speech identity: when a slip does not hurt naturalness, the text is changed to what \mbox{was actually read} & \pIICircled{4} Text-speech misalignment would contaminate acoustic models \\
\pIIPairDivider{0.15994}{pair-en-4-2-3}{pair-en-4-2-4}
\pIICarry{pair-en-4-2-3}{pair-en-4-2-4}{\textbf{DataBaker (BZNSYP)}}{(continued)} & \pIICircled{5} Labels each character with its pinyin and contextual tone, including neutral tone, erhua and tone sandhi in 一 (yī) and 不 (bù) & \pIICircled{5} Polyphonic characters and sandhi make automatic G2P error-prone \\
\pIIPairDivider{0.15994}{pair-en-4-2-4}{pair-en-4-2-5}
\pIICarry{pair-en-4-2-4}{pair-en-4-2-5}{\textbf{DataBaker (BZNSYP)}}{(continued)} & \pIICircled{6} Annotators mark four perceived levels of prosodic boundary, numbered \#1 to \#4 & \pIICircled{6} The boundary labels indicate where a reader pauses or links adjacent phrases \\
\pIIPairDivider{0.15994}{pair-en-4-2-5}{pair-en-4-2-6}
\pIICarry{pair-en-4-2-5}{pair-en-4-2-6}{\textbf{DataBaker (BZNSYP)}}{(continued)} & \pIICircled{7} Forced alignment initializes phone boundaries. Phonetic annotators adjust them in .TextGrid or .interval files & \pIICircled{7} The corrected boundaries supply a duration target for each phone \\
\pIIPairDivider{0.15994}{pair-en-4-2-6}{pair-en-4-2-7}
\pIICarry{pair-en-4-2-6}{pair-en-4-2-7}{\textbf{DataBaker (BZNSYP)}}{(continued)} & \pIICircled{8} Self-checks, cross-checks and spot checks give reported sentence accuracy of at least 98\% and phone-boundary errors on the order of milliseconds & \pIICircled{8} The checks target sentence accuracy and phone-boundary timing before the recordings are used for synthesis \\
\pIIPairDivider{0.15994}{pair-en-4-2-7}{pair-en-4-2-8}
\pIICarry{pair-en-4-2-7}{pair-en-4-2-8}{\textbf{DataBaker (BZNSYP)}}{(continued)} & \pIICircled{9} Delivered with complete metadata such as speaker profile and recording parameters & \pIICircled{9} Speaker profiles and recording parameters remain attached to the audio \\
\pIIrowrule
\textbf{LibriTTS}\par 2019.04 \cite{r26}\label{pair-en-4-3-0} & \pIICircled{1} Returns to LibriVox audio and Gutenberg text rather than using processed LibriSpeech files. Excludes source files below 24 kHz and releases audio at 24 kHz & \pIICircled{1} The released 16 kHz LibriSpeech waveforms cannot supply the higher-frequency content of the original recordings \\
\pIIPairDivider{0.15994}{pair-en-4-3-0}{pair-en-4-3-1}
\pIICarry{pair-en-4-3-0}{pair-en-4-3-1}{\textbf{LibriTTS}}{(continued)} & \pIICircled{2} Segments text by paragraph and sentence with the Google sentence splitter rather than cutting audio at silences, and keeps the positions of neighboring \mbox{sentences as context} & \pIICircled{2} Silence-\allowbreak{}based cutting breaks sentence meaning and prosody and loses context \\
\pIIPairDivider{0.15994}{pair-en-4-3-1}{pair-en-4-3-2}
\pIICarry{pair-en-4-3-1}{pair-en-4-3-2}{\textbf{LibriTTS}}{(continued)} & \pIICircled{3} Text normalization with the WFST-based Kestrel system while fully preserving casing and punctuation & \pIICircled{3} All-caps, punctuation-\allowbreak{}free LibriSpeech text loses information needed \mbox{for prosody modeling} \\
\pIIPairDivider{0.15994}{pair-en-4-3-2}{pair-en-4-3-3}
\pIICarry{pair-en-4-3-2}{pair-en-4-3-3}{\textbf{LibriTTS}}{(continued)} & \pIICircled{4} Recognizes chapter audio with Google Cloud Speech-\allowbreak{}to-\allowbreak{}Text and matches it against the whole book to locate \mbox{the chapter text} & \pIICircled{4} Audio is stored per chapter but text per book, making localization hard \\
\pIIPairDivider{0.15994}{pair-en-4-3-3}{pair-en-4-3-4}
\pIICarry{pair-en-4-3-3}{pair-en-4-3-4}{\textbf{LibriTTS}}{(continued)} & \pIICircled{5} Alignment based on YouTube Auto-sync: a tiny 3-gram LM built only from the chapter's sentences, decoded with a bidirectional LSTM acoustic model. Only sentences with zero edit distance count as aligned & \pIICircled{5} The tiny LM constrains decoding, yielding precise sentence timestamps with \mbox{strict audio-text matching} \\
\pIIPairDivider{0.15994}{pair-en-4-3-4}{pair-en-4-3-5}
\pIICarry{pair-en-4-3-4}{pair-en-4-3-5}{\textbf{LibriTTS}}{(continued)} & \pIICircled{6} Heuristic filtering removes sentences over 71 words and audio with abnormal average word duration & \pIICircled{6} Removes samples with sentence-\allowbreak{}splitting errors or severe audio-text mismatch \\
\pIIPairDivider{0.15994}{pair-en-4-3-5}{pair-en-4-3-6}
\pIICarry{pair-en-4-3-5}{pair-en-4-3-6}{\textbf{LibriTTS}}{(continued)} & \pIICircled{7} Normalizes waveform polarity to a positive DC offset and trims detected silence at the beginning and end & \pIICircled{7} Unifies waveform polarity and \mbox{reduces redundant silence} \\
\pIIPairDivider{0.15994}{pair-en-4-3-6}{pair-en-4-3-7}
\pIICarry{pair-en-4-3-6}{pair-en-4-3-7}{\textbf{LibriTTS}}{(continued)} & \pIICircled{8} WADA-SNR estimation. Samples below 20 dB for the clean subsets or 0 dB for the other subsets are removed & \pIICircled{8} The noise filter removes about 25\% \mbox{of train-\allowbreak{}clean-\allowbreak{}360 alone} \\
\pIIrowrule
\textbf{LibriTTS-R}\par 2023.05 \cite{r38}\label{pair-en-4-4-0} & \pIICircled{1} No new collection or filtering: keeps LibriTTS splits, speakers, and texts unchanged and applies text-guided speech restoration to all 585 h & \pIICircled{1} Noise floor, reverberation, MP3 artifacts, and band limitation of home recordings. Brings quality close to studio level while remaining fully comparable with LibriTTS \\
\pIIPairDivider{0.15994}{pair-en-4-4-0}{pair-en-4-4-1}
\pIICarry{pair-en-4-4-0}{pair-en-4-4-1}{\textbf{LibriTTS-R}}{(continued)} & \pIICircled{2} The restoration model Miipher uses w2v-BERT self-\allowbreak{}supervised features instead of log-mel spectrograms \mbox{as acoustic representation} & \pIICircled{2} Acoustic representations more robust \mbox{to degraded speech} \\
\pIIPairDivider{0.15994}{pair-en-4-4-1}{pair-en-4-4-2}
\pIICarry{pair-en-4-4-1}{pair-en-4-4-2}{\textbf{LibriTTS-R}}{(continued)} & \pIICircled{3} PnG-BERT jointly encodes phonemes and graphemes. Its linguistic features condition the restoration model when acoustic detail is missing & \pIICircled{3} Noise masks phonemes and downsampling loses high-\allowbreak{}frequency phonemes \\
\pIIPairDivider{0.15994}{pair-en-4-4-2}{pair-en-4-4-3}
\pIICarry{pair-en-4-4-2}{pair-en-4-4-3}{\textbf{LibriTTS-R}}{(continued)} & \pIICircled{4} A DF-\allowbreak{}Conformer feature cleaner fuses degraded speech features, text features, and speaker embeddings to \mbox{predict clean features} & \pIICircled{4} Cleaning in feature space reduces artifacts of conventional enhancement \\
\pIIPairDivider{0.15994}{pair-en-4-4-3}{pair-en-4-4-4}
\pIICarry{pair-en-4-4-3}{pair-en-4-4-4}{\textbf{LibriTTS-R}}{(continued)} & \pIICircled{5} The non-\allowbreak{}autoregressive vocoder WaveFit-5 resynthesizes 24 kHz waveforms, performing denoising, dereverberation, and bandwidth extension in one step & \pIICircled{5} One-step reconstruction avoids passing an already restored waveform through \mbox{another enhancement stage} \\
\pIIPairDivider{0.15994}{pair-en-4-4-4}{pair-en-4-4-5}
\pIICarry{pair-en-4-4-4}{pair-en-4-4-5}{\textbf{LibriTTS-R}}{(continued)} & \pIICircled{6} Training pairs: 670 h of multi-\allowbreak{}accent studio speech degraded with real noise at SNRs of 5-30 dB, image-\allowbreak{}method RIRs, and MP3/\allowbreak{}Vorbis/\allowbreak{}OPUS/\allowbreak{}AMR-\allowbreak{}WB codec artifacts, giving 2,680 h of degraded-clean pairs & \pIICircled{6} Makes the restoration model cover \mbox{diverse real-world degradations} \\
\pIIPairDivider{0.15994}{pair-en-4-4-5}{pair-en-4-4-6}
\pIICarry{pair-en-4-4-5}{pair-en-4-4-6}{\textbf{LibriTTS-R}}{(continued)} & \pIICircled{7} Two-stage training: the cleaner and vocoder are pretrained separately, then the vocoder is fine-tuned on the cleaner's predicted features & \pIICircled{7} Removes synthesis artifacts caused \mbox{by feature-\allowbreak{}prediction errors} \\
\pIIPairDivider{0.15994}{pair-en-4-4-6}{pair-en-4-4-7}
\pIICarry{pair-en-4-4-6}{pair-en-4-4-7}{\textbf{LibriTTS-R}}{(continued)} & \pIICircled{8} At inference, clips shorter than 2 s are repeated before speaker embedding. Features are extracted at a temporary 16 kHz for w2v-BERT and resynthesized at 24 kHz & \pIICircled{8} Repeating short clips supports speaker embedding at inference, and the input rate matches w2v-BERT's 16 kHz features. The study reports better naturalness with the full Train-960 set after restoring train-other-500 \\
\pIIrowrule
\textbf{HiFiTTS}\par 2021.04 \cite{r34}\label{pair-en-4-5-0} & \pIICircled{1} Uses Libri-Light tools and the LibriVox API to select readers with more than 50 h of audio and valid reference text. The first pass retains 250 readers & \pIICircled{1} Keeps readers with traceable source text and at least 17 h of retained audio per speaker \\
\pIIPairDivider{0.15994}{pair-en-4-5-0}{pair-en-4-5-1}
\pIICarry{pair-en-4-5-0}{pair-en-4-5-1}{\textbf{HiFiTTS}}{(continued)} & \pIICircled{2} Bypasses the 22.05 kHz whole-book ZIP packages and downloads 44.1 kHz chapter-\allowbreak{}level MP3 originals & \pIICircled{2} Obtains true high-rate audio for \mbox{44.1 kHz high-\allowbreak{}fidelity TTS} \\
\pIIPairDivider{0.15994}{pair-en-4-5-1}{pair-en-4-5-2}
\pIICarry{pair-en-4-5-1}{pair-en-4-5-2}{\textbf{HiFiTTS}}{(continued)} & \pIICircled{3} Bandwidth estimation: the mean power spectrum of the first 30 s locates the highest frequency within -50 dB of the peak. Only audio with effective bandwidth \ensuremath{\geq} \mbox{13 kHz is kept} & \pIICircled{3} Removes pseudo-\allowbreak{}high-\allowbreak{}rate recordings upsampled from low-rate sources \\
\pIIPairDivider{0.15994}{pair-en-4-5-2}{pair-en-4-5-3}
\pIICarry{pair-en-4-5-2}{pair-en-4-5-3}{\textbf{HiFiTTS}}{(continued)} & \pIICircled{4} Uses energy VAD to separate speech from noise and estimates SNR in 4 bands. Requires at least 32 dB in the core band from 300 Hz to 4 kHz. Spectral checks and listening yield 10 speakers. Books need at least 40 dB for the clean tier and 32 dB for the other tier & \pIICircled{4} Selects and grades the best-\allowbreak{}quality speakers, avoiding noise contamination \\
\pIIPairDivider{0.15994}{pair-en-4-5-3}{pair-en-4-5-4}
\pIICarry{pair-en-4-5-3}{pair-en-4-5-4}{\textbf{HiFiTTS}}{(continued)} & \pIICircled{5} OCR for PDF text. QuartzNet coarse transcripts plus chapter titles split the book text into chapters. Footnotes in brackets/\allowbreak{}braces are removed. NeMo text normalization & \pIICircled{5} Inconsistent text formats, difficult chapter localization, and interference \mbox{from non-read annotations} \\
\pIIPairDivider{0.15994}{pair-en-4-5-4}{pair-en-4-5-5}
\pIICarry{pair-en-4-5-4}{pair-en-4-5-5}{\textbf{HiFiTTS}}{(continued)} & \pIICircled{6} Sentence splitting at final punctuation. Sentences over 60 characters are further split at semicolons, dashes, and colons, keeping segments within 20 s & \pIICircled{6} Controls segment length while \mbox{preserving whole-\allowbreak{}sentence prosody} \\
\pIIPairDivider{0.15994}{pair-en-4-5-5}{pair-en-4-5-6}
\pIICarry{pair-en-4-5-5}{pair-en-4-5-6}{\textbf{HiFiTTS}}{(continued)} & \pIICircled{7} Removes the first 3 s of each recording to exclude the reader introduction and copyright notice & \pIICircled{7} Prevents misalignment caused by intro content absent from the book \mbox{and repeated vocabulary} \\
\pIIPairDivider{0.15994}{pair-en-4-5-6}{pair-en-4-5-7}
\pIICarry{pair-en-4-5-6}{pair-en-4-5-7}{\textbf{HiFiTTS}}{(continued)} & \pIICircled{8} Downsamples to 16 kHz, extracts character-\allowbreak{}level log-\allowbreak{}probabilities with QuartzNet, and backtracks timestamps with CTC-\allowbreak{}Segmentation. Segments with alignment confidence below -2 are removed & \pIICircled{8} Locates each text segment precisely in long audio and removes skipped, misread, \mbox{or repeated passages} \\
\pIIPairDivider{0.15994}{pair-en-4-5-7}{pair-en-4-5-8}
\pIICarry{pair-en-4-5-7}{pair-en-4-5-8}{\textbf{HiFiTTS}}{(continued)} & \pIICircled{9} Decodes with QuartzNet and Citrinet without a language model. Retains only utterances with \mbox{WER exactly 0} & \pIICircled{9} Removes subtle audio-text deviations caused by book-\allowbreak{}edition differences and readers' on-the-fly changes \\
\pIIrowrule
\textbf{HiFiTTS-2}\par 2025.06 \cite{r29}\label{pair-en-4-6-0} & \pIICircled{1} Rebuilds an automated pipeline using the MLS English subset (44.7k h) as the index & \pIICircled{1} Quickly scales to about 5,000 speakers from an existing aligned corpus, meeting zero-shot TTS's need for speaker diversity \\
\pIIPairDivider{0.15994}{pair-en-4-6-0}{pair-en-4-6-1}
\pIICarry{pair-en-4-6-0}{pair-en-4-6-1}{\textbf{HiFiTTS-2}}{(continued)} & \pIICircled{2} Dual-track restoration of punctuation and casing: book text is stripped of punctuation and casing and substring-\allowbreak{}matched to MLS transcripts, replacing them with the original text when matched (\textasciitilde{}87\%). The remaining \textasciitilde{}13\% are predicted by NeMo DistilBERT. HTML tags are then removed and NeMo normalization applied & \pIICircled{2} MLS transcripts lack punctuation and casing, hindering prosody modeling \\
\pIIPairDivider{0.15994}{pair-en-4-6-1}{pair-en-4-6-2}
\pIICarry{pair-en-4-6-1}{pair-en-4-6-2}{\textbf{HiFiTTS-2}}{(continued)} & \pIICircled{3} Instead of MLS's 16 kHz audio, re-fetches 48 kHz originals via the LibriVox API, resamples to 44.1 kHz, \mbox{and stores FLAC} & \pIICircled{3} MLS audio compressed to 16 kHz cannot train high-\allowbreak{}resolution vocoders \\
\pIIPairDivider{0.15994}{pair-en-4-6-2}{pair-en-4-6-3}
\pIICarry{pair-en-4-6-2}{pair-en-4-6-3}{\textbf{HiFiTTS-2}}{(continued)} & \pIICircled{4} Trims leading/\allowbreak{}trailing silence with a 50 dB energy threshold, keeping at most 0.5 s at each end & \pIICircled{4} Removes redundant silence while keeping natural onsets and offsets \\
\pIIPairDivider{0.15994}{pair-en-4-6-3}{pair-en-4-6-4}
\pIICarry{pair-en-4-6-3}{pair-en-4-6-4}{\textbf{HiFiTTS-2}}{(continued)} & \pIICircled{5} Reuses the original bandwidth estimator to tag each book, forming 22.05 kHz (bandwidth \ensuremath{\geq} 11 kHz, 36.7k h) and 44.1 kHz (\ensuremath{\geq} 13 kHz, 31.7k h) subsets & \pIICircled{5} Removes pseudo-\allowbreak{}high-\allowbreak{}frequency audio from devices at 24 kHz or below, avoiding mixed bandwidth that would disrupt high-\allowbreak{}resolution vocoder training \\
\pIIPairDivider{0.15994}{pair-en-4-6-4}{pair-en-4-6-5}
\pIICarry{pair-en-4-6-4}{pair-en-4-6-5}{\textbf{HiFiTTS-2}}{(continued)} & \pIICircled{6} NeMo Forced Aligner + Parakeet-\allowbreak{}TDT-\allowbreak{}CTC provide word and punctuation timestamps. Natural pauses \ensuremath{\geq} 0.08 s after non-\allowbreak{}abbreviation periods are found and the audio re-cut at the pause midpoint (choosing the longest pause when several exist) & \pIICircled{6} MLS segments all fall in 10-20 s and lack short sentences, biasing durations for short-text inference. The new distribution \mbox{is roughly bell-shaped} \\
\pIIPairDivider{0.15994}{pair-en-4-6-5}{pair-en-4-6-6}
\pIICarry{pair-en-4-6-5}{pair-en-4-6-6}{\textbf{HiFiTTS-2}}{(continued)} & \pIICircled{7} Drops hard SNR thresholds, removing only clips with CER \ensuremath{\geq} 100\%. WER/CER of other samples are stored as metadata for downstream thresholds & \pIICircled{7} Avoids losing scale and acoustic diversity to strict thresholds, preserving the model's ability to adapt to acoustic conditions through in-context learning while letting downstream users filter as needed (e.g., Koel-TTS further removes samples with CER > 3\%) \\
\pIIPairDivider{0.15994}{pair-en-4-6-6}{pair-en-4-6-7}
\pIICarry{pair-en-4-6-6}{pair-en-4-6-7}{\textbf{HiFiTTS-2}}{(continued)} & \pIICircled{8} The Sortformer diarization model counts speakers per segment and records it in metadata (about 104.4 h of multi-\allowbreak{}speaker segments detected) & \pIICircled{8} Some audiobooks are read by multiple narrators in character. Single-\allowbreak{}speaker voice cloning can filter them with one flag \\
\pIIrowrule
\textbf{ESD}\par 2021.05 \cite{r36}\label{pair-en-4-7-0} & \pIICircled{1} \textbf{Parallel design}: 350 sentences per language, each read by the same speaker in 5 emotions & \pIICircled{1} To compare emotional delivery, the same words must be available in more \mbox{than one performance} \\
\pIIPairDivider{0.15994}{pair-en-4-7-0}{pair-en-4-7-1}
\pIICarry{pair-en-4-7-0}{pair-en-4-7-1}{\textbf{ESD}}{(continued)} & \pIICircled{2} Texts balance phonetic coverage and sentence types, including statements, questions and exclamations, while remaining semantically neutral & \pIICircled{2} Prevents the text's own emotional tendency from interfering, so one sentence can plausibly express several emotions with natural changes in intonation, stress, and rate \\
\pIIPairDivider{0.15994}{pair-en-4-7-1}{pair-en-4-7-2}
\pIICarry{pair-en-4-7-1}{pair-en-4-7-2}{\textbf{ESD}}{(continued)} & \pIICircled{3} \textbf{Bilingual, gender-\allowbreak{}balanced recruitment}: 10 native Mandarin speakers and 10 native English speakers, with 5 men and 5 women in each group & \pIICircled{3} Supports multi-\allowbreak{}speaker, cross-\allowbreak{}lingual emotional synthesis and conversion \\
\pIIPairDivider{0.15994}{pair-en-4-7-2}{pair-en-4-7-3}
\pIICarry{pair-en-4-7-2}{pair-en-4-7-3}{\textbf{ESD}}{(continued)} & \pIICircled{4} \textbf{Five discrete emotions}: neutral, happy, angry, \mbox{sad, and surprise} & \pIICircled{4} Provides clear, comparable emotion labels \\
\noalign{\penalty-10000}
\pIIPairDivider{0.15994}{pair-en-4-7-3}{pair-en-4-7-4}
\pIICarry{pair-en-4-7-3}{pair-en-4-7-4}{\textbf{ESD}}{(continued)} & \pIICircled{5} Recording in batches by emotion, with speakers guided into the target emotion beforehand & \pIICircled{5} Prevents ``emotional fatigue'' and performance distortion from frequent switching \\
\pIIPairDivider{0.15994}{pair-en-4-7-4}{pair-en-4-7-5}
\pIICarry{pair-en-4-7-4}{pair-en-4-7-5}{\textbf{ESD}}{(continued)} & \pIICircled{6} Native-\allowbreak{}speaker researchers monitor in real time and request re-\allowbreak{}recording when expression is inadequate & \pIICircled{6} Listeners can request a new take if the actor's delivery does not convey \mbox{the intended emotion} \\
\pIIPairDivider{0.15994}{pair-en-4-7-5}{pair-en-4-7-6}
\pIICarry{pair-en-4-7-5}{pair-en-4-7-6}{\textbf{ESD}}{(continued)} & \pIICircled{7} Subjective tests of emotion recognition rate and MOS combined with objective statistics of F0, energy, duration, and spectral envelope to verify emotional separability & \pIICircled{7} Confirms label reliability at both perceptual and physical-\allowbreak{}acoustic levels \\
\pIIPairDivider{0.15994}{pair-en-4-7-6}{pair-en-4-7-7}
\pIICarry{pair-en-4-7-6}{pair-en-4-7-7}{\textbf{ESD}}{(continued)} & \pIICircled{8} Uniform 300/20/30 train/\allowbreak{}validation/\allowbreak{}test split \mbox{with Cycle\allowbreak{}GAN/\allowbreak{}Star\allowbreak{}GAN/\allowbreak{}Seq2Seq-\allowbreak{}EVC baselines} & \pIICircled{8} The published splits and baselines give systems the same evaluation conditions \\
\pIIrowrule
\textbf{VCTK}\par 2019.11, v0.92 \cite{r32}\label{pair-en-4-8-0} & \pIICircled{1} 110 native English speakers covering 11 major accents, with gender, age, accent, and region \mbox{recorded in speaker-\allowbreak{}info.\allowbreak{}txt} & \pIICircled{1} Rich timbre and accent diversity for multi-\allowbreak{}speaker modeling and voice cloning \\
\pIIPairDivider{0.15994}{pair-en-4-8-0}{pair-en-4-8-1}
\pIICarry{pair-en-4-8-0}{pair-en-4-8-1}{\textbf{VCTK}}{(continued)} & \pIICircled{2} Every speaker reads the Rainbow Passage and ``Please Call Stella'' as fixed diagnostic texts & \pIICircled{2} Pronunciation and accent references comparable across speakers \\
\pIIPairDivider{0.15994}{pair-en-4-8-1}{pair-en-4-8-2}
\pIICarry{pair-en-4-8-1}{pair-en-4-8-2}{\textbf{VCTK}}{(continued)} & \pIICircled{3} News text from newspapers such as The Herald. Each speaker's remaining quota is selected greedily to maximize diphone and triphone coverage & \pIICircled{3} Greedy sentence selection broadens diphone coverage within the quota of about 400 sentences per speaker \\
\pIIPairDivider{0.15994}{pair-en-4-8-2}{pair-en-4-8-3}
\pIICarry{pair-en-4-8-2}{pair-en-4-8-3}{\textbf{VCTK}}{(continued)} & \pIICircled{4} Recording in a semi-\allowbreak{}anechoic chamber to minimize noise and reverberation & \pIICircled{4} Extremely clean acoustic conditions \\
\pIIPairDivider{0.15994}{pair-en-4-8-3}{pair-en-4-8-4}
\pIICarry{pair-en-4-8-3}{pair-en-4-8-4}{\textbf{VCTK}}{(continued)} & \pIICircled{5} Records both channels simultaneously with an omnidirectional DPA 4035 and a cardioid Sennheiser MKH 800. The lossless multitrack files use 96 kHz/24-bit audio & \pIICircled{5} Parallel references with different pickup characteristics and a synchronized backup \\
\pIIPairDivider{0.15994}{pair-en-4-8-4}{pair-en-4-8-5}
\pIICarry{pair-en-4-8-4}{pair-en-4-8-5}{\textbf{VCTK}}{(continued)} & \pIICircled{6} Manual sentence-\allowbreak{}by-\allowbreak{}sentence listening, endpoint detection, and segmentation, removing misreadings, hesitations, and noisy clips & \pIICircled{6} Strict audio-text alignment \\
\pIIPairDivider{0.15994}{pair-en-4-8-5}{pair-en-4-8-6}
\pIICarry{pair-en-4-8-5}{pair-en-4-8-6}{\textbf{VCTK}}{(continued)} & \pIICircled{7} Released at 48 kHz/16-bit, in FLAC from v0.92 onward, organized by speaker and microphone & \pIICircled{7} Balances audio quality \mbox{and distribution size} \\
\pIIrowrule
\textbf{Magic\allowbreak{}Data-\allowbreak{}RAMC}\par 2022.03 \cite{r37}\label{pair-en-4-9-0} & \pIICircled{1} Collects spontaneous long conversations rather than reading or Q\&A: 15 major topics. Participants choose one and talk freely, 351 conversations averaging \mbox{about 30.8 minutes} & \pIICircled{1} Read corpora are stiff and lack real social scenarios and long-range coherence \\
\pIIPairDivider{0.15994}{pair-en-4-9-0}{pair-en-4-9-1}
\pIICarry{pair-en-4-9-0}{pair-en-4-9-1}{\textbf{Magic\allowbreak{}Data-\allowbreak{}RAMC}}{(continued)} & \pIICircled{2} 663 native Mandarin speakers with roughly balanced northern and southern groups of 334 and 329 speakers respectively, each joining at most 3 sessions & \pIICircled{2} Improves acoustic and accent diversity and prevents a few speakers from dominating \\
\pIIPairDivider{0.15994}{pair-en-4-9-1}{pair-en-4-9-2}
\pIICarry{pair-en-4-9-1}{pair-en-4-9-2}{\textbf{Magic\allowbreak{}Data-\allowbreak{}RAMC}}{(continued)} & \pIICircled{3} Recording in small rooms < 20 m\textsuperscript{2} with RT60 below 0.4 s and noise floor < 40 dBA & \pIICircled{3} Limits room reverberation and background noise during recording \\
\pIIPairDivider{0.15994}{pair-en-4-9-2}{pair-en-4-9-3}
\pIICarry{pair-en-4-9-2}{pair-en-4-9-3}{\textbf{Magic\allowbreak{}Data-\allowbreak{}RAMC}}{(continued)} & \pIICircled{4} Recorded on mainstream phones with an in-house app, Android:iOS about 1:1, 16 kHz/16-bit & \pIICircled{4} Telephone dialogue data such as HKUST are only 8 kHz with degraded quality. Keeps real mobile-\allowbreak{}channel characteristics \\
\pIIPairDivider{0.15994}{pair-en-4-9-3}{pair-en-4-9-4}
\pIICarry{pair-en-4-9-3}{pair-en-4-9-4}{\textbf{Magic\allowbreak{}Data-\allowbreak{}RAMC}}{(continued)} & \pIICircled{5} Fully manual millisecond-\allowbreak{}level speech start/end timestamps and unique speaker IDs across 219,325 segments & \pIICircled{5} Provides precise turn boundaries for speaker diarization and related tasks \\
\pIIPairDivider{0.15994}{pair-en-4-9-4}{pair-en-4-9-5}
\pIICarry{pair-en-4-9-4}{pair-en-4-9-5}{\textbf{Magic\allowbreak{}Data-\allowbreak{}RAMC}}{(continued)} & \pIICircled{6} Faithful transcription of hesitations, repetitions, incomplete words, and meaningless syllables & \pIICircled{6} Retains real spoken phenomena \\
\pIIPairDivider{0.15994}{pair-en-4-9-5}{pair-en-4-9-6}
\pIICarry{pair-en-4-9-5}{pair-en-4-9-6}{\textbf{Magic\allowbreak{}Data-\allowbreak{}RAMC}}{(continued)} & \pIICircled{7} Special symbols mark laughter, music, environmental noise, and other non-speech events & \pIICircled{7} Marks laughter, music and other nonspeech sounds separately from the words spoken \\
\pIIPairDivider{0.15994}{pair-en-4-9-6}{pair-en-4-9-7}
\pIICarry{pair-en-4-9-6}{pair-en-4-9-7}{\textbf{Magic\allowbreak{}Data-\allowbreak{}RAMC}}{(continued)} & \pIICircled{8} Topic labels and demographic metadata including gender and birthplace & \pIICircled{8} Supports analysis and modeling conditioned on topic, accent, etc. \\
\pIIPairDivider{0.15994}{pair-en-4-9-7}{pair-en-4-9-8}
\pIICarry{pair-en-4-9-7}{pair-en-4-9-8}{\textbf{Magic\allowbreak{}Data-\allowbreak{}RAMC}}{(continued)} & \pIICircled{9} The train, development and test sets contain 289, 19 and 43 conversations. Gender and region proportions roughly match the full corpus & \pIICircled{9} The unit of partition is a conversation. The paper lists 556, 38 and 86 speakers in the three sets, not \mbox{three disjoint groups of speakers} \\
\pIIrowrule
\textbf{Expresso}\par 2023.08 \cite{r39}\label{pair-en-4-10-0} & \pIICircled{1} Includes 26 expressive styles spanning basic emotions, whisper, enunciated speech, narration, speech to children or animals, nonverbal sounds and singing & \pIICircled{1} Style coverage richer than basic emotions and closer to applications \\
\pIIPairDivider{0.15994}{pair-en-4-10-0}{pair-en-4-10-1}
\pIICarry{pair-en-4-10-0}{pair-en-4-10-1}{\textbf{Expresso}}{(continued)} & \pIICircled{2} \textbf{Parallel reading}: 7 core styles perform the same prompts, each with documentation of performance bounds and reference videos & \pIICircled{2} Text-\allowbreak{}aligned parallel style contrasts. Actors struggle to perform when semantics conflict with the target emotion \\
\pIIPairDivider{0.15994}{pair-en-4-10-1}{pair-en-4-10-2}
\pIICarry{pair-en-4-10-1}{pair-en-4-10-2}{\textbf{Expresso}}{(continued)} & \pIICircled{3} \textbf{Contrastive-\allowbreak{}emphasis subset}: \textit{word} marks stress in the script. Each sentence is read 2-4 times with stress \mbox{on different words} & \pIICircled{3} Supports training models to control \mbox{local prosodic focus} \\
\pIIPairDivider{0.15994}{pair-en-4-10-2}{pair-en-4-10-3}
\pIICarry{pair-en-4-10-2}{pair-en-4-10-3}{\textbf{Expresso}}{(continued)} & \pIICircled{4} \textbf{Long-form text}: each actor reads one news article in the default style and one long narrative in a narrative style, approximately 100 sentences & \pIICircled{4} Captures long-range discourse prosody \\
\pIIPairDivider{0.15994}{pair-en-4-10-3}{pair-en-4-10-4}
\pIICarry{pair-en-4-10-3}{pair-en-4-10-4}{\textbf{Expresso}}{(continued)} & \pIICircled{5} Text from Wikipedia and custom data simulating voice-\allowbreak{}assistant interaction, manually proofread and stripped of PII, with deliberate ratios of statements, questions, exclamations, and jokes. Apart from a few shared short sentences, each actor has a separate script & \pIICircled{5} Varies sentence form and vocabulary across scripts while removing \mbox{personally identifying text} \\
\pIIPairDivider{0.15994}{pair-en-4-10-4}{pair-en-4-10-5}
\pIICarry{pair-en-4-10-4}{pair-en-4-10-5}{\textbf{Expresso}}{(continued)} & \pIICircled{6} \textbf{Improvised scenario dialogues} account for about 72\%. Fictional scenes and role prompts cover common voice-\allowbreak{}assistant tasks and emotional conflicts & \pIICircled{6} Traditional emotional speech corpora are read from scripts and lack realism \\
\pIIPairDivider{0.15994}{pair-en-4-10-5}{pair-en-4-10-6}
\pIICarry{pair-en-4-10-5}{pair-en-4-10-6}{\textbf{Expresso}}{(continued)} & \pIICircled{7} Dialogues recorded in stereo with one actor per channel. The two actors sit in separate booths and see each other \mbox{via live video} & \pIICircled{7} Avoids crosstalk and keeps independent channel quality while preserving natural face-\allowbreak{}to-\allowbreak{}face reactions, fully capturing barge-in, overlap, and turn-taking \\
\pIIPairDivider{0.15994}{pair-en-4-10-6}{pair-en-4-10-7}
\pIICarry{pair-en-4-10-6}{pair-en-4-10-7}{\textbf{Expresso}}{(continued)} & \pIICircled{8} Director interventions are cut. Dialogues are segmented into 15-s chunks. Validation and test sets take about 60 s per speaker-style pair & \pIICircled{8} Preserves successive dialogue turns within the model's training window and balances representation across the evaluation subsets \\
\pIIPairDivider{0.15994}{pair-en-4-10-7}{pair-en-4-10-8}
\pIICarry{pair-en-4-10-7}{pair-en-4-10-8}{\textbf{Expresso}}{(continued)} & \pIICircled{9} Recorded at 48 kHz/24-bit. Copyrighted songs removed afterwards, releasing only about 4 minutes \mbox{of public-\allowbreak{}domain singing} & \pIICircled{9} The singing subset excludes copyrighted songs rather than treating all studio \mbox{audio as redistributable} \\
\pIIrowrule
\textbf{AISHELL-3}\par 2020.10 \cite{r33}\label{pair-en-4-11-0} & \pIICircled{1} Uses de-identified text from smart-home commands, news, geographic names and digit strings & \pIICircled{1} The script draws on digits, geographic names and commands, so the reader encounters different pronunciation contexts \\
\pIIPairDivider{0.15994}{pair-en-4-11-0}{pair-en-4-11-1}
\pIICarry{pair-en-4-11-0}{pair-en-4-11-1}{\textbf{AISHELL-3}}{(continued)} & \pIICircled{2} Splits scripts at punctuation and retains only Chinese characters, excluding English text, special symbols and unnormalized Arabic numerals & \pIICircled{2} Reduces interference of non-\allowbreak{}standard symbols with acoustic modeling \\
\pIIPairDivider{0.15994}{pair-en-4-11-1}{pair-en-4-11-2}
\pIICarry{pair-en-4-11-1}{pair-en-4-11-2}{\textbf{AISHELL-3}}{(continued)} & \pIICircled{3} 218 non-\allowbreak{}professional native Mandarin speakers covering age groups A-D and northern/\allowbreak{}southern accents, with attributes in spk-\allowbreak{}info.\allowbreak{}txt & \pIICircled{3} Supports Mandarin synthesis with diverse voices and regional accents \\
\pIIPairDivider{0.15994}{pair-en-4-11-2}{pair-en-4-11-3}
\pIICarry{pair-en-4-11-2}{pair-en-4-11-3}{\textbf{AISHELL-3}}{(continued)} & \pIICircled{4} High-\allowbreak{}fidelity 44.1 kHz/16-bit recording with \mbox{neutral, steady reading} & \pIICircled{4} The recording retains high-frequency content for vocoder training while keeping the reader's delivery steady \\
\pIIPairDivider{0.15994}{pair-en-4-11-3}{pair-en-4-11-4}
\pIICarry{pair-en-4-11-3}{pair-en-4-11-4}{\textbf{AISHELL-3}}{(continued)} & \pIICircled{5} Provides characters and pinyin with tone marks 1-5. Reviewers correct pinyin against the actual reading, including sandhi, erhua and occasional misreadings & \pIICircled{5} Polyphones, sandhi, and erhua make automatic G2P error-prone \\
\pIIPairDivider{0.15994}{pair-en-4-11-4}{pair-en-4-11-5}
\pIICarry{pair-en-4-11-4}{pair-en-4-11-5}{\textbf{AISHELL-3}}{(continued)} & \pIICircled{6} Prosodic word and phrase boundaries annotated, matching the RNN/LSTM prosody predictor in the baseline & \pIICircled{6} Phone-only input yields flat intonation \\
\pIIPairDivider{0.15994}{pair-en-4-11-5}{pair-en-4-11-6}
\pIICarry{pair-en-4-11-5}{pair-en-4-11-6}{\textbf{AISHELL-3}}{(continued)} & \pIICircled{7} Multiple rounds of manual listening and alignment checks, with transcript accuracy > 98\% & \pIICircled{7} Listening and alignment checks identify mismatches between the recording \mbox{and its transcript} \\
\pIIPairDivider{0.15994}{pair-en-4-11-6}{pair-en-4-11-7}
\pIICarry{pair-en-4-11-6}{pair-en-4-11-7}{\textbf{AISHELL-3}}{(continued)} & \pIICircled{8} Fully speaker-\allowbreak{}disjoint training with 174 speakers and test with 44 speakers sets & \pIICircled{8} Specifically evaluates cross-\allowbreak{}speaker generalization and zero-shot cloning \mbox{of multi-\allowbreak{}speaker TTS} \\
\pIIrowrule
\textbf{Wenet\allowbreak{}Speech4TTS}\par 2024.06 \cite{r28}\label{pair-en-4-12-0} & \pIICircled{1} Merging adjacent segments: if the gap is < 0.55 s and the cosine similarity of Resemblyzer speaker embeddings after enhancement is > 0.65, segments are merged iteratively up to 20 s & \pIICircled{1} OCR captions often split WenetSpeech into fragments shorter than a sentence. Merging retains pauses between sentences, raising the total duration to 12,800 h \\
\pIIPairDivider{0.15994}{pair-en-4-12-0}{pair-en-4-12-1}
\pIICarry{pair-en-4-12-0}{pair-en-4-12-1}{\textbf{Wenet\allowbreak{}Speech4TTS}}{(continued)} & \pIICircled{2} Boundary extension: start and end points are extended outward by up to 0.5 s without crossing the midpoint of the gap to neighboring segments & \pIICircled{2} A boundary buffer can recover the start or end of a sentence without including speech from an adjacent segment \\
\pIIPairDivider{0.15994}{pair-en-4-12-1}{pair-en-4-12-2}
\pIICarry{pair-en-4-12-1}{pair-en-4-12-2}{\textbf{Wenet\allowbreak{}Speech4TTS}}{(continued)} & \pIICircled{3} Re-cutting from the original long audio with the new timestamps, then speech enhancement with MBTFNet & \pIICircled{3} Removes background noise, music, and distortion from YouTube and podcast recordings and clears interference for later speaker, scoring, and recognition steps \\
\pIIPairDivider{0.15994}{pair-en-4-12-2}{pair-en-4-12-3}
\pIICarry{pair-en-4-12-2}{pair-en-4-12-3}{\textbf{Wenet\allowbreak{}Speech4TTS}}{(continued)} & \pIICircled{4} Fine-tunes ResNet293 on enhanced audio. Spectral clustering uses embeddings from 1.5-s windows with 0.75-s hops. Clusters merge above 0.75 centroid similarity, and the farthest 10\% of embeddings are outliers. A segment is flagged as multi-speaker if its embeddings span clusters or if more than half are outliers & \pIICircled{4} Speaker clustering targets changes of speaker. Adapting the embedding model to enhanced audio accounts for the \mbox{effect of denoising} \\
\pIIPairDivider{0.15994}{pair-en-4-12-3}{pair-en-4-12-4}
\pIICarry{pair-en-4-12-3}{pair-en-4-12-4}{\textbf{Wenet\allowbreak{}Speech4TTS}}{(continued)} & \pIICircled{5} Re-\allowbreak{}recognition with Paraformer-\allowbreak{}large, using posterior probability as transcript confidence & \pIICircled{5} OCR captions may omit repetitions. ASR also makes errors on speech from podcasts \\
\pIIPairDivider{0.15994}{pair-en-4-12-4}{pair-en-4-12-5}
\pIICarry{pair-en-4-12-4}{pair-en-4-12-5}{\textbf{Wenet\allowbreak{}Speech4TTS}}{(continued)} & \pIICircled{6} Removes multi-\allowbreak{}speaker segments and those with confidence < 0.7 & \pIICircled{6} Rejects suspected speaker changes and low-confidence segments before release \\
\pIIPairDivider{0.15994}{pair-en-4-12-5}{pair-en-4-12-6}
\pIICarry{pair-en-4-12-5}{pair-en-4-12-6}{\textbf{Wenet\allowbreak{}Speech4TTS}}{(continued)} & \pIICircled{7} Uses DNSMOS P.808 thresholds above 4.0 for Premium, above 3.8 for Standard and above 3.6 for Basic. Remaining recordings go into Rest & \pIICircled{7} Meets different quality needs and supports quality-\allowbreak{}tiered curriculum training \\
\pIIrowrule
\textbf{Emilia}\par 2024.07 \cite{r35}\label{pair-en-4-13-0} & \pIICircled{1} Shifts the source from audiobooks to in-the-wild Internet media such as podcasts, interviews, talk shows, debates, and sports commentary & \pIICircled{1} Audiobook speech is reading-\allowbreak{}style and lacks the prosodic variation of real conversation. Improves expressiveness and naturalness \\
\pIIPairDivider{0.15994}{pair-en-4-13-0}{pair-en-4-13-1}
\pIICarry{pair-en-4-13-0}{pair-en-4-13-1}{\textbf{Emilia}}{(continued)} & \pIICircled{2} Emilia-Pipe automates six processing steps. On 8×RTX 4090, the authors report about 2.5 h of raw audio processed per minute & \pIICircled{2} Scales in-the-wild data to 100,000+ hours and 6 languages at low cost \\
\pIIPairDivider{0.15994}{pair-en-4-13-1}{pair-en-4-13-2}
\pIICarry{pair-en-4-13-1}{pair-en-4-13-2}{\textbf{Emilia}}{(continued)} & \pIICircled{3} UVR-\allowbreak{}MDX-\allowbreak{}NET-\allowbreak{}Inst\_\allowbreak{}HQ\_\allowbreak{}3 removes background music, noise, and sound effects & \pIICircled{3} Background music and noise mixed \mbox{into in-the-wild data} \\
\pIIPairDivider{0.15994}{pair-en-4-13-2}{pair-en-4-13-3}
\pIICarry{pair-en-4-13-2}{pair-en-4-13-3}{\textbf{Emilia}}{(continued)} & \pIICircled{4} pyannote/\allowbreak{}speaker-\allowbreak{}diarization-\allowbreak{}3.\allowbreak{}1 performs diarization and filters overlapping speech & \pIICircled{4} Excludes intervals where diarization detects overlapping speakers \\
\pIIPairDivider{0.15994}{pair-en-4-13-3}{pair-en-4-13-4}
\pIICarry{pair-en-4-13-3}{pair-en-4-13-4}{\textbf{Emilia}}{(continued)} & \pIICircled{5} Silero VAD cuts or merges at pauses, keeping segments at 3-30 s & \pIICircled{5} Caps memory use without cutting away all the context around the sentence \\
\pIIPairDivider{0.15994}{pair-en-4-13-4}{pair-en-4-13-5}
\pIICarry{pair-en-4-13-4}{pair-en-4-13-5}{\textbf{Emilia}}{(continued)} & \pIICircled{6} WhisperX with a faster-whisper backend performs language identification, transcription, and word-level alignment in one pass & \pIICircled{6} Obtains multilingual transcripts and alignment in one pass \\
\pIIPairDivider{0.15994}{pair-en-4-13-5}{pair-en-4-13-6}
\pIICarry{pair-en-4-13-5}{pair-en-4-13-6}{\textbf{Emilia}}{(continued)} & \pIICircled{7} Filters by language confidence, DNSMOS P.835 OVRL, transcript presence, speaking rate and garbled audio. About 29.4\% of the initial material remains & \pIICircled{7} Filtering changes the mean DNSMOS score from 2.50 to 3.26. The score estimates perceptual quality rather \mbox{than transcript accuracy} \\
\pIIrowrule
\textbf{Emilia-\allowbreak{}Large}\par 2025.01 \cite{r41}\label{pair-en-4-14-0} & \pIICircled{1} On top of all Emilia data, brings in raw data from the open multilingual video speech corpus YODAS2 & \pIICircled{1} Adds speech in languages underrepresented in Emilia. Korean coverage grows 34.3× and German coverage 4.3×. French is also among the target languages \\
\pIIPairDivider{0.15994}{pair-en-4-14-0}{pair-en-4-14-1}
\pIICarry{pair-en-4-14-0}{pair-en-4-14-1}{\textbf{Emilia-\allowbreak{}Large}}{(continued)} & \pIICircled{2} Applies Emilia-Pipe to about 114k h of Emilia-\allowbreak{}YODAS and combines the result with the original data for a total \mbox{of 216k h} & \pIICircled{2} Reuses a mature pipeline to keep quality standards consistent while doubling scale \\
\pIIrowrule
\textbf{Emilia2}\par 2026.11 \cite{r43}\label{pair-en-4-15-0} & \pIICircled{1} Uses DiariZen for diarization and FireRedVAD to refine the speech boundaries & \pIICircled{1} Improves diarization and boundary precision for more complex multi-party scenes \\
\pIIPairDivider{0.15994}{pair-en-4-15-0}{pair-en-4-15-1}
\pIICarry{pair-en-4-15-0}{pair-en-4-15-1}{\textbf{Emilia2}}{(continued)} & \pIICircled{2} Adds a synthetic-\allowbreak{}speech detection filter & \pIICircled{2} Removes AI dubbing and TTS-\allowbreak{}contaminated data from the Internet, keeping only human speech \\
\pIIPairDivider{0.15994}{pair-en-4-15-1}{pair-en-4-15-2}
\pIICarry{pair-en-4-15-1}{pair-en-4-15-2}{\textbf{Emilia2}}{(continued)} & \pIICircled{3} FireRedLID identifies 41 languages. Qwen3-ASR and IndicConformer provide transcription, with IndicConformer used for South Asian languages & \pIICircled{3} Expands language coverage from 6 to 41 and improves transcription accuracy \\
\pIIPairDivider{0.15994}{pair-en-4-15-2}{pair-en-4-15-3}
\pIICarry{pair-en-4-15-2}{pair-en-4-15-3}{\textbf{Emilia2}}{(continued)} & \pIICircled{4} Keeps the original timestamps and speaker labels in three views of the same recordings. Short contains 146k h of single-\allowbreak{}speaker utterances lasting 0.5-30 s. Long contains 155k h of single-\allowbreak{}speaker spans of at least 30 s, with 50.0\% longer than 5 minutes. Dialogue contains 96k h of 2-6-speaker spans of at least 30 s, with 66.8\% longer \mbox{than 5 minutes} & \pIICircled{4} Earlier data are isolated sub-30-s utterances, and concatenating them for long-form training causes timbre drift and prosodic breaks. Keeping natural breathing pauses, inter-\allowbreak{}sentence acoustic transitions, and real turn-taking supports long-form audiobook reading, podcasts, and \mbox{multi-role dialogue generation} \\
\pIIPairDivider{0.15994}{pair-en-4-15-3}{pair-en-4-15-4}
\pIICarry{pair-en-4-15-3}{pair-en-4-15-4}{\textbf{Emilia2}}{(continued)} & \pIICircled{5} For segments within 5 minutes, Vox-Profile extracts age, gender, pitch, speaking rate, and energy, and Voxlect identifies dialect and accent & \pIICircled{5} Provides speaker-\allowbreak{}attribute and dialect conditions for controllable generation \\
\pIIPairDivider{0.15994}{pair-en-4-15-4}{pair-en-4-15-5}
\pIICarry{pair-en-4-15-4}{pair-en-4-15-5}{\textbf{Emilia2}}{(continued)} & \pIICircled{6} Qwen3-Omni as captioner, combined with acoustic attributes, generates 4.77 million natural-\allowbreak{}language style instructions along three dimensions: acoustic parameter specification, descriptive style instruction, \mbox{and role-play setting} & \pIICircled{6} Lack of emotion and style instructions. Supports instruction-\allowbreak{}controllable TTS \\
\pIIPairDivider{0.15994}{pair-en-4-15-5}{pair-en-4-15-6}
\pIICarry{pair-en-4-15-5}{pair-en-4-15-6}{\textbf{Emilia2}}{(continued)} & \pIICircled{7} Multilingual-\allowbreak{}NVASR marks laughter, sighs and other nonverbal events at their positions in the transcript. The 933k tags cover about 14.6k h & \pIICircled{7} Lack of paralinguistic labels. Supports more human-like non-verbal vocalization \\
\pIIrowrule
\textbf{CML-TTS}\par 2023.06 \cite{r27}\label{pair-en-4-16-0} & \pIICircled{1} Adapts MLS into a TTS corpus covering 7 languages: Dutch, French, German, Italian, Portuguese, Polish, Spanish but not English, keeping MLS's languages and splits & \pIICircled{1} Multilingual TTS lacks large open data, whereas English already has ample resources \\
\pIIPairDivider{0.15994}{pair-en-4-16-0}{pair-en-4-16-1}
\pIICarry{pair-en-4-16-0}{pair-en-4-16-1}{\textbf{CML-TTS}}{(continued)} & \pIICircled{2} Original audio re-\allowbreak{}downloaded via the LibriVox API and converted to 24 kHz WAV, discarding lower-rate audio & \pIICircled{2} The 16 kHz MLS release lacks the bandwidth sought for the 24 kHz CML-TTS output \\
\pIIPairDivider{0.15994}{pair-en-4-16-1}{pair-en-4-16-2}
\pIICarry{pair-en-4-16-1}{pair-en-4-16-2}{\textbf{CML-TTS}}{(continued)} & \pIICircled{3} Locates each sentence in punctuated Gutenberg text using a sliding window and normalized Levenshtein similarity. Above 0.5 similarity, expands the window to find the best match and recover punctuation & \pIICircled{3} MLS transcripts lack punctuation, hindering prosody modeling \\
\pIIPairDivider{0.15994}{pair-en-4-16-2}{pair-en-4-16-3}
\pIICarry{pair-en-4-16-2}{pair-en-4-16-3}{\textbf{CML-TTS}}{(continued)} & \pIICircled{4} Segments over 15 seconds split at punctuation and aligned with Aeneas & \pIICircled{4} MLS segments last 10-20 s. Splitting lowers the mean duration from 18 s to 12 s \\
\pIIPairDivider{0.15994}{pair-en-4-16-3}{pair-en-4-16-4}
\pIICarry{pair-en-4-16-3}{pair-en-4-16-4}{\textbf{CML-TTS}}{(continued)} & \pIICircled{5} Validation by per-\allowbreak{}language fine-tuned wav2vec 2.0 XLSR transcription, discarding samples with similarity below 0.9 & \pIICircled{5} Sentence-\allowbreak{}matching or alignment failures cause wrong segmentation \\
\pIIPairDivider{0.15994}{pair-en-4-16-4}{pair-en-4-16-5}
\pIICarry{pair-en-4-16-4}{pair-en-4-16-5}{\textbf{CML-TTS}}{(continued)} & \pIICircled{6} SNR graded by WADA, and gender labeled with \mbox{a speaker model} & \pIICircled{6} Supports analysis of audio quality \mbox{and speaker distribution} \\
\pIIrowrule
\textbf{BibleMMS}\par 2024.06 \cite{r40}\label{pair-en-4-17-0} & \pIICircled{1} Records no human speech. Free-\allowbreak{}licensed scripture from the eBible corpus serves as text, synthesized with Meta's per-\allowbreak{}language MMS TTS models & \pIICircled{1} Most languages have no usable TTS training data, making multilingual meta-\allowbreak{}learning TTS across thousands of languages \mbox{hard to train} \\
\pIIPairDivider{0.15994}{pair-en-4-17-0}{pair-en-4-17-1}
\pIICarry{pair-en-4-17-0}{pair-en-4-17-1}{\textbf{BibleMMS}}{(continued)} & \pIICircled{2} Targets 2,000 utterances for each of 371 languages identified by ISO 639-3 code. The release contains 736,272 utterances in all & \pIICircled{2} A uniform per-\allowbreak{}language size balances languages and prevents high-\allowbreak{}resource dominance \\
\pIIPairDivider{0.15994}{pair-en-4-17-1}{pair-en-4-17-2}
\pIICarry{pair-en-4-17-1}{pair-en-4-17-2}{\textbf{BibleMMS}}{(continued)} & \pIICircled{3} Each sample has only audio, transcript, and language code, released as Parquet shards under the MIT license & \pIICircled{3} Lowers the barrier to using very \mbox{large multilingual data} \\
\pIIrowrule
\textbf{WAXAL-TTS}\par 2026.02 \cite{r23}\label{pair-en-4-18-0} & \pIICircled{1} Collected by African partner institutions alongside WAXAL-ASR. The 15 African-\allowbreak{}language TTS configurations contain about 247 h, 25,536 utterances \mbox{and 103 speakers} & \pIICircled{1} Adds synthesis recordings for African languages with little public TTS material \\
\pIIPairDivider{0.15994}{pair-en-4-18-0}{pair-en-4-18-1}
\pIICarry{pair-en-4-18-0}{pair-en-4-18-1}{\textbf{WAXAL-TTS}}{(continued)} & \pIICircled{2} Phonetically balanced reading scripts & \pIICircled{2} Balances the phones represented in the available recording time \\
\pIIPairDivider{0.15994}{pair-en-4-18-1}{pair-en-4-18-2}
\pIICarry{pair-en-4-18-1}{pair-en-4-18-2}{\textbf{WAXAL-TTS}}{(continued)} & \pIICircled{3} Forced alignment into segments of at most 10-15 s & \pIICircled{3} Long sentences are inconvenient \mbox{for TTS training} \\
\pIIPairDivider{0.15994}{pair-en-4-18-2}{pair-en-4-18-3}
\pIICarry{pair-en-4-18-2}{pair-en-4-18-3}{\textbf{WAXAL-TTS}}{(continued)} & \pIICircled{4} Filtering at \ensuremath{\geq}95\% alignment confidence, reducing round-trip CER by up to 29\% & \pIICircled{4} An alignment error pairs the words with the wrong stretch of audio \\
\pIIPairDivider{0.15994}{pair-en-4-18-3}{pair-en-4-18-4}
\pIICarry{pair-en-4-18-3}{pair-en-4-18-4}{\textbf{WAXAL-TTS}}{(continued)} & \pIICircled{5} Released under CC-BY-4.0 & \pIICircled{5} The stated license permits reuse, including commercial use, subject to attribution \\
\pIIrowrule
\textbf{CSEMOTIONS}\par 2025.08 \cite{r42}\label{pairmap-en-4-19-1} & \pIICircled{1} Adds fear and playful or teasing delivery to neutral, happy, angry, sad and surprised speech, giving \mbox{7 emotion classes} & \pIICircled{1}\pIICircled{4}\pIICircled{5} Earlier Chinese emotion corpora vary in recording quality and speaker consistency and cover few fine-grained emotions \\
\pIIPairDivider{0.15994}{pairmap-en-4-19-1}{pairmap-en-4-19-2}
\pIICarry{pairmap-en-4-19-1}{pairmap-en-4-19-2}{\textbf{CSEMOTIONS}}{(continued)} & \pIICircled{2} Custom Chinese scripts whose semantics fit each emotion help voice actors get into character & \pIICircled{2} Mismatch between text semantics and target emotion biases performance \\
\pIIPairDivider{0.15994}{pairmap-en-4-19-2}{pairmap-en-4-19-3}
\pIICarry{pairmap-en-4-19-2}{pairmap-en-4-19-3}{\textbf{CSEMOTIONS}}{(continued)} & \pIICircled{3} Adds 100 Chinese and English evaluation prompts per emotion for comparisons across languages and emotions & \pIICircled{3} The same evaluation prompts allow more direct comparisons between \mbox{emotions and languages} \\
\pIIPairDivider{0.15994}{pairmap-en-4-19-3}{pairmap-en-4-19-4}
\pIICarry{pairmap-en-4-19-3}{pairmap-en-4-19-4}{\textbf{CSEMOTIONS}}{(continued)} & \pIICircled{4} Native Mandarin voice actors record each emotion consistently in a studio. Accounts differ on the cast: one reports 10 speakers, 5 male and 5 female, and another reports 6, 3 male and 3 female & \pIICircled{4} Speaker-emotion disentanglement requires the same speaker in multiple emotions \\
\pIIPairDivider{0.15994}{pairmap-en-4-19-4}{pairmap-en-4-19-5}
\pIICarry{pairmap-en-4-19-4}{pairmap-en-4-19-5}{\textbf{CSEMOTIONS}}{(continued)} & \pIICircled{5} Releases volume-normalized 48 kHz/24-bit mono WAV. Each record gives the transcript, emotion, anonymous speaker ID, gender and prompt\_id. Durations and sentence counts are broadly balanced across emotions & \pIICircled{5} Loudness varies between recording batches \\
\pIIendguard
\end{longtable}\endgroup

\pIIsummary{\textbf{Summary.} For speech synthesis, four properties of a clip can fail independently: the words may be wrong, the recording noisy, the voice inconsistent or the phrasing cut short. Studio recording controls the channel and speaker. Returning to audiobook or ASR sources increases coverage but requires new decisions about bandwidth, alignment and segmentation. Restoration changes a waveform, whereas storing scores lets users change the filter. Style prompts, nonverbal events and dialogue turns add targets that a transcript alone cannot supply.}

\FloatBarrier
\subsection{Audio and Speech Captioning Data}\label{sec:1.3}

\FloatBarrier
\subsubsection{Describing what is heard: form and roles in training}\label{sec:1.3.1}

A caption describes what a listener hears, not just the words spoken. Clip-level tags can identify rain and footsteps but not which came first. Event boundaries give their order. A caption states that relation explicitly.

LibriTTS-P~\cite{r282} distinguishes stable voice traits from the pace or loudness of one utterance. SpeechCraft~\cite{r48} and ParaSpeechCaps~\cite{r49} describe delivery. CapSpeech~\cite{r283} uses descriptions to control synthesis. Emilia-NV~\cite{r284} instead locates breaths, laughter and fillers within Mandarin transcripts: a laugh between words is not an emotion label for the whole sentence.

CLAP uses contrastive audio-text pairs for classification and retrieval. Such pairs can also supervise captioning and QA, condition sound or music generation, or specify delivery in TTS (Section 1.2). A genre tag can support retrieval without identifying what becomes audible halfway through a clip.

\FloatBarrier
\subsubsection{From crowdsourced captions to audio-LLM labeling}\label{sec:1.3.2}

\begingroup\surveyTableType
\setlength{\tabcolsep}{3.4pt}\setlength{\pIIAvailable}{\dimexpr\linewidth-8\tabcolsep\relax}
\setlength{\emergencystretch}{2em}\renewcommand{\arraystretch}{1.10}
\begin{longtable}{@{}>{\RaggedRight\arraybackslash}p{0.2\pIIAvailable}>{\RaggedRight\arraybackslash}p{0.15\pIIAvailable}>{\RaggedRight\arraybackslash}p{0.2\pIIAvailable}>{\RaggedRight\arraybackslash}p{0.2\pIIAvailable}>{\RaggedRight\arraybackslash}p{0.25\pIIAvailable}@{}}
\pIIcaption{5}{Table 5.}{Audio and speech captioning: sources and scale}\\[3pt]
\toprule\rowcolor{surveytablehead}
{\bfseries \textbf{Dataset / date}} & {\bfseries \textbf{Annotation target}} & {\bfseries \textbf{Scale}} & {\bfseries \textbf{Audio source}} & {\bfseries \textbf{Original supervision}} \\
\midrule\endfirsthead
\pIIcaption{5}{Table 5.}{Audio and speech captioning: sources and scale (continued)}\\[2pt]
\toprule\rowcolor{surveytablehead}
{\bfseries \textbf{Dataset / date}} & {\bfseries \textbf{Annotation target}} & {\bfseries \textbf{Scale}} & {\bfseries \textbf{Audio source}} & {\bfseries \textbf{Original supervision}} \\
\midrule\endhead
\endfoot\bottomrule\endlastfoot
\textbf{Urban\allowbreak{}Sound8K} \par 2014.11 \cite{r276} & Urban sound class & 8,732 clips of up to 4 seconds, 10 classes & \mbox{Freesound field audio} & Class and foreground or background \mbox{salience, without captions} \\
\pIIrowrule
\textbf{ESC-50} \par 2015 \cite{r277} & Sound class & 2,000 five-second clips, 50 classes, 40 clips each & \mbox{Freesound field audio} & One class per manually selected clip, without \mbox{a free-text caption} \\
\pIIrowrule
\textbf{FMA} \par 2016.12 \cite{r278} & Genre of a track & 106,574 tracks, \mbox{161 hierarchical genres} & Free Music Archive tracks and metadata & Metadata describe the track and artist, not \mbox{necessarily the audible content} \\
\pIIrowrule
\textbf{AudioSet} \par 2017 \cite{r279} & Events heard \mbox{in a clip} & 2,084,320 ten-second clips, \mbox{527 labeled classes} & Clips from YouTube & Human verification of events. Main release \mbox{has clip-level labels} \\
\pIIrowrule
\textbf{AudioCaps} \par 2019.06 \cite{r44} & Descriptions of what is audible & Original paper: about 46,000 clips \mbox{of ten seconds each} & AudioSet excerpts & Crowdsourced English captions. One per training clip, \mbox{multiple at evaluation} \\
\pIIrowrule
\textbf{Clotho} \par 2019.10 \cite{r45} & Captions of sounds in a scene & Original release: 4,981 clips × 5 captions = 24,905, 15-30 s per clip & Freesound recordings & Each clip has five English captions written by listeners, not a transcript of speech \\
\pIIrowrule
\textbf{DESED} \par 2019 \cite{r280} & Times of events \mbox{in the home} & 10 classes. Real training split includes 1,578 weakly labeled and \mbox{14,412 unlabeled clips} & Real clips from AudioSet and mixtures of background \mbox{and foreground sounds} & Real clips have weak or no labels. Synthetic mixtures have onset and offset times \\
\pIIrowrule
\textbf{FSD50K} \par 2020.10 \cite{r281} & Event labels \mbox{for audio clips} & 51,197 clips, \mbox{108.3 h, 200 classes} & Audio from Freesound that \mbox{can be redistributed} & Human clip-level multilabel annotations. Classes drawn from the AudioSet ontology \\
\pIIrowrule
\textbf{MusicCaps} \par 2023.01 \cite{r46} & Descriptions of \mbox{a music clip} & 5,521 ten-second clips & Music taken \mbox{from AudioSet clips} & Musicians provide English attribute lists \mbox{and free-form captions} \\
\pIIrowrule
\textbf{WavCaps} \par 2023.04 \cite{r47} & Weak captions \mbox{for audio clips} & 403,050 clips & Freesound, BBC Sound Effects, SoundBible and strong event \mbox{labels from AudioSet} & ChatGPT rewrites existing descriptions \mbox{or event information} \\
\pIIrowrule
\textbf{LibriTTS-P} \par 2024.06 \cite{r282} & Voice traits and \mbox{style of delivery} & 2,443 speakers, 373,868 prompts in Table 1 \mbox{of the paper} & English books read aloud in LibriTTS-R & Human speaker impressions. Utterance prompts from pitch, rate, loudness \mbox{and other attributes} \\
\pIIrowrule
\textbf{SpeechCraft} \par 2024.08 \cite{r48} & Vocal expression in Chinese \mbox{and in English} & 2,249,579 segments. About 2,382 h in Table 4 of the source paper & AISHELL-3, Zhvoice, LibriTTS-R and Giga\allowbreak{}Speech-\allowbreak{}M & Models estimate speech attributes. A fine-tuned LLaMA turns \mbox{them into descriptions} \\
\pIIrowrule
\textbf{Jamendo\allowbreak{}Max\allowbreak{}Caps}\par 2025.02 \cite{r50} & Music sans vocals & 362,238 tracks, 3M+ \mbox{30-s clip captions} & Music from freely licensed \mbox{tracks on Jamendo} & Qwen2-Audio captions and an LLM that retrieves metadata \mbox{to fill gaps} \\
\pIIrowrule
\textbf{Para\allowbreak{}Speech\allowbreak{}Caps} \par 2025.03 \cite{r49} & Voice traits and delivery \mbox{on each utterance} & 59 style tags and 2,427 automatically labeled hours. The reported human-labeled hours depend on the version & Base includes EARS and Expresso. Scaled set uses \mbox{English Emilia speech} & PSC-Base uses human labels. PSC-Scaled uses embeddings, classifiers and an \mbox{audio language model} \\
\pIIrowrule
\textbf{CapSpeech} \par 2025.06 \cite{r283} & Style prompts \mbox{for English TTS} & People label about 360,000 pairs and machines \mbox{label more than 10M} & Multiple English corpora and task-\allowbreak{}specific recordings or mixes & Machine and human audio-description pairs for four style-\allowbreak{}conditioned TTS tasks \\
\pIIrowrule
\textbf{Emilia-NV} \par 2025.08 \cite{r284} & Where nonspeech vocal events occur in Mandarin text & 18 classes. Human annotations cover 48,430 utterances and 76 h. Automatic annotations cover 174,179 utterances and 573.4 h & Human-\allowbreak{}labeled Mandarin and expansion material from Emilia and other sources & Inline laughter, breath and filler tags. \mbox{Not free-form captions} \\
\pIIrowrule
\textbf{LAION-\allowbreak{}Audio-\allowbreak{}XL}\par 2026.11 \cite{r51} & Ambient sounds, effects, \mbox{speech and music} & 365M pairs, 707M captions, \textasciitilde{}1.39M h & 425 sources plus Common Crawl and Creative Commons \mbox{video from YouTube} & Qwen3-Omni and MOSS-Audio generate \mbox{short and long captions} \\
\pIIendguard
\end{longtable}\endgroup

\pIITableNote{Table 5 dates UrbanSound8K to ACM Multimedia in November 2014 and WavCaps to the March 2023 preprint, not the April 2023 repository. Clotho and AudioCaps counts follow the original papers. For ParaSpeechCaps, the arXiv and EMNLP abstracts report 342 and 282 human-labeled hours, respectively, and both report 2,427 automatically labeled hours. Prompts, clips and pairs count different units.}

\begin{figure}[!htbp]
\centering
\includegraphics[width=\linewidth,height=.72\textheight,keepaspectratio]{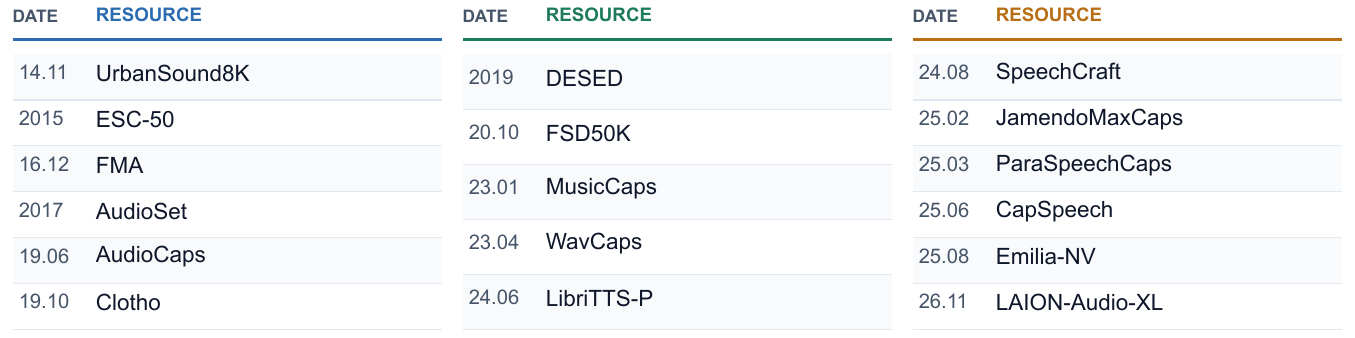}
\caption*{\textbf{Figure 8.}\enspace Audio and speech captioning: release chronology.}
\end{figure}

Figure 8 contrasts classification in UrbanSound8K, ESC-50, FMA and AudioSet with human captioning in AudioCaps~\cite{r44} and Clotho~\cite{r45} in 2019. MusicCaps~\cite{r46} describes instruments, texture and rhythm. WavCaps~\cite{r47} rewrites source descriptions. JamendoMaxCaps~\cite{r50} and LAION-Audio-XL~\cite{r51} caption audio directly, expanding training coverage without replacing human evaluation references. LAION-Audio-630K~\cite{r52} provides an \mbox{earlier audio-text pretraining comparison}.

Figure 9 separates reuse of audio from reuse of labels. People caption AudioSet clips for AudioCaps and MusicCaps. WavCaps uses the strongly labeled AudioSet subset as one of four sources. FSD50K takes waveforms from Freesound but event classes from AudioSet. DESED uses real AudioSet clips with weak or no labels, and separately mixes foreground events with backgrounds to obtain known onsets and offsets. Clotho, ESC-50 and UrbanSound8K all use Freesound, which does not imply shared recordings.

Music illustrates why the annotation unit matters. FMA~\cite{r278} assigns genres to whole tracks, MusicCaps describes a particular ten-second excerpt, and JamendoMaxCaps generates descriptions of consecutive 30-second clips. To check whether drums are audible in the introduction, consult that excerpt and its listening reference. A rock genre label does not mean drums are audible throughout the track.

\par\addvspace{6pt}\noindent\begin{minipage}{\linewidth}
\centering
\includegraphics[width=\linewidth,height=.72\textheight,keepaspectratio]{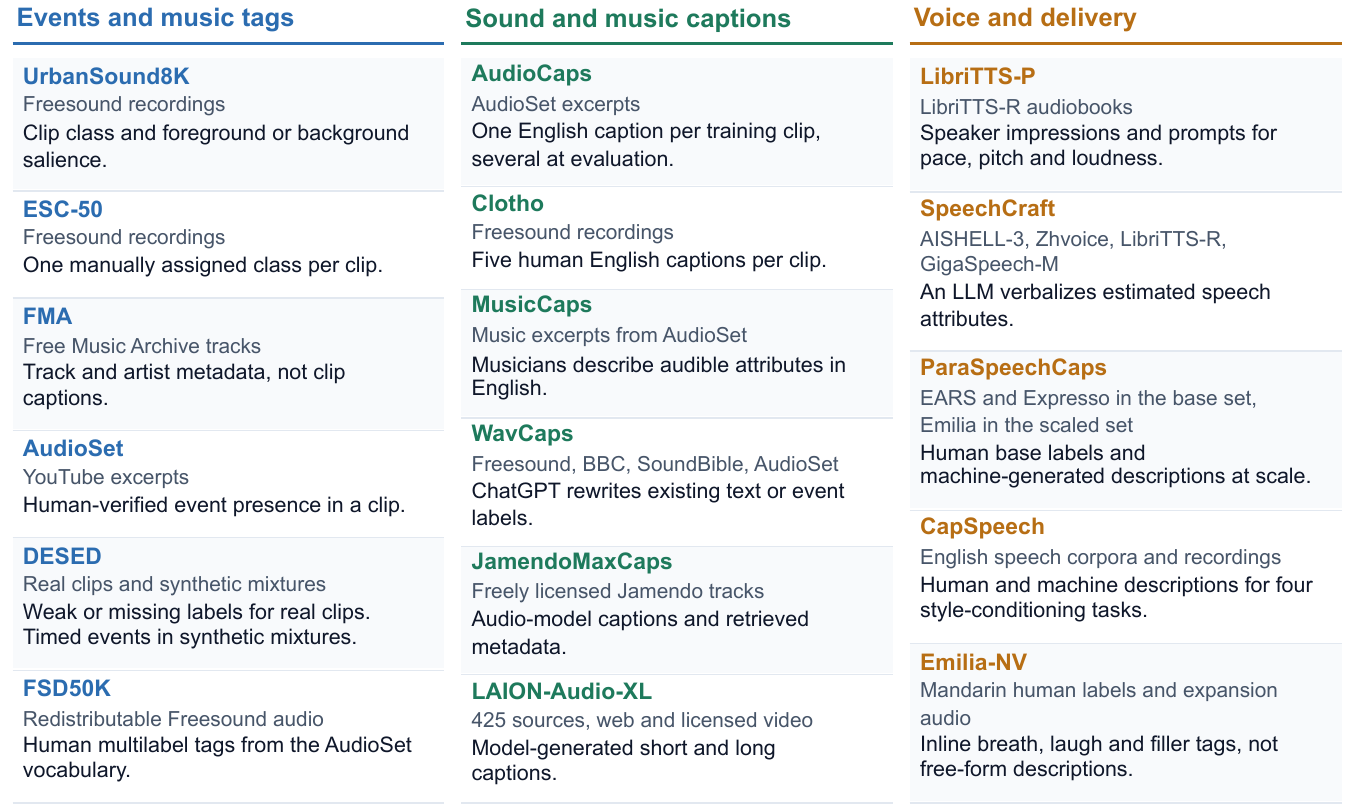}
\captionof*{figure}{\textbf{Figure 9.}\enspace Audio and speech captioning: sources and supervision.}
\end{minipage}\par\addvspace{6pt}

\FloatBarrier
\subsubsection{Pipeline: deduplication, taxonomy, and automatic captioning}\label{sec:1.3.3}

Figure 10 outlines seven stages from collection to release. Human listening, metadata rewriting and direct audio-model captioning can follow this workflow, but the evidence used to produce a label at stage 5 determines which test makes sense \mbox{at stage 6}.

\pIILead{(1) Source collection and license filtering:} collect audio from academic datasets, music platforms, and web and video platforms, after checking reuse permissions. Examples include freely licensed Jamendo tracks and YouTube videos released under Creative Commons licenses.

\pIILead{(2) Decoding and segmentation:} check duration and audible content and cut long audio at silence boundaries or fixed windows, e.g., JamendoMaxCaps' 30-s consecutive clips and LAION-Audio-XL's 5-120-s segments.

\begin{figure}[!htb]
\centering
\includegraphics[width=\linewidth,height=.72\textheight,keepaspectratio]{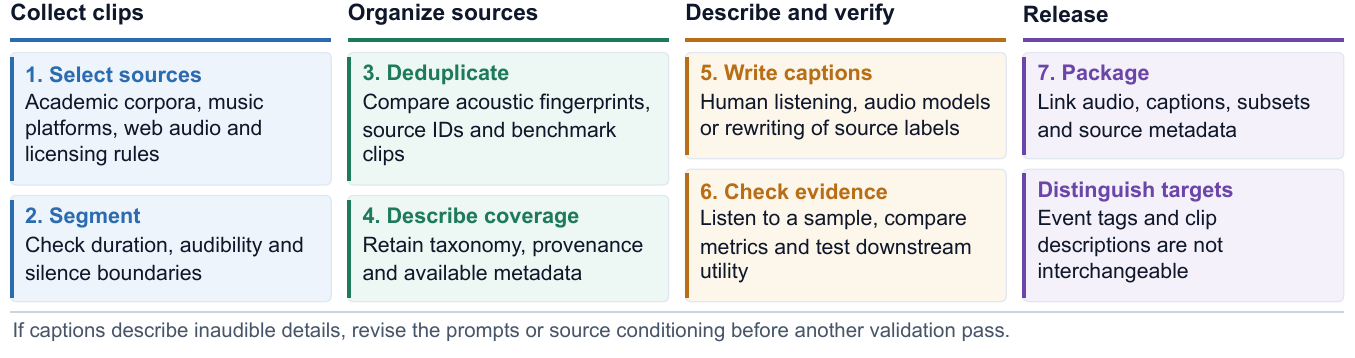}
\caption*{\textbf{Figure 10.}\enspace Audio and speech captioning: construction workflow.}
\end{figure}

\pIILead{(3) Deduplication and benchmark isolation.} Match AudioSet derivatives by YouTube ID and time span. Check Freesound excerpts by original recording ID and acoustic fingerprints. Retain the official five folds for ESC-50 and ten folds for UrbanSound8K. Report unseen-speaker results separately for style generalization. Recutting audio or replacing its caption does not create independent test material.

\pIILead{(4) Taxonomy and metadata.} Labels such as genre, language, species and emotion support sampling by category. When metadata are missing, some pipelines estimate them from similar recordings. These estimates should remain distinguishable from the source labels.

\pIILead{(5) Caption generation.} Clotho, AudioCaps and MusicCaps use human listening. WavCaps rewrites existing text or event information and should be labeled weak supervision. JamendoMaxCaps uses an audio model to describe the recording. Speech-style pipelines may instead estimate attributes and turn them into prompts. Without listening or timing evidence, tags such as ``dog'' and ``car'' cannot support a claim that the car left after the dog barked.

\pIILead{(6) Quality validation.} For free-form captions, check missed, incorrect and invented events, and use multiple references or listening tests to allow for valid paraphrases. For music, check instruments, tempo and timbre separately. For style prompts, test adherence and intelligibility. Event classification or localization scores and word-level tag placement measure different abilities. Neither substitutes for caption quality.

\pIILead{(7) Packaging and release.} Distributing the audio-text pairs with source metadata and subsets of different durations lets users choose a training set that fits their budget.

Where a model generates the captions, human effort shifts toward prompt design, distribution checks and listening tests. Report these checks separately from evaluation on independently written human references.

\FloatBarrier
\subsubsection{Which captioning targets require a listener?}\label{sec:1.3.4}

\begingroup\surveyTableType
\setlength{\tabcolsep}{3.4pt}\setlength{\pIIAvailable}{\dimexpr\linewidth-4\tabcolsep\relax}
\setlength{\emergencystretch}{2em}\renewcommand{\arraystretch}{1.10}
\begin{longtable}{@{}>{\RaggedRight\arraybackslash}p{0.15\pIIAvailable}>{\RaggedRight\arraybackslash}p{0.45\pIIAvailable}>{\RaggedRight\arraybackslash}p{0.4\pIIAvailable}@{}}
\pIIcaption{3}{Table 6.}{Audio and speech captioning: construction choices and trade-offs}\\[3pt]
\toprule\rowcolor{surveytablehead}
{\bfseries \textbf{Dataset / date}} & {\bfseries \textbf{Construction method}} & {\bfseries \textbf{Uses and limits of comparison}} \\
\midrule\endfirsthead
\pIIcaption{3}{Table 6.}{Audio and speech captioning: construction choices and trade-offs (continued)}\\[2pt]
\toprule\rowcolor{surveytablehead}
{\bfseries \textbf{Dataset / date}} & {\bfseries \textbf{Construction method}} & {\bfseries \textbf{Uses and limits of comparison}} \\
\midrule\endhead
\endfoot\bottomrule\endlastfoot
\textbf{Urban\allowbreak{}Sound8K} \par 2014.11 \cite{r276} & \pIICircled{1} Clips retain source recording IDs, class and salience. & \pIICircled{1} The official ten folds keep clips from one source recording together. Random splitting can leak recordings into the test set \\
\pIIrowrule
\textbf{ESC-50} \par 2015 \cite{r277} & \pIICircled{1} Fixed-\allowbreak{}length excerpts. The five folds keep clips from the same recording together. & \pIICircled{1} A class prediction can be correct even when a description misses the background or \mbox{reverses two events} \\
\pIIrowrule
\textbf{FMA} \par 2016.12 \cite{r278} & \pIICircled{1} Retains full tracks, genre hierarchy and metadata. Smaller subsets are available. & \pIICircled{1} Useful for genre recognition and retrieval. An artist biography is not a reference for what is audible in a clip. \\
\pIIrowrule
\textbf{AudioSet} \par 2017 \cite{r279} & \pIICircled{1} Annotators verify candidate events using a hierarchical vocabulary. No caption is required. & \pIICircled{1} AudioCaps and MusicCaps use AudioSet recordings. Its 527 labeled classes are not the same count as its 632 ontology nodes \\
\pIIrowrule
\textbf{AudioCaps} \par 2019.06 \cite{r44} & \pIICircled{1} Annotators listen and write new sentences rather than concatenating event tags. & \pIICircled{1} Evaluates descriptions of audible sources and their relations. Pretraining on AudioSet can introduce overlap with these clips \\
\pIIrowrule
\textbf{Clotho} \par 2019.10 \cite{r45} & \pIICircled{1} Annotators listen, independently write and edit descriptions. Each scene retains five references. & \pIICircled{1} Supports multi-\allowbreak{}reference evaluation without treating one wording as the \mbox{only correct answer.} \\
\pIIrowrule
\textbf{DESED} \par 2019 \cite{r280} & \pIICircled{1} Mixing known events into backgrounds provides onset/\allowbreak{}offset times. Real audio tests transfer. & \pIICircled{1} Onset and offset times can determine whether running water preceded clattering dishes. They do not specify how to describe the scene \\
\pIIrowrule
\textbf{FSD50K} \par 2020.10 \cite{r281} & \pIICircled{1} Events are verified on Freesound waveforms. Uploaders are separated between development and evaluation. & \pIICircled{1} Shares vocabulary, not audio, with AudioSet. Tags verify event presence but not order. \\
\pIIrowrule
\textbf{MusicCaps} \par 2023.01 \cite{r46} & \pIICircled{1} Attributes support retrieval. Captions describe instruments, rhythm, texture and vocals. & \pIICircled{1} FMA labels a track's genre. These descriptions refer to one excerpt, which artist and track metadata cannot describe on their own \\
\pIIrowrule
\textbf{WavCaps} \par 2023.04 \cite{r47} & \pIICircled{1} The language model filters and rewrites source text rather than listening to each clip. & \pIICircled{1} Useful for large-scale alignment. Polished prose cannot recover sounds omitted from metadata. Test on human references. \\
\pIIrowrule
\textbf{LibriTTS-P} \par 2024.06 \cite{r282} & \pIICircled{1} Separates persistent speaker traits from delivery on a particular utterance. Reuses recordings. & \pIICircled{1} Useful for style captioning and TTS control. Assess who the voice sounds like separately from how the sentence is spoken. \\
\pIIrowrule
\textbf{SpeechCraft} \par 2024.08 \cite{r48} & \pIICircled{1} Analyzes segments in both languages. Some examples \mbox{add word-level emphasis.} & \pIICircled{1} Style captions can condition prosody. Machine-generated captions \mbox{are not independent listener judgments} \\
\pIIrowrule
\textbf{Jamendo\allowbreak{}Max\allowbreak{}Caps}\par 2025.02 \cite{r50}\label{pair-en-6-13-0} & \pIICircled{1} Freely licensed instrumental tracks uploaded in 2008-2023 obtained via Jamendo's public API, \mbox{362,238 after cleaning} & \pIICircled{1} MusicCaps has about 5,000 examples. Music licenses restrict \mbox{which recordings can be redistributed} \\
\pIIPairDivider{0.15}{pair-en-6-13-0}{pair-en-6-13-1}
\pIICarry{pair-en-6-13-0}{pair-en-6-13-1}{\textbf{Jamendo\allowbreak{}Max\allowbreak{}Caps}}{(continued)} & \pIICircled{2} Generates over 3M captions for consecutive 30-s clips. Discards the final clip of a track if it is shorter than 15 s & \pIICircled{2} A track can change after the passage described by a single caption \\
\pIIPairDivider{0.15}{pair-en-6-13-1}{pair-en-6-13-2}
\pIICarry{pair-en-6-13-1}{pair-en-6-13-2}{\textbf{Jamendo\allowbreak{}Max\allowbreak{}Caps}}{(continued)} & \pIICircled{3} Prompts Qwen2-Audio to describe instrumentation, genre, mood, rhythm and setting in up to 128 tokens & \pIICircled{3} A genre label gives neither the instruments nor the rhythm of a particular passage \\
\pIIPairDivider{0.15}{pair-en-6-13-2}{pair-en-6-13-3}
\pIICarry{pair-en-6-13-2}{pair-en-6-13-3}{\textbf{Jamendo\allowbreak{}Max\allowbreak{}Caps}}{(continued)} & \pIICircled{4} Retrieval-\allowbreak{}based metadata imputation: MERT audio features and flan-t5 metadata features are reduced by sparse random projection and concatenated with weights 0.6 / 0.4, retrieving the 10 most \mbox{similar tracks by cosine similarity} & \pIICircled{4} Many tracks have missing or inconsistent metadata, while methods such as LP-\allowbreak{}Music\allowbreak{}Caps depend on existing metadata \\
\pIIPairDivider{0.15}{pair-en-6-13-3}{pair-en-6-13-4}
\pIICarry{pair-en-6-13-3}{pair-en-6-13-4}{\textbf{Jamendo\allowbreak{}Max\allowbreak{}Caps}}{(continued)} & \pIICircled{5} The retrieved tracks supply metadata and captions as in-context examples for a locally hosted Llama-2-7B to infer missing genres, speed, and tags & \pIICircled{5} Running the model locally avoids the cost and dependence on a remote GPT service \\
\pIIPairDivider{0.15}{pair-en-6-13-4}{pair-en-6-13-5}
\pIICarry{pair-en-6-13-4}{pair-en-6-13-5}{\textbf{Jamendo\allowbreak{}Max\allowbreak{}Caps}}{(continued)} & \pIICircled{6} Imputation validated by retrieval-\allowbreak{}based subjective ratings, BERTScore/\allowbreak{}BLEU comparisons, and a \mbox{15-person listening test} & \pIICircled{6} A listening check can reveal a retrieved tag that does not describe the track \\
\pIIrowrule
\textbf{Para\allowbreak{}Speech\allowbreak{}Caps} \par 2025.03 \cite{r49} & \pIICircled{1} Models persistent traits and temporary states separately. Expands from a human-\allowbreak{}labeled base. & \pIICircled{1} Report human and automatic subsets separately and identify which publication \mbox{supplies the hours.} \\
\pIIrowrule
\textbf{CapSpeech} \par 2025.06 \cite{r283} & \pIICircled{1} Separates sound effects, accent, emotion and assistant speech. Adds tailored recordings or mixes. & \pIICircled{1} Test adherence to each requested condition rather than naturalness alone. Pair counts are not unique recording counts. \\
\pIIrowrule
\textbf{Emilia-NV} \par 2025.08 \cite{r284} & \pIICircled{1} Human word-\allowbreak{}position annotations train a recognizer that inserts tags in additional transcripts. & \pIICircled{1} Locates a sigh or breath between words. It neither establishes whole-\allowbreak{}utterance emotion nor replaces a caption. \\
\pIIrowrule
\textbf{LAION-\allowbreak{}Audio-\allowbreak{}XL}\par 2026.11 \cite{r51}\label{pair-en-6-17-0} & \pIICircled{1} Starts from 1.48B audio samples. Inputs include 425 sources, of which 316 are academic datasets, about 423M unique audio links across 35 Common Crawl snapshots, and YouTube videos restricted to \mbox{Creative Commons licenses} & \pIICircled{1} Existing audio-text pairs such as LAION-Audio-630K are far smaller than image-text data, preventing scaling studies of \mbox{contrastive language-audio pretraining} \\
\pIIPairDivider{0.15}{pair-en-6-17-0}{pair-en-6-17-1}
\pIICarry{pair-en-6-17-0}{pair-en-6-17-1}{\textbf{LAION-\allowbreak{}Audio-\allowbreak{}XL}}{(continued)} & \pIICircled{2} Signal checks keep audio of 0.5-120 s with at least 0.5 s audible content. YouTube audio is cut at silence boundaries into 5-120-s samples & \pIICircled{2} Rejects unusable clips before spending compute on caption generation \\
\pIIPairDivider{0.15}{pair-en-6-17-1}{pair-en-6-17-2}
\pIICarry{pair-en-6-17-1}{pair-en-6-17-2}{\textbf{LAION-\allowbreak{}Audio-\allowbreak{}XL}}{(continued)} & \pIICircled{3} Removes 151.1M exact duplicates by PCM-MD5 and 1.2M by Olaf fingerprinting. SemDeDup identifies 18.2M near-\allowbreak{}duplicates using Dasheng & \pIICircled{3} Duplicates cause memorization \mbox{and degraded performance} \\
\pIIPairDivider{0.15}{pair-en-6-17-2}{pair-en-6-17-3}
\pIICarry{pair-en-6-17-2}{pair-en-6-17-3}{\textbf{LAION-\allowbreak{}Audio-\allowbreak{}XL}}{(continued)} & \pIICircled{4} Isolation from MAEB, HEAR, and MSEB by source ID, acoustic and neural fingerprints, with \mbox{per-item waveform verification} & \pIICircled{4} Train-benchmark overlap inflates results \\
\pIIPairDivider{0.15}{pair-en-6-17-3}{pair-en-6-17-4}
\pIICarry{pair-en-6-17-3}{pair-en-6-17-4}{\textbf{LAION-\allowbreak{}Audio-\allowbreak{}XL}}{(continued)} & \pIICircled{5} Assigns labels from a taxonomy of 4,416 nodes with 3,718 leaves. Metadata include emotion, language, age or gender, genre and species. Coverage floors for rare classes and deterministic hashing select 365M samples of at most 30 s, totaling about 1.39M h & \pIICircled{5} Speech accounts for 75.3\% after deduplication, leaving less representation \mbox{for rarer sounds} \\
\pIIPairDivider{0.15}{pair-en-6-17-4}{pair-en-6-17-5}
\pIICarry{pair-en-6-17-4}{pair-en-6-17-5}{\textbf{LAION-\allowbreak{}Audio-\allowbreak{}XL}}{(continued)} & \pIICircled{6} Qwen3-\allowbreak{}Omni-\allowbreak{}30B and MOSS-\allowbreak{}Audio-\allowbreak{}8B each caption a different half of the data. The short and long captions average 12 and 29 words, respectively, yielding 707M \mbox{captions in all} & \pIICircled{6} Web audio lacks usable captions, and single-\allowbreak{}model labeling carries systematic bias \\
\pIIendguard
\end{longtable}\endgroup

\pIIsummary{\textbf{Summary.} Choose the resource by the question. Use Clotho and AudioCaps for descriptions of audible scenes, and MusicCaps for what a music excerpt sounds like rather than its track-level FMA genre. WavCaps can scale training but needs independent human evaluation. Speaker and utterance prompts describe how someone speaks. Emilia-NV marks where a breath or laugh occurs. Event tags can check named sounds, but cannot judge \mbox{an entire caption}.}

\FloatBarrier
\subsection{Speech Translation Data}\label{sec:1.4}

\FloatBarrier
\subsubsection{Transcripts alongside translations: form and roles in training}\label{sec:1.4.1}

Speech translation (ST) pairs source speech with a translation in text or speech. A common record contains the audio, its source transcript and a target translation. Speaker IDs, target speech or views of the lips may also be available. The same record can thus support ASR, ST, speech-\allowbreak{}to-\allowbreak{}speech translation (S2ST), language identification or cross-modal retrieval, depending on which fields serve as targets. Libri-trans~\cite{r53} starts from audiobooks and CoVoST 2~\cite{r54} from crowdsourced readings. Europarl-ST~\cite{r55} and VoxPopuli~\cite{r56} use parliamentary proceedings. Multilingual TEDx~\cite{r57} and BSTC~\cite{r58} use multilingual talks and Mandarin lectures, respectively. FLEURS~\cite{r59} records readings of parallel sentences, and MuAViC~\cite{r60} retains sound and image from talks.

Supervision ranges from human translations and aligned published translations to simultaneous interpretation, machine-translated labels and TTS-generated target speech (CVSS~\cite{r61}). Language coverage, translation directions and code-switching combinations count different things. FLEURS aligns equivalent sentences across 102 languages. The 113 combinations in CS-FLEURS~\cite{r275} describe languages mixed within an utterance, \mbox{not 113 translation directions}.

Scale depends on how targets are obtained. CoVoST 2, FLEURS and MuAViC have roughly thousands of hours. GigaST~\cite{r271} adds machine translations to about 10,000 h of English source speech. Specify whether hours count unique audio, pairs across directions, or test speech with human references.

Joint ASR-ST training can use both transcripts and translations. Unlabeled speech can support self-supervised learning. For evaluation, use human references and hold out speakers where possible. Human-labeled, N-way parallel subsets also test whether performance transfers across languages.

FLEURS-R~\cite{r62} and CS-FLEURS~\cite{r275} share an upstream corpus but test different changes. The former restores existing waveforms with Miipher, preserving sentences, translations and splits for a 16 kHz original versus 24 kHz restored comparison. The latter changes the language mix within a sentence to test recognition and translation under code-switching. Neither is an independent test source relative to FLEURS.

\FloatBarrier
\subsubsection{From aligned translations to speech targets and AV extension}\label{sec:1.4.2}

Dates distinguish repository creation, conference publication and first preprint. The FLEURS-R repository dates to June 2024 and the preprint to August 2024. CS-FLEURS appeared at Interspeech in August 2025 and \mbox{on arXiv in September}.

\begingroup\surveyTableType
\setlength{\tabcolsep}{3.4pt}\setlength{\pIIAvailable}{\dimexpr\linewidth-8\tabcolsep\relax}
\setlength{\emergencystretch}{2em}\renewcommand{\arraystretch}{1.10}
\begin{longtable}{@{}>{\RaggedRight\arraybackslash}p{0.20999\pIIAvailable}>{\RaggedRight\arraybackslash}p{0.17003\pIIAvailable}>{\RaggedRight\arraybackslash}p{0.21998\pIIAvailable}>{\RaggedRight\arraybackslash}p{0.20000\pIIAvailable}>{\RaggedRight\arraybackslash}p{0.20000\pIIAvailable}@{}}
\pIIcaption{5}{Table 7.}{Speech translation: sources and scale}\\[3pt]
\toprule\rowcolor{surveytablehead}
{\bfseries \textbf{Dataset / date}} & {\bfseries \textbf{Languages / directions}} & {\bfseries \textbf{Scale}} & {\bfseries \textbf{Source}} & {\bfseries \textbf{Translation labels}} \\
\midrule\endfirsthead
\pIIcaption{5}{Table 7.}{Speech translation: sources and scale (continued)}\\[2pt]
\toprule\rowcolor{surveytablehead}
{\bfseries \textbf{Dataset / date}} & {\bfseries \textbf{Languages / directions}} & {\bfseries \textbf{Scale}} & {\bfseries \textbf{Source}} & {\bfseries \textbf{Translation labels}} \\
\midrule\endhead
\endfoot\bottomrule\endlastfoot
\textbf{Libri-trans}\par 2018.02 \cite{r53} & EN\ensuremath{\rightarrow}FR & \textasciitilde{}236 h, 131,395 segments from 1,408 chapters \mbox{in 247 books} & LibriSpeech recordings paired with public-domain books in French & Translations aligned with hunAlign plus targets produced by MT \\
\pIIrowrule
\textbf{Europarl-ST}\par 2019.11 \cite{r55} & Six European languages \mbox{in 30 directions} & \textasciitilde{}20-89 hours per direction across the \mbox{12 reported directions} & European Parliament debates held between 2008 and 2012 & Official transcripts \mbox{and human translations} \\
\pIIrowrule
\textbf{CoVoST 2}\par 2020.07 \cite{r54} & 21 languages\ensuremath{\rightarrow}EN, EN\ensuremath{\rightarrow}15 languages & \textasciitilde{}2,880 h & Common Voice crowdsourced read speech & Professional translation and automatic QC \\
\pIIrowrule
\textbf{VoxPopuli}\par 2021.01 \cite{r56} & 23 languages with interpretation reported on a 15 \mbox{by 15 grid} & \textasciitilde{}400k h unlabeled, 17.3k h interpretation-\allowbreak{}aligned, 467M-word LM text & European Parliament sessions held between 2009 and 2020 & Official transcripts plus weak targets from \mbox{the interpreters' speech} \\
\pIIrowrule
\textbf{Multilingual TEDx}\par 2021.02 \cite{r57} & 13 directions from eight source languages into EN, ES, FR, PT or IT & \textasciitilde{}765 h for ASR, 11-69 h per ST direction & Volunteer subtitles for audio from TEDx talks & Volunteer translations, multi-way \mbox{aligned with Vecalign} \\
\pIIrowrule
\textbf{BSTC}\par 2021.04 \cite{r58} & ZH\ensuremath{\rightarrow}EN & \textasciitilde{}68 hours, 237 talks, 39,832 sentences & Licensed Mandarin talks and lectures & Human transcription and translation + streaming ASR, 3 interpreters \mbox{on the test set} \\
\pIIrowrule
\textbf{CVSS}\par 2022.01 \cite{r61} & Speech in 21 languages translated into English speech & Source \textasciitilde{}1,153 h. Target CVSS-C 719 h / \mbox{CVSS-T 784 h} & Common Voice v4 audio from CoVoST 2 & CoVoST 2 human translations, normalized and synthesized by TTS \\
\pIIrowrule
\textbf{GigaST} \par 2022.04 \cite{r271} & English \ensuremath{\rightarrow} \mbox{German or Chinese} & About 10,000 h of English source audio shared \mbox{across both directions} & GigaSpeech recordings and English transcripts & Machine translations for training. Professional translations for testing \\
\pIIrowrule
\textbf{FLEURS}\par 2022.05 \cite{r59} & Parallel text \mbox{in 102 languages} & About 1,400 h: 2,009 sentences, each read by 3 speakers per language & FLoRes-101 parallel sentences read aloud & Inherently parallel text \\
\pIIrowrule
\textbf{MuAViC}\par 2023.03 \cite{r60} & Nine languages. Six directions from English, six to English & \textasciitilde{}1,200 h, 8,000+ speakers & LRS3-TED + mTEDx + raw TEDx videos & Human TED2020 translations and additional targets from M2M-100 \\
\pIIrowrule
\textbf{Seamless\allowbreak{}Align} \par 2023.08 \cite{r272} & Multiple languages aligned with English & First-\allowbreak{}release metadata represent approximately 270,000 h of alignments & Speech and text collections searched \mbox{for semantic matches} & Speech-text and speech-speech pairs mined automatically, not translated sentence by \mbox{sentence by people} \\
\pIIrowrule
\textbf{Magic\allowbreak{}Data-\allowbreak{}CLAM-\allowbreak{}MT} \par 2023.08 \mbox{(unverified) \cite{r273}} & Into Mandarin from Shanghainese or Cantonese. Into Chinese from English and other languages & Total hours and public \mbox{test split unverified} & Natural spoken conversations described \mbox{by the vendor} & Examples include transcripts and Chinese translations. Coverage and annotation \mbox{protocol are unverified} \\
\pIIrowrule
\textbf{FLEURS-R}\par 2024.06 \cite{r62} & 102 languages & \textasciitilde{}1,300 h at 24 kHz & Restores the \mbox{full FLEURS corpus} & Retains the parallel prompts \mbox{used in FLEURS} \\
\pIIrowrule
\textbf{Speech-\allowbreak{}MASSIVE} \par 2024.08 \cite{r94} & 12 source languages \ensuremath{\rightarrow} English \mbox{for ST evaluation} & 11,514 full-\allowbreak{}training examples each for German and French, 115 \mbox{per other language} & MASSIVE assistant requests read aloud \mbox{in several languages} & English source requests serve as references after localized \mbox{rewrites are excluded} \\
\pIIrowrule
\textbf{MOSEL (FBK-\allowbreak{}MT/\allowbreak{}mosel)} \par 2024.10 \cite{r274} & 24 official EU languages. Part of v2 has English targets & The original study reports about 950,000 h of speech, of which about 441,000 h have automatic transcripts & Aggregates open corpora, including VoxPopuli and Libri-Light & Mostly source-language transcripts. V2 adds English targets for some non-English \mbox{speech from VoxPopuli} \\
\pIIrowrule
\textbf{CS-FLEURS} \par 2025.08 \cite{r275} & 113 code-switching combinations \mbox{across 52 languages} & Four test sets, 128 h of synthetic training speech for 16 combinations & Mixed-\allowbreak{}language scripts built from FLEURS parallel sentences, then read or synthesized & Within-\allowbreak{}utterance code-\allowbreak{}switching tests ASR/ST. A language combination is not \mbox{a translation direction.} \\
\pIIendguard
\end{longtable}\endgroup

\pIITableNote{August 2023 remains unverified for MagicData-CLAM-MT: the vendor homepage is not a product release record. VoxPopuli, FLEURS, Libri-trans, CVSS, BSTC, GigaST and MOSEL use the first arXiv month. Europarl-ST hours refer only to the 12 directions tabulated in the paper.}

\begin{figure}[!htbp]
\centering
\includegraphics[width=\linewidth,height=.72\textheight,keepaspectratio]{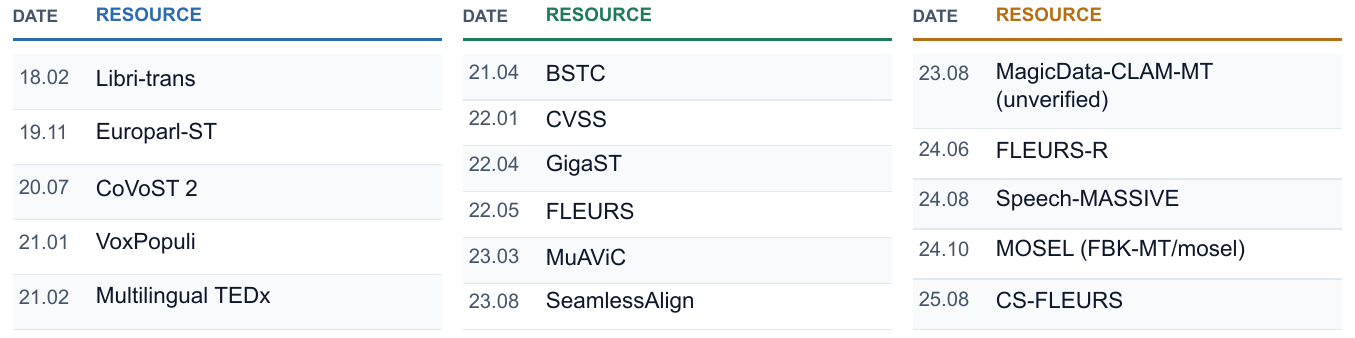}
\caption*{\textbf{Figure 11.}\enspace Speech translation: release chronology.}
\end{figure}

Figure 11 gives the public dates for all 16 resources in Table 7. Figure 12 identifies, for those same resources, which recordings, texts or splits were inherited and what was added. Table 8 groups the construction routes by the origin of the translation and the form of the target.

\noindent \textbf{Audio reuse} can change either side of the pair. CoVoST 2 \ensuremath{\rightarrow} CVSS retains the source audio, human English translations and splits. PnG NAT synthesizes the English target speech. FLEURS \ensuremath{\rightarrow} FLEURS-R uses Miipher to restore the source recordings without a new translation or split. Multilingual TEDx \ensuremath{\rightarrow} MuAViC contributes non-English audio and translations. MuAViC adds lip-region video from the original talks and uses other material, including LRS3-TED.

\begin{figure}[!htb]
\centering
\includegraphics[width=\linewidth,height=.72\textheight,keepaspectratio]{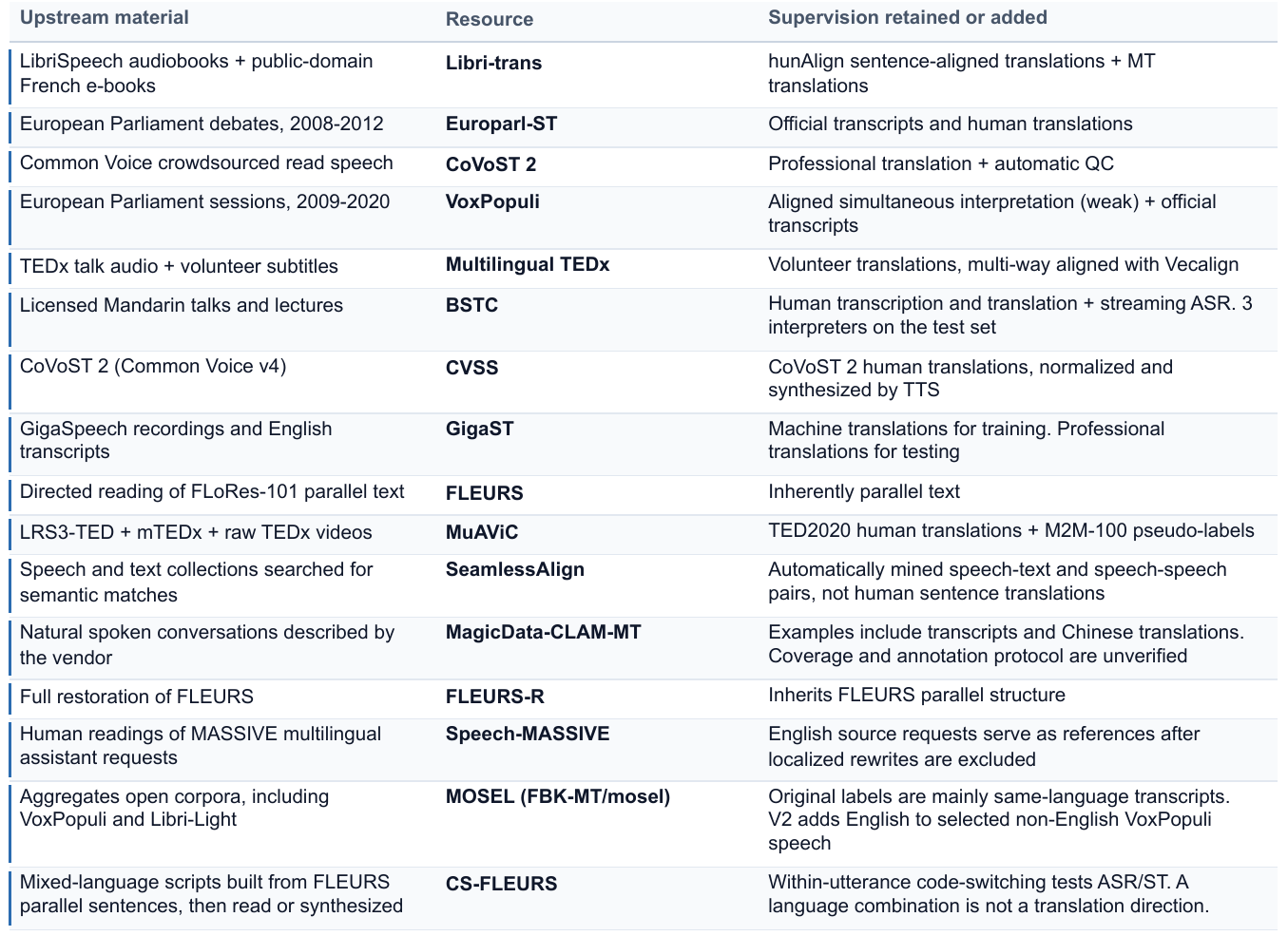}
\caption*{\textbf{Figure 12.}\enspace Speech translation: sources and supervision.}
\end{figure}

\pIILead{Shared setting, different recordings.} Europarl-ST aligns debates with official transcripts and translations. VoxPopuli also collects simultaneous interpretations. Both draw on European Parliament proceedings, but neither is shown as derived from the other. BSTC was independently built from licensed Mandarin talks and lectures, with interpretations in its test set. The published MagicData-CLAM-MT~\cite{r273} examples show natural dialogue with transcripts and translations, not a verified dependency on a particular public corpus.

\pIILead{Trace text and audio separately.} GigaST~\cite{r271} retains GigaSpeech~\cite{r13} recordings and transcripts but adds MT training labels. Speech-MASSIVE~\cite{r94} retains MASSIVE instructions but records new voices. CS-FLEURS~\cite{r275} uses FLEURS~\cite{r59} parallel sentences and splits: READ records human readings, XTTS uses original speaker audio as a voice reference, and MMS concatenates newly synthesized monolingual segments rather than excerpts from the original recordings. MOSEL~\cite{r274} aggregates VoxPopuli~\cite{r56} and other sources, chiefly adding transcripts. V2 adds English only to selected non-English VoxPopuli segments.

\noindent \textbf{A shared tool or method} does not establish data reuse. Libri-trans uses hunAlign to match audiobooks with published translations. Multilingual TEDx uses Vecalign for subtitles. SeamlessAlign~\cite{r272} uses SONAR to mine web speech and materials including NLLB-related text. It draws on the mining method used by SpeechMatrix, but that does not establish reuse of the VoxPopuli recordings mined by SpeechMatrix. Figure 12 therefore shows no such data link.

Libri-trans, Europarl-ST, and Multilingual TEDx automatically align existing speech with existing translations, adding almost no translation cost, but the translations are literary editions, official parliamentary translations, or volunteer subtitles, and may contain free renderings or mismatched segments. Alignment scores can flag mismatches. Source-side character error rate checks speech against its transcript, not the fidelity of a translation. BSTC, like CoVoST 2, is translated sentence by sentence by humans. These human references still require quality checks.

BSTC is the only Chinese-English dataset in this section built for simultaneous interpretation: its dev and test sets provide word-by-word incremental streaming transcripts and real-time ASR, and the test set adds interpretations by three professional interpreters, complementing the parliamentary interpretation in VoxPopuli. CVSS extends the target side from text to speech: CVSS-C uses a single voice for easier modeling, while CVSS-T transfers the source speaker's voice for research on voice-preserving speech-to-speech translation.

\begingroup\surveyTableType
\setlength{\tabcolsep}{3.4pt}\setlength{\pIIAvailable}{\dimexpr\linewidth-8\tabcolsep\relax}
\setlength{\emergencystretch}{2em}\renewcommand{\arraystretch}{1.10}
\begin{longtable}{@{}>{\RaggedRight\arraybackslash}p{0.17001\pIIAvailable}>{\RaggedRight\arraybackslash}p{0.19998\pIIAvailable}>{\RaggedRight\arraybackslash}p{0.25003\pIIAvailable}>{\RaggedRight\arraybackslash}p{0.18999\pIIAvailable}>{\RaggedRight\arraybackslash}p{0.18999\pIIAvailable}@{}}
\pIIcaption{5}{Table 8.}{Speech translation sources and target modalities}\\[3pt]
\toprule\rowcolor{surveytablehead}
{\bfseries \textbf{Route}} & {\bfseries \textbf{Representative datasets}} & {\bfseries \textbf{Translation / target acquisition}} & {\bfseries \textbf{Strengths}} & {\bfseries \textbf{Limitations}} \\
\midrule\endfirsthead
\pIIcaption{5}{Table 8.}{Speech translation sources and target modalities (continued)}\\[2pt]
\toprule\rowcolor{surveytablehead}
{\bfseries \textbf{Route}} & {\bfseries \textbf{Representative datasets}} & {\bfseries \textbf{Translation / target acquisition}} & {\bfseries \textbf{Strengths}} & {\bfseries \textbf{Limitations}} \\
\midrule\endhead
\endfoot\bottomrule\endlastfoot
\textbf{Existing speech + existing translations, auto-\allowbreak{}aligned} & Libri-trans, Europarl-ST, Multilingual TEDx & Public-\allowbreak{}domain translations, official parliamentary translations, or volunteer subtitles aligned with hunAlign, Gargantua, or Vecalign & Reuses existing translations across tens to hundreds of \mbox{hours of speech} & Directions depend on available translations. Source-side CER checks the transcript. Possible mistranslations or misaligned pairs need alignment evidence \mbox{or bilingual review.} \\
\pIIrowrule
\textbf{Existing speech + professional \mbox{translation}} & CoVoST 2, BSTC & Translators translate source transcripts \mbox{sentence by sentence} & Provides human reference text for \mbox{each source sentence} & Costly. Scale of tens to thousands of hours \\
\pIIrowrule
\textbf{Real simultaneous interpretation} & VoxPopuli and the BSTC test set & Parliamentary interpretation, or interpreters in \mbox{a mock conference} & Captures omission, compression, and latency of interpretation. Suits SI evaluation & An interpreter may omit or paraphrase speech rather than translate every word \\
\pIIrowrule
\textbf{Directed reading of parallel text} & FLEURS, FLEURS-R & FLEURS records readings of parallel sentences. FLEURS-R restores those recordings. There is no new \mbox{reading or translation.} & Several languages share \mbox{the same prompts} & Uniform read style. Scale limited \mbox{by recording cost} \\
\pIIrowrule
\textbf{Target speech synthesis and AV \mbox{extension}} & CVSS, MuAViC & CVSS synthesizes speech from human translations. MuAViC combines lip video and machine-translated targets & Pairs for translating speech into speech or translating with both sound and image & Uniform synthetic voice. Pseudo-\allowbreak{}labels carry translation noise \\
\pIIrowrule
\textbf{MT after \mbox{transcription}} & GigaST. Part \mbox{of MOSEL v2} & Translate a source-\allowbreak{}language transcript into \mbox{the target language} & Reuses the recording and adds \mbox{a translation target} & ASR errors can propagate into MT. Use independent reference translations to \mbox{evaluate the result} \\
\pIIrowrule
\textbf{Cross-\allowbreak{}corpus semantic mining} & Seamless\allowbreak{}Align & Retrieve speech-text or speech-speech neighbors in a shared embedding space & No need to commission a translation \mbox{for every clip} & Semantic similarity is not equivalence. Indices are \mbox{not raw audio} \\
\pIIrowrule
\textbf{Dialogue examples and task-label reuse} & Magic\allowbreak{}Data-\allowbreak{}CLAM-\allowbreak{}MT. Speech-\allowbreak{}MASSIVE & The former pairs dialogue with transcripts and translations. The latter \mbox{records existing instructions} & Tests natural dialogue or preservation of intent and slots & Vendor examples are not a public benchmark. Localized entities need \mbox{not translate literally} \\
\pIIrowrule
\textbf{Within-\allowbreak{}utterance code-\allowbreak{}switching} & CS-FLEURS & Mix parallel texts and obtain source speech by reading, synthesis or concatenation \mbox{of synthesized segments} & Varies the recording conditions for the same language pair & Neither read nor synthetic speech is spontaneous conversation. Report by source \\
\pIIendguard
\end{longtable}\endgroup

Libri-trans and BSTC each cover one direction. Europarl-ST covers 30 across 6 European languages. Multilingual TEDx has 8 non-English source languages and parallel test material for several directions.

\noindent \textbf{Training scale and scenario coverage} answer different questions. GigaST expands training with MT labels, which can reproduce translator errors. SeamlessAlign mines cross-language candidates, which can be related in topic without being translations. Speech-MASSIVE tests whether a translation preserves an assistant request and its slots. MagicData-CLAM-MT illustrates regional dialogue but lacks a verified public benchmark. CS-FLEURS tests what happens when a speaker changes languages within the same utterance.

\FloatBarrier
\subsubsection{Ten stages from speech alignment to translation labeling}\label{sec:1.4.3}

\begin{figure}[!htbp]
\centering
\includegraphics[width=\linewidth,height=.72\textheight,keepaspectratio]{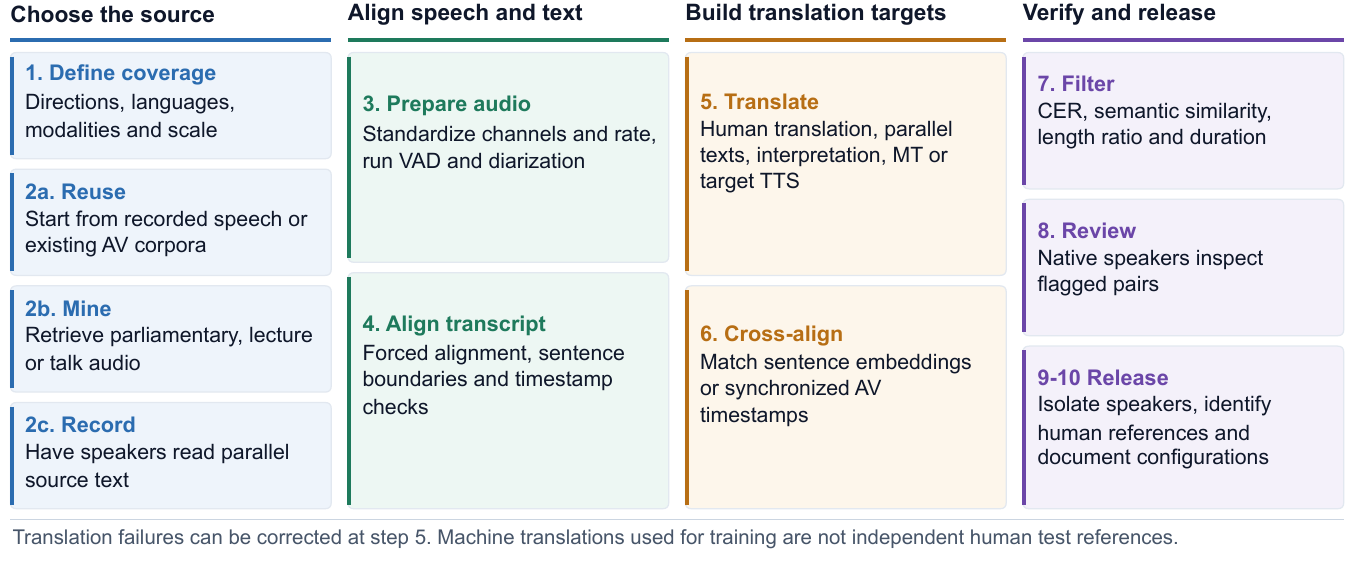}
\caption*{\textbf{Figure 13.}\enspace Speech translation: construction workflow.}
\end{figure}

Figure 13 summarizes ten stages for the 16 resources in Table 7. Its last box combines the evaluation splits in step 9 with packaging in step 10. Only records paired across languages supply translation targets.

\pIILead{(1) Task and coverage.} The source and labeling budget depend on whether translation is into English, out of English or parallel across many languages. The design also specifies the languages, whether video is available and \mbox{the planned corpus size}.

\pIILead{(2) Source data acquisition.} There are three common routes: (a) reusing existing corpora such as Common Voice, LibriSpeech, LRS3-TED, and Multilingual TEDx, (b) crawling or licensing public long-form audio and video such as European Parliament debates and sessions (Europarl-ST, VoxPopuli), TEDx talks (Multilingual TEDx), and Mandarin talks and lectures (BSTC), (c) recruiting native speakers to read sentences of an existing parallel text, as FLEURS does with FLoRes-101. The first two are top-down, large in scale but requiring later segmentation and alignment. The third is bottom-up, speech and text match exactly by construction, but at high cost and small scale.

\pIILead{(3) Audio preprocessing and segmentation.} This includes unifying sampling rate and encoding (e.g., 16 kHz mono), removing silence with voice activity detection (VAD), determining turn boundaries with speaker diarization, and cutting long audio into short segments suitable for batched training (e.g., \ensuremath{\leq} 20 s or 15-30 s).

\pIILead{(4) Speech-transcript alignment.} For data with original transcripts but coarse timestamps, an ASR model performs forced alignment, and the result is cut at punctuation into sentence-level audio-transcript pairs. Read-speech data correspond sentence by sentence by construction, so this step can be simplified.

\pIILead{(5) Translation labeling.} Human translators can supply new references or align an existing translation to the speech. Interpreters can omit details, and an MT system can introduce translation errors. GigaST therefore distinguishes machine targets for training from human references for testing. CVSS synthesizes human translations into target speech with TTS. For MOSEL, only records with a target-\allowbreak{}language translation provide direct ST supervision. A source-\allowbreak{}language transcript alone does not.

\pIILead{(6) Cross-lingual and cross-modal alignment.} When translations or target speech are not given sentence by sentence, sentence aligners (hunAlign, Gargantua) or multilingual sentence embeddings (e.g., LASER-based Vecalign) perform sentence-level matching to determine alignment boundaries. For multimodal data, video frames must also be precisely time-aligned with audio segments. SeamlessAlign does not start from neighboring sentences or subtitle pairs. It retrieves candidates in a cross-lingual embedding space. A retrieved pair can be related in meaning without either sentence translating the other.

\pIILead{(7) Automatic quality filtering.} Source-side CER can flag a mismatch between speech and transcript. Europarl-ST uses thresholds of 15\% or 20\%, depending on the language. Target-language perplexity screens for unusual wording, while cross-\allowbreak{}lingual similarity and length ratios can flag meaning shifts, omissions or truncation. None of these is a bilingual judgment of translation fidelity. Duration filters address the length of the clip rather than its meaning.

\pIILead{(8) Manual review or spot checks.} Some projects ask native speakers to review every pair. Others inspect only flagged items. Projects can replace a rejected translation, exclude it or leave a flag for downstream users.

\pIILead{(9) Splits and evaluation.} Separate speakers, talks or source sentences, as appropriate. For FLEURS derivatives, check upstream sentence IDs so that an original recording, its restored version and a synthetic variant cannot cross train/\allowbreak{}test boundaries. Use GigaST human references for translation quality. Report CS-FLEURS read speech, generative TTS and concatenated synthetic speech separately. Score Speech-MASSIVE translations on requests left after localized rewrites are excluded.

\pIILead{(10) Packaging and release.} Metadata can include the speaker, gender and accent. Separate configurations for ASR, ST, S2ST and language identification specify the recommended splits and identify rejected items.

MuAViC adds time-aligned lip images to speech, while FLEURS-R restores speech through denoising, dereverberation and bandwidth extension. These are dataset-specific operations, not an extra numbered stage in Figure 13. Neither operation, by itself, supplies a new translation.

\FloatBarrier
\subsubsection{Human translations, retrieved pairs and synthesized targets}\label{sec:1.4.4}

\begingroup\surveyTableType
\setlength{\tabcolsep}{3.4pt}\setlength{\pIIAvailable}{\dimexpr\linewidth-4\tabcolsep\relax}
\setlength{\emergencystretch}{2em}\renewcommand{\arraystretch}{1.10}
\begin{longtable}{@{}>{\RaggedRight\arraybackslash}p{0.15\pIIAvailable}>{\RaggedRight\arraybackslash}p{0.50\pIIAvailable}>{\RaggedRight\arraybackslash}p{0.35\pIIAvailable}@{}}
\pIIcaption{3}{Table 9.}{Speech translation: construction choices and trade-offs}\\[3pt]
\toprule\rowcolor{surveytablehead}
{\bfseries \textbf{Dataset / date}} & {\bfseries \textbf{Specific modifications}} & {\bfseries \textbf{Problems addressed}} \\
\midrule\endfirsthead
\pIIcaption{3}{Table 9.}{Speech translation: construction choices and trade-offs (continued)}\\[2pt]
\toprule\rowcolor{surveytablehead}
{\bfseries \textbf{Dataset / date}} & {\bfseries \textbf{Specific modifications}} & {\bfseries \textbf{Problems addressed}} \\
\midrule\endhead
\endfoot\bottomrule\endlastfoot
\textbf{Libri-trans}\par 2018.02 \cite{r53}\label{pair-en-9-1-0} & \pIICircled{1} Uses LibriSpeech audiobooks as source speech and collects the corresponding French e-books covering 1,818 chapters in 315 books from public-\allowbreak{}domain resources such as Gutenberg, Wikisource, and Gallica via DBpedia title translation, a public-\allowbreak{}domain catalog, and manual search & \pIICircled{1} No open source-speech/\allowbreak{}target-\allowbreak{}translation corpus over 100 h existed, hindering reproducible end-to-end ST \\
\pIIPairDivider{0.15}{pair-en-9-1-0}{pair-en-9-1-1}
\pIICarry{pair-en-9-1-0}{pair-en-9-1-1}{\textbf{Libri-trans}}{(continued)} & \pIICircled{2} Semi-\allowbreak{}automatically splits English and French books into chapters with regular expressions and verifies every chapter manually, yielding 1,423 usable \mbox{parallel chapters from 247 books} & \pIICircled{2} Readers covered only parts of books, so chapter-\allowbreak{}level correspondence must \mbox{be established first} \\
\pIIPairDivider{0.15}{pair-en-9-1-1}{pair-en-9-1-2}
\pIICarry{pair-en-9-1-1}{pair-en-9-1-2}{\textbf{Libri-trans}}{(continued)} & \pIICircled{3} Aligns sentences with hunAlign, extending the default LF Aligner dictionary to 128,000 entries, with NLTK sentence splitting, stemming, and reverse stemming & \pIICircled{3} Old French and free translation cause mismatched sentence length and wording, requiring stronger dictionaries \\
\pIIPairDivider{0.15}{pair-en-9-1-2}{pair-en-9-1-3}
\pIICarry{pair-en-9-1-2}{pair-en-9-1-3}{\textbf{Libri-trans}}{(continued)} & \pIICircled{4} Re-segments speech by the aligned English sentences and pairs it with French translations, giving 1,408 chapters, \textasciitilde{}236 h, and 131,395 segments & \pIICircled{4} LibriSpeech segments are cut at silences rather than sentence boundaries \\
\pIIPairDivider{0.15}{pair-en-9-1-3}{pair-en-9-1-4}
\pIICarry{pair-en-9-1-3}{pair-en-9-1-4}{\textbf{Libri-trans}}{(continued)} & \pIICircled{5} Each segment has an automatically aligned French translation and an MT output. The hunAlign \mbox{score can select higher-quality subsets} & \pIICircled{5} Provides a quality signal for filtering \\
\pIIPairDivider{0.15}{pair-en-9-1-4}{pair-en-9-1-5}
\pIICarry{pair-en-9-1-4}{pair-en-9-1-5}{\textbf{Libri-trans}}{(continued)} & \pIICircled{6} A manual check of selected chapters rates speech segmentation on a 1-3 scale and bilingual alignment on a 1-5 scale. The study reports that automatic alignment \mbox{scores correlate with those judgments} & \pIICircled{6} Human ratings provide a separate reference against which to compare an \mbox{automatic alignment score} \\
\pIIrowrule
\textbf{Europarl-ST}\par 2019.11 \cite{r55}\label{pair-en-9-2-0} & \pIICircled{1} Uses public European Parliament debate videos from 2008-2012 and the LinkedEP database to obtain each speech's speaker, official transcript, and translations, with a single speaker's intervention as the basic unit & \pIICircled{1} Few earlier talk corpora cover as many translation directions in one collection \\
\pIIPairDivider{0.15}{pair-en-9-2-0}{pair-en-9-2-1}
\pIICarry{pair-en-9-2-0}{pair-en-9-2-1}{\textbf{Europarl-ST}}{(continued)} & \pIICircled{2} Because official timestamps are inaccurate and often include neighboring speeches, applies LIUM SpkDiarization, keeps the longest same-\allowbreak{}speaker segment, and force-\allowbreak{}aligns it with the TLK decoder, discarding about 28\% \mbox{of the audio} & \pIICircled{2} Unreliable timestamps misalign \mbox{audio and transcripts} \\
\pIIPairDivider{0.15}{pair-en-9-2-1}{pair-en-9-2-2}
\pIICarry{pair-en-9-2-1}{pair-en-9-2-2}{\textbf{Europarl-ST}}{(continued)} & \pIICircled{3} Re-recognizes speeches and compares the ASR output with the transcript. CER thresholds are 15\% for French, German and Spanish and 20\% for English. Rejecting non-\allowbreak{}verbatim, missing or misaligned text removes about 60-80\% \mbox{of the original material} & \pIICircled{3} Official transcripts are not verbatim, and noisy samples contaminate \mbox{training and evaluation} \\
\pIIPairDivider{0.15}{pair-en-9-2-2}{pair-en-9-2-3}
\pIICarry{pair-en-9-2-2}{pair-en-9-2-3}{\textbf{Europarl-ST}}{(continued)} & \pIICircled{4} Splits sentences with Moses and aligns source and target with Gargantua. Sentences longer than 20 s are shortened using fast\_align word alignments & \pIICircled{4} Overly long sentences hinder training \\
\pIIPairDivider{0.15}{pair-en-9-2-3}{pair-en-9-2-4}
\pIICarry{pair-en-9-2-3}{pair-en-9-2-4}{\textbf{Europarl-ST}}{(continued)} & \pIICircled{5} Supplies both speech and sentence segments. Development and test sets each contain about 3 h and hold out speakers. Directions with the same source language \mbox{use the same evaluation speakers} & \pIICircled{5} Holding out speakers and using comparable splits helps distinguish language direction from speaker overlap \\
\pIIPairDivider{0.15}{pair-en-9-2-4}{pair-en-9-2-5}
\pIICarry{pair-en-9-2-4}{pair-en-9-2-5}{\textbf{Europarl-ST}}{(continued)} & \pIICircled{6} Covers 6 languages and 30 directions, released under CC BY-NC 4.0 & \pIICircled{6} Eases open research use \\
\pIIrowrule
\textbf{CoVoST 2}\par 2020.07 \cite{r54}\label{pair-en-9-3-0} & \pIICircled{1} Professional translators translate Common Voice transcripts. Each record contains source audio, the source transcript, its translation and the speaker ID & \pIICircled{1} Common Voice transcripts are in the source language. The added translations supply the missing target, and the four-field records retain speaker information \\
\pIIPairDivider{0.15}{pair-en-9-3-0}{pair-en-9-3-1}
\pIICarry{pair-en-9-3-0}{pair-en-9-3-1}{\textbf{CoVoST 2}}{(continued)} & \pIICircled{2} Directions expanded to 21 languages\ensuremath{\rightarrow}English and English\ensuremath{\rightarrow}15 languages, including low-\allowbreak{}resource languages such as Persian, Mongolian, and Welsh & \pIICircled{2} Scarcity of multilingual, especially low-\allowbreak{}resource, ST data \\
\pIIPairDivider{0.15}{pair-en-9-3-1}{pair-en-9-3-2}
\pIICarry{pair-en-9-3-1}{pair-en-9-3-2}{\textbf{CoVoST 2}}{(continued)} & \pIICircled{3} Samples 20 million OSCAR lines per target language for a Transformer Base LM with a 20K BPE vocabulary. English and Russian use existing models. Reviewers inspect translations with anomalous perplexity \mbox{and send failures for retranslation} & \pIICircled{3} Detects disfluent or wrong translations and repairs them by re-\allowbreak{}translation \mbox{rather than discarding} \\
\pIIPairDivider{0.15}{pair-en-9-3-2}{pair-en-9-3-3}
\pIICarry{pair-en-9-3-2}{pair-en-9-3-3}{\textbf{CoVoST 2}}{(continued)} & \pIICircled{4} Reuses the LASER cross-\allowbreak{}lingual similarity scoring of the original CoVoST to remove pairs with \mbox{large semantic deviation} & \pIICircled{4} Filters source-target semantic inconsistency caused by flawed source \mbox{text or mistranslation} \\
\pIIPairDivider{0.15}{pair-en-9-3-3}{pair-en-9-3-4}
\pIICarry{pair-en-9-3-3}{pair-en-9-3-4}{\textbf{CoVoST 2}}{(continued)} & \pIICircled{5} Heuristic filtering by character/\allowbreak{}word length ratio between source and translation & \pIICircled{5} Filters severe omissions, over-free translations, or truncated text \\
\pIIPairDivider{0.15}{pair-en-9-3-4}{pair-en-9-3-5}
\pIICarry{pair-en-9-3-4}{pair-en-9-3-5}{\textbf{CoVoST 2}}{(continued)} & \pIICircled{6} Samples whose source sentences lack context or are too ambiguous to translate accurately are flagged \mbox{rather than deleted} & \pIICircled{6} Users can retain incomplete records or filter out text that could not be translated \\
\pIIPairDivider{0.15}{pair-en-9-3-5}{pair-en-9-3-6}
\pIICarry{pair-en-9-3-5}{pair-en-9-3-6}{\textbf{CoVoST 2}}{(continued)} & \pIICircled{7} Proposes extended CoVoST Splits that re-include recordings of the same sentence by other speakers discarded in the original Common Voice split, while keeping subsets speaker-\allowbreak{}disjoint and assigning all recordings of \mbox{a sentence to one subset} & \pIICircled{7} The earlier split kept one recording per sentence. The revised speaker-\allowbreak{}disjoint split retains 2,270 h, or 78.8\%, compared with 1,273 h, or 44.2\%, and covers more \mbox{speakers and accents} \\
\pIIPairDivider{0.15}{pair-en-9-3-6}{pair-en-9-3-7}
\pIICarry{pair-en-9-3-6}{pair-en-9-3-7}{\textbf{CoVoST 2}}{(continued)} & \pIICircled{8} Official usage: train on the extended CoVoST Train. Validate and test on the original CV Dev/Test by default. Use the extended Dev/Test specifically \mbox{for multi-\allowbreak{}speaker robustness} & \pIICircled{8} Avoids distorted BLEU/WER from frequently repeated sentences in evaluation and provides a dedicated set \mbox{for speaker-\allowbreak{}robustness research} \\
\pIIrowrule
\textbf{VoxPopuli}\par 2021.01 \cite{r56}\label{pair-en-9-4-0} & \pIICircled{1} Crawls public records of European Parliament plenary and committee sessions from 2009-2020, obtaining both MEPs' original speech and simultaneous interpretation \mbox{into 24 official EU languages} & \pIICircled{1} Obtains large-scale, multilingual real speeches. Interpretation naturally provides a speech-\allowbreak{}to-\allowbreak{}speech parallel source \\
\pIIPairDivider{0.15}{pair-en-9-4-0}{pair-en-9-4-1}
\pIICarry{pair-en-9-4-0}{pair-en-9-4-1}{\textbf{VoxPopuli}}{(continued)} & \pIICircled{2} Session diarization uses pyannote.audio. The nearest turn boundary in $L_1$ distance replaces each coarse timestamp to form single-\allowbreak{}speaker paragraphs & \pIICircled{2} Incorrect time boundaries may clip the speaker or include part of the \mbox{next person's speech} \\
\pIIPairDivider{0.15}{pair-en-9-4-1}{pair-en-9-4-2}
\pIICarry{pair-en-9-4-1}{pair-en-9-4-2}{\textbf{VoxPopuli}}{(continued)} & \pIICircled{3} A TDS-ASG ASR model force-\allowbreak{}aligns paragraphs with official transcripts and cuts them at sentence-\allowbreak{}final punctuation into \ensuremath{\leq} 20-s sentences. Over-long sentences are cut at the longest internal silence & \pIICircled{3} Paragraphs averaging about 197 s are too long for GPU batch training \\
\pIIPairDivider{0.15}{pair-en-9-4-2}{pair-en-9-4-3}
\pIICarry{pair-en-9-4-2}{pair-en-9-4-3}{\textbf{VoxPopuli}}{(continued)} & \pIICircled{4} The same ASR model re-\allowbreak{}recognizes the segments. Only those with CER \ensuremath{\leq} 20\% against the official text are kept & \pIICircled{4} Removes erroneous samples caused by incomplete transcripts or alignment drift \\
\pIIPairDivider{0.15}{pair-en-9-4-3}{pair-en-9-4-4}
\pIICarry{pair-en-9-4-3}{pair-en-9-4-4}{\textbf{VoxPopuli}}{(continued)} & \pIICircled{5} Sorts speakers by cumulative duration and assigns short-\allowbreak{}duration speakers to the held-out sets first. The test set has at least 20 speakers and validation has at least 10. The speaker-\allowbreak{}disjoint split follows an 18:1:1 ratio & \pIICircled{5} Improves speaker diversity of evaluation sets and avoids speaker leakage \\
\pIIPairDivider{0.15}{pair-en-9-4-4}{pair-en-9-4-5}
\pIICarry{pair-en-9-4-4}{pair-en-9-4-5}{\textbf{VoxPopuli}}{(continued)} & \pIICircled{6} \textbf{Unlabeled subset}: auditok cuts original and interpreted speech into 15-30 s segments with at most 2 s of continuous silence. Removing pure silence discards about 16\% and leaves about 400K h in 23 languages & \pIICircled{6} The speech segments support self-supervised models such as wav2vec 2.0 and semi-supervised training without \mbox{retaining long silences} \\
\pIIPairDivider{0.15}{pair-en-9-4-5}{pair-en-9-4-6}
\pIICarry{pair-en-9-4-5}{pair-en-9-4-6}{\textbf{VoxPopuli}}{(continued)} & \pIICircled{7} \textbf{Speech-\allowbreak{}to-\allowbreak{}speech interpretation alignment:} Compares spectrograms to exclude relays of the original audio. ASR with a language model decodes the interpretation, and forced alignment supplies word times. Candidate word pairs lie within 5 s of the source sentence time. LASER cosine similarity selects the pair before adjacent boundaries are refined. Pairs scoring below 0.75 are discarded & \pIICircled{7} Interpretation has audio but no official text, with onset delays and direct relays of original speech, so it cannot be aligned directly. The procedure automatically yields 17.3K h of aligned interpretation across 15×15 directions, and thresholding removes about 12\% of \mbox{deviations caused by ASR errors} \\
\pIIPairDivider{0.15}{pair-en-9-4-6}{pair-en-9-4-7}
\pIICarry{pair-en-9-4-6}{pair-en-9-4-7}{\textbf{VoxPopuli}}{(continued)} & \pIICircled{8} Human transcribers mark the words and their times in 400 h of English interpretation, providing a \mbox{reference for evaluation} & \pIICircled{8} Provides a reliable reference for evaluating automatic alignment and \mbox{ASR decoding accuracy} \\
\pIIPairDivider{0.15}{pair-en-9-4-7}{pair-en-9-4-8}
\pIICarry{pair-en-9-4-7}{pair-en-9-4-8}{\textbf{VoxPopuli}}{(continued)} & \pIICircled{9} Sentence-\allowbreak{}aligned ``source text-target interpreted speech'' pairs are used in reverse to construct weakly supervised ``target speech \ensuremath{\rightarrow} source text'' ST data & \pIICircled{9} Simultaneous interpretation adds training targets without commissioning new translations. An interpreter may summarize or omit speech, so the supervision is weak \\
\pIIPairDivider{0.15}{pair-en-9-4-8}{pair-en-9-4-9}
\pIICarry{pair-en-9-4-8}{pair-en-9-4-9}{\textbf{VoxPopuli}}{(continued)} & \pIICircled{10} Combines training transcripts with 1996-2011 EuroParl text, splits sentences and removes bracketed notes. Numbers are spelled out, punctuation other than apostrophes is removed, and text is lowercased. The resulting \mbox{LM corpus has 467M words} & \pIICircled{10} Provides an in-domain LM for ASR decoding of interpretation, improving decoding \mbox{and alignment quality} \\
\pIIrowrule
\textbf{Multilingual TEDx}\par 2021.02 \cite{r57}\label{pair-en-9-5-0} & \pIICircled{1} Uses TEDx talks in 8 non-English source languages, including only talks with a source-\allowbreak{}language ID and source subtitles, and releases only directions with at least 10 h \mbox{of translated speech} & \pIICircled{1} Most large ST corpora have English source speech. \mbox{Few start from another language} \\
\pIIPairDivider{0.15}{pair-en-9-5-0}{pair-en-9-5-1}
\pIICarry{pair-en-9-5-0}{pair-en-9-5-1}{\textbf{Multilingual TEDx}}{(continued)} & \pIICircled{2} Splits VTT subtitles into sentences with the unsupervised Punkt detector and fixes the source-side segmentation so that a talk has the same segments for ASR and \mbox{all translation directions} & \pIICircled{2} Subtitles are split by screen length, \mbox{not sentence boundaries} \\
\pIIPairDivider{0.15}{pair-en-9-5-1}{pair-en-9-5-2}
\pIICarry{pair-en-9-5-1}{pair-en-9-5-2}{\textbf{Multilingual TEDx}}{(continued)} & \pIICircled{3} Aligns windows of 1-20 concatenated target subtitles to source sentences with Vecalign with LASER embeddings, disallowing null-\allowbreak{}aligned source sentences, \mbox{to obtain multi-way parallel alignment} & \pIICircled{3} Per-\allowbreak{}direction alignment gives inconsistent segmentations of the same talk, complicating analysis of multilingual transfer \\
\pIIPairDivider{0.15}{pair-en-9-5-2}{pair-en-9-5-3}
\pIICarry{pair-en-9-5-2}{pair-en-9-5-3}{\textbf{Multilingual TEDx}}{(continued)} & \pIICircled{4} Trains speaker-\allowbreak{}adapted HMM-GMM models in Kaldi for forced alignment, with WikiPron lexicons and Phonetisaurus G2P for missing words, and segments \mbox{audio by sentence} & \pIICircled{4} Reliance on third-party forced aligners limits language extension \\
\pIIPairDivider{0.15}{pair-en-9-5-3}{pair-en-9-5-4}
\pIICarry{pair-en-9-5-3}{pair-en-9-5-4}{\textbf{Multilingual TEDx}}{(continued)} & \pIICircled{5} Excludes 13 talks identified as singing after screening for weak punctuation. Validation and test each hold out whole talks totaling about 1,000 utterances and 2 h. ASR and translation share these evaluation sets & \pIICircled{5} Avoids contamination between ASR \mbox{and ST evaluation} \\
\pIIPairDivider{0.15}{pair-en-9-5-4}{pair-en-9-5-5}
\pIICarry{pair-en-9-5-4}{pair-en-9-5-5}{\textbf{Multilingual TEDx}}{(continued)} & \pIICircled{6} Open-\allowbreak{}sources the construction code. Released under CC BY-NC-ND 4.0 & \pIICircled{6} The released code can be applied to further languages and talks \\
\pIIrowrule
\textbf{BSTC}\par 2021.04 \cite{r58}\label{pair-en-9-6-0} & \pIICircled{1} Manually transcribes \textasciitilde{}68 h of Mandarin speech from licensed talks and lectures and translates it into English sentence by sentence. Transcripts keep fillers such as 嗯 and 呃 and unconscious repetitions, \mbox{while translations omit these disfluencies} & \pIICircled{1} Only about 30 h of public Mandarin-to-English speech translation data \\
\pIIPairDivider{0.15}{pair-en-9-6-0}{pair-en-9-6-1}
\pIICarry{pair-en-9-6-0}{pair-en-9-6-1}{\textbf{BSTC}}{(continued)} & \pIICircled{2} For the training set, segments sentences before recognition and provides top-5 SMLTA streaming ASR hypotheses per sentence, which also form \mbox{transcript-ASR correction pairs} & \pIICircled{2} Exposes the translation model to recognition errors during training \\
\pIIPairDivider{0.15}{pair-en-9-6-1}{pair-en-9-6-2}
\pIICarry{pair-en-9-6-1}{pair-en-9-6-2}{\textbf{BSTC}}{(continued)} & \pIICircled{3} Development and test preserve full talks for simultaneous interpretation, with incremental word-\allowbreak{}by-\allowbreak{}word transcripts and real-time ASR rather than pre-cut sentences & \pIICircled{3} Makes evaluation match the streaming input of SI systems \\
\pIIPairDivider{0.15}{pair-en-9-6-2}{pair-en-9-6-3}
\pIICarry{pair-en-9-6-2}{pair-en-9-6-3}{\textbf{BSTC}}{(continued)} & \pIICircled{4} Has three interpreters with 4-9 years of experience interpret the six test talks in a mock conference, with human evaluation of acceptability on a 3-level scale & \pIICircled{4} Provides a human interpretation baseline and reveals the gap between interpreting omissions and BLEU \\
\pIIPairDivider{0.15}{pair-en-9-6-3}{pair-en-9-6-4}
\pIICarry{pair-en-9-6-3}{pair-en-9-6-4}{\textbf{BSTC}}{(continued)} & \pIICircled{5} Splits by talk: train 215 talks / 37,901 sentences, dev 16 / 956, test 6 / 975. The test set has one human translation and three interpretations, i.e., four references & \pIICircled{5} Holds out complete talks. Multiple references cover different acceptable renderings \\
\pIIrowrule
\textbf{CVSS}\par 2022.01 \cite{r61}\label{pair-en-9-7-0} & \pIICircled{1} Reuses CoVoST 2 in all 21 directions into English, without collecting new source speech. The roughly 1,153 h of source audio come from Common Voice v4 & \pIICircled{1} Public parallel corpora directly usable for S2ST are extremely scarce \\
\pIIPairDivider{0.15}{pair-en-9-7-0}{pair-en-9-7-1}
\pIICarry{pair-en-9-7-0}{pair-en-9-7-1}{\textbf{CVSS}}{(continued)} & \pIICircled{2} Removes empty audio files and uses VAD to filter recordings without human voice, 133 recordings in total & \pIICircled{2} CoVoST 2 contains empty files and recordings without voice \\
\pIIPairDivider{0.15}{pair-en-9-7-1}{pair-en-9-7-2}
\pIICarry{pair-en-9-7-1}{pair-en-9-7-2}{\textbf{CVSS}}{(continued)} & \pIICircled{3} Verbalizes non-\allowbreak{}standard words such as numbers, currencies, dates, and abbreviations with a WFST-based text normalizer and releases lowercased, punctuation-\allowbreak{}free normalized translations to standardize S2ST evaluation & \pIICircled{3} Inconsistent text normalization across works makes evaluation incomparable \\
\pIIPairDivider{0.15}{pair-en-9-7-2}{pair-en-9-7-3}
\pIICarry{pair-en-9-7-2}{pair-en-9-7-3}{\textbf{CVSS}}{(continued)} & \pIICircled{4} \textbf{CVSS-C}: synthesizes all English target speech in a single voice from LibriTTS speaker 3983 with PnG NAT trained on LibriTTS, totaling 719 h & \pIICircled{4} One clean voice removes variation in target speaker identity \\
\pIIPairDivider{0.15}{pair-en-9-7-3}{pair-en-9-7-4}
\pIICarry{pair-en-9-7-3}{pair-en-9-7-4}{\textbf{CVSS}}{(continued)} & \pIICircled{5} \textbf{CVSS-T}: adds a Conformer speaker encoder to PnG NAT for zero-shot cross-\allowbreak{}lingual voice transfer so that translation speech keeps the source speaker's voice, \mbox{totaling 784 h} & \pIICircled{5} Tests whether translated speech retains characteristics of the source speaker's voice \\
\pIIPairDivider{0.15}{pair-en-9-7-4}{pair-en-9-7-5}
\pIICarry{pair-en-9-7-4}{pair-en-9-7-5}{\textbf{CVSS}}{(continued)} & \pIICircled{6} Outputs 24 kHz mono WAV, follows the CoVoST 2 splits, and is released under CC BY 4.0 & \pIICircled{6} Results are directly comparable \mbox{with CoVoST 2} \\
\pIIrowrule
\textbf{FLEURS}\par 2022.05 \cite{r59}\label{pair-en-9-8-0} & \pIICircled{1} Uses 2,009 parallel sentences from the public FLoRes-101 dev and devtest sets. The collection covers 102 languages, 17 language families and 27 scripts & \pIICircled{1} Multilingual speech corpora lack an N-way parallel structure with identical content across languages, hindering fair cross-\allowbreak{}lingual comparison. The official FLoRes-101 test set is not public, so only the public part \mbox{can be used} \\
\pIIPairDivider{0.15}{pair-en-9-8-0}{pair-en-9-8-1}
\pIICarry{pair-en-9-8-0}{pair-en-9-8-1}{\textbf{FLEURS}}{(continued)} & \pIICircled{2} Bottom-up collection: native speakers read on-screen sentences one by one, instead of collecting long audio and aligning it automatically & \pIICircled{2} Recording the prompt avoids mismatches from automatically segmenting and aligning speech with text \\
\pIIPairDivider{0.15}{pair-en-9-8-1}{pair-en-9-8-2}
\pIICarry{pair-en-9-8-1}{pair-en-9-8-2}{\textbf{FLEURS}}{(continued)} & \pIICircled{3} Three native speakers read each sentence in each language & \pIICircled{3} Increases acoustic diversity. Each language has about 6,027 clips in principle \\
\pIIPairDivider{0.15}{pair-en-9-8-2}{pair-en-9-8-3}
\pIICarry{pair-en-9-8-2}{pair-en-9-8-3}{\textbf{FLEURS}}{(continued)} & \pIICircled{4} Splits 2,009 sentences into 1,509 training, 150 development and 350 test prompts. Speakers are also held \mbox{out across splits} & \pIICircled{4} Held-out speakers separate few-shot transfer from recognition of familiar voices \\
\pIIPairDivider{0.15}{pair-en-9-8-3}{pair-en-9-8-4}
\pIICarry{pair-en-9-8-3}{pair-en-9-8-4}{\textbf{FLEURS}}{(continued)} & \pIICircled{5} Native reviewers listen to every clip, checking omissions, misreadings, swallowed sounds, hesitations, heavy accent deviations, background noise, electrical hum, pops, and truncation. About 21.5\% of initial \mbox{recordings are discarded} & \pIICircled{5} Listening checks for deviations from the shared prompt and for audible defects \mbox{in each reading} \\
\pIIPairDivider{0.15}{pair-en-9-8-4}{pair-en-9-8-5}
\pIICarry{pair-en-9-8-4}{pair-en-9-8-5}{\textbf{FLEURS}}{(continued)} & \pIICircled{6} Packaged as a multi-task benchmark: ASR, 102-way language ID, bidirectional speech-text retrieval, and \mbox{speech translation (ST/S2ST)} & \pIICircled{6} One corpus supports evaluation of many speech tasks across 102 languages. Speech and text of any two languages can be paired directly into end-to-end translation data \\
\pIIrowrule
\textbf{FLEURS-R}\par 2024.06 \cite{r62}\label{pair-en-9-9-0} & \pIICircled{1} No new collection: full generative speech restoration and super-\allowbreak{}resolution of the existing corpus, raising the sampling rate from 16 kHz to 24 kHz while removing background noise and room reverberation & \pIICircled{1} Restores about 1,300 h of low-rate FLEURS audio affected by noise and reverberation. This supplies higher-fidelity TTS examples for low-resource languages \\
\pIIPairDivider{0.15}{pair-en-9-9-0}{pair-en-9-9-1}
\pIICarry{pair-en-9-9-0}{pair-en-9-9-1}{\textbf{FLEURS-R}}{(continued)} & \pIICircled{2} Replaces the English-\allowbreak{}only Miipher extractor w2v-BERT with Google's 2B-\allowbreak{}parameter USM, pretrained on 12 million hours in more than 300 languages. The restoration system uses layer 13 of 32 without fine-tuning USM & \pIICircled{2} Miipher supports only English and cannot handle 102 languages. Not fine-tuning retains original voices, and intermediate layers avoid losing local \mbox{acoustic detail in deep features} \\
\pIIPairDivider{0.15}{pair-en-9-9-1}{pair-en-9-9-2}
\pIICarry{pair-en-9-9-1}{pair-en-9-9-2}{\textbf{FLEURS-R}}{(continued)} & \pIICircled{3} Drops Miipher's speaker encoder and PnG-BERT text encoder so restoration uses only acoustic features & \pIICircled{3} Pilot experiments showed USM intermediate features retain sufficient acoustic and semantic information. Extra text or speaker conditioning did not improve reconstruction and is hard to \mbox{adapt across a hundred languages} \\
\pIIPairDivider{0.15}{pair-en-9-9-2}{pair-en-9-9-3}
\pIICarry{pair-en-9-9-2}{pair-en-9-9-3}{\textbf{FLEURS-R}}{(continued)} & \pIICircled{4} DF-\allowbreak{}Conformer predicts clean features without reverberation. WaveFit converts them to high-\allowbreak{}fidelity \mbox{audio without autoregressive decoding} & \pIICircled{4} Completes feature denoising and waveform reconstruction, outputting audio usable \mbox{for high-\allowbreak{}definition synthesis} \\
\pIIPairDivider{0.15}{pair-en-9-9-3}{pair-en-9-9-4}
\pIICarry{pair-en-9-9-3}{pair-en-9-9-4}{\textbf{FLEURS-R}}{(continued)} & \pIICircled{5} The multilingual ASR model Maestro-U transcribes restored audio. Comparing CER and transcript consistency identifies failed restorations or severe artifacts, and a reject list is released with the dataset & \pIICircled{5} Generative restoration occasionally produces artifacts, swallowed words, or wrong words. A released list instead of deletion lets researchers filter as needed \\
\pIIPairDivider{0.15}{pair-en-9-9-4}{pair-en-9-9-5}
\pIICarry{pair-en-9-9-4}{pair-en-9-9-5}{\textbf{FLEURS-R}}{(continued)} & \pIICircled{6} CER compares transcripts before and after restoration. SQuId predicts MOS. Neither directly measures \mbox{what a human listener understood} & \pIICircled{6} Mean CER is about 9.7\%, with a marked drop in 32\% of languages. Predicted MOS rises by about 0.2 overall, with larger gains \mbox{on short sentences} \\
\pIIPairDivider{0.15}{pair-en-9-9-5}{pair-en-9-9-6}
\pIICarry{pair-en-9-9-5}{pair-en-9-9-6}{\textbf{FLEURS-R}}{(continued)} & \pIICircled{7} Strictly preserves FLEURS train/\allowbreak{}dev/\allowbreak{}test splits and parallel sentence mapping. Released under CC-BY-4.0 & \pIICircled{7} Maintains the N-way parallel structure for comparison with FLEURS and extends use to TTS, VC, and S2ST \\
\pIIrowrule
\textbf{MuAViC}\par 2023.03 \cite{r60}\label{pair-en-9-10-0} & \pIICircled{1} Two technical routes: the English part reuses LRS3-TED audio-video and human transcripts totaling about 437 h. The non-English part reuses mTEDx audio, human transcripts, and existing English translations. Original splits are kept for both & \pIICircled{1} Lack of a multilingual open benchmark for audio-\allowbreak{}visual speech translation (AVST). The result is an AV corpus of 9 languages, about 1,200 h, and 8,000+ speakers, supporting 6 EN\ensuremath{\rightarrow}X and 6 X\ensuremath{\rightarrow}EN directions \\
\pIIPairDivider{0.15}{pair-en-9-10-0}{pair-en-9-10-1}
\pIICarry{pair-en-9-10-0}{pair-en-9-10-1}{\textbf{MuAViC}}{(continued)} & \pIICircled{2} Matches English source text to TED2020 human translations into Greek, Spanish, French, Italian, Portuguese and Russian. Development and test require exact matches. For training, it splits at punctuation when segment counts agree, lowercases and strips punctuation, then \mbox{matches the normalized segments exactly} & \pIICircled{2} Exact source-text matches connect evaluation clips to existing reference translations. Fuzzy matching recovers additional training pairs despite punctuation \mbox{or segmentation differences} \\
\pIIPairDivider{0.15}{pair-en-9-10-1}{pair-en-9-10-2}
\pIICarry{pair-en-9-10-1}{pair-en-9-10-2}{\textbf{MuAViC}}{(continued)} & \pIICircled{3} For non-English, raw videos of the corresponding TEDx talks are downloaded. Following LRS3-TED preprocessing, face detection, lip landmark tracking, and mouth-\allowbreak{}region cropping are performed and aligned with \mbox{mTEDx audio segments by timestamp} & \pIICircled{3} mTEDx has audio only and cannot support multilingual AV speech \mbox{recognition and translation} \\
\pIIPairDivider{0.15}{pair-en-9-10-2}{pair-en-9-10-3}
\pIICarry{pair-en-9-10-2}{pair-en-9-10-3}{\textbf{MuAViC}}{(continued)} & \pIICircled{4} Uses the 418M-parameter M2M-100 model with default decoding for training items without human translations. These include English segments unmatched in TED2020 and segments in 6 other languages without \mbox{an English translation} & \pIICircled{4} Human translations are incomplete. Pseudo-\allowbreak{}labels make all training data usable for end-to-end translation \\
\pIIPairDivider{0.15}{pair-en-9-10-3}{pair-en-9-10-4}
\pIICarry{pair-en-9-10-3}{pair-en-9-10-4}{\textbf{MuAViC}}{(continued)} & \pIICircled{5} Dev and Test for all tasks are 100\% human-\allowbreak{}labeled \mbox{with no pseudo-\allowbreak{}labels} & \pIICircled{5} Uses machine translations in training but not as references for the evaluation sets \\
\pIIPairDivider{0.15}{pair-en-9-10-4}{pair-en-9-10-5}
\pIICarry{pair-en-9-10-4}{pair-en-9-10-5}{\textbf{MuAViC}}{(continued)} & \pIICircled{6} Speakers isolated by talk ID. Each test set has at least 0.5 h and 7 speakers. Arabic and German are excluded from AV translation for lack of pairs & \pIICircled{6} Holding out talks limits shared material. Duration and speaker minima determine which directions have enough paired \mbox{data for testing} \\
\pIIPairDivider{0.15}{pair-en-9-10-5}{pair-en-9-10-6}
\pIICarry{pair-en-9-10-5}{pair-en-9-10-6}{\textbf{MuAViC}}{(continued)} & \pIICircled{7} Segments shorter than 0.2 s or longer than 20 s are removed in preprocessing scripts and baselines & \pIICircled{7} Limits the segment durations used by the baseline rather than assuming that all lengths train equally well \\
\pIIrowrule
\textbf{GigaST} · \mbox{2022.04 \cite{r271}} & \pIICircled{1} Reuses the audio and transcripts, translates training text automatically, and commissions test references. & \pIICircled{1} The two directions share audio hours. Human test translations provide a reference independent of the training translator \\
\pIIrowrule
\textbf{Seamless\allowbreak{}Align} · 2023.08 \cite{r272} & \pIICircled{1} Cross-\allowbreak{}lingual embeddings retrieve candidates across collections. The first release published alignment metadata. & \pIICircled{1} A related pair need not be a translation. Published indices do not grant access to \mbox{the underlying recordings} \\
\pIIrowrule
\textbf{Magic\allowbreak{}Data-\allowbreak{}CLAM-\allowbreak{}MT} · 2023.08 \mbox{(unverified) \cite{r273}} & \pIICircled{1} Vendor examples illustrate dialogue in regional varieties. No fixed public split, total hours or item-level \mbox{license was verified.} & \pIICircled{1} Relevant to natural speech when properly licensed. Do not present it as a \mbox{reproducible public benchmark.} \\
\pIIrowrule
\textbf{Speech-\allowbreak{}MASSIVE} · 2024.08 \cite{r94} & \pIICircled{1} Adds recordings while retaining intents and slots. Filters localized requests for foreign-\allowbreak{}to-\allowbreak{}English ST evaluation. & \pIICircled{1} Score whether the action and location survive translation. Localized place names need not be literal translations \\
\pIIrowrule
\textbf{MOSEL (FBK-\allowbreak{}MT/\allowbreak{}mosel)} · 2024.10 \cite{r274} & \pIICircled{1} The original study expands transcripts with Whisper. Version 2 adds English translations only to a filtered subset of non-English VoxPopuli transcripts. & \pIICircled{1} Select records with an English translation for ST and report their hours separately. Total corpus and ASR hours are \mbox{not translation hours.} \\
\pIIrowrule
\textbf{CS-FLEURS} · 2025.08 \cite{r275} & \pIICircled{1} Builds four test sets via human reading, generative TTS or concatenated synthesis. Adds training speech \mbox{for fewer combinations.} & \pIICircled{1} Report read and synthetic conditions separately, distinguish seen and unseen combinations, and do not equate scripted \mbox{and spontaneous switching.} \\
\pIIendguard
\end{longtable}\endgroup

\pIIsummary{\textbf{Summary.} \textbf{Identify the target before comparing hours.} GigaST scales English-to-German and English-to-Chinese training. SeamlessAlign offers mined pairs that need spot checks. Compare FLEURS with FLEURS-R for fidelity at fixed content. Use CS-FLEURS for code-switching, Speech-MASSIVE for assistant requests, and MagicData-CLAM-MT examples for regional dialogue. MOSEL transcripts are not translations: count only records with cross-language targets. Report how translations were obtained, whether speech is synthetic, and whether upstream material overlaps.}

\FloatBarrier
\subsection{Audio Processing and Generation Data}\label{sec:1.5}

\FloatBarrier
\subsubsection{Clean sources and controlled degradation: form and roles in training}\label{sec:1.5.1}

Audio processing and generation datasets mainly serve speech separation, speech enhancement and dereverberation, speech quality assessment, audio-effect recognition, automatic piano transcription, music source separation, singing voice synthesis (SVS), multi-singer vocoders, and voice conversion. The reference depends on the quality of the clean source. EARS~\cite{r63}, Opencpop and M4Singer~\cite{r64} use recordings made in anechoic chambers or professional studios. Other collections select clean speech from WSJ0, the LibriSpeech clean subset or Libriheavy.

A known mixing or degradation operation can produce a reference for each sample. Multi-speaker time-domain summation, mixing with real environmental noise, room impulse response (RIR) convolution, post-production effect chains, and resampling, quantization, and lossy-codec degradation yield exactly paired inputs and targets at the sample level. An uncontrolled mixture alone does not reveal its clean sources. Separately recorded stems can supply real reference tracks when they are synchronized with the mixture.

Supervision extends beyond isolated stem waveforms to audio-MIDI alignment with about 3 ms precision, phone/\allowbreak{}syllable boundaries and scores, 2,520-class effect-preset tuples, 11-dimensional perceptual quality descriptions, and coexisting discrete and continuous emotion attributes.

Splits are usually disjoint by speaker, acoustic scene, piece, or song, often with out-of-domain (OOD) test sets to measure generalization. Copyright restrictions can require distribution of source resources and construction scripts instead of finished mixtures. Standard variants specify sampling rates and minimum or maximum length alignment for reproduction and comparison. Scale varies widely, from a 5.2-hour finely labeled single-singer corpus (Opencpop~\cite{r73}) to 20,000 hours of simulated conversational mixtures (LibriheavyMix~\cite{r65}) and 5,049 hours of in-the-wild podcast speech (NaturalVoices~\cite{r66}).

In training these datasets provide explicit acoustic supervision: mixture-source and degraded-clean pairs teach models to decompose and restore sound. Alignments between audio and symbols (MIDI, phones, scores) establish bidirectional mappings between acoustic and symbolic levels, supporting transcription and controllable generation, and quality, effect, emotion, and speaker labels give models fine-grained low-level acoustic perception and attribute control. Compared with ASR corpora centered on semantic transcription, these data focus on the physical and perceptual properties of sound itself and are the main source of high-fidelity reconstruction, robust perception, and controllable generation during pretraining and task training.

\FloatBarrier
\subsubsection{The separation backbone, reused noise, and music and singing branches}\label{sec:1.5.2}

\begingroup\surveyTableType
\setlength{\tabcolsep}{3.4pt}\setlength{\pIIAvailable}{\dimexpr\linewidth-8\tabcolsep\relax}
\setlength{\emergencystretch}{2em}\renewcommand{\arraystretch}{1.10}
\begin{longtable}{@{}>{\RaggedRight\arraybackslash}p{0.20\pIIAvailable}>{\RaggedRight\arraybackslash}p{0.20\pIIAvailable}>{\RaggedRight\arraybackslash}p{0.15\pIIAvailable}>{\RaggedRight\arraybackslash}p{0.22\pIIAvailable}>{\RaggedRight\arraybackslash}p{0.23\pIIAvailable}@{}}
\pIIcaption{5}{Table 10.}{Audio processing and generation: sources and scale}\\[3pt]
\toprule\rowcolor{surveytablehead}
{\bfseries \textbf{Dataset / date}} & {\bfseries \textbf{Task}} & {\bfseries \textbf{Paradigm}} & {\bfseries \textbf{Scale}} & {\bfseries \textbf{Main sources}} \\
\midrule\endfirsthead
\pIIcaption{5}{Table 10.}{Audio processing and generation: sources and scale (continued)}\\[2pt]
\toprule\rowcolor{surveytablehead}
{\bfseries \textbf{Dataset / date}} & {\bfseries \textbf{Task}} & {\bfseries \textbf{Paradigm}} & {\bfseries \textbf{Scale}} & {\bfseries \textbf{Main sources}} \\
\midrule\endhead
\endfoot\bottomrule\endlastfoot
\textbf{WSJ0-2mix}\par 2015.08 \cite{r67} & Separating voices \mbox{from one channel} & Simulation & 101 train/val speakers, 18 unseen test speakers & WSJ0 clean read speech \\
\pIIrowrule
\textbf{MAESTRO}\par 2018.10 \cite{r68} & Transcribing and generating piano music & Record and label & About 200 h of piano audio aligned to MIDI & International competition performances recorded \mbox{on a Disklavier piano} \\
\pIIrowrule
\textbf{WHAM!}\par 2019.07 \cite{r69} & Source separation \mbox{for noisy speech} & Simulation & WSJ0-2mix mixtures + self-\allowbreak{}recorded urban noise & Field noise recorded in the San Francisco Bay Area \\
\pIIrowrule
\textbf{Slakh}\par 2019.09 \cite{r70} & Separating \mbox{sources in music} & Simulation & 2,100 multitrack songs or 1,710 in the redux edition & Professional sampled instruments render the \mbox{Lakh MIDI scores} \\
\pIIrowrule
\textbf{LibriMix}\par 2020.05 \cite{r71} & Separate and \mbox{enhance noisy speech} & Simulation & \textasciitilde{}470 h source speech, 1,252 speakers & Clean LibriSpeech utterances mixed with \mbox{noise from WHAM!} \\
\pIIrowrule
\textbf{OpenSinger}\par 2021.10 \cite{r72} & Vocoding and voice conversion \mbox{for several singers} & Record and label & 50 h public, 66 singers & Studio a cappella \mbox{by professional singers} \\
\pIIrowrule
\textbf{Opencpop}\par 2022.01 \cite{r73} & \mbox{Synthesize singing} & Record and label & \textasciitilde{}5.2 h, 100 songs, 1 singer & Dry studio vocals with labels in MIDI \mbox{and TextGrid files} \\
\pIIrowrule
\textbf{M4Singer}\par 2022.09 \cite{r64} & \mbox{Synthesize singing} & Record and label & 700 songs, 20 singers, 20,942 clips & Studio dry vocals + scores derived from audio \\
\pIIrowrule
\textbf{DNS5}\par 2023.03 \cite{r74} & Denoise speech in real time or for \mbox{a specific speaker} & Simulation \mbox{code and assets} & Over 760 h of clean speech, about 150 noise classes \mbox{and about 118k RIRs} & Multilingual speech with noise from AudioSet, Freesound and DEMAND \\
\pIIrowrule
\textbf{EARS}\par 2024.06 \cite{r63} & Test speech enhancement and the removal \mbox{of room reverberation} & Record and label & Anechoic recordings at 48 kHz from 107 speakers & Anechoic recording + WHAM! \mbox{noise / public RIRs} \\
\pIIrowrule
\textbf{Libriheavy\allowbreak{}Mix}\par 2024.09 \cite{r65} & Speech separation, ASR and attribution of speakers \mbox{in a conversation} & Simulation & \textasciitilde{}20,000 h & FAST-RIR and Libriheavy with timing \mbox{statistics from AliMeeting} \\
\pIIrowrule
\textbf{QualiSpeech}\par 2025.03 \cite{r75} & Assess speech quality and explain the rating & Mining + labeling & Human labels on \mbox{11 perceptual dimensions} & TTS outputs and recordings from BVCC, \mbox{NISQA and GigaSpeech} \\
\pIIrowrule
\textbf{Natural\allowbreak{}Voices}\par 2025.11 \cite{r66} & Convert voice identity or emotional style & Mining + labeling & 5,049 h, 2,670+ speakers & Raw CC podcast \mbox{pool behind MSP-Podcast} \\
\pIIrowrule
\textbf{VoxEffects}\par 2026.04 \cite{r76} & Identify effects \mbox{applied to speech} & Simulation & 2,520 combinations of audio effect presets & DAPS, EARS, TSP with VCTK as \mbox{the out-of-domain set} \\
\pIIendguard
\end{longtable}\endgroup

\pIITableNote{The RIR count of DNS5 combines about 3,076 measured and about 115,000 simulated RIRs.}

\begin{figure}[!htbp]
\centering
\includegraphics[width=\linewidth,height=.72\textheight,keepaspectratio]{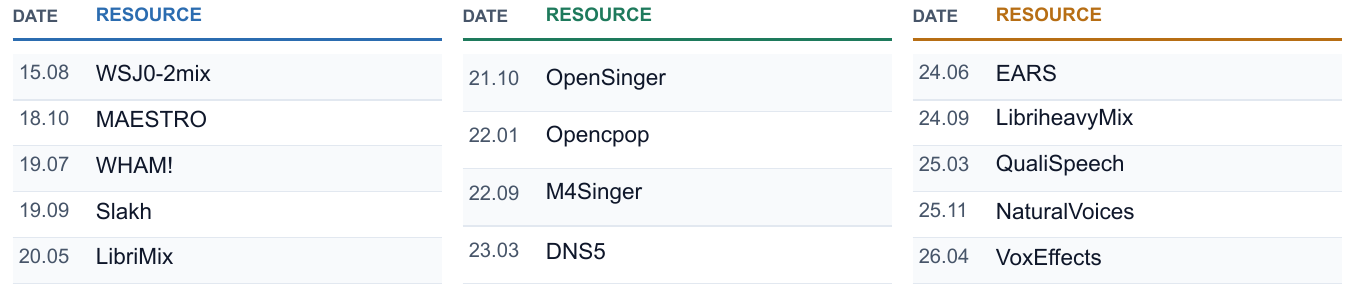}
\caption*{\textbf{Figure 14.}\enspace Audio processing and generation: release chronology.}
\end{figure}

MAESTRO, Slakh, Opencpop and NaturalVoices have no documented transfer of recordings to another entry in Figure 15. Common task choices do not establish such a transfer.

Figure 14 dates the 14 resources. Earlier work established clean sources and controlled mixtures. Later projects added more realistic acoustic conditions and finer labels. Figure 15 distinguishes reuse of a noise recording, a mixture recipe and an evaluation source.

\pIILead{The speech-separation backbone.} WSJ0-2mix~\cite{r67} sums clean utterances from two speakers with 100\% overlap. WHAM!~\cite{r69} adds recorded urban noise. LibriMix~\cite{r71} reuses that noise but replaces the licensed WSJ0 speech with LibriSpeech and retains the min/max duration conventions. LibriheavyMix uses meeting statistics to construct multi-turn conversations rather than aligning two utterances at their onsets. It also adds far-field reverberation and reaches 20,000 hours. The changes concern three different things: which speech is used, how turns overlap and how sound reaches the microphone.

\begin{figure}[!htbp]
\centering
\includegraphics[width=\linewidth,height=.72\textheight,keepaspectratio]{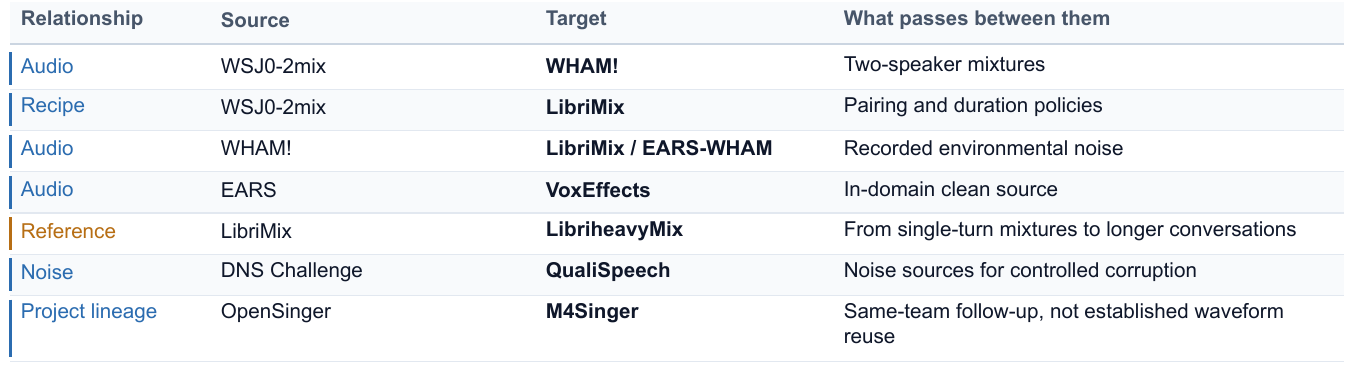}
\caption*{\textbf{Figure 15.}\enspace Audio processing and generation: source and method relationships.}
\end{figure}

\noindent \textbf{The WHAM! noise corpus} is a recurring noise source in this comparison. Besides LibriMix, EARS also uses WHAM! environmental noise to build the denoising benchmark EARS-WHAM, and EARS, as a high-quality anechoic corpus, is in turn chosen by VoxEffects~\cite{r76} as one of its in-domain clean sources. Clean speech corpora and real noise corpora are reusable components that are repeatedly combined across datasets for different tasks.

\pIILead{DNS Challenge assets.} QualiSpeech~\cite{r75} mixes synthetic speech with DNS Challenge noise drawn from AudioSet, Freesound and DEMAND. Listeners judge speech quality rather than identify the noise.

\pIILead{Music and singing branches.} MAESTRO~\cite{r68} records competition performances on a Disklavier. Slakh~\cite{r70} renders Lakh MIDI scores. The two collections do not share a recording pipeline. OpenSinger~\cite{r72} and M4Singer come from the same team: OpenSinger supplies multi-singer vocoder and voice-conversion data, while M4Singer includes scores for end-to-end singing synthesis. Opencpop~\cite{r73} was built separately.

\pIILead{Shared upstream corpora without direct dependency.} Some datasets use the same external base corpus without depending on each other: LibriheavyMix and QualiSpeech (zero-shot TTS reference audio) both use Libriheavy. LibriMix's derived test set VCTK-2mix and VoxEffects' OOD test set both use VCTK. No links are drawn for these.

\pIILead{Sources and labels after 2023.} Meeting statistics, measured room responses, transmission degradations and podcast recordings vary the acoustics. Descriptions of perceived quality, effect labels and valence-arousal-dominance ratings instead change what the model is asked to predict.

\FloatBarrier
\subsubsection{Pipeline for simulated and human-annotated supervision}\label{sec:1.5.3}

\begin{figure}[!htbp]
\centering
\includegraphics[width=\linewidth,height=.72\textheight,keepaspectratio]{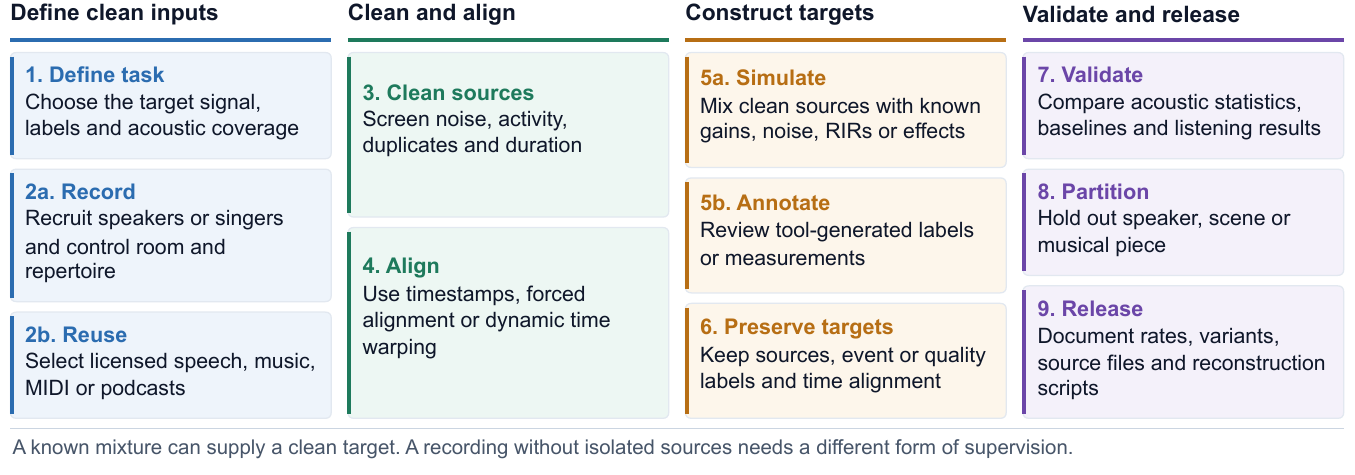}
\caption*{\textbf{Figure 16.}\enspace Audio processing and generation: construction workflow.}
\end{figure}

Figure 16 follows nine decisions from selecting a source signal to releasing the derived inputs and reference targets.

\pIILead{(1) Task and label schema definition.} Before construction, the target task and its required supervision are specified. Separation needs mixture-source pairs, enhancement needs noisy-clean pairs, SVS needs audio-phone-score triple alignment, and quality assessment and effect recognition need predefined perceptual dimensions or effect taxonomies. This step determines later data choices and label granularity.

\pIILead{(2) Source acquisition.} There are two main routes: dedicated recording, recruiting speakers or singers in controlled environments such as anechoic chambers or studios and recording according to predesigned scripts, repertoire, styles, or emotions for maximum purity and controllable coverage, and reusing existing corpora, selecting from WSJ0, LibriSpeech, Libriheavy, Lakh MIDI, podcast pools, and other resources to obtain scale and diversity at lower cost.

\pIILead{(3) Source cleaning.} Purity and usability are controlled by keeping only clean subsets, removing silence (or voices mixed into noise) with VAD, filtering by quality models such as DNSMOS or UTMOS, removing duplicate pieces, and filtering segments that are too short or too long.

\pIILead{(4) Segmentation and alignment.} Long recordings are cut into sentence-level segments suitable for model input, and time boundaries at the phone, syllable, note, or event level are obtained by MFA forced alignment, DTW, and similar methods. Multi-speaker scenes also require organizing speaker identities and timestamps.

\pIILead{(5) Supervision construction.} \textbf{Simulation-based} datasets retain clean sources or synthesis parameters. To produce an input, they can adjust loudness, mix speakers, add noise at a specified SNR, convolve with room responses or apply an effect or codec, with safeguards against clipping. \textbf{Human-annotated} datasets instead ask experts to correct preliminary labels and use spot checks to estimate consistency.

\pIILead{(6) Metadata and labels.} The release links reference waveforms, symbolic annotations such as MIDI or TextGrid, and descriptive fields to the recording. Those fields may identify the speaker, gender, age, emotion, perceived quality, an acoustic event or the effects preset used to generate the input.

\pIILead{(7) Quality validation.} Validity and label reliability are verified through acoustic statistics (F0, duration, SNR distributions), baseline experiments, and correlation with existing labels such as MOS.

\pIILead{(8) Data splits.} Splits are disjoint by speaker, acoustic scene, piece, or song to prevent leakage, with unseen-speaker or cross-corpus OOD test sets to assess generalization.

\pIILead{(9) Standardized release.} Standard variants such as multiple sampling rates and min/\allowbreak{}max length alignment are provided. For copyrighted corpora only pairing lists, gain parameters, and generation scripts are released so that licensed users can reproduce the data locally. Open data are hosted on platforms such as Hugging Face.

WSJ0-2mix, WHAM!, LibriMix, LibriheavyMix, DNS5~\cite{r74}, Slakh and VoxEffects construct input-target pairs by mixing, rendering or degrading source signals at step 5. EARS, MAESTRO, OpenSinger, Opencpop and M4Singer make dedicated recordings at step 2 and retain recording or human-annotation references at step 5. NaturalVoices and parts of QualiSpeech instead apply model-based labeling and human review to existing recordings.

\FloatBarrier
\subsubsection{What serves as a reference for separation and synthesis?}\label{sec:1.5.4}

In Table 11, circled numbers link each explanation to the construction choice it describes. A group of numbers denotes one explanation shared by several choices.

\begingroup\surveyTableType
\setlength{\tabcolsep}{3.4pt}\setlength{\pIIAvailable}{\dimexpr\linewidth-4\tabcolsep\relax}
\setlength{\emergencystretch}{2em}\renewcommand{\arraystretch}{1.10}
\begin{longtable}{@{}>{\RaggedRight\arraybackslash}p{0.15\pIIAvailable}>{\RaggedRight\arraybackslash}p{0.55\pIIAvailable}>{\RaggedRight\arraybackslash}p{0.30\pIIAvailable}@{}}
\pIIcaption{3}{Table 11.}{Audio processing and generation: construction choices and trade-offs}\\[3pt]
\toprule\rowcolor{surveytablehead}
{\bfseries \textbf{Dataset / date}} & {\bfseries \textbf{Specific modifications}} & {\bfseries \textbf{Problems addressed}} \\
\midrule\endfirsthead
\pIIcaption{3}{Table 11.}{Audio processing and generation: construction choices and trade-offs (continued)}\\[2pt]
\toprule\rowcolor{surveytablehead}
{\bfseries \textbf{Dataset / date}} & {\bfseries \textbf{Specific modifications}} & {\bfseries \textbf{Problems addressed}} \\
\midrule\endhead
\endfoot\bottomrule\endlastfoot
\textbf{WSJ0-2mix}\par 2015.08 \cite{r67}\label{pairmap-en-11-1-1} & \pIICircled{1} Proposes a speaker-\allowbreak{}independent mixing paradigm of randomly pairing clean utterances from different speakers and summing them linearly in the time domain, so mixtures are naturally paired with s1/s2 sources & \pIICircled{1} Single-\allowbreak{}channel speaker-\allowbreak{}independent separation lacked a standard benchmark with exact source ground truth. A mixture recorded in the wild rarely comes with the separate clean sources \mbox{that produced it} \\
\pIIPairDivider{0.15}{pairmap-en-11-1-1}{pairmap-en-11-1-2}
\pIICarry{pairmap-en-11-1-1}{pairmap-en-11-1-2}{\textbf{WSJ0-2mix}}{(continued)} & \pIICircled{2} Normalizes the level of active speech after silence removal, then samples a relative SNR from U(0, 5) dB and assigns gains symmetrically as ±SNR/2 & \pIICircled{2} Relative gain determines which talker is \mbox{louder in the synthetic mixture} \\
\pIIPairDivider{0.15}{pairmap-en-11-1-2}{pairmap-en-11-1-3}
\pIICarry{pairmap-en-11-1-2}{pairmap-en-11-1-3}{\textbf{WSJ0-2mix}}{(continued)} & \pIICircled{3} Never mixes speech from the same person with itself. Training and validation use 101 speakers from si\_tr\_s. Testing uses 18 different speakers from si\_dt\_05 and si\_et\_05 & \pIICircled{3} Generalization to unseen speakers \mbox{must be evaluated} \\
\pIIPairDivider{0.15}{pairmap-en-11-1-3}{pairmap-en-11-1-4}
\pIICarry{pairmap-en-11-1-3}{pairmap-en-11-1-4}{\textbf{WSJ0-2mix}}{(continued)} & \pIICircled{4} At both 8 kHz and 16 kHz, the min version truncates the longer source for 100\% overlap. The max version pads the shorter source with zeros, preserving intervals with \mbox{one active speaker} & \pIICircled{4} The max variant retains single-speaker intervals \mbox{that the min variant removes} \\
\pIIPairDivider{0.15}{pairmap-en-11-1-4}{pairmap-en-11-1-5}
\pIICarry{pairmap-en-11-1-4}{pairmap-en-11-1-5}{\textbf{WSJ0-2mix}}{(continued)} & \pIICircled{5} Publishes exact pairing lists and gain coefficients so users can reproduce the data losslessly from LDC-\allowbreak{}licensed corpora with scripts. WSJ0-3mix was derived at \mbox{the same time} & \pIICircled{5} WSJ0 is paid copyrighted data and cannot \mbox{be redistributed directly} \\
\pIIrowrule
\textbf{WHAM!}\par 2019.07 \cite{r69}\label{pairmap-en-11-2-1} & \pIICircled{1} Self-\allowbreak{}recorded environmental noise in cafés, restaurants, bars, office buildings, and parks around the San Francisco Bay Area with binaural microphones spaced 15-17 cm apart at 1.0-1.5 m height\par \pIIInsideMethod{}\pIICircled{2} The preamp gain is set to a constant calibrated value before each recording to preserve real sound pressure levels (20-70 dB(A)). The raw 48 kHz noise is released separately & \pIICircled{1}\pIICircled{2}\pIICircled{5} WSJ0-2mix is noise-free and detached \mbox{from real environments} \\
\pIIPairDivider{0.15}{pairmap-en-11-2-1}{pairmap-en-11-2-3}
\pIICarry{pairmap-en-11-2-1}{pairmap-en-11-2-3}{\textbf{WHAM!}}{(continued)} & \pIICircled{3} Segments with obvious close foreground speech are removed, keeping only background ambience & \pIICircled{3} Foreground voices in noise would be confused with target speakers \\
\pIIPairDivider{0.15}{pairmap-en-11-2-3}{pairmap-en-11-2-4}
\pIICarry{pairmap-en-11-2-3}{pairmap-en-11-2-4}{\textbf{WHAM!}}{(continued)} & \pIICircled{4} Noise is split by acoustic scene and recording session so that subsets do not overlap and align strictly with \mbox{the WSJ0-2mix splits} & \pIICircled{4} The same noise environment should not appear on both sides of the evaluation split \\
\pIIMethodRow{0.15}{0.55}{pairmap-en-11-2-4}{pairmap-en-11-2-5}\pIICarry{pairmap-en-11-2-4}{pairmap-en-11-2-5}{\textbf{WHAM!}}{(continued)} & \pIICircled{5} Each mixture is matched with a unique noise segment, with SNR sampled from U(\ensuremath{-}6, +3) dB relative to \mbox{the louder speaker} &  \\
\pIIPairDivider{0.15}{pairmap-en-11-2-5}{pairmap-en-11-2-6}
\pIICarry{pairmap-en-11-2-5}{pairmap-en-11-2-6}{\textbf{WHAM!}}{(continued)} & \pIICircled{6} Only noise and mixing scripts are distributed, and WHAMR! with added RIR reverberation was later derived & \pIICircled{6} Mixing scripts reproduce examples without redistributing \mbox{the underlying recordings} \\
\pIIrowrule
\textbf{LibriMix}\par 2020.05 \cite{r71}\label{pairmap-en-11-3-1} & \pIICircled{1} Replaces WSJ0 with the clean LibriSpeech subsets: about 470 h from 1,252 speakers. The noisier other \mbox{subset is excluded} & \pIICircled{1} WSJ0-\allowbreak{}2mix/\allowbreak{}WHAM! are closed, small, have \mbox{few speakers, and invite overfitting} \\
\pIIPairDivider{0.15}{pairmap-en-11-3-1}{pairmap-en-11-3-2}
\pIICarry{pairmap-en-11-3-1}{pairmap-en-11-3-2}{\textbf{LibriMix}}{(continued)} & \pIICircled{2} Replaces SNR scaling with perceptual loudness (LUFS) per ITU-R BS.1770-4, sampling speech uniformly in [\ensuremath{-}33, \ensuremath{-}25] LUFS and noise in [\ensuremath{-}38, \ensuremath{-}30] LUFS & \pIICircled{2} Mixtures with equal SNR can differ in perceived loudness \\
\pIIPairDivider{0.15}{pairmap-en-11-3-2}{pairmap-en-11-3-3}
\pIICarry{pairmap-en-11-3-2}{pairmap-en-11-3-3}{\textbf{LibriMix}}{(continued)} & \pIICircled{3} Anti-\allowbreak{}clipping: when the mixture peak exceeds 0.9, the mixture and all sources are attenuated proportionally & \pIICircled{3} Digital clipping distortion \\
\pIIPairDivider{0.15}{pairmap-en-11-3-3}{pairmap-en-11-3-4}
\pIICarry{pairmap-en-11-3-3}{pairmap-en-11-3-4}{\textbf{LibriMix}}{(continued)} & \pIICircled{4} Each pair produces mix\_clean and mix\_both for clean and noisy separation. The mix\_single track supports \mbox{enhancement of a single speaker} & \pIICircled{4} Separate output tracks allow a clean source or a clean mixture to serve as the target for different tasks. \\
\pIIPairDivider{0.15}{pairmap-en-11-3-4}{pairmap-en-11-3-5}
\pIICarry{pairmap-en-11-3-4}{pairmap-en-11-3-5}{\textbf{LibriMix}}{(continued)} & \pIICircled{5} Supports 2- and 3-speaker mixtures, with each original utterance used only once in training subsets & \pIICircled{5} Within the specified training subsets, each source utterance occurs in only one mixture \\
\pIIPairDivider{0.15}{pairmap-en-11-3-5}{pairmap-en-11-3-6}
\pIICarry{pairmap-en-11-3-5}{pairmap-en-11-3-6}{\textbf{LibriMix}}{(continued)} & \pIICircled{6} Sparse\allowbreak{}Libri\allowbreak{}Mix varies speaker overlap from 0\% to 100\%. VCTK-2mix is the cross-\allowbreak{}domain zero-shot test set. An energy VAD with a 20 dB threshold \mbox{removes long silences} & \pIICircled{6} At 100\% overlap, neither talker has a solo turn. Ordinary conversation includes such turns. Cross-corpus testing \mbox{also requires a separate source} \\
\pIIrowrule
\textbf{Libriheavy\allowbreak{}Mix}\par 2024.09 \cite{r65}\label{pairmap-en-11-4-1} & \pIICircled{1} Upgrades the source corpus to the 50,000-hour Libriheavy, preserving punctuation, casing, and context text & \pIICircled{1} Existing mixtures lack scale. Contextual ASR needs text labels beyond the words in the current utterance \\
\pIIPairDivider{0.15}{pairmap-en-11-4-1}{pairmap-en-11-4-2}
\pIICarry{pairmap-en-11-4-1}{pairmap-en-11-4-2}{\textbf{Libriheavy\allowbreak{}Mix}}{(continued)} & \pIICircled{2} Each utterance is used once and each speaker contributes at most 15 s per mixture. Over-long utterances are first split at sub-\allowbreak{}sentence boundaries obtained by wav2vec 2.0 forced alignment & \pIICircled{2} An utterance is not reused, and the duration cap limits one speaker's contribution to a mixture. \\
\pIIPairDivider{0.15}{pairmap-en-11-4-2}{pairmap-en-11-4-3}
\pIICarry{pairmap-en-11-4-2}{pairmap-en-11-4-3}{\textbf{Libriheavy\allowbreak{}Mix}}{(continued)} & \pIICircled{3} Extracts distributions of same-\allowbreak{}speaker pauses, cross-\allowbreak{}speaker pauses, and overlap durations, plus overlap probability, from the real meeting dataset AliMeeting\par \pIIInsideMethod{}\pIICircled{4} Bernoulli sampling decides whether a speaker change involves interruption, and positive/\allowbreak{}negative time offsets build multi-turn conversations of 1-4 speakers & \pIICircled{3}\pIICircled{4} Traditional ``single-turn, start-\allowbreak{}aligned'' mixing does not reflect real turn-taking \mbox{and partial overlap} \\
\pIIPairDivider{0.15}{pairmap-en-11-4-3}{pairmap-en-11-4-5}
\pIICarry{pairmap-en-11-4-3}{pairmap-en-11-4-5}{\textbf{Libriheavy\allowbreak{}Mix}}{(continued)} & \pIICircled{5} Uses the GAN-based GPU-\allowbreak{}accelerated RIR generator FAST-RIR. A conversation shares room size, listener position, and T\textsubscript{6}\textsubscript{0}, while speaker positions \mbox{are sampled independently} & \pIICircled{5} Reverberation-\allowbreak{}free data generalize poorly \mbox{to far-field meetings} \\
\pIIPairDivider{0.15}{pairmap-en-11-4-5}{pairmap-en-11-4-6}
\pIICarry{pairmap-en-11-4-5}{pairmap-en-11-4-6}{\textbf{Libriheavy\allowbreak{}Mix}}{(continued)} & \pIICircled{6} In the max version, the small, medium and large tiers contain about 240, 2,000 and 18,000 h, respectively. The min version avoids silent target sources for separation. The max version supports multi-\allowbreak{}talker ASR and diarization & \pIICircled{6} The same source material supports separation, multi-talker \mbox{recognition and diarization} \\
\pIIrowrule
\textbf{DNS5}\par 2023.03, DNS Challenge \mbox{series \cite{r74}}\label{pairmap-en-11-5-1} & \pIICircled{1} The release provides source assets and recipes instead of fixed pairs. Users can mix offline or during training\par \pIIInsideMethod{}\pIICircled{2} Clean speech covers read speech, singing, emotional speech, paralinguistic sounds, and 10+ non-English languages including Chinese, over 760 h in total, upgraded to 48 kHz full band \mbox{and filtered by DNSMOS} & \pIICircled{1}\pIICircled{2}\pIICircled{3}\pIICircled{4} Denoisers trained on simpler mixtures may not handle realistic noise in real time \\
\pIIPairDivider{0.15}{pairmap-en-11-5-1}{pairmap-en-11-5-3}
\pIICarry{pairmap-en-11-5-1}{pairmap-en-11-5-3}{\textbf{DNS5}}{(continued)} & \pIICircled{3} Balances AudioSet noise across about 150-152 classes with at least 500 clips each, then adds teleconferencing noise from Freesound and DEMAND. A high-\allowbreak{}sensitivity \mbox{VAD removes clips containing speech} & \pIICircled{3} Some AudioSet noise classes occur far more often than others. Speech in the noise library causes models to remove speech mistakenly \\
\pIIPairDivider{0.15}{pairmap-en-11-5-3}{pairmap-en-11-5-4}
\pIICarry{pairmap-en-11-5-3}{pairmap-en-11-5-4}{\textbf{DNS5}}{(continued)} & \pIICircled{4} About 3,076 measured RIRs plus about 115,000 image-\allowbreak{}source simulated RIRs with reverberation times of 0.3-1.3 s are convolved probabilistically. Training targets keep early reflections or direct sound depending on the task & \pIICircled{4} Lack of reverberant data \\
\pIIPairDivider{0.15}{pairmap-en-11-5-4}{pairmap-en-11-5-5}
\pIICarry{pairmap-en-11-5-4}{pairmap-en-11-5-5}{\textbf{DNS5}}{(continued)} & \pIICircled{5} Keeps speaker IDs and enrollment speech for personalized denoising, shortening enrollment to 10-30 s in DNS5. Adds nearby interfering speakers at controlled SIR & \pIICircled{5} Without a target-speaker cue, a denoiser \mbox{can retain a bystander's voice} \\
\pIIPairDivider{0.15}{pairmap-en-11-5-5}{pairmap-en-11-5-6}
\pIICarry{pairmap-en-11-5-5}{pairmap-en-11-5-6}{\textbf{DNS5}}{(continued)} & \pIICircled{6} Separate headset and speakerphone device tracks & \pIICircled{6} The benchmark evaluates headset and speakerphone \mbox{recordings in separate tracks} \\
\pIIPairDivider{0.15}{pairmap-en-11-5-6}{pairmap-en-11-5-7}
\pIICarry{pairmap-en-11-5-6}{pairmap-en-11-5-7}{\textbf{DNS5}}{(continued)} & \pIICircled{7} Scales noisy speech and its target together to $-35$ to $-15$ dBFS. Tests flag clipping and errors in the sample rate & \pIICircled{7} Joint level scaling preserves the relation between noisy input and target. Unit tests flag clipping or an incorrect sample rate. \\
\pIIPairDivider{0.15}{pairmap-en-11-5-7}{pairmap-en-11-5-8}
\pIICarry{pairmap-en-11-5-7}{pairmap-en-11-5-8}{\textbf{DNS5}}{(continued)} & \pIICircled{8} Uses synthetic and real-device test sets. Crowdsourced listener ratings follow ITU-T P.808 and supply training labels for DNSMOS & \pIICircled{8} Real recordings have no clean reference \mbox{for objective metrics} \\
\pIIrowrule
\textbf{EARS}\par 2024.06 \cite{r63}\label{pairmap-en-11-6-1} & \pIICircled{1} All recordings made in a professional anechoic chamber at 48 kHz/32-bit, preserving the full dynamic range from whisper to shouting and high-\allowbreak{}frequency detail & \pIICircled{1}\pIICircled{3} Existing enhancement/\allowbreak{}dereverberation datasets are band-\allowbreak{}limited, stylistically narrow, and recorded in insufficiently clean conditions, so the ``clean reference'' itself is not clean \\
\pIIPairDivider{0.15}{pairmap-en-11-6-1}{pairmap-en-11-6-2}
\pIICarry{pairmap-en-11-6-1}{pairmap-en-11-6-2}{\textbf{EARS}}{(continued)} & \pIICircled{2} 107 speakers aged 18-75 of different ethnicities, genders, and native languages. Metadata even record \mbox{height and weight} & \pIICircled{2} Speaker metadata describe which voices are represented, separately from the range of vocal styles. \\
\pIIPairDivider{0.15}{pairmap-en-11-6-2}{pairmap-en-11-6-3}
\pIICarry{pairmap-en-11-6-2}{pairmap-en-11-6-3}{\textbf{EARS}}{(continued)} & \pIICircled{3} Records 7 reading styles and 22 emotions through controlled reading and free improvisation. Other tasks include about 18 minutes of free monologue and nonverbal sounds such \mbox{as laughter, coughing and humming} & \pIICircled{3}\pIICircled{5} Full-band enhancement and dereverberation \mbox{tests need clean expressive speech} \\
\pIIPairDivider{0.15}{pairmap-en-11-6-3}{pairmap-en-11-6-4}
\pIICarry{pairmap-en-11-6-3}{pairmap-en-11-6-4}{\textbf{EARS}}{(continued)} & \pIICircled{4} Speaker-\allowbreak{}disjoint splits. Training/\allowbreak{}validation are cut into 10-s segments with segments under 4 s filtered, while the test set is cut by manual timestamps excluding segments over 29 s & \pIICircled{4} Held-out voices test speaker transfer. Training and test excerpts use different boundary rules \\
\pIIPairDivider{0.15}{pairmap-en-11-6-4}{pairmap-en-11-6-5}
\pIICarry{pairmap-en-11-6-4}{pairmap-en-11-6-5}{\textbf{EARS}}{(continued)} & \pIICircled{5} EARS-WHAM removes silence before calculating SNR, samples SNR from $-2.5$ to 17.5 dB and normalizes LKFS loudness per ITU-R BS.1770. EARS-Reverb uses measured full-band RIRs from 7 libraries with RT60 at most 2 s. It trims the delay before the direct path and matches reverberant speech to clean speech in LKFS & \pIICircled{5} RIR initial delay shifts the target \mbox{signal in time} \\
\pIIrowrule
\textbf{QualiSpeech}\par 2025.03 \cite{r75}\label{pairmap-en-11-7-1} & \pIICircled{1} Balances BVCC synthetic speech, output from 10 recent open TTS systems, simulated distortions from NISQA SIM, and real recordings from NISQA LIVE and GigaSpeech. The 10 TTS systems use SOMOS text and \mbox{Libriheavy references for zero-shot synthesis} & \pIICircled{1} Quality assessment of synthetic and real speech is fragmented \\
\pIIPairDivider{0.15}{pairmap-en-11-7-1}{pairmap-en-11-7-2}
\pIICarry{pairmap-en-11-7-1}{pairmap-en-11-7-2}{\textbf{QualiSpeech}}{(continued)} & \pIICircled{2} 20\% of synthetic speech is randomly selected and mixed with DNS Challenge noise at SNRs of 0-15 dB & \pIICircled{2} Modern synthetic speech rarely combines unnatural \mbox{delivery with background noise} \\
\pIIPairDivider{0.15}{pairmap-en-11-7-2}{pairmap-en-11-7-3}
\pIICarry{pairmap-en-11-7-2}{pairmap-en-11-7-3}{\textbf{QualiSpeech}}{(continued)} & \pIICircled{3} UTMOS divides GigaSpeech into 4 quality levels for equal stratified sampling. One in five NISQA distortion types is sampled & \pIICircled{3} Real recordings are unevenly distributed across quality levels \\
\pIIPairDivider{0.15}{pairmap-en-11-7-3}{pairmap-en-11-7-4}
\pIICarry{pairmap-en-11-7-3}{pairmap-en-11-7-4}{\textbf{QualiSpeech}}{(continued)} & \pIICircled{4} Annotators describe 11 perceptual dimensions using 7 five-point ratings and 4 text fields. The text identifies noise or distortion and its onset and end, unnatural pauses, \mbox{and vocal characteristics}\par \pIIInsideMethod{}\pIICircled{5} GPT-4o-mini uses the 11 observations to describe individual defects before giving an overall assessment. The release includes concise, concise-\allowbreak{}with-\allowbreak{}scores \mbox{and detailed variants} & \pIICircled{4}\pIICircled{5} A single MOS does not say which defect \mbox{the listener heard} \\
\pIIPairDivider{0.15}{pairmap-en-11-7-4}{pairmap-en-11-7-6}
\pIICarry{pairmap-en-11-7-4}{pairmap-en-11-7-6}{\textbf{QualiSpeech}}{(continued)} & \pIICircled{6} Reviewers inspect every description for unsupported or conflicting claims, add missing dimensions and revise \mbox{the stated causes of defects} & \pIICircled{6} A generated description can invent a defect or omit one that is audible \\
\pIIPairDivider{0.15}{pairmap-en-11-7-6}{pairmap-en-11-7-7}
\pIICarry{pairmap-en-11-7-6}{pairmap-en-11-7-7}{\textbf{QualiSpeech}}{(continued)} & \pIICircled{7} Correlation with the original MOS is 0.55 on BVCC and 0.66 on NISQA. Several annotators relabel part of the test set. QualiSpeech Benchmark adds multiple-\allowbreak{}choice questions & \pIICircled{7} Few benchmarks test whether an audio language \mbox{model hears specific acoustic defects} \\
\pIIrowrule
\textbf{VoxEffects}\par 2026.04 \cite{r76}\label{pairmap-en-11-8-1} & \pIICircled{1} Uses unedited DAPS, EARS and TSP recordings made in anechoic or near-\allowbreak{}anechoic conditions. The in-domain split is 8:1:1. VCTK is reserved for out-of-domain testing & \pIICircled{1} Unknown reverberation or processing in a real recording obscures which effect was applied \\
\pIIPairDivider{0.15}{pairmap-en-11-8-1}{pairmap-en-11-8-2}
\pIICarry{pairmap-en-11-8-1}{pairmap-en-11-8-2}{\textbf{VoxEffects}}{(continued)} & \pIICircled{2} Based on audio-\allowbreak{}engineering priors, fixes a six-stage serial chain DN\ensuremath{\rightarrow}DRC\ensuremath{\rightarrow}EQ\ensuremath{\rightarrow}DS\ensuremath{\rightarrow}RVB\ensuremath{\rightarrow}LIM using quality-\allowbreak{}oriented presets rather than exaggerated \mbox{creative music-\allowbreak{}production effects} & \pIICircled{2} An earlier effect changes the \mbox{signal that later effects receive} \\
\pIIPairDivider{0.15}{pairmap-en-11-8-2}{pairmap-en-11-8-3}
\pIICarry{pairmap-en-11-8-2}{pairmap-en-11-8-3}{\textbf{VoxEffects}}{(continued)} & \pIICircled{3} Engineer-\allowbreak{}tuned discrete presets including Bypass for each stage (3/5/7/3/4/2), combining into \mbox{2,520 configuration tuples} & \pIICircled{3}\pIICircled{6} Few benchmarks isolate audio effects applied to speech \\
\pIIPairDivider{0.15}{pairmap-en-11-8-3}{pairmap-en-11-8-4}
\pIICarry{pairmap-en-11-8-3}{pairmap-en-11-8-4}{\textbf{VoxEffects}}{(continued)} & \pIICircled{4} Implemented with Pedalboard, supporting both offline batch synthesis and online rendering during training & \pIICircled{4} Storing every \mbox{effect combination is costly} \\
\pIIPairDivider{0.15}{pairmap-en-11-8-4}{pairmap-en-11-8-5}
\pIICarry{pairmap-en-11-8-4}{pairmap-en-11-8-5}{\textbf{VoxEffects}}{(continued)} & \pIICircled{5} Applies capture degradations before the effect chain and platform degradations after it. These include additive noise, successive resampling, quantization and lossy compression. The five protocols are None, Pre-only, Post-only, Either and Both & \pIICircled{5} Robustness to degradations in real capture and network distribution cannot be evaluated \\
\pIIMethodRow{0.15}{0.55}{pairmap-en-11-8-5}{pairmap-en-11-8-6}\pIICarry{pairmap-en-11-8-5}{pairmap-en-11-8-6}{\textbf{VoxEffects}}{(continued)} & \pIICircled{6} Four label layers generated automatically from preset tuples: effect presence as a 6-dimensional binary vector, 2,520-class preset classification, number of active effects, and per-effect \mbox{and overall intensity regression} &  \\
\pIIrowrule
\textbf{MAESTRO}\par 2018.10 \cite{r68}\label{pairmap-en-11-9-1} & \pIICircled{1} Uses Yamaha Disklavier grand pianos at an international e-piano competition to capture high-\allowbreak{}fidelity MIDI for key velocity and three pedals and professional stereo audio from the same performance & \pIICircled{1}\pIICircled{2} Existing datasets such as MAPS and MusicNet are only a dozen hours, acoustically uniform, or poorly aligned \\
\pIIPairDivider{0.15}{pairmap-en-11-9-1}{pairmap-en-11-9-2}
\pIICarry{pairmap-en-11-9-1}{pairmap-en-11-9-2}{\textbf{MAESTRO}}{(continued)} & \pIICircled{2} Two-stage coarse-\allowbreak{}to-\allowbreak{}fine alignment: MIDI is synthesized with FluidSynth as reference audio, sliding-\allowbreak{}window MSE on CQT features locates it coarsely, then frame-level DTW refines within the window, accelerated by a custom C++ implementation, \mbox{with about 3 ms precision} & \pIICircled{2} Acoustic propagation delay, clock drift, and editing desynchronization prevent \mbox{direct audio-MIDI correspondence} \\
\pIIPairDivider{0.15}{pairmap-en-11-9-2}{pairmap-en-11-9-3}
\pIICarry{pairmap-en-11-9-2}{pairmap-en-11-9-3}{\textbf{MAESTRO}}{(continued)} & \pIICircled{3} Long recordings of whole sessions are cut into individual pieces or movements using the aligned timeline \mbox{and competition schedule} & \pIICircled{3} Aligning each piece separately costs less than running dynamic time warping over \mbox{an entire session} \\
\pIIPairDivider{0.15}{pairmap-en-11-9-3}{pairmap-en-11-9-4}
\pIICarry{pairmap-en-11-9-3}{pairmap-en-11-9-4}{\textbf{MAESTRO}}{(continued)} & \pIICircled{4} Standardizes composer and title spelling and records duration and competition year. The year distinguishes editions with different acoustics and microphone placements & \pIICircled{4} Consistent work identifiers distinguish different performances of the same composition, while year identifies the recording edition. \\
\pIIPairDivider{0.15}{pairmap-en-11-9-4}{pairmap-en-11-9-5}
\pIICarry{pairmap-en-11-9-4}{pairmap-en-11-9-5}{\textbf{MAESTRO}}{(continued)} & \pIICircled{5} Piece-level isolation: all performances of the same work go to one subset, balancing duration \mbox{and composer distribution} & \pIICircled{5} Splitting performances of one piece across sets \mbox{can reward memorizing the score} \\
\pIIrowrule
\textbf{Slakh}\par 2019.09 \cite{r70}\label{pairmap-en-11-10-1} & \pIICircled{1} Uses Lakh MIDI as the symbolic source, filtered by band-\allowbreak{}instrumentation constraints: at least 4 parts including piano, guitar, bass, and drums, with sparse instruments such \mbox{as sound effects removed} & \pIICircled{1} Instrumentation rules select scores with the required ensemble rather than arbitrary MIDI files. \\
\pIIPairDivider{0.15}{pairmap-en-11-10-1}{pairmap-en-11-10-2}
\pIICarry{pairmap-en-11-10-1}{pairmap-en-11-10-2}{\textbf{Slakh}}{(continued)} & \pIICircled{2} Splits multitrack MIDI into single-\allowbreak{}instrument tracks & \pIICircled{2}\pIICircled{5} Microphone bleed and manual alignment errors \mbox{affect real commercial multitracks} \\
\pIIPairDivider{0.15}{pairmap-en-11-10-2}{pairmap-en-11-10-3}
\pIICarry{pairmap-en-11-10-2}{pairmap-en-11-10-3}{\textbf{Slakh}}{(continued)} & \pIICircled{3} Builds 187 professional sampled-\allowbreak{}instrument presets in 34 instrument classes, randomly assigning specific \mbox{patches by class at rendering}\par \pIIInsideMethod{}\pIICircled{4} Batch offline rendering with RenderMan, a headless VST host on the JUCE framework, with built-in reverb, \mbox{EQ, and compression in presets} & \pIICircled{3}\pIICircled{4} Open synthesizers such as FluidSynth sound uniform and mechanical, causing \mbox{domain shift from real music} \\
\pIIPairDivider{0.15}{pairmap-en-11-10-3}{pairmap-en-11-10-5}
\pIICarry{pairmap-en-11-10-3}{pairmap-en-11-10-5}{\textbf{Slakh}}{(continued)} & \pIICircled{5} Integrated loudness of each stem is computed per ITU-R BS.1770-4 and stems are mixed after equal-\allowbreak{}loudness normalization, keeping aligned stems, single-\allowbreak{}track \mbox{MIDI, and metadata} & \pIICircled{5} Unequal default levels \mbox{can mask individual instruments} \\
\pIIPairDivider{0.15}{pairmap-en-11-10-5}{pairmap-en-11-10-6}
\pIICarry{pairmap-en-11-10-5}{pairmap-en-11-10-6}{\textbf{Slakh}}{(continued)} & \pIICircled{6} The deduplicated Slakh2100-\allowbreak{}redux retains 1,710 distinct songs from the original 2,100 & \pIICircled{6} Different arrangements of the same song \mbox{cause train/test leakage} \\
\pIIrowrule
\textbf{OpenSinger}\par 2021.10 \cite{r72}\label{pairmap-en-11-11-1} & \pIICircled{1} 93 professional singers recorded 80 h of Chinese a cappella dry vocals in studios. 50 h from 66 main singers are public, and the rest serve as an OOD evaluation set \mbox{of unseen singers} & \pIICircled{1} Poor timbre generalization and scarce high-\allowbreak{}quality dry vocals for multi-\allowbreak{}singer neural vocoders and singing voice conversion \\
\pIIPairDivider{0.15}{pairmap-en-11-11-1}{pairmap-en-11-11-2}
\pIICarry{pairmap-en-11-11-1}{pairmap-en-11-11-2}{\textbf{OpenSinger}}{(continued)} & \pIICircled{2} Silent segments are removed by VAD, then checked manually frame by frame at 100 ms steps to remove silence and pure-breath fragments without valid singing & \pIICircled{2} Long interludes and pauses for breath waste compute \mbox{and can destabilize GAN training} \\
\pIIPairDivider{0.15}{pairmap-en-11-11-2}{pairmap-en-11-11-3}
\pIICarry{pairmap-en-11-11-2}{pairmap-en-11-11-3}{\textbf{OpenSinger}}{(continued)} & \pIICircled{3} Following DeepSinger, audio is cut into 0-11-s sentence-\allowbreak{}level segments at the frames corresponding to lyric line breaks & \pIICircled{3} Whole songs cannot be trained directly under GPU memory limits \\
\pIIPairDivider{0.15}{pairmap-en-11-11-3}{pairmap-en-11-11-4}
\pIICarry{pairmap-en-11-11-3}{pairmap-en-11-11-4}{\textbf{OpenSinger}}{(continued)} & \pIICircled{4} pypinyin generates phone sequences and MFA performs fully automatic phone-level alignment, without manual frame refinement or scores, trading annotation cost \mbox{for singer scale} & \pIICircled{4} Automatic alignment supplies phone times without a manually aligned score for every performance \\
\pIIPairDivider{0.15}{pairmap-en-11-11-4}{pairmap-en-11-11-5}
\pIICarry{pairmap-en-11-11-4}{pairmap-en-11-11-5}{\textbf{OpenSinger}}{(continued)} & \pIICircled{5} Parselmouth statistics of F0 and phone durations are compared with CSMSC speaking speech, and Resemblyzer singer embeddings visualized by UMAP \mbox{verify timbre separability} & \pIICircled{5} Acoustic differences between singing and speech and singer diversity need verification \\
\pIIrowrule
\textbf{Opencpop}\par 2022.01 \cite{r73}\label{pairmap-en-11-12-1} & \pIICircled{1} Starts from 300 popular songs, excludes those with non-Chinese characters and prioritizes underrepresented tempos across 40-130 BPM. Greedy selection yields 100 songs covering all Mandarin phones. Even the rarest, iong, occurs 25 times & \pIICircled{1} Insufficient rhythm and phone coverage \mbox{hurts synthesis generalization} \\
\pIIPairDivider{0.15}{pairmap-en-11-12-1}{pairmap-en-11-12-2}
\pIICarry{pairmap-en-11-12-1}{pairmap-en-11-12-2}{\textbf{Opencpop}}{(continued)} & \pIICircled{2} A professional female singer whose range covers all songs sings in a low-\allowbreak{}reverberation studio, monitoring accompaniment through headphones but keeping only dry vocals at 44.1 kHz and 24-bit resolution & \pIICircled{2} Accompaniment and room reverberation can obscure vocal features \\
\pIIPairDivider{0.15}{pairmap-en-11-12-2}{pairmap-en-11-12-3}
\pIICarry{pairmap-en-11-12-2}{pairmap-en-11-12-3}{\textbf{Opencpop}}{(continued)} & \pIICircled{3} \textbf{MIDI annotation}: Logic Pro audio-\allowbreak{}to-\allowbreak{}MIDI for initial labels, then note-\allowbreak{}by-\allowbreak{}note correction of pitch and timing \mbox{by music-\allowbreak{}trained annotators}\par \pIIInsideMethod{}\pIICircled{4} \textbf{TextGrid annotation}: MFA pre-labels, fine-tuned in Praat at phone, syllable, word, and sentence levels, with syllable boundaries strictly bound to note boundaries \mbox{and MIDI durations corrected accordingly} & \pIICircled{3}\pIICircled{4} Rushing, dragging, glides, and legato in actual singing severely misalign the original \mbox{score and waveform} \\
\pIIPairDivider{0.15}{pairmap-en-11-12-3}{pairmap-en-11-12-5}
\pIICarry{pairmap-en-11-12-3}{pairmap-en-11-12-5}{\textbf{Opencpop}}{(continued)} & \pIICircled{5} Singing-\allowbreak{}specific phenomena: for melisma, vowel phones are repeated with Slur marks. Breath (AP) and silence (SP) \mbox{are labeled explicitly} & \pIICircled{5} Melisma \mbox{in singing differs from reading} \\
\pIIPairDivider{0.15}{pairmap-en-11-12-5}{pairmap-en-11-12-6}
\pIICarry{pairmap-en-11-12-5}{pairmap-en-11-12-6}{\textbf{Opencpop}}{(continued)} & \pIICircled{6} Long sentences are cut within 8 s, preferably at SP endpoints, otherwise at prosodic boundaries, 5 songs covering high, middle, and low ranges are hand-picked as the test set & \pIICircled{6} Bounded excerpts limit sequence length, and held-out songs cover several vocal ranges. \\
\pIIPairDivider{0.15}{pairmap-en-11-12-6}{pairmap-en-11-12-7}
\pIICarry{pairmap-en-11-12-6}{pairmap-en-11-12-7}{\textbf{Opencpop}}{(continued)} & \pIICircled{7} The release supplies training transcripts. A CpopSing and HiFi-GAN baseline receives MOS 3.70, compared with 4.51 \mbox{for real dry vocals} & \pIICircled{7} Lack of high-\allowbreak{}quality, finely labeled Chinese corpora directly usable for end-to-end SVS \\
\pIIrowrule
\textbf{M4Singer}\par 2022.09 \cite{r64}\label{pairmap-en-11-13-1} & \pIICircled{1} 20 professional singers, 10 men and 10 women, selected by audition and grouped into SATB parts with recorded ranges. Each sings pop songs they are good at, 700 in total, incorporating techniques such as vibrato and glides & \pIICircled{1} Existing open singing data have poor quality with artifacts from accompaniment separation, single singers, \mbox{and incomplete range coverage} \\
\pIIPairDivider{0.15}{pairmap-en-11-13-1}{pairmap-en-11-13-2}
\pIICarry{pairmap-en-11-13-1}{pairmap-en-11-13-2}{\textbf{M4Singer}}{(continued)} & \pIICircled{2} ``pypinyin + MFA coarse labels + frame-level refinement in Praat'', including boundary correction, correcting lyrics with homophones per actual pronunciation, standardizing phones per the Pinyin Scheme and fixing polyphones, labeling breath/\allowbreak{}silence, and marking hum and other \mbox{noises as noise} & \pIICircled{2} Reviewers correct timing and pronunciation errors \mbox{left by the initial alignment} \\
\pIIPairDivider{0.15}{pairmap-en-11-13-2}{pairmap-en-11-13-3}
\pIICarry{pairmap-en-11-13-2}{pairmap-en-11-13-3}{\textbf{M4Singer}}{(continued)} & \pIICircled{3} Scores inferred from actual recordings: Parselmouth extracts F0, mean F0 within refined character boundaries yields coarse MIDI, and fine-\allowbreak{}grained F0 reference MIDI \mbox{is also generated} & \pIICircled{3} Transposition, ornamentation and changes of rhythm can separate a sung \mbox{performance from the written score} \\
\pIIPairDivider{0.15}{pairmap-en-11-13-3}{pairmap-en-11-13-4}
\pIICarry{pairmap-en-11-13-3}{pairmap-en-11-13-4}{\textbf{M4Singer}}{(continued)} & \pIICircled{4} 20 musically trained annotators calibrate pitch in in-house software and split long notes with runs/glides \mbox{into consecutive notes} & \pIICircled{4} Vibrato and glides bias mean pitch \\
\pIIPairDivider{0.15}{pairmap-en-11-13-4}{pairmap-en-11-13-5}
\pIICarry{pairmap-en-11-13-4}{pairmap-en-11-13-5}{\textbf{M4Singer}}{(continued)} & \pIICircled{5} 5 additional professionals blind-check 25\% of the labels. Score QC uses synchronized playback of MIDI \mbox{and dry vocals} & \pIICircled{5} An independent blind check can reveal differences between annotators \\
\pIIPairDivider{0.15}{pairmap-en-11-13-5}{pairmap-en-11-13-6}
\pIICarry{pairmap-en-11-13-5}{pairmap-en-11-13-6}{\textbf{M4Singer}}{(continued)} & \pIICircled{6} Segmentation into 3-10-s sentences mainly by non-voiced duration thresholds and secondarily by maximum voiced length, 20,942 clips in total & \pIICircled{6} Sentence boundaries turn full songs into shorter training examples. \\
\pIIrowrule
\textbf{Natural\allowbreak{}Voices}\par 2025.11 \cite{r66}\label{pairmap-en-11-14-1} & \pIICircled{1} Expands beyond 409 h of manually annotated MSP-Podcast speech to all speaker turns in the underlying CC-licensed pool: 5,049 h, 6,790 episodes and more than 2,670 speakers\par \pIIInsideMethod{}\pIICircled{2} Stores complete podcast episodes and individual utterances as distinct levels, in lossless FLAC at the original rate and at 16 kHz & \pIICircled{1}\pIICircled{2} VCTK and ESD emphasize studio reading or acted delivery rather than conversational prosody and emotion. ESD contains \mbox{only 15-30 h} \\
\pIIPairDivider{0.15}{pairmap-en-11-14-1}{pairmap-en-11-14-3}
\pIICarry{pairmap-en-11-14-1}{pairmap-en-11-14-3}{\textbf{Natural\allowbreak{}Voices}}{(continued)} & \pIICircled{3} At document level, faster-\allowbreak{}whisper transcribes and segments with ASR confidence, and pyannote \mbox{diarizes each episode}\par \pIIInsideMethod{}\pIICircled{4} Two-stage global speaker mapping: time boundaries are aligned with MSP-Podcast human labels to assign global IDs, then propagated to all segments of a speaker when global and local labels correspond one-to-one within an episode. \mbox{One-to-many conflicts are left unassigned} & \pIICircled{3}\pIICircled{4} Speaker IDs across podcast episodes are hard to unify, and full manual relistening \mbox{is too costly} \\
\pIIPairDivider{0.15}{pairmap-en-11-14-3}{pairmap-en-11-14-5}
\pIICarry{pairmap-en-11-14-3}{pairmap-en-11-14-5}{\textbf{Natural\allowbreak{}Voices}}{(continued)} & \pIICircled{5} Six parallel segment-\allowbreak{}level modules: Squim for PESQ, STOI, SI-SDR and MOS + WADA-SNR + DNSMOS Pro quality assessment, gender and age prediction, four discrete emotions via PEFT-SER with WavLM and LoRA, continuous valence/\allowbreak{}arousal/\allowbreak{}dominance, and AST 527-class sound event detection\par \pIIInsideMethod{}\pIICircled{6} Retains the metadata rather than trimming the source irreversibly. Selects single-\allowbreak{}speaker clips classified as speech by AST, lasting 1-20 s, with DNSMOS at least 2.6, SNR at least 30 dB and ASR confidence at least 0.7. The VC subset contains 870.26 h. The emotion-\allowbreak{}balanced subset contains 340 h, or 85 h per emotion & \pIICircled{5}\pIICircled{6} Clean voice conversion, noise-\allowbreak{}robust conversion, deepfake detection and dialogue synthesis need different recording conditions. Trimming the source once would restrict \mbox{all four uses} \\
\pIIendguard
\end{longtable}\endgroup

\pIIsummary{\textbf{Summary.} A separation dataset can retain the individual signals used to make its mixture. An uncontrolled recording generally cannot supply those signals after the fact. Measured room responses, meeting statistics and codec effects vary the input while preserving a known reference. For piano notes, perceptual scores or descriptions of an effect, the reference instead comes from an instrument, an annotator or an explicit parameter. Those targets call for different evaluations.}

\FloatBarrier
\subsection{Speaker and Paralinguistic Attribute Data}\label{sec:1.6}

\FloatBarrier
\subsubsection{Who is speaking and in what state: form and roles in training}\label{sec:1.6.1}

Speaker and paralinguistic datasets target more than the words spoken. VoxCeleb2~\cite{r77}, CN-Celeb~\cite{r78}, VoxBlink2~\cite{r79} and TidyVoice~\cite{r80} label identity. M3SD~\cite{r81}, SPGISpeech 2.0~\cite{r82} and LibriConvo~\cite{r83} need a speaker assignment over time. SeniorTalk~\cite{r84} and 3D-Speaker~\cite{r85} record speaker or channel attributes such as accent, age, birthplace, device and distance. IEMOCAP~\cite{r86}, RAVDESS~\cite{r87}, EmoNet-\allowbreak{}Voice~\cite{r88} and MSP-\allowbreak{}Conversation~\cite{r89} instead represent emotion with categories, intensity ratings, dimensions or continuous traces. Across these 14 resources, collection includes controlled recording, web mining, reprocessing and synthesis. IEMOCAP has about 12 hours. VoxBlink2 reports 16,672 hours and more than 110,000 speakers. Hours and identities count different aspects of coverage.

For mined video, checking the speaker label can require face recognition, lip-audio synchronization detection, and voiceprint comparison to confirm that the person on screen is actually speaking and is the target identity. Crowdsourced data must remove multiple speakers mixed under one ID, and emotion data rely on repeated annotation by multiple raters and agreement tests to reduce subjective bias.

The split unit determines what the test can establish. A speaker split tests transfer to new voices. Keeping whole sessions together or splitting by time addresses reuse of the same recording conditions. Trials can also vary the device, distance, dialect or language. Open-set identification asks whether the test voice belongs to any enrolled speaker.

Section 1.3 illustrates the distinction between a word-position event and a sentence label. Emilia-NV~\cite{r284} marks where a speaker sighs, without inferring the emotion of the whole sentence. ParaSpeechCaps~\cite{r49} distinguishes stable voice traits from temporary expressive states, which helps test whether a model confuses timbre with emotion.

During pretraining, these data provide discriminative identity supervision for speaker encoders and speech foundation models, helping them learn voiceprint representations that are stable across channels, distances, languages, genres, and emotions. Multi-factor parallel corpora such as 3D-Speaker also provide ready-made positive pairs for disentangling content, channel, and speaker representations and for self-supervised contrastive learning, as in RDINO.

Long-form multi-speaker transcripts with speaker-change markers and RTTM-level time labels let models learn ``who spoke when'' along with ``what was said'', laying the foundation for joint transcription and diarization. For example, SPGISpeech 2.0 marks speaker changes with ``|'', and LibriConvo provides 30-s segments compatible with serialized output based on <sc> tokens.

Labels of age, accent strength, paralinguistic events, and fine-grained emotion let models perceive richer speaker states and paralinguistic information and cover long-tail distributions such as the very old, dialectal accents, and sensitive emotions. In addition, most of these datasets ship with strictly isolated test sets and evaluation protocols that serve as standard benchmarks for whether these abilities generalize.

\FloatBarrier
\subsubsection{From controlled emotional recordings to multi-speaker long-form data}\label{sec:1.6.2}

\begingroup\surveyTableType
\setlength{\tabcolsep}{3.4pt}\setlength{\pIIAvailable}{\dimexpr\linewidth-8\tabcolsep\relax}
\setlength{\emergencystretch}{2em}\renewcommand{\arraystretch}{1.10}
\begin{longtable}{@{}>{\RaggedRight\arraybackslash}p{0.2\pIIAvailable}>{\RaggedRight\arraybackslash}p{0.2\pIIAvailable}>{\RaggedRight\arraybackslash}p{0.2\pIIAvailable}>{\RaggedRight\arraybackslash}p{0.2\pIIAvailable}>{\RaggedRight\arraybackslash}p{0.2\pIIAvailable}@{}}
\pIIcaption{5}{Table 12.}{Speaker and paralinguistic attributes: sources and scale}\\[3pt]
\toprule\rowcolor{surveytablehead}
{\bfseries \textbf{Dataset / date}} & {\bfseries \textbf{Label type}} & {\bfseries \textbf{Scale}} & {\bfseries \textbf{Source}} & {\bfseries \textbf{Main tasks}} \\
\midrule\endfirsthead
\pIIcaption{5}{Table 12.}{Speaker and paralinguistic attributes: sources and scale (continued)}\\[2pt]
\toprule\rowcolor{surveytablehead}
{\bfseries \textbf{Dataset / date}} & {\bfseries \textbf{Label type}} & {\bfseries \textbf{Scale}} & {\bfseries \textbf{Source}} & {\bfseries \textbf{Main tasks}} \\
\midrule\endhead
\endfoot\bottomrule\endlastfoot
\textbf{IEMOCAP}\par 2008.11 \cite{r86} & 9 emotion classes and ratings of valence, activation and dominance & \textasciitilde{}12 h, 10 actors & Scripted and improvised laboratory recordings with motion capture & Recognize emotion from speech \mbox{and other signals} \\
\pIIrowrule
\textbf{RAVDESS}\par 2018.04 \cite{r87} & 8 speech / 6 song emotions × 2 intensities & 24 actors, 7,356 files & Controlled AV recording in a sound booth & Recognize emotion in speech and song \\
\pIIrowrule
\textbf{VoxCeleb2}\par 2018.06 \cite{r77} & Speaker identity & More than 6,000 speakers \mbox{and over 1M utterances} & Interviews with celebrities on YouTube & Identify or \mbox{verify a speaker} \\
\pIIrowrule
\textbf{CN-Celeb}\par 2020.12 \cite{r78} & Speaker IDs \mbox{across 11 genres} & CN-Celeb1 and CN-Celeb2 together cover about 3,000 speakers & Bilibili, NetEase Cloud Music, Ximalaya, etc. & Recognize speakers across genres \mbox{of Chinese speech} \\
\pIIrowrule
\textbf{3D-Speaker}\par 2023.06 \cite{r85} & Speaker ID, device, recording \mbox{distance and dialect} & 8 devices, 12 distances, 13 dialects, 240 \mbox{new eval speakers} & Several devices record the same speech at \mbox{the same time} & Test a speaker across channels, \mbox{distances and dialects} \\
\pIIrowrule
\textbf{VoxBlink2}\par 2024.07 \cite{r79} & Speaker identity in \mbox{an open set} & 16,672 h, 111k+ speakers, 18 languages & Videos posted by creators on YouTube & Verify speakers or identify an enrolled voice in an open set \\
\pIIrowrule
\textbf{SeniorTalk}\par 2025.03 \cite{r84} & Age, accent strength, voice attributes \mbox{and speaker turns} & 202 \mbox{speakers aged 75-85} & Spontaneous dyadic talk in elderly-\allowbreak{}care facilities & ASR, verification and diarization \mbox{for older speakers} \\
\pIIrowrule
\textbf{M3SD / MISP-M3SD}\par 2025.06 \cite{r81} & RTTM records \mbox{who speaks when} & Over 770 h in 14 scenes and 16 languages & Videos from \mbox{several web platforms} & Track who is speaking using \mbox{sound and image} \\
\pIIrowrule
\textbf{EmoNet-\allowbreak{}Voice}\par 2025.06 \cite{r88} & 40 fine-\allowbreak{}grained emotions and intensity & Big \textasciitilde{}4,500-5,000 h. Bench 12,600 clips & Speech synthesized \mbox{by GPT-4 OmniAudio} & Recognize fine distinctions \mbox{in vocal emotion} \\
\pIIrowrule
\textbf{SPGISpeech 2.0}\par 2025.08 \cite{r82} & Transcripts with speaker-\allowbreak{}change marks and word timestamps & Two to seven speakers per 50-90 s segment & Q\&A sessions \mbox{of earnings calls} & Assign transcribed words and speech intervals to speakers \\
\pIIrowrule
\textbf{LibriConvo}\par 2025.10 \cite{r83} & Simulated dialogue with speaker \mbox{times and transcripts} & NR & LibriTTS speech, turn timing from CallHome and BUT Reverb & Identify speakers and transcribe \mbox{what each says} \\
\pIIrowrule
\textbf{Tidy\allowbreak{}Voice\allowbreak{}X\_\allowbreak{}ASV}\par 2025.11 \cite{r90} & Cross-\allowbreak{}lingual identity across 40 languages. Each speaker uses at least 2 languages & Speaker-disjoint splits for 40 languages & TidyVoice voiceprint checks on speech from Mozilla Common Voice & Compare two voices across languages in \mbox{a 1:1 test} \\
\pIIrowrule
\textbf{TidyVoice}\par 2026.01 \cite{r80} & Identify speakers within \mbox{and across languages} & 4,474 multilingual speakers. \mbox{Tidy-M 81 languages} & Mozilla Common Voice recordings \mbox{screened by voiceprint} & Verify a voice \mbox{across two languages} \\
\pIIrowrule
\textbf{MSP-\allowbreak{}Conversation}\par 2026.03 \cite{r89} & Speaker attribution and emotion \mbox{tracked through time} & 908 \mbox{sub-clips of 3-7 min} & Raw MSP-Podcast pool & Identify emotion \mbox{in a conversation} \\
\pIIendguard
\end{longtable}\endgroup

\pIITableNote{CN-Celeb1 was first released in 2019 (ICASSP 2020). The date here follows the multi-genre extension paper.}

\noindent Figure 17 lists release dates for 14 datasets. The three periods below trace changes in speaker coverage and the labels attached to each recording.

\pIILead{(1) Controlled emotional recordings (2008-2018).} IEMOCAP uses scripted and improvised interactions, while RAVDESS records acted performances. The former reports about 12 hours. RAVDESS reports files, so its file count is not comparable to the IEMOCAP duration. Both pair recorded performances with \mbox{perceptual judgments of emotion}.

\par\addvspace{5pt}\noindent\begin{minipage}{\linewidth}
\centering
\includegraphics[width=\linewidth,height=.72\textheight,keepaspectratio]{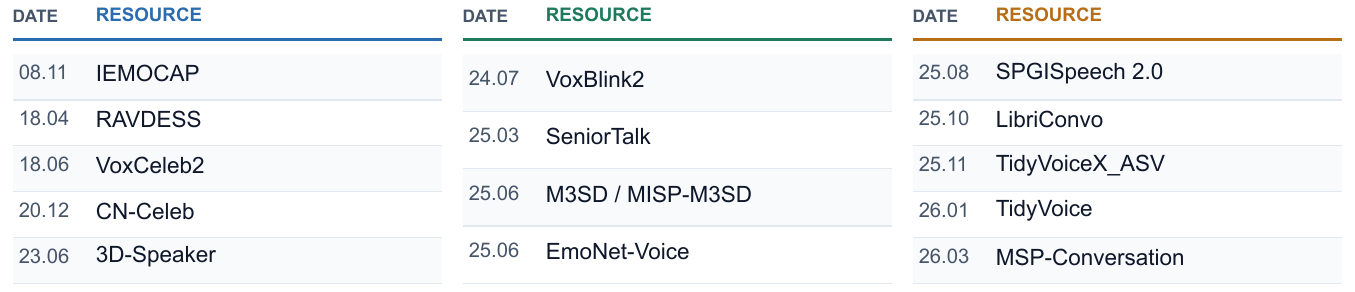}
\captionof*{figure}{\textbf{Figure 17.}\enspace Speaker and paralinguistic attributes: release chronology.}
\end{minipage}\par\addvspace{5pt}

\pIILead{(2) Web audio-visual mining (2018-2024).} VoxCeleb2 first mined celebrity speech from YouTube with a fully automatic cross-modal pipeline. CN-Celeb targets Chinese multi-genre scenarios and adds voiceprint double-checking and manual verification on top of it. VoxBlink2 replaces celebrity photos with content creators' channel avatars as identity references, expanding to more than 110,000 speakers. In the same period, 3D-Speaker returned to controlled recording, deliberately designing three orthogonal variables: device, distance, and dialect.

\pIILead{(3) Speaker coverage and longer recordings (2025-2026).} SeniorTalk records older speakers. M3SD covers 14 scenes and 16 languages. SPGISpeech 2.0, LibriConvo and M3SD retain multi-speaker timing beyond short identity clips. EmoNet-Voice and LibriConvo use synthesis for material that is scarce or sensitive. TidyVoice filters an existing corpus, while MSP-Conversation adds emotion traces that vary over time.

Figure 18 shows only the dependencies explicitly documented in the cited sources. It does not identify IEMOCAP, RAVDESS, SeniorTalk or EmoNet-Voice as a source for another entry, so their labels can be compared without assuming overlapping recordings.

\par\addvspace{5pt}\noindent\begin{minipage}{\linewidth}
\centering
\includegraphics[width=\linewidth,height=.72\textheight,keepaspectratio]{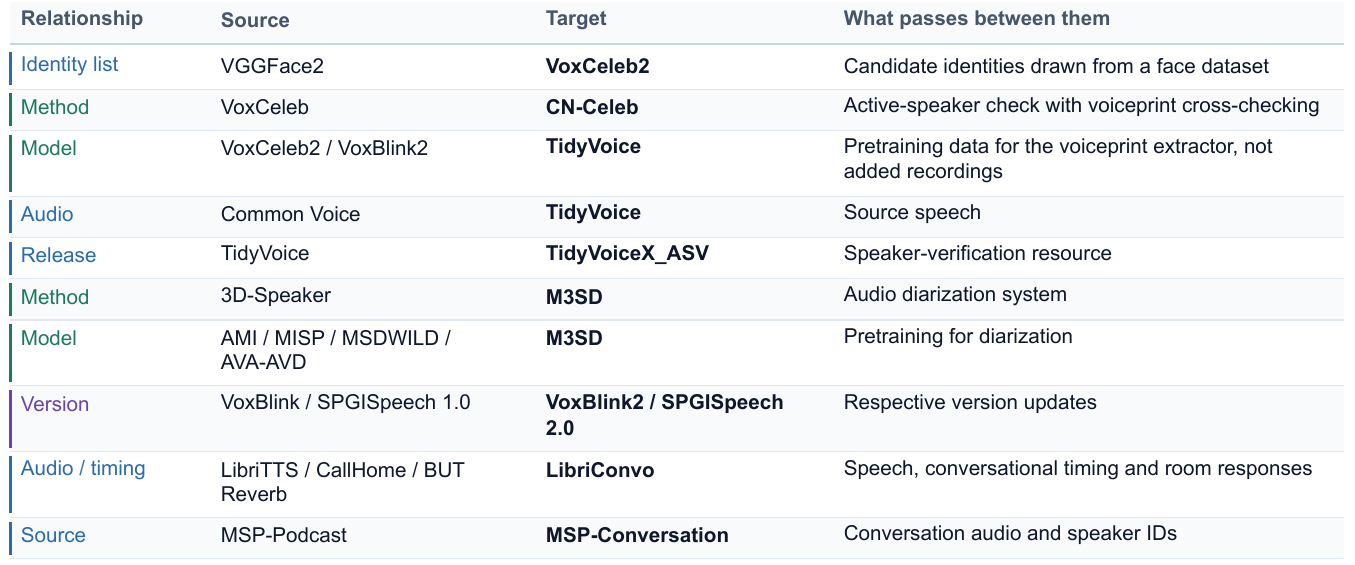}
\captionof*{figure}{\textbf{Figure 18.}\enspace Speaker and paralinguistic attributes: source and method relationships.}
\end{minipage}\par\addvspace{5pt}

\begin{pIIBranches}
\item \textbf{VoxCeleb2 \ensuremath{\rightarrow} CN-Celeb (method dependency).} CN-Celeb follows VoxCeleb in active-speaker verification, using SyncNet to compute lip-audio synchronization confidence, and adds voiceprint double-checking on top.
\item \textbf{VoxCeleb2, VoxBlink2 \ensuremath{\rightarrow} TidyVoice (pretrained model).} The ResNet-293 voiceprint extractor used to clean TidyVoice was pretrained on VoxBlink2 and VoxCeleb2 using recordings from more than 117,000 speakers \mbox{across both corpora}.
\item \textbf{3D-Speaker \ensuremath{\rightarrow} M3SD (tool/\allowbreak{}system dependency).} M3SD uses 3D-Speaker's two-branch audio-only diarization system as the audio branch when generating pseudo-labels. The dependency is on the system of the same-named project, not on the 3D-Speaker data, so it is drawn as a method dependency.
\end{pIIBranches}

\pIILead{Dependencies on external resources.} VoxCeleb2 extends the identity list from VoxCeleb1 to VGGFace2 and removes speakers overlapping with the VoxCeleb1 test set. VoxBlink2 and SPGISpeech 2.0 upgrade VoxBlink and SPGISpeech 1.0, respectively. LibriConvo takes clean speech from LibriTTS, timing statistics from CallHome, and RIRs from the BUT Reverb Database. TidyVoice derives from Mozilla Common Voice. MSP-Conversation selects conversations from the raw MSP-Podcast pool and inherits its speaker IDs and gender labels. M3SD's audio-visual diarization model is pretrained on AMI, MISP, MSDWILD, AVA-AVD, and others.

IEMOCAP, RAVDESS, SeniorTalk, and EmoNet-Voice show no dependency on other datasets in this section or on external datasets in the cited sources, so they do not appear in Figure 18. Although VoxBlink2 is often compared with VoxCeleb2, no direct data or method dependency between them is documented, so no link is drawn.

\FloatBarrier
\subsubsection{A pipeline centered on speaker attribution}\label{sec:1.6.3}

\begin{figure}[!htbp]
\centering
\includegraphics[width=\linewidth,height=.72\textheight,keepaspectratio]{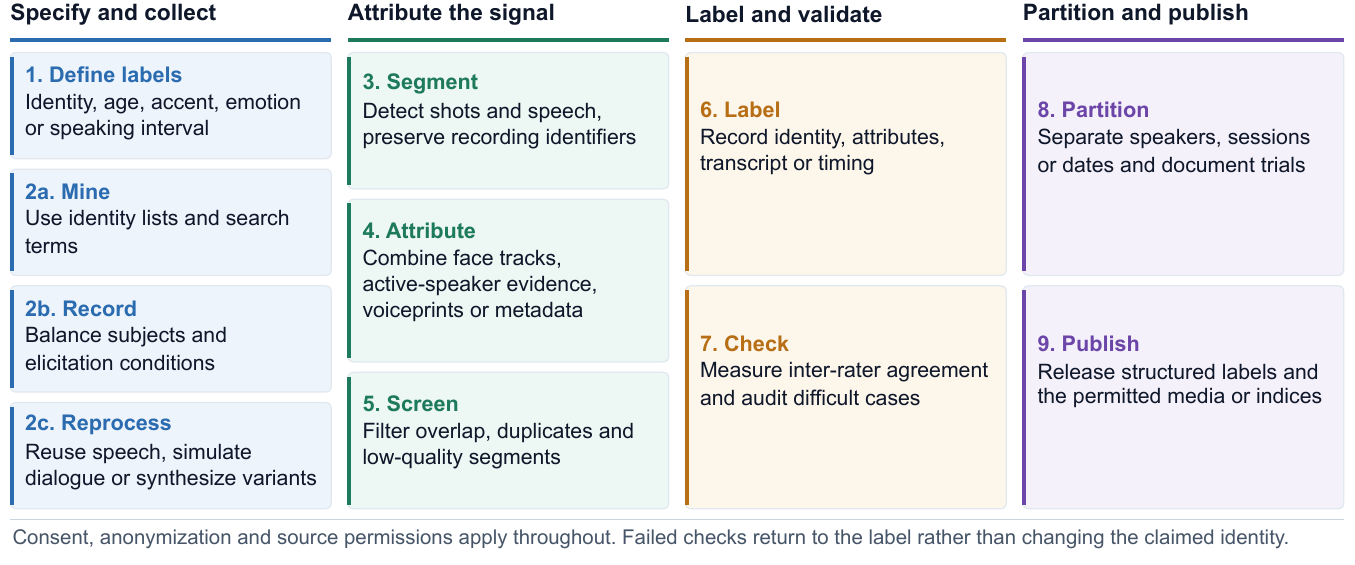}
\caption*{\textbf{Figure 19.}\enspace Speaker and paralinguistic attributes: construction workflow.}
\end{figure}

Figure 19 compares nine construction decisions across 14 datasets. The checks depend on whether the target is speaker identity, speaking time or a perceived attribute.

\pIILead{(1) Task and label schema definition.} First determine which tasks the data should support and the granularity and form of labels. Identity datasets center on speaker IDs. Attribute datasets design metadata fields for demographics, accent strength, device, and distance. Emotion datasets choose discrete categories, intensity levels, valence-arousal-dominance ratings, or time-continuous traces. Diarization instead assigns speech intervals or individual words to the speaker who produced them.

\pIILead{(2) Raw data acquisition.} There are three main routes. (a) \textbf{Web mining}: retrieve videos from platforms such as YouTube and Bilibili with target name lists or ``scene word + language word'' keyword matrices, large in scale and realistic, but with noisy labels. (b) \textbf{Controlled recording}: recruit speakers balanced in gender, age, and region, control content with scripts, topic tags, or situational elicitation, and often record synchronously with multiple devices to obtain parallel samples, controllable labels, but costly and limited in scale. (c) \textbf{Re-processing or synthesis}: derive and clean data from existing public corpora, or generate data by dialogue simulation or speech synthesis, suitable for supplying scarce or sensitive samples.

\pIILead{(3) Preprocessing and segmentation.} Web videos first undergo shot-boundary detection to prevent face tracks from drifting across shots, then audio and video streams are separated. Long audio uses VAD and forced alignment to determine speech boundaries and word timestamps. Audio is usually unified as 16 kHz mono WAV, though some datasets keep 44 kHz or 48 kHz.

\pIILead{(4) Speaker attribution.} Face recognition tests who is on screen. Lip-audio synchrony and active-speaker detection test whether the visible person is speaking. A voiceprint offers an acoustic identity check. Controlled collections can instead start from recording logs or account IDs and use voiceprints to investigate questionable attributions.

\pIILead{(5) Quality filtering.} Audio quality assessment (e.g., DNSMOS), video quality assessment, overlapped-speech detection, and duration and count thresholds remove low-quality, overlapped, or under-sampled segments, and acoustic and visual fingerprints deduplicate across sources.

\pIILead{(6) Annotation.} Some large collections start from ASR transcripts, diarization pseudo-\allowbreak{}labels or the labels used to prompt synthesis. Reviewers then check those labels. Smaller emotion studies can instead obtain independent ratings directly from trained annotators or domain experts.

\pIILead{(7) Quality validation.} Agreement between annotators measures how consistently they apply the label. Spot checks can catch transcription or timing errors, while listener tests can assess whether an emotional label matches the perceived delivery. Some projects correct disputed items or retrain a labeler on selected pseudo-labels. A second prediction by that model is not an independent reference.

\pIILead{(8) Splits and evaluation.} Holding out speakers, sessions or time periods limits different kinds of overlap. Verification trials can compare recordings across devices, distances, dialects or languages. In an open-set test, an unseen speaker need not match anyone on the enrollment list.

\pIILead{(9) Packaging and release.} RTTM, SegLST and timestamped JSON files encode who spoke when. Where recordings cannot be redistributed, a release may provide the annotations, original video identifiers and download scripts rather than the audio itself.

Privacy and ethics run through the entire pipeline: informed consent and fair compensation before controlled recording, filtering of non-public figures in web data, and mapping of all speakers to anonymous or pseudonymous IDs.

\FloatBarrier
\subsubsection{Evidence for identity, speaking time and perceived attributes}\label{sec:1.6.4}

Table 13 separates how speakers and attributes are labeled from which errors each corpus addresses.

\begingroup\surveyTableType
\setlength{\tabcolsep}{3.4pt}\setlength{\pIIAvailable}{\dimexpr\linewidth-4\tabcolsep\relax}
\setlength{\emergencystretch}{2em}\renewcommand{\arraystretch}{1.10}
\begin{longtable}{@{}>{\RaggedRight\arraybackslash}p{0.15\pIIAvailable}>{\RaggedRight\arraybackslash}p{0.5\pIIAvailable}>{\RaggedRight\arraybackslash}p{0.35\pIIAvailable}@{}}
\pIIcaption{3}{Table 13.}{Speaker and paralinguistic attributes: construction choices and trade-offs}\\[3pt]
\toprule\rowcolor{surveytablehead}
{\bfseries \textbf{Dataset / date}} & {\bfseries \textbf{Specific modifications}} & {\bfseries \textbf{Problems addressed}} \\
\midrule\endfirsthead
\pIIcaption{3}{Table 13.}{Speaker and paralinguistic attributes: construction choices and trade-offs (continued)}\\[2pt]
\toprule\rowcolor{surveytablehead}
{\bfseries \textbf{Dataset / date}} & {\bfseries \textbf{Specific modifications}} & {\bfseries \textbf{Problems addressed}} \\
\midrule\endhead
\endfoot\bottomrule\endlastfoot
\textbf{IEMOCAP}\par 2008.11 \cite{r86}\label{pair-en-13-1-0} & \pIICircled{1} The 10 professional actors form 5 male-female pairs. They perform 3 short plays and improvise situations such as losing luggage at an airport & \pIICircled{1} Solo reading lacks real interactive context and natural emotional expression \\
\pIIPairDivider{0.15}{pair-en-13-1-0}{pair-en-13-1-1}
\pIICarry{pair-en-13-1-0}{pair-en-13-1-1}{\textbf{IEMOCAP}}{(continued)} & \pIICircled{2} An 8-camera Vicon optical motion-\allowbreak{}capture system with 61 reflective markers, including 53 on the face, synchronously captures speech, video, and facial/body motion & \pIICircled{2}\pIICircled{4} Emotion labels alone do not describe the movements of a speaker's face or body \\
\pIIPairDivider{0.15}{pair-en-13-1-1}{pair-en-13-1-2}
\pIICarry{pair-en-13-1-1}{pair-en-13-1-2}{\textbf{IEMOCAP}}{(continued)} & \pIICircled{3} Only one actor wears markers per session. The partners then exchange roles and repeat the session\par \pIIInsideMethod{}\pIICircled{4} Motion reconstruction: smoothing, interpolation of missing frames, separating global head motion from local facial expression, and computing head rotation angles & \pIICircled{3} Marker equipment and mutual interference prevent capturing both \mbox{partners' motion simultaneously} \\
\pIIPairDivider{0.15}{pair-en-13-1-2}{pair-en-13-1-3}
\pIICarry{pair-en-13-1-2}{pair-en-13-1-3}{\textbf{IEMOCAP}}{(continued)} & \pIICircled{5} Annotators transcribe speech verbatim. Forced alignment supplies times for words, syllables and phones & \pIICircled{5} Provides multi-level time alignment for fine-\allowbreak{}grained analysis of speech and emotion \\
\pIIPairDivider{0.15}{pair-en-13-1-3}{pair-en-13-1-4}
\pIICarry{pair-en-13-1-3}{pair-en-13-1-4}{\textbf{IEMOCAP}}{(continued)} & \pIICircled{6} Dual-scheme emotion labels: 9 discrete categories by majority vote + three-\allowbreak{}dimensional SAM ratings of valence/\allowbreak{}activation/\allowbreak{}dominance on a 1-5 scale, with at least 3 \mbox{raters per utterance} & \pIICircled{6} A single discrete label cannot capture emotional ambiguity and continuous change. Reduces individual rater bias \\
\pIIrowrule
\textbf{RAVDESS}\par 2018.04 \cite{r87}\label{pair-en-13-2-0} & \pIICircled{1} Strict lexical matching: two semantically neutral sentences with symmetric syllable structure are used for \mbox{both speech and song channels} & \pIICircled{1} Removes interference of semantic content and speaker accent with emotion judgment, enabling speech-song comparison \\
\pIIPairDivider{0.15}{pair-en-13-2-0}{pair-en-13-2-1}
\pIICarry{pair-en-13-2-0}{pair-en-13-2-1}{\textbf{RAVDESS}}{(continued)} & \pIICircled{2} Speech covers 8 emotions and song covers 6. All except neutral have performances at both normal \mbox{and strong intensity} & \pIICircled{2} Distinguishes different intensities of the same perceived emotion \\
\pIIPairDivider{0.15}{pair-en-13-2-1}{pair-en-13-2-2}
\pIICarry{pair-en-13-2-1}{pair-en-13-2-2}{\textbf{RAVDESS}}{(continued)} & \pIICircled{3} controlled recording: sound booth, white background, uniform diffuse lighting, black clothing, no make-up or occlusion. Audio 48 kHz/16-bit, video 720p/30 fps & \pIICircled{3}\pIICircled{5} A fixed visual background and controlled acoustics reduce cues unrelated \mbox{to the performance} \\
\pIIPairDivider{0.15}{pair-en-13-2-2}{pair-en-13-2-3}
\pIICarry{pair-en-13-2-2}{pair-en-13-2-3}{\textbf{RAVDESS}}{(continued)} & \pIICircled{4} The director uses situational guidance rather than mechanical imitation. Each condition is recorded several times and the 2 best takes are selected on site\par \pIIInsideMethod{}\pIICircled{5} Split into audio-video, video-only, and audio-only modalities, with a 7-part file-naming scheme embedding modality, channel, emotion, intensity, statement, \mbox{repetition, and actor} & \pIICircled{4} The director can choose the take that best conveys the intended emotion \\
\pIIPairDivider{0.15}{pair-en-13-2-3}{pair-en-13-2-4}
\pIICarry{pair-en-13-2-3}{pair-en-13-2-4}{\textbf{RAVDESS}}{(continued)} & \pIICircled{6} 247 lay participants performed emotion-\allowbreak{}recognition validity tests on category, intensity and genuineness and 72 others performed test-retest reliability tests. Goodness measures for each file are released with the data & \pIICircled{6} Psychological experiments show the acted emotions are recognized accurately and stably by lay people, letting researchers \mbox{filter by quality} \\
\pIIrowrule
\textbf{VoxCeleb2}\par 2018.06 \cite{r77}\label{pairmap-en-13-3-1} & \pIICircled{1} A fully automatic cross-modal audio-video mining pipeline without human intervention & \pIICircled{1}\pIICircled{8} Manual or semi-\allowbreak{}automatic labeling cannot scale to millions of utterances \\
\pIIPairDivider{0.15}{pairmap-en-13-3-1}{pairmap-en-13-3-2}
\pIICarry{pairmap-en-13-3-1}{pairmap-en-13-3-2}{\textbf{VoxCeleb2}}{(continued)} & \pIICircled{2} The target list expands from VGGFace to VGGFace2, covering about 145 nationalities, removing speakers overlapping with the VoxCeleb1 test set & \pIICircled{2} The original list was dominated by Anglo-\allowbreak{}American celebrities with narrow languages and nationalities. Avoids speaker \mbox{leakage into evaluation} \\
\pIIPairDivider{0.15}{pairmap-en-13-3-2}{pairmap-en-13-3-3}
\pIICarry{pairmap-en-13-3-2}{pairmap-en-13-3-3}{\textbf{VoxCeleb2}}{(continued)} & \pIICircled{3} Pairs a person's name with the search term ``interview'' to find video of that person speaking & \pIICircled{3} Interview queries retrieve footage associated with a name. The query alone does not verify the speaker. \\
\pIIPairDivider{0.15}{pairmap-en-13-3-3}{pairmap-en-13-3-4}
\pIICarry{pairmap-en-13-3-3}{pairmap-en-13-3-4}{\textbf{VoxCeleb2}}{(continued)} & \pIICircled{4} Shot-\allowbreak{}boundary detection + CNN face detection + KLT tracking produce face tracks, filtering low-\allowbreak{}resolution, extreme-\allowbreak{}profile, and too-short tracks & \pIICircled{4} Avoids cross-shot tracking drift \mbox{and low-quality tracks} \\
\pIIPairDivider{0.15}{pairmap-en-13-3-4}{pairmap-en-13-3-5}
\pIICarry{pairmap-en-13-3-4}{pairmap-en-13-3-5}{\textbf{VoxCeleb2}}{(continued)} & \pIICircled{5} The two-stream SyncNet computes lip-audio synchronization confidence to identify active speakers & \pIICircled{5} Rejects off-screen voices and interjections during questions or \mbox{pauses} \\
\pIIPairDivider{0.15}{pairmap-en-13-3-5}{pairmap-en-13-3-6}
\pIICarry{pairmap-en-13-3-5}{pairmap-en-13-3-6}{\textbf{VoxCeleb2}}{(continued)} & \pIICircled{6} Static celebrity photos from search engines form a reference set. Cross-modal identity verification uses cosine similarity from a pretrained face recognition network \mbox{with high-\allowbreak{}confidence thresholds} & \pIICircled{6} Face matching distinguishes the target celebrity from \mbox{hosts, reporters and other speakers} \\
\pIIPairDivider{0.15}{pairmap-en-13-3-6}{pairmap-en-13-3-7}
\pIICarry{pairmap-en-13-3-6}{pairmap-en-13-3-7}{\textbf{VoxCeleb2}}{(continued)} & \pIICircled{7} Audio and visual fingerprints \mbox{identify duplicate clips across videos} & \pIICircled{7} Duplicate samples from interviews reposted by multiple channels \\
\pIIMethodRow{0.15}{0.5}{pairmap-en-13-3-7}{pairmap-en-13-3-8}\pIICarry{pairmap-en-13-3-7}{pairmap-en-13-3-8}{\textbf{VoxCeleb2}}{(continued)} & \pIICircled{8} Strict ``better none than wrong'' thresholds replace item-\allowbreak{}by-\allowbreak{}item manual review &  \\
\pIIrowrule
\textbf{CN-Celeb}\par 2020.12 \cite{r78}\label{pairmap-en-13-4-1} & \pIICircled{1} Selects speakers from different dialect regions and favors entertainers who appear in more than one \mbox{type of recording} & \pIICircled{1}\pIICircled{2} Over 90\% of VoxCeleb comes from interviews with uniform acoustics. Captures acoustic variation of the same person across emotions and vocal modes across speaking, singing, reciting and streaming \\
\pIIPairDivider{0.15}{pairmap-en-13-4-1}{pairmap-en-13-4-2}
\pIICarry{pairmap-en-13-4-1}{pairmap-en-13-4-2}{\textbf{CN-Celeb}}{(continued)} & \pIICircled{2} Covers 11 genres, including interviews, singing, drama, vlogs, live streams and recitation. CN-Celeb1 draws mainly on Bilibili. CN-Celeb2 also uses NetEase Cloud Music, Changba for singing, Ximalaya for recitation and \mbox{Douyin for vlogs} & \pIICircled{2} Provides large-scale Chinese multi-genre speaker recognition data \\
\pIIPairDivider{0.15}{pairmap-en-13-4-2}{pairmap-en-13-4-3}
\pIICarry{pairmap-en-13-4-2}{pairmap-en-13-4-3}{\textbf{CN-Celeb}}{(continued)} & \pIICircled{3} Face pipeline with RetinaFace detection + ArcFace identity matching + MOSSE tracking & \pIICircled{3} Face detection, matching and tracking establish a candidate visual identity before the voice check. \\
\pIIPairDivider{0.15}{pairmap-en-13-4-3}{pairmap-en-13-4-4}
\pIICarry{pairmap-en-13-4-3}{pairmap-en-13-4-4}{\textbf{CN-Celeb}}{(continued)} & \pIICircled{4} A speaker-recognition system checks the identity of a face track after SyncNet checks synchrony. A high voiceprint score can retain a clip with weak visual sync. A very low voiceprint score can reject a clip even if visual sync is strong & \pIICircled{4} Frequent cuts, occlusion, and profiles in drama and vlogs make visual-only SyncNet miss or misjudge. Valid-\allowbreak{}segment recall in complex genres rises by 30\% absolute \\
\pIIPairDivider{0.15}{pairmap-en-13-4-4}{pairmap-en-13-4-5}
\pIICarry{pairmap-en-13-4-4}{pairmap-en-13-4-5}{\textbf{CN-Celeb}}{(continued)} & \pIICircled{5} Each reviewer verifies the recordings for assigned identities, followed by a second spot check. Reviewing 1 hour of audio after automation takes about 1 hour of work, versus about 4 hours with a fully manual workflow & \pIICircled{4}\pIICircled{5} Low-cost manual review replaces pure algorithmic thresholds, keeping labels clean while retaining the hard cross-genre boundary samples algorithms struggle with \\
\pIIPairDivider{0.15}{pairmap-en-13-4-5}{pairmap-en-13-4-6}
\pIICarry{pairmap-en-13-4-5}{pairmap-en-13-4-6}{\textbf{CN-Celeb}}{(continued)} & \pIICircled{6} Retains short fragments rather than filtering them out. Mean duration is about 2.1 s, with about 32\% \mbox{shorter than 2 s} & \pIICircled{6} Brings data closer to short-\allowbreak{}utterance use in real speaker verification \\
\pIIrowrule
\textbf{3D-Speaker}\par 2023.06 \cite{r85}\label{en-t13-r5-0} & \pIICircled{1} Synchronous parallel recording: the same speech is captured simultaneously by devices at different positions, forming natural contrasts in channel and distance\par \pIIInsideMethod{}\pIICircled{2} \textbf{Device dimension}: 8 device types, including iPhones, Android phones, iPads, laptops, voice recorders, unidirectional microphones, and an 8-channel differential \mbox{circular array at 48 kHz} & \pIICircled{1}\pIICircled{2}\pIICircled{3}\pIICircled{4} In wild data, device, distance, and accent are entangled and cannot be controlled separately. Fixing ``speaker + content'' isolates each factor and \mbox{supports disentanglement research} \\
\pIIPairDivider{0.15}{en-t13-r5-0}{en-t13-r5-1}
\pIICarry{en-t13-r5-0}{en-t13-r5-1}{\textbf{3D-Speaker}}{(continued)} & \pIICircled{3} \textbf{Distance dimension}: shuffles devices before each session across 12 distances from 0.1 to 4 m. Laptops remain within 1 m and directional microphones within 0.3 m & \pIICircled{3} Introduces SNR and reverberation variation while keeping scenes realistic \\
\pIIPairDivider{0.15}{en-t13-r5-1}{en-t13-r5-2}
\pIICarry{en-t13-r5-1}{en-t13-r5-2}{\textbf{3D-Speaker}}{(continued)} & \pIICircled{4} \textbf{Dialect dimension}: 1,074 speakers record one segment in Mandarin and one in their home dialect, deliberately choosing 13 Chinese dialects/\allowbreak{}Mandarin branches that differ strongly from Mandarin and from each other & \pIICircled{4} Supports disentangling linguistic content/\allowbreak{}accent from voiceprint features \\
\pIIPairDivider{0.15}{en-t13-r5-2}{en-t13-r5-3}
\pIICarry{en-t13-r5-2}{en-t13-r5-3}{\textbf{3D-Speaker}}{(continued)} & \pIICircled{5} Tests on 240 speakers absent from training. Evaluation covers cross-\allowbreak{}device, cross-\allowbreak{}distance, cross-\allowbreak{}dialect and dialect identification. The distance split is at 0.8 m. Enrollment and test utterances use different text & \pIICircled{5} Standardized evaluation of robustness and OOD generalization across channels, far field, \mbox{and dialects, removing text shortcuts} \\
\pIIPairDivider{0.15}{en-t13-r5-3}{align-en-13-5-item6}
\pIICarry{en-t13-r5-3}{align-en-13-5-item6}{\textbf{3D-Speaker}}{(continued)} & \pIICircled{6} Mandarin transcripts are added, and device and utterance IDs link all concurrent recordings of \mbox{the same moment} & \pIICircled{1}\pIICircled{6} Parallel data serve self-\allowbreak{}supervised and contrastive learning directly, and transcripts support multi-task research \\
\pIIrowrule
\textbf{VoxBlink2}\par 2024.07 \cite{r79}\label{pair-en-13-6-0} & \pIICircled{1} Searches YouTube with generic keywords in 18 languages for ordinary content creators, using channel avatars as identity references and keeping only users whose \mbox{avatars show a clear face} & \pIICircled{1} Breaks the scale ceiling of celebrity data, growing from about 38k speakers in v1 to more than 111k across 18 languages \\
\pIIPairDivider{0.15}{pair-en-13-6-0}{pair-en-13-6-1}
\pIICarry{pair-en-13-6-0}{pair-en-13-6-1}{\textbf{VoxBlink2}}{(continued)} & \pIICircled{2} Extends from short videos to regular long videos, uniformly taking the first minute of each video & \pIICircled{2} Increases diversity of speaking scenes, background noise, and emotion \mbox{while controlling compute} \\
\pIIPairDivider{0.15}{pair-en-13-6-1}{pair-en-13-6-2}
\pIICarry{pair-en-13-6-1}{pair-en-13-6-2}{\textbf{VoxBlink2}}{(continued)} & \pIICircled{3} The bypass branch samples frames sparsely and weights them by cosine similarity to the avatar. It uses at most 10 per person, about 200k faces in all, to train a closed-set classifier with an ArcFace head & \pIICircled{3}\pIICircled{4} Domain shift between polished static avatars and multi-angle, variably lit video faces. Manual spot-check identity accuracy rises from 72\% to 92\% \\
\pIIPairDivider{0.15}{pair-en-13-6-2}{pair-en-13-6-3}
\pIICarry{pair-en-13-6-2}{pair-en-13-6-3}{\textbf{VoxBlink2}}{(continued)} & \pIICircled{4} The main branch samples frames at high rate, links single-\allowbreak{}person visual tracks by IoU thresholds, and the in-set classifier identifies frame by frame whether the \mbox{person is the channel owner} & \pIICircled{4} Screens out guest appearances and frames with more than one person \\
\pIIPairDivider{0.15}{pair-en-13-6-3}{pair-en-13-6-4}
\pIICarry{pair-en-13-6-3}{pair-en-13-6-4}{\textbf{VoxBlink2}}{(continued)} & \pIICircled{5} Adds independent overlapped speech detection (OSD) alongside Seq2Seq audio-\allowbreak{}visual active speaker detection & \pIICircled{5} Rejects crosstalk and interjections that could be attributed to the target speaker \\
\pIIPairDivider{0.15}{pair-en-13-6-4}{pair-en-13-6-5}
\pIICarry{pair-en-13-6-4}{pair-en-13-6-5}{\textbf{VoxBlink2}}{(continued)} & \pIICircled{6} Whisper supplies transcripts. Open-set speaker identification (OSSI) tests 60-6,000 enrolled speakers alongside queries from unknown speakers & \pIICircled{6} Tests both recognition of enrolled speakers and rejection of unenrolled voices \\
\pIIrowrule
\textbf{SeniorTalk}\par 2025.03 \cite{r84}\label{pair-en-13-7-0} & \pIICircled{1} Targeted recruitment of the very elderly: 202 native Chinese speakers aged 75-85 with a mean age of 79.5 from 16 provincial regions, balanced between north and south & \pIICircled{1} Existing elderly speech corpora set the age threshold at 55, leaving samples above \mbox{75 extremely scarce} \\
\pIIPairDivider{0.15}{pair-en-13-7-0}{pair-en-13-7-1}
\pIICarry{pair-en-13-7-0}{pair-en-13-7-1}{\textbf{SeniorTalk}}{(continued)} & \pIICircled{2} Recorded in real indoor environments such as elderly-\allowbreak{}care facilities with common smartphones, 70\% Android and 30\% iOS, placed equidistant between the two speakers & \pIICircled{2} Keeps capture conditions close to \mbox{real smart-\allowbreak{}device use} \\
\pIIPairDivider{0.15}{pair-en-13-7-1}{pair-en-13-7-2}
\pIICarry{pair-en-13-7-1}{pair-en-13-7-2}{\textbf{SeniorTalk}}{(continued)} & \pIICircled{3} Unscripted dyadic spontaneous conversation guided by 58 topic tags in 13 categories, 25-50 min per session & \pIICircled{3} Read speech cannot reflect how the elderly actually communicate, and cognitive decline makes silences likely \\
\pIIPairDivider{0.15}{pair-en-13-7-2}{pair-en-13-7-3}
\pIICarry{pair-en-13-7-2}{pair-en-13-7-3}{\textbf{SeniorTalk}}{(continued)} & \pIICircled{4} Written and oral informed consent with compensation at local purchasing power, ID cards used only to verify age, after which all sensitive identifiers are removed \mbox{and replaced with anonymous codes} & \pIICircled{4} Ethical protection of biometric data from \mbox{a vulnerable group} \\
\pIIPairDivider{0.15}{pair-en-13-7-3}{pair-en-13-7-4}
\pIICarry{pair-en-13-7-3}{pair-en-13-7-4}{\textbf{SeniorTalk}}{(continued)} & \pIICircled{5} Fourteen local-dialect annotators segment and correct ASR transcripts with multi-stage QC. The 4 layers cover 8 dimensions: speaker demographics and device model, session turn times and overlap, utterance transcripts and accent strength from 0 to 3, and token-level laughter, noise, music or other nonlexical sounds. Demographics \mbox{include age, gender and birthplace} & \pIICircled{5} Accent grades and paralinguistic labels allow analysis of dialect and age-related recognition errors and \mbox{support research on health monitoring} \\
\pIIPairDivider{0.15}{pair-en-13-7-4}{pair-en-13-7-5}
\pIICarry{pair-en-13-7-4}{pair-en-13-7-5}{\textbf{SeniorTalk}}{(continued)} & \pIICircled{6} Task-\allowbreak{}specific splits: verification/\allowbreak{}diarization split by conversation with 20,000 positive/\allowbreak{}negative trials, ASR split 8:1:1 by speaker. Speech editing split 9:1 & \pIICircled{6} Separate splits support verification, diarization, recognition and speech editing without reusing the held-out units \\
\pIIrowrule
\textbf{M3SD / MISP-M3SD}\par 2025.06 \cite{r81}\label{pair-en-13-8-0} & \pIICircled{1} A ``scene word + language word'' keyword matrix, with switched site regions and translation tools, retrieves videos across platforms covering 14 scenes and 16 languages. Videos under 3 minutes are removed and resolution \mbox{fixed at 720p} & \pIICircled{1} Earlier diarization corpora often record meetings in a narrow range of \mbox{languages and settings} \\
\pIIPairDivider{0.15}{pair-en-13-8-0}{pair-en-13-8-1}
\pIICarry{pair-en-13-8-0}{pair-en-13-8-1}{\textbf{M3SD / MISP-M3SD}}{(continued)} & \pIICircled{2} \textbf{Five-stage cascaded automatic cleaning}: PySceneDetect splits shots at threshold 30. FFmpeg separates audio at 44 kHz. Clips need DNSMOS OVRL of at least 3, an MD-VQA threshold of 60, SyncNet offset of at most 5 frames and confidence of at least 1 & \pIICircled{2} Frequent edits, blur, noise, off-screen voices, and AV desynchronization \mbox{in web videos} \\
\pIIPairDivider{0.15}{pair-en-13-8-1}{pair-en-13-8-2}
\pIICarry{pair-en-13-8-1}{pair-en-13-8-2}{\textbf{M3SD / MISP-M3SD}}{(continued)} & \pIICircled{3} RetinaFace detection + DeepSORT tracking + 27 specific MediaPipe landmarks extract the lip ROI & \pIICircled{3} Stable lip-motion extraction under changing distance and viewpoint \\
\pIIPairDivider{0.15}{pair-en-13-8-2}{pair-en-13-8-3}
\pIICarry{pair-en-13-8-2}{pair-en-13-8-3}{\textbf{M3SD / MISP-M3SD}}{(continued)} & \pIICircled{4} \textbf{Multi-\allowbreak{}branch parallel pseudo-\allowbreak{}labels}: DOVER-LAP combines an audio-\allowbreak{}visual diarizer pretrained on AMI, MISP, MSDWILD and AVA-AVD with the audio-only 3D-Speaker branch. MISP-M3SD adds a visual-only branch. Voting accounts for overlapping speech & \pIICircled{4} Combines vision's advantage in overlapped speech with audio's advantage in global speaker consistency, compensating for visual failures due to occlusion, head turns, \mbox{and off-screen voices} \\
\pIIPairDivider{0.15}{pair-en-13-8-3}{pair-en-13-8-4}
\pIICarry{pair-en-13-8-3}{pair-en-13-8-4}{\textbf{M3SD / MISP-M3SD}}{(continued)} & \pIICircled{5} Agreeing branches supply automatic labels. Reviewers inspect only clear conflicts & \pIICircled{5} Frame-level manual labeling of 770+ hours is too costly. Keeps labels reliable \\
\pIIPairDivider{0.15}{pair-en-13-8-4}{pair-en-13-8-5}
\pIICarry{pair-en-13-8-4}{pair-en-13-8-5}{\textbf{M3SD / MISP-M3SD}}{(continued)} & \pIICircled{6} Each round of diarization training uses pseudo-labels selected by the preceding model & \pIICircled{6} Model performance and pseudo-\allowbreak{}label quality reinforce each other \\
\pIIPairDivider{0.15}{pair-en-13-8-5}{pair-en-13-8-6}
\pIICarry{pair-en-13-8-5}{pair-en-13-8-6}{\textbf{M3SD / MISP-M3SD}}{(continued)} & \pIICircled{7} Splits keep the distributions of scene, language, duration, speaker count, and overlap rate consistent. Only audio and oracle.rttm are released, with video IDs \mbox{and download scripts} & \pIICircled{7} Matches split distributions on the listed variables. Video identifiers avoid packaging the underlying video files \\
\pIIrowrule
\textbf{EmoNet-\allowbreak{}Voice}\par 2025.06 \cite{r88}\label{en-t13-r9-0} & \pIICircled{1} Combining psychological literature, expert clustering, and multiple rounds of semantic refinement, builds a 40-class fine-\allowbreak{}grained emotion taxonomy adding cognitive states such as focus and contemplation, physical sensations such as pain and fatigue, and social emotions such as embarrassment, shame and pride to basic emotions & \pIICircled{1} A set of 6-10 basic emotions cannot express all the distinctions in the \mbox{finer label vocabulary} \\
\pIIPairDivider{0.15}{en-t13-r9-0}{en-t13-r9-1}
\pIICarry{en-t13-r9-0}{en-t13-r9-1}{\textbf{EmoNet-\allowbreak{}Voice}}{(continued)} & \pIICircled{2} A synthetic speech route using GPT-4 OmniAudio, with prompts casting the model as ``an actor at a film audition'' who expresses the target emotion strongly from the first word, adding paralinguistic features such as rate and volume changes and non-verbal vocalizations & \pIICircled{2} Avoids psychological harm and privacy issues of asking human actors to record sensitive emotions such as pain and shame, obtaining such data legally. Avoids monotonous reading style \mbox{and increases naturalness} \\
\pIIPairDivider{0.15}{en-t13-r9-1}{en-t13-r9-2}
\pIICarry{en-t13-r9-1}{en-t13-r9-2}{\textbf{EmoNet-\allowbreak{}Voice}}{(continued)} & \pIICircled{3} Uses 11 synthetic voices, 6 female and 5 male, with several regional accents in English, German, Spanish and French. Clips last 3-30 s at 24 kHz & \pIICircled{3} Varies the synthetic voice, accent and language rather than only the emotion label \\
\pIIPairDivider{0.15}{en-t13-r9-2}{en-t13-r9-3}
\pIICarry{en-t13-r9-2}{en-t13-r9-3}{\textbf{EmoNet-\allowbreak{}Voice}}{(continued)} & \pIICircled{4} Big provides about 4,500-5,000 h for pretraining. Its 40 emotion classes are synthesis targets, while auxiliary models supply soft intensity labels. Bench is \mbox{reserved for evaluation}\par \pIIInsideMethod{}\pIICircled{5} Bench draws 12,600 clips by stratified sampling over emotion category with at least 300 per class, \mbox{language and voice, and intensity} & \pIICircled{4}\pIICircled{5} Separates large-scale representation-\allowbreak{}learning data from a high-\allowbreak{}credibility evaluation set, balancing scale and quality \\
\pIIPairDivider{0.15}{en-t13-r9-3}{en-t13-r9-5}
\pIICarry{en-t13-r9-3}{en-t13-r9-5}{\textbf{EmoNet-\allowbreak{}Voice}}{(continued)} & \pIICircled{6} 6 experts with at least a bachelor's degree in psychology label intensity on a 0-2 scale mapped to 0-10 with double-\allowbreak{}blind independent ratings + confirmation by a third expert, keeping the team gender-\allowbreak{}balanced & \pIICircled{6} Reduces subjectivity and gender bias in emotion labeling for high-\allowbreak{}consensus labels \\
\pIIrowrule
\textbf{SPGISpeech 2.0}\par 2025.08 \cite{r82}\label{pair-en-13-10-0} & \pIICircled{1} The source shifts from single-\allowbreak{}speaker statements in 1.0 to spontaneous multi-\allowbreak{}speaker dialogue in Q\&A sessions of earnings calls, with at least 2 speakers and 1 change per segment, up to 7 speakers & \pIICircled{1}\pIICircled{3}\pIICircled{4} Short single-\allowbreak{}speaker segments in 1.0 cannot support long-form diarization \mbox{and speaker-\allowbreak{}attributed ASR} \\
\pIIPairDivider{0.15}{pair-en-13-10-0}{pair-en-13-10-1}
\pIICarry{pair-en-13-10-0}{pair-en-13-10-1}{\textbf{SPGISpeech 2.0}}{(continued)} & \pIICircled{2} \textbf{Public-\allowbreak{}figure filtering and recall}: a list of company-\allowbreak{}affiliated public figures from the S\&P CapIQ database is built. Named speakers outside the list are removed, but frequent speakers appearing over 10 times are re-included. Speakers are mapped to anonymous IDs consistent across calls, and untraceable ones marked -1 & \pIICircled{2} Protects voiceprints and identities of non-public figures while keeping \mbox{frequent public figures} \\
\pIIPairDivider{0.15}{pair-en-13-10-1}{pair-en-13-10-2}
\pIICarry{pair-en-13-10-1}{pair-en-13-10-2}{\textbf{SPGISpeech 2.0}}{(continued)} & \pIICircled{3} Segment length extended from \ensuremath{\leq} 15 s to 50-90 s, cross-\allowbreak{}validated by Gentle and NeMo, requiring at least 5 words at both ends to align in both frameworks\par \pIIInsideMethod{}\pIICircled{4} Full formatted text with ``|'' inserted at speaker changes, plus SegLST speaker-\allowbreak{}segment files and \mbox{JSON word timestamps} & \pIICircled{3} Two aligners check word boundaries near the start and end of longer segments \\
\pIIPairDivider{0.15}{pair-en-13-10-2}{pair-en-13-10-3}
\pIICarry{pair-en-13-10-2}{pair-en-13-10-3}{\textbf{SPGISpeech 2.0}}{(continued)} & \pIICircled{5} Relaxed filtering thresholds for names and style conventions, with two-stage text restoration: inference from a verbatim-\allowbreak{}trained ASR is aligned with human labels, formatted numbers are restored to spoken form, and pleasantries, stutter repairs, and fillers removed by editors \mbox{are added back} & \pIICircled{5} Professional transcripts can regularize the words spoken. Releasing both formatted text and verbatim-\allowbreak{}aligned text preserves examples that strict matching would discard \\
\pIIPairDivider{0.15}{pair-en-13-10-3}{pair-en-13-10-4}
\pIICarry{pair-en-13-10-3}{pair-en-13-10-4}{\textbf{SPGISpeech 2.0}}{(continued)} & \pIICircled{6} Keeps at most 35\% of any call, with mean and median counts of at least 4 segments per known speaker. Overlapping talk is transcribed in full and in speaker order. Pretrained ASR, diarization and speaker models reject the worst 10\% of calls & \pIICircled{6} Restricts the contribution of any one call and screens for noise or heavy overlap \\
\pIIPairDivider{0.15}{pair-en-13-10-4}{pair-en-13-10-5}
\pIICarry{pair-en-13-10-4}{pair-en-13-10-5}{\textbf{SPGISpeech 2.0}}{(continued)} & \pIICircled{7} \textbf{Chronological splits}: each call goes entirely into one subset, with training earlier than validation and validation earlier than test. At least 50\% of speakers in validation and test appear in training & \pIICircled{7} Prevents leakage across time and within the same call while supporting both known- and unknown-\allowbreak{}speaker evaluation \\
\pIIrowrule
\textbf{LibriConvo}\par 2025.10 \cite{r83}\label{pair-en-13-11-0} & \pIICircled{1} Uses KDE to fit pause and overlap distributions in the SASC speaker-\allowbreak{}aware simulator. Each speaker retains a mean timing pattern with local variation. A first-order Markov chain determines turn transitions & \pIICircled{1} Simple concatenation yields unnatural turn transitions and distorted silences \\
\pIIPairDivider{0.15}{pair-en-13-11-0}{pair-en-13-11-1}
\pIICarry{pair-en-13-11-0}{pair-en-13-11-1}{\textbf{LibriConvo}}{(continued)} & \pIICircled{2} Silero VAD re-\allowbreak{}calibrates speech boundaries of English CallHome as the source of timing statistics \mbox{and transition probabilities} & \pIICircled{2} Coarse manual timestamps produce unrealistic long overlaps or silences \\
\pIIPairDivider{0.15}{pair-en-13-11-1}{pair-en-13-11-2}
\pIICarry{pair-en-13-11-1}{pair-en-13-11-2}{\textbf{LibriConvo}}{(continued)} & \pIICircled{3} Deterministic piecewise-\allowbreak{}linear pause compression (t = 1.0, s = 0.4) keeps short pauses and overlaps within ±1 s and compresses long pauses proportionally & \pIICircled{3} Removes sluggishness from overly long pauses while preserving the relative order of long and short pauses \\
\pIIPairDivider{0.15}{pair-en-13-11-2}{pair-en-13-11-3}
\pIICarry{pair-en-13-11-2}{pair-en-13-11-3}{\textbf{LibriConvo}}{(continued)} & \pIICircled{4} Selects 2-10-s utterances from LibriTTS and restricts all utterances in a conversation to the same audiobook & \pIICircled{4} Random cross-\allowbreak{}document sentence sampling breaks contextual semantics and weakens LM-\allowbreak{}dependent ASR \\
\pIIPairDivider{0.15}{pair-en-13-11-3}{pair-en-13-11-4}
\pIICarry{pair-en-13-11-3}{pair-en-13-11-4}{\textbf{LibriConvo}}{(continued)} & \pIICircled{5} RIR selection: realism scores for each speaker-microphone combination are computed from height, distance, elevation, and azimuth. Speakers in a conversation share a room with azimuths at least 20° apart, and about 40\% of conversations are convolved with reverberation & \pIICircled{5} Avoids unrealistic spatial setups such as microphones against ceilings or walls and collinear sources, and covers both clean \mbox{and reverberant conditions} \\
\pIIPairDivider{0.15}{pair-en-13-11-4}{pair-en-13-11-5}
\pIICarry{pair-en-13-11-4}{pair-en-13-11-5}{\textbf{LibriConvo}}{(continued)} & \pIICircled{6} A heuristic graph-\allowbreak{}grouping algorithm binds speakers who appeared in the same conversation, achieving \mbox{strictly speaker-\allowbreak{}disjoint splits} & \pIICircled{6} Tests a speaker absent from training rather than recall of a familiar voiceprint \\
\pIIPairDivider{0.15}{pair-en-13-11-5}{pair-en-13-11-6}
\pIICarry{pair-en-13-11-5}{pair-en-13-11-6}{\textbf{LibriConvo}}{(continued)} & \pIICircled{7} Releases a full original version and a 30-s segmented version keeping absolute time offsets, matching Whisper's input length and serialized output based on <sc> tokens & \pIICircled{7} Lowers the barrier to end-to-end multi-\allowbreak{}talker ASR and diarization baselines \\
\pIIrowrule
\textbf{Tidy\allowbreak{}Voice\allowbreak{}X\_\allowbreak{}ASV}\par 2025.11 \cite{r90}\label{pairmap-en-13-12-1} & \pIICircled{1} Based on the read-speech subset of Mozilla Common Voice to reduce interference from register and emotion & \pIICircled{1} Restricting the source to read speech limits variation in register when comparing voices across languages. \\
\pIIPairDivider{0.15}{pairmap-en-13-12-1}{pairmap-en-13-12-2}
\pIICarry{pairmap-en-13-12-1}{pairmap-en-13-12-2}{\textbf{Tidy\allowbreak{}Voice\allowbreak{}X\_\allowbreak{}ASV}}{(continued)} & \pIICircled{2} Follows the TidyVoice voiceprint clustering and outlier removal to check voiceprint consistency \mbox{within each client\_id} & \pIICircled{2} Multiple people recording under one crowdsourced account creates label noise \\
\pIIPairDivider{0.15}{pairmap-en-13-12-2}{pairmap-en-13-12-3}
\pIICarry{pairmap-en-13-12-2}{pairmap-en-13-12-3}{\textbf{Tidy\allowbreak{}Voice\allowbreak{}X\_\allowbreak{}ASV}}{(continued)} & \pIICircled{3} Keeps only cross-\allowbreak{}lingual speakers who recorded at \mbox{least 2 languages} & \pIICircled{3}\pIICircled{5} Voiceprint models are disturbed by language switching and carry language bias \\
\pIIPairDivider{0.15}{pairmap-en-13-12-3}{pairmap-en-13-12-4}
\pIICarry{pairmap-en-13-12-3}{pairmap-en-13-12-4}{\textbf{Tidy\allowbreak{}Voice\allowbreak{}X\_\allowbreak{}ASV}}{(continued)} & \pIICircled{4} Pseudonymized IDs with re-\allowbreak{}identification and cross-\allowbreak{}database linking prohibited. A speaker/\allowbreak{}language/\allowbreak{}utterance hierarchy. Unified 16 kHz mono WAV & \pIICircled{4}\pIICircled{6} Pseudonymous IDs limit disclosure. The terms prohibit re-identifying or linking contributors across corpora. \\
\pIIPairDivider{0.15}{pairmap-en-13-12-4}{pairmap-en-13-12-5}
\pIICarry{pairmap-en-13-12-4}{pairmap-en-13-12-5}{\textbf{Tidy\allowbreak{}Voice\allowbreak{}X\_\allowbreak{}ASV}}{(continued)} & \pIICircled{5} Holds out speakers across splits. Trials vary speaker identity and language independently, covering all four combinations of same and different speaker or language. Cross-gender trials are excluded & \pIICircled{5} Prevents models from using language or gender differences as shortcuts \\
\pIIMethodRow{0.15}{0.5}{pairmap-en-13-12-5}{pairmap-en-13-12-6}\pIICarry{pairmap-en-13-12-5}{pairmap-en-13-12-6}{\textbf{Tidy\allowbreak{}Voice\allowbreak{}X\_\allowbreak{}ASV}}{(continued)} & \pIICircled{6} Use restricted to 1:1 speaker verification &  \\
\pIIrowrule
\textbf{TidyVoice}\par 2026.01 \cite{r80}\label{pair-en-13-13-0} & \pIICircled{1} Builds on Mozilla Common Voice and purifies crowdsourced account IDs with speaker verification\par \pIIInsideMethod{}\pIICircled{2} A ResNet-293 pretrained on VoxBlink2 and VoxCeleb2 extracts 256-dim voiceprint embeddings\par \pIIInsideMethod{}\pIICircled{3} \textbf{Within-\allowbreak{}language cleaning}: a reference enrollment utterance is designated within each client\_id, and recordings with cosine similarity below 0.4 are removed & \pIICircled{1}\pIICircled{2}\pIICircled{3} Shared devices or proxy recording under one account create ``one ID, many speakers'', adding label noise to \mbox{speaker recognition training} \\
\pIIPairDivider{0.15}{pair-en-13-13-0}{pair-en-13-13-1}
\pIICarry{pair-en-13-13-0}{pair-en-13-13-1}{\textbf{TidyVoice}}{(continued)} & \pIICircled{4} Removes a client\_id when many of its cross-\allowbreak{}language pairs score below 0.2. This removes 433 IDs, about 9\% of the total, and retains 4,474 multilingual speakers & \pIICircled{4} Flags accounts for which recordings in different languages may come \mbox{from different speakers} \\
\pIIPairDivider{0.15}{pair-en-13-13-1}{pair-en-13-13-2}
\pIICarry{pair-en-13-13-1}{pair-en-13-13-2}{\textbf{TidyVoice}}{(continued)} & \pIICircled{5} Keeps speakers with at least 5 valid recordings and applies silence trimming, volume normalization, 16 kHz resampling, and ID pseudonymization & \pIICircled{5} Sets a minimum number of usable recordings per speaker and replaces account \mbox{IDs with pseudonyms} \\
\pIIPairDivider{0.15}{pair-en-13-13-2}{pair-en-13-13-3}
\pIICarry{pair-en-13-13-2}{pair-en-13-13-3}{\textbf{TidyVoice}}{(continued)} & \pIICircled{6} Tidy-M covers monolingual verification in 81 languages. Tidy-X covers cross-\allowbreak{}lingual verification in 40 languages. Its 12 million test trials vary whether the speaker and \mbox{the language match} & \pIICircled{6} Separate test conditions distinguish a change in speaker from a change in \mbox{the language spoken} \\
\pIIPairDivider{0.15}{pair-en-13-13-3}{pair-en-13-13-4}
\pIICarry{pair-en-13-13-3}{pair-en-13-13-4}{\textbf{TidyVoice}}{(continued)} & \pIICircled{7} Extends to Tidy\allowbreak{}Voice\allowbreak{}X2\_\allowbreak{}ASV with 38 unseen languages and about 2,000 multilingual speakers & \pIICircled{7} Supports robustness evaluation in \mbox{zero-shot cross-\allowbreak{}lingual settings} \\
\pIIrowrule
\textbf{MSP-\allowbreak{}Conversation}\par 2026.03 \cite{r89}\label{pair-en-13-14-0} & \pIICircled{1} Selects from the raw MSP-Podcast pool indexed by existing sentence-\allowbreak{}level emotion labels, prioritizing podcasts with extreme or volatile emotions while tracking the valence/\allowbreak{}arousal/\allowbreak{}dominance distribution for balance. Manual listening removes poor-\allowbreak{}quality or inappropriate content & \pIICircled{1} Existing emotion labels guide sampling from conversational podcasts without eliciting new acted performances \\
\pIIPairDivider{0.15}{pair-en-13-14-0}{pair-en-13-14-1}
\pIICarry{pair-en-13-14-0}{pair-en-13-14-1}{\textbf{MSP-\allowbreak{}Conversation}}{(continued)} & \pIICircled{2} Extracts complete 10-20-minute conversations, deliberately keeping 12,555 turns overlapping with MSP-Podcast, and cuts them at natural pauses into 3-7-minute sub-clips, yielding 908 clips in all & \pIICircled{2} Supports comparing annotation with and without context and eases the cognitive load of long continuous annotation \\
\pIIPairDivider{0.15}{pair-en-13-14-1}{pair-en-13-14-2}
\pIICarry{pair-en-13-14-1}{pair-en-13-14-2}{\textbf{MSP-\allowbreak{}Conversation}}{(continued)} & \pIICircled{3} \textbf{Time-\allowbreak{}continuous emotion annotation}: participants rate audio in CARMA with a joystick ranging from -100 to 100 that returns to 0 on release. Raters must be long-term U.S. residents and pass an ICC test on SEMAINE audio & \pIICircled{3} Sentence-\allowbreak{}level discrete labels cannot capture how emotion evolves in conversation. Controls cultural effects \mbox{on emotion perception} \\
\pIIPairDivider{0.15}{pair-en-13-14-2}{pair-en-13-14-3}
\pIICarry{pair-en-13-14-2}{pair-en-13-14-3}{\textbf{MSP-\allowbreak{}Conversation}}{(continued)} & \pIICircled{4} \textbf{Anti-\allowbreak{}fatigue and anti-\allowbreak{}crosstalk}: one dimension at a time, rotating across dimensions in groups of 10 random sub-clips, at most 1 hour per session. Each dimension of each sub-clip is labeled independently by at least 6 annotators. Cronbach's alpha is monitored in real time and 2 low-\allowbreak{}agreement \mbox{annotators were removed} & \pIICircled{4} Rotating the rating dimension limits fatigue and interference between ratings \\
\pIIPairDivider{0.15}{pair-en-13-14-3}{pair-en-13-14-4}
\pIICarry{pair-en-13-14-3}{pair-en-13-14-4}{\textbf{MSP-\allowbreak{}Conversation}}{(continued)} & \pIICircled{5} \textbf{Trace post-\allowbreak{}processing}: median filtering with 120-ms windows and 100-ms hops, resampling to 10 Hz, filling empty windows. Whole traces are shifted 3 s earlier to compensate annotator reaction delay & \pIICircled{5} Time misalignment from inconsistent computer sampling rates and \mbox{human perception-action lag} \\
\pIIPairDivider{0.15}{pair-en-13-14-4}{pair-en-13-14-5}
\pIICarry{pair-en-13-14-4}{pair-en-13-14-5}{\textbf{MSP-\allowbreak{}Conversation}}{(continued)} & \pIICircled{6} \textbf{Multi-tier diarization in ELAN}: annotates overlap, laughter and crying. People label the first 89 sessions from scratch and correct pyannote labels for the remaining 221. Gender and speaker IDs are inherited from \mbox{MSP-Podcast by matching overlapping turns} & \pIICircled{6} Provides precise speaker attribution for multi-party interaction and group emotion dynamics research at lower diarization cost \\
\pIIPairDivider{0.15}{pair-en-13-14-5}{pair-en-13-14-6}
\pIICarry{pair-en-13-14-5}{pair-en-13-14-6}{\textbf{MSP-\allowbreak{}Conversation}}{(continued)} & \pIICircled{7} Four-way split by speaker and podcast source, with Test2 as a blind set whose labels are withheld & \pIICircled{7} Prevents overfitting to specific voiceprints or podcast background sounds and keeps public evaluation fair \\
\pIIendguard
\end{longtable}\endgroup

\pIIsummary{\textbf{Summary.} Speaker identity, diarization and perceived emotion require different evidence. A face track can establish who is visible. Lip-speech synchrony and a voiceprint supply different checks on who is audible. Diarization must also assign intervals in multi-speaker recordings. Emotion traces record how listeners judged delivery over time, so annotator agreement matters more than an identity match. Synthesis and reuse can broaden coverage, but a synthetic voice or label should remain distinguishable from an observation.}

\FloatBarrier
\subsection{Spoken Language Understanding and Dialogue Data}\label{sec:1.7}

\FloatBarrier
\subsubsection{From intents and slots to instructions and interaction}\label{sec:1.7.1}

A spoken request can be transcribed correctly yet assigned the wrong intent. Snips~\cite{r91} and FSC~\cite{r92} annotate commands. SLURP~\cite{r93} and Speech-MASSIVE~\cite{r94} distinguish scenario, action and entity, while STOP~\cite{r95} retains a nested semantic parse. RealTalk-CN~\cite{r96} tracks intents, dialogue states and slots across turns. SpokenNativQA~\cite{r97}, LongAudio-XL~\cite{r98} and AudioMCQ~\cite{r99} pose open-ended or multiple-choice questions. Audio-FLAN~\cite{r100} and LLaSO-Instruct~\cite{r101} package an instruction, input and output. EmiliaDuplex~\cite{r102} records when a turn is yielded and how interruptions and tool calls fit on its timeline. Counts range from tens of thousands to hundreds of millions of instances, but a new instruction, synthesized reading or noise variant need not add a new conversation. Multilingual speech and Chinese-English switching also introduce conditions absent from an English-only command set.

Unlike transcription corpora that normalize away disfluency, dialogue collections can retain filled pauses, repetitions, hesitations and self-\allowbreak{}corrections. Accent, rate, emotion, sarcasm, room reverberation and background noise can all affect the interaction even when the words are the same.

Intent labels, slots and semantic parses let a model map speech directly to meaning rather than passing errors from an ASR system to a separate language-understanding model. Questions about timing, emotion or events across a long recording, as well as summaries, can require evidence beyond the transcript. Text instructions paired with audio, spoken instructions paired with text, audio-only exchanges and interleaved speech and text expose language models to different ways of expressing the same request.

Turn and interruption labels resolve when a speaker yields the floor and help distinguish a genuine interruption from background interference. Style-controllable dialogue speech supplies examples of how emotion and prosody are expressed. Standardized test subsets can hold out speakers or test zero-shot and low-resource transfer.

\FloatBarrier
\subsubsection{Evolution from voice assistants to full-duplex interaction}\label{sec:1.7.2}

\begingroup\surveyTableType
\setlength{\tabcolsep}{3.4pt}\setlength{\pIIAvailable}{\dimexpr\linewidth-8\tabcolsep\relax}
\setlength{\emergencystretch}{2em}\renewcommand{\arraystretch}{1.10}
\begin{longtable}{@{}>{\RaggedRight\arraybackslash}p{0.2\pIIAvailable}>{\RaggedRight\arraybackslash}p{0.16\pIIAvailable}>{\RaggedRight\arraybackslash}p{0.29\pIIAvailable}>{\RaggedRight\arraybackslash}p{0.13\pIIAvailable}>{\RaggedRight\arraybackslash}p{0.22\pIIAvailable}@{}}
\pIIcaption{5}{Table 14.}{Spoken language understanding and dialogue: sources and scale}\\[3pt]
\toprule\rowcolor{surveytablehead}
{\bfseries \textbf{Dataset / date}} & {\bfseries \textbf{Main institutions}} & {\bfseries \textbf{Scale}} & {\bfseries \textbf{Language}} & {\bfseries \textbf{Speech source}} \\
\midrule\endfirsthead
\pIIcaption{5}{Table 14.}{Spoken language understanding and dialogue: sources and scale (continued)}\\[2pt]
\toprule\rowcolor{surveytablehead}
{\bfseries \textbf{Dataset / date}} & {\bfseries \textbf{Main institutions}} & {\bfseries \textbf{Scale}} & {\bfseries \textbf{Language}} & {\bfseries \textbf{Speech source}} \\
\midrule\endhead
\endfoot\bottomrule\endlastfoot
\textbf{Snips}\par 2018.05 \cite{r91} & Snips & About 16k crowdsourced texts and 7 intents. The standard split contains 13,084, 700 \mbox{and 700 texts} & English & Crowdsourced text \\
\pIIrowrule
\textbf{FSC}\par 2019.04 \cite{r92} & Fluent.ai, Mila & 30,043 utterances / 19.0 h / 97 speakers, 31 intents & English & People recruited \mbox{to read aloud} \\
\pIIrowrule
\textbf{SLURP}\par 2020.11 \cite{r93} & Heriot-Watt University, \mbox{UNSW, et al.} & 72,277 utterances / \textasciitilde{}58 h / 177 speakers. Plus SLURP-synth 69,253 / 43.5 h & English & Human near- and far-field recording + Google TTS \\
\pIIrowrule
\textbf{STOP}\par 2022.07 \cite{r95} & Meta AI & 236,477 utterances / 218 h / 885 speakers, 8 domains & English & Crowdsourced human reading + VITS synthesis \\
\pIIrowrule
\textbf{Speech-\allowbreak{}MASSIVE}\par 2024.08 \cite{r94} & Naver Labs Europe, FBK, et al. & 12 languages. Full training sets for FR/DE, dev/test + 115-shot training sets for the other 10 & 12 languages & Crowd contributors read the prompts in \mbox{their native language} \\
\pIIrowrule
\textbf{Audio-FLAN}\par 2025.02 \cite{r100} & HKUST et al. & 108.5M instruction instances, 23 categories / 80 subtasks, aggregating 52 open datasets & Multilingual speech, music and other audio & Open audio collections with controlled changes \mbox{to the signal} \\
\pIIrowrule
\textbf{CS-Dialogue}\par 2025.02 \cite{r103} & Nankai University, BAAI & 104 h / 200 speakers / 100 dialogues, 38,917 short clips & Mixing Chinese and English in speech & Recordings of \mbox{people in conversation} \\
\pIIrowrule
\textbf{Spoken\allowbreak{}Nativ\allowbreak{}QA}\par 2025.05 \cite{r97} & QCRI et al. & Arabic 9,877 + English 23,204 in the full set & Arabic, English & People record speech without fixed conditions \\
\pIIrowrule
\textbf{Long\allowbreak{}Audio-\allowbreak{}XL}\par 2025.07 \cite{r98} & NVIDIA & about 1.25M QA pairs including about 1M new \mbox{long-speech QA pairs} & NR & Recombined open audio and LLM-\allowbreak{}generated QA \\
\pIIrowrule
\textbf{LLaSO-\allowbreak{}Instruct}\par 2025.08 \cite{r101} & EIT Ningbo, Logic Intelligence, et al. & \textasciitilde{}13.5M samples, 20 tasks & NR & \textasciitilde{}71\% real audio + \mbox{\textasciitilde{}29\% synthetic audio} \\
\pIIrowrule
\textbf{RealTalk-CN}\par 2025.08 \cite{r96} & BAAI, Nankai University & \textasciitilde{}150 h / 5,400 multi-turn dialogues / 60k+ \mbox{utterances / 113 speakers} & Chinese & People converse while two devices record them \\
\pIIrowrule
\textbf{AudioMCQ}\par 2025.09 \cite{r99} & CUHK, Ant \mbox{Group, et al.} & 571,118 questions with a \mbox{choice of answers} & Mainly English & Questions generated by an LLM for audio from \mbox{7 open datasets} \\
\pIIrowrule
\textbf{UltraVoice}\par 2025.10 \cite{r104} & SJTU, BIGAI & 100,770 samples / 832.92 h & English, with replies switching to \mbox{ZH, JA or KO} & Several TTS systems synthesize all of the speech \\
\pIIrowrule
\textbf{Emilia\allowbreak{}Duplex}\par 2026.12 \cite{r102} & Amphion team, CUHK-\allowbreak{}Shenzhen, et al. & \textasciitilde{}55.8k h / 2.86M+ sessions & 10 languages & Scripted speech synthesis with acoustic augmentation in two channels \\
\pIIendguard
\end{longtable}\endgroup

\pIITableNote{The STOP paper was released in July 2022.}

\begin{figure}[!htbp]
\centering
\includegraphics[width=\linewidth,height=.72\textheight,keepaspectratio]{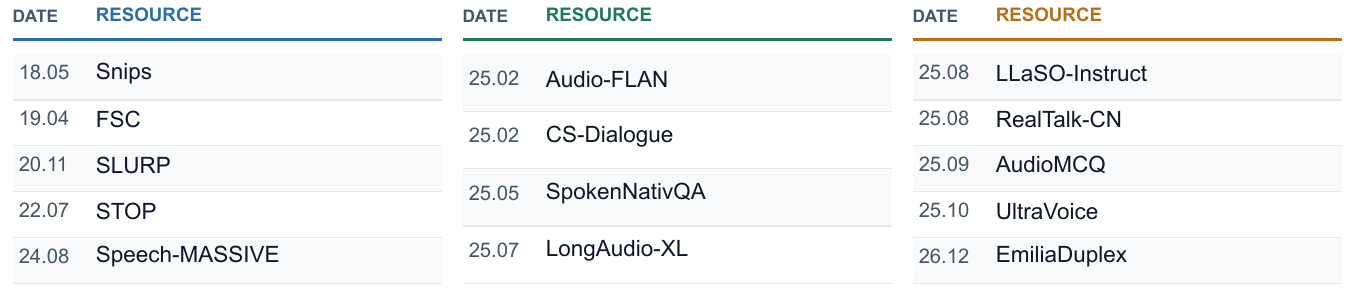}
\caption*{\textbf{Figure 20.}\enspace Spoken language understanding and dialogue: release chronology.}
\end{figure}

CS-Dialogue and RealTalk-CN used newly recorded conversations. Neither is shown as a source for the other.

Figure 20 gives the release chronology. The four periods below distinguish changes in the task, from recognizing a spoken request to managing interaction as it happens.

\pIILead{(1) 2018-2022: voice assistants.} Early datasets targeted spoken language understanding (SLU) for voice assistants: Snips annotates intents and slots, while FSC represents commands by action, object and location. STOP introduces semantic parse trees with nested intents and compositional queries, and SLURP adds far-field acoustics on top of multi-domain three-level semantic annotation, so semantic structure and acoustic conditions grow more complex together.

\pIILead{(2) 2024: multilingual evaluation.} Speech-MASSIVE extends the SLU benchmark to 12 languages across families, with subsets designed for fully supervised, zero-shot, and few-shot cross-lingual evaluation. Speech-MASSIVE also supports translation into English (Section 1.4). Preserving an intent is not the same as literal sentence equivalence: exclude requests rewritten during localization before scoring translations.

\pIILead{(3) 2025: instruction and reasoning data.} Audio-FLAN and LLaSO-Instruct aggregate large-scale multi-task data in unified instruction formats. CS-Dialogue~\cite{r103} and RealTalk-CN focus on real natural dialogue in Chinese and Chinese-English code-switching. SpokenNativQA addresses multilingual, culturally aligned human spoken QA. LongAudio-XL targets reasoning QA over 30-s to 10-min long speech. AudioMCQ examines the true contribution of audio to answer correctness, and UltraVoice~\cite{r104} targets fine-grained style-controllable spoken dialogue.

\pIILead{(4) 2026: full-duplex interaction.} EmiliaDuplex extends the task to full-duplex speech with turn switching, barge-in at any time, mixed speech and text input, and asynchronous task delegation and tool calls.

Figure 21 distinguishes a transfer of labeled text from a common benchmark or recording setting. One text lineage runs from SLURP through MASSIVE to Speech-MASSIVE: MASSIVE localizes SLURP's English text into 51 languages through professional translation, and Speech-MASSIVE fully inherits its 18 domains, 60 intents, and 55 slot types while adding multilingual speech. The sizes of its French/\allowbreak{}German training sets and each language's dev and test sets (about 11,514 / 2,033 / 2,974) match SLURP's sentence splits. In addition, SLURP is explicitly described as addressing the narrow vocabulary and domains of earlier datasets such as FSC and Snips, so Figure 21 labels these as task references rather than source recordings. Although STOP is compared with Snips, FSC, and SLURP, its text and semantic parses come from TOPv2. Figure 21 shows TOPv2 as the source for STOP, not the three comparison datasets.

Most other datasets depend on upstream resources outside this category: STOP on TOPv2. SpokenNativQA on the same team's earlier MultiNativQA. LongAudio-XL extends LongAudio. UltraVoice takes text from UltraChat and mixes in VoiceAssistant-400K. The multi-turn QA partition (English) of EmiliaDuplex builds on FlexiSLM-Data-2M-s2s-compact and extracts interference tracks from the AMI meeting corpus. AudioMCQ reuses 7 human-labeled or pipeline-verified audio caption/\allowbreak{}QA datasets, and Audio-FLAN aggregates 52 open datasets.

\par\addvspace{6pt}\noindent\begin{minipage}{\linewidth}
\centering
\includegraphics[width=\linewidth,height=.72\textheight,keepaspectratio]{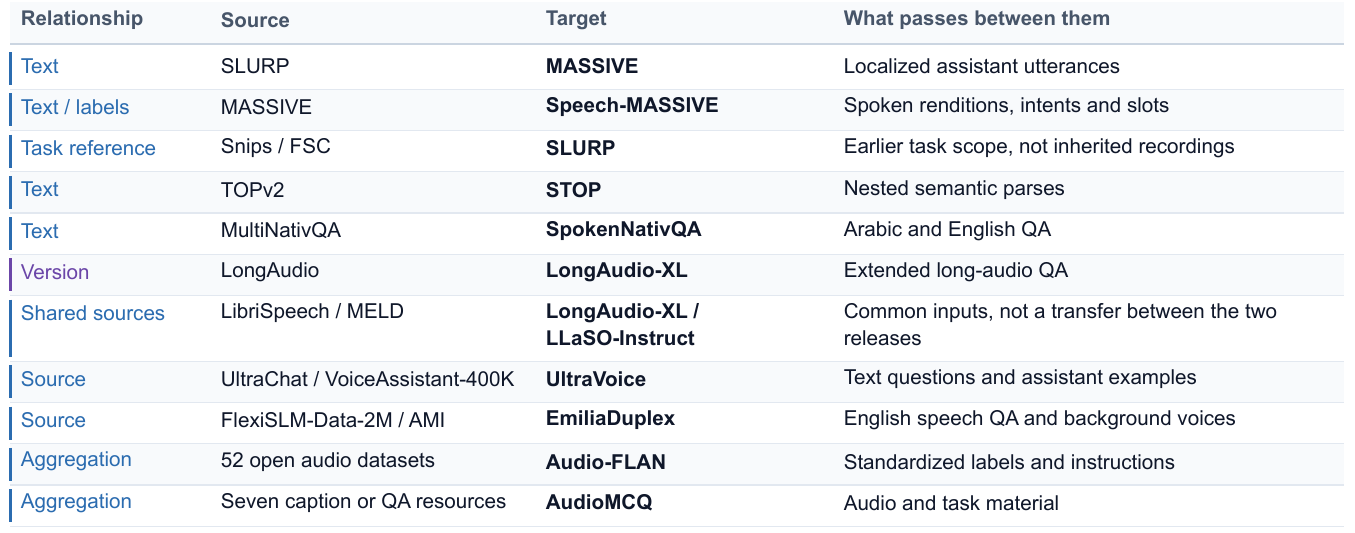}
\captionof*{figure}{\textbf{Figure 21.}\enspace Spoken language understanding and dialogue: source and method relationships.}
\end{minipage}\par\addvspace{6pt}

Notably, LongAudio-XL and LLaSO-Instruct share upstream corpora such as LibriSpeech and MELD but do not depend on each other. CS-Dialogue and RealTalk-CN both come from Nankai University and BAAI but recruited new speakers for human recording, with no data dependency on each other or on other datasets.

\FloatBarrier
\subsubsection{Pipeline: semantic schema, speech acquisition, and QC}\label{sec:1.7.3}

\begin{figure}[!htbp]
\centering
\includegraphics[width=\linewidth,height=.72\textheight,keepaspectratio]{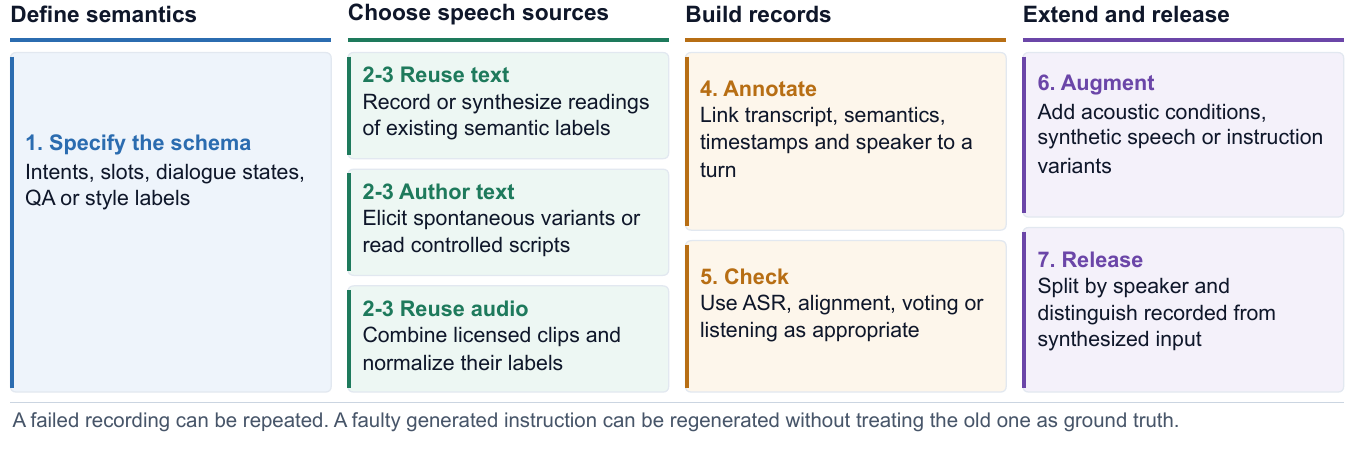}
\caption*{\textbf{Figure 22.}\enspace Spoken language understanding and dialogue: construction workflow.}
\end{figure}

Figure 22 follows seven decisions in building spoken language understanding and dialogue data, starting with the meaning or interaction that the label must represent.

\pIILead{(1) Task and semantic schema definition.} Snips uses 7 intents with custom or built-in entities. FSC represents the action, object and location. Audio-FLAN groups tasks by category and subcategory, while LLaSO-Instruct distinguishes linguistic, semantic and paralinguistic tasks. CS-Dialogue covers 7 everyday topics and RealTalk-CN covers 58 task-oriented domains. UltraVoice instead defines 6 dimensions of style control. The schema determines what information an annotator needs beyond the transcript.

\pIILead{(2) Corpus source selection.} STOP draws on TOPv2 and Speech-MASSIVE on MASSIVE, retaining semantic labels from text. Snips uses crowdsourcing, FSC uses 248 expression variants, and RealTalk-CN uses colloquial scripts. Audio-FLAN, LongAudio-XL and AudioMCQ instead reuse existing audio with its annotations. Combining sources requires reconciling label meanings as well as file formats.

\pIILead{(3) Speech acquisition.} Recorded speech requires speaker recruitment and checks on devices, environments and audio format. Some collections specify 16 kHz mono. TTS and voice cloning can vary voice and style while holding text fixed. Collections that reuse recordings instead crop, concatenate or transform audio already available.

\pIILead{(4) Annotation and sample construction.} Human recordings receive verbatim transcription, semantic labels, timestamp alignment, and speaker metadata. Reused or synthetic data receive instructions, QA, multiple-choice questions, and reasoning traces generated from fixed templates or LLMs, unified into a structured format such as JSONL.

\pIILead{(5) Quality control.} CER, WER and forced alignment compare speech with a proposed transcript. Schema checks catch missing fields. Model scores need a different check, such as independent crowd review, majority voting or a stratified sample inspected by hand. Failed items may be discarded, recorded again or regenerated, depending on which part of the sample failed.

\pIILead{(6) Augmentation and extension (optional).} Microphone filtering, room responses and background voices vary the acoustic input. SLURP-synth and the TTS version of STOP add synthesized speech. Rewording an instruction varies the text instead. Audio-FLAN applies signal transforms when instantiating samples. EmiliaDuplex augments synthesized speech before filtering it.

\pIILead{(7) Data splits and release.} Before release, train/\allowbreak{}validation/\allowbreak{}test sets are usually split speaker-disjointly to prevent voice leakage, zero-shot, low-resource, few-shot, or balanced evaluation subsets are built as needed, and unified formats, metadata fields, and evaluation baselines or metrics are provided.

\FloatBarrier
\subsubsection{How dialogue datasets encode meaning and interaction}\label{sec:1.7.4}

A transcript can establish which words were spoken. A command may also require an intent and slots, and a duplex exchange needs labels for turn changes and interruptions. Human readings, synthesized voices and acoustic augmentation offer different ways to vary the input without changing the request.

\begingroup\surveyTableType
\setlength{\tabcolsep}{3.4pt}\setlength{\pIIAvailable}{\dimexpr\linewidth-4\tabcolsep\relax}
\setlength{\emergencystretch}{2em}\renewcommand{\arraystretch}{1.10}
\begin{longtable}{@{}>{\RaggedRight\arraybackslash}p{0.15\pIIAvailable}>{\RaggedRight\arraybackslash}p{0.55\pIIAvailable}>{\RaggedRight\arraybackslash}p{0.3\pIIAvailable}@{}}
\pIIcaption{3}{Table 15.}{Spoken language understanding and dialogue: construction choices and trade-offs}\\[3pt]
\toprule\rowcolor{surveytablehead}
{\bfseries \textbf{Dataset / date}} & {\bfseries \textbf{Specific modifications}} & {\bfseries \textbf{Problems addressed}} \\
\midrule\endfirsthead
\pIIcaption{3}{Table 15.}{Spoken language understanding and dialogue: construction choices and trade-offs (continued)}\\[2pt]
\toprule\rowcolor{surveytablehead}
{\bfseries \textbf{Dataset / date}} & {\bfseries \textbf{Specific modifications}} & {\bfseries \textbf{Problems addressed}} \\
\midrule\endhead
\endfoot\bottomrule\endlastfoot
\textbf{Snips}\par 2018.05 \cite{r91}\label{pairmap-en-15-1-1} & \pIICircled{1} Privacy by design: collects no real user speech or \mbox{text at all} & \pIICircled{1}\pIICircled{2}\pIICircled{3} Obtaining diverse, well-\allowbreak{}labeled data under the privacy constraint of not collecting \mbox{real user data} \\
\pIIMethodRow{0.15}{0.55}{pairmap-en-15-1-1}{pairmap-en-15-1-1-part2}\pIICarry{pairmap-en-15-1-1}{pairmap-en-15-1-1-part2}{\textbf{Snips}}{(continued)} & \pIICircled{2} Entities are divided into custom entities defined by enumerated vocabularies and built-in entities supported by platform parsers such as numbers, dates, times and temperatures, which need not be exhaustively listed in the corpus &  \\
\pIIPairDivider{0.15}{pairmap-en-15-1-1-part2}{pairmap-en-15-1-3}
\pIICarry{pairmap-en-15-1-1-part2}{pairmap-en-15-1-3}{\textbf{Snips}}{(continued)} & \pIICircled{3} \textbf{Reverse crowdsourcing}: crowd workers receive an intent description and pre-sampled entity values and write sentences around them, eliminating \mbox{manual slot-\allowbreak{}boundary marking} & \pIICircled{3}\pIICircled{5}\pIICircled{6}\pIICircled{7} Template-\allowbreak{}generated corpora are homogeneous, while purely crowdsourced labels suffer intent drift and missed or wrong slots \\
\pIIPairDivider{0.15}{pairmap-en-15-1-3}{pairmap-en-15-1-4}
\pIICarry{pairmap-en-15-1-3}{pairmap-en-15-1-4}{\textbf{Snips}}{(continued)} & \pIICircled{4} The crowdsourcing panel has fuzzy-\allowbreak{}matching rules for number, tense, and inflection. A sentence that does not contain the specified entity value cannot be submitted & \pIICircled{4}\pIICircled{6}\pIICircled{7} Hidden noise in crowdsourced data, such as reversed intents (intent mismatch) and ``ghost entities'' introduced but not labeled by workers, which interferes with \mbox{CRF feature learning} \\
\pIIMethodRow{0.15}{0.55}{pairmap-en-15-1-4}{pairmap-en-15-1-5}\pIICarry{pairmap-en-15-1-4}{pairmap-en-15-1-5}{\textbf{Snips}}{(continued)} & \pIICircled{5} Limits tasks per worker and samples entity combinations from \mbox{a large vocabulary} &  \\
\pIIMethodRow{0.15}{0.55}{pairmap-en-15-1-5}{pairmap-en-15-1-6}\pIICarry{pairmap-en-15-1-5}{pairmap-en-15-1-6}{\textbf{Snips}}{(continued)} & \pIICircled{6} Each item is reviewed independently by 3 new reviewers and kept only if at least 2 confirm natural expression, correct spelling, \mbox{and consistent intent} &  \\
\pIIMethodRow{0.15}{0.55}{pairmap-en-15-1-6}{pairmap-en-15-1-7}\pIICarry{pairmap-en-15-1-6}{pairmap-en-15-1-7}{\textbf{Snips}}{(continued)} & \pIICircled{7} \textbf{ML-based semi-\allowbreak{}supervised disambiguation}: repeated 3-fold cross-\allowbreak{}validation trains an NLU engine with a regex parser, logistic regression and a CRF. Majority voting over predictions automatically extends slot boundaries, labels missed entities, and removes samples with severe intent \mbox{conflicts or abnormal structure} &  \\
\pIIrowrule
\textbf{FSC}\par 2019.04 \cite{r92}\label{pairmap-en-15-2-1} & \pIICircled{1} Defines 31 valid intent combinations by crossing three slots: action, object and location & \pIICircled{1} End-to-end SLU research lacked open speech-semantics paired data \\
\pIIPairDivider{0.15}{pairmap-en-15-2-1}{pairmap-en-15-2-2}
\pIICarry{pairmap-en-15-2-1}{pairmap-en-15-2-2}{\textbf{FSC}}{(continued)} & \pIICircled{2} Before recording, in-house native and non-native employees brainstormed multiple spoken expressions for each intent, \mbox{yielding 248 phrases} & \pIICircled{2}\pIICircled{6} Semantic generalization when an intent has many phrasings, and the need to \mbox{evaluate zero-shot phrasings} \\
\pIIPairDivider{0.15}{pairmap-en-15-2-2}{pairmap-en-15-2-3}
\pIICarry{pairmap-en-15-2-2}{pairmap-en-15-2-3}{\textbf{FSC}}{(continued)} & \pIICircled{3} Recordings log anonymous speaker IDs and demographics such as gender, age group, and native language & \pIICircled{3} Speaker IDs and background metadata distinguish who contributed each recording from what they were asked to say. \\
\pIIPairDivider{0.15}{pairmap-en-15-2-3}{pairmap-en-15-2-4}
\pIICarry{pairmap-en-15-2-3}{pairmap-en-15-2-4}{\textbf{FSC}}{(continued)} & \pIICircled{4} Independent workers transcribe each recording without seeing the prompt. Unclear or mismatched \mbox{readings are removed} & \pIICircled{4} Speech-label misalignment caused by swallowed words, misreadings, and excessive noise in crowdsourced recordings. Uses an independent transcript to flag \mbox{a misread prompt} \\
\pIIPairDivider{0.15}{pairmap-en-15-2-4}{pairmap-en-15-2-5}
\pIICarry{pairmap-en-15-2-4}{pairmap-en-15-2-5}{\textbf{FSC}}{(continued)} & \pIICircled{5} Speakers are strictly disjoint across train/\allowbreak{}validation/\allowbreak{}test & \pIICircled{5} Holds out voices rather than reusing training \mbox{speakers at evaluation} \\
\pIIPairDivider{0.15}{pairmap-en-15-2-5}{pairmap-en-15-2-6}
\pIICarry{pairmap-en-15-2-5}{pairmap-en-15-2-6}{\textbf{FSC}}{(continued)} & \pIICircled{6} Official code offers an Unseen Wording split option that removes specific phrasings from training \mbox{to test generalization} & \pIICircled{6} Tests how the same intent is expressed with wording \mbox{absent from training} \\
\pIIrowrule
\textbf{STOP}\par 2022.07 \cite{r95}\label{pairmap-en-15-3-1} & \pIICircled{1} Inherits TOPv2's nested intents and compositional queries, using hierarchical semantic parse trees as \mbox{labels across 8 assistant domains} & \pIICircled{1} Earlier single-\allowbreak{}intent datasets such as FSC and Snips cannot express nested \mbox{and compositional semantics} \\
\pIIPairDivider{0.15}{pairmap-en-15-3-1}{pairmap-en-15-3-2}
\pIICarry{pairmap-en-15-3-1}{pairmap-en-15-3-2}{\textbf{STOP}}{(continued)} & \pIICircled{2} One recording per training text. Each validation and test text is recorded by 2 different speakers (eval\_0/1, test\_0/1) & \pIICircled{2} Evaluation sets recorded by a single speaker are unreliable \\
\pIIPairDivider{0.15}{pairmap-en-15-3-2}{pairmap-en-15-3-3}
\pIICarry{pairmap-en-15-3-2}{pairmap-en-15-3-3}{\textbf{STOP}}{(continued)} & \pIICircled{3} Each speaker appears in only one split and submits at \mbox{most 3,000 recordings} & \pIICircled{3} Training \mbox{and evaluation use different speakers} \\
\pIIPairDivider{0.15}{pairmap-en-15-3-3}{pairmap-en-15-3-4}
\pIICarry{pairmap-en-15-3-3}{pairmap-en-15-3-4}{\textbf{STOP}}{(continued)} & \pIICircled{4} A fine-tuned wav2vec 2.0 computes CER. CER < 50\% is accepted automatically, others go to manual review and are discarded and re-\allowbreak{}dispatched if mismatched & \pIICircled{4} wav2vec 2.0, trained mainly on English audiobooks, recognizes non-native accents poorly, so purely automatic filtering would \mbox{discard valid recordings} \\
\pIIPairDivider{0.15}{pairmap-en-15-3-4}{pairmap-en-15-3-5}
\pIICarry{pairmap-en-15-3-4}{pairmap-en-15-3-5}{\textbf{STOP}}{(continued)} & \pIICircled{5} Written-\allowbreak{}to-\allowbreak{}spoken normalization: all spoken variants of each text are enumerated, and the best spoken form is chosen by edit distance to an internal ASR transcript, keeping both normalized \mbox{and unnormalized text} & \pIICircled{5} Digits and abbreviations in written text such as ``4'' and ``CA'' do not \mbox{match spoken forms} \\
\pIIPairDivider{0.15}{pairmap-en-15-3-5}{pairmap-en-15-3-6}
\pIICarry{pairmap-en-15-3-5}{pairmap-en-15-3-6}{\textbf{STOP}}{(continued)} & \pIICircled{6} Follows TOPv2's SPIS mechanism for low-\allowbreak{}resource splits, building 25-SPIS train/\allowbreak{}validation sets for reminder and weather as target low-\allowbreak{}resource domains, refined in experiments into gradients from 10 to over 1,000 SPIS & \pIICircled{6} Cold start and cross-\allowbreak{}domain transfer given the high cost of speech with complex semantic labels \mbox{in real products} \\
\pIIPairDivider{0.15}{pairmap-en-15-3-6}{pairmap-en-15-3-7}
\pIICarry{pairmap-en-15-3-6}{pairmap-en-15-3-7}{\textbf{STOP}}{(continued)} & \pIICircled{7} Two independent synthetic versions (stop\_tts) generated by VITS models trained on LibriTTS and CSTR VCTK & \pIICircled{7} Explores pre-launch cold-start options with no human speech or a little human speech \mbox{plus large-scale synthesis} \\
\pIIrowrule
\textbf{SLURP}\par 2020.11 \cite{r93}\label{pair-en-15-4-0} & \pIICircled{1} 200 abstract scenario prompts deliberately avoid fixed command words, guiding crowd workers to express needs in their \mbox{most natural language} & \pIICircled{1} Elicits a wider range of requests than the narrower vocabularies of FSC and Snips \\
\pIIPairDivider{0.15}{pair-en-15-4-0}{pair-en-15-4-1}
\pIICarry{pair-en-15-4-0}{pair-en-15-4-1}{\textbf{SLURP}}{(continued)} & \pIICircled{2} Records three levels of labels with entity spans: 18 scenarios, 46 actions and a reported 55/56 entity types & \pIICircled{2} Entity spans preserve the link between the words spoken and \mbox{the requested action} \\
\pIIPairDivider{0.15}{pair-en-15-4-1}{pair-en-15-4-2}
\pIICarry{pair-en-15-4-1}{pair-en-15-4-2}{\textbf{SLURP}}{(continued)} & \pIICircled{3} Far-field microphone arrays in all environments, with some participants also wearing close-talk headsets, forming \mbox{near-\allowbreak{}/\allowbreak{}far-\allowbreak{}field dual-\allowbreak{}channel data} & \pIICircled{3} Paired microphones capture the effects of distance, \mbox{reverberation and background noise} \\
\pIIPairDivider{0.15}{pair-en-15-4-2}{pair-en-15-4-3}
\pIICarry{pair-en-15-4-2}{pair-en-15-4-3}{\textbf{SLURP}}{(continued)} & \pIICircled{4} Each roughly 1-hour session has 4 phases, moving the array between phases and encouraging speakers to change posture, stand, or walk. Some utterances do not \mbox{face the microphone} & \pIICircled{4} Changing array and speaker positions varies distance, \mbox{posture and microphone orientation} \\
\pIIPairDivider{0.15}{pair-en-15-4-3}{pair-en-15-4-4}
\pIICarry{pair-en-15-4-3}{pair-en-15-4-4}{\textbf{SLURP}}{(continued)} & \pIICircled{5} Two recognizers not trained on SLURP, Kaldi-based Multi-ASR and Google ASR, supply external checks. Forced alignment flags failed recordings. Utterance WER, entity WER and near/far-field validation \mbox{test different errors} & \pIICircled{5} Comparison with an external recognizer can flag skipped prompts, reading errors \mbox{and misplaced endpoints} \\
\pIIPairDivider{0.15}{pair-en-15-4-4}{pair-en-15-4-5}
\pIICarry{pair-en-15-4-4}{pair-en-15-4-5}{\textbf{SLURP}}{(continued)} & \pIICircled{6} SLURP-synth: texts with filtered or missing recordings are voiced with 34 English Google TTS voices & \pIICircled{6} Synthetic speech restores semantic coverage lost when recordings are \mbox{missing or rejected} \\
\pIIPairDivider{0.15}{pair-en-15-4-5}{pair-en-15-4-6}
\pIICarry{pair-en-15-4-5}{pair-en-15-4-6}{\textbf{SLURP}}{(continued)} & \pIICircled{7} Predicted entities receive an SLU-F1 score based on \mbox{Word-F1 and Char-F1} & \pIICircled{7} Entity-aware scoring gives partial credit when spelling \mbox{or tokenization differs} \\
\pIIrowrule
\textbf{Speech-\allowbreak{}MASSIVE}\par 2024.08 \cite{r94}\label{pairmap-en-15-5-1} & \pIICircled{1} Builds on MASSIVE, the professionally localized SLURP text, fully inheriting 18 domains, 60 intents, and 55 slot types and adding only the speech modality & \pIICircled{1} Multilingual SLU \mbox{lacked speech data} \\
\pIIPairDivider{0.15}{pairmap-en-15-5-1}{pairmap-en-15-5-2}
\pIICarry{pairmap-en-15-5-1}{pairmap-en-15-5-2}{\textbf{Speech-\allowbreak{}MASSIVE}}{(continued)} & \pIICircled{2} Selects 12 languages for typological diversity and resource distribution, recording differentially: full training plus dev/test for French and German. Only dev, test, and few-shot training sets for the \mbox{other 10 languages} & \pIICircled{2} Balancing fully supervised, zero-shot, and few-shot cross-\allowbreak{}lingual evaluation needs against \mbox{multilingual recording cost} \\
\pIIPairDivider{0.15}{pairmap-en-15-5-2}{pairmap-en-15-5-3}
\pIICarry{pairmap-en-15-5-2}{pairmap-en-15-5-3}{\textbf{Speech-\allowbreak{}MASSIVE}}{(continued)} & \pIICircled{3} A carefully sampled 115-\allowbreak{}utterance few-shot training set (train\_115) covering all domains, intents, and slots & \pIICircled{3} The small training split still includes examples from every intent, domain \mbox{and slot category} \\
\pIIPairDivider{0.15}{pairmap-en-15-5-3}{pairmap-en-15-5-4}
\pIICarry{pairmap-en-15-5-3}{pairmap-en-15-5-4}{\textbf{Speech-\allowbreak{}MASSIVE}}{(continued)} & \pIICircled{4} Two-stage crowdsourcing: native speakers record per guidelines, a second group of native speakers listens against the text and judges valid/\allowbreak{}invalid, and failed texts return to the pool for \mbox{re-\allowbreak{}recording until approved} & \pIICircled{4} A second listener checks the recorded words against \mbox{the original prompt} \\
\pIIPairDivider{0.15}{pairmap-en-15-5-4}{pairmap-en-15-5-5}
\pIICarry{pairmap-en-15-5-4}{pairmap-en-15-5-5}{\textbf{Speech-\allowbreak{}MASSIVE}}{(continued)} & \pIICircled{5} MASSIVE text stays unchanged. Recorders flag suspected text errors in is\_transcript\_reported & \pIICircled{5} The conflict between correcting the source text and remaining strictly consistent with \mbox{the text benchmark} \\
\pIIPairDivider{0.15}{pairmap-en-15-5-5}{pairmap-en-15-5-6}
\pIICarry{pairmap-en-15-5-5}{pairmap-en-15-5-6}{\textbf{Speech-\allowbreak{}MASSIVE}}{(continued)} & \pIICircled{6} Cross-\allowbreak{}lingual parallel sentence IDs and native-\allowbreak{}language metadata let the same data support SLU, ASR, language ID, \mbox{and speech translation} & \pIICircled{6} Parallel IDs link localized sentences across languages without treating different speakers as \mbox{the same voice.} \\
\pIIrowrule
\textbf{Audio-FLAN}\par 2025.02 \cite{r100}\label{pair-en-15-6-0} & \pIICircled{1} Groups speech, music and general audio into two task families. Understanding has 16 categories and 51 subcategories. Generation has 7 categories and 29 subcategories & \pIICircled{1} Places understanding and generation tasks for speech, music and other audio in \mbox{the same inventory} \\
\pIIPairDivider{0.15}{pair-en-15-6-0}{pair-en-15-6-1}
\pIICarry{pair-en-15-6-0}{pair-en-15-6-1}{\textbf{Audio-FLAN}}{(continued)} & \pIICircled{2} Music tasks requiring temporal reasoning, such as beat-level instrument/\allowbreak{}pitch recognition and cross-\allowbreak{}segment comparison of rhythm, key, and emotion & \pIICircled{2} A clip-level tag cannot describe changes between musical passages \\
\pIIPairDivider{0.15}{pair-en-15-6-1}{pair-en-15-6-2}
\pIICarry{pair-en-15-6-1}{pair-en-15-6-2}{\textbf{Audio-FLAN}}{(continued)} & \pIICircled{3} Uses the same instruction, input and output fields across tasks and modalities. The UTT template encloses audio IDs in <|SOA|> and <|EOA|> markers and records the domain, source, training or unseen status, and whether the task involves understanding or generation & \pIICircled{3} Audio references and common fields preserve the relation between instructions, \mbox{inputs and targets} \\
\pIIPairDivider{0.15}{pair-en-15-6-2}{pair-en-15-6-3}
\pIICarry{pair-en-15-6-2}{pair-en-15-6-3}{\textbf{Audio-FLAN}}{(continued)} & \pIICircled{4} When generation tasks lack paired data, training pairs are synthesized through controlled transforms such as noise, reverberation, clipping, bandwidth changes, \mbox{and multitrack mixing} & \pIICircled{4} A known signal transform supplies paired targets for denoising, dereverberation, bandwidth \mbox{recovery and separation} \\
\pIIPairDivider{0.15}{pair-en-15-6-3}{pair-en-15-6-4}
\pIICarry{pair-en-15-6-3}{pair-en-15-6-4}{\textbf{Audio-FLAN}}{(continued)} & \pIICircled{5} Tests zero-shot transfer on held-out task subcategories and checks for inconsistent fields or duplicates across sources & \pIICircled{5} Holding out whole task subcategories tests transfer to tasks \mbox{absent from training} \\
\pIIPairDivider{0.15}{pair-en-15-6-4}{pair-en-15-6-5}
\pIICarry{pair-en-15-6-4}{pair-en-15-6-5}{\textbf{Audio-FLAN}}{(continued)} & \pIICircled{6} Self-\allowbreak{}Instruct-\allowbreak{}style instruction diversification: GPT-4o generates a diverse seed instruction pool per subcategory, then Llama-\allowbreak{}3.\allowbreak{}1-\allowbreak{}70B-\allowbreak{}Instruct rewrites template-\allowbreak{}instantiated records (TIR) into variant records (VIR), allowing changes to instruction phrasing and text prefixes while strictly locking labels, time spans, target audio IDs, \mbox{and boundary markers} & \pIICircled{6} Instruction wording can vary without changing labels, time boundaries or \mbox{target audio identifiers} \\
\pIIPairDivider{0.15}{pair-en-15-6-5}{pair-en-15-6-6}
\pIICarry{pair-en-15-6-5}{pair-en-15-6-6}{\textbf{Audio-FLAN}}{(continued)} & \pIICircled{7} Checks JSONL syntax, required fields, ID consistency and paired markers. Manual spot checks are stratified \mbox{by subcategory family} & \pIICircled{7} Structural checks and spot reviews can catch broken identifiers or fields \mbox{altered during rewriting} \\
\pIIPairDivider{0.15}{pair-en-15-6-6}{pair-en-15-6-7}
\pIICarry{pair-en-15-6-6}{pair-en-15-6-7}{\textbf{Audio-FLAN}}{(continued)} & \pIICircled{8} For the imbalance of abundant speech versus scarce music and general audio, companion training strategies such as temperature sampling and loss \mbox{reweighting are provided} & \pIICircled{8} Sampling and loss weights address the imbalance between speech, music \mbox{and other audio} \\
\pIIrowrule
\textbf{CS-Dialogue}\par 2025.02 \cite{r103}\label{pairmap-en-15-7-1} & \pIICircled{1} Screens English proficiency with an audition and a qualification such as IELTS 6+ or TEM-4. Recruitment balances gender and spans ages 18-53 across \mbox{30 provincial regions} & \pIICircled{1} Proficiency screening and recruitment criteria define the bilingual participants represented \mbox{in the corpus.} \\
\pIIPairDivider{0.15}{pairmap-en-15-7-1}{pairmap-en-15-7-2}
\pIICarry{pairmap-en-15-7-1}{pairmap-en-15-7-2}{\textbf{CS-Dialogue}}{(continued)} & \pIICircled{2} 7 everyday domains are preset. Paired speakers choose 2-6 topics, with at least 15 pairs per topic overall & \pIICircled{2}\pIICircled{6} Earlier corpora rarely preserve complete, \mbox{naturally code-switched conversations} \\
\pIIPairDivider{0.15}{pairmap-en-15-7-2}{pairmap-en-15-7-3}
\pIICarry{pairmap-en-15-7-2}{pairmap-en-15-7-3}{\textbf{CS-Dialogue}}{(continued)} & \pIICircled{3} Three-phase progressive time management: a dedicated timekeeper runs a roughly 20-minute conversation through pure Mandarin for about 8 min, code-\allowbreak{}switching for about 6 min, and pure English for about 6 min & \pIICircled{3} Covering monolingual and code-\allowbreak{}switching scenarios within \mbox{the same data} \\
\pIIPairDivider{0.15}{pairmap-en-15-7-3}{pairmap-en-15-7-4}
\pIICarry{pairmap-en-15-7-3}{pairmap-en-15-7-4}{\textbf{CS-Dialogue}}{(continued)} & \pIICircled{4} Both speakers record synchronously with their own \mbox{close-talk phone microphones} & \pIICircled{4} Separate synchronized microphones retain a speaker-specific signal for each side of the dialogue. \\
\pIIPairDivider{0.15}{pairmap-en-15-7-4}{pairmap-en-15-7-5}
\pIICarry{pairmap-en-15-7-4}{pairmap-en-15-7-5}{\textbf{CS-Dialogue}}{(continued)} & \pIICircled{5} Transcripts faithfully keep repetitions, self-\allowbreak{}corrections, accent features, and slight pauses, with a dedicated symbol set for filled pauses, paralinguistic noises such as laughter, coughs and breaths, environmental noise, \mbox{and unintelligible speech} & \pIICircled{5} Modeling non-lexical phenomena and paralinguistic events \mbox{in natural dialogue} \\
\pIIPairDivider{0.15}{pairmap-en-15-7-5}{pairmap-en-15-7-6}
\pIICarry{pairmap-en-15-7-5}{pairmap-en-15-7-6}{\textbf{CS-Dialogue}}{(continued)} & \pIICircled{6} Distributes the complete dialogue as well as shorter clips \mbox{cut from it} & \pIICircled{6} Training models \mbox{at different granularities} \\
\pIIPairDivider{0.15}{pairmap-en-15-7-6}{pairmap-en-15-7-7}
\pIICarry{pairmap-en-15-7-6}{pairmap-en-15-7-7}{\textbf{CS-Dialogue}}{(continued)} & \pIICircled{7} An independent QC team cross-\allowbreak{}checks transcripts, timestamps, and non-lexical labels, and \mbox{splits are speaker-\allowbreak{}disjoint} & \pIICircled{7} Speaker-\allowbreak{}feature \mbox{leakage in evaluation} \\
\pIIrowrule
\textbf{Spoken\allowbreak{}Nativ\allowbreak{}QA}\par 2025.05 \cite{r97}\label{pairmap-en-15-8-1} & \pIICircled{1} Rather than generating questions from scratch, reuses the Arabic and English (Qatar) test sets of the same team's Multi\allowbreak{}Nativ\allowbreak{}QA, drawn from real everyday user queries across 18 culturally and regionally relevant topics & \pIICircled{1}\pIICircled{3} Existing spoken QA datasets rely on TTS or are English-\allowbreak{}only \\
\pIIPairDivider{0.15}{pairmap-en-15-8-1}{pairmap-en-15-8-2}
\pIICarry{pairmap-en-15-8-1}{pairmap-en-15-8-2}{\textbf{Spoken\allowbreak{}Nativ\allowbreak{}QA}}{(continued)} & \pIICircled{2} Two rounds of independent review check cultural relevance, classify the answer topic and revise the \mbox{answer where needed} & \pIICircled{2} Lack of multilingual, culturally aligned real spoken QA data \\
\pIIMethodRow{0.15}{0.55}{pairmap-en-15-8-2}{pairmap-en-15-8-3}\pIICarry{pairmap-en-15-8-2}{pairmap-en-15-8-3}{\textbf{Spoken\allowbreak{}Nativ\allowbreak{}QA}}{(continued)} & \pIICircled{3} Recorder backgrounds matched to the language ecology: 12 native Arabic speakers record Arabic questions, and 11 local non-native but fluent English speakers \mbox{record English questions} &  \\
\pIIPairDivider{0.15}{pairmap-en-15-8-3}{pairmap-en-15-8-4}
\pIICarry{pairmap-en-15-8-3}{pairmap-en-15-8-4}{\textbf{Spoken\allowbreak{}Nativ\allowbreak{}QA}}{(continued)} & \pIICircled{4} Speakers choose their device, setting, pace and intonation. Pauses, hesitations and accents remain in the recording & \pIICircled{4} Lab recordings are too clean and detached from real use \\
\pIIPairDivider{0.15}{pairmap-en-15-8-4}{pairmap-en-15-8-5}
\pIICarry{pairmap-en-15-8-4}{pairmap-en-15-8-5}{\textbf{Spoken\allowbreak{}Nativ\allowbreak{}QA}}{(continued)} & \pIICircled{5} Each question is recorded by 10 different recorders\par \pIIInsideMethod{}\pIICircled{6} The test set samples one recording per question subject to a constraint that includes every recorder & \pIICircled{5}\pIICircled{6} Limited acoustic diversity and recorder bias in evaluation \\
\pIIPairDivider{0.15}{pairmap-en-15-8-5}{pairmap-en-15-8-7}
\pIICarry{pairmap-en-15-8-5}{pairmap-en-15-8-7}{\textbf{Spoken\allowbreak{}Nativ\allowbreak{}QA}}{(continued)} & \pIICircled{7} Compares Google ASR, Azure ASR, Fanar and Whisper large-v3 with two alternatives that do not use an ASR transcript: gold text or direct audio input & \pIICircled{7} Difficulty studying how ASR errors propagate into LLM QA \\
\pIIrowrule
\textbf{Long\allowbreak{}Audio-\allowbreak{}XL}\par 2025.07 \cite{r98}\label{pairmap-en-15-9-1} & \pIICircled{1} Building on LongAudio for environmental sound and music, adds about 1 million reasoning QA pairs over 30-s to 10-min long speech & \pIICircled{1}\pIICircled{5} Few datasets cover questions that require following an extended conversation, \mbox{meeting or narrative} \\
\pIIPairDivider{0.15}{pairmap-en-15-9-1}{pairmap-en-15-9-2}
\pIICarry{pairmap-en-15-9-1}{pairmap-en-15-9-2}{\textbf{Long\allowbreak{}Audio-\allowbreak{}XL}}{(continued)} & \pIICircled{2} Rejoins consecutive utterances in their original order for LibriSpeech, VoxPopuli, Switchboard and Europarl. DailyTalk, IEMOCAP, MELD and MultiDialog already supply whole dialogues or episodes. Fisher recordings \mbox{are cut using their timestamps} & \pIICircled{2} Open speech data are mostly fragmented short utterances that cannot \mbox{support long-\allowbreak{}context understanding} \\
\pIIPairDivider{0.15}{pairmap-en-15-9-2}{pairmap-en-15-9-3}
\pIICarry{pairmap-en-15-9-2}{pairmap-en-15-9-3}{\textbf{Long\allowbreak{}Audio-\allowbreak{}XL}}{(continued)} & \pIICircled{3} Defines 12 fine-\allowbreak{}grained dimensions within 6 reasoning skills: sarcasm, emotional state, topic relations, information extraction, summarization and temporal understanding & \pIICircled{3}\pIICircled{5} Models stay at shallow transcription or single-\allowbreak{}sentence matching and lack \mbox{long-range logical reasoning} \\
\pIIPairDivider{0.15}{pairmap-en-15-9-3}{pairmap-en-15-9-4}
\pIICarry{pairmap-en-15-9-3}{pairmap-en-15-9-4}{\textbf{Long\allowbreak{}Audio-\allowbreak{}XL}}{(continued)} & \pIICircled{4} Gold transcripts, speaker role labels, and audio captions from source datasets are fed as prompt inputs. For data lacking acoustic descriptions, Audio Flamingo 2 first extracts paralinguistic features such as pitch, \mbox{emotion, and rate} & \pIICircled{4} Transcripts lack paralinguistic information, making it hard to generate questions depending on \mbox{emotion or intonation} \\
\pIIMethodRow{0.15}{0.55}{pairmap-en-15-9-4}{pairmap-en-15-9-5}\pIICarry{pairmap-en-15-9-4}{pairmap-en-15-9-5}{\textbf{Long\allowbreak{}Audio-\allowbreak{}XL}}{(continued)} & \pIICircled{5} Dedicated prompt templates for the 12 subtasks, GPT-4.1 batch-\allowbreak{}generates multiple-\allowbreak{}choice and open-ended questions that can be answered only with long-range context \mbox{or paralinguistic cues} &  \\
\pIIrowrule
\textbf{LLaSO-\allowbreak{}Instruct}\par 2025.08 \cite{r101}\label{pair-en-15-10-0} & \pIICircled{1} The 20 tasks are sampled at approximately 52\% linguistic, 40\% paralinguistic and 8\% semantic. Paralinguistic tasks cover speaker and acoustic or content attributes. The authors assign fewer semantic tasks because these rely \mbox{mainly on the LLM backbone} & \pIICircled{1} The task mix explicitly represents paralinguistic cues as well \mbox{as semantic content} \\
\pIIPairDivider{0.15}{pair-en-15-10-0}{pair-en-15-10-1}
\pIICarry{pair-en-15-10-0}{pair-en-15-10-1}{\textbf{LLaSO-\allowbreak{}Instruct}}{(continued)} & \pIICircled{2} Aggregates real speech data, about 71\% of all audio, and text-only instruction data such as Alpaca, Dolly, and OpenOrca, the latter converted to multimodal form & \pIICircled{2} Pairs existing speech with instructions \mbox{previously available only as text} \\
\pIIPairDivider{0.15}{pair-en-15-10-1}{pair-en-15-10-2}
\pIICarry{pair-en-15-10-1}{pair-en-15-10-2}{\textbf{LLaSO-\allowbreak{}Instruct}}{(continued)} & \pIICircled{3} \textbf{Metadata reuse}: hidden attributes in source datasets such as speaker ID, age group, accent, and recording environment turn a single clip into multi-\allowbreak{}dimensional \mbox{paralinguistic training samples} & \pIICircled{3} Retains speaker and channel attributes that a \mbox{plain transcription omits} \\
\pIIPairDivider{0.15}{pair-en-15-10-2}{pair-en-15-10-3}
\pIICarry{pair-en-15-10-2}{pair-en-15-10-3}{\textbf{LLaSO-\allowbreak{}Instruct}}{(continued)} & \pIICircled{4} Targeted sampling to balance sparse labels such as rare accents and specific emotions & \pIICircled{4} Oversamples accents and emotions rare in the source recordings \\
\pIIPairDivider{0.15}{pair-en-15-10-3}{pair-en-15-10-4}
\pIICarry{pair-en-15-10-3}{pair-en-15-10-4}{\textbf{LLaSO-\allowbreak{}Instruct}}{(continued)} & \pIICircled{5} 20 hand-\allowbreak{}written instructions per task covering standardized, contextualized, stylistic-\allowbreak{}variant, \mbox{and fine-\allowbreak{}grained-\allowbreak{}constraint styles} & \pIICircled{5} Varied wording reduces dependence on a fixed instruction template \\
\pIIPairDivider{0.15}{pair-en-15-10-4}{pair-en-15-10-5}
\pIICarry{pair-en-15-10-4}{pair-en-15-10-5}{\textbf{LLaSO-\allowbreak{}Instruct}}{(continued)} & \pIICircled{6} \textbf{Acoustic style mixing}: controllable TTS and voice cloning dynamically combine timbre, gender, accent, rate, and intonation. When both audio instruction and audio input are synthesized, they are given \mbox{different speaker characteristics} & \pIICircled{6} Changes the voice used to synthesize an utterance while retaining \mbox{its target content} \\
\pIIPairDivider{0.15}{pair-en-15-10-5}{pair-en-15-10-6}
\pIICarry{pair-en-15-10-5}{pair-en-15-10-6}{\textbf{LLaSO-\allowbreak{}Instruct}}{(continued)} & \pIICircled{7} Data organized in three modality configurations: text instruction + audio input, audio instruction + \mbox{text input, and audio-only interaction} & \pIICircled{7} An instruction may \mbox{be spoken rather than typed} \\
\pIIrowrule
\textbf{RealTalk-CN}\par 2025.08 \cite{r96}\label{pairmap-en-15-11-1} & \pIICircled{1} Defines 58 task domains, 55 intents and 115 slots. Cross-domain dialogues interleave 2-5 domains within \mbox{a single conversation} & \pIICircled{1} Records turns and task labels in Chinese dialogues \mbox{spanning several domains} \\
\pIIPairDivider{0.15}{pairmap-en-15-11-1}{pairmap-en-15-11-2}
\pIICarry{pairmap-en-15-11-1}{pairmap-en-15-11-2}{\textbf{RealTalk-CN}}{(continued)} & \pIICircled{2} Scripts written with colloquial vocabulary, short sentences, and loose syntax, allowing moderate \mbox{improvisation during recording} & \pIICircled{2} A line written to be read silently may not sound like a turn \mbox{in a conversation} \\
\pIIPairDivider{0.15}{pairmap-en-15-11-2}{pairmap-en-15-11-3}
\pIICarry{pairmap-en-15-11-2}{pairmap-en-15-11-3}{\textbf{RealTalk-CN}}{(continued)} & \pIICircled{3} Deliberately keeps 10\% of samples with spontaneous disfluencies of four types: elongated particles, repetition, self-\allowbreak{}correction, \mbox{and hesitation pauses} & \pIICircled{3}\pIICircled{5} Insufficient robustness to spoken disfluencies and the need to evaluate \mbox{spoken error correction} \\
\pIIPairDivider{0.15}{pairmap-en-15-11-3}{pairmap-en-15-11-4}
\pIICarry{pairmap-en-15-11-3}{pairmap-en-15-11-4}{\textbf{RealTalk-CN}}{(continued)} & \pIICircled{4} A professional microphone and a consumer phone record each conversation simultaneously. Recruitment covers ages 18-50 and balances age, gender \mbox{and dialect region} & \pIICircled{4} Acoustic differences across devices and generalization \mbox{across regional accents} \\
\pIIMethodRow{0.15}{0.55}{pairmap-en-15-11-4}{pairmap-en-15-11-5}\pIICarry{pairmap-en-15-11-4}{pairmap-en-15-11-5}{\textbf{RealTalk-CN}}{(continued)} & \pIICircled{5} Character transcripts retain erhua, fillers and discourse markers, normalize dialectal variants and spell out numbers in Chinese characters. Sentence timestamps accompany intents, dialogue states, slots and symbols for four types of disfluency &  \\
\pIIPairDivider{0.15}{pairmap-en-15-11-5}{pairmap-en-15-11-6}
\pIICarry{pairmap-en-15-11-5}{pairmap-en-15-11-6}{\textbf{RealTalk-CN}}{(continued)} & \pIICircled{6} Three pilot batches iterate the annotation guidelines before formal labeling. 0.2-0.3 seconds of silence is kept around each cut. A 5\% random re-check requires slot accuracy above 95\% & \pIICircled{6} Pilot annotation and spot checks test agreement on slot labeling \\
\pIIPairDivider{0.15}{pairmap-en-15-11-6}{pairmap-en-15-11-7}
\pIICarry{pairmap-en-15-11-6}{pairmap-en-15-11-7}{\textbf{RealTalk-CN}}{(continued)} & \pIICircled{7} MD-Col, MD-Sys, SD-Col and SD-Sys distinguish single- from multi-domain dialogues and colloquial \mbox{from formal expression} & \pIICircled{7} Difficulty pinpointing model weaknesses \mbox{at fine granularity} \\
\pIIPairDivider{0.15}{pairmap-en-15-11-7}{pairmap-en-15-11-8}
\pIICarry{pairmap-en-15-11-7}{pairmap-en-15-11-8}{\textbf{RealTalk-CN}}{(continued)} & \pIICircled{8} The dialogue retains speech for turns marked with disfluencies and renders other turns as text. A spoken question can therefore be followed by a typed reply & \pIICircled{8} No data for dynamic switching between speech and text in real use \\
\pIIrowrule
\textbf{AudioMCQ}\par 2025.09 \cite{r99}\label{pairmap-en-15-12-1} & \pIICircled{1} Uses 7 open training sets with human labels or pipeline-verified annotations and excludes LALM-\allowbreak{}generated sources. Processing depends on the source: select the longest Clotho caption, keep 3-30 s SpeechCraft clips and turn TACOS event times into descriptions & \pIICircled{1} Starts from human-labeled or verified audio instead of treating generated \mbox{answers as references} \\
\pIIPairDivider{0.15}{pairmap-en-15-12-1}{pairmap-en-15-12-2}
\pIICarry{pairmap-en-15-12-1}{pairmap-en-15-12-2}{\textbf{AudioMCQ}}{(continued)} & \pIICircled{2} Converts different sources to triples of audio, a base question \mbox{and its caption} & \pIICircled{2} Each question stays linked to both the recording and its original caption \\
\pIIPairDivider{0.15}{pairmap-en-15-12-2}{pairmap-en-15-12-3}
\pIICarry{pairmap-en-15-12-2}{pairmap-en-15-12-3}{\textbf{AudioMCQ}}{(continued)} & \pIICircled{3} Qwen3-235B generates four-option questions with 1 correct answer and 3 distractors, constraining options to 1-8 words with consistent structure and detail, and requiring paraphrase of the correct answer. Temporal questions require reasonable spacing \mbox{between time values} & \pIICircled{3} Models can game multiple-\allowbreak{}choice questions with surface cues such as choosing the longest option or matching original words \\
\pIIPairDivider{0.15}{pairmap-en-15-12-3}{pairmap-en-15-12-4}
\pIICarry{pairmap-en-15-12-3}{pairmap-en-15-12-4}{\textbf{AudioMCQ}}{(continued)} & \pIICircled{4} Each question has a three-part rationale covering question type, audio content and answer choices. The instructions prohibit invented details or disclosure of the audio content. A shorter rationale uses fewer than 150 words & \pIICircled{4}\pIICircled{5} A generated answer may mention a sound absent \mbox{from the recording} \\
\pIIMethodRow{0.15}{0.55}{pairmap-en-15-12-4}{pairmap-en-15-12-4-part5}\pIICarry{pairmap-en-15-12-4}{pairmap-en-15-12-4-part5}{\textbf{AudioMCQ}}{(continued)} & \pIICircled{5} Malformed samples are regenerated. Qwen3-235B scores fluency, answer consistency, distractor quality, and the logic and fidelity of both chains on 5 dimensions, discarding any item scoring below 4 on any dimension. When spot checks reveal systematic bias, prompts and rules \mbox{are adjusted and items regenerated} &  \\
\pIIPairDivider{0.15}{pairmap-en-15-12-4-part5}{pairmap-en-15-12-6}
\pIICarry{pairmap-en-15-12-4-part5}{pairmap-en-15-12-6}{\textbf{AudioMCQ}}{(continued)} & \pIICircled{6} Audio-\allowbreak{}contribution filtering (ACF) replaces the input with 30 s of silence. Audio-\allowbreak{}Flamingo 2, R1-AQA and Kimi-Audio answer without hearing the recording. If at least 2 answer correctly, the item goes to the weak subset, 54.8\% of items. The remaining 45.2\% form \mbox{the strong subset} & \pIICircled{6} The ``zero audio contribution'' phenomenon: models answer correctly from text logic or priors without listening, making it impossible to distinguish samples that truly \mbox{depend on hearing} \\
\pIIrowrule
\textbf{UltraVoice}\par 2025.10 \cite{r104}\label{pairmap-en-15-13-1} & \pIICircled{1} Constructs the data automatically in four steps, starting from \mbox{the constituent examples} & \pIICircled{1} The pipeline constructs controlled examples from existing inputs rather than new recordings \mbox{of every exchange.} \\
\pIIPairDivider{0.15}{pairmap-en-15-13-1}{pairmap-en-15-13-2}
\pIICarry{pairmap-en-15-13-1}{pairmap-en-15-13-2}{\textbf{UltraVoice}}{(continued)} & \pIICircled{2} Selects short, standalone UltraChat requests about the world or about creation and generation. Excludes URLs and academic citations. An LLM rewrites the requests for speech by spelling out numbers in English, describing code or formulas verbally, and \mbox{adding occasional fillers} & \pIICircled{2} Written-\allowbreak{}style text is unsuitable \mbox{for spoken interaction} \\
\pIIPairDivider{0.15}{pairmap-en-15-13-2}{pairmap-en-15-13-3}
\pIICarry{pairmap-en-15-13-2}{pairmap-en-15-13-3}{\textbf{UltraVoice}}{(continued)} & \pIICircled{3} Six control dimensions with 23 sub-dimensions: emotion, volume, speaking rate, accent, \mbox{language switching, and composite style}\par \pIIInsideMethod{}\pIICircled{4} GPT-4o first combines base questions with target styles into prompts with control instructions, then generates style-\allowbreak{}matched replies about 15-30 s long in speech, without symbols \mbox{TTS cannot read} & \pIICircled{3}\pIICircled{4} Converting dialogue text to monotone speech does not supply control over emotion or prosody \\
\pIIPairDivider{0.15}{pairmap-en-15-13-3}{pairmap-en-15-13-5}
\pIICarry{pairmap-en-15-13-3}{pairmap-en-15-13-5}{\textbf{UltraVoice}}{(continued)} & \pIICircled{5} Differentiated synthesis of instructions and replies: user instruction speech samples reference audio randomly from the Seed-TTS test set for diverse voices and real background noise. System replies are aligned to one fixed voice & \pIICircled{5} Users can sound different while the assistant retains \mbox{a consistent voice and persona} \\
\pIIPairDivider{0.15}{pairmap-en-15-13-5}{pairmap-en-15-13-6}
\pIICarry{pairmap-en-15-13-5}{pairmap-en-15-13-6}{\textbf{UltraVoice}}{(continued)} & \pIICircled{6} Chooses among GPT-4o-audio-preview, CosyVoice-300M and Edge TTS for each requested style dimension. Because Edge TTS has no custom voices, CosyVoice-300M converts the resulting voice & \pIICircled{6} Different TTS systems cover different dimensions of requested style. Voice conversion supplies the target voice when the TTS system cannot select it directly \\
\pIIPairDivider{0.15}{pairmap-en-15-13-6}{pairmap-en-15-13-7}
\pIICarry{pairmap-en-15-13-6}{pairmap-en-15-13-7}{\textbf{UltraVoice}}{(continued)} & \pIICircled{7} 40,000 general QA items sampled from Voice\allowbreak{}Assistant-\allowbreak{}400K, with templated phrases removed, are re-\allowbreak{}synthesized \mbox{and mixed in} & \pIICircled{7} Models overfit style instructions and lose general conversational ability. General QA examples keep ordinary spoken requests in \mbox{the training mixture} \\
\pIIPairDivider{0.15}{pairmap-en-15-13-7}{pairmap-en-15-13-8}
\pIICarry{pairmap-en-15-13-7}{pairmap-en-15-13-8}{\textbf{UltraVoice}}{(continued)} & \pIICircled{8} Whisper-\allowbreak{}large-\allowbreak{}v3 computes CER, keeping only samples with CER < 20\% and duration < 30 s. T-SNE clustering and distributions of rate (WPM) and volume (RMS) verify acoustic separability \mbox{of each dimension} & \pIICircled{8} Screens failed syntheses and checks whether the styles differ \mbox{in the audio} \\
\pIIrowrule
\textbf{Emilia\allowbreak{}Duplex}\par 2026.12 \cite{r102}\label{pairmap-en-15-14-1} & \pIICircled{1} The 16 kHz FLAC stores the user on the left and assistant on the right. A shared sample clock retains pauses, overlap, \mbox{back-\allowbreak{}channels and interruptions} & \pIICircled{1}\pIICircled{2}\pIICircled{3}\pIICircled{4} Four interaction challenges for full-duplex voice agents: natural turn-taking, barge-in at any time, mixed speech and typed/\allowbreak{}pasted text input, and asynchronous task delegation \mbox{with tool calls} \\
\pIIMethodRow{0.15}{0.55}{pairmap-en-15-14-1}{pairmap-en-15-14-1-part2}\pIICarry{pairmap-en-15-14-1}{pairmap-en-15-14-1-part2}{\textbf{Emilia\allowbreak{}Duplex}}{(continued)} & \pIICircled{2} Frame-level alignment at an 80 ms (12.5 Hz) decision step, with a turn-\allowbreak{}yielding label (1 / 0 / \ensuremath{-}1) per frame\par \pIIInsideMethod{}\pIICircled{3} A multimodal interleaved timeline arranging audio frames, user-pasted code, exact identifiers, mid-course correction text, and tool\_call / tool\_\allowbreak{}response in time order &  \\
\pIIPairDivider{0.15}{pairmap-en-15-14-1-part2}{pairmap-en-15-14-4}
\pIICarry{pairmap-en-15-14-1-part2}{pairmap-en-15-14-4}{\textbf{Emilia\allowbreak{}Duplex}}{(continued)} & \pIICircled{4} Scripts cover three interactions. For delegated tasks, the front-end assistant reports progress while a background agent works, including changed requests, interrupted reports and mixed speech and typed input. Direct calls and their reports can also be interrupted. Spoken QA extends single turns with rule-based pauses and interruptions. Script generation cost about US\$1,000 in LLM calls & \pIICircled{4} Low-cost acquisition of large-scale \mbox{two-channel full-duplex dialogue} \\
\pIIPairDivider{0.15}{pairmap-en-15-14-4}{pairmap-en-15-14-5}
\pIICarry{pairmap-en-15-14-4}{pairmap-en-15-14-5}{\textbf{Emilia\allowbreak{}Duplex}}{(continued)} & \pIICircled{5} Realistic acoustic augmentation: microphone filters with different frequency responses and RIRs are applied to the user channel, overlaid with background voices, side conversations, and user back-\allowbreak{}channels extracted \mbox{from the AMI meeting corpus} & \pIICircled{5} Pure TTS audio is too clean, causing failure with real microphones \\
\pIIPairDivider{0.15}{pairmap-en-15-14-5}{pairmap-en-15-14-6}
\pIICarry{pairmap-en-15-14-5}{pairmap-en-15-14-6}{\textbf{Emilia\allowbreak{}Duplex}}{(continued)} & \pIICircled{6} An overlays field records start/end samples of overlaid tracks for training models to distinguish meaningless background sounds/\allowbreak{}back-\allowbreak{}channels from \mbox{genuine intentional interruptions} & \pIICircled{6} Frequent false stops that interrupt the user by mistake caused by background \mbox{voices and back-\allowbreak{}channels} \\
\pIIPairDivider{0.15}{pairmap-en-15-14-6}{pairmap-en-15-14-7}
\pIICarry{pairmap-en-15-14-6}{pairmap-en-15-14-7}{\textbf{Emilia\allowbreak{}Duplex}}{(continued)} & \pIICircled{7} Checks timeline alignment, duration and quality before creating default, filtered\_out and validation configurations. Rejected items retain their filter\_reasons. Emilia\allowbreak{}Duplex-\allowbreak{}Compact contains only user-side mono MP3 audio \mbox{and aligned timelines} & \pIICircled{7} The need for traceable analysis \mbox{of abnormal samples}. Excessive storage and training cost of \mbox{the full version} \\
\pIIendguard
\end{longtable}\endgroup

\pIIsummary{\textbf{Summary.} Replacing speech with silence can reveal a question answerable from text alone. A paralinguistic label or interruption mark, by itself, does not show that a trained model uses the corresponding sound.}

\FloatBarrier
\subsection*{Chapter Summary}\phantomsection\addcontentsline{toc}{subsection}{Chapter Summary}

The seven speech categories differ in what is preserved along with the waveform. ASR retains words, synthesis needs a target voice and phrasing, and separation can retain the clean stems behind a mixture. Captions may come from a listener, from metadata or from a model. LibriVox, LibriSpeech, Common Voice, WenetSpeech and VoxCeleb recur across tasks, so counting releases does not count independent recordings. WER, DNSMOS and listener judgments answer different quality questions. Recording the original source, the unit held out for evaluation and the terms of reuse makes that distinction usable when combining corpora.

\FloatBarrier
\section{Audio-Visual Cross-Modal Data}\label{sec:2}

For audio-\allowbreak{}visual speech, the relevant visual signal is often the speaker's lip movement. Synchrony and identity support lip reading, AVSR, speaker recognition, active-speaker detection and talking-face generation. Scene-sound tasks instead relate an audible event to an object, a time or a location. They include event parsing, localization, QA and generation of spatial audio or video. In either case, a visible object need not be the source of the sound.

\FloatBarrier
\subsection{Audio-Visual Speech and Speaker Data}\label{sec:2.1}

\FloatBarrier
\subsubsection{Lip-speech synchrony: form and roles in training}\label{sec:2.1.1}

A face track and an audio track can occupy the same time interval even when someone off camera is speaking. Audio-visual speech datasets therefore differ in what they verify. A lip-reading sample pairs mouth motion with the utterance. Active-speaker detection assigns speaking status to a particular face. Other tasks use speaker identity, verbatim transcripts or word and phone boundaries.

GRID~\cite{r105}, TCD-TIMIT~\cite{r106} and OuluVS2~\cite{r107} recorded prompted utterances under controlled conditions. GRID recorded 1,000 sentences from each of 34 speakers, but the release has no video for speaker 21. Web and broadcast collections such as VoxCeleb, LRS and AVSpeech~\cite{r108} instead detect shot boundaries, track faces and test lip-speech synchrony. They capture accents, background noise, reverberation, profile views and recording channels absent from a fixed studio setup. A detected face is not proof that the person is speaking.

VoxBlink2~\cite{r79} covers 18 languages. VSRo-200~\cite{r109} targets Romanian. LRW-1000~\cite{r110}, CMLR~\cite{r111} and CN-CVS~\cite{r112} target Mandarin. HDTF~\cite{r113} and SpeakerVid-5M~\cite{r114} extend the visual record to high-definition faces or whole-body interaction. UniTalk-ASD~\cite{r115}, Cocktail-Party AVSR~\cite{r116} and VANS~\cite{r117} address different cases in which visible motion, audible speech and background noise need to be separated.

Visible articulation and speech provide a timing signal for joint audio-visual pretraining without manual labels. Paired video, audio and text support lip reading and audio-visual speech recognition, including when noise masks the audio. With face identity as an anchor, large collections of speaker labels can train voice embeddings across languages, channels and scenes.

A mixture synthesized from clean single-speaker segments has a known target for separation or enhancement. Labels of who is speaking, skeletal keypoints and 3D face parameters support active-speaker detection and audio-driven talking-face generation. Evaluation depends on the split: holding out a speaker tests a different kind of transfer from holding out a video, program or broadcast date. Several releases also check the test examples by hand.

\FloatBarrier
\subsubsection{From controlled recording to in-the-wild mining: the VoxCeleb and LRS lineages}\label{sec:2.1.2}

\begingroup\surveyTableType
\setlength{\tabcolsep}{3.4pt}\setlength{\pIIAvailable}{\dimexpr\linewidth-8\tabcolsep\relax}
\setlength{\emergencystretch}{2em}\renewcommand{\arraystretch}{1.10}
\begin{longtable}{@{}>{\RaggedRight\arraybackslash}p{0.2\pIIAvailable}>{\RaggedRight\arraybackslash}p{0.21\pIIAvailable}>{\RaggedRight\arraybackslash}p{0.22\pIIAvailable}>{\RaggedRight\arraybackslash}p{0.22\pIIAvailable}>{\RaggedRight\arraybackslash}p{0.15\pIIAvailable}@{}}
\pIIcaption{5}{Table 16.}{Audio-visual speech and speakers: sources and scale}\\[3pt]
\toprule\rowcolor{surveytablehead}
{\bfseries \textbf{Dataset / date}} & {\bfseries \textbf{Main task}} & {\bfseries \textbf{Scale}} & {\bfseries \textbf{Source}} & {\bfseries \textbf{Language}} \\
\midrule\endfirsthead
\pIIcaption{5}{Table 16.}{Audio-visual speech and speakers: sources and scale (continued)}\\[2pt]
\toprule\rowcolor{surveytablehead}
{\bfseries \textbf{Dataset / date}} & {\bfseries \textbf{Main task}} & {\bfseries \textbf{Scale}} & {\bfseries \textbf{Source}} & {\bfseries \textbf{Language}} \\
\midrule\endhead
\endfoot\bottomrule\endlastfoot
\textbf{GRID}\par 2006.11 \cite{r105} & AV speech \mbox{perception, lip reading} & 34,000 spoken sentences from 34 speakers. Video is unavailable \mbox{for speaker 21} & A fixed six-word grammar read aloud in a booth & English \\
\pIIrowrule
\textbf{TCD-TIMIT}\par 2015.02 \cite{r106} & Continuous AVSR with \mbox{a large vocabulary} & 62 speakers: 59 volunteers and 3 trained lipspeakers & Controlled recording, 0°/30° cameras & English \\
\pIIrowrule
\textbf{OuluVS2}\par 2015.05 \cite{r107} & Lip reading \mbox{across camera views} & 52 speakers: 40 for training and 12 for the test & Office, 6 cameras, 5 views & English \\
\pIIrowrule
\textbf{VoxCeleb1}\par 2017.06 \cite{r118} & Verify or \mbox{identify the speaker} & Over 100,000 utterances from 1,251 speakers & Public figures in interviews posted on YouTube & Multilingual \\
\pIIrowrule
\textbf{AVSpeech}\par 2018.04 \cite{r108} & Separate speech and enhance \mbox{the target signal} & \textasciitilde{}290k videos, \textasciitilde{}4,700 h & Tutorials, lectures \mbox{and TED talks} & Multilingual \\
\pIIrowrule
\textbf{VoxCeleb2}\par 2018.06 \cite{r77} & Speaker recognition & 6,112 speakers, 2,442 h & YouTube celebrity interviews using \mbox{the VGGFace2 list} & Multiple languages from speakers \mbox{in 145 countries} \\
\pIIrowrule
\textbf{LRS2}\par 2018.09 \cite{r119} & Sentence-\allowbreak{}level \mbox{lip reading, AVSR} & NR & BBC programming from Nov. 2010 to Mar. 2017 & English \\
\pIIrowrule
\textbf{LRS3}\par 2018.09 \cite{r120} & Sentence-\allowbreak{}level \mbox{lip reading, AVSR} & \textasciitilde{}437 h, 5,594 talks & TED / TEDx videos & English \\
\pIIrowrule
\textbf{LRW-1000}\par 2018.10 \cite{r110} & Chinese lip reading \mbox{at word level} & 1,000 word classes, 26 TV stations, 51 programs & IPTV recordings & Mandarin \\
\pIIrowrule
\textbf{AVA-\allowbreak{}Active\allowbreak{}Speaker}\par 2019.01 \cite{r121} & \mbox{Find active speakers} & 15-minute excerpts \mbox{from 262 films} & AVA v2.2 films & Multilingual \\
\pIIrowrule
\textbf{CMLR}\par 2019.08 \cite{r111} & Chinese \mbox{sentence-\allowbreak{}level lip reading} & 11 fixed anchors & CCTV News Broadcast from 2009 to 2018 & Mandarin \\
\pIIrowrule
\textbf{HDTF}\par 2021.06 \cite{r113} & High-definition synthesis of talking faces & 720P / 1080P videos & Recent high-definition recordings from YouTube & Mainly English \\
\pIIrowrule
\textbf{CN-CVS}\par 2023.06 \cite{r112} & Visual-\allowbreak{}to-\allowbreak{}speech and later lip reading & News: 28 speakers. Speech: 2,529 speakers & News broadcasts and videos of speeches & Mandarin \\
\pIIrowrule
\textbf{VoxBlink2}\par 2024.07 \cite{r79} & Verify speakers or identify them in \mbox{an open set} & 111k+ speakers, 16,672 h & YouTube creator videos & 18 languages \\
\pIIrowrule
\textbf{VANS}\par 2025.04 \cite{r117} & AVSR in noisy scenes & 44 noise classes, scalable beyond 4,000 h & AudioSet environmental video paired with speech from People's Speech & English \\
\pIIrowrule
\textbf{UniTalk-ASD}\par 2025.05 \cite{r115} & \mbox{Find active speakers} & Diagnostic subsets: low-\allowbreak{}resource, crowded, noisy & Challenging multilingual recordings from YouTube & Multilingual \\
\pIIrowrule
\textbf{Cocktail-\allowbreak{}Party AVSR}\par 2025.06 \cite{r116} & Cocktail-\allowbreak{}party AVSR & AVYT 1,526 h + AVCocktail real test set & YouTube + recorded parallel group talks & English \\
\pIIrowrule
\textbf{Speaker\allowbreak{}Vid-\allowbreak{}5M}\par 2025.07 \cite{r114} & Avatars for two \mbox{people in dialogue} & 153k videos, 64,386 h & YouTube clips of \mbox{two people talking} & Multilingual \\
\pIIrowrule
\textbf{VSRo-200}\par 2026.07 \cite{r109} & Lip reading with \mbox{limited training data} & 200 hours in total, 100 with manual labels & Romanian podcasts & Romanian \\
\pIIendguard
\end{longtable}\endgroup

\begin{figure}[!htbp]
\centering
\includegraphics[width=\linewidth,height=.72\textheight,keepaspectratio]{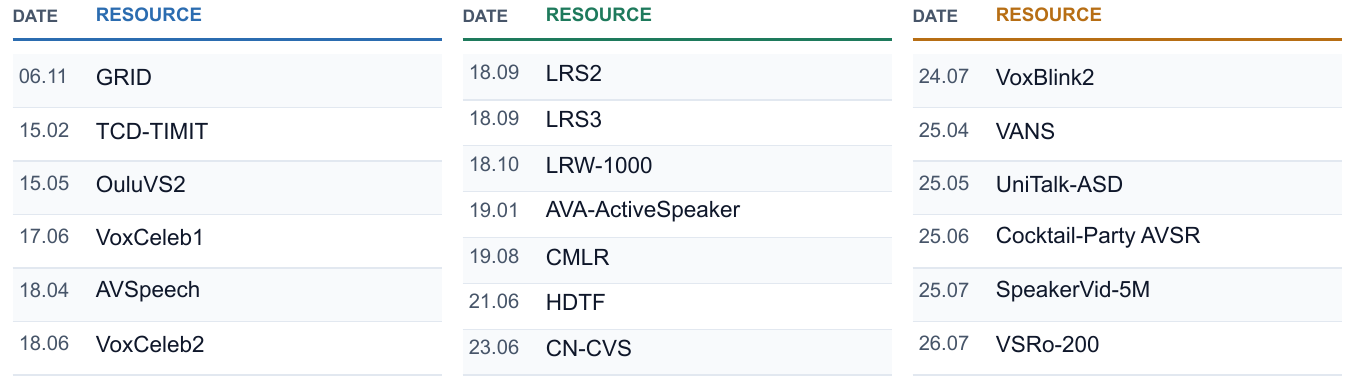}
\caption*{\textbf{Figure 23.}\enspace Audio-visual speech and speakers: release chronology.}
\end{figure}

AVSpeech, LRW-1000, HDTF, CN-CVS and SpeakerVid-5M appear in Table 16. Figure 24 is selective: it includes evidence of shared material or methods, not every resource in the table.

Figure 23 dates 19 audio-visual speech and speaker resources. The discussion below distinguishes controlled capture, broadcast or web mining, and newer multilingual or difficult recordings. Figure 24 identifies which material or procedure was reused.

\pIILead{Three stages on the timeline.} GRID, TCD-TIMIT, and OuluVS2 (2006-2015) were all recorded under laboratory control, with focus moving from a fixed six-word grammar (GRID) to large-vocabulary continuous sentences (TCD-TIMIT) and multiple views (OuluVS2). In 2017-2019, led by Oxford VGG's VoxCeleb and LRS series, datasets turned to fully automatic mining of web and broadcast video. LRW-1000 and CMLR transferred this paradigm to Chinese, and AVA-ActiveSpeaker~\cite{r121} opened the direction of active speaker detection with dense manual labels. After 2021, datasets diverged toward HD talking-face generation (HDTF, SpeakerVid-5M), multilingual and low-resource languages (CN-CVS, VoxBlink2, VSRo-200), and difficult acoustic scenes (VANS, UniTalk-ASD, Cocktail-Party AVSR).

\begin{figure}[!htbp]
\centering
\includegraphics[width=\linewidth,height=.72\textheight,keepaspectratio]{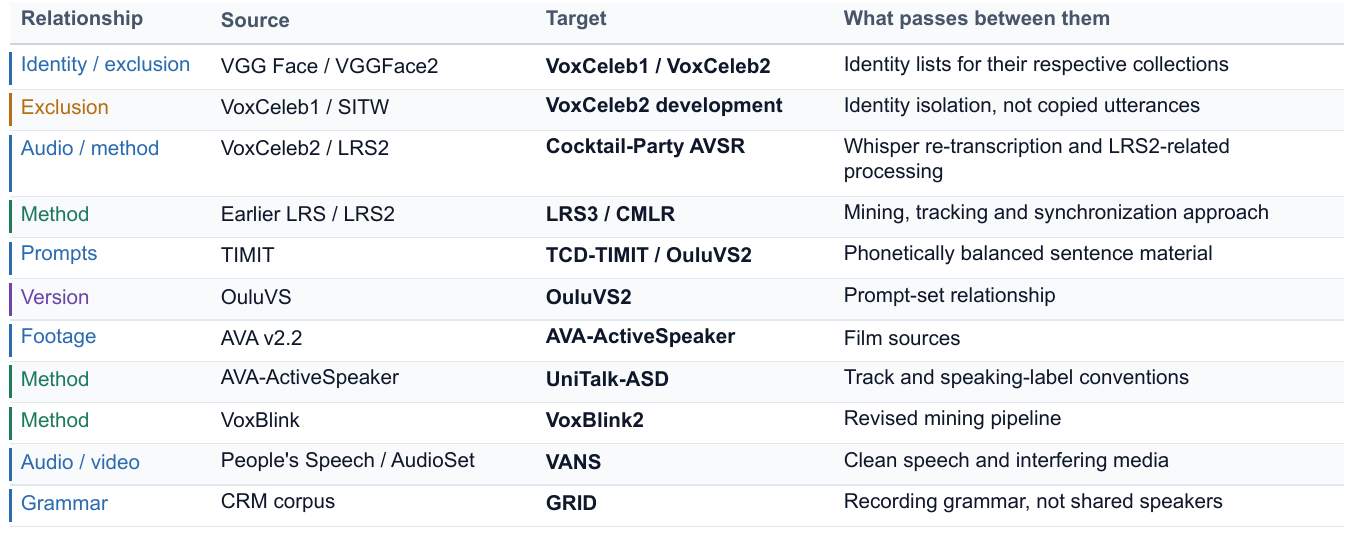}
\caption*{\textbf{Figure 24.}\enspace Audio-visual speech and speakers: source and method relationships.}
\end{figure}

\begin{pIIBranches}
\item \textbf{The VoxCeleb lineage.} VoxCeleb2~\cite{r77} uses VoxCeleb1~\cite{r118} for identity exclusion and speaker-model training. The development speakers are disjoint from the identities in VoxCeleb1 and SITW. A model trained on VoxCeleb1 was used for deduplication. Neither fact establishes transfer of VoxCeleb1 recordings. VoxCeleb2 was later used as training data by Cocktail-Party AVSR, re-transcribed with Whisper and keeping only English segments.
\item \textbf{The LRS lineage.} LRS3~\cite{r120} adapts the LRS2~\cite{r119} workflow to TED videos. Both use forced alignment, shot segmentation, face tracking, SyncNet filtering and separate pretrain and main sets. CMLR follows the LRS approach to collecting continuous lip-reading data. Cocktail-\allowbreak{}Party AVSR uses LRS2-like preprocessing for AVYT and draws on LRS2 for dynamic augmentation.
\item \textbf{The active speaker detection lineage.} UniTalk-ASD was built to address AVA-ActiveSpeaker's reliance on old films and narrow scenes, while adapting its speaking labels and retaining a minimum face-track \mbox{duration of one second}.
\end{pIIBranches}

\pIILead{Dependencies on external resources.} TCD-TIMIT and OuluVS2 both reuse TIMIT's phonetically balanced text. VoxCeleb1/2 take candidate identities from the celebrity lists of VGG Face and VGGFace2, respectively. VANS is synthesized entirely from AudioSet noise videos and People's Speech clean speech.

\pIILead{Commonalities not drawn.} SyncNet is used for AV synchronization checks in VoxCeleb1/2, LRS2/3, LRW-1000, CN-CVS, SpeakerVid-5M, VSRo-200, and others. This is a tool-level commonality rather than a dependency between datasets, so it is not drawn. AVSpeech, LRW-1000, HDTF, CN-CVS, and SpeakerVid-5M show no explicit dependency on other datasets.

\FloatBarrier
\subsubsection{A pipeline centered on cross-modal synchronization filtering}\label{sec:2.1.3}

\begin{figure}[!htbp]
\centering
\includegraphics[width=\linewidth,height=.72\textheight,keepaspectratio]{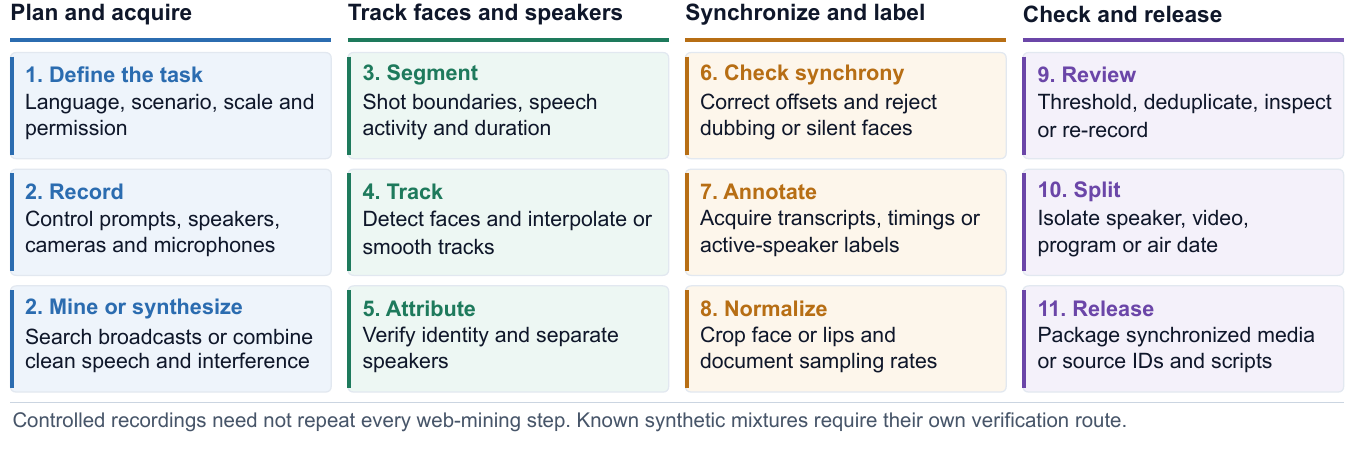}
\caption*{\textbf{Figure 25.}\enspace Audio-visual speech and speakers: construction workflow.}
\end{figure}

Figure 25 distinguishes controlled recording, mining and synthesis. For mined video, segmentation and face tracking precede identity and synchrony checks. Transcription, normalization, quality control and splitting then determine which examples can be released.

\pIILead{(1) Task and source selection.} Lip reading, AVSR, speaker recognition, separation, active-speaker detection and talking-face generation need different views and soundtracks. AVSpeech seeks quiet lectures, tutorials and TED talks with one presenter. CMLR uses CCTV News Broadcast for its clear frontal views and standard pronunciation. Speaker\allowbreak{}Vid-\allowbreak{}5M collects two-person conversations.

\pIILead{(2) Data acquisition.} GRID, TCD-TIMIT, OuluVS2 and AVCocktail record prompted speech. They choose scripts, recruit speakers across age, gender and accent groups, and record sound and image together under controlled conditions. Prompts range from fixed grammars to TIMIT sentences. Misreadings can be recorded again. Mined collections search YouTube, TV or IPTV by person, program, channel or multilingual keyword before downloading and transcoding. LRW-1000 removes abnormal streams, and CN-CVS also screens videos by hand. VANS, mixtures built from AVSpeech and Cocktail-\allowbreak{}Party AVSR augmentation instead mix known speech, interferers and noise at controlled SNRs, \mbox{retaining the clean target}.

\pIILead{(3) Temporal segmentation.} Shot changes detected from color histograms or brightness jumps stop a face track at a camera cut. VAD, silence detection or diarization then defines speech intervals. Accepted durations differ: 3-10 s in AVSpeech, 3-14 s in SpeakerVid-5M and 3-30 s in VSRo-200.

\pIILead{(4) Visual processing.} HOG, SSD, S3FD or MobileNet detects faces in every frame or a sample of frames. Overlap or appearance similarity links detections into tracks, which Savitzky-\allowbreak{}Golay or Gaussian filters can smooth. Requiring one visible face simplifies attribution but does not rule out an off-screen speaker.

\pIILead{(5) Identity and speaker attribution.} VoxCeleb and VoxBlink2 use face recognition to test whether a track belongs to the named person. Speaker\allowbreak{}Vid-\allowbreak{}5M and VSRo-200 also use diarization to assign speech \mbox{to individual faces}.

\pIILead{(6) Cross-modal synchronization.} SyncNet compares lip motion with the audio track. An estimated offset can correct a broadcast delay, while a poor match can flag dubbing, voice-overs or another speaker. The score measures synchrony rather than proving identity.

\pIILead{(7) Text and label acquisition.} LRS2 and LRS3 start from captions. CMLR, VoxBlink2 and AVYT use ASR. LRW-1000 and AVCocktail use manual transcription. Forced alignment can add word or phone times, while active-speaker datasets label who is speaking frame by frame.

\pIILead{(8) Output format.} Projects crop the face or lips and choose a common image resolution such as 224×224 or 512×512. Many use 25 fps and audio resampled to 16 kHz.

\pIILead{(9) Quality control.} Projects filter clips by synchronization confidence, brightness, image quality or ASR confidence, then check for duplicates. Manual spot checks, sentence-level review of test items and re-recording address errors that pass those filters.

\pIILead{(10) Data splits.} Splits are disjoint by speaker, video, program, or broadcast date to prevent identity or scene leakage.

\pIILead{(11) Data release.}  Due to copyright and privacy constraints, recent datasets mostly release only metadata such as YouTube IDs, timestamps, and crop coordinates with processing scripts for researchers to reproduce.

\FloatBarrier
\subsubsection{How collections identify the visible speaker}\label{sec:2.1.4}

Table 17 compares choices in camera placement, speaker attribution and verification. A single check can support more than one use of the same recordings.

A face track identifies a visible person, not necessarily the speaker. Controlled recordings constrain who can speak. Mined video requires separate checks of identity, lip motion and the audio track, particularly in a crowd \mbox{or during overlapping dialogue}.

\begingroup\surveyTableType
\setlength{\tabcolsep}{3.4pt}\setlength{\pIIAvailable}{\dimexpr\linewidth-4\tabcolsep\relax}
\setlength{\emergencystretch}{2em}\renewcommand{\arraystretch}{1.10}
\begin{longtable}{@{}>{\RaggedRight\arraybackslash}p{0.15\pIIAvailable}>{\RaggedRight\arraybackslash}p{0.5\pIIAvailable}>{\RaggedRight\arraybackslash}p{0.35\pIIAvailable}@{}}
\pIIcaption{3}{Table 17.}{Audio-visual speech and speakers: construction choices and trade-offs}\\[3pt]
\toprule\rowcolor{surveytablehead}
{\bfseries \textbf{Dataset / date}} & {\bfseries \textbf{Specific modifications}} & {\bfseries \textbf{Problems addressed}} \\
\midrule\endfirsthead
\pIIcaption{3}{Table 17.}{Audio-visual speech and speakers: construction choices and trade-offs (continued)}\\[2pt]
\toprule\rowcolor{surveytablehead}
{\bfseries \textbf{Dataset / date}} & {\bfseries \textbf{Specific modifications}} & {\bfseries \textbf{Problems addressed}} \\
\midrule\endhead
\endfoot\bottomrule\endlastfoot
\textbf{GRID}\par 2006.11 \cite{r105}\label{pairmap-en-17-1-1} & \pIICircled{1} Extends the CRM corpus with a fixed six-word grammar (command-color-preposition-letter-digit-adverb). A vocabulary of only 51 words yields 64,000 possible sentences & \pIICircled{1}\pIICircled{2} A fixed grammar controls vocabulary while the three keywords vary independently \mbox{of the fillers} \\
\pIIMethodRow{0.15}{0.5}{pairmap-en-17-1-1}{pairmap-en-17-1-1-part2}\pIICarry{pairmap-en-17-1-1}{pairmap-en-17-1-1-part2}{\textbf{GRID}}{(continued)} & \pIICircled{2} Color, letter, and digit are ``keywords'' for evaluation, while the other words are dynamically varying fillers &  \\
\noalign{\penalty-10000}
\pIIPairDivider{0.15}{pairmap-en-17-1-1-part2}{pairmap-en-17-1-3}
\pIICarry{pairmap-en-17-1-1-part2}{pairmap-en-17-1-3}{\textbf{GRID}}{(continued)} & \pIICircled{3} Each speaker reads 1,000 sentences randomly drawn from the 64,000, with balanced keyword \mbox{distribution per speaker} & \pIICircled{3} Each speaker contributes \mbox{a balanced mix of keywords} \\
\pIIPairDivider{0.15}{pairmap-en-17-1-3}{pairmap-en-17-1-4}
\pIICarry{pairmap-en-17-1-3}{pairmap-en-17-1-4}{\textbf{GRID}}{(continued)} & \pIICircled{4} Records in a single-\allowbreak{}person sound booth using a B\&K 4190 condenser microphone at 50 kHz. Mean peak SNR is 51 dB. The camera, background and lighting stay fixed & \pIICircled{4} Controls recording noise, viewpoint and lighting across utterances \\
\pIIPairDivider{0.15}{pairmap-en-17-1-4}{pairmap-en-17-1-5}
\pIICarry{pairmap-en-17-1-4}{pairmap-en-17-1-5}{\textbf{GRID}}{(continued)} & \pIICircled{5} ASR automatically checks all 34,000 recordings for errors, and 640 are re-recorded\par \pIIInsideMethod{}\pIICircled{6} HTK forced alignment produces word alignment files with millisecond word boundaries including sil segments & \pIICircled{5}\pIICircled{6} Readers can repeat flagged errors, and word \mbox{boundaries remain available for evaluation} \\
\pIIrowrule
\textbf{TCD-TIMIT}\par 2015.02 \cite{r106}\label{pairmap-en-17-2-1} & \pIICircled{1} Records 6,913 sentence utterances using TIMIT prompts (SA, SX, SI). HMM alignment supplies word \mbox{and phone boundaries} & \pIICircled{1} Extends AVSR from restricted word sets to continuous \mbox{speech with a larger vocabulary} \\
\pIIPairDivider{0.15}{pairmap-en-17-2-1}{pairmap-en-17-2-2}
\pIICarry{pairmap-en-17-2-1}{pairmap-en-17-2-2}{\textbf{TCD-TIMIT}}{(continued)} & \pIICircled{2} Evaluates groups separately: 59 volunteers each read 98 sentences, and 3 professional lipspeakers each read 377 & \pIICircled{2} Compares lip-reading performance on volunteers and trained lipspeakers. Neither group defines an upper limit for recognition \\
\pIIPairDivider{0.15}{pairmap-en-17-2-2}{pairmap-en-17-2-3}
\pIICarry{pairmap-en-17-2-2}{pairmap-en-17-2-3}{\textbf{TCD-TIMIT}}{(continued)} & \pIICircled{3} Synchronized 0° frontal and 30° side cameras, audio \mbox{at 48 kHz} & \pIICircled{3} Supports multi-view lip reading and head-pose robustness research \\
\pIIPairDivider{0.15}{pairmap-en-17-2-3}{pairmap-en-17-2-4}
\pIICarry{pairmap-en-17-2-3}{pairmap-en-17-2-4}{\textbf{TCD-TIMIT}}{(continued)} & \pIICircled{4} Defines phoneme-\allowbreak{}to-\allowbreak{}viseme mapping rules & \pIICircled{4} Defines which sounds count as the same visible mouth shape when training or \mbox{scoring the recognizer} \\
\pIIPairDivider{0.15}{pairmap-en-17-2-4}{pairmap-en-17-2-5}
\pIICarry{pairmap-en-17-2-4}{pairmap-en-17-2-5}{\textbf{TCD-TIMIT}}{(continued)} & \pIICircled{5} Facial reference points located by nostril tracking to crop stable, centered mouth ROIs released with the corpus & \pIICircled{5} Reduces mouth-crop jitter when a speaker moves their head \\
\pIIrowrule
\textbf{OuluVS2}\par 2015.05 \cite{r107}\label{pairmap-en-17-3-1} & \pIICircled{1} All speakers repeat the same digit sequences 3 times and phrases from the original OuluVS 3 times. Each speaker also reads a random selection of TIMIT sentences once & \pIICircled{1} Fixed phrases support comparison across speakers, while the TIMIT prompts \mbox{extend phonetic coverage} \\
\pIIPairDivider{0.15}{pairmap-en-17-3-1}{pairmap-en-17-3-2}
\pIICarry{pairmap-en-17-3-1}{pairmap-en-17-3-2}{\textbf{OuluVS2}}{(continued)} & \pIICircled{2} 6 cameras covering 0°, 30°, 45°, 60°, and 90°. GoPros in narrow mode to remove fisheye distortion & \pIICircled{2} Tests how the viewing angle affects recognition of the same utterance \\
\pIIPairDivider{0.15}{pairmap-en-17-3-2}{pairmap-en-17-3-3}
\pIICarry{pairmap-en-17-3-2}{pairmap-en-17-3-3}{\textbf{OuluVS2}}{(continued)} & \pIICircled{3} An additional 100 fps high-speed industrial camera at 0°\par \pIIInsideMethod{}\pIICircled{4} A white board with periodic flashes detects brightness changes for frame-level synchronization of the 6 cameras & \pIICircled{3}\pIICircled{4} The frontal high-speed signal resolves fast movements. The flashes provide a \mbox{common time reference} \\
\pIIPairDivider{0.15}{pairmap-en-17-3-3}{pairmap-en-17-3-5}
\pIICarry{pairmap-en-17-3-3}{pairmap-en-17-3-5}{\textbf{OuluVS2}}{(continued)} & \pIICircled{5} Office recordings retain mixed lighting, mild background noise and differences in appearance such as glasses or beards & \pIICircled{5} Captures variation in illumination, background sound and speaker appearance \\
\pIIPairDivider{0.15}{pairmap-en-17-3-5}{pairmap-en-17-3-6}
\pIICarry{pairmap-en-17-3-5}{pairmap-en-17-3-6}{\textbf{OuluVS2}}{(continued)} & \pIICircled{6} Normalized mouth ROIs for each view and a \mbox{40/12 speaker-\allowbreak{}independent protocol} & \pIICircled{6} Compares views on held-out speakers with consistently cropped mouth regions \\
\pIIrowrule
\textbf{VoxCeleb1}\par 2017.06 \cite{r118}\label{pairmap-en-17-4-1} & \pIICircled{1} Draws candidate identities from the VGG Face list, which combines Freebase and IMDb popularity criteria. Searches for each name with ``interview'' and takes at most the top 50 videos per person & \pIICircled{1} Naturally contains laughter, noisy backgrounds, reverberation, and channel differences, improving real-world generalization \mbox{of voiceprint models} \\
\pIIPairDivider{0.15}{pairmap-en-17-4-1}{pairmap-en-17-4-2}
\pIICarry{pairmap-en-17-4-1}{pairmap-en-17-4-2}{\textbf{VoxCeleb1}}{(continued)} & \pIICircled{2} Fully automatic visual pipeline: color-\allowbreak{}histogram shot cuts \ensuremath{\rightarrow} HOG face detection + regression-\allowbreak{}tree landmarks \ensuremath{\rightarrow} \mbox{IoU track association} & \pIICircled{2}\pIICircled{4} Frees speaker corpora from studios and \mbox{costly manual labels} \\
\pIIPairDivider{0.15}{pairmap-en-17-4-2}{pairmap-en-17-4-3}
\pIICarry{pairmap-en-17-4-2}{pairmap-en-17-4-3}{\textbf{VoxCeleb1}}{(continued)} & \pIICircled{3} SyncNet lip-audio synchronization filters voice-overs, dubbing, and interjections\par \pIIInsideMethod{}\pIICircled{4} A VGG-16 face recognition network confirms identity at high thresholds, assigning speaker labels to speech automatically via visual identity & \pIICircled{3}\pIICircled{4} Excludes non-target speech such as interviewer questions and narration \\
\pIIPairDivider{0.15}{pairmap-en-17-4-3}{pairmap-en-17-4-5}
\pIICarry{pairmap-en-17-4-3}{pairmap-en-17-4-5}{\textbf{VoxCeleb1}}{(continued)} & \pIICircled{5} Removes segments shorter than 4 s and duplicate videos. Version 1.1 removed 34 duplicates. Nationality and gender metadata come from Wikipedia\par \pIIInsideMethod{}\pIICircled{6} Open-set verification holds out 40 celebrities whose names start with E. Closed-set identification uses \mbox{a separate split} & \pIICircled{5}\pIICircled{6} Short clips and duplicate videos are removed. Verification and identification are evaluated \mbox{on different splits} \\
\pIIrowrule
\textbf{AVSpeech}\par 2018.04 \cite{r108}\label{pairmap-en-17-5-1} & \pIICircled{1} Targets about 290k TED talks, lectures, and how-to tutorials as sources & \pIICircled{1} Lecture and tutorial videos supply candidate footage. Later checks \mbox{select clips with usable speech}. \\
\pIIPairDivider{0.15}{pairmap-en-17-5-1}{pairmap-en-17-5-2}
\pIICarry{pairmap-en-17-5-1}{pairmap-en-17-5-2}{\textbf{AVSpeech}}{(continued)} & \pIICircled{2} Keeps 3-10-s intervals with one visible face. Clips with too many missing face detections are discarded & \pIICircled{2}\pIICircled{5} Face coordinates locate the target speaker \mbox{in multi-\allowbreak{}speaker mixtures} \\
\pIIPairDivider{0.15}{pairmap-en-17-5-2}{pairmap-en-17-5-3}
\pIICarry{pairmap-en-17-5-2}{pairmap-en-17-5-3}{\textbf{AVSpeech}}{(continued)} & \pIICircled{3} A pretrained audio event classifier removes background music, ambient noise, applause, and laughter to \mbox{keep clean speech}\par \pIIInsideMethod{}\pIICircled{4} VAD plus AV synchronization checks exclude long silences and voice-over mismatches & \pIICircled{3}\pIICircled{4}\pIICircled{6} Provides clean targets for separating and enhancing speech when several people \mbox{speak at once} \\
\pIIPairDivider{0.15}{pairmap-en-17-5-3}{pairmap-en-17-5-5}
\pIICarry{pairmap-en-17-5-3}{pairmap-en-17-5-5}{\textbf{AVSpeech}}{(continued)} & \pIICircled{5} Holds out speakers across train and test. The release contains only a CSV with the YouTube ID, start and end times, and normalized face-center coordinates in the first frame & \pIICircled{5} Releases video identifiers, times and crop metadata instead of redistributing \mbox{the original footage} \\
\pIIMethodRow{0.15}{0.5}{pairmap-en-17-5-5}{pairmap-en-17-5-6}\pIICarry{pairmap-en-17-5-5}{pairmap-en-17-5-6}{\textbf{AVSpeech}}{(continued)} & \pIICircled{6} Designed for ``synthetic cocktail parties'': clean clips of different speakers are summed linearly, optionally \mbox{with AudioSet noise} &  \\
\pIIrowrule
\textbf{VoxCeleb2}\par 2018.06 \cite{r77}\label{pairmap-en-17-6-1} & \pIICircled{1} Candidate identities changed to 9,000+ celebrities from VGGFace2, retrieving the top 100 videos each & \pIICircled{1}\pIICircled{5} Scales to 6,112 speakers and 2,442 h \mbox{for large-scale training} \\
\pIIPairDivider{0.15}{pairmap-en-17-6-1}{pairmap-en-17-6-2}
\pIICarry{pairmap-en-17-6-1}{pairmap-en-17-6-2}{\textbf{VoxCeleb2}}{(continued)} & \pIICircled{2} The development set removes identities overlapping with VoxCeleb1 and SITW & \pIICircled{2} Excluding shared identities targets speaker overlap with the two \mbox{named evaluation corpora} \\
\pIIPairDivider{0.15}{pairmap-en-17-6-2}{pairmap-en-17-6-3}
\pIICarry{pairmap-en-17-6-2}{pairmap-en-17-6-3}{\textbf{VoxCeleb2}}{(continued)} & \pIICircled{3} An SSD CNN detector replaces HOG to capture profiles and extreme poses & \pIICircled{3} Fixes missed detections of profiles \mbox{and large poses} \\
\pIIPairDivider{0.15}{pairmap-en-17-6-3}{pairmap-en-17-6-4}
\pIICarry{pairmap-en-17-6-3}{pairmap-en-17-6-4}{\textbf{VoxCeleb2}}{(continued)} & \pIICircled{4} ResNet-50 trained on VGGFace2 verifies faces, with \mbox{a multi-view SyncNet} & \pIICircled{4} Face verification tests identity. Lip synchrony separately tests whether the visible person is speaking. \\
\pIIMethodRow{0.15}{0.5}{pairmap-en-17-6-4}{pairmap-en-17-6-5}\pIICarry{pairmap-en-17-6-4}{pairmap-en-17-6-5}{\textbf{VoxCeleb2}}{(continued)} & \pIICircled{5} No item-\allowbreak{}by-\allowbreak{}item manual review: conservative thresholds suppress false positives while moderately relaxing recall &  \\
\pIIPairDivider{0.15}{pairmap-en-17-6-5}{pairmap-en-17-6-6}
\pIICarry{pairmap-en-17-6-5}{pairmap-en-17-6-6}{\textbf{VoxCeleb2}}{(continued)} & \pIICircled{6} New automatic deduplication: 1024-dim embeddings from a voiceprint model trained on VoxCeleb1. Euclidean distance below 0.1 within a speaker indicates duplicates & \pIICircled{6} Avoids counting a repeatedly uploaded recording as several examples \\
\pIIPairDivider{0.15}{pairmap-en-17-6-6}{pairmap-en-17-6-7}
\pIICarry{pairmap-en-17-6-6}{pairmap-en-17-6-7}{\textbf{VoxCeleb2}}{(continued)} & \pIICircled{7} Indexes nationality rather than ethnicity across 145 countries. The U.S. share falls from 64\% to 29\% & \pIICircled{7} Nationality records population coverage. It is not a direct measurement of accent. \\
\pIIrowrule
\textbf{LRS2}\par 2018.09 \cite{r119}\label{pairmap-en-17-7-1} & \pIICircled{1} Sources are BBC programs aired from 2010.11 to 2017.03, with broadcast closed captions as initial text & \pIICircled{1}\pIICircled{3}\pIICircled{5} Breaks LRW's limits of word-level, restricted vocabulary, and frontal faces, supporting continuous sentence lip reading in real scenes \\
\pIIPairDivider{0.15}{pairmap-en-17-7-1}{pairmap-en-17-7-2}
\pIICarry{pairmap-en-17-7-1}{pairmap-en-17-7-2}{\textbf{LRS2}}{(continued)} & \pIICircled{2} Broadcast caption timing is inaccurate, so ASR forced alignment provides word timestamps & \pIICircled{2}\pIICircled{4} Captions and broadcast audio can drift out of sync with the video \\
\pIIMethodRow{0.15}{0.5}{pairmap-en-17-7-2}{pairmap-en-17-7-3}\pIICarry{pairmap-en-17-7-2}{pairmap-en-17-7-3}{\textbf{LRS2}}{(continued)} & \pIICircled{3} Multi-view face detection covers large yaw &  \\
\pIIPairDivider{0.15}{pairmap-en-17-7-3}{pairmap-en-17-7-4}
\pIICarry{pairmap-en-17-7-3}{pairmap-en-17-7-4}{\textbf{LRS2}}{(continued)} & \pIICircled{4} Multi-View SyncNet searches the best time offset to correct global AV desynchronization from broadcasting and filters non-active speakers by confidence & \pIICircled{4} Removes mismatched segments such as reaction shots and narration \\
\pIIPairDivider{0.15}{pairmap-en-17-7-4}{pairmap-en-17-7-5}
\pIICarry{pairmap-en-17-7-4}{pairmap-en-17-7-5}{\textbf{LRS2}}{(continued)} & \pIICircled{5} The pretrain split includes incomplete and multi-sentence clips for cropping during curriculum training. The main split contains complete single sentences of at \mbox{most 100 characters} & \pIICircled{5} Sequence models struggle to converge when trained directly on long sentences \\
\pIIPairDivider{0.15}{pairmap-en-17-7-5}{pairmap-en-17-7-6}
\pIICarry{pairmap-en-17-7-5}{pairmap-en-17-7-6}{\textbf{LRS2}}{(continued)} & \pIICircled{6} Split by broadcast date with extra manual verification of the test set..txt files record word start/end \mbox{times and confidence} & \pIICircled{6} Broadcast dates separate the splits. A recurring presenter \mbox{can still appear in training}. \\
\pIIrowrule
\textbf{LRS3}\par 2018.09 \cite{r120}\label{pairmap-en-17-8-1} & \pIICircled{1} Uses 5,594 TED/TEDx videos from YouTube. Only official captions uploaded by people \mbox{are retained, not automatic captions} & \pIICircled{1} BBC copyright limits access to LRS2. LRS3 instead provides public links \mbox{and retrieval scripts} \\
\pIIPairDivider{0.15}{pairmap-en-17-8-1}{pairmap-en-17-8-2}
\pIICarry{pairmap-en-17-8-1}{pairmap-en-17-8-2}{\textbf{LRS3}}{(continued)} & \pIICircled{2} Regex rules remove stage cues such as [Applause], [Laughter], [Music] and speaker-\allowbreak{}name tags before \mbox{Kaldi forced alignment} & \pIICircled{2} Stage directions and speaker names need not correspond to words actually spoken. \\
\pIIPairDivider{0.15}{pairmap-en-17-8-2}{pairmap-en-17-8-3}
\pIICarry{pairmap-en-17-8-2}{pairmap-en-17-8-3}{\textbf{LRS3}}{(continued)} & \pIICircled{3} For multi-\allowbreak{}camera switching among close-ups, wide shots and slides, shots without faces are filtered directly & \pIICircled{3}\pIICircled{4} Copes with audience applause, laughter, stage reverberation, large movements, and profiles in TED talks \\
\pIIPairDivider{0.15}{pairmap-en-17-8-3}{pairmap-en-17-8-4}
\pIICarry{pairmap-en-17-8-3}{pairmap-en-17-8-4}{\textbf{LRS3}}{(continued)} & \pIICircled{4} SyncNet removes segments with applause or laughter \mbox{but static lips} & \pIICircled{4} Rejects clips where the audible event does not match visible lip motion. This does not check the wording of a caption \\
\pIIPairDivider{0.15}{pairmap-en-17-8-4}{pairmap-en-17-8-5}
\pIICarry{pairmap-en-17-8-4}{pairmap-en-17-8-5}{\textbf{LRS3}}{(continued)} & \pIICircled{5} Dynamic smoothing of face boxes, with uniform 224×224, 25 fps output & \pIICircled{5} Smoothing and a fixed crop size stabilize framing across adjacent \mbox{images} \\
\pIIPairDivider{0.15}{pairmap-en-17-8-5}{pairmap-en-17-8-6}
\pIICarry{pairmap-en-17-8-5}{pairmap-en-17-8-6}{\textbf{LRS3}}{(continued)} & \pIICircled{6} Split by video/\allowbreak{}speaker, with sentence-\allowbreak{}by-\allowbreak{}sentence manual checking of the test set & \pIICircled{6} Prevents speaker leakage between training \mbox{and test sets} \\
\pIIrowrule
\textbf{LRW-1000}\par 2018.10 \cite{r110}\label{pairmap-en-17-9-1} & \pIICircled{1} Retains the observed class imbalance, mixed HD and SD channels and variation in speaking rate. Samples range from 0.01 to 2.25 s & \pIICircled{1} English LRW is forcibly balanced with fixed durations, unlike real distributions \\
\pIIPairDivider{0.15}{pairmap-en-17-9-1}{pairmap-en-17-9-2}
\pIICarry{pairmap-en-17-9-1}{pairmap-en-17-9-2}{\textbf{LRW-1000}}{(continued)} & \pIICircled{2} Recorded from IPTV streams of 51 programs on 26 TV stations, automatically detecting time discontinuities and truncating abnormal streams & \pIICircled{2} Frozen or dropped frames can break a face track while speech continues \\
\pIIPairDivider{0.15}{pairmap-en-17-9-2}{pairmap-en-17-9-3}
\pIICarry{pairmap-en-17-9-2}{pairmap-en-17-9-3}{\textbf{LRW-1000}}{(continued)} & \pIICircled{3} Three frames sampled per shot. Shots without a face larger than 20×20 in all three are removed & \pIICircled{3} Screening sampled frames removes shots without a sufficiently large detectable face. \\
\pIIPairDivider{0.15}{pairmap-en-17-9-3}{pairmap-en-17-9-4}
\pIICarry{pairmap-en-17-9-3}{pairmap-en-17-9-4}{\textbf{LRW-1000}}{(continued)} & \pIICircled{4} ASR pre-screens clips. Annotators mark speaker position, gender and speech boundaries and transcribe the words. A further iFlytek ASR pass checks the labels & \pIICircled{4} Chinese TV programs generally lack \mbox{verbatim synchronized captions} \\
\pIIPairDivider{0.15}{pairmap-en-17-9-4}{pairmap-en-17-9-5}
\pIICarry{pairmap-en-17-9-4}{pairmap-en-17-9-5}{\textbf{LRW-1000}}{(continued)} & \pIICircled{5} Manual positions lock the target face, tracked by KCF and verified by a CNN detector every 15 frames & \pIICircled{5}\pIICircled{9} Locating the target speaker in multi-\allowbreak{}person frames and speaker overfitting \\
\pIIPairDivider{0.15}{pairmap-en-17-9-5}{pairmap-en-17-9-6}
\pIICarry{pairmap-en-17-9-5}{pairmap-en-17-9-6}{\textbf{LRW-1000}}{(continued)} & \pIICircled{6} SyncNet searches offsets within ±15 frames, averaged for each video. Offsets beyond ±7 frames or \mbox{inconsistent ones are shifted manually} & \pIICircled{6} AV desynchronization in TV broadcasting of up to 1 s \\
\pIIPairDivider{0.15}{pairmap-en-17-9-6}{pairmap-en-17-9-7}
\pIICarry{pairmap-en-17-9-6}{pairmap-en-17-9-7}{\textbf{LRW-1000}}{(continued)} & \pIICircled{7} Rotation alignment by the eye line, adaptive square crops from mouth-\allowbreak{}corner span and nose-mouth distance, smoothed with Savitzky-\allowbreak{}Golay filtering\par \pIIInsideMethod{}\pIICircled{8} Trains a binary CNN on lip crops with random offsets as negatives. Iterative fine-tuning precedes manual review of \mbox{the flagged crops} & \pIICircled{7}\pIICircled{8} Landmark failures under large poses and low quality crop non-mouth regions \\
\pIIMethodRow{0.15}{0.5}{pairmap-en-17-9-7}{pairmap-en-17-9-9}\pIICarry{pairmap-en-17-9-7}{pairmap-en-17-9-9}{\textbf{LRW-1000}}{(continued)} & \pIICircled{9} 8:1:1 split by program &  \\
\pIIrowrule
\textbf{AVA-\allowbreak{}Active\allowbreak{}Speaker}\par 2019.01 \cite{r121}\label{pairmap-en-17-10-1} & \pIICircled{1} Reuses 262 multinational, multilingual films from different eras in AVA v2.2, uniformly taking minutes 15-30 & \pIICircled{1} Uses film scenes to test which visible \mbox{person is speaking} \\
\pIIPairDivider{0.15}{pairmap-en-17-10-1}{pairmap-en-17-10-2}
\pIICarry{pairmap-en-17-10-1}{pairmap-en-17-10-2}{\textbf{AVA-\allowbreak{}Active\allowbreak{}Speaker}}{(continued)} & \pIICircled{2} Face tracks are generated automatically, broken at shot changes or when people leave the frame, removing small \mbox{or low-\allowbreak{}confidence boxes} & \pIICircled{2} Shot and track boundaries define the intervals to which frame-level speaking labels can be attached. \\
\pIIPairDivider{0.15}{pairmap-en-17-10-2}{pairmap-en-17-10-3}
\pIICarry{pairmap-en-17-10-2}{pairmap-en-17-10-3}{\textbf{AVA-\allowbreak{}Active\allowbreak{}Speaker}}{(continued)} & \pIICircled{3} Instead of SyncNet filtering, ``who is speaking'' itself becomes the target of dense frame-level manual annotation & \pIICircled{3}\pIICircled{4} Narration, voice-overs, and simultaneous talk in films mean that voice plus face does not imply speaking, forcing models to fuse lip motion and acoustics \\
\pIIPairDivider{0.15}{pairmap-en-17-10-3}{pairmap-en-17-10-4}
\pIICarry{pairmap-en-17-10-3}{pairmap-en-17-10-4}{\textbf{AVA-\allowbreak{}Active\allowbreak{}Speaker}}{(continued)} & \pIICircled{4} Distinguishes SPEAKING\_\allowbreak{}AUDIBLE, SPEAKING\_NOT\_\allowbreak{}AUDIBLE and NOT\_\allowbreak{}SPEAKING & \pIICircled{4} Separates a face that moves its lips from a person who is producing speech \\
\pIIPairDivider{0.15}{pairmap-en-17-10-4}{pairmap-en-17-10-5}
\pIICarry{pairmap-en-17-10-4}{pairmap-en-17-10-5}{\textbf{AVA-\allowbreak{}Active\allowbreak{}Speaker}}{(continued)} & \pIICircled{5} Multiple annotators label independently. Boundary frames resolved by majority vote or expert arbitration, with gold samples to monitor quality & \pIICircled{5} Independent annotations reveal disagreements. Voting or expert review \mbox{resolves disputed boundaries} \\
\pIIPairDivider{0.15}{pairmap-en-17-10-5}{pairmap-en-17-10-6}
\pIICarry{pairmap-en-17-10-5}{pairmap-en-17-10-6}{\textbf{AVA-\allowbreak{}Active\allowbreak{}Speaker}}{(continued)} & \pIICircled{6} Split by film & \pIICircled{6} Film-level splits separate source scenes. An actor can appear in more than one film. \\
\pIIrowrule
\textbf{CMLR}\par 2019.08 \cite{r111}\label{pairmap-en-17-11-1} & \pIICircled{1} Selects 11 recurring anchors by face recognition in CCTV News Broadcast recordings from 2009.06 to 2018.06 & \pIICircled{1}\pIICircled{4}\pIICircled{7} Supplies complete Mandarin sentences rather than \mbox{isolated words for lip reading} \\
\pIIPairDivider{0.15}{pairmap-en-17-11-1}{pairmap-en-17-11-2}
\pIICarry{pairmap-en-17-11-1}{pairmap-en-17-11-2}{\textbf{CMLR}}{(continued)} & \pIICircled{2} Dlib HOG detection with frame skipping to speed \mbox{up long videos} & \pIICircled{2} Skipping frames reduces the number of face-detection passes over long broadcasts. \\
\pIIPairDivider{0.15}{pairmap-en-17-11-2}{pairmap-en-17-11-3}
\pIICarry{pairmap-en-17-11-2}{pairmap-en-17-11-3}{\textbf{CMLR}}{(continued)} & \pIICircled{3} The original videos have no soft subtitles. FFmpeg extracts the audio, and iFlytek ASR supplies text \mbox{with character and word times} & \pIICircled{3} Videos have no embedded subtitles \\
\pIIMethodRow{0.15}{0.5}{pairmap-en-17-11-3}{pairmap-en-17-11-4}\pIICarry{pairmap-en-17-11-3}{pairmap-en-17-11-4}{\textbf{CMLR}}{(continued)} & \pIICircled{4} Text cleaning removes English letters, Arabic numerals, and rare punctuation. Sentences have at most 29 characters &  \\
\pIIPairDivider{0.15}{pairmap-en-17-11-4}{pairmap-en-17-11-5}
\pIICarry{pairmap-en-17-11-4}{pairmap-en-17-11-5}{\textbf{CMLR}}{(continued)} & \pIICircled{5} Adds a buffer at each boundary and refines the first and last frame estimated by ASR & \pIICircled{5} ASR timestamp drift truncates mouth \mbox{onset and offset} \\
\pIIPairDivider{0.15}{pairmap-en-17-11-5}{pairmap-en-17-11-6}
\pIICarry{pairmap-en-17-11-5}{pairmap-en-17-11-6}{\textbf{CMLR}}{(continued)} & \pIICircled{6} Experiments showed FFmpeg cutting of short clips blurs keyframes and slightly shifts AV, so OpenCV exports frames one by one & \pIICircled{6} A cut at the wrong frame blurs the mouth or removes the beginning or end of a word \\
\pIIPairDivider{0.15}{pairmap-en-17-11-6}{pairmap-en-17-11-7}
\pIICarry{pairmap-en-17-11-6}{pairmap-en-17-11-7}{\textbf{CMLR}}{(continued)} & \pIICircled{7} Word-level alignment boundaries are kept in sentence-\allowbreak{}level samples, split 7:1:2 & \pIICircled{7} Sentence context helps distinguish Mandarin words with similar \mbox{lip movements but different tones} \\
\pIIrowrule
\textbf{HDTF}\par 2021.06 \cite{r113}\label{pairmap-en-17-12-1} & \pIICircled{1} Collects only YouTube HD videos at 720p or 1080p released in the previous two years & \pIICircled{1} Internet video supplies natural variation at a higher resolution than \mbox{earlier web video} \\
\pIIPairDivider{0.15}{pairmap-en-17-12-1}{pairmap-en-17-12-2}
\pIICarry{pairmap-en-17-12-1}{pairmap-en-17-12-2}{\textbf{HDTF}}{(continued)} & \pIICircled{2} Manual timestamps of valid speaking intervals cut \mbox{clean single-\allowbreak{}speaker clips} & \pIICircled{2} Manual intervals identify when one visible person is speaking \\
\pIIPairDivider{0.15}{pairmap-en-17-12-2}{pairmap-en-17-12-3}
\pIICarry{pairmap-en-17-12-2}{pairmap-en-17-12-3}{\textbf{HDTF}}{(continued)} & \pIICircled{3} A single box spans the face's motion range. Its position and scale stay fixed within the video & \pIICircled{3} A fixed crop prevents the background from jumping as the face moves \\
\pIIPairDivider{0.15}{pairmap-en-17-12-3}{pairmap-en-17-12-4}
\pIICarry{pairmap-en-17-12-3}{pairmap-en-17-12-4}{\textbf{HDTF}}{(continued)} & \pIICircled{4} Uniform resampling to 512×512 & \pIICircled{4} Every clip has \mbox{the same resolution} \\
\pIIPairDivider{0.15}{pairmap-en-17-12-4}{pairmap-en-17-12-5}
\pIICarry{pairmap-en-17-12-4}{pairmap-en-17-12-5}{\textbf{HDTF}}{(continued)} & \pIICircled{5} A bilinear 3DMM performs monocular reconstruction, disentangling identity/\allowbreak{}shape from dynamic parameters such as expression, mouth shape, and head pose & \pIICircled{5} The model separates motion and expression from the identity and shape of the face \\
\pIIPairDivider{0.15}{pairmap-en-17-12-5}{pairmap-en-17-12-6}
\pIICarry{pairmap-en-17-12-5}{pairmap-en-17-12-6}{\textbf{HDTF}}{(continued)} & \pIICircled{6} Releases scripts and metadata rather than the video: source URL, resolution, timestamps and crop parameters & \pIICircled{6} Sharing URLs and crop settings avoids distributing copies of the source video \\
\pIIrowrule
\textbf{CN-CVS}\par 2023.06 \cite{r112}\label{pairmap-en-17-13-1} & \pIICircled{1} News records 28 speakers from a fixed frontal view under controlled conditions. Speech covers 2,529 mostly non-\allowbreak{}professional speakers in naturally varying views & \pIICircled{1}\pIICircled{7} Pairs continuous Mandarin lip motion with speech over a larger vocabulary \\
\pIIPairDivider{0.15}{pairmap-en-17-13-1}{pairmap-en-17-13-2}
\pIICarry{pairmap-en-17-13-1}{pairmap-en-17-13-2}{\textbf{CN-CVS}}{(continued)} & \pIICircled{2} Crawler search plus manual screening, assigning a globally unique ID to different videos of the same speaker & \pIICircled{2}\pIICircled{7} Cross-video identities support speaker linking. Transcripts extend the data to lip reading and AVSR \\
\pIIPairDivider{0.15}{pairmap-en-17-13-2}{pairmap-en-17-13-3}
\pIICarry{pairmap-en-17-13-2}{pairmap-en-17-13-3}{\textbf{CN-CVS}}{(continued)} & \pIICircled{3} The News branch keeps only studio anchor shots, discarding field interviews & \pIICircled{1}\pIICircled{3} News and speech subsets differ in both \mbox{recording conditions and speaker coverage} \\
\pIIPairDivider{0.15}{pairmap-en-17-13-3}{pairmap-en-17-13-4}
\pIICarry{pairmap-en-17-13-3}{pairmap-en-17-13-4}{\textbf{CN-CVS}}{(continued)} & \pIICircled{4} Sharp changes in face-box size across frames of a clip are treated as missed shot changes and removed\par \pIIInsideMethod{}\pIICircled{5} pydub silence detection cuts sentences, with tighter thresholds for the faster News branch & \pIICircled{4}\pIICircled{5} Scene alternation and fast speech in news programs cause missed cuts \\
\pIIPairDivider{0.15}{pairmap-en-17-13-4}{pairmap-en-17-13-6}
\pIICarry{pairmap-en-17-13-4}{pairmap-en-17-13-6}{\textbf{CN-CVS}}{(continued)} & \pIICircled{6} Savitzky-\allowbreak{}Golay smoothing of face-center tracks, with the maximum width and height in the clip as a \mbox{fixed crop window} & \pIICircled{6} Detection jitter causes frame shaking \\
\pIIMethodRow{0.15}{0.5}{pairmap-en-17-13-6}{pairmap-en-17-13-7}\pIICarry{pairmap-en-17-13-6}{pairmap-en-17-13-7}{\textbf{CN-CVS}}{(continued)} & \pIICircled{7} Manual final check of occluded samples. The first version has no text because it targets visual-to-speech synthesis, and ``ASR + manual proofreading'' transcripts were added for CNVSRC 2023. Collection tools are open-\allowbreak{}sourced &  \\
\pIIrowrule
\textbf{VoxBlink2}\par 2024.07 \cite{r79}\label{pairmap-en-17-14-1} & \pIICircled{1} No celebrity face database: ordinary creators are searched with keywords in 18 languages, using channel avatars containing a single face as identity anchors & \pIICircled{1} Celebrity datasets are limited in scale, population, and language \\
\pIIPairDivider{0.15}{pairmap-en-17-14-1}{pairmap-en-17-14-2}
\pIICarry{pairmap-en-17-14-1}{pairmap-en-17-14-2}{\textbf{VoxBlink2}}{(continued)} & \pIICircled{2} Only the first minute of each video is taken & \pIICircled{2} Balances processing efficiency with the probability that the speaker appears \\
\pIIPairDivider{0.15}{pairmap-en-17-14-2}{pairmap-en-17-14-3}
\pIICarry{pairmap-en-17-14-2}{pairmap-en-17-14-3}{\textbf{VoxBlink2}}{(continued)} & \pIICircled{3} A new bypass ``in-set face classifier'': low-rate frame sampling \ensuremath{\rightarrow} face-\allowbreak{}embedding similarity between avatar and frames \ensuremath{\rightarrow} weighted sampling of up to 10 faces per person \ensuremath{\rightarrow} training a ResNet + ArcFace in-set multi-class classifier from scratch, turning 1:1 cross-\allowbreak{}domain verification \mbox{into closed-set recognition} & \pIICircled{3} Domain shift between avatars and video frames from beautification, lighting, angle, and age causes errors. Label accuracy rises from 72\% in VoxBlink to 92\% \\
\pIIPairDivider{0.15}{pairmap-en-17-14-3}{pairmap-en-17-14-4}
\pIICarry{pairmap-en-17-14-3}{pairmap-en-17-14-4}{\textbf{VoxBlink2}}{(continued)} & \pIICircled{4} Main pipeline: high-rate MobileNet detection + IoU tracking, removing multi-face frames \ensuremath{\rightarrow} in-set classifier confirms identity per frame \ensuremath{\rightarrow} Seq2Seq active speaker detection locates speech intervals \ensuremath{\rightarrow} overlapped \mbox{speech detection removes simultaneous talk} & \pIICircled{4} Removes voice-overs and overlapped speech to improve purity \\
\pIIPairDivider{0.15}{pairmap-en-17-14-4}{pairmap-en-17-14-5}
\pIICarry{pairmap-en-17-14-4}{pairmap-en-17-14-5}{\textbf{VoxBlink2}}{(continued)} & \pIICircled{5} Whisper-\allowbreak{}medium generates transcripts and metadata. Only metadata and download scripts are released, plus the OSSI open-set identification benchmark & \pIICircled{5} Supports open-set speaker identification evaluation at the scale of tens of thousands \\
\pIIrowrule
\textbf{VANS}\par 2025.04 \cite{r117}\label{pairmap-en-17-15-1} & \pIICircled{1} No talking faces are collected: AudioSet environmental noise videos are paired one-to-one with People's \mbox{Speech clean speech} & \pIICircled{1}\pIICircled{6} Reuses existing recordings to increase scale at low cost \\
\pIIPairDivider{0.15}{pairmap-en-17-15-1}{pairmap-en-17-15-2}
\pIICarry{pairmap-en-17-15-1}{pairmap-en-17-15-2}{\textbf{VANS}}{(continued)} & \pIICircled{2} \textbf{AudioSet filtering}: removes clips labeled speech/\allowbreak{}human voice, keeps only single-\allowbreak{}noise-\allowbreak{}label clips with at least 750 samples per class, yielding 44 classes & \pIICircled{2} Avoids ambiguous visual-source correspondence from mixed noises \\
\pIIPairDivider{0.15}{pairmap-en-17-15-2}{pairmap-en-17-15-3}
\pIICarry{pairmap-en-17-15-2}{pairmap-en-17-15-3}{\textbf{VANS}}{(continued)} & \pIICircled{3} NVIDIA NeMo forced alignment cuts speech and text synchronously into 10-s segments at \mbox{word boundaries, avoiding truncated words} & \pIICircled{3} Cutting at word boundaries keeps the waveform and transcript together \\
\pIIPairDivider{0.15}{pairmap-en-17-15-3}{pairmap-en-17-15-4}
\pIICarry{pairmap-en-17-15-3}{pairmap-en-17-15-4}{\textbf{VANS}}{(continued)} & \pIICircled{4} \textbf{SNR mixing}: samples training SNR uniformly from [-5, +5] dB. Fixed test conditions include 10 dB and 0 dB & \pIICircled{4} Fixed test SNRs allow comparison at specified noise levels. Training mixtures use randomly sampled SNRs \\
\pIIPairDivider{0.15}{pairmap-en-17-15-4}{pairmap-en-17-15-5}
\pIICarry{pairmap-en-17-15-4}{pairmap-en-17-15-5}{\textbf{VANS}}{(continued)} & \pIICircled{5} Pairs silent video with noisy speech, clean speech and an augmented transcript. The final word of the transcript is the noise label for joint CTC training & \pIICircled{1}\pIICircled{5} Traditional AVSR depends heavily on lip visibility and fails when speakers face away \mbox{or are off-screen}. Lets models use environmental visual cues such as cars, water, and fireworks to \mbox{filter background noise} \\
\pIIPairDivider{0.15}{pairmap-en-17-15-5}{pairmap-en-17-15-6}
\pIICarry{pairmap-en-17-15-5}{pairmap-en-17-15-6}{\textbf{VANS}}{(continued)} & \pIICircled{6} Stratified sampling keeps the 44 classes even across subsets. The pipeline scales beyond 4,000 h & \pIICircled{6} Limits the influence of the most frequent AudioSet noise classes \\
\pIIrowrule
\textbf{UniTalk-ASD}\par 2025.05 \cite{r115}\label{pairmap-en-17-16-1} & \pIICircled{1} GPT-4 proposes queries for multi-\allowbreak{}person talk shows, press conferences and classroom discussions. Reviewers check the queries before translation, with an emphasis on Chinese, Korean and Japanese & \pIICircled{1} AVA relies on old films with dubbing misalignment and narrow scenes. 99\% of samples have fewer than 2 people, and languages concentrate on Indo-\allowbreak{}European \\
\pIIPairDivider{0.15}{pairmap-en-17-16-1}{pairmap-en-17-16-2}
\pIICarry{pairmap-en-17-16-1}{pairmap-en-17-16-2}{\textbf{UniTalk-ASD}}{(continued)} & \pIICircled{2} Automatic and manual filtering removes videos with short side below 480 px, heavy occlusion, or poor acoustics. After IRB review, only cropped face tracks, \mbox{audio, and labels are distributed} & \pIICircled{2} Screening excludes unusable footage. The release omits the original full scenes \\
\pIIPairDivider{0.15}{pairmap-en-17-16-2}{pairmap-en-17-16-3}
\pIICarry{pairmap-en-17-16-2}{pairmap-en-17-16-3}{\textbf{UniTalk-ASD}}{(continued)} & \pIICircled{3} S3FD detection + greedy tracking by IoU/visual similarity. Gaussian smoothing, linear interpolation for gaps under 0.2 s, keeping only tracks of at least 1 s & \pIICircled{3} Minimum track length and gap handling exclude short or broken face tracks \\
\pIIPairDivider{0.15}{pairmap-en-17-16-3}{pairmap-en-17-16-4}
\pIICarry{pairmap-en-17-16-3}{pairmap-en-17-16-4}{\textbf{UniTalk-ASD}}{(continued)} & \pIICircled{4} Two-stage multi-round cross annotation: high-recall independent initial labels, then verification by \mbox{another group, with majority consensus}\par \pIIInsideMethod{}\pIICircled{5} Refined definition of phonation: singing, fillers, and short responses count as speaking. Laughter, coughing, humming, silent lip-syncing, and voice-overs do not & \pIICircled{4}\pIICircled{5} Hard to keep both recall and precision in crowded and noisy scenes \\
\pIIPairDivider{0.15}{pairmap-en-17-16-4}{pairmap-en-17-16-6}
\pIICarry{pairmap-en-17-16-4}{pairmap-en-17-16-6}{\textbf{UniTalk-ASD}}{(continued)} & \pIICircled{6} Defines four diagnostic subsets for low-\allowbreak{}resource languages, crowds, noise and combined difficulty. The crowd criterion uses a threshold of 2 faces per frame. The noise criterion uses background RMS of 0.03 after Silero \mbox{VAD removes speech} & \pIICircled{6} Cannot pinpoint which difficulty factor causes model failure. The diagnostic subsets distinguish language coverage, crowding and noise. Their definition \mbox{is not a compliance assessment} \\
\pIIPairDivider{0.15}{pairmap-en-17-16-6}{pairmap-en-17-16-7}
\pIICarry{pairmap-en-17-16-6}{pairmap-en-17-16-7}{\textbf{UniTalk-ASD}}{(continued)} & \pIICircled{7} Video-level leak-free splits, 25 fps video and 100 fps mel spectrograms aligned 4:1 & \pIICircled{7} Whole-video splits isolate source videos, and the stated frame rates define the audio-to-video time grid. \\
\pIIrowrule
\textbf{Cocktail-\allowbreak{}Party AVSR}\par 2025.06 \cite{r116}\label{pairmap-en-17-17-1} & \pIICircled{1} Real test set AVCocktail: several groups of 2-5 people talk in parallel around a table. A central 360° panoramic camera records synchronized single-\allowbreak{}channel audio. 224×224 face videos are cropped per speaker. Fine manual segmentation and transcription keep 53.7\% silent segments & \pIICircled{1} No real cocktail-\allowbreak{}party benchmark for single-\allowbreak{}device, single-\allowbreak{}channel settings \\
\pIIPairDivider{0.15}{pairmap-en-17-17-1}{pairmap-en-17-17-2}
\pIICarry{pairmap-en-17-17-1}{pairmap-en-17-17-2}{\textbf{Cocktail-\allowbreak{}Party AVSR}}{(continued)} & \pIICircled{2} AVYT selects 1,526 h from 6,533 h of YouTube video. Active-speaker detection assigns 1,449 h to Talking-Face and 77 h to Silent-Face. The latter uses <unk> as its label & \pIICircled{2}\pIICircled{4} Existing training sets are almost entirely continuous speaking segments without overlapping dialogue or silent faces, causing hallucination in real noisy environments. Prevents models from guessing words from frame-\allowbreak{}boundary jumps and forces silence when \mbox{the target's mouth is closed} \\
\pIIPairDivider{0.15}{pairmap-en-17-17-2}{pairmap-en-17-17-3}
\pIICarry{pairmap-en-17-17-2}{pairmap-en-17-17-3}{\textbf{Cocktail-\allowbreak{}Party AVSR}}{(continued)} & \pIICircled{3} Calibrates audio-video sync only for Talking-\allowbreak{}Face. Whisper-\allowbreak{}large supplies pseudo-\allowbreak{}labels. The same recognizer retranscribes VoxCeleb2, retaining \mbox{only English recordings} & \pIICircled{3} Only speaking tracks receive synchrony correction. ASR transcripts \mbox{are pseudo-labels, not human references} \\
\pIIPairDivider{0.15}{pairmap-en-17-17-3}{pairmap-en-17-17-4}
\pIICarry{pairmap-en-17-17-3}{pairmap-en-17-17-4}{\textbf{Cocktail-\allowbreak{}Party AVSR}}{(continued)} & \pIICircled{4} Dynamic synthesis during training: dialogue concatenation, randomly shuffled silent segments, up to 2 interfering speakers (SNR \ensuremath{-}5/0/5/10 dB), and 96×96 mouth ROIs with flipping, cropping, and synchronized \mbox{AV time masking} & \pIICircled{4} Simulates acoustic masking in group talk, forcing reliance on lip vision to lock onto \mbox{the target speaker} \\
\pIIrowrule
\textbf{Speaker\allowbreak{}Vid-\allowbreak{}5M}\par 2025.07 \cite{r114}\label{pairmap-en-17-18-1} & \pIICircled{1} Collects two-person interviews, debates and variety shows with full-body, half-body and head framing. The 153K videos span 64,386 h, with 93\% at 1080p or higher & \pIICircled{1}\pIICircled{7} Dyadic interactive avatar generation \mbox{lacked large-scale data} \\
\pIIPairDivider{0.15}{pairmap-en-17-18-1}{pairmap-en-17-18-2}
\pIICarry{pairmap-en-17-18-1}{pairmap-en-17-18-2}{\textbf{Speaker\allowbreak{}Vid-\allowbreak{}5M}}{(continued)} & \pIICircled{2} Before scene cutting, 3D-Speaker diarizes the full audio and selects the two main speakers\par \pIIInsideMethod{}\pIICircled{3} YOLO human detection and tracking performs temporal and spatial re-cropping, correcting SceneDetect boundaries & \pIICircled{2}\pIICircled{3}\pIICircled{4} When two people are visible, an incorrect scene \mbox{boundary can misassign the speaker} \\
\pIIPairDivider{0.15}{pairmap-en-17-18-2}{pairmap-en-17-18-4}
\pIICarry{pairmap-en-17-18-2}{pairmap-en-17-18-4}{\textbf{Speaker\allowbreak{}Vid-\allowbreak{}5M}}{(continued)} & \pIICircled{4} Intersects visual and audio segments in time, with two people on screen, the speaker ID goes to the box with the highest SyncNet confidence. ArcFace detects and corrects identity outliers across clips & \pIICircled{4} Identity inconsistency across clips of \mbox{the same video} \\
\pIIPairDivider{0.15}{pairmap-en-17-18-4}{pairmap-en-17-18-5}
\pIICarry{pairmap-en-17-18-4}{pairmap-en-17-18-5}{\textbf{Speaker\allowbreak{}Vid-\allowbreak{}5M}}{(continued)} & \pIICircled{5} \textbf{Multimodal auto-labeling}: Qwen2.5-VL writes JSON descriptions and scores movement with role-specific prompts. Qwen-3 summarizes topics. Whisper transcribes speech, SyncNet scores synchrony, and periods without the target speaker are muted. DWpose tracks skeletons, and Laplacian variance estimates face and hand blur & \pIICircled{5} Motion blur and movement amplitude can condition video generation \\
\pIIPairDivider{0.15}{pairmap-en-17-18-5}{pairmap-en-17-18-6}
\pIICarry{pairmap-en-17-18-5}{pairmap-en-17-18-6}{\textbf{Speaker\allowbreak{}Vid-\allowbreak{}5M}}{(continued)} & \pIICircled{6} \textbf{Dual-modality quality filtering}: checks brightness, DOVER scores, bitrate, sharpness and local blur. Speech checks include Whisper confidence, no-speech probability, compression ratio and language agreement & \pIICircled{6} Flags different defects in \mbox{the video and speech} \\
\pIIPairDivider{0.15}{pairmap-en-17-18-6}{pairmap-en-17-18-7}
\pIICarry{pairmap-en-17-18-6}{pairmap-en-17-18-7}{\textbf{Speaker\allowbreak{}Vid-\allowbreak{}5M}}{(continued)} & \pIICircled{7} Organizes examples into single, dialogue, listening and multi-turn branches. The release distinguishes a curated 571K subset from a larger 7,375-h subset and supplies VidChat\allowbreak{}Bench for evaluation & \pIICircled{7} Adds listening-\allowbreak{}feedback and multi-turn continuous dialogue data \\
\pIIrowrule
\textbf{VSRo-200}\par 2026.07 \cite{r109}\label{pairmap-en-17-19-1} & \pIICircled{1} Sources are long Romanian podcast videos. Only single-\allowbreak{}guest episodes are chosen, and each guest appears in only one video in the whole dataset & \pIICircled{1} Low-\allowbreak{}resource languages lack continuous sentence-\allowbreak{}level lip-reading data. A guest who appears in several episodes can otherwise recur across splits \\
\pIIPairDivider{0.15}{pairmap-en-17-19-1}{pairmap-en-17-19-2}
\pIICarry{pairmap-en-17-19-1}{pairmap-en-17-19-2}{\textbf{VSRo-200}}{(continued)} & \pIICircled{2} PyScene\allowbreak{}Detect cuts shots. InsightFace on the middle frame removes shots with multiple or no faces & \pIICircled{2} Shot and face-count checks retain views with one identifiable face \\
\pIIPairDivider{0.15}{pairmap-en-17-19-2}{pairmap-en-17-19-3}
\pIICarry{pairmap-en-17-19-2}{pairmap-en-17-19-3}{\textbf{VSRo-200}}{(continued)} & \pIICircled{3} A host face feature bank is prebuilt. Shots with cosine similarity above 0.5 are removed\par \pIIInsideMethod{}\pIICircled{4} pyannote diarization identifies the guest as the longest cumulative speaker, keeps only the guest's speaking intervals, and cuts 3-30-s segments & \pIICircled{3}\pIICircled{4} Even when only the guest is on screen, the host's voice may leak into the audio \\
\pIIPairDivider{0.15}{pairmap-en-17-19-3}{pairmap-en-17-19-5}
\pIICarry{pairmap-en-17-19-3}{pairmap-en-17-19-5}{\textbf{VSRo-200}}{(continued)} & \pIICircled{5} S3FD tracking removes segments with faces below 96×96. SyncNet offsets beyond ±10 frames are discarded. Unified 224×224, 25 fps video and 16 kHz audio & \pIICircled{5} Size and offset checks reject unusable mouth tracks before clips are put on a common audio-video grid. \\
\pIIPairDivider{0.15}{pairmap-en-17-19-5}{pairmap-en-17-19-6}
\pIICarry{pairmap-en-17-19-5}{pairmap-en-17-19-6}{\textbf{VSRo-200}}{(continued)} & \pIICircled{6} Dual-track labels: Whisper-\allowbreak{}large fine-tuned on Romanian pseudo-\allowbreak{}labels all 200 h, plus a 100-h manually transcribed subset from the same distribution & \pIICircled{6} Compares the scaling effect of pseudo-\allowbreak{}labels with the quality of human supervision under the same distribution \\
\pIIPairDivider{0.15}{pairmap-en-17-19-6}{pairmap-en-17-19-7}
\pIICarry{pairmap-en-17-19-6}{pairmap-en-17-19-7}{\textbf{VSRo-200}}{(continued)} & \pIICircled{7} Test Seen / Test Unseen plus four OOD test sets: vlogs, specialized domains, heavy noise, and black-\allowbreak{}and-\allowbreak{}white archives from the 1950s-1970s. Only metadata \mbox{and preprocessing code are released} & \pIICircled{7} Evaluates generalization and robustness across speakers, informal speech, rare words, noise, and old footage \\
\pIIendguard
\end{longtable}\endgroup

\pIIsummary{\textbf{Summary.} Higher resolution helps recover visual detail but does not resolve an off-screen voice. Releases that supply video IDs and scripts avoid copying the original footage. Users still need access to the source and permission to use it.}

\FloatBarrier
\subsection{Scene Sound and Spatial Audio Data}\label{sec:2.2}

\FloatBarrier
\subsubsection{Semantic, temporal, and spatial correspondence}\label{sec:2.2.1}

\textbf{Semantic correspondence} asks whether the sound-producing object or event is visible. \textbf{Temporal synchronization} asks whether the sound starts and stops with the corresponding action. \textbf{Spatial correspondence} asks whether the source direction, distance or room response agrees with binaural or multichannel measurements. A visible instrument can satisfy the first condition even when its sound comes from a different performance. The three conditions therefore need not hold together.

By source, these data follow three main routes:

\begin{pIIBranches}
\item \textbf{Web video mining.} Examples drawn mainly from YouTube and Flickr include AudioSet derivatives, VGGSound~\cite{r122}, AVSET-10M~\cite{r123}, and GenAV-1.5M~\cite{r124}.
\item \textbf{Controlled field recording.} Examples include TUT Sound Events~\cite{r125}, FAIR-Play~\cite{r126}, STARSS22/23, MRSAudio~\cite{r127}, and Greatest Hits~\cite{r128}.
\item \textbf{Acoustic simulation.} SoundSpaces, AcousticRooms~\cite{r129} and BinauralVGGSound~\cite{r130} synthesize the acoustic signal rather than recording it in the target environment.
\end{pIIBranches}

Annotation granularity has progressed from video-level weak labels to per-second or per-frame time boundaries, then to bounding boxes of sounding objects, direction of arrival (DOA) and distance, and room impulse responses (RIRs), and finally to natural-language descriptions and cross-modal QA covering ``sound content-sounding object-acoustic environment''. Scale varies widely, from a localization test set of only 250 image-audio pairs to tens of millions of audio-visual clips (AVSET-10M, VAST-27M~\cite{r131}) and 17.6 million simulated RIRs (SoundSpaces 1.0~\cite{r132}).

Compare Section 1.3: AudioSet and FSD50K tags can establish which sounds are present. Strongly labeled DESED events establish when they occur. Clotho and AudioCaps describe scenes in natural language. None of these annotations directly gives the direction or distance of a source.

Synchronized audio and video provide training pairs even when labels are weak or absent. Self-supervised correspondence and cross-modal distillation can teach models to associate a sound with a visible object or anticipate the sound an object makes. With paired examples or more detailed annotations, the targets can instead be an audio or audio-visual caption, a soundtrack generated from video, an edited or jointly generated audio-video pair, or binaural audio predicted from mono.

Binaural and multichannel recordings, motion-capture references and dense room impulse responses supply spatial evidence for source localization and detection, sound-field reconstruction and audio-visual navigation. Evaluation sets for source localization, event localization and parsing, and audio-visual question answering test different aspects of this evidence: what occurred, when it occurred and where it originated.

\FloatBarrier
\subsubsection{AudioSet, VGGSound and spatial acoustics}\label{sec:2.2.2}

\begingroup\surveyTableType
\setlength{\tabcolsep}{3.4pt}\setlength{\pIIAvailable}{\dimexpr\linewidth-6\tabcolsep\relax}
\setlength{\emergencystretch}{2em}\renewcommand{\arraystretch}{1.10}
\begin{longtable}{@{}>{\RaggedRight\arraybackslash}p{0.26004\pIIAvailable}>{\RaggedRight\arraybackslash}p{0.23996\pIIAvailable}>{\RaggedRight\arraybackslash}p{0.26004\pIIAvailable}>{\RaggedRight\arraybackslash}p{0.23996\pIIAvailable}@{}}
\pIIcaption{4}{Table 18.}{Scene sound and spatial audio: sources and scale}\\[3pt]
\toprule\rowcolor{surveytablehead}
{\bfseries \textbf{Dataset / date}} & {\bfseries \textbf{Task / labels}} & {\bfseries \textbf{Scale}} & {\bfseries \textbf{Acquisition}} \\
\midrule\endfirsthead
\pIIcaption{4}{Table 18.}{Scene sound and spatial audio: sources and scale (continued)}\\[2pt]
\toprule\rowcolor{surveytablehead}
{\bfseries \textbf{Dataset / date}} & {\bfseries \textbf{Task / labels}} & {\bfseries \textbf{Scale}} & {\bfseries \textbf{Acquisition}} \\
\midrule\endhead
\endfoot\bottomrule\endlastfoot
\textbf{Greatest Hits}\par 2015.12 \cite{r128} & Physical interaction sounds with material/\allowbreak{}action labels & NR & Field recordings of drumstick strikes and scratching \\
\pIIrowrule
\textbf{TUT Sound Events}\par 2017.03 \cite{r125} & Open-vocabulary sound events with time labels & 18 classes in 2016 \mbox{and 6 in 2017} & Binaural field recording \\
\pIIrowrule
\textbf{AVE}\par 2018.03 \cite{r133} & AV event localization & 28 classes, 4,143 videos & AudioSet subset \\
\pIIrowrule
\textbf{MUSIC / MUSIC-21}\par 2018.04 \cite{r134} & Locate instruments and separate their sounds & 11 classes in the original release and 21 in MUSIC-21 & YouTube performances recorded with one camera \\
\pIIrowrule
\textbf{Flickr-\allowbreak{}Sound\allowbreak{}Net}\par 2018.06 \cite{r135} & Sound source localization & 10k or 144k unlabeled training pairs. Of 2,786 accepted labeled pairs, 250 were held out & Flickr videos \\
\pIIrowrule
\textbf{FAIR-Play}\par 2018.12 \cite{r126} & Mono-\allowbreak{}to-\allowbreak{}binaural & 1,871 clips, \textasciitilde{}5.2 h & Music recorded in a controlled room with a camera and binaural microphone \\
\pIIrowrule
\textbf{SoundSpaces 1.0}\par 2019.12 \cite{r132} & AV navigation & 103 scenes with 17.6 million binaural impulse responses & Acoustic simulation in Matterport3D and Replica scenes \\
\pIIrowrule
\textbf{VGGSound}\par 2020.04 \cite{r122} & AV classification & \textasciitilde{}200k 10-s clips, 309 classes & Automatically filtered YouTube search results \\
\pIIrowrule
\textbf{LLP}\par 2020.07 \cite{r136} & Parsing audible and visible events with weak labels & 11,849 videos across 25 classes, with 10,000 for training and 1,849 for validation and testing & AudioSet subset \\
\pIIrowrule
\textbf{VGG-SS}\par 2021.04 \cite{r137} & Sound source localization & New bounding boxes for VGGSound test clips & Re-\allowbreak{}annotation \mbox{of existing data} \\
\pIIrowrule
\textbf{MeshRIR}\par 2021.06 \cite{r138} & Analyze and synthesize \mbox{the sound field} & Dense RIRs on a 0.05 m grid & Measurements taken point by point by a robot \\
\pIIrowrule
\textbf{MUSIC-AVQA}\par 2022.03 \cite{r139} & AV question answering & About 9,300 videos: 7,423 real and 1,867 synthesized & Synthetic examples spliced from YouTube clips \\
\pIIrowrule
\textbf{STARSS22}\par 2022.06 \cite{r140} & Detection and localization of sound events (SELD) & Real recordings supplemented with 1,200 synthetic clips & Synchronized multi-\allowbreak{}sensor capture in real rooms \\
\pIIrowrule
\textbf{SoundSpaces 2.0}\par 2022.06 \cite{r141} & Rendering acoustics \mbox{in continuous space} & Real-time RIRs anywhere. PanoIR 10M pairs & Simulation platform \\
\pIIrowrule
\textbf{AVQA}\par 2022.10 \cite{r142} & AV question answering & 57,015 videos, 165 classes & VGGSound videos + \mbox{fully manual QA} \\
\pIIrowrule
\textbf{UnAV-100}\par 2023.03 \cite{r143} & Dense AV event localization & 10,790 videos, 100 classes & Original VGGSound URLs \\
\pIIrowrule
\textbf{VALOR-1M}\par 2023.04 \cite{r144} & AV captioning & VALOR-32K is the test set for about 1M captions & AudioSet excerpts with captions written by people \\
\pIIrowrule
\textbf{VAST-27M}\par 2023.05 \cite{r131} & Omni-modal captioning & 27M clips & HD-\allowbreak{}VILA-\allowbreak{}100M + \mbox{fused automatic captions} \\
\pIIrowrule
\textbf{STARSS23}\par 2023.06 \cite{r145} & AV SELD & Adds 360-degree recordings with distance labels & Semi-\allowbreak{}scripted performances in real rooms \\
\pIIrowrule
\textbf{Auto-ACD}\par 2023.09 \cite{r146} & Audio captioning & NR & LLM generation from AudioSet and VGGSound \\
\pIIrowrule
\textbf{AVSET-10M}\par 2024.11 \cite{r123} & Learning audio-visual correspondence and generation & \textasciitilde{}10M AV clips & AudioSet + Panda-70M \\
\pIIrowrule
\textbf{Acoustic\allowbreak{}Rooms}\par 2025.04 \cite{r129} & Estimating room acoustics and impulse responses & 10 indoor scene types \mbox{across 260 rooms} & Room acoustics simulated with Treble's hybrid method \\
\pIIrowrule
\textbf{MRSAudio}\par 2025.10 \cite{r127} & Understanding and generating spatial audio & 484 h, 161 performers & Multi-view field recording and UWB tracking \\
\pIIrowrule
\textbf{Binaural\allowbreak{}VGGSound}\par 2026.01 \cite{r130} & Generating binaural sound from visual cues & All of filtered VGGSound & Pseudo-binaural sound generated by a model \\
\pIIrowrule
\textbf{EgoAVU}\par 2026.02 \cite{r147} & Egocentric audio-\allowbreak{}visual QA across 5 task types & \textasciitilde{}3M training QA from 9K videos, 3K eval QA \mbox{from 900 videos} & Ego4D descriptions generated separately by modality and fused by an LLM \\
\pIIrowrule
\textbf{Omni\allowbreak{}Video-\allowbreak{}100K}\par 2026.06 \cite{r148} & Long-video omni-modal QA & \textasciitilde{}100k QA items & English YouTube videos \\
\pIIrowrule
\textbf{JoVA}\par 2026.07 \cite{r149} & Generating and editing audio and video jointly & NR & Multi-\allowbreak{}source videos + synthesized edit pairs \\
\pIIrowrule
\textbf{GenAV-1.5M}\par 2026.11 \cite{r124} & In-the-wild AV generation & \textasciitilde{}1.5M clips, 182 classes & YouTube retrieval followed by staged verification \\
\pIIendguard
\end{longtable}\endgroup

\pIITableNote{Table 18 dates the 2017 development release of TUT Sound Events to March 2017. The 18-class figure refers to the 2016 edition, not to the six classes in the 2017 edition.}

\begin{figure}[!htbp]
\centering
\includegraphics[width=\linewidth,height=.72\textheight,keepaspectratio]{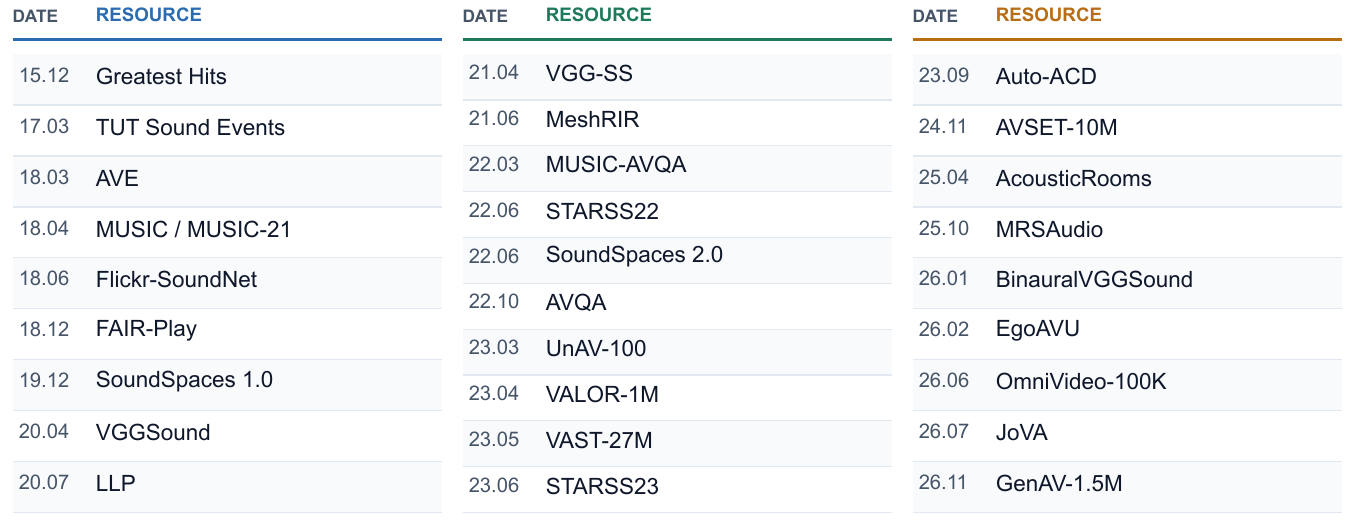}
\caption*{\textbf{Figure 26.}\enspace Scene sound and spatial audio: release chronology.}
\end{figure}

The comparison distinguishes a source recording from a class vocabulary or a shared acquisition technique. Omission of a dataset from the diagram does not establish disjoint source material.

Figure 26 lists the 28 datasets of this section by year, and Figure 27 shows only the dependencies explicitly documented in the cited sources.

AudioSet and VGGSound recur as sources of web video. For spatial audio and first-person recordings, the relevant link can instead be a room, a microphone configuration or an annotation protocol.

\pIILead{(1) The AudioSet lineage.} AudioSet is an upstream resource, not one of the 28 entries in this section. AVE~\cite{r133} labels intervals where an event is both visible and audible in selected AudioSet clips. LLP~\cite{r136} instead distinguishes audible, visible and jointly observed events, which need not coincide in time. VALOR-1M~\cite{r144} and Auto-ACD~\cite{r146} generate new audio-visual or audio captions for source videos. AVSET-10M uses AudioSet as a high-quality seed before expanding with Panda-70M.

A class vocabulary can be reused without the recordings: VGGSound borrows the AudioSet taxonomy, STARSS22~\cite{r140} consults its ontology when selecting classes, and GenAV-1.5M refers to the taxonomy as well.

\begin{figure}[!htb]
\centering
\includegraphics[width=\linewidth,height=.72\textheight,keepaspectratio]{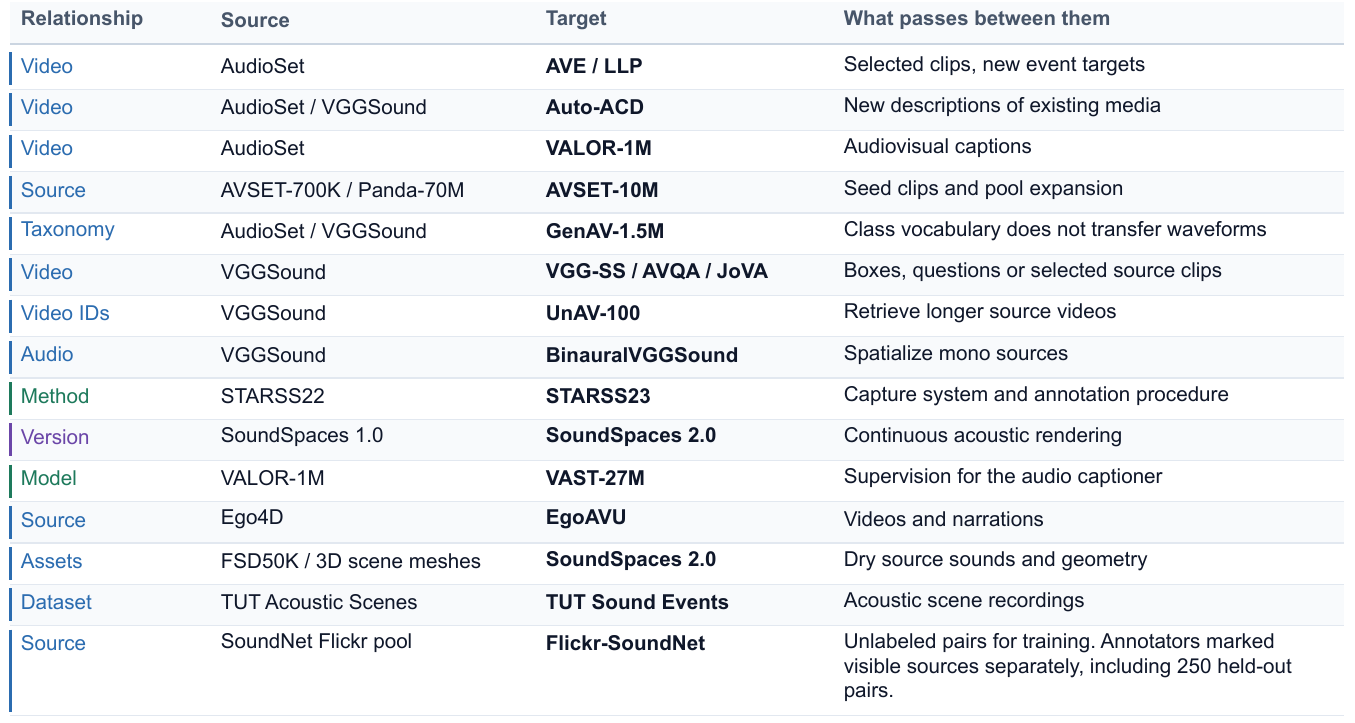}
\caption*{\textbf{Figure 27.}\enspace Scene sound and spatial audio: source and method relationships.}
\end{figure}

\pIILead{(2) The VGGSound lineage.} VGGSound, released in 2020, supplies several distinct kinds of source material. VGG-SS~\cite{r137} adds sound-source boxes to its test set. UnAV-100~\cite{r143} returns to the original URLs to recover longer, untrimmed videos. AVQA~\cite{r142} and Auto-ACD add questions or captions to its videos, whereas BinauralVGGSound transforms its mono soundtracks into binaural audio. JoVA~\cite{r149} uses VGGSound as one of its general-scene sources. GenAV-1.5M refers to its taxonomy.

\pIILead{(3) The spatial acoustics lineage.} STARSS23~\cite{r145} inherits the hardware configuration and annotation process of STARSS22 and adds 360° video and distance labels. SoundSpaces 2.0~\cite{r141} iterates on 1.0, replacing precomputation on a discrete grid with real-time rendering in continuous space. Among captioning data, VAST-27M trains its audio captioner on VALOR-1M, a typical example of human-labeled data driving automatic labeling models.

\pIILead{(4) Egocentric audio-visual understanding.} EgoAVU~\cite{r147} builds on Ego4D egocentric videos and human narrations: uni-modal MLLMs first add the visible objects and the audible sounds separately, an LLM then builds a multimodal context graph and fuses everything into audio-visual narrations, and about 3 million QA pairs are generated for 5 task types such as sound-source association, temporal reasoning, and audio-visual hallucination. It is the only dataset in this section sourced from egocentric video and designed specifically for MLLM instruction tuning, \mbox{with a fully human-verified benchmark}.

Figure 27 does not treat comparisons as evidence of reuse. VGG-SS addresses the small size and missing class labels of the Flickr-SoundNet~\cite{r135} test set. LLP relaxes the requirement that an event be simultaneously visible and audible, and UnAV-100 studies multiple events in untrimmed video instead of one short event. AVSET-10M compares its filtering with VGGSound's class-text-visual matching. In spatial audio, AcousticRooms points to the fixed-height 2D sampling planes in SoundSpaces on MP3D. None of those comparisons, by itself, shows that \mbox{recordings or labels were transferred}.

Greatest Hits, MUSIC/\allowbreak{}MUSIC-21, FAIR-Play, MeshRIR~\cite{r138}, MUSIC-AVQA~\cite{r139}, AcousticRooms, MRSAudio, and OmniVideo-100K~\cite{r148} were collected or retrieved independently.

Chronologically, datasets from 2015-2019 are mostly small controlled recordings or self-supervised weak labels. 2020-2022 shifts to per-second/\allowbreak{}per-frame strong labels and standardized benchmarks, and after 2023, LLM-driven automatic caption synthesis, cross-modal consistency filtering, and generation-oriented corpora of tens of millions of samples gradually become mainstream.

\FloatBarrier
\subsubsection{Pipeline: acquisition, consistency filtering, and multi-granular labeling}\label{sec:2.2.3}

\begin{figure}[!htbp]
\centering
\includegraphics[width=\linewidth,height=.72\textheight,keepaspectratio]{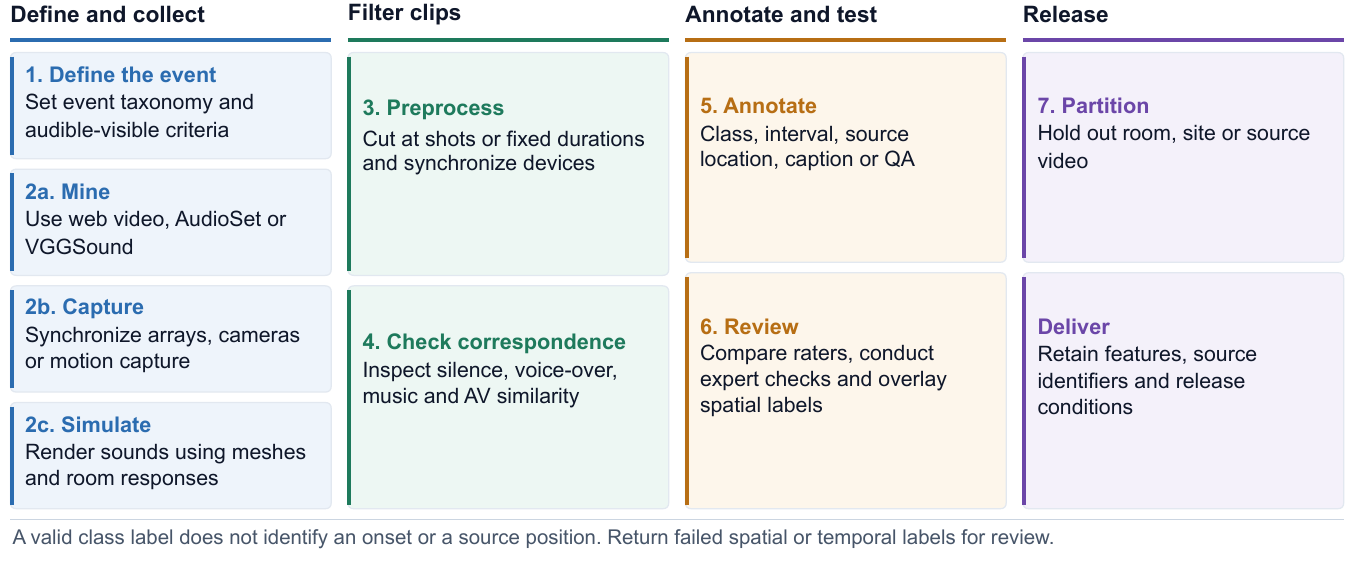}
\caption*{\textbf{Figure 28.}\enspace Scene sound and spatial audio: construction workflow.}
\end{figure}

Figure 28 shows seven construction stages. Field capture and simulation diverge at acquisition and differ again in what can serve as a spatial reference.

\pIILead{(1) Task definition and taxonomy design.} Before construction, the task form and the definition of an audio-visual event are set: AVE and UnAV-100 require events to be both audible and visible, whereas VGGSound requires classes to be real, visually localizable, flat, and mutually exclusive. Taxonomies usually follow the AudioSet ontology (e.g., VGGSound, STARSS22) or are induced bottom-up from annotations (e.g., TUT Sound Events), scoped by application domain such as instrument performance, kitchen activity, or indoor soundscapes.

\pIILead{(2) Acquisition routes.} The three routes involve trade-offs:

\begin{pIIBranches}
\item \textbf{Web mining.} Web video is inexpensive and varied, but the soundtrack may not match the scene.
\item \textbf{Field capture.} Binaural or multichannel recording and motion capture can provide measured references, at the cost of a smaller, more expensive collection.
\item \textbf{Physical simulation.} A simulator can generate many spatial observations at low marginal cost. Its acoustics depend on the simulated scene and may differ from a real room.
\end{pIIBranches}

\pIILead{(3) Preprocessing and clipping.} Clips may follow a shot or scene boundary or have a fixed duration, commonly 10 s. Resampling puts each stream on the desired grid. A clapperboard peak can establish the time offset between devices.

\pIILead{(4) Quality and audio-visual consistency.} Web corpora can exclude low-quality, animated or silent clips before checking the soundtrack. Audio classifiers can flag narration or background music that does not come from a visible source. Cross-modal embeddings score whether sound and image correspond in content. Synchronization models test a different property: whether the sound coincides with the visible event. Manual review can check examples that pass or fall near these thresholds.

\pIILead{(5) Multi-granular annotation.} Depending on the task, classes, onsets and offsets, spatial positions (boxes/\allowbreak{}DOA/\allowbreak{}distance), or natural-language captions and QA are annotated. The mainstream practice is automatic pre-labeling plus manual refinement: detectors, ASR, forced aligners, or LLMs produce drafts that humans then correct.

\pIILead{(6) Quality control.} Projects compare independent annotations, ask a second team or a sample of experts to review them, or project spatial labels back onto video. Disagreement or a poor projection can identify an item for relabeling.

\pIILead{(7) Leak-free splits and release.} Splits isolate recording sites, rooms, or source videos so that models cannot cheat by memorizing background acoustics. Multi-label data also use stratified sampling to keep classes balanced. Releases typically include index files, metadata, and pre-extracted features for reproducibility.

\FloatBarrier
\subsubsection{How collections locate a sound or describe what is audible}\label{sec:2.2.4}

Table 19 separates three questions: how the sound was obtained, where its source was assumed to be and how that location was checked.

\begingroup\surveyTableType
\setlength{\tabcolsep}{3.4pt}\setlength{\pIIAvailable}{\dimexpr\linewidth-4\tabcolsep\relax}
\setlength{\emergencystretch}{2em}\renewcommand{\arraystretch}{1.10}
\begin{longtable}{@{}>{\RaggedRight\arraybackslash}p{0.15\pIIAvailable}>{\RaggedRight\arraybackslash}p{0.5\pIIAvailable}>{\RaggedRight\arraybackslash}p{0.35\pIIAvailable}@{}}
\pIIcaption{3}{Table 19.}{Scene sound and spatial audio: construction choices and trade-offs}\\[3pt]
\toprule\rowcolor{surveytablehead}
{\bfseries \textbf{Dataset / date}} & {\bfseries \textbf{Specific modifications}} & {\bfseries \textbf{Problems addressed}} \\
\midrule\endfirsthead
\pIIcaption{3}{Table 19.}{Scene sound and spatial audio: construction choices and trade-offs (continued)}\\[2pt]
\toprule\rowcolor{surveytablehead}
{\bfseries \textbf{Dataset / date}} & {\bfseries \textbf{Specific modifications}} & {\bfseries \textbf{Problems addressed}} \\
\midrule\endhead
\endfoot\bottomrule\endlastfoot
\textbf{Greatest Hits}\par 2015.12 \cite{r128}\label{pairmap-en-19-1-1} & \pIICircled{1} Actively ``produces'' sounds by hitting, scratching, and prodding real objects with a drumstick, filmed \mbox{in first-\allowbreak{}person close-up} & \pIICircled{1} Physical interaction sounds in wild videos are sparse and uncontrolled, \mbox{hindering material/\allowbreak{}action-sound mapping} \\
\pIIPairDivider{0.15}{pairmap-en-19-1-1}{pairmap-en-19-1-2}
\pIICarry{pairmap-en-19-1-1}{pairmap-en-19-1-2}{\textbf{Greatest Hits}}{(continued)} & \pIICircled{2} A directional shotgun microphone above the camera feeds a separate recorder with automatic gain disabled. Outdoor recordings use a windscreen. Multi-\allowbreak{}window spectral wavelet thresholding reduces noise & \pIICircled{2} Automatic gain destroys true loudness \mbox{and dynamic range} \\
\pIIPairDivider{0.15}{pairmap-en-19-1-2}{pairmap-en-19-1-3}
\pIICarry{pairmap-en-19-1-2}{pairmap-en-19-1-3}{\textbf{Greatest Hits}}{(continued)} & \pIICircled{3} Automatic impact-\allowbreak{}onset detection: amplitude-\allowbreak{}gradient thresholding \ensuremath{\rightarrow} Mean-Shift merging \ensuremath{\rightarrow} non-maximum suppression with at least 0.25 s between onsets & \pIICircled{3} Segmenting single interactions from long videos needs automation \\
\pIIPairDivider{0.15}{pairmap-en-19-1-3}{pairmap-en-19-1-4}
\pIICarry{pairmap-en-19-1-3}{pairmap-en-19-1-4}{\textbf{Greatest Hits}}{(continued)} & \pIICircled{4} For about 62\% of interaction events, four-\allowbreak{}dimensional AMT labels: 17 materials, action type, physical reaction, and impact pixel location & \pIICircled{4} Self-\allowbreak{}supervised models lack labels \mbox{for interpretability analysis} \\
\pIIPairDivider{0.15}{pairmap-en-19-1-4}{pairmap-en-19-1-5}
\pIICarry{pairmap-en-19-1-4}{pairmap-en-19-1-5}{\textbf{Greatest Hits}}{(continued)} & \pIICircled{5} Represents sound as 42-channel ERB cochleagrams at 90 Hz with compression exponent 0.3. The visual input stacks the previous, current and next grayscale frames & \pIICircled{5} Optical flow can be \mbox{distorted by rapid non-rigid motion} \\
\pIIrowrule
\textbf{TUT Sound Events}\par 2017.03 \cite{r125}\label{pairmap-en-19-2-1} & \pIICircled{1} Records at a different location each time, with binaural in-ear microphones and lossless two-channel audio at 44.1 kHz and 24 bits & \pIICircled{1}\pIICircled{2} No benchmark for event detection with \mbox{real overlapping sources} \\
\pIIPairDivider{0.15}{pairmap-en-19-2-1}{pairmap-en-19-2-2}
\pIICarry{pairmap-en-19-2-1}{pairmap-en-19-2-2}{\textbf{TUT Sound Events}}{(continued)} & \pIICircled{2} Bottom-up open-\allowbreak{}vocabulary strong labels: no predefined vocabulary. Annotators mark onsets and offsets of all audible events frame by frame, describing them as ``source noun + sounding verb'' with reference to \mbox{WordNet, allowing overlap} & \pIICircled{2} Predefined vocabularies miss sounds \mbox{in real scenes} \\
\pIIPairDivider{0.15}{pairmap-en-19-2-2}{pairmap-en-19-2-3}
\pIICarry{pairmap-en-19-2-2}{pairmap-en-19-2-3}{\textbf{TUT Sound Events}}{(continued)} & \pIICircled{3} Merges synonymous labels, then selects classes by frequency and the number of recordings containing each event. The 2016 edition has 18 classes and the 2017 edition has 6 & \pIICircled{3} Unrestricted labels can name the same sound in different ways and leave many classes \mbox{with few examples}. If one recording supplies all examples of a class, its background can be mistaken \mbox{for the event} \\
\pIIPairDivider{0.15}{pairmap-en-19-2-3}{pairmap-en-19-2-4}
\pIICarry{pairmap-en-19-2-3}{pairmap-en-19-2-4}{\textbf{TUT Sound Events}}{(continued)} & \pIICircled{4} Development/\allowbreak{}evaluation sets isolated by location, with a predefined location-\allowbreak{}isolated 4-fold cross-\allowbreak{}validation & \pIICircled{4} A model may recognize a room's noise floor and reverberation rather than the event \\
\pIIrowrule
\textbf{AVE}\par 2018.03 \cite{r133}\label{pairmap-en-19-3-1} & \pIICircled{1} Strictly defines AV events as both audible and visible\par \pIIInsideMethod{}\pIICircled{2} Selects 28 classes with strong AV association from AudioSet, manually removing voice-overs, background music, and low-quality videos & \pIICircled{1}\pIICircled{2}\pIICircled{3} AudioSet has only video-level weak labels, and many videos have sound without visuals or vice versa \\
\pIIPairDivider{0.15}{pairmap-en-19-3-1}{pairmap-en-19-3-3}
\pIICarry{pairmap-en-19-3-1}{pairmap-en-19-3-3}{\textbf{AVE}}{(continued)} & \pIICircled{3} Labels both modalities in each of ten one-second intervals per 10-s video. An interval is background (bg) unless the event is both visible and audible & \pIICircled{3} Events lack time boundaries \\
\pIIPairDivider{0.15}{pairmap-en-19-3-3}{pairmap-en-19-3-4}
\pIICarry{pairmap-en-19-3-3}{pairmap-en-19-3-4}{\textbf{AVE}}{(continued)} & \pIICircled{4} Each video contains at least one valid event \ensuremath{\geq} 2 s. Class balancing gives 60-188 videos per class & \pIICircled{4} Class imbalance \\
\pIIPairDivider{0.15}{pairmap-en-19-3-4}{pairmap-en-19-3-5}
\pIICarry{pairmap-en-19-3-4}{pairmap-en-19-3-5}{\textbf{AVE}}{(continued)} & \pIICircled{5} Additional features of pure background-\allowbreak{}noise videos without AV events test weak-\allowbreak{}supervision noise robustness. Standard VGG-19 + VGGish features are released & \pIICircled{5} Released features allow methods to be compared \mbox{with the same input representation} \\
\pIIrowrule
\textbf{MUSIC / MUSIC-21}\par 2018.04 \cite{r134}\label{pairmap-en-19-4-1} & \pIICircled{1} Adds the qualifier ``cover'' to queries to retrieve single-\allowbreak{}camera live performance videos\par \pIIInsideMethod{}\pIICircled{2} Strict filtering removes music videos, multi-\allowbreak{}camera edits, and fake playing or lip-syncing. Sources must stay in frame. The solo subset allows no accompaniment, narration, or obvious ambient noise & \pIICircled{1}\pIICircled{2} Mix-\allowbreak{}and-\allowbreak{}separate training requires each track to come from a single on-screen instrument. Accompaniment or \mbox{voice-over contaminates supervision} \\
\pIIPairDivider{0.15}{pairmap-en-19-4-1}{pairmap-en-19-4-3}
\pIICarry{pairmap-en-19-4-1}{pairmap-en-19-4-3}{\textbf{MUSIC / MUSIC-21}}{(continued)} & \pIICircled{3} Distributes only YouTube IDs and weak video-level instrument labels. Mix-and-separate self-\allowbreak{}supervision needs neither boxes nor frame labels & \pIICircled{3} Pixel-level labels are expensive \\
\pIIPairDivider{0.15}{pairmap-en-19-4-3}{pairmap-en-19-4-4}
\pIICarry{pairmap-en-19-4-3}{pairmap-en-19-4-4}{\textbf{MUSIC / MUSIC-21}}{(continued)} & \pIICircled{4} Training uses solos only. Testing uses synthetic mixtures of two solos for which SDR, SIR and SAR can \mbox{be computed plus real duets} & \pIICircled{4} Real mixtures lack separation ground truth \mbox{for objective evaluation} \\
\pIIPairDivider{0.15}{pairmap-en-19-4-4}{pairmap-en-19-4-5}
\pIICarry{pairmap-en-19-4-4}{pairmap-en-19-4-5}{\textbf{MUSIC / MUSIC-21}}{(continued)} & \pIICircled{5} Residual noisy videos are continually removed after release based on community feedback, MUSIC-21 expands to 21 classes covering more sounding mechanisms & \pIICircled{5} After release, reviewers remove remaining noisy clips. The \mbox{extension adds more instrument types}. \\
\pIIrowrule
\textbf{Flickr-\allowbreak{}Sound\allowbreak{}Net}\par 2018.06 \cite{r135}\label{pair-en-19-5-0} & \pIICircled{1} Samples image-audio pairs from the unlabeled Flickr SoundNet video collection. The unsupervised experiments compare 10,000 with 144,000 pairs. & \pIICircled{1} Temporal co-occurrence provides a training signal without boxes. \\
\pIIPairDivider{0.15}{pair-en-19-5-0}{pair-en-19-5-1}
\pIICarry{pair-en-19-5-0}{pair-en-19-5-1}{\textbf{Flickr-\allowbreak{}Sound\allowbreak{}Net}}{(continued)} & \pIICircled{2} Annotators identify the sounding object in a still image. All annotators had to agree that the sound source was present for a pair to enter the labeled collection. & \pIICircled{2} A synchronized sound need not come from a visible object. \\
\pIIPairDivider{0.15}{pair-en-19-5-1}{pair-en-19-5-2}
\pIICarry{pair-en-19-5-1}{pair-en-19-5-2}{\textbf{Flickr-\allowbreak{}Sound\allowbreak{}Net}}{(continued)} & \pIICircled{3} Of the 2,786 accepted pairs, 250 were randomly held out for testing and the remainder were available \mbox{for supervised training} & \pIICircled{3} Human boxes test spatial localization rather than whether an image and sound belong to the same video \\
\pIIrowrule
\textbf{FAIR-Play}\par 2018.12 \cite{r126}\label{pairmap-en-19-6-1} & \pIICircled{1} A custom bionic rig: a 3Dio binaural microphone with pinna-\allowbreak{}shaped ears and a coaxially mounted GoPro above it, mimicking the relative positions of eyes and ears & \pIICircled{1} A mono-to-binaural target needs measured signals from both \mbox{ears for the visible scene} \\
\pIIPairDivider{0.15}{pairmap-en-19-6-1}{pairmap-en-19-6-2}
\pIICarry{pairmap-en-19-6-1}{pairmap-en-19-6-2}{\textbf{FAIR-Play}}{(continued)} & \pIICircled{2} Controlled recording with a fixed camera in an acoustically good music room, with solos and ensembles and players arranged left/\allowbreak{}center/\allowbreak{}right and near/far & \pIICircled{1}\pIICircled{2} Visual source positions must correspond strictly to ITD/ILD \\
\pIIPairDivider{0.15}{pairmap-en-19-6-2}{pairmap-en-19-6-3}
\pIICarry{pairmap-en-19-6-2}{pairmap-en-19-6-3}{\textbf{FAIR-Play}}{(continued)} & \pIICircled{3} Besides 10 random splits, 5 challenge splits with low overlap of scene/\allowbreak{}instrument combinations & \pIICircled{3} With only one room, a model may identify the room instead of locating the source \\
\pIIrowrule
\textbf{SoundSpaces 1.0}\par 2019.12 \cite{r132}\label{pairmap-en-19-7-1} & \pIICircled{1} Builds on real scanned meshes of Matterport3D across 85 scenes and Replica across 18 scenes, mapping mesh surfaces to physical acoustic materials via semantic labels\par \pIIInsideMethod{}\pIICircled{2} Samples navigable space on a 0.5 m grid for Replica and a 1.0 m grid for Matterport3D. Sensors sit 1.5 m above the floor at points on the navigation graph & \pIICircled{1}\pIICircled{2}\pIICircled{3} Measuring binaural impulse responses at every required \mbox{position and orientation is impractical} \\
\pIIPairDivider{0.15}{pairmap-en-19-7-1}{pairmap-en-19-7-3}
\pIICarry{pairmap-en-19-7-1}{pairmap-en-19-7-3}{\textbf{SoundSpaces 1.0}}{(continued)} & \pIICircled{3} Bidirectional path tracing in geometric acoustics, combined with HRTFs in four orientations, precomputes 17.6 million binaural RIRs all-to-all & \pIICircled{3}\pIICircled{5} Embodied agents need audio observations that change with position/\allowbreak{}orientation and align strictly with vision \\
\pIIPairDivider{0.15}{pairmap-en-19-7-3}{pairmap-en-19-7-4}
\pIICarry{pairmap-en-19-7-3}{pairmap-en-19-7-4}{\textbf{SoundSpaces 1.0}}{(continued)} & \pIICircled{4} 102 dry sounds, with heard/\allowbreak{}unheard sound splits in addition to unseen-\allowbreak{}environment splits & \pIICircled{4} Zero-shot generalization to new environments and sounds must be evaluated \\
\pIIMethodRow{0.15}{0.5}{pairmap-en-19-7-4}{pairmap-en-19-7-5}\pIICarry{pairmap-en-19-7-4}{pairmap-en-19-7-5}{\textbf{SoundSpaces 1.0}}{(continued)} & \pIICircled{5} Integrated into AI Habitat: RIRs are looked up by position and orientation at runtime and convolved with \mbox{dry sounds for real-time rendering} &  \\
\pIIrowrule
\textbf{VGGSound}\par 2020.04 \cite{r122}\label{pairmap-en-19-8-1} & \pIICircled{1} Starts with 600 classes. Each must occur in real scenes, have a source that can be located visually, and be a mutually exclusive leaf in a flat vocabulary & \pIICircled{1}\pIICircled{3} Sound sources may be off-screen \\
\pIIPairDivider{0.15}{pairmap-en-19-8-1}{pairmap-en-19-8-2}
\pIICarry{pairmap-en-19-8-1}{pairmap-en-19-8-2}{\textbf{VGGSound}}{(continued)} & \pIICircled{2} Retrieval expanded by verb-object rephrasing, multilingual translation, and synonyms, recalling over \mbox{1 million candidates}\par \pIIInsideMethod{}\pIICircled{3} Word2Vec maps sound classes to the top-20 OpenImages visual signatures. Image classifiers select keyframes with confidence > 0.2, and 10-s clips are centered on them & \pIICircled{2}\pIICircled{3}\pIICircled{5} Audio\allowbreak{}Set-\allowbreak{}style human listening crowdsourcing is costly and hard to scale \\
\pIIPairDivider{0.15}{pairmap-en-19-8-2}{pairmap-en-19-8-4}
\pIICarry{pairmap-en-19-8-2}{pairmap-en-19-8-4}{\textbf{VGGSound}}{(continued)} & \pIICircled{4} A fine-tuned VGGish speech/\allowbreak{}music/\allowbreak{}other classifier filters negatives using thresholds set by class. It does not select positives. Music is retained for instrument classes & \pIICircled{4} Narration and background music may be audible without the source being visible \\
\pIIPairDivider{0.15}{pairmap-en-19-8-4}{pairmap-en-19-8-5}
\pIICarry{pairmap-en-19-8-4}{pairmap-en-19-8-5}{\textbf{VGGSound}}{(continued)} & \pIICircled{5} Reviewers check 20 samples per class and retain classes with at least 50\% accuracy. Ensembles trained on opposite halves identify easy positives among the top-3 hits. Visual retrieval finds harder cases, and a \mbox{retrained ResNet-18 retrieves further candidates} & \pIICircled{5} Audio-only models miss hard positives with low SNR and noisy backgrounds \\
\pIIPairDivider{0.15}{pairmap-en-19-8-5}{pairmap-en-19-8-6}
\pIICarry{pairmap-en-19-8-5}{pairmap-en-19-8-6}{\textbf{VGGSound}}{(continued)} & \pIICircled{6} Cross-video deduplication by visual features, with at most 2 clips per source video & \pIICircled{6} Duplicate uploads cause redundancy \mbox{and split leakage} \\
\pIIrowrule
\textbf{LLP}\par 2020.07 \cite{r136}\label{pairmap-en-19-9-1} & \pIICircled{1} Keeps clips with coexisting events: 7,202 videos contain more than one event class & \pIICircled{1} Retaining co-occurring events avoids restricting a clip to a single event class. \\
\pIIPairDivider{0.15}{pairmap-en-19-9-1}{pairmap-en-19-9-2}
\pIICarry{pairmap-en-19-9-1}{pairmap-en-19-9-2}{\textbf{LLP}}{(continued)} & \pIICircled{2} Two-stage weak/strong annotation: 10,000 training videos inherit only AudioSet video-level weak labels, while 1,849 validation/\allowbreak{}test videos receive \mbox{per-second strong labels} & \pIICircled{2} Full per-second labeling is too costly \\
\pIIPairDivider{0.15}{pairmap-en-19-9-2}{pairmap-en-19-9-3}
\pIICarry{pairmap-en-19-9-2}{pairmap-en-19-9-3}{\textbf{LLP}}{(continued)} & \pIICircled{3} Audio and visual tracks are separated and annotated independently for onset and offset seconds & \pIICircled{2}\pIICircled{3} A weak label does not say whether an event was heard or seen \\
\pIIPairDivider{0.15}{pairmap-en-19-9-3}{pairmap-en-19-9-4}
\pIICarry{pairmap-en-19-9-3}{pairmap-en-19-9-4}{\textbf{LLP}}{(continued)} & \pIICircled{4} Joint AV events are not labeled manually but derived automatically as the intersection of same-class periods \mbox{on both tracks} & \pIICircled{3}\pIICircled{4} Earlier datasets assume strict AV alignment and cannot describe events that are only heard, only seen, or asynchronous \\
\pIIrowrule
\textbf{VGG-SS}\par 2021.04 \cite{r137}\label{pairmap-en-19-10-1} & \pIICircled{1} Center frames of the VGGSound test set are processed by an Open\allowbreak{}Images-\allowbreak{}pretrained Faster R-CNN with Word2Vec semantic matching to generate \mbox{candidate boxes automatically} & \pIICircled{1} Drawing boxes from scratch is costly \\
\pIIPairDivider{0.15}{pairmap-en-19-10-1}{pairmap-en-19-10-2}
\pIICarry{pairmap-en-19-10-1}{pairmap-en-19-10-2}{\textbf{VGG-SS}}{(continued)} & \pIICircled{2} Reviewers remove about 50 classes without a visually identifiable source, including wind, hail, waves and rain & \pIICircled{1}\pIICircled{2} Flickr-SoundNet provides 250 test images, not videos, and lacks class labels \\
\pIIPairDivider{0.15}{pairmap-en-19-10-2}{pairmap-en-19-10-3}
\pIICarry{pairmap-en-19-10-2}{pairmap-en-19-10-3}{\textbf{VGG-SS}}{(continued)} & \pIICircled{3} Dedicated rules: for interaction sounds the contact region is boxed. Same-class instances fewer than 5 and separable are boxed individually, otherwise a single large box covers dense groups of 5 or more & \pIICircled{3} Inconsistent standards for interaction \mbox{and group sources} \\
\pIIPairDivider{0.15}{pairmap-en-19-10-3}{pairmap-en-19-10-4}
\pIICarry{pairmap-en-19-10-3}{pairmap-en-19-10-4}{\textbf{VGG-SS}}{(continued)} & \pIICircled{4} 5 s of video around the center frame is replayed. Annotators listen and watch to confirm with Yes/No/Not Sure whether the boxed object is actually sounding & \pIICircled{4} A still image cannot identify which visible source made the sound \\
\pIIrowrule
\textbf{MeshRIR}\par 2021.06 \cite{r138}\label{pairmap-en-19-11-1} & \pIICircled{1} High-\allowbreak{}density spatial discretization on a fixed \mbox{0.05 m grid}\par \pIIInsideMethod{}\pIICircled{2} A three-axis Cartesian robot carries a single omnidirectional microphone to measure point by point automatically, avoiding scattering and element-\allowbreak{}response mismatch \mbox{of physical arrays} & \pIICircled{1}\pIICircled{2} Existing RIR datasets sample at 0.5-1.0 m or a few fixed positions and cannot support continuous \mbox{sound-field modeling and interpolation} \\
\pIIPairDivider{0.15}{pairmap-en-19-11-1}{pairmap-en-19-11-3}
\pIICarry{pairmap-en-19-11-1}{pairmap-en-19-11-3}{\textbf{MeshRIR}}{(continued)} & \pIICircled{3} Dante network audio interfaces synchronize clocks, and room temperature is recorded at each point & \pIICircled{3} Sound speed varies with temperature \\
\pIIPairDivider{0.15}{pairmap-en-19-11-3}{pairmap-en-19-11-4}
\pIICarry{pairmap-en-19-11-3}{pairmap-en-19-11-4}{\textbf{MeshRIR}}{(continued)} & \pIICircled{4} Linear downward sweeps constructed in the frequency domain are played 3 times per point for synchronous averaging, and RIRs are inverted by circular convolution & \pIICircled{4} Loudspeaker nonlinearity and ambient noise degrade RIR quality \\
\pIIPairDivider{0.15}{pairmap-en-19-11-4}{pairmap-en-19-11-5}
\pIICarry{pairmap-en-19-11-4}{pairmap-en-19-11-5}{\textbf{MeshRIR}}{(continued)} & \pIICircled{5} The single-\allowbreak{}source subset supports 3D sound-field analysis at T60 = 0.38 s. The 32-\allowbreak{}loudspeaker subset supports 2D synthesis with absorbing panels and T60 = 0.19 s & \pIICircled{5} One subset measures the field from a single source. The other \mbox{uses multiple loudspeakers for synthesis} \\
\pIIPairDivider{0.15}{pairmap-en-19-11-5}{pairmap-en-19-11-6}
\pIICarry{pairmap-en-19-11-5}{pairmap-en-19-11-6}{\textbf{MeshRIR}}{(continued)} & \pIICircled{6} Releases benchmark code for reconstructing and controlling the sound field & \pIICircled{6} Common code lets users compare reconstruction and control \mbox{methods on the same measurements} \\
\pIIrowrule
\textbf{MUSIC-AVQA}\par 2022.03 \cite{r139}\label{pairmap-en-19-12-1} & \pIICircled{1} Selects 22 instruments in 4 categories with reference to Wikipedia and manually retrieves 7,423 real YouTube videos, mostly duets and ensembles & \pIICircled{1}\pIICircled{3} Dynamic AV scenes lack fine-\allowbreak{}grained spatiotemporal reasoning benchmarks \\
\pIIPairDivider{0.15}{pairmap-en-19-12-1}{pairmap-en-19-12-2}
\pIICarry{pairmap-en-19-12-1}{pairmap-en-19-12-2}{\textbf{MUSIC-AVQA}}{(continued)} & \pIICircled{2} Pairs audio and images from different solo performances to synthesize 1,867 videos with \mbox{multiple instruments at different positions} & \pIICircled{2} Real videos lack diversity in instrument combinations and spatial arrangements \\
\pIIPairDivider{0.15}{pairmap-en-19-12-2}{pairmap-en-19-12-3}
\pIICarry{pairmap-en-19-12-2}{pairmap-en-19-12-3}{\textbf{MUSIC-AVQA}}{(continued)} & \pIICircled{3} 3 modality scenarios × 9 question types × 33 templates, with the answer space reduced to 42 frequent answer words & \pIICircled{3} Two valid open-ended answers need not use the same words \\
\pIIPairDivider{0.15}{pairmap-en-19-12-3}{pairmap-en-19-12-4}
\pIICarry{pairmap-en-19-12-3}{pairmap-en-19-12-4}{\textbf{MUSIC-AVQA}}{(continued)} & \pIICircled{4} Crowd annotators fill template entities and give answers, cross-\allowbreak{}checked by multiple people, with a Question\_\allowbreak{}deleted field recording cleaning status & \pIICircled{3}\pIICircled{4} Some questions can be answered from one modality even when both are present \\
\pIIrowrule
\textbf{STARSS22}\par 2022.06 \cite{r140}\label{pairmap-en-19-13-1} & \pIICircled{1} Actors give semi-\allowbreak{}improvised performances in real rooms, replacing earlier synthetic data made by convolving dry sounds with impulse responses & \pIICircled{1}\pIICircled{5} Gap between synthetic soundscapes \mbox{and real scenes} \\
\pIIPairDivider{0.15}{pairmap-en-19-13-1}{pairmap-en-19-13-2}
\pIICarry{pairmap-en-19-13-1}{pairmap-en-19-13-2}{\textbf{STARSS22}}{(continued)} & \pIICircled{2} Four synchronized sensors: Eigenmike em32 spherical array, Ricoh Theta V 360° camera, OptiTrack motion capture, and close-talk wireless microphones on actors and props. Synchronized by clapperboard\par \pIIInsideMethod{}\pIICircled{3} Division of spatiotemporal labeling: close-talk microphones determine time and class. Time windows mask motion-\allowbreak{}capture coordinates. Fixed geometric offsets by sounding body part : speech and laughter at the mouth, footsteps at the feet and clapping about 20 cm in front of the face. These offsets are then converted to DOA\par \pIIInsideMethod{}\pIICircled{4} Labels are projected onto the 360° video for overlay QC & \pIICircled{2}\pIICircled{3}\pIICircled{4} When sources overlap, listeners can disagree about onset, offset or direction \\
\pIIMethodRow{0.15}{0.5}{pairmap-en-19-13-2}{pairmap-en-19-13-5}\pIICarry{pairmap-en-19-13-2}{pairmap-en-19-13-5}{\textbf{STARSS22}}{(continued)} & \pIICircled{5} Retains unlabeled directional interference and air-conditioning noise. The release includes \mbox{4-channel FOA and MIC recordings} &  \\
\pIIPairDivider{0.15}{pairmap-en-19-13-5}{pairmap-en-19-13-6}
\pIICarry{pairmap-en-19-13-5}{pairmap-en-19-13-6}{\textbf{STARSS22}}{(continued)} & \pIICircled{6} 1,200 synthetic extension clips made from FSD50K dry sounds and SRIRs measured in 9 rooms & \pIICircled{6} Field recording costs limit the duration of measured data \\
\pIIrowrule
\textbf{SoundSpaces 2.0}\par 2022.06 \cite{r141}\label{pairmap-en-19-14-1} & \pIICircled{1} The RLR-\allowbreak{}Audio-\allowbreak{}Propagation engine performs bidirectional path tracing in real time, computing RIRs for any continuous position instead of precomputing on \mbox{a discrete grid}\par \pIIInsideMethod{}\pIICircled{2} Supports Matterport3D, Replica, Gibson, and HM3D with customizable surface acoustic materials & \pIICircled{1}\pIICircled{2} The discrete grid of v1.0 limited spatial resolution and scene expansion, with terabyte-\allowbreak{}scale precomputed storage \\
\pIIPairDivider{0.15}{pairmap-en-19-14-1}{pairmap-en-19-14-3}
\pIICarry{pairmap-en-19-14-1}{pairmap-en-19-14-3}{\textbf{SoundSpaces 2.0}}{(continued)} & \pIICircled{3} Audio\allowbreak{}Sensor\allowbreak{}Spec configures mono, binaural, higher-\allowbreak{}order Ambisonics, and other microphone layouts, rendered synchronously with RGB-D & \pIICircled{3} Fixed microphone layouts \\
\pIIPairDivider{0.15}{pairmap-en-19-14-3}{pairmap-en-19-14-4}
\pIICarry{pairmap-en-19-14-3}{pairmap-en-19-14-4}{\textbf{SoundSpaces 2.0}}{(continued)} & \pIICircled{4} The offline derivative Sound\allowbreak{}Spaces-\allowbreak{}Pano\allowbreak{}IR: 750 environments and 10 million panoramic image-RIR pairs & \pIICircled{4} Offline AV learning needs large-scale paired data without interaction \\
\pIIrowrule
\textbf{AVQA}\par 2022.10 \cite{r142}\label{pairmap-en-19-15-1} & \pIICircled{1} Selects 57,015 real everyday videos from VGGSound covering 165 classes & \pIICircled{1}\pIICircled{2} Template questions repeat the same wording and cover mostly music \\
\pIIPairDivider{0.15}{pairmap-en-19-15-1}{pairmap-en-19-15-2}
\pIICarry{pairmap-en-19-15-1}{pairmap-en-19-15-2}{\textbf{AVQA}}{(continued)} & \pIICircled{2} A labeling company trains 13 annotators on site. They check audio-\allowbreak{}visual validity, write questions requiring both modalities with 1 answer and 3 distractors, assign one of 8 question types, and review each other's work & \pIICircled{2} Some questions can be answered from \mbox{a single modality} \\
\pIIPairDivider{0.15}{pairmap-en-19-15-2}{pairmap-en-19-15-3}
\pIICarry{pairmap-en-19-15-2}{pairmap-en-19-15-3}{\textbf{AVQA}}{(continued)} & \pIICircled{3} CCR counts correct uses of each option (ANS\_count) and all uses (U\_count). It replaces frequently biased options with less frequent semantic neighbors & \pIICircled{3} Wording patterns in human distractors can reveal the answer without the recording \\
\pIIrowrule
\textbf{UnAV-100}\par 2023.03 \cite{r143}\label{pairmap-en-19-16-1} & \pIICircled{1} Instead of VGGSound's 10-s clips, traces back original YouTube URLs to download full videos, randomly cropping within 1 minute while keeping the original core clip & \pIICircled{1}\pIICircled{3} AVE and similar datasets have only \textasciitilde{}10-s single-\allowbreak{}event clips and cannot evaluate dense localization of multiple, variable-\allowbreak{}length, overlapping events in long videos \\
\pIIPairDivider{0.15}{pairmap-en-19-16-1}{pairmap-en-19-16-2}
\pIICarry{pairmap-en-19-16-1}{pairmap-en-19-16-2}{\textbf{UnAV-100}}{(continued)} & \pIICircled{2} About 15,000 candidates are manually verified one by one, removing AV mismatch, low quality/\allowbreak{}animation, and sensitive content, keeping 10,790 & \pIICircled{2}\pIICircled{4} Automatic VGGSound filtering can retain clips with \mbox{poor quality or mismatched timing} \\
\pIIMethodRow{0.15}{0.5}{pairmap-en-19-16-2}{pairmap-en-19-16-3}\pIICarry{pairmap-en-19-16-2}{pairmap-en-19-16-3}{\textbf{UnAV-100}}{(continued)} & \pIICircled{3} The VIA tool labels onsets and offsets of all events, which must be both audible and visible &  \\
\pIIMethodRow{0.15}{0.5}{pairmap-en-19-16-3}{pairmap-en-19-16-4}\pIICarry{pairmap-en-19-16-3}{pairmap-en-19-16-4}{\textbf{UnAV-100}}{(continued)} & \pIICircled{4} After thorough self-\allowbreak{}checking by the original team, an independent crowd team performs a second full review &  \\
\pIIPairDivider{0.15}{pairmap-en-19-16-4}{pairmap-en-19-16-5}
\pIICarry{pairmap-en-19-16-4}{pairmap-en-19-16-5}{\textbf{UnAV-100}}{(continued)} & \pIICircled{5} Multi-label stratified 3:1:1 split with at least 116 instances per class, I3D and VGGish features with strictly aligned windows and hops are provided & \pIICircled{5} A split can change event frequencies because a clip may carry several labels \\
\pIIrowrule
\textbf{VALOR-1M}\par 2023.04 \cite{r144}\label{pairmap-en-19-17-1} & \pIICircled{1} Follows AudioSet's original distribution: the unbalanced training set forms VALOR-1M, and the balanced and evaluation sets form VALOR-32K & \pIICircled{1}\pIICircled{2} Datasets such as WebVid lack audio or descriptions of sound \\
\pIIPairDivider{0.15}{pairmap-en-19-17-1}{pairmap-en-19-17-2}
\pIICarry{pairmap-en-19-17-1}{pairmap-en-19-17-2}{\textbf{VALOR-1M}}{(continued)} & \pIICircled{2} 500 trained annotators write captions covering subject, action, scene, object, and sound, with a video ID-AudioSet label dictionary as an auditory prior & \pIICircled{2} ASR captions can be subjective or mistimed and describe \mbox{speech rather than other sounds} \\
\pIIPairDivider{0.15}{pairmap-en-19-17-2}{pairmap-en-19-17-3}
\pIICarry{pairmap-en-19-17-2}{pairmap-en-19-17-3}{\textbf{VALOR-1M}}{(continued)} & \pIICircled{3} Pilot labeling on VALOR-32K with expert spot checks and feedback for relabeling before full-scale annotation\par \pIIInsideMethod{}\pIICircled{4} Each caption receives 3 additional reviews. It goes back for revision if more than 1 reviewer rejects it & \pIICircled{3}\pIICircled{4} Quality control of million-\allowbreak{}scale human annotation is difficult \\
\pIIPairDivider{0.15}{pairmap-en-19-17-3}{pairmap-en-19-17-5}
\pIICarry{pairmap-en-19-17-3}{pairmap-en-19-17-5}{\textbf{VALOR-1M}}{(continued)} & \pIICircled{5} Audio concept density (ACD) uses a vocabulary of 759 audio concepts to measure correspondence \mbox{between the text and sound} & \pIICircled{2}\pIICircled{5} A description based on video alone can omit a sound with no visible source \\
\pIIrowrule
\textbf{VAST-27M}\par 2023.05 \cite{r131}\label{pairmap-en-19-18-1} & \pIICircled{1} Uniformly samples 27 million clips from 3.3 million long videos in HD-\allowbreak{}VILA-\allowbreak{}100M, 5-30 s each with visual, audio, and subtitle modalities all present & \pIICircled{1} Only clips containing video, audio and subtitles receive the combined caption \\
\pIIPairDivider{0.15}{pairmap-en-19-18-1}{pairmap-en-19-18-2}
\pIICarry{pairmap-en-19-18-1}{pairmap-en-19-18-2}{\textbf{VAST-27M}}{(continued)} & \pIICircled{2} Trains the visual captioner on image-text pairs, then jointly on MSCOCO, VATEX, MSRVTT and MSVD. The audio captioner trains on VALOR-1M and WavCaps without a second stage on small datasets, to \mbox{retain open-domain coverage} & \pIICircled{2}\pIICircled{4} ASR subtitles can be weakly related to the visible scene \\
\pIIPairDivider{0.15}{pairmap-en-19-18-2}{pairmap-en-19-18-3}
\pIICarry{pairmap-en-19-18-2}{pairmap-en-19-18-3}{\textbf{VAST-27M}}{(continued)} & \pIICircled{3} Top-K sampling produces five visual captions and five audio captions per clip & \pIICircled{2}\pIICircled{3} Human annotation of tens of millions of multimodal samples is too costly \\
\pIIPairDivider{0.15}{pairmap-en-19-18-3}{pairmap-en-19-18-4}
\pIICarry{pairmap-en-19-18-3}{pairmap-en-19-18-4}{\textbf{VAST-27M}}{(continued)} & \pIICircled{4} Three random visual and three random audio captions, with the original subtitle and instruction prompts, are fed to Vicuna-13B to fuse an omni-modal caption & \pIICircled{4} On MSRVTT, R@1 rises from 44.4 with concatenated visual captions, audio captions and subtitles to 53.0 with LLM fusion: a gain of 8.6 points \\
\pIIPairDivider{0.15}{pairmap-en-19-18-4}{pairmap-en-19-18-5}
\pIICarry{pairmap-en-19-18-4}{pairmap-en-19-18-5}{\textbf{VAST-27M}}{(continued)} & \pIICircled{5} Each clip carries 11 captions grouped by the combination of modalities they describe & \pIICircled{5} Missing modalities in downstream tasks \mbox{cause distribution mismatch} \\
\pIIrowrule
\textbf{STARSS23}\par 2023.06 \cite{r145}\label{pairmap-en-19-19-1} & \pIICircled{1} Keeps STARSS22's hardware and guides improvisation with semi-\allowbreak{}structured scripts specifying duration, number of people, props, target events, and scene outline & \pIICircled{1} Insufficient frequency and diversity of target events in natural improvisation \\
\pIIPairDivider{0.15}{pairmap-en-19-19-1}{pairmap-en-19-19-2}
\pIICarry{pairmap-en-19-19-1}{pairmap-en-19-19-2}{\textbf{STARSS23}}{(continued)} & \pIICircled{2} Newly releases synchronized 360° video: converted to equirectangular projection, all faces blurred, downsampled to 1920×960 & \pIICircled{2} AV SELD lacked the visual modality. Ethical review and privacy requirements \\
\pIIPairDivider{0.15}{pairmap-en-19-19-2}{pairmap-en-19-19-3}
\pIICarry{pairmap-en-19-19-2}{pairmap-en-19-19-3}{\textbf{STARSS23}}{(continued)} & \pIICircled{3} New source distance labels in centimeters & \pIICircled{3} Direction without distance \\
\pIIPairDivider{0.15}{pairmap-en-19-19-3}{pairmap-en-19-19-4}
\pIICarry{pairmap-en-19-19-3}{pairmap-en-19-19-4}{\textbf{STARSS23}}{(continued)} & \pIICircled{4} Short marker dropouts are interpolated in Motive. Long dropouts are inferred manually from 360° video pixel positions, room dimensions, and equipment installation logs & \pIICircled{4} Missing spatial ground truth under occlusion or outside the motion-\allowbreak{}capture field \\
\pIIPairDivider{0.15}{pairmap-en-19-19-4}{pairmap-en-19-19-5}
\pIICarry{pairmap-en-19-19-4}{pairmap-en-19-19-5}{\textbf{STARSS23}}{(continued)} & \pIICircled{5} QC staff listen to Eigenmike spatial audio on headphones while watching verification videos with overlaid markers. Mismatched segments are relabeled & \pIICircled{5} Reviewers compare marker overlays with the recording \mbox{before accepting a spatial label} \\
\pIIrowrule
\textbf{Auto-ACD}\par 2023.09 \cite{r146}\label{pairmap-en-19-20-1} & \pIICircled{1} For AudioSet, removes commentary-\allowbreak{}type videos whose labels contain both Speech and Music & \pIICircled{1} In game streams, tutorials and commentary, the AudioSet soundtrack need not match the visible action \\
\pIIPairDivider{0.15}{pairmap-en-19-20-1}{pairmap-en-19-20-2}
\pIICarry{pairmap-en-19-20-1}{pairmap-en-19-20-2}{\textbf{Auto-ACD}}{(continued)} & \pIICircled{2} Synchformer performs synchronization detection with 5 random offsets with a tolerance of 0.6 s, removing a clip only if all 5 fail & \pIICircled{2} A single synchronization judgment \mbox{has random errors} \\
\pIIPairDivider{0.15}{pairmap-en-19-20-2}{pairmap-en-19-20-3}
\pIICarry{pairmap-en-19-20-2}{pairmap-en-19-20-3}{\textbf{Auto-ACD}}{(continued)} & \pIICircled{3} ChatGPT receives seven inputs with confidence scores: BLIP-2, Grounding DINO, CLIP, PlaceCNN, the top-3 PANNs predictions, Audio\allowbreak{}Caption and the original labels & \pIICircled{3} Few captioning examples describe where a sound was recorded \\
\pIIPairDivider{0.15}{pairmap-en-19-20-3}{pairmap-en-19-20-4}
\pIICarry{pairmap-en-19-20-3}{pairmap-en-19-20-4}{\textbf{Auto-ACD}}{(continued)} & \pIICircled{4} Few-shot style examples, with explicit instructions to filter inaudible visual information such as \mbox{color and lighting} & \pIICircled{3}\pIICircled{4} LLMs produce visual hallucinations \\
\pIIPairDivider{0.15}{pairmap-en-19-20-4}{pairmap-en-19-20-5}
\pIICarry{pairmap-en-19-20-4}{pairmap-en-19-20-5}{\textbf{Auto-ACD}}{(continued)} & \pIICircled{5} The test set is checked by human annotators & \pIICircled{5} Human test-set checks do not rely solely on the automatic captioning pipeline. \\
\pIIrowrule
\textbf{AVSET-10M}\par 2024.11 \cite{r123}\label{pairmap-en-19-21-1} & \pIICircled{1} Uses AVSET-700K from AudioSet as one source. The other source consists of single-\allowbreak{}event clips cut from Panda-70M at shot boundaries & \pIICircled{1} Scene changes mix source classes \\
\pIIPairDivider{0.15}{pairmap-en-19-21-1}{pairmap-en-19-21-2}
\pIICarry{pairmap-en-19-21-1}{pairmap-en-19-21-2}{\textbf{AVSET-10M}}{(continued)} & \pIICircled{2} ImageBind directly computes similarity between video frames and raw audio (AVC score) for filtering, \mbox{instead of class-text-visual similarity} & \pIICircled{2} A visible but silent instrument can produce a high text-image match even though it is not the source of the sound \\
\pIIPairDivider{0.15}{pairmap-en-19-21-2}{pairmap-en-19-21-3}
\pIICarry{pairmap-en-19-21-2}{pairmap-en-19-21-3}{\textbf{AVSET-10M}}{(continued)} & \pIICircled{3} PANNs detect narration and background music, combined with visual judgment of whether they are off-screen\par \pIIInsideMethod{}\pIICircled{4} Sample recovery by source separation: after removing narration, ImageBind re-checks and qualifying samples are recovered with a Flag field & \pIICircled{3}\pIICircled{4} Discarding all samples with narration wastes many valid visual scenes \\
\pIIPairDivider{0.15}{pairmap-en-19-21-3}{pairmap-en-19-21-5}
\pIICarry{pairmap-en-19-21-3}{pairmap-en-19-21-5}{\textbf{AVSET-10M}}{(continued)} & \pIICircled{5} PANNs auto-assign AudioSet's 527-class multi-\allowbreak{}labels to Panda-70M samples, and QC metadata such \mbox{as AVC scores are released} & \pIICircled{5} Expansion samples have no class labels \\
\pIIrowrule
\textbf{Acoustic\allowbreak{}Rooms}\par 2025.04 \cite{r129}\label{pairmap-en-19-22-1} & \pIICircled{1} Collects 260 professionally designed 3D rooms across 10 indoor scene types spanning 20-1000 m\textsuperscript{3} \mbox{with complete 3D acoustic modeling} & \pIICircled{1}\pIICircled{2} Earlier corpora sample a fixed-height plane or a single type of building \\
\pIIPairDivider{0.15}{pairmap-en-19-22-1}{pairmap-en-19-22-2}
\pIICarry{pairmap-en-19-22-1}{pairmap-en-19-22-2}{\textbf{Acoustic\allowbreak{}Rooms}}{(continued)} & \pIICircled{2} Omnidirectional sources and receivers sampled at multiple heights from 0.5 to 2.5 m, with distance constraints among sources, receivers, and walls & \pIICircled{2} A model may learn a particular device or HRTF rather than the source location \\
\pIIPairDivider{0.15}{pairmap-en-19-22-2}{pairmap-en-19-22-3}
\pIICarry{pairmap-en-19-22-2}{pairmap-en-19-22-3}{\textbf{Acoustic\allowbreak{}Rooms}}{(continued)} & \pIICircled{3} \textbf{Decoupling material from semantics}: semantic labels map to material categories, from which one of 332 materials is drawn at random & \pIICircled{3} A fixed mapping from semantics to materials can give \mbox{similar rooms identical acoustic properties} \\
\pIIPairDivider{0.15}{pairmap-en-19-22-3}{pairmap-en-19-22-4}
\pIICarry{pairmap-en-19-22-3}{pairmap-en-19-22-4}{\textbf{Acoustic\allowbreak{}Rooms}}{(continued)} & \pIICircled{4} \textbf{Treble hybrid simulation}: below 710 Hz, a discontinuous Galerkin solver models wave propagation. Above 710 Hz, the simulator combines image sources up to fourth-\allowbreak{}order reflections with ray tracing until the sound \mbox{decays by 60 dB} & \pIICircled{4} Pure geometric acoustics fails on low-\allowbreak{}frequency diffraction and standing waves \\
\pIIPairDivider{0.15}{pairmap-en-19-22-4}{pairmap-en-19-22-5}
\pIICarry{pairmap-en-19-22-4}{pairmap-en-19-22-5}{\textbf{Acoustic\allowbreak{}Rooms}}{(continued)} & \pIICircled{5} A panoramic depth map is rendered at each receiver as a visual proxy of geometry. Seen/unseen rooms split \mbox{9:1 by room} & \pIICircled{5} A room-disjoint split tests transfer to other rooms. Transfer to real audio requires a separate comparison with recorded sound. \\
\pIIrowrule
\textbf{MRSAudio}\par 2025.10 \cite{r127}\label{pairmap-en-19-23-1} & \pIICircled{1} The four subsets (MRSLife, MRSSpeech, MRSSing, MRSMusic) comprise 484 h in total, recruiting \mbox{161 professional performers} & \pIICircled{1} Real recorded spatial audio is small and scene-\allowbreak{}limited, mostly sound events \\
\pIIPairDivider{0.15}{pairmap-en-19-23-1}{pairmap-en-19-23-2}
\pIICarry{pairmap-en-19-23-1}{pairmap-en-19-23-2}{\textbf{MRSAudio}}{(continued)} & \pIICircled{2} A 3Dio dummy head records binaural audio, with Zoom H3-VR FOA in MRSSound scenes. Lapel or studio microphones record clean mono \mbox{reference tracks simultaneously} & \pIICircled{2} A mono recording alone does not specify \mbox{its spatial counterpart} \\
\pIIPairDivider{0.15}{pairmap-en-19-23-2}{pairmap-en-19-23-3}
\pIICarry{pairmap-en-19-23-2}{pairmap-en-19-23-3}{\textbf{MRSAudio}}{(continued)} & \pIICircled{3} Records first-person and third-person views at \mbox{the same time} & \pIICircled{3} Both views record the same performance from different positions \\
\pIIPairDivider{0.15}{pairmap-en-19-23-3}{pairmap-en-19-23-4}
\pIICarry{pairmap-en-19-23-3}{pairmap-en-19-23-4}{\textbf{MRSAudio}}{(continued)} & \pIICircled{4} Static source coordinates are measured manually, and dynamic sources tracked in real time by UWB. Interpolation yields listener-\allowbreak{}centered 3D coordinates, head-\allowbreak{}orientation quaternions, and radial velocity & \pIICircled{4} A moving source \mbox{needs a time-varying reference position} \\
\pIIPairDivider{0.15}{pairmap-en-19-23-4}{pairmap-en-19-23-5}
\pIICarry{pairmap-en-19-23-4}{pairmap-en-19-23-5}{\textbf{MRSAudio}}{(continued)} & \pIICircled{5} Domain-\allowbreak{}specific auto pre-\allowbreak{}labeling + expert refinement: WhisperX with wav2vec 2.0 aligns long audio, MFA and Praat calibrate phone boundaries, Lyric\allowbreak{}FA/\allowbreak{}RMVPE/\allowbreak{}ROSVOT transcribe singing, basic-pitch drafts scores, GPT-4o writes natural-\allowbreak{}language prompts \mbox{describing spatial motion from trajectories} & \pIICircled{5} Lack of phone and score labels for spatial speech, singing, and music generation \\
\pIIPairDivider{0.15}{pairmap-en-19-23-5}{pairmap-en-19-23-6}
\pIICarry{pairmap-en-19-23-5}{pairmap-en-19-23-6}{\textbf{MRSAudio}}{(continued)} & \pIICircled{6} Half-face digital masks over visible faces. Experts blind-\allowbreak{}review 15\% of clips at random & \pIICircled{6} Masks obscure facial detail in the released images. Experts independently \mbox{review a sample of clips}. \\
\pIIrowrule
\textbf{Binaural\allowbreak{}VGGSound}\par 2026.01 \cite{r130}\label{pairmap-en-19-24-1} & \pIICircled{1} Three-step filtering of VGGSound: removes clips under 10 s, videos with over 80\% silence, and low-quality audio by Audiobox Aesthetics scores & \pIICircled{1} Screening removes very short, largely silent or \mbox{low-quality clips before binaural synthesis} \\
\pIIPairDivider{0.15}{pairmap-en-19-24-1}{pairmap-en-19-24-2}
\pIICarry{pairmap-en-19-24-1}{pairmap-en-19-24-2}{\textbf{Binaural\allowbreak{}VGGSound}}{(continued)} & \pIICircled{2} Following Pseudo\allowbreak{}Binaural: mono audio is transformed to the spherical-\allowbreak{}harmonic domain, projected onto virtual loudspeaker directions, and convolved with HRIRs of those directions to construct \mbox{physical pseudo-\allowbreak{}binaural supervision} & \pIICircled{2} Synthesized binaural sound is not a measurement made in the original scene \\
\pIIPairDivider{0.15}{pairmap-en-19-24-2}{pairmap-en-19-24-3}
\pIICarry{pairmap-en-19-24-2}{pairmap-en-19-24-3}{\textbf{Binaural\allowbreak{}VGGSound}}{(continued)} & \pIICircled{3} Uses pseudo-\allowbreak{}binaural targets to train a vision-\allowbreak{}guided generator with an STFT-domain U-Net, ResNet-18 visual features and an APNet separation module. The generator then supplies binaural audio for the full dataset & \pIICircled{2}\pIICircled{3} Physical dummy-head capture requires a new recording for each setting \\
\pIIPairDivider{0.15}{pairmap-en-19-24-3}{pairmap-en-19-24-4}
\pIICarry{pairmap-en-19-24-3}{pairmap-en-19-24-4}{\textbf{Binaural\allowbreak{}VGGSound}}{(continued)} & \pIICircled{4} PQ, CE and CU assess audio quality. IACC, ILD, ITD, ISD and IPD assess spatial properties & \pIICircled{3}\pIICircled{4} The spatialized sound must follow the visible \mbox{source without degrading audio quality} \\
\pIIrowrule
\textbf{Omni\allowbreak{}Video-\allowbreak{}100K}\par 2026.06 \cite{r148}\label{pairmap-en-19-25-1} & \pIICircled{1} Seven categories of seed keywords, iteratively expanded with tags of newly found videos. Keeps only English videos above 480p. Filters by visual dynamics and speech word density. Removes videos with hard subtitles by OCR & \pIICircled{1} Hard subtitles let models answer by reading on-screen text rather than listening \\
\pIIPairDivider{0.15}{pairmap-en-19-25-1}{pairmap-en-19-25-2}
\pIICarry{pairmap-en-19-25-1}{pairmap-en-19-25-2}{\textbf{Omni\allowbreak{}Video-\allowbreak{}100K}}{(continued)} & \pIICircled{2} First builds a global list of main entities, assigning each a unique descriptive identifier to \mbox{constrain naming throughout the video}\par \pIIInsideMethod{}\pIICircled{3} Semantically aligned \textasciitilde{}15-s segments bounded by speech timestamps, described along scene, character/\allowbreak{}object, action/\allowbreak{}interaction, and cinematography\par \pIIInsideMethod{}\pIICircled{4} Joint analysis of lip movement, action, and timbre associates each speech segment with its speaker, \mbox{including off-screen narration} & \pIICircled{2}\pIICircled{3}\pIICircled{4}\pIICircled{5} The traditional ``describe clips independently \ensuremath{\rightarrow} generate QA directly'' flow causes cross-\allowbreak{}segment reference confusion and broken AV links, and \mbox{questions stay at local events} \\
\pIIPairDivider{0.15}{pairmap-en-19-25-2}{pairmap-en-19-25-5}
\pIICarry{pairmap-en-19-25-2}{pairmap-en-19-25-5}{\textbf{Omni\allowbreak{}Video-\allowbreak{}100K}}{(continued)} & \pIICircled{5} Searches across segments and modalities for supporting evidence, then generates a question from the relevant portion of the video. The evidence spans 144.75 s on average & \pIICircled{5} A question about a brief event can be missed when the supporting evidence is spread across a long video \\
\pIIPairDivider{0.15}{pairmap-en-19-25-5}{pairmap-en-19-25-6}
\pIICarry{pairmap-en-19-25-5}{pairmap-en-19-25-6}{\textbf{Omni\allowbreak{}Video-\allowbreak{}100K}}{(continued)} & \pIICircled{6} Defines 3 levels and 10 task types. Open-ended answers include reasoning, and multiple-\allowbreak{}choice options are balanced for length. About 38.14\% of candidates \mbox{pass test-set review} & \pIICircled{6} Option-\allowbreak{}length differences leak answers \\
\pIIrowrule
\textbf{JoVA}\par 2026.07 \cite{r149}\label{pairmap-en-19-26-1} & \pIICircled{1} Dual scoring by video- and audio-\allowbreak{}quality models\par \pIIInsideMethod{}\pIICircled{2} Scene-\allowbreak{}specific filtering: videos with speech undergo lip-sync filtering. Videos without speech use speech filters to remove narration and dialogue & \pIICircled{1}\pIICircled{2} Joint AV generation needs strict lip-audio alignment and clean ambient sound \\
\pIIPairDivider{0.15}{pairmap-en-19-26-1}{pairmap-en-19-26-3}
\pIICarry{pairmap-en-19-26-1}{pairmap-en-19-26-3}{\textbf{JoVA}}{(continued)} & \pIICircled{3} Three-level compound text conditions: Tarsier video captions, Audio-\allowbreak{}Flamingo audio captions, \mbox{and Whisper transcripts} & \pIICircled{3} Separate descriptions retain visual content, acoustic content and \mbox{spoken words as editing conditions} \\
\pIIPairDivider{0.15}{pairmap-en-19-26-3}{pairmap-en-19-26-4}
\pIICarry{pairmap-en-19-26-3}{pairmap-en-19-26-4}{\textbf{JoVA}}{(continued)} & \pIICircled{4} GPT-4o writes the edit prompt. FLUX.1-Kontext changes the first frame and Wan2.2-Fun follows Canny edges to generate the video. Qwen3 writes new dialogue, Higgs-Audio synthesizes it, and a final pass aligns speech to lip motion & \pIICircled{4} Paired before/\allowbreak{}after AV edits of the same scene are nearly unobtainable in the real world. Edited people must keep pose and identity, and \mbox{unedited regions must stay consistent} \\
\pIIPairDivider{0.15}{pairmap-en-19-26-4}{pairmap-en-19-26-5}
\pIICarry{pairmap-en-19-26-4}{pairmap-en-19-26-5}{\textbf{JoVA}}{(continued)} & \pIICircled{5} Designed proportions of four editing tasks: video-only, audio-only, joint editing, and AV reconstruction & \pIICircled{5} The task mix separates single-modality changes \mbox{from joint editing and reconstruction} \\
\pIIPairDivider{0.15}{pairmap-en-19-26-5}{pairmap-en-19-26-6}
\pIICarry{pairmap-en-19-26-5}{pairmap-en-19-26-6}{\textbf{JoVA}}{(continued)} & \pIICircled{6} The benchmark is strictly deduplicated against training data with zero overlap & \pIICircled{6} Risk of evaluation leakage \\
\pIIrowrule
\textbf{GenAV-1.5M}\par 2026.11 \cite{r124}\label{pairmap-en-19-27-1} & \pIICircled{1} Integrates hierarchical concepts from VGGSound, AudioSet, and Wikipedia into a source-\allowbreak{}centric taxonomy of 182 classes in 8 groups, used only as \mbox{non-\allowbreak{}exclusive retrieval targets} & \pIICircled{1}\pIICircled{6} One class per clip cannot specify all the elements a generator should reproduce \\
\pIIPairDivider{0.15}{pairmap-en-19-27-1}{pairmap-en-19-27-2}
\pIICarry{pairmap-en-19-27-1}{pairmap-en-19-27-2}{\textbf{GenAV-1.5M}}{(continued)} & \pIICircled{2} Approximately 50 queries per class, limited to HD videos of 4-20 minutes from the last 15 years, with negative regexes removing music videos, lyric videos, animation, games, etc. & \pIICircled{2} Duration, video age and search terms restrict the clips sent for verification \\
\pIIPairDivider{0.15}{pairmap-en-19-27-2}{pairmap-en-19-27-3}
\pIICarry{pairmap-en-19-27-2}{pairmap-en-19-27-3}{\textbf{GenAV-1.5M}}{(continued)} & \pIICircled{3} PyScene\allowbreak{}Detect splits scenes, taking 10-s clips at beginning/\allowbreak{}middle/\allowbreak{}end, HSV inter-frame differences \mbox{remove static videos and slideshows} & \pIICircled{3} Still frames cannot show how \mbox{an action unfolds} \\
\pIIPairDivider{0.15}{pairmap-en-19-27-3}{pairmap-en-19-27-4}
\pIICarry{pairmap-en-19-27-3}{pairmap-en-19-27-4}{\textbf{GenAV-1.5M}}{(continued)} & \pIICircled{4} \textbf{Three verification stages}: PE\_AV checks whether audio-text retrieval ranks the noun-and-verb prompt in the top 5. Video-text retrieval checks the noun prompt against its top 5. SAM Audio removes speech or music where appropriate, and Qwen3-Omni checks the proposed link between sound and action, allowing delays such as thunder after lightning. The authors report about one quarter of the cost of running the large model on all clips & \pIICircled{4} About 72\% of the web clips contain narration or background music, so audible content may not match the visible event. Calling large models on all data is too costly. Reserves the costly model check for clips that pass \mbox{the retrieval tests} \\
\pIIPairDivider{0.15}{pairmap-en-19-27-4}{pairmap-en-19-27-5}
\pIICarry{pairmap-en-19-27-4}{pairmap-en-19-27-5}{\textbf{GenAV-1.5M}}{(continued)} & \pIICircled{5} Greedy dispersed selection keeps at most 10 clips per source video, 95:5 train/test split at the source-\allowbreak{}video level & \pIICircled{5} Clips from one long video can dominate a class or leak across splits \\
\pIIPairDivider{0.15}{pairmap-en-19-27-5}{pairmap-en-19-27-6}
\pIICarry{pairmap-en-19-27-5}{pairmap-en-19-27-6}{\textbf{GenAV-1.5M}}{(continued)} & \pIICircled{6} \textbf{Two-stage captions}: Qwen3-\allowbreak{}Omni-\allowbreak{}Thinking classifies elements as shared AV, audio-only, or visual-only based on undenoised raw audio \ensuremath{\rightarrow} Qwen3-\allowbreak{}Instruct writes factual captions from inputs with speech transcripts removed & \pIICircled{6} Captions tend to repeat dialogue or \mbox{confuse modality attribution} \\
\pIIPairDivider{0.15}{pairmap-en-19-27-6}{pairmap-en-19-27-7}
\pIICarry{pairmap-en-19-27-6}{pairmap-en-19-27-7}{\textbf{GenAV-1.5M}}{(continued)} & \pIICircled{7} Two experts spot-check approximately 100 samples per class in a Gradio panel, iteratively calibrating prompts, vocabularies, and thresholds & \pIICircled{7} Checking examples by class can reveal errors in the prompts or thresholds \\
\pIIrowrule
\textbf{EgoAVU}\par 2026.02 \cite{r147}\label{pair-en-19-28-0} & \pIICircled{1} Sourced from Ego4D egocentric videos and their human narrations, dropping videos without audio & \pIICircled{1} Human narrations of egocentric video describe actions only, missing ambient sounds and sounding objects \\
\pIIPairDivider{0.15}{pair-en-19-28-0}{pair-en-19-28-1}
\pIICarry{pair-en-19-28-0}{pair-en-19-28-1}{\textbf{EgoAVU}}{(continued)} & \pIICircled{2} Narration boundaries set adaptively from the average interval between adjacent timestamps, grouping \textasciitilde{}3-s \mbox{segments into 10-360-s clips} & \pIICircled{2} Narration timestamps are single points without segment boundaries \\
\pIIPairDivider{0.15}{pair-en-19-28-1}{pair-en-19-28-2}
\pIICarry{pair-en-19-28-1}{pair-en-19-28-2}{\textbf{EgoAVU}}{(continued)} & \pIICircled{3} Uni-modal captions from Qwen2.5-VL for center-frame object lists and Qwen2.\allowbreak{}5-\allowbreak{}Omni in video-only and audio-only modes, instead of joint audio-\allowbreak{}visual captioning & \pIICircled{3} Qwen2.5-Omni has a reported audio error rate of 54.3\% on joint captioning \\
\pIIPairDivider{0.15}{pair-en-19-28-2}{pair-en-19-28-3}
\pIICarry{pair-en-19-28-2}{pair-en-19-28-3}{\textbf{EgoAVU}}{(continued)} & \pIICircled{4} Uses MATTR with a window of 200 and a threshold of 0.3 to filter the bottom 25\% for static or repetitive content. The retained set contains 9,900 videos & \pIICircled{4} Repetitive footage can supply many frames without adding another event \\
\pIIPairDivider{0.15}{pair-en-19-28-3}{pair-en-19-28-4}
\pIICarry{pair-en-19-28-3}{pair-en-19-28-4}{\textbf{EgoAVU}}{(continued)} & \pIICircled{5} Llama-70B builds a JSON graph distinguishing objects involved in the interaction from background objects, and foreground sounds from background sounds. It combines the graph with the existing narration to \mbox{describe both sound and action} & \pIICircled{5} Direct prompting confuses sound sources and the order of actions. The reported error rate falls from 41.0\% to 10.5\% with \mbox{the revised procedure} \\
\pIIPairDivider{0.15}{pair-en-19-28-4}{pair-en-19-28-5}
\pIICarry{pair-en-19-28-4}{pair-en-19-28-5}{\textbf{EgoAVU}}{(continued)} & \pIICircled{6} EgoAVU-\allowbreak{}Instruct contains about 3M training samples for 5 tasks: sound-\allowbreak{}source association, segment narration, dense narration, temporal reasoning \mbox{and audio-\allowbreak{}visual hallucination} & \pIICircled{6} Separates training examples from tests of what a model can hear or see from \mbox{the wearer's viewpoint} \\
\pIIPairDivider{0.15}{pair-en-19-28-5}{pair-en-19-28-6}
\pIICarry{pair-en-19-28-5}{pair-en-19-28-6}{\textbf{EgoAVU}}{(continued)} & \pIICircled{7} People verified all 3,000 EgoAVU-\allowbreak{}Bench QA pairs in about 225 annotation hours and modified or corrected 50.8\%. The pipeline uses only open-source models & \pIICircled{7} Automatically generated content needs a trustworthy benchmark, and pipelines relying on closed models are hard to \mbox{reproduce and scale} \\
\pIIendguard
\end{longtable}\endgroup

\pIIsummary{\textbf{Summary.} AudioSet and VGGSound supply recordings or event vocabularies for localization, parsing, captioning and QA. Reusing a vocabulary does not establish that the audio is shared. A measured microphone array and a simulated room both support spatial questions, but one records the physical space and the other supplies a modeled response. Since 2023, some generation datasets have reached tens of millions of samples through filtering and model-generated text. The captions still need checks against what is audible and visible.}

\FloatBarrier
\subsection*{Chapter Summary}\phantomsection\addcontentsline{toc}{subsection}{Chapter Summary}

Audio-visual speech and scene sound share tools for cutting shots, tracking visible sources and checking synchrony. The tests differ: matching lips to a voice does not localize a sound behind the camera, and identifying a source does not establish when it sounded. AudioSet, VGGSound, VoxCeleb and LRS recur in downstream releases, making source identifiers important when checking test overlap. For spatial targets, useful references include multichannel signals, measured room responses and motion capture. For generated captions and questions, scale is not a substitute for a listening or viewing reference. When only identifiers and scripts are released, permission to use the recordings still depends on the original source.

\FloatBarrier
\section{Embodied Intelligence Data}\label{sec:3}

Embodied data supervise models to act in the physical world, centered on action labels aligned with a specific embodiment's kinematics. This chapter discusses six categories: real-robot teleoperation data record robots' observations and actions in the real world. Simulation and synthetic data generate expert demonstrations automatically in physics simulators. Human egocentric and hand-object interaction data use human hands as proxies. Cross-embodiment aggregated data package trajectories of many robots uniformly. Robot-free handheld data collect demonstrations with handheld devices isomorphic to robot end-effectors, and navigation and planning data concern high-level decisions of where to go and in what order. All six face the trade-off between physical realism and collection cost and the challenge of unified representation across embodiments and datasets.

\FloatBarrier
\subsection{Real-Robot Teleoperation and Interaction Data}\label{sec:3.1}

\FloatBarrier
\subsubsection{Embodiment-aligned action supervision: form and roles in training}\label{sec:3.1.1}

Teleoperation records an operator's command alongside the views and proprioceptive state available when a robot acts. Interfaces include VR controllers and headsets, leader-follower arms, exoskeletons, motion-\allowbreak{}capture suits, gloves and handheld grippers. Some collections use a kinematically corresponding simulator or handheld tool instead of the physical robot. The distinction matters: an end-\allowbreak{}effector displacement, a leader-arm joint target and a mobile base velocity have different meanings even if each is stored as an action vector. Ordinary web video does not supply \mbox{the controller reference}.

Trajectories executed on a real robot reflect physical contact and sensor noise. Friction, contact and deformation in a simulator are modeled rather than measured. Recent datasets add touch, six-axis force/\allowbreak{}torque, thermal imaging, millimeter-wave radar, and acoustics, extending recorded physical interaction from the visible to the felt.

Human demonstrations and scene resets make each trajectory costly to collect. Scale has grown from 7,200 trajectories in BridgeData V1~\cite{r150} and about 130,000 in RT-1~\cite{r151} to more than 310,000 in RoboMIND 2.0~\cite{r152}, but they differ in embodiment, degrees of freedom, camera setup, control frequency (3-50 Hz) and action space.

The platforms used for collection have expanded from tabletop single arms to dual arms, mobile manipulation, and humanoid whole-body control. Tasks grow from short pick-and-place to minute-long, contact-rich, long-horizon tasks. Labels become hierarchical (``task-subtask-atomic skill-frame-level state''), and failure, correction, and human-takeover trajectories begin to be recorded explicitly.

In training, these data are the core source of action supervision in the pretraining of vision-language-action (VLA) models and generalist manipulation policies. Mixed multi-task, multi-scene, multi-embodiment data let models learn general physical-interaction priors across objects, environments, and even morphologies. RT-1 and BridgeData V2~\cite{r153} both verified on real robots the scaling effect of ``data scale + task diversity'', and RT-1's ablations show that diversity of tasks and objects benefits generalization more than repeated collection of a few tasks.

Large-scale single-embodiment data (e.g., Galaxea Open-World Dataset~\cite{r154}) remove cross-embodiment differences in viewpoint and dynamics during pretraining and establish stable perception-action alignment. Co-training interaction data with a small amount of target-domain or heterogeneous-platform data (e.g., BridgeData V1, Mobile ALOHA~\cite{r155}) transfers existing priors to new scenes and platforms.

In addition, hierarchical language labels and embodied-reasoning QA augmentation (e.g., RoboCOIN~\cite{r156}, EO-Data1.5M~\cite{r157}) provide cross-level supervision for ``high-level planning-low-level execution'' architectures. Paired touch-force data (e.g., ToucHD-Force~\cite{r158}) provide explicit physical supervision for tactile representation learning, and standardized task suites and held-out sets such as ToucHD Bench and OmniAction-LIBERO let researchers evaluate under the same task definitions.

\FloatBarrier
\subsubsection{From tabletop arms to humanoids: evolution and inheritance}\label{sec:3.1.2}

EO-Data1.5M and OmniAction reuse existing data rather than collecting new trajectories. For Dexora, Table 20 follows the source paper's data table. Its introduction instead reports 3.2M frames and 177.5 h.

\begingroup\surveyTableType
\setlength{\tabcolsep}{3.4pt}\setlength{\pIIAvailable}{\dimexpr\linewidth-8\tabcolsep\relax}
\setlength{\emergencystretch}{2em}\renewcommand{\arraystretch}{1.10}
\begin{longtable}{@{}>{\RaggedRight\arraybackslash}p{0.2\pIIAvailable}>{\RaggedRight\arraybackslash}p{0.2\pIIAvailable}>{\RaggedRight\arraybackslash}p{0.2\pIIAvailable}>{\RaggedRight\arraybackslash}p{0.2\pIIAvailable}>{\RaggedRight\arraybackslash}p{0.2\pIIAvailable}@{}}
\pIIcaption{5}{Table 20.}{Real-robot teleoperation: sources and scale}\\[3pt]
\toprule\rowcolor{surveytablehead}
{\bfseries \textbf{Dataset / date}} & {\bfseries \textbf{Embodiment / platform}} & {\bfseries \textbf{Collection}} & {\bfseries \textbf{Scale}} & {\bfseries \textbf{Distinctive modalities / labels}} \\
\midrule\endfirsthead
\pIIcaption{5}{Table 20.}{Real-robot teleoperation: sources and scale (continued)}\\[2pt]
\toprule\rowcolor{surveytablehead}
{\bfseries \textbf{Dataset / date}} & {\bfseries \textbf{Embodiment / platform}} & {\bfseries \textbf{Collection}} & {\bfseries \textbf{Scale}} & {\bfseries \textbf{Distinctive modalities / labels}} \\
\midrule\endhead
\endfoot\bottomrule\endlastfoot
\textbf{BridgeData V1}\par 2021.09 \cite{r150} & WidowX \mbox{250 single arm} & VR teleoperation & 7,200 trajectories, 10 environments × 71 tasks & Multi-view RGB \\
\pIIrowrule
\textbf{RT-1}\par 2022.12 \cite{r151} & 13 mobile \mbox{manipulators from EDR} & Teleoperation & 744 instructions \mbox{and 130k trajectories} & Text paired with discrete action codes \\
\pIIrowrule
\textbf{ALOHA}\par 2023.04 \cite{r159} & Low-cost leader-follower dual arms & Teleoperated via a leader and follower & NR & 4 cameras, 50 Hz \\
\pIIrowrule
\textbf{BridgeData V2}\par 2023.08 \cite{r153} & WidowX \mbox{250 single arm} & Programmed actions and demonstrations \mbox{by VR teleoperation} & 60,096 trajectories from groups of 50,365 and 9,731, covering 24 environments and 13 skills & Language labels \mbox{for every trajectory} \\
\pIIrowrule
\textbf{Mobile ALOHA}\par 2024.01 \cite{r155} & Two arms on \mbox{a mobile base} & Whole-body motion under remote control & \textasciitilde{}50 demos per task & 16 action dimensions for the arms and base \\
\pIIrowrule
\textbf{ALOHA 2}\par 2024.05 \cite{r160} & Upgraded dual arms & Teleoperated via a leader and follower & NR & Depth cameras + \mbox{1:1 MuJoCo model} \\
\pIIrowrule
\textbf{RoboMIND 1.0}\par 2024.12 \cite{r161} & \mbox{Four robot bodies} & One interface \mbox{for several robots} & 107k demos (305.5 h, 479 tasks), incl. 30,035 sim, \textasciitilde{}5,000 failure, and \mbox{10,000 finely labeled} & Failure-\allowbreak{}reason labels and digital twin \\
\pIIrowrule
\textbf{Galaxea Open-World Dataset}\par 2025.08 \cite{r154} & Galaxea R1 \mbox{with 23 DoF} & Teleoperation & 500+ h & High-level instructions paired with subtasks \\
\pIIrowrule
\textbf{EO-Data1.5M}\par 2025.08 \cite{r157} & Recordings from AgiBot World, OXE and RoboMIND 1.0 & Reused trajectories & \textasciitilde{}1.42M samples & Interleaved sequences and QA about actions in space and time \\
\pIIrowrule
\textbf{OmniAction}\par 2025.10 \cite{r162} & Built on OXE & Reprocesses records and synthesizes \mbox{data across modalities} & 74,645 trajectories & Spoken dialogues about \mbox{the recorded context} \\
\pIIrowrule
\textbf{RoboCOIN}\par 2025.11 \cite{r156} & 15 platforms \mbox{with two arms} & Teleoperation & 421 tasks in more \mbox{than 800 subsets} & Three levels \mbox{of robot capability} \\
\pIIrowrule
\textbf{RoboMIND 2.0}\par 2025.12 \cite{r152} & Six two-arm platforms, some \mbox{on mobile bases} & Hierarchical teleoperation across \mbox{different robot bodies} & 310k+ trajectories & Tactile augmentation + 20k sim trajectories \\
\pIIrowrule
\textbf{UA-Net}\par 2025.12 \cite{r163} & Humanoid retargeted \mbox{to Unitree G1} & Tracks motion \mbox{with optical sensors} & About 20 \mbox{h of humanoid motion} & Motion conditioned on text, a path or music \\
\pIIrowrule
\textbf{Real\allowbreak{}Source-\allowbreak{}World}\par 2026.02 \cite{r164} & An isomorphic exoskeleton \mbox{controls both arms} & Teleoperation & 35 long-\allowbreak{}horizon tasks & Calibrates hand and eye and records force and torque on six axes \\
\pIIrowrule
\textbf{Touc\allowbreak{}HD-\allowbreak{}Force}\par 2026.02 \cite{r158} & Five visuotactile sensors on an xArm 6 & Arm movements generated by a program & 71 indenters & Touch-force-language \\
\pIIrowrule
\textbf{UnifoLM-WBT}\par 2026.03 \cite{r165} & Unitree G1 humanoid with 29 DoF & Whole-body motion under remote control & 213 tasks, 8 scene types & An SMPL skeleton for the human operator \\
\pIIrowrule
\textbf{AGIBOT WORLD 2026}\par 2026.04 \cite{r166} & Genie G2 \mbox{with an OmniHand} & Remote teleoperation and real-robot RL & NR & Touch / LiDAR / IMU, RL feedback labels \\
\pIIrowrule
\textbf{Dexora}\par 2026.05 \cite{r167} & 2 × AIRBOT arms and 2 × XHAND hands with 36 \mbox{DoF in total} & Exoskeleton backpack and Vision Pro finger tracking with the same interface on the physical robot and \mbox{its MuJoCo twin} & Real 10k / 40.5 h. Sim 100k / 361 h & Quality-discriminator weights and checks \mbox{on each episode} \\
\pIIrowrule
\textbf{Muse\allowbreak{}VLA-\allowbreak{}dataset}\par 2026.06 \cite{r168} & A 12-DoF XHand & Remote control with gloves and synthesis across data types & 9.6K synthetic trajectories, 1.05M frames & Thermal imaging, sound \mbox{and mmWave radar} \\
\pIIrowrule
\textbf{PrimeBot (XR-2)}\par 2026.09 \cite{r169} & A two-arm household robot and \mbox{a handheld UMI} & UMI and teleoperation, with corrections as \mbox{the robot acts} & \textasciitilde{}1,500 h including about 1,000 h in \mbox{the UMI subset} & 11 atomic skills \\
\pIIrowrule
\textbf{FineART}\par 2026.09 \cite{r170} & Stationary ALOHA & Teleoperated via a leader and follower & 40,543 episodes span 151 tasks and 1,718 hours. They carry 533,913 subtask labels & Labels supplied \mbox{entirely by people} \\
\pIIrowrule
\textbf{SharpaDex v1.0}\par 2026.10 \cite{r171} & A pair of 7-DoF arms, each with \mbox{a 22-DoF hand} & People demonstrate tasks by teleoperation & 59 tasks, 28,993 \mbox{demos, \textasciitilde{}300 h} & Joint torque, touch and two levels of text. Subtask labels cover 224,087 segments \\
\pIIrowrule
\textbf{Robo\allowbreak{}Colosseum-\allowbreak{}25K}\par 2026.11 \cite{r172} & Franka (DROID setup), bimanual YAM, \mbox{SO-101, Unitree G1} & Blind A/B policy tests across real settings and demonstrations for \mbox{the fine-tuning track} & 26,472 policy rollouts. The Open track accounts for about 831 h of robot time & Human ratings of preference, progress and difficulty, with notes \\
\pIIendguard
\end{longtable}\endgroup

\pIITableNote{RoboColosseum-25K counts mostly policy rollouts rather than human demonstrations.}

\begin{figure}[!htbp]
\centering
\includegraphics[width=\linewidth,height=.72\textheight,keepaspectratio]{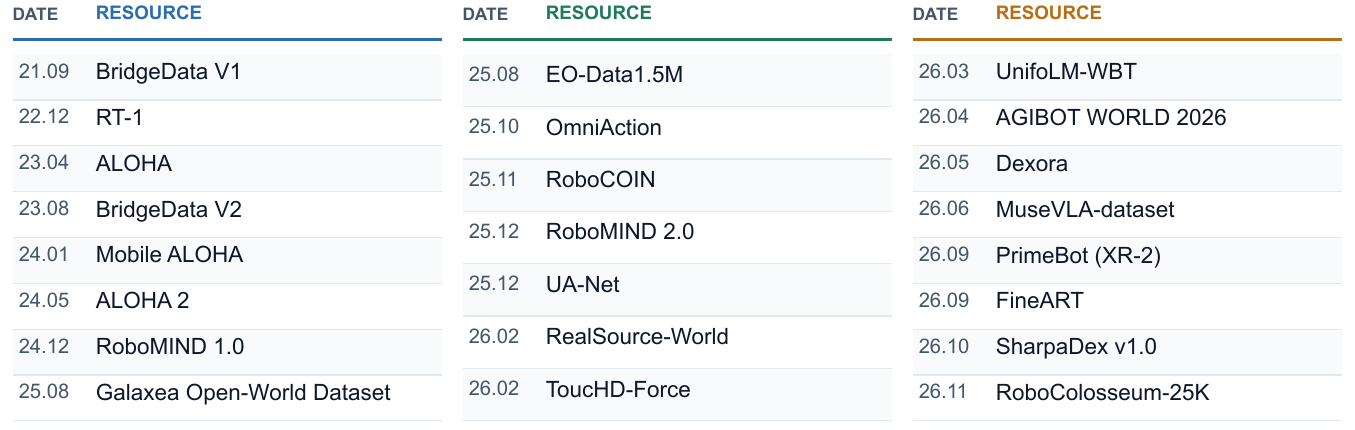}
\caption*{\textbf{Figure 29.}\enspace Real-robot teleoperation: release chronology.}
\end{figure}

\noindent Figure 29 dates the 23 collections. The four periods below distinguish shifts in what the collection hardware and supervision could support.

\pIILead{(1) Tabletop manipulation and scaling validation (2021-2023).} Early collections centered on low-cost single-arm platforms (BridgeData V1/V2), a fleet of mobile manipulators (RT-1), and a low-cost leader-follower bimanual platform (ALOHA~\cite{r159}), testing whether real-robot data can be collected at scale and bring generalization.

\pIILead{(2) Mobility and unified embodiments (2024).} Mobile ALOHA introduces a mobile base with whole-body teleoperation. ALOHA 2~\cite{r160} supports large-scale collection through ergonomics and hardware reliability. RoboMIND 1.0~\cite{r161} covers 4 heterogeneous embodiments under a unified specification and adds failure trajectories and digital twins.

\pIILead{(3) Semantic enrichment and cross-embodiment integration (2025).} The focus shifts from collecting more trajectories to giving trajectories richer semantics and structure, including EO-Data1.5M's spatiotemporal reasoning QA and interleaved sequences, OmniAction~\cite{r162}'s omni-modal contextual instructions, RoboCOIN's hierarchical capability-pyramid labels, and the mobile manipulation and touch introduced by RoboMIND 2.0. UA-Net~\cite{r163} targets humanoid whole-body motion with text-, trajectory-, and music-conditioned motion data.

\pIILead{(4) Whole-body motion, sensing and distributed collection (2026).} UnifoLM-WBT~\cite{r165} records humanoid whole-body teleoperation. Touc\allowbreak{}HD-\allowbreak{}Force and Muse\allowbreak{}VLA-\allowbreak{}dataset~\cite{r168} add physical signals such as touch, force, heat, sound or radar. PrimeBot~\cite{r169} includes handheld UMI collection, discussed in Section 3.5. AGIBOT WORLD 2026~\cite{r166} and PrimeBot retain real-robot RL experience and human corrections. FineART~\cite{r170} instead provides dense subtask labels written entirely by people.

Dexora~\cite{r167} and RoboColosseum-25K~\cite{r172}, added in 2026, represent two further trends. Dexora uses hybrid teleoperation, using an exoskeleton backpack for the arms plus Vision Pro finger tracking, to collect 36-DoF bimanual dexterous data with one interface on both the real robot and an isomorphic MuJoCo digital twin, with simulation supplying scale and the real robot supplying realism. RoboColosseum-25K no longer centers on demonstrations. Instead it releases the entire process of distributed in-the-wild policy evaluation, including autonomous policy rollouts, evaluators' preference judgments, and progress scores, as data.

Figure 30 names the source, the receiving project and the input in each reported relationship. A recorded demonstration, a teleoperation design and an extra dataset used only for policy training are distinct. Sharing a hardware vendor alone establishes none of these transfers.

\begin{figure}[!htbp]
\centering
\includegraphics[width=\linewidth,height=.72\textheight,keepaspectratio]{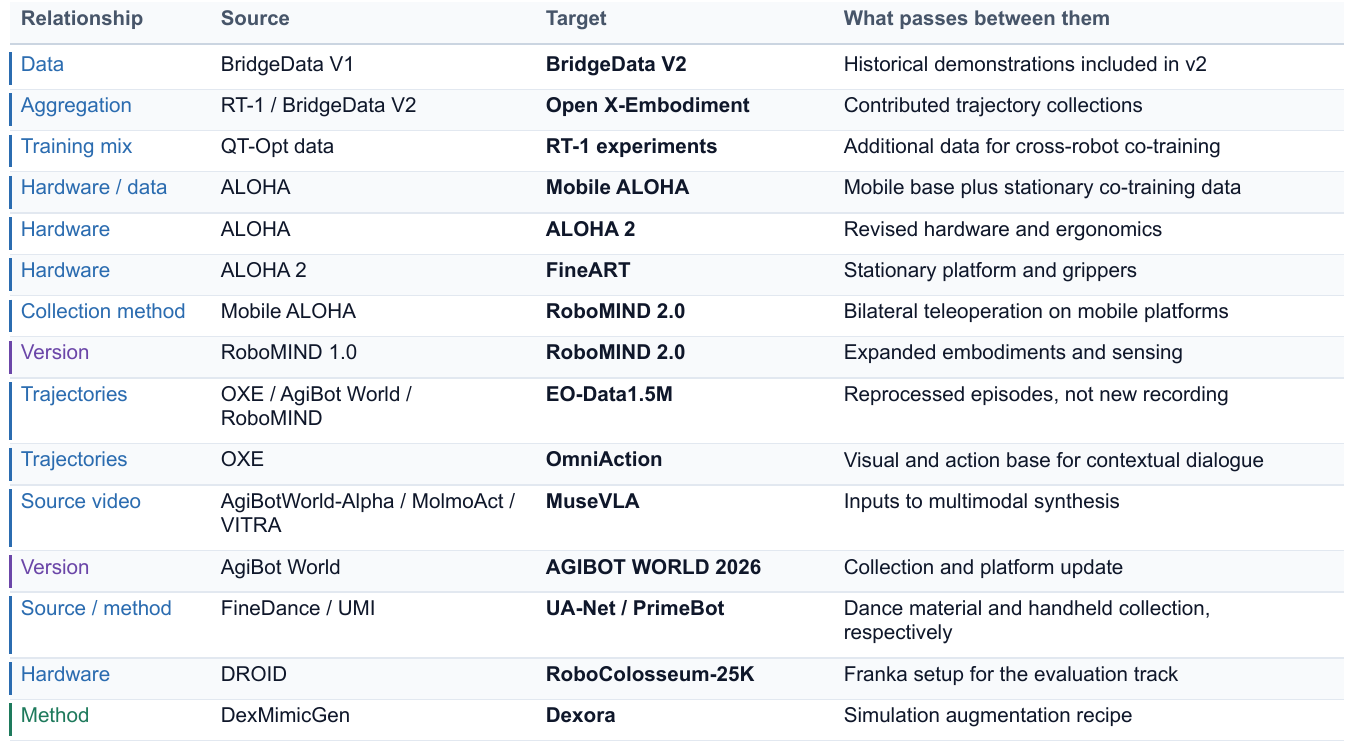}
\caption*{\textbf{Figure 30.}\enspace Real-robot teleoperation: source and method relationships.}
\end{figure}

The diagram does not infer an edge for Galaxea Open-World Dataset, RoboCOIN, RealSource-World, ToucHD-Force or UnifoLM-WBT from the use of a common robot platform.

\begin{pIIBranches}
\item \textbf{The BridgeData lineage}: BridgeData V2 expanded the earlier Bridge dataset. Its 60,096 trajectories across 24 environments include 50,365 human demonstrations and 9,731 scripted trajectories. These are totals for v2, not counts added to v1. BridgeData V2 also contributed data to Open X-Embodiment (OXE) in RLDS/\allowbreak{}TFDS format.
\item \textbf{The ALOHA lineage}: Mobile ALOHA adds a mobile base to the ALOHA leader-follower dual arms and co-trains 825 static ALOHA trajectories with mobile data. ALOHA 2 systematically upgrades ALOHA's hardware, ergonomics, and simulation. FineART's Trossen Stationary ALOHA with ALOHA 2 grippers inherits ALOHA 2 hardware. RoboMIND 2.0 adopts ``Mobile ALOHA-style bilateral teleoperation + physical cart navigation'' on the AgileX mobile version and Tianyi base, inheriting Mobile ALOHA's collection workflow.
\item \textbf{OXE aggregation and re-processing}: RT-1 and BridgeData V2 are both components of OXE. RT-1 also mixed in heterogeneous Kuka QT-Opt bin-picking data. OXE in turn feeds downstream re-processed datasets: EO-Data1.5M uses AgiBot World, OXE, and RoboMIND 1.0 as raw trajectory sources to build embodied reasoning QA and interleaved sequences. OmniAction selects 74,645 trajectories from OXE as its action and visual base and generates multimodal dialogue grounded in the selected trajectories.
\item \textbf{The RoboMIND lineage}: RoboMIND 2.0 upgrades RoboMIND 1.0, expanding from 4 embodiments to 6 dual-arm platforms and adding mobile manipulation and tactile data. RoboMIND 1.0 is also a raw source of EO-Data1.5M.
\item \textbf{The AgiBot World lineage}: AGIBOT WORLD 2026 upgrades the original million-scale real-robot dataset, switching the platform from G1 to Genie G2 and the collection protocol from fixed scripted demonstrations to free collection. AgiBotWorld-Alpha, together with MolmoAct and VITRA, supplies RGB manipulation videos to MuseVLA-dataset's cross-modal synthesis pipeline.
\item \textbf{The UMI handheld workflow}: PrimeBot (XR-2)~\cite{r169}'s roughly 1,000-hour in-the-wild subset comes from encoder-free bimanual handheld UMI, following ``robot-free handheld collection + visual-inertial trajectory reconstruction'' (see Section 3.5).
\end{pIIBranches}

\pIILead{Independently built datasets:} Galaxea Open-World Dataset, RoboCOIN, RealSource-World~\cite{r164}, ToucHD-Force, and UnifoLM-WBT inherit no data or collection protocol from the above and were built independently for their own embodiments and goals. Apart from dance data introduced from FineDance, UA-Net consists entirely of self-collected optical motion-capture data.

\pIILead{Dependencies of the newly added datasets:} the Franka track of RoboColosseum-25K adopts the DROID hardware setup described in Section 3.4, and both fine-tune-track teleoperated demonstrations and evaluation rollouts are released in LeRobot v3.0. Dexora borrows DexMimicGen's simulation-augmentation recipe (Section 3.2) and converts real and simulated data uniformly into LIBERO-2.1 format.

\FloatBarrier
\subsubsection{The seven-stage teleoperation pipeline}\label{sec:3.1.3}

\begin{figure}[!htbp]
\centering
\includegraphics[width=\linewidth,height=.72\textheight,keepaspectratio]{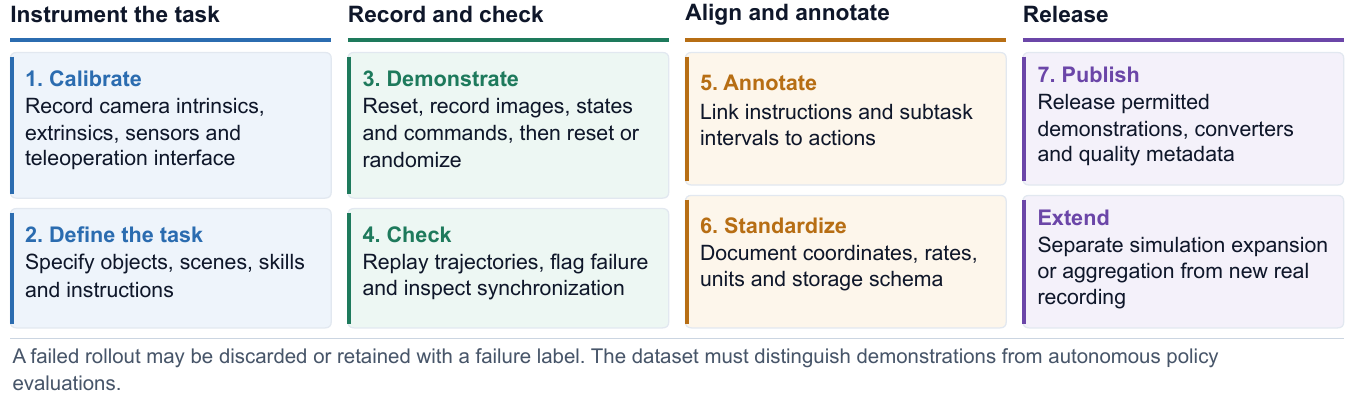}
\caption*{\textbf{Figure 31.}\enspace Real-robot teleoperation: construction workflow.}
\end{figure}

Summarizing the construction of these datasets yields the seven-stage common pipeline shown in Figure 31:

\pIILead{(1) Platform setup and calibration.} The robot embodiment and teleoperation interface are selected first, followed by sensor deployment and calibration. Embodiments range from low-cost tabletop single arms (WidowX 250) and mobile manipulators (EDR) to leader-follower bimanual platforms (the ALOHA series), wheeled dual-arm robots (AgileX, RS-02, X2W, Genie G2), and full-size humanoids (Tiangong, Unitree G1). Teleoperation interfaces mainly include VR controllers/\allowbreak{}headsets, isomorphic leader-follower arms, exoskeletons, full-body motion capture, and data gloves. Sensors usually include a multi-view array of global and wrist cameras plus proprioceptive signals such as joint angles, end-effector poses, and gripper opening, with some datasets adding depth cameras, six-axis force sensors, or tactile sensors. A shared clock aligns sensor timestamps, and calibration specifies both camera intrinsics and camera poses.

\pIILead{(2) Task and scene design.} Pick-and-place, pushing, pulling, tool use and interaction with articulated or deformable objects require different assets. Projects select kitchens, homes, offices, supermarkets or factories to match the task. Instructions commonly name a verb and its object or target. Repeating frequent skills increases their coverage, while reserving tasks for rarer skills changes the distribution being collected.

\pIILead{(3) Teleoperated demonstration collection.} Each trajectory follows a loop of ``reset \ensuremath{\rightarrow} trigger recording \ensuremath{\rightarrow} synchronized recording \ensuremath{\rightarrow} scene reset'': the robot returns to a preset initial pose, the operator signals the start (e.g., by closing the leader gripper), and multi-view images, proprioceptive states, and action commands are recorded synchronously at a fixed control frequency. After each trajectory, the operator adjusts target object poses, distractors, camera views, or lighting according to guidelines to prevent policies from memorizing absolute coordinates or fixed scenes.

\pIILead{(4) Quality control.} Operators can discard drops or jams during collection. Replay checks timing and repeatability, while automatic rules flag missing frames, delays or motion-limit violations. Human review addresses a different question: whether contact is plausible and the task actually finishes. A drop, a timing error and an unsuccessful task are different reasons to reject or repeat a recording.

\pIILead{(5) Semantic annotation.} Each trajectory has at least one task-level language instruction. Newer datasets also split long trajectories into subtask or atomic-skill segments with time-stamped natural-language descriptions, usually segmented and pre-labeled by vision-language models and then refined by humans.

\pIILead{(6) Processing and format standardization.} This includes multimodal timestamp alignment, image compression (JPEG or MP4 streams), definition of action and state dimensions, and computation of normalization statistics such as means and variances, finally packaging data in common formats such as HDF5, RLDS/\allowbreak{}TFDS, or LeRobot (Parquet + MP4 + JSON metadata) for ACT, Diffusion Policy, and various VLA training frameworks.

\pIILead{(7) Release and extension.} Data and format-conversion toolchains are released. Some datasets also build 1:1 digital-twin scenes to generate aligned simulated trajectories, or merge data into aggregated datasets such as OXE for cross-dataset joint pretraining.

Step (3) in Figure 31 describes human teleoperation. BridgeData V2 also contains scripted-policy data, and ToucHD-Force uses programmatic arm interaction. UA-Net uses optical motion capture, while the UMI subset of PrimeBot records human demonstrations with a handheld tool. AGIBOT WORLD 2026 and PrimeBot also retain human takeovers during policy deployment. EO-Data1.5M and OmniAction instead start with existing trajectories and add semantic or multimodal annotations at step (5). They do not repeat the physical capture, but inherited recordings can still require quality checks.

RoboColosseum-25K records rollouts of the evaluated policies rather than expert demonstrations. People prepare the scene, issue an instruction and score the outcome. The resulting trajectories support evaluation and preference modeling, including the study of failed actions.

\FloatBarrier
\subsubsection{What real-robot collections record and test}\label{sec:3.1.4}

\begingroup\surveyTableType
\setlength{\tabcolsep}{3.4pt}\setlength{\pIIAvailable}{\dimexpr\linewidth-4\tabcolsep\relax}
\setlength{\emergencystretch}{2em}\renewcommand{\arraystretch}{1.10}
\begin{longtable}{@{}>{\RaggedRight\arraybackslash}p{0.15\pIIAvailable}>{\RaggedRight\arraybackslash}p{0.5\pIIAvailable}>{\RaggedRight\arraybackslash}p{0.35\pIIAvailable}@{}}
\pIIcaption{3}{Table 21.}{Real-robot teleoperation: construction choices and trade-offs}\\[3pt]
\toprule\rowcolor{surveytablehead}
{\bfseries \textbf{Dataset / date}} & {\bfseries \textbf{Specific modifications}} & {\bfseries \textbf{Problems addressed}} \\
\midrule\endfirsthead
\pIIcaption{3}{Table 21.}{Real-robot teleoperation: construction choices and trade-offs (continued)}\\[2pt]
\toprule\rowcolor{surveytablehead}
{\bfseries \textbf{Dataset / date}} & {\bfseries \textbf{Specific modifications}} & {\bfseries \textbf{Problems addressed}} \\
\midrule\endhead
\endfoot\bottomrule\endlastfoot
\textbf{BridgeData V1}\par 2021.09 \cite{r150}\label{pair-en-21-1-0} & \pIICircled{1} The standardized platform costs under US\$3,600. An Oculus Quest 2 controls the 6-DoF WidowX 250s \mbox{arm through VR} & \pIICircled{1} Lowers the barrier to real-robot data collection with an easily reproduced \mbox{and extended platform} \\
\pIIPairDivider{0.15}{pair-en-21-1-0}{pair-en-21-1-1}
\pIICarry{pair-en-21-1-0}{pair-en-21-1-1}{\textbf{BridgeData V1}}{(continued)} & \pIICircled{2} 3-5 concurrent viewpoints per session, including a randomly placed camera on a flexible mount & \pIICircled{2} Multiple views act as natural data augmentation, improving viewpoint robustness \\
\pIIPairDivider{0.15}{pair-en-21-1-1}{pair-en-21-1-2}
\pIICarry{pair-en-21-1-1}{pair-en-21-1-2}{\textbf{BridgeData V1}}{(continued)} & \pIICircled{3} High-\allowbreak{}frequency spatial perturbation: every 5-25 trajectories, the toy kitchen position, camera angles, and distractor positions are randomized by hand, with collection at different times and lighting & \pIICircled{3} Prevents imitation policies from memorizing absolute object coordinates and strengthens domain invariance \mbox{of visual features} \\
\pIIPairDivider{0.15}{pair-en-21-1-2}{pair-en-21-1-3}
\pIICarry{pair-en-21-1-2}{pair-en-21-1-3}{\textbf{BridgeData V1}}{(continued)} & \pIICircled{4} Indexes 71 tasks across 10 environments by domain and task ID. The environments comprise 4 toy kitchens, 5 toy sinks and 1 real kitchen & \pIICircled{4} Breaks overfitting to a single scene \\
\pIIPairDivider{0.15}{pair-en-21-1-3}{pair-en-21-1-4}
\pIICarry{pair-en-21-1-3}{pair-en-21-1-4}{\textbf{BridgeData V1}}{(continued)} & \pIICircled{5} Proposes the ``bridge data'' training approach: co-training with a small amount of target-\allowbreak{}scene data, for example 50 demonstrations, conditioned on \mbox{task ID or goal image} & \pIICircled{5} Robots need much data to transfer to new scenes and tasks. Average success roughly doubles in experiments \\
\pIIrowrule
\textbf{RT-1}\par 2022.12 \cite{r151}\label{pair-en-21-2-0} & \pIICircled{1} A fleet of 13 EDR mobile manipulators collects concurrently in a dedicated Robot Classroom over 17 months & \pIICircled{1} Real-world robot data are hard to accumulate at scale \\
\pIIPairDivider{0.15}{pair-en-21-2-0}{pair-en-21-2-1}
\pIICarry{pair-en-21-2-0}{pair-en-21-2-1}{\textbf{RT-1}}{(continued)} & \pIICircled{2} Semi-\allowbreak{}automatic human-robot collection: software draws instructions from a task pool and prompts operators how to reset and randomize the table, and the mobile base navigates \mbox{to workstations automatically} & \pIICircled{2} Reduces human intervention and raises per-\allowbreak{}trajectory collection efficiency \\
\pIIPairDivider{0.15}{pair-en-21-2-1}{pair-en-21-2-2}
\pIICarry{pair-en-21-2-1}{pair-en-21-2-2}{\textbf{RT-1}}{(continued)} & \pIICircled{3} ``Verb + noun'' instructions are bound at collection time. 744 training instructions are organized into \mbox{8 skill categories} & \pIICircled{3} Pairs a task instruction with actions across scenes rather than training a separate policy \mbox{in each setting} \\
\pIIPairDivider{0.15}{pair-en-21-2-2}{pair-en-21-2-3}
\pIICarry{pair-en-21-2-2}{pair-en-21-2-3}{\textbf{RT-1}}{(continued)} & \pIICircled{4} The 11-dimensional action has 7 arm components, 3 base components and 1 mode switch. Each continuous component is discretized uniformly into 256 action tokens & \pIICircled{4} Encodes the robot commands as targets for sequence prediction by a Transformer \\
\pIIPairDivider{0.15}{pair-en-21-2-3}{pair-en-21-2-4}
\pIICarry{pair-en-21-2-3}{pair-en-21-2-4}{\textbf{RT-1}}{(continued)} & \pIICircled{5} Mixes in simulation data and heterogeneous Kuka IIWA (QT-Opt) data with aligned action spaces & \pIICircled{5} Tests whether aligned action fields let the same training setup use recordings \mbox{from different robots} \\
\pIIPairDivider{0.15}{pair-en-21-2-4}{pair-en-21-2-5}
\pIICarry{pair-en-21-2-4}{pair-en-21-2-5}{\textbf{RT-1}}{(continued)} & \pIICircled{6} In the reported ablation, varying the tasks helped more than collecting additional repetitions of a single task & \pIICircled{6} Guides allocation of collection budgets when total data are limited \\
\pIIPairDivider{0.15}{pair-en-21-2-5}{pair-en-21-2-6}
\pIICarry{pair-en-21-2-5}{pair-en-21-2-6}{\textbf{RT-1}}{(continued)} & \pIICircled{7} Two additional real kitchens (Kitchen1/2) are set \mbox{aside for evaluation} & \pIICircled{7} Tests zero-shot generalization and robustness in unseen real environments \\
\pIIrowrule
\textbf{ALOHA}\par 2023.04 \cite{r159}\label{pair-en-21-3-0} & \pIICircled{1} A bimanual leader-follower setup costs about US\$20,000. Widow\allowbreak{}X/\allowbreak{}Viper\allowbreak{}X leaders control ViperX 300 followers with a 1:1 joint-space mapping & \pIICircled{1} Captures the contact and motion of both arms throughout an extended task \\
\pIIPairDivider{0.15}{pair-en-21-3-0}{pair-en-21-3-1}
\pIICarry{pair-en-21-3-0}{pair-en-21-3-1}{\textbf{ALOHA}}{(continued)} & \pIICircled{2} Custom 3D-printed parts: transparent finger grippers, spring-\allowbreak{}assisted leader handles, and table mounts & \pIICircled{2} Low-cost arms lack stiffness, grippers lack precision, and grippers \mbox{occlude the view} \\
\pIIPairDivider{0.15}{pair-en-21-3-1}{pair-en-21-3-2}
\pIICarry{pair-en-21-3-1}{pair-en-21-3-2}{\textbf{ALOHA}}{(continued)} & \pIICircled{3} 4 cameras, one at each wrist, one above and one in front & \pIICircled{3} Captures local contact detail and global bimanual coordination together \\
\pIIPairDivider{0.15}{pair-en-21-3-2}{pair-en-21-3-3}
\pIICarry{pair-en-21-3-2}{pair-en-21-3-3}{\textbf{ALOHA}}{(continued)} & \pIICircled{4} Closing the leader gripper physically triggers recording. Sampling at 50 Hz & \pIICircled{4} Closely spaced samples preserve changes in contact that can occur within \mbox{one manipulation step} \\
\pIIPairDivider{0.15}{pair-en-21-3-3}{pair-en-21-3-4}
\pIICarry{pair-en-21-3-3}{pair-en-21-3-4}{\textbf{ALOHA}}{(continued)} & \pIICircled{5} action records leader-arm target joint angles rather than the follower's actual state & \pIICircled{5} Prevents force-\allowbreak{}feedback errors during follower collisions from \mbox{corrupting action labels} \\
\pIIPairDivider{0.15}{pair-en-21-3-4}{pair-en-21-3-5}
\pIICarry{pair-en-21-3-4}{pair-en-21-3-5}{\textbf{ALOHA}}{(continued)} & \pIICircled{6} replay\_\allowbreak{}episodes.\allowbreak{}py replays action sequences \mbox{to verify reproducibility} & \pIICircled{6} Checks timestamp alignment accuracy \\
\pIIPairDivider{0.15}{pair-en-21-3-5}{pair-en-21-3-6}
\pIICarry{pair-en-21-3-5}{pair-en-21-3-6}{\textbf{ALOHA}}{(continued)} & \pIICircled{7} Z-score normalization at loading time, with action-\allowbreak{}chunk labels cut by fixed windows (e.g., k = 100) & \pIICircled{7} Pauses, jitter, and non-\allowbreak{}Markovian behavior in human demonstrations \\
\pIIPairDivider{0.15}{pair-en-21-3-6}{pair-en-21-3-7}
\pIICarry{pair-en-21-3-6}{pair-en-21-3-7}{\textbf{ALOHA}}{(continued)} & \pIICircled{8} Simulated tasks collect both scripted-\allowbreak{}policy and \mbox{human teleoperated demonstrations} & \pIICircled{8} Compares how algorithms fit multimodal stochastic human actions \\
\pIIrowrule
\textbf{BridgeData V2}\par 2023.08 \cite{r153}\label{pair-en-21-4-0} & \pIICircled{1} A standardized platform costing about US\$4,000 that can be procured and assembled within two weeks. Control at 5 Hz & \pIICircled{1} High barrier to reproduction in academia \\
\pIIPairDivider{0.15}{pair-en-21-4-0}{pair-en-21-4-1}
\pIICarry{pair-en-21-4-0}{pair-en-21-4-1}{\textbf{BridgeData V2}}{(continued)} & \pIICircled{2} Views: a fixed over-\allowbreak{}the-\allowbreak{}shoulder RGB-D main view + 2 external RGB cameras whose poses are randomly adjusted during collection + a later-added wrist camera & \pIICircled{2} Forces robustness to camera extrinsic changes and adds depth and local detail \mbox{for fine grasping} \\
\pIIPairDivider{0.15}{pair-en-21-4-1}{pair-en-21-4-2}
\pIICarry{pair-en-21-4-1}{pair-en-21-4-2}{\textbf{BridgeData V2}}{(continued)} & \pIICircled{3} 24 environments × 13 skills, adding articulated-\allowbreak{}object manipulation, deformable-\allowbreak{}object manipulation, and sweeping granular media with tools & \pIICircled{3} A narrow skill set limits transfer to other objects and environments \\
\pIIPairDivider{0.15}{pair-en-21-4-2}{pair-en-21-4-3}
\pIICarry{pair-en-21-4-2}{pair-en-21-4-3}{\textbf{BridgeData V2}}{(continued)} & \pIICircled{4} Frequently changes target poses and injects irrelevant distractors within the same task & \pIICircled{4} Models memorize scene layouts \mbox{and ignore instructions} \\
\pIIPairDivider{0.15}{pair-en-21-4-3}{pair-en-21-4-4}
\pIICarry{pair-en-21-4-3}{pair-en-21-4-4}{\textbf{BridgeData V2}}{(continued)} & \pIICircled{5} Dual-track collection: 50,365 human teleoperated demonstrations + 9,731 trajectories collected automatically \mbox{by scripted policies} & \pIICircled{5} Expands object-\allowbreak{}combination diversity and action-\allowbreak{}distribution coverage at low cost \\
\pIIPairDivider{0.15}{pair-en-21-4-4}{pair-en-21-4-5}
\pIICarry{pair-en-21-4-4}{pair-en-21-4-5}{\textbf{BridgeData V2}}{(continued)} & \pIICircled{6} All trajectories have natural-\allowbreak{}language labels, usable for both goal-image and language conditioning & \pIICircled{6} One dataset supports multiple conditioning formats and can train VLAs directly \\
\pIIPairDivider{0.15}{pair-en-21-4-5}{pair-en-21-4-6}
\pIICarry{pair-en-21-4-5}{pair-en-21-4-6}{\textbf{BridgeData V2}}{(continued)} & \pIICircled{7} OXE includes the collection with fields in the RLDS \mbox{and TFDS formats} & \pIICircled{7} Lowers the engineering cost of cross-\allowbreak{}dataset joint pretraining \\
\pIIrowrule
\textbf{Mobile ALOHA}\par 2024.01 \cite{r155}\label{pair-en-21-5-0} & \pIICircled{1} Integrates leader-follower dual arms on an AgileX Tracer differential base, about US\$32,000 in total & \pIICircled{1} Tabletop manipulation lacks mobility \\
\pIIPairDivider{0.15}{pair-en-21-5-0}{pair-en-21-5-1}
\pIICarry{pair-en-21-5-0}{pair-en-21-5-1}{\textbf{Mobile ALOHA}}{(continued)} & \pIICircled{2} Whole-body teleoperation: the operator is tethered to the base at the waist, back-\allowbreak{}driving its wheels while walking, with velocity commands recorded & \pIICircled{2} Bimanual fine manipulation and base motion are hard to control synchronously \\
\pIIPairDivider{0.15}{pair-en-21-5-1}{pair-en-21-5-2}
\pIICarry{pair-en-21-5-1}{pair-en-21-5-2}{\textbf{Mobile ALOHA}}{(continued)} & \pIICircled{3} Onboard large battery and laptop enable fully wireless collection and serve as counterweight & \pIICircled{3} Cables tether mobile collection, and the robot may tip when lifting heavy objects \\
\pIIPairDivider{0.15}{pair-en-21-5-2}{pair-en-21-5-3}
\pIICarry{pair-en-21-5-2}{pair-en-21-5-3}{\textbf{Mobile ALOHA}}{(continued)} & \pIICircled{4} The 16 action dimensions comprise 14 arm joints and 2 velocities for linear and angular base motion & \pIICircled{4} Unified representation of manipulation \mbox{and locomotion actions} \\
\pIIPairDivider{0.15}{pair-en-21-5-3}{pair-en-21-5-4}
\pIICarry{pair-en-21-5-3}{pair-en-21-5-4}{\textbf{Mobile ALOHA}}{(continued)} & \pIICircled{5} Co-training with 825 static ALOHA trajectories: the static front camera is dropped to align 3 views, base dimensions are zero-padded, sampling is 1:1, and only mobile-data statistics are used for normalization & \pIICircled{5} Heterogeneous platform data differ in views and action dimensions. Mobile manipulation data are scarce. Success rises \mbox{by up to 90\%} \\
\pIIPairDivider{0.15}{pair-en-21-5-4}{pair-en-21-5-5}
\pIICarry{pair-en-21-5-4}{pair-en-21-5-5}{\textbf{Mobile ALOHA}}{(continued)} & \pIICircled{6} Only 50 demonstrations are needed per task & \pIICircled{6} Reduces data requirements for long-\allowbreak{}horizon complex tasks \\
\pIIrowrule
\textbf{ALOHA 2}\par 2024.05 \cite{r160}\label{pair-en-21-6-0} & \pIICircled{1} Leader gripper actuation force reduced from 14.68 N to 0.84 N. Follower grip force increased from 12.8 \mbox{N to 27.9 N} & \pIICircled{1} Long collection sessions fatigue operators' hands, and small or heavy objects are \mbox{not grasped stably} \\
\pIIPairDivider{0.15}{pair-en-21-6-0}{pair-en-21-6-1}
\pIICarry{pair-en-21-6-0}{pair-en-21-6-1}{\textbf{ALOHA 2}}{(continued)} & \pIICircled{2} Passive gravity compensation with springs and pulleys replaces rubber bands, letting the leader arm \mbox{hover without power} & \pIICircled{2} Safety risks of sudden violent leader-arm motion from aging rubber bands \mbox{or software faults} \\
\pIIPairDivider{0.15}{pair-en-21-6-1}{pair-en-21-6-2}
\pIICarry{pair-en-21-6-1}{pair-en-21-6-2}{\textbf{ALOHA 2}}{(continued)} & \pIICircled{3} Switches to Intel RealSense D405 global-\allowbreak{}shutter cameras with wider field of view and depth & \pIICircled{3} Rolling-\allowbreak{}shutter artifacts in fast motion, limited field of view, and no depth \\
\pIIPairDivider{0.15}{pair-en-21-6-2}{pair-en-21-6-3}
\pIICarry{pair-en-21-6-2}{pair-en-21-6-3}{\textbf{ALOHA 2}}{(continued)} & \pIICircled{4} Simplified frame supporting human-robot collaboration & \pIICircled{4} The frame occupies table space, limiting human-robot interaction and large props \\
\pIIPairDivider{0.15}{pair-en-21-6-3}{pair-en-21-6-4}
\pIICarry{pair-en-21-6-3}{pair-en-21-6-4}{\textbf{ALOHA 2}}{(continued)} & \pIICircled{5} System identification builds a 1:1 MuJoCo model of the real robot, combined with GSO assets, so the same leader arms can teleoperate the simulation & \pIICircled{5} Generates many diverse simulated demonstrations quickly at low cost \\
\pIIPairDivider{0.15}{pair-en-21-6-4}{pair-en-21-6-5}
\pIICarry{pair-en-21-6-4}{pair-en-21-6-5}{\textbf{ALOHA 2}}{(continued)} & \pIICircled{6} Software migrated to ROS 2. Tasks\_\allowbreak{}config.\allowbreak{}yaml configures tasks and auto\_\allowbreak{}record.\allowbreak{}sh saves, increments indices, and resets automatically for batch collection & \pIICircled{6} Moves task selection and recording bookkeeping into the collection scripts \\
\pIIrowrule
\textbf{RoboMIND 1.0}\par 2024.12 \cite{r161}\label{pair-en-21-7-0} & \pIICircled{1} Uses a shared teleoperation and sensing specification on 4 platforms: Franka, UR-5e, AgileX dual arms and the Tiangong humanoid with five-finger hands & \pIICircled{1} Naively pooling heterogeneous multi-\allowbreak{}institution data causes inconsistency and hampers cross-\allowbreak{}embodiment transfer \\
\pIIPairDivider{0.15}{pair-en-21-7-0}{pair-en-21-7-1}
\pIICarry{pair-en-21-7-0}{pair-en-21-7-1}{\textbf{RoboMIND 1.0}}{(continued)} & \pIICircled{2} Tasks designed by hierarchy and skill complexity: atomic skills on single-arm platforms, long-\allowbreak{}horizon multi-stage tasks on dual-\allowbreak{}arm/\allowbreak{}humanoid platforms & \pIICircled{2} The same instruction can require different movements from robots \mbox{with different bodies} \\
\pIIPairDivider{0.15}{pair-en-21-7-1}{pair-en-21-7-2}
\pIICarry{pair-en-21-7-1}{pair-en-21-7-2}{\textbf{RoboMIND 1.0}}{(continued)} & \pIICircled{3} Explicitly includes about 5,000 failure trajectories with specific failure-\allowbreak{}reason labels & \pIICircled{3} Success-\allowbreak{}only data cannot support failure reflection and correction training \\
\pIIPairDivider{0.15}{pair-en-21-7-2}{pair-en-21-7-3}
\pIICarry{pair-en-21-7-2}{pair-en-21-7-3}{\textbf{RoboMIND 1.0}}{(continued)} & \pIICircled{4} Three-level QC: quick screening \ensuremath{\rightarrow} frame-\allowbreak{}by-\allowbreak{}frame review \ensuremath{\rightarrow} anomaly flagging and categorized archiving & \pIICircled{4} Jitter, redundant regrasping, and sensor frame drops in teleoperation \\
\pIIPairDivider{0.15}{pair-en-21-7-3}{pair-en-21-7-4}
\pIICarry{pair-en-21-7-3}{pair-en-21-7-4}{\textbf{RoboMIND 1.0}}{(continued)} & \pIICircled{5} Fine-\allowbreak{}grained labels for 10,000 successful trajectories via Gemini automatic temporal segmentation and pre-\allowbreak{}labeling + manual refinement under five guidelines & \pIICircled{5} Long-\allowbreak{}horizon manipulation lacks stage-level language supervision \\
\pIIPairDivider{0.15}{pair-en-21-7-4}{pair-en-21-7-5}
\pIICarry{pair-en-21-7-4}{pair-en-21-7-5}{\textbf{RoboMIND 1.0}}{(continued)} & \pIICircled{6} 1:1 digital twins in Isaac Sim generate approximately 30,035 simulated trajectories & \pIICircled{6} High marginal cost of real collection \mbox{and hard-\allowbreak{}to-\allowbreak{}reproduce evaluation} \\
\pIIPairDivider{0.15}{pair-en-21-7-5}{pair-en-21-7-6}
\pIICarry{pair-en-21-7-5}{pair-en-21-7-6}{\textbf{RoboMIND 1.0}}{(continued)} & \pIICircled{7} Stores metadata, camera parameters, leader and follower signals, and observations in a common HDF5 hierarchy. Supplies conversion tools for LeRobot & \pIICircled{7} Unified reading of cross-\allowbreak{}embodiment data and integration \mbox{with mainstream training} \\
\pIIrowrule
\textbf{Galaxea Open-World Dataset}\par 2025.08 \cite{r154}\label{pair-en-21-8-0} & \pIICircled{1} Records over 500 hours from fixed viewpoints on the Galaxea R1. Its 23 DoF comprise two 6-DoF arms, two 1-DoF grippers, a 3-DoF torso \mbox{and a 6-DoF omnidirectional base} & \pIICircled{1} Viewpoint and dynamics vary across robots. In the reported ablation, cross-embodiment pretraining alone improved little over training from scratch \\
\pIIPairDivider{0.15}{pair-en-21-8-0}{pair-en-21-8-1}
\pIICarry{pair-en-21-8-0}{pair-en-21-8-1}{\textbf{Galaxea Open-World Dataset}}{(continued)} & \pIICircled{2} Supplies a high-level instruction together with descriptions of its subtasks & \pIICircled{2} Provides cross-level supervision for a dual-system ``slow planning + fast execution'' architecture, improving instruction following \mbox{and few-shot generalization} \\
\pIIPairDivider{0.15}{pair-en-21-8-1}{pair-en-21-8-2}
\pIICarry{pair-en-21-8-1}{pair-en-21-8-2}{\textbf{Galaxea Open-World Dataset}}{(continued)} & \pIICircled{3} Positioned as single-\allowbreak{}embodiment pretraining data, used separately from cross-\allowbreak{}embodiment open data & \pIICircled{3} Lets models specialize in R1's whole-body coordination \mbox{and perception-action alignment} \\
\pIIrowrule
\textbf{EO-Data1.5M}\par 2025.08 \cite{r157}\label{pair-en-21-9-0} & \pIICircled{1} Collects no new trajectories but re-\allowbreak{}processes about 2.1 million existing trajectories from AgiBot World, OXE, and RoboMIND 1.0 & \pIICircled{1} Raw control data contain only vision-action pairs without semantic \mbox{or spatial labels} \\
\pIIPairDivider{0.15}{pair-en-21-9-0}{pair-en-21-9-1}
\pIICarry{pair-en-21-9-0}{pair-en-21-9-1}{\textbf{EO-Data1.5M}}{(continued)} & \pIICircled{2} K-means clustering on visual-\allowbreak{}backbone features for balanced sampling, then manual re-checking in a visual interface to remove redundancy, plus \mbox{multi-view sample selection} & \pIICircled{2} Redundant samples from repeated collection of single tasks in fixed environments \\
\pIIPairDivider{0.15}{pair-en-21-9-1}{pair-en-21-9-2}
\pIICarry{pair-en-21-9-1}{pair-en-21-9-2}{\textbf{EO-Data1.5M}}{(continued)} & \pIICircled{3} Humans + VLMs split long videos into subtask segments and generate action descriptions & \pIICircled{3} A single video-level instruction does not identify the subtask in progress \\
\pIIPairDivider{0.15}{pair-en-21-9-2}{pair-en-21-9-3}
\pIICarry{pair-en-21-9-2}{pair-en-21-9-3}{\textbf{EO-Data1.5M}}{(continued)} & \pIICircled{4} VLMs propose questions and answers. Reviewers select or rewrite them across 12 reasoning types: 7 temporal \mbox{and 5 spatial} & \pIICircled{4} Robots lack reasoning supervision for physical common sense, task planning, failure detection, and spatial grounding \\
\pIIPairDivider{0.15}{pair-en-21-9-3}{pair-en-21-9-4}
\pIICarry{pair-en-21-9-3}{pair-en-21-9-4}{\textbf{EO-Data1.5M}}{(continued)} & \pIICircled{5} Rules filter malformed coordinates/\allowbreak{}boxes, and an LLM disambiguates and rewrites semantics & \pIICircled{5} Models overfit fixed templates \\
\pIIPairDivider{0.15}{pair-en-21-9-4}{pair-en-21-9-5}
\pIICarry{pair-en-21-9-4}{pair-en-21-9-5}{\textbf{EO-Data1.5M}}{(continued)} & \pIICircled{6} Images, reasoning QA, and action chunks are interleaved chronologically into three formats: interleaved temporal reasoning, interleaved spatial reasoning, and \mbox{interleaved free dialogue} & \pIICircled{6} General multimodal reasoning is disconnected from low-level control. Builds a causal chain of ``planning guides action, \mbox{outcome informs reasoning''} \\
\pIIPairDivider{0.15}{pair-en-21-9-5}{pair-en-21-9-6}
\pIICarry{pair-en-21-9-5}{pair-en-21-9-6}{\textbf{EO-Data1.5M}}{(continued)} & \pIICircled{7} Uses the same six fields across 17 subsets and about 1.42 million samples: source, conversation, image, action, \mbox{state and action\_is\_pad} & \pIICircled{7} Lets heterogeneous data directly train VLAs with a unified architecture \\
\pIIrowrule
\textbf{OmniAction}\par 2025.10 \cite{r162}\label{pair-en-21-10-0} & \pIICircled{1} Defines a triple data structure (C, I, A): user turns are audio, robot turns are text, and [ACT] marks \mbox{the action trigger} & \pIICircled{1} People rarely give explicit commands. Robots must infer and confirm intent from speech, ambient sound, and vision \\
\pIIPairDivider{0.15}{pair-en-21-10-0}{pair-en-21-10-1}
\pIICarry{pair-en-21-10-0}{pair-en-21-10-1}{\textbf{OmniAction}}{(continued)} & \pIICircled{2} Selects 74,645 trajectories from OXE as the action and visual base, GPT-4o rewrites atomic instructions into 6 types of contextual dialogues that omit the target instruction words, extends them with 2-4 rounds of human-robot confirmation, and checks intent consistency & \pIICircled{2} Gives robots proactive clarification and closed-loop interaction while keeping generated dialogue intent faithful to \mbox{the original action} \\
\pIIPairDivider{0.15}{pair-en-21-10-1}{pair-en-21-10-2}
\pIICarry{pair-en-21-10-1}{pair-en-21-10-2}{\textbf{OmniAction}}{(continued)} & \pIICircled{3} Multiple TTS engines and voice cloning supply 5,096 voices. CTC alignment places interruptions and overlaps. [Sound] anchors mark nonverbal events. The mix uses 2,482 sound events and 640 ambient sounds across a \mbox{range of SNRs} & \pIICircled{3} Text-only instructions lose intonation, emotion, and pauses, and lack \mbox{real acoustic environments} \\
\pIIPairDivider{0.15}{pair-en-21-10-2}{pair-en-21-10-3}
\pIICarry{pair-en-21-10-2}{pair-en-21-10-3}{\textbf{OmniAction}}{(continued)} & \pIICircled{4} Human sampling evaluates intent recoverability and phenomenon fidelity, with 98.7\% agreement & \pIICircled{4} Reliability of synthetic data \\
\pIIPairDivider{0.15}{pair-en-21-10-3}{pair-en-21-10-4}
\pIICarry{pair-en-21-10-3}{pair-en-21-10-4}{\textbf{OmniAction}}{(continued)} & \pIICircled{5} Derives Omni\allowbreak{}Action-\allowbreak{}LIBERO-\allowbreak{}TTS with 240 tasks and Omni\allowbreak{}Action-\allowbreak{}LIBERO-\allowbreak{}Real recorded by 10 volunteers & \pIICircled{5} Simulation lacked omni-modal contextual instruction evaluation and tests of robustness to real voices, accents, and noise \\
\pIIrowrule
\textbf{RoboCOIN}\par 2025.11 \cite{r156}\label{pair-en-21-11-0} & \pIICircled{1} Organizes 421 bimanual tasks along ``bimanual coordination × object variability'', unifying 36-39 cross-\allowbreak{}platform action verbs and a 432-class object vocabulary & \pIICircled{1} Tasks were listed flatly, and trajectories from different hardware could \mbox{not be compared} \\
\pIIPairDivider{0.15}{pair-en-21-11-0}{pair-en-21-11-1}
\pIICarry{pair-en-21-11-0}{pair-en-21-11-1}{\textbf{RoboCOIN}}{(continued)} & \pIICircled{2} CoRobot uses DataCollect for acquisition, then DataConvert. DataForge handles QC and labeling before passing the records to DataManage & \pIICircled{2} Messy formats and uneven quality across 15 platforms and many institutions \\
\pIIPairDivider{0.15}{pair-en-21-11-1}{pair-en-21-11-2}
\pIICarry{pair-en-21-11-1}{pair-en-21-11-2}{\textbf{RoboCOIN}}{(continued)} & \pIICircled{3} Robot Trajectory Markup Language (RTML) uses YAML for global constraints on workspace, velocity, acceleration, smoothness and duration and for local constraints by stage. The filters reject about 35.3\% of trajectories & \pIICircled{3} Manual QC is costly and inconsistent, RTML filtering raises average task \mbox{success by 23\%} \\
\pIIPairDivider{0.15}{pair-en-21-11-2}{pair-en-21-11-3}
\pIICarry{pair-en-21-11-2}{pair-en-21-11-3}{\textbf{RoboCOIN}}{(continued)} & \pIICircled{4} At trajectory level, object detections and an LLM describe the task. At segment level, kinematic rules and a VLM identify left- and right-hand substeps. At frame level, kinematics supplies end-\allowbreak{}effector trajectory, velocity, acceleration \mbox{and gripper state} & \pIICircled{4} A single text label cannot support temporal reasoning and arm division in long bimanual tasks. Three-level supervision raises long-\allowbreak{}horizon success from \mbox{20\% to 70\%} \\
\pIIPairDivider{0.15}{pair-en-21-11-3}{pair-en-21-11-4}
\pIICarry{pair-en-21-11-3}{pair-en-21-11-4}{\textbf{RoboCOIN}}{(continued)} & \pIICircled{5} Atomized storage by ``embodiment × task'' into 800+ sub-\allowbreak{}datasets, searchable and downloadable via \mbox{pip install robocoin} & \pIICircled{5} Large multi-\allowbreak{}embodiment data are hard to obtain on demand \\
\pIIrowrule
\textbf{RoboMIND 2.0}\par 2025.12 \cite{r152}\label{pair-en-21-12-0} & \pIICircled{1} Expands to 6 dual-arm platforms, introducing wheeled mobile bases and Tashan tactile sensors for the first time across 12,000 tactile-augmented sequences & \pIICircled{1} Version 1.0 was limited to static tabletop manipulation without mobile manipulation \mbox{or contact-\allowbreak{}force sensing} \\
\pIIPairDivider{0.15}{pair-en-21-12-0}{pair-en-21-12-1}
\pIICarry{pair-en-21-12-0}{pair-en-21-12-1}{\textbf{RoboMIND 2.0}}{(continued)} & \pIICircled{2} Hierarchical heterogeneous teleoperation: HACTS low-cost leader-follower mapping, Mobile ALOHA-style bilateral teleoperation + physical cart navigation, VR spatial motion capture + controller-\allowbreak{}driven base, and full-body mocap \mbox{suits driving humanoids} & \pIICircled{2} Large dynamics differences across embodiments. No single teleoperation \mbox{scheme fits all} \\
\pIIPairDivider{0.15}{pair-en-21-12-1}{pair-en-21-12-2}
\pIICarry{pair-en-21-12-1}{pair-en-21-12-2}{\textbf{RoboMIND 2.0}}{(continued)} & \pIICircled{3} 759 tasks, 129 atomic skills, and 1,139+ objects, adding special scenarios such as logistics sorting, hazardous-\allowbreak{}environment inspection, \mbox{and physical/\allowbreak{}chemical experiments} & \pIICircled{3} Models struggle with unstructured environments and tasks demanding contact \mbox{force and precision} \\
\pIIPairDivider{0.15}{pair-en-21-12-2}{pair-en-21-12-3}
\pIICarry{pair-en-21-12-2}{pair-en-21-12-3}{\textbf{RoboMIND 2.0}}{(continued)} & \pIICircled{4} QC focuses on bimanual timestamp synchronization, tactile force drift, and base velocity continuity, with proprioception aligned in a unified frame & \pIICircled{4} Checks whether sensor signals refer to the same event across robot platforms \\
\pIIPairDivider{0.15}{pair-en-21-12-3}{pair-en-21-12-4}
\pIICarry{pair-en-21-12-3}{pair-en-21-12-4}{\textbf{RoboMIND 2.0}}{(continued)} & \pIICircled{5} To fit the MIND-2 hierarchical dual-system architecture, long mobile-\allowbreak{}manipulation trajectories are segmented into stages with subgoal language labels & \pIICircled{5} Separate supervision for high-level planners and low-level executors \\
\pIIPairDivider{0.15}{pair-en-21-12-4}{pair-en-21-12-5}
\pIICarry{pair-en-21-12-4}{pair-en-21-12-5}{\textbf{RoboMIND 2.0}}{(continued)} & \pIICircled{6} Releases USD digital-\allowbreak{}twin scenes, URDF models, and sensor configurations for 12 sub-\allowbreak{}datasets, plus 20,000 \mbox{aligned simulated trajectories} & \pIICircled{6} A long task requires more than replay of a single action to assess transfer to hardware \\
\pIIrowrule
\textbf{UA-Net}\par 2025.12 \cite{r163}\label{pair-en-21-13-0} & \pIICircled{1} Compiles 1,400 action verbs, 1.8× the coverage reported for HumanML3D. Graded scripts specify the actions, and behaviors are indexed in lexical order & \pIICircled{1} Earlier motion datasets have few verbs and narrow semantic coverage \\
\pIIPairDivider{0.15}{pair-en-21-13-0}{pair-en-21-13-1}
\pIICarry{pair-en-21-13-0}{pair-en-21-13-1}{\textbf{UA-Net}}{(continued)} & \pIICircled{2} 48 OptiTrack cameras at 120 Hz in a 10 × 8 × 4 m space with 43 reflective markers plus extra markers on hands and feet, 10 professional performers with consistent height and build and dance training & \pIICircled{2} Retains end-effector pose and foot-contact measurements while reducing differences in body \mbox{proportions between performers} \\
\pIIPairDivider{0.15}{pair-en-21-13-1}{pair-en-21-13-2}
\pIICarry{pair-en-21-13-1}{pair-en-21-13-2}{\textbf{UA-Net}}{(continued)} & \pIICircled{3} Motion Matching expands 20 minutes of flat-ground walking into 10+ hours: multi-\allowbreak{}dimensional features, gait-cycle slicing, top-5 retrieval sampling with history penalties, SLERP/cubic transitions, and IK to lock support feet & \pIICircled{3} Recording many walking paths directly is too costly. Avoids repetitive motions \mbox{and foot sliding} \\
\pIIPairDivider{0.15}{pair-en-21-13-2}{pair-en-21-13-3}
\pIICarry{pair-en-21-13-2}{pair-en-21-13-3}{\textbf{UA-Net}}{(continued)} & \pIICircled{4} Integrates text-\allowbreak{}to-\allowbreak{}motion, trajectory-\allowbreak{}to-\allowbreak{}motion, and music-\allowbreak{}to-\allowbreak{}motion using 376 FineDance sequences for \mbox{the music condition} & \pIICircled{4} Provides separate conditions for control from text, a trajectory or a piece of music \\
\pIIPairDivider{0.15}{pair-en-21-13-3}{pair-en-21-13-4}
\pIICarry{pair-en-21-13-3}{pair-en-21-13-4}{\textbf{UA-Net}}{(continued)} & \pIICircled{5} GMR retargets to Unitree G1 with 29 DoF, explicitly adding self-\allowbreak{}collision avoidance, joint limits, and balance constraints in optimization, with manual verification of foot contact, CoM trajectory, and physical executability & \pIICircled{5} Retargeting checks joint limits, balance and self-collision for the G1. These checks do not replace a rollout on \mbox{the physical robot} \\
\pIIrowrule
\textbf{Real\allowbreak{}Source-\allowbreak{}World}\par 2026.02 \cite{r164}\label{pair-en-21-14-0} & \pIICircled{1} Isomorphic exoskeleton leader arms identical in structure to the followers, with 1:1 joint mapping that skips inverse kinematics and end-to-end control latency \mbox{below 10 ms} & \pIICircled{1} Singularity errors and computation \mbox{latency of IK} \\
\pIIPairDivider{0.15}{pair-en-21-14-0}{pair-en-21-14-1}
\pIICarry{pair-en-21-14-0}{pair-en-21-14-1}{\textbf{Real\allowbreak{}Source-\allowbreak{}World}}{(continued)} & \pIICircled{2} All cameras triggered and timestamped at nanosecond level by a global hardware clock, with frame-drop rate below 0.5\% under fast motion & \pIICircled{2} Desynchronization and frame drops across cameras under fast motion \\
\pIIPairDivider{0.15}{pair-en-21-14-1}{pair-en-21-14-2}
\pIICarry{pair-en-21-14-1}{pair-en-21-14-2}{\textbf{Real\allowbreak{}Source-\allowbreak{}World}}{(continued)} & \pIICircled{3} Hand-eye calibration of each robot before shipping. Each trajectory comes with camera intrinsics, distortion, and hand-eye extrinsics in camera.json & \pIICircled{3} Lack of geometric calibration hinders spatial reasoning and cross-view alignment \\
\pIIPairDivider{0.15}{pair-en-21-14-2}{pair-en-21-14-3}
\pIICarry{pair-en-21-14-2}{pair-en-21-14-3}{\textbf{Real\allowbreak{}Source-\allowbreak{}World}}{(continued)} & \pIICircled{4} A 71-dim proprioceptive state including dual-arm end-\allowbreak{}effector 6-axis force/\allowbreak{}torque, joint velocities, \mbox{and joint accelerations} & \pIICircled{4} Provides force signals for bimanual fine manipulation and force-\allowbreak{}control policies \\
\pIIPairDivider{0.15}{pair-en-21-14-3}{pair-en-21-14-4}
\pIICarry{pair-en-21-14-3}{pair-en-21-14-4}{\textbf{Real\allowbreak{}Source-\allowbreak{}World}}{(continued)} & \pIICircled{5} 35 long-\allowbreak{}horizon tasks in real kitchens, meeting rooms, convenience stores, homes, and factory lines, systematically varying object properties, background lighting, and initial poses within each task & \pIICircled{5} Single lab tabletops generalize poorly \\
\pIIPairDivider{0.15}{pair-en-21-14-4}{pair-en-21-14-5}
\pIICarry{pair-en-21-14-4}{pair-en-21-14-5}{\textbf{Real\allowbreak{}Source-\allowbreak{}World}}{(continued)} & \pIICircled{6} Atomic-\allowbreak{}skill start/end segmentation + language descriptions in sub\_tasks.jsonl, with 8 PASS/FAIL QC indicators and a 1-5 success score & \pIICircled{6} Long tasks lack fine supervision and transparent quality information for filtering \\
\pIIPairDivider{0.15}{pair-en-21-14-5}{pair-en-21-14-6}
\pIICarry{pair-en-21-14-5}{pair-en-21-14-6}{\textbf{Real\allowbreak{}Source-\allowbreak{}World}}{(continued)} & \pIICircled{7} Organizes records by task in LeRobot v2.1. Version 1.3 of the collection adds 5 long tasks lasting about \mbox{5 minutes each} & \pIICircled{7} Eases per-task download, fixes data defects, and gradually extends task duration \\
\pIIrowrule
\textbf{Touc\allowbreak{}HD-\allowbreak{}Force}\par 2026.02 \cite{r158}\label{pair-en-21-15-0} & \pIICircled{1} Mounts five tactile imagers on a common base: GelSight Mini, DIGIT, DuraGel, marker-\allowbreak{}based DM-Tac W and spherical GelStereo BioTip. A six-axis sensor on the xArm 6 end-\allowbreak{}effector supplies the reference 3D force & \pIICircled{1} Tactile representation learning lacks explicit physical supervision of 3D contact force in the normal and shear directions \\
\pIIPairDivider{0.15}{pair-en-21-15-0}{pair-en-21-15-1}
\pIICarry{pair-en-21-15-0}{pair-en-21-15-1}{\textbf{Touc\allowbreak{}HD-\allowbreak{}Force}}{(continued)} & \pIICircled{2} Uses 71 3D-printed indenters and reserves 10 for ToucHD Bench. Seven of the 10 train the probe. The other 3 are unseen at test time & \pIICircled{2} Held-out indenters test whether 3D force prediction transfers to shapes not used to \mbox{fit the probe} \\
\pIIPairDivider{0.15}{pair-en-21-15-1}{pair-en-21-15-2}
\pIICarry{pair-en-21-15-1}{pair-en-21-15-2}{\textbf{Touc\allowbreak{}HD-\allowbreak{}Force}}{(continued)} & \pIICircled{3} Programmatic collection of continuous dynamic motions ``press \ensuremath{\rightarrow} slide in four directions \ensuremath{\rightarrow} lift'', additionally tracking 3D surface markers on the spherical sensor & \pIICircled{3} Existing force datasets contain only vertical presses without tangential deformation \\
\pIIPairDivider{0.15}{pair-en-21-15-2}{pair-en-21-15-3}
\pIICarry{pair-en-21-15-2}{pair-en-21-15-3}{\textbf{Touc\allowbreak{}HD-\allowbreak{}Force}}{(continued)} & \pIICircled{4} Text descriptions for each sample form Touch-Force-Language data, with atomic actions segmented automatically from changes in three-axis force & \pIICircled{4} Multimodal alignment and action-\allowbreak{}semantic matching. Usable \mbox{jointly with ToucHD-Sim} \\
\pIIPairDivider{0.15}{pair-en-21-15-3}{pair-en-21-15-4}
\pIICarry{pair-en-21-15-3}{pair-en-21-15-4}{\textbf{Touc\allowbreak{}HD-\allowbreak{}Force}}{(continued)} & \pIICircled{5} Preprocessing subtracts contact-\allowbreak{}free background frames and computes inter-frame force increments \ensuremath{\Delta}F & \pIICircled{5} Differences in intrinsic background textures of sensors. Supervises both absolute force and instantaneous force change \\
\pIIrowrule
\textbf{UnifoLM-WBT}\par 2026.03 \cite{r165}\label{pair-en-21-16-0} & \pIICircled{1} Collected with the 29-DoF Unitree G1, which retains floating-\allowbreak{}base dynamics, rather than fixed-base arms & \pIICircled{1} Coupled learning of locomotion, whole-body balance, and dexterous manipulation in open environments lacks real-robot data \\
\pIIPairDivider{0.15}{pair-en-21-16-0}{pair-en-21-16-1}
\pIICarry{pair-en-21-16-0}{pair-en-21-16-1}{\textbf{UnifoLM-WBT}}{(continued)} & \pIICircled{2} Records the same task with three end-\allowbreak{}effectors: the BrainCo and Inspire five-finger hands and the \mbox{Dex1 two-finger gripper} & \pIICircled{2} Enables comparing fault tolerance and generalization \mbox{across end-\allowbreak{}effector morphologies} \\
\pIIPairDivider{0.15}{pair-en-21-16-1}{pair-en-21-16-2}
\pIICarry{pair-en-21-16-1}{pair-en-21-16-2}{\textbf{UnifoLM-WBT}}{(continued)} & \pIICircled{3} 213 loco-\allowbreak{}manipulation-\allowbreak{}coupled tasks in 8 scene types such as bedrooms, kitchens, logistics, and shops, requiring fine manipulation while moving, turning, or squatting & \pIICircled{3} Fixed tabletop grasping data cannot reflect the two-way physical constraints between locomotion and manipulation \\
\pIIPairDivider{0.15}{pair-en-21-16-2}{pair-en-21-16-3}
\pIICarry{pair-en-21-16-2}{pair-en-21-16-3}{\textbf{UnifoLM-WBT}}{(continued)} & \pIICircled{4} The field action.frame\_axis records the axis-angle pose of all 24 SMPL joints in every frame from V3.0 onward & \pIICircled{4} Lowers preprocessing cost for transferring human video motion to robots \mbox{and cross-\allowbreak{}morphology imitation} \\
\pIIPairDivider{0.15}{pair-en-21-16-3}{pair-en-21-16-4}
\pIICarry{pair-en-21-16-3}{pair-en-21-16-4}{\textbf{UnifoLM-WBT}}{(continued)} & \pIICircled{5} The 36-dimensional state contains base position, its orientation quaternion and 29 joint angles & \pIICircled{5} Fully records dynamics such as walking, stepping, and CoM compensation \\
\pIIPairDivider{0.15}{pair-en-21-16-4}{pair-en-21-16-5}
\pIICarry{pair-en-21-16-4}{pair-en-21-16-5}{\textbf{UnifoLM-WBT}}{(continued)} & \pIICircled{6} LeRobot v3.0 with streaming loading. One repository per task, named by embodiment, mode, \mbox{end-\allowbreak{}effector, and task} & \pIICircled{6} No need to download everything at once. Subsets can be filtered by \mbox{end-\allowbreak{}effector or scene} \\
\pIIrowrule
\textbf{AGIBOT WORLD 2026}\par 2026.04 \cite{r166}\label{pair-en-21-17-0} & \pIICircled{1} The Genie G2 moves its base, head and waist, including rotation, lift and pitch. OmniHand hands use force control during collection. The platform synchronizes 9 visual streams with touch, LiDAR and IMU data & \pIICircled{1} Contact-rich tasks depend on the physical response of the object, while mobile manipulation also requires room for the base to move \\
\pIIPairDivider{0.15}{pair-en-21-17-0}{pair-en-21-17-1}
\pIICarry{pair-en-21-17-0}{pair-en-21-17-1}{\textbf{AGIBOT WORLD 2026}}{(continued)} & \pIICircled{2} Beyond-\allowbreak{}line-\allowbreak{}of-\allowbreak{}sight first-\allowbreak{}person teleoperation lets collectors control robots across regions in real time & \pIICircled{2} Remote teleoperation lets one team collect in several regions without \mbox{traveling to each site} \\
\pIIPairDivider{0.15}{pair-en-21-17-1}{pair-en-21-17-2}
\pIICarry{pair-en-21-17-1}{pair-en-21-17-2}{\textbf{AGIBOT WORLD 2026}}{(continued)} & \pIICircled{3} Free-\allowbreak{}collection protocol: no fixed scripts. Procedures adapt in real time to occlusion, clutter, lighting fluctuation, \mbox{and dynamic interference} & \pIICircled{3} Unscripted collection includes changes of plan that a fixed demonstration \mbox{script would omit} \\
\pIIPairDivider{0.15}{pair-en-21-17-2}{pair-en-21-17-3}
\pIICarry{pair-en-21-17-2}{pair-en-21-17-3}{\textbf{AGIBOT WORLD 2026}}{(continued)} & \pIICircled{4} Collection phases target imitation learning, diverse interactions, real-robot RL and embodied reasoning. The RL phase mixes expert demonstrations, successful and failed policy rollouts, and real-time human takeovers & \pIICircled{4} Expert-only demonstrations lack failure and correction experience \\
\pIIPairDivider{0.15}{pair-en-21-17-3}{pair-en-21-17-4}
\pIICarry{pair-en-21-17-3}{pair-en-21-17-4}{\textbf{AGIBOT WORLD 2026}}{(continued)} & \pIICircled{5} Four-level task decomposition labels + 2D boxes. Failure and correction trajectories are kept, RL feedback labels include 98,159 subtask completion states, 26,493 external disturbances, 5,795 error states, and \mbox{10,684 human interventions} & \pIICircled{5} Provides training signals for reward models, value models, progress prediction, and risk warning, \mbox{enabling autonomous correction} \\
\pIIPairDivider{0.15}{pair-en-21-17-4}{pair-en-21-17-5}
\pIICarry{pair-en-21-17-4}{pair-en-21-17-5}{\textbf{AGIBOT WORLD 2026}}{(continued)} & \pIICircled{6} Dual validation by policy training and real-robot testing, a DaaS QC pipeline, and \mbox{synchronized 1:1 digital-\allowbreak{}twin data} & \pIICircled{6} Policy training and hardware tests check the collected demonstrations. Matched digital twins also permit \mbox{paired simulation experiments} \\
\pIIrowrule
\textbf{Dexora}\par 2026.05 \cite{r167}\label{pair-en-21-22-0} & \pIICircled{1} Two 6-DoF AIRBOT arms and two 12-DoF XHAND hands give the platform 36 DoF. Four RGB streams and the joint states are recorded at 20 Hz & \pIICircled{1} Existing VLA data mostly cover dual grippers or single-arm dexterous hands, lacking bimanual high-DoF data \\
\pIIPairDivider{0.15}{pair-en-21-22-0}{pair-en-21-22-1}
\pIICarry{pair-en-21-22-0}{pair-en-21-22-1}{\textbf{Dexora}}{(continued)} & \pIICircled{2} \textbf{Hybrid teleoperation}: a custom dual-arm exoskeleton backpack maps shoulder-elbow-wrist angles directly, while Apple Vision Pro tracks fingers markerlessly, separating arm and finger control & \pIICircled{2} Visual retargeting suffers IK jitter, singularities, and drift, hindering long sessions \\
\pIIPairDivider{0.15}{pair-en-21-22-1}{pair-en-21-22-2}
\pIICarry{pair-en-21-22-1}{pair-en-21-22-2}{\textbf{Dexora}}{(continued)} & \pIICircled{3} The same teleoperation interface drives the physical robot and its MuJoCo twin. The collection contains 10k real trajectories over 40.5 h and 100k simulated trajectories over 361 h. Qwen generates simulated layouts \mbox{and success criteria} & \pIICircled{3} Real-robot data are limited, and mismatched sim and real embodiments widen the sim-to-real gap \\
\pIIPairDivider{0.15}{pair-en-21-22-2}{pair-en-21-22-3}
\pIICarry{pair-en-21-22-2}{pair-en-21-22-3}{\textbf{Dexora}}{(continued)} & \pIICircled{4} \textbf{Two-stage episode-\allowbreak{}level QC}: keeps the intersection of the smoothest 20\% by acceleration RMS and the smoothest 20\% by jerk. About 18\% remain. A collision-\allowbreak{}free open-loop replay and a motion-\allowbreak{}coverage check leave about 15\% in \mbox{the high-\allowbreak{}quality subset} & \pIICircled{4} A long pause can make a motion chunk appear smooth even when the \mbox{overall episode fails} \\
\pIIPairDivider{0.15}{pair-en-21-22-3}{pair-en-21-22-4}
\pIICarry{pair-en-21-22-3}{pair-en-21-22-4}{\textbf{Dexora}}{(continued)} & \pIICircled{5} A quality discriminator (positive-unlabeled BCE) using denoising residuals of a pretrained diffusion policy as a log-\ensuremath{\pi} proxy assigns a training weight to each demonstration & \pIICircled{5} Teleoperated demonstrations contain noise and unstable motions \\
\pIIPairDivider{0.15}{pair-en-21-22-4}{pair-en-21-22-5}
\pIICarry{pair-en-21-22-4}{pair-en-21-22-5}{\textbf{Dexora}}{(continued)} & \pIICircled{6} Unified into LIBERO-2.1 format with observation-action protocols matching the real robot, and projectable \mbox{to lower-DoF embodiments} & \pIICircled{6} Eases integration with mainstream training frameworks and reuse \mbox{on other embodiments} \\
\pIIrowrule
\textbf{Muse\allowbreak{}VLA-\allowbreak{}dataset}\par 2026.06 \cite{r168}\label{pair-en-21-18-0} & \pIICircled{1} MANUS5 data gloves control a 12-DoF XHand. The sensor suite records RGB-D, stereo thermal images, 60 GHz mmWave radar and audio from a microphone array & \pIICircled{1} Non-visual physical sensing data such as temperature, sound and mmWave radar for robots are scarce \\
\pIIPairDivider{0.15}{pair-en-21-18-0}{pair-en-21-18-1}
\pIICarry{pair-en-21-18-0}{pair-en-21-18-1}{\textbf{Muse\allowbreak{}VLA-\allowbreak{}dataset}}{(continued)} & \pIICircled{2} Tasks designed specifically around non-visual physical cues: thermal-\allowbreak{}guided grasping, acoustic localization search, and radar see-through retrieval & \pIICircled{2} The requested action cannot always be chosen from the image alone \\
\pIIPairDivider{0.15}{pair-en-21-18-1}{pair-en-21-18-2}
\pIICarry{pair-en-21-18-1}{pair-en-21-18-2}{\textbf{Muse\allowbreak{}VLA-\allowbreak{}dataset}}{(continued)} & \pIICircled{3} ``Grounded sensor images'': digital beamforming produces 2D energy heatmaps that are color-\allowbreak{}mapped, aligned to the RGB plane by an offline DLT homography, and overlaid only on target regions masked by SAM3 & \pIICircled{3} Heterogeneous sensor formats and coordinate systems are hard to fuse, and environmental clutter must be filtered \\
\pIIPairDivider{0.15}{pair-en-21-18-2}{pair-en-21-18-3}
\pIICarry{pair-en-21-18-2}{pair-en-21-18-3}{\textbf{Muse\allowbreak{}VLA-\allowbreak{}dataset}}{(continued)} & \pIICircled{4} A zero-\allowbreak{}hardware-\allowbreak{}cost cross-modal synthesis pipeline: instructions of MolmoAct, AgiBot\allowbreak{}World-\allowbreak{}Alpha, and VITRA are rewritten with a physical-\allowbreak{}attribute dictionary, GPT-5.2 extracts target descriptions, and SAM3 segmentation renders pseudo-\allowbreak{}sensor colors, synthesizing 9.6K trajectories and 1.05M frames & \pIICircled{4} Real multi-\allowbreak{}sensor collection is too costly. Synthetic data raise zero-shot success from 27.1\% to 66.7\% \\
\pIIPairDivider{0.15}{pair-en-21-18-3}{pair-en-21-18-4}
\pIICarry{pair-en-21-18-3}{pair-en-21-18-4}{\textbf{Muse\allowbreak{}VLA-\allowbreak{}dataset}}{(continued)} & \pIICircled{5} Anti-\allowbreak{}shortcut augmentation: target masks are cloned onto distractors with wrong sensor colors & \pIICircled{5} Prevents models from guessing actions from object position or appearance while ignoring sensor signals \\
\pIIPairDivider{0.15}{pair-en-21-18-4}{pair-en-21-18-5}
\pIICarry{pair-en-21-18-4}{pair-en-21-18-5}{\textbf{Muse\allowbreak{}VLA-\allowbreak{}dataset}}{(continued)} & \pIICircled{6} validity.\allowbreak{}json automatically checks the number of instances detected by SAM3 and removes abnormal trajectories. Missing frames are filled by nearest neighbor & \pIICircled{6} Detects unexpected instance counts and fills missing frames. A filled frame is not a new sensor observation \\
\pIIrowrule
\textbf{PrimeBot (XR-2)}\par 2026.09 \cite{r169}\label{pair-en-21-19-0} & \pIICircled{1} Long-\allowbreak{}horizon household tasks are decomposed into subtasks, each with a standard operating procedure (SOP) specifying the initial scene, object placement, initial robot \mbox{pose, and procedure} & \pIICircled{1} Repeated demonstrations of a long task may cover different steps if the collection protocol is not specified \\
\pIIPairDivider{0.15}{pair-en-21-19-0}{pair-en-21-19-1}
\pIICarry{pair-en-21-19-0}{pair-en-21-19-1}{\textbf{PrimeBot (XR-2)}}{(continued)} & \pIICircled{2} Cloud pipeline: local preprocessing and synchronization \ensuremath{\rightarrow} automatic cloud QC \ensuremath{\rightarrow} VLM subtask labels merged into 11 atomic skills \ensuremath{\rightarrow} final manual review & \pIICircled{2} Data consistency and labeling efficiency across robots, scenes, and operators \\
\pIIPairDivider{0.15}{pair-en-21-19-1}{pair-en-21-19-2}
\pIICarry{pair-en-21-19-1}{pair-en-21-19-2}{\textbf{PrimeBot (XR-2)}}{(continued)} & \pIICircled{3} An in-the-wild UMI subset of about 1,000 hours: purely mechanical bimanual handheld grippers without motors or encoders, recording up to 90 minutes continuously, 100+ collectors in 200+ homes handled 5,000+ garments, VI-SLAM recovers metric 6-DoF trajectories and gripper opening is estimated from wrist images. Labels identify \mbox{garments and actions} & \pIICircled{3} Fixed robot workcells lack environment and object diversity, and handheld devices are limited by weight and battery \\
\pIIPairDivider{0.15}{pair-en-21-19-2}{pair-en-21-19-3}
\pIICarry{pair-en-21-19-2}{pair-en-21-19-3}{\textbf{PrimeBot (XR-2)}}{(continued)} & \pIICircled{4} An online DAgger correction loop: multiple real robots run policies in parallel, and humans take over immediately on failure or deviation before handing control back. Takeover segments are extracted automatically and reuse the current subtask prompt without relabeling & \pIICircled{4} Offline demonstrations do not cover every state visited by the policy. In the reported folding task, success plateaus at 84\% after 120 h of expert data \\
\pIIPairDivider{0.15}{pair-en-21-19-3}{pair-en-21-19-4}
\pIICarry{pair-en-21-19-3}{pair-en-21-19-4}{\textbf{PrimeBot (XR-2)}}{(continued)} & \pIICircled{5} Offline expert and correction trajectories are mixed 1:1 by trajectory count, with correction sampling weights allocated dynamically by subtask failure rate & \pIICircled{5} Uneven trajectory lengths unbalance skill coverage under frame sampling. Concentrated reinforcement of low-success skills raises folding success from 58\% to 93\% \mbox{after three rounds} \\
\pIIrowrule
\textbf{FineART}\par 2026.09 \cite{r170}\label{pair-en-21-20-0} & \pIICircled{1} Trossen Stationary ALOHA + ALOHA 2 grippers, control at 50 Hz, joint telemetry at 300 Hz & \pIICircled{1} Provides high-\allowbreak{}temporal-\allowbreak{}resolution state information for fine bimanual manipulation \\
\pIIPairDivider{0.15}{pair-en-21-20-0}{pair-en-21-20-1}
\pIICarry{pair-en-21-20-0}{pair-en-21-20-1}{\textbf{FineART}}{(continued)} & \pIICircled{2} Four RealSense D405 cameras at 1280×720, adding a low-angle upward view to the top and two wrist views & \pIICircled{2} Contact surfaces and low-level manipulation details are easily occluded \\
\pIIPairDivider{0.15}{pair-en-21-20-1}{pair-en-21-20-2}
\pIICarry{pair-en-21-20-1}{pair-en-21-20-2}{\textbf{FineART}}{(continued)} & \pIICircled{3} Tasks average about 2.5 minutes and require several steps, including tool use, cable routing, compliant alignment, precision insertion and manipulation \mbox{of deformable objects} & \pIICircled{3} Earlier datasets focus on simple pick-\allowbreak{}and-\allowbreak{}place and under-cover \mbox{difficult long-tail skills} \\
\pIIPairDivider{0.15}{pair-en-21-20-2}{pair-en-21-20-3}
\pIICarry{pair-en-21-20-2}{pair-en-21-20-3}{\textbf{FineART}}{(continued)} & \pIICircled{4} Three teams divide the work. The first records trajectories. A separate team labels episode summaries and contiguous, non-\allowbreak{}overlapping subtasks by hand, without LLMs. The annotations contain 533,913 subtasks, about 13 per trajectory. A third team audits them & \pIICircled{4} LLM-\allowbreak{}assisted descriptions may not match physical actions, with drifting time boundaries and \mbox{ambiguous spatial references} \\
\pIIPairDivider{0.15}{pair-en-21-20-3}{pair-en-21-20-4}
\pIICarry{pair-en-21-20-3}{pair-en-21-20-4}{\textbf{FineART}}{(continued)} & \pIICircled{5} Task instructions go in meta/\allowbreak{}tasks.\allowbreak{}parquet. The frame-level fields language\_persistent and language\_events retain language that changes during an episode & \pIICircled{5} Current and next subtask boundaries can be retrieved by timestamp in training and inference, supporting hierarchical ``plan subtasks first, then generate \mbox{continuous actions'' training} \\
\pIIrowrule
\textbf{SharpaDex v1.0}\par 2026.10 \cite{r171}\label{pair-en-21-21-0} & \pIICircled{1} Human operators use two 7-DoF arms and two 22-DoF hands, with 4 RGB cameras and fingertip touch. The 59 tasks yield 28,993 demonstrations over about 300 h at 30 FPS, or 32.4M frames & \pIICircled{1} High-DoF bimanual dexterous manipulation lacks large real datasets with touch \\
\pIIPairDivider{0.15}{pair-en-21-21-0}{pair-en-21-21-1}
\pIICarry{pair-en-21-21-0}{pair-en-21-21-1}{\textbf{SharpaDex v1.0}}{(continued)} & \pIICircled{2} Synchronized 65-D joint state, action, and joint torque (58 active arm-and-hand channels plus 7 zero-padded dims), TCP state, and \mbox{observed and commanded TCP poses} & \pIICircled{2} Force control and visuo-\allowbreak{}tactile learning need complete torque and pose supervision \\
\pIIPairDivider{0.15}{pair-en-21-21-1}{pair-en-21-21-2}
\pIICarry{pair-en-21-21-1}{pair-en-21-21-2}{\textbf{SharpaDex v1.0}}{(continued)} & \pIICircled{3} Touch provided in three forms: a 60-D force/\allowbreak{}torque signal, deformation video, and raw tactile video & \pIICircled{3} Different tactile representations \mbox{suit different models} \\
\pIIPairDivider{0.15}{pair-en-21-21-2}{pair-en-21-21-3}
\pIICarry{pair-en-21-21-2}{pair-en-21-21-3}{\textbf{SharpaDex v1.0}}{(continued)} & \pIICircled{4} Each demonstration has a global task description, time-\allowbreak{}aligned subtask descriptions across 224,087 segments, and \mbox{45 skill labels} & \pIICircled{4} Supports language-\allowbreak{}conditioned and hierarchical policies \mbox{and subtask-\allowbreak{}aware evaluation} \\
\pIIPairDivider{0.15}{pair-en-21-21-3}{pair-en-21-21-4}
\pIICarry{pair-en-21-21-3}{pair-en-21-21-4}{\textbf{SharpaDex v1.0}}{(continued)} & \pIICircled{5} Tasks span rearrangement, articulated objects, assembly, tool use, deformables, packaging, cleaning, \mbox{and long-\allowbreak{}horizon manipulation} & \pIICircled{5} Includes interaction beyond picking up and placing a rigid object \\
\pIIPairDivider{0.15}{pair-en-21-21-4}{pair-en-21-21-5}
\pIICarry{pair-en-21-21-4}{pair-en-21-21-5}{\textbf{SharpaDex v1.0}}{(continued)} & \pIICircled{6} Exports the same records in LeRobot v3.0 and v2.1. The exports do not add new demonstrations & \pIICircled{6} Users can load the records with either supported version of the training software \\
\pIIrowrule
\textbf{Robo\allowbreak{}Colosseum-\allowbreak{}25K}\par 2026.11 \cite{r172}\label{pair-en-21-23-0} & \pIICircled{1} Comes from a distributed in-the-wild policy-\allowbreak{}evaluation platform rather than demonstration collection: open VLAs and API-\allowbreak{}LLM-\allowbreak{}driven policies run on Franka (DROID setup), bimanual YAM, SO-101, and Unitree G1, \mbox{recording 26,472 rollouts} & \pIICircled{1} Real-world evaluation of robot policies is fragmented and incomparable, lacking large-scale rollout data \mbox{with human assessments} \\
\pIIPairDivider{0.15}{pair-en-21-23-0}{pair-en-21-23-1}
\pIICarry{pair-en-21-23-0}{pair-en-21-23-1}{\textbf{Robo\allowbreak{}Colosseum-\allowbreak{}25K}}{(continued)} & \pIICircled{2} In the Open track, evaluators set up a scene with local objects and give a natural-\allowbreak{}language instruction. Two anonymous policies run from the same starting state in a blind A/B comparison. Evaluators score progress from 0 to 100, success, win/\allowbreak{}loss/\allowbreak{}tie preference and difficulty from 1 to 10, and record notes & \pIICircled{2} Raw win rates are confounded by task difficulty, and comparability must hold \mbox{across diverse environments} \\
\pIIPairDivider{0.15}{pair-en-21-23-1}{pair-en-21-23-2}
\pIICarry{pair-en-21-23-1}{pair-en-21-23-2}{\textbf{Robo\allowbreak{}Colosseum-\allowbreak{}25K}}{(continued)} & \pIICircled{3} The Fine-tune track collects 100 teleoperated demonstrations per task using GELLO, leader-follower arms, DROID Quest or Pico VR with a whole-body controller. Each fine-tuned model runs about 25 times per task and \mbox{receives step-level scores} & \pIICircled{3} Separates zero-shot generalization from adaptation given fixed data \\
\pIIPairDivider{0.15}{pair-en-21-23-2}{pair-en-21-23-3}
\pIICarry{pair-en-21-23-2}{pair-en-21-23-3}{\textbf{Robo\allowbreak{}Colosseum-\allowbreak{}25K}}{(continued)} & \pIICircled{4} The joint\_position or joint\_velocity field identifies the action space. The control rate and actual capture time accompany each frame & \pIICircled{4} Policies waiting for inference yield uneven frame rates, and action semantics differ across policies, so naive \mbox{mixing is error-prone} \\
\pIIPairDivider{0.15}{pair-en-21-23-3}{pair-en-21-23-4}
\pIICarry{pair-en-21-23-3}{pair-en-21-23-4}{\textbf{Robo\allowbreak{}Colosseum-\allowbreak{}25K}}{(continued)} & \pIICircled{5} RF-DETR detects faces for blurring in every frame from every camera. The release also uses \mbox{pseudonyms for evaluators} & \pIICircled{5} Recording in shared spaces involves evaluator and bystander privacy \\
\pIIPairDivider{0.15}{pair-en-21-23-4}{pair-en-21-23-5}
\pIICarry{pair-en-21-23-4}{pair-en-21-23-5}{\textbf{Robo\allowbreak{}Colosseum-\allowbreak{}25K}}{(continued)} & \pIICircled{6} Pre-release checks of checksums, frame-count consistency, monotonic timestamps, finite states and actions, and no frozen or black cameras, dropping failing trials. Released in LeRobot v3.0 by track and embodiment under Apache 2.0 & \pIICircled{6} Detects missing, corrupt or inconsistent fields before the training loader \mbox{reads the release} \\
\pIIendguard
\end{longtable}\endgroup

\pIIsummary{\textbf{Summary.} Teleoperation records the command and response of a physical robot. A simulator can record the same fields, but its response comes from a dynamics model. Shared platforms and parallel collection reduce the labor per trajectory. Handheld collection supplies proxy motion, not robot proprioception. Failure and correction labels, tactile signals and force measurements distinguish attempts with similar images but different outcomes. RLDS and LeRobot make records easier to load together. Common coordinates, action conventions and evaluation conditions still have to be checked separately.}

\FloatBarrier
\subsection{Simulation and Synthetic Data}\label{sec:3.2}

\FloatBarrier
\subsubsection{Low-cost, verifiable, programmable: characteristics and roles in training}\label{sec:3.2.1}

\pIILead{Repeatable generation.} A simulator can generate new trajectories without a fresh human demonstration for every attempt. ALFRED~\cite{r173} uses PDDL planning, NVIDIA SingleArm~\cite{r174} combines PDDLStream with cuRobo, and ManiSkill uses privileged-state RL experts. MimicGen~\cite{r175} generates more than 50,000 trajectories from about 200 demonstrations. DexCanvas~\cite{r176} expands 70 hours of demonstrations to 7,000 hours. GenSim, RoboGen~\cite{r177}, RoboTwin and Humanoid World~\cite{r178} generate task or solver code, with reported per-task human work of a few hours or less in some settings.

\pIILead{State-derived labels.} Object 6D poses, segmentation masks, joint states, contacts, forces and subtask outcomes can be read from a simulated state. The reference is the simulator state, not a measurement made by a physical sensor.

\pIILead{Verification and replay.} A simulator can replay an action trajectory and test its success predicate. ManiSkill2~\cite{r179} retains state trajectories that can be rendered again from other views. ProcTHOR~\cite{r180} supplies scene descriptions in JSON: they specify an environment, not an action taken in it.

\pIILead{Controlled variation.} Object instances, initial layouts, textures, lighting, table heights, distractors, embodiments and instructions can vary across trials. Held-out scenes, objects or categories then test which changes a policy can handle.

\pIILead{Rare interactions.} Simulation can represent cases that are difficult to collect on hardware, including soft bodies, fluids, and granular media (ManiSkill2, RoboGen, Humanoid World), dynamic tactile deformation (ToucHD-Sim~\cite{r158}), physically consistent contact forces (DexCanvas), rare collision events, and cross-morphology whole-body motion (SDG-RobotSim~\cite{r182}). The available assets limit scene diversity. Simulated images and dynamics can differ from real measurements, and generated actions can be more regular than human demonstrations. Projects use domain randomization, real-scene reconstruction and closed-loop tests on robots to address these differences.

Simulation data serve several distinct training objectives. RoboCasa365~\cite{r183}, RoboTwin 2.0~\cite{r184} and NVIDIA SingleArm provide multi-task action data through the Pretrain set, a collection on the order of a hundred thousand trajectories, and curriculum subsets, respectively. GenSim v2~\cite{r185} reports about 20\% higher average success with co-training on real data. SDG-\allowbreak{}Robot\allowbreak{}Sim supplies state, contact and action signals for world models. GAPartNet~\cite{r186} targets part segmentation and pose, while ToucHD-Sim supports comparisons across tactile sensors. ProcTHOR, Holodeck and the GenSim task library provide environments for navigation and RL. GenSim also pairs task descriptions \mbox{with simulation code}.

A further use is evaluation outside the training conditions. Humanoid World reports a Pearson correlation of 0.910 between simulated and real success rates for the tasks in its evaluation. This measures agreement for that protocol, not transfer for every simulator task.

\FloatBarrier
\subsubsection{Four lineages: ManiSkill, MimicGen, AI2-THOR, and LLM code generation}\label{sec:3.2.2}

\begingroup\surveyTableType
\setlength{\tabcolsep}{3.4pt}\setlength{\pIIAvailable}{\dimexpr\linewidth-6\tabcolsep\relax}
\setlength{\emergencystretch}{2em}\renewcommand{\arraystretch}{1.10}
\begin{longtable}{@{}>{\RaggedRight\arraybackslash}p{0.2\pIIAvailable}>{\RaggedRight\arraybackslash}p{0.2\pIIAvailable}>{\RaggedRight\arraybackslash}p{0.3\pIIAvailable}>{\RaggedRight\arraybackslash}p{0.3\pIIAvailable}@{}}
\pIIcaption{4}{Table 22.}{Simulation and synthetic data: sources and scale}\\[3pt]
\toprule\rowcolor{surveytablehead}
{\bfseries \textbf{Dataset / date}} & {\bfseries \textbf{Simulator}} & {\bfseries \textbf{Expert / data source}} & {\bfseries \textbf{Scale}} \\
\midrule\endfirsthead
\pIIcaption{4}{Table 22.}{Simulation and synthetic data: sources and scale (continued)}\\[2pt]
\toprule\rowcolor{surveytablehead}
{\bfseries \textbf{Dataset / date}} & {\bfseries \textbf{Simulator}} & {\bfseries \textbf{Expert / data source}} & {\bfseries \textbf{Scale}} \\
\midrule\endhead
\endfoot\bottomrule\endlastfoot
\textbf{ALFRED}\par 2019.12 \cite{r173} & AI2-THOR & PDDL symbolic planning & 25,743 instructions paired with 8,055 expert demonstrations \\
\pIIrowrule
\textbf{ManiSkill v1}\par 2021.07 \cite{r187} & SAPIEN & Separate RL experts per object with access \mbox{to simulator state} & 162 articulated objects, \mbox{\textasciitilde{}300 successes each} \\
\pIIrowrule
\textbf{Proc\allowbreak{}THOR-\allowbreak{}10K}\par 2022.06 \cite{r180} & AI2-THOR & Procedural scene generation & 1,633 interactive assets across 10,000 houses \\
\pIIrowrule
\textbf{GAPartNet}\par 2022.11 \cite{r186} & SAPIEN & Pools assets and labels \mbox{their individual parts} & 9 cross-\allowbreak{}category generalizable parts \\
\pIIrowrule
\textbf{ManiSkill2}\par 2023.02 \cite{r179} & SAPIEN with \mbox{MPM soft bodies} & Motion planners, task-and-motion planners and RL & 20 task families, 2,000+ objects \\
\pIIrowrule
\textbf{LIBERO}\par 2023.06 \cite{r188} & MuJoCo / robosuite & Procedural task generation + human teleoperation demos using \mbox{Ego4D behavior templates} & 4 suites, 130 tasks \\
\pIIrowrule
\textbf{MimicGen}\par 2023.10 \cite{r175} & MuJoCo / robosuite & SE(3) variants of \mbox{human seed motions} & \textasciitilde{}200 human demos \ensuremath{\rightarrow} 50,000+ \\
\pIIrowrule
\textbf{GenSim v1}\par 2023.10 \cite{r189} & PyBullet (Ravens) & GPT-\allowbreak{}4-\allowbreak{}generated task code & 112 code-generation examples from a set of 120 tasks \\
\pIIrowrule
\textbf{RoboGen}\par 2023.11 \cite{r177} & PyBullet, etc. & LLM proposals with planning, \mbox{RL or trajectory optimization} & NR \\
\pIIrowrule
\textbf{Holodeck v1}\par 2023.12 \cite{r190} & AI2-THOR & A solver applies spatial constraints from an LLM & 51,464 assets, 52+ scene types \\
\pIIrowrule
\textbf{RoboCasa}\par 2024.06 \cite{r191} & MuJoCo / robosuite & Human seeds + MimicGen & More than 100k trajectories, 120 scenes and 2,509 objects \\
\pIIrowrule
\textbf{GenSim v2}\par 2024.10 \cite{r185} & NR & RL with GPT-4V proposals and solvers written by o1 & More than 200 articulated instances and over 100 tasks \\
\pIIrowrule
\textbf{DexMimicGen}\par 2024.10 \cite{r192} & robosuite & Augments demonstrations of bimanual and dexterous tasks & 60 source demos \ensuremath{\rightarrow} 21,000 \\
\pIIrowrule
\textbf{ManiSkill3}\par 2024.10 \cite{r193} & SAPIEN 3 runs the simulation in \mbox{parallel on GPUs} & Motion \mbox{planning, RL and teleoperation} & 12 task domains, 30,000+ \mbox{FPS per GPU} \\
\pIIrowrule
\textbf{NVIDIA SingleArm}\par 2025.03 \cite{r174} & Isaac Sim & PDDLStream + cuRobo & 38,386 trajectories, 3.33M frames \\
\pIIrowrule
\textbf{RoboTwin 1.0}\par 2025.04 \cite{r194} & SAPIEN & An LLM generates code \mbox{from spatial information} & NR \\
\pIIrowrule
\textbf{RoboTwin 2.0}\par 2025.06 \cite{r184} & SAPIEN & An MLLM repairs code with the simulator in the loop & 731 objects and over 100k trajectories across 50 tasks \\
\pIIrowrule
\textbf{Holodeck v2}\par 2025.08 \cite{r195} & Generative 3D exportable to \mbox{Blender or UE} & Generates assets as needed and solves layout constraints & NR \\
\pIIrowrule
\textbf{DexCanvas-\allowbreak{}v0}\par 2025.10 \cite{r176} & Isaac Gym & Human mocap \mbox{and residual-RL physical inversion} & 70 h human data \ensuremath{\rightarrow} 7,000 h \\
\pIIrowrule
\textbf{ToucHD-Sim}\par 2026.02 \cite{r158} & IMPM for physics and Blender for rendering & Simulates the shape \mbox{change at contact} & 1,043 objects, \textasciitilde{}252k samples \\
\pIIrowrule
\textbf{RoboCasa365}\par 2026.03 \cite{r183} & robosuite & MimicGen \mbox{augments human demonstrations} & 2,500 scenes, 365 tasks, 1,615 h \\
\pIIrowrule
\textbf{SDG-\allowbreak{}Robot\allowbreak{}Sim}\par 2026.05 \cite{r182} & Omniverse \mbox{with Isaac Sim} & Six generators run in parallel & 373,703 clips \\
\pIIrowrule
\textbf{World-\allowbreak{}Sim\allowbreak{}Ready-\allowbreak{}Home}\par 2026.09 \cite{r196} & OpenUSD & Adds physical properties to CAD assets and reviews \mbox{them by hand} & 500 homes, 4,462 rooms \\
\pIIrowrule
\textbf{Humanoid World}\par 2026.12 \cite{r178} & 3DGS reconstruction with Newton physics & An LLM agent updates stored skills & 50 scenes, 1K assets, 100 tasks \\
\pIIendguard
\end{longtable}\endgroup

\begin{figure}[!htbp]
\centering
\includegraphics[width=\linewidth,height=.72\textheight,keepaspectratio]{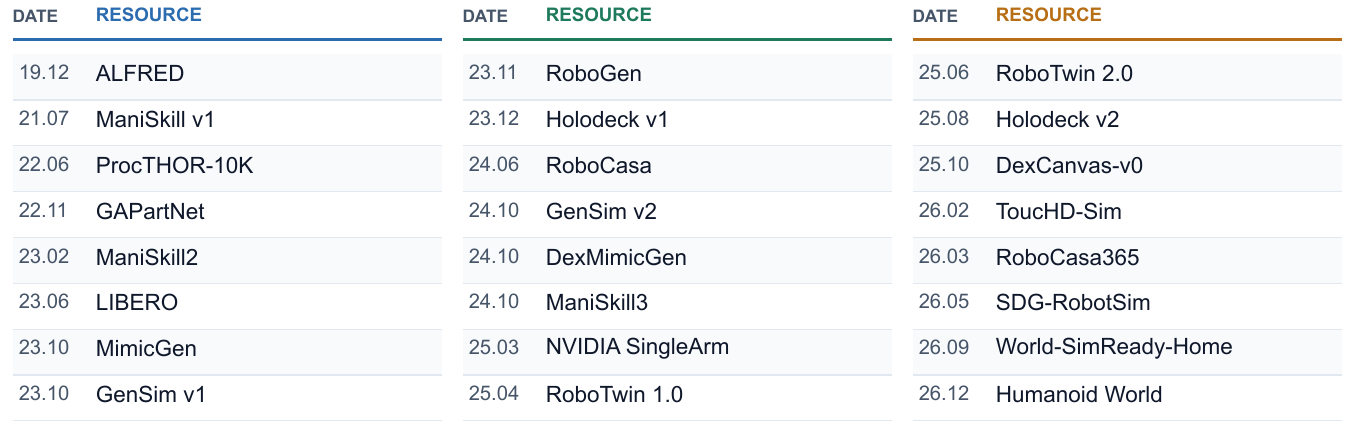}
\caption*{\textbf{Figure 32.}\enspace Simulation and synthetic data: release chronology.}
\end{figure}

Figure 32 dates the 24 entries in Table 22. The discussion distinguishes early benchmarks, automated generation, expansion across embodiments, and later work on multiphysics simulation and humanoid control.

\begin{figure}[!htbp]
\centering
\includegraphics[width=\linewidth,height=.72\textheight,keepaspectratio]{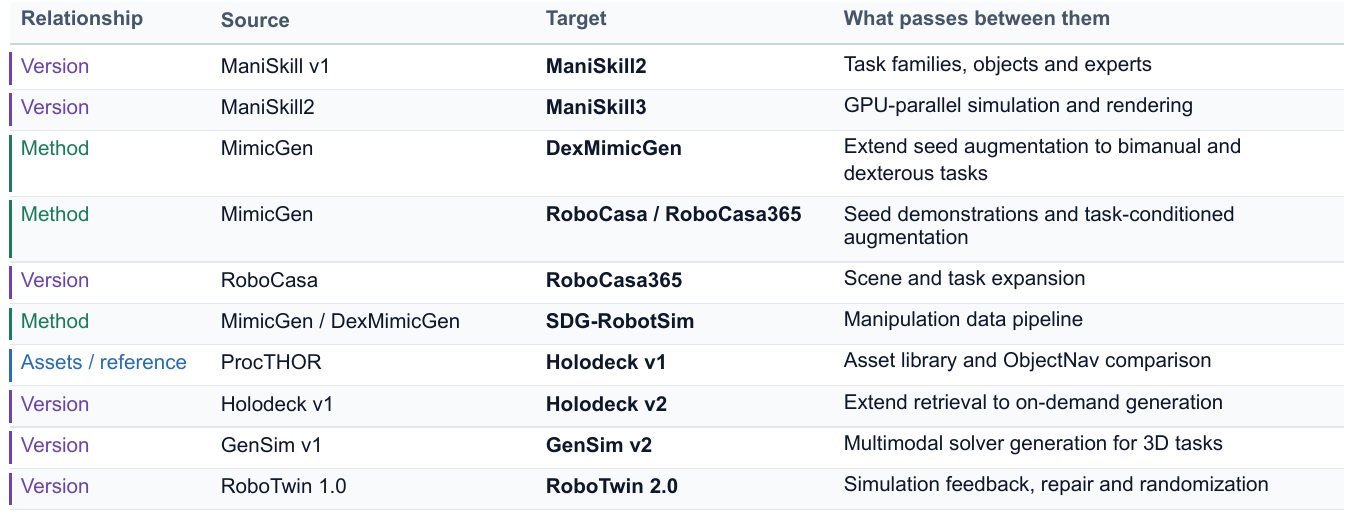}
\caption*{\textbf{Figure 33.}\enspace Simulation and synthetic data: source and method relationships.}
\end{figure}

ALFRED, GAPartNet, RoboGen, NVIDIA SingleArm, DexCanvas-v0, ToucHD-Sim, World-SimReady-Home and Humanoid World remain in Table 22 even where the diagram shows no direct in-category transfer.

\pIILead{(1) Four groups of relationships.} Figure 33 distinguishes a new simulator version from a new dataset that borrows a method, scene asset or benchmark. The examples below identify what actually carries over.

\begin{pIIBranches}
\item \textbf{The ManiSkill lineage} (SAPIEN engine iterations): v1 (2021) started with 162 articulated objects and single-object RL experts. V2 (2023) expanded to 20 task families and 2,000+ objects with heterogeneous experts combining motion planning, TAMP, and RL. V3 (2024) moved to fully GPU-parallel physics and rendering with heterogeneous parallel simulation. The main axis of this line is upgrading the simulation engine and collection throughput.
\item \textbf{The MimicGen lineage} (radiation of a trajectory-augmentation engine): after MimicGen (2023) proposed ``object-centric subtask segmentation + SE(3) transforms + closed-loop filtering'', RoboCasa~\cite{r191} (2024) adopted it as the core data engine, DexMimicGen~\cite{r192} (2024) extended it to bimanual and dexterous hands, RoboCasa365 (2026) used it for 100× augmentation of 60 atomic tasks, and SDG-RobotSim (2026) used it (alongside DexMimicGen) as a generation pipeline for its manipulation subset. It is the method node with the largest fan-out, showing that ``a few human seeds + automatic augmentation'' has become the standard workflow for manipulation data synthesis.
\item \textbf{The AI2-THOR scene lineage.} In 2022, Proc\allowbreak{}THOR-\allowbreak{}10K~\cite{r180} generated 10,000 houses with procedural rules. Holodeck v1~\cite{r190} incorporated ProcTHOR assets into its 51,464-asset library in 2023. Its zero-shot ObjectNav comparison reports success rates of 4.11\% for the baseline and 20.40\% for the new method. Holodeck v2~\cite{r195} added on-demand 3D asset generation in 2025, allowing scenes beyond the coverage of the retrieval library.
\item \textbf{The LLM code-generation lineage}: GenSim v1~\cite{r189} \ensuremath{\rightarrow} v2 : the former generates 2D tabletop tasks, while the latter generates solvers for 3D articulated objects. RoboTwin 1.0~\cite{r194} \ensuremath{\rightarrow} 2.0 : v2 adds feedback from simulation, five randomization dimensions and five embodiments.
\end{pIIBranches}

To show the commonalities that remain among datasets without direct dependency, Table 23 lists the upstream simulation platforms and asset libraries explicitly mentioned in the cited sources. They are not datasets in this category and serve only as background dependencies.

\begingroup\surveyTableType
\setlength{\tabcolsep}{3.4pt}\setlength{\pIIAvailable}{\dimexpr\linewidth-2\tabcolsep\relax}
\setlength{\emergencystretch}{2em}\renewcommand{\arraystretch}{1.10}
\begin{longtable}{@{}>{\RaggedRight\arraybackslash}p{0.4\pIIAvailable}>{\RaggedRight\arraybackslash}p{0.6\pIIAvailable}@{}}
\pIIcaption{2}{Table 23.}{Upstream simulation platforms and asset libraries}\\[3pt]
\toprule\rowcolor{surveytablehead}
{\bfseries \textbf{Upstream platform / asset library}} & {\bfseries \textbf{Datasets supported}} \\
\midrule\endfirsthead
\pIIcaption{2}{Table 23.}{Upstream simulation platforms and asset libraries (continued)}\\[2pt]
\toprule\rowcolor{surveytablehead}
{\bfseries \textbf{Upstream platform / asset library}} & {\bfseries \textbf{Datasets supported}} \\
\midrule\endhead
\endfoot\bottomrule\endlastfoot
\textbf{AI2-THOR} & ALFRED, Proc\allowbreak{}THOR-\allowbreak{}10K, Holodeck v1, ManiSkill3 for scene assets \\
\pIIrowrule
\textbf{SAPIEN} & ManiSkill v1 / ManiSkill2 / ManiSkill3, RoboTwin 1.0 / 2.0 \\
\pIIrowrule
\textbf{MuJoCo / robosuite} & MimicGen, RoboCasa, DexMimicGen \\
\pIIrowrule
\textbf{NVIDIA Isaac (Isaac Sim / Isaac Gym)} & NVIDIA SingleArm, SDG-\allowbreak{}Robot\allowbreak{}Sim, DexCanvas-\allowbreak{}v0 \\
\pIIrowrule
\textbf{PyBullet (Ravens / CLIPort)} & GenSim v1, RoboGen \\
\pIIrowrule
\textbf{Part\allowbreak{}Net-\allowbreak{}Mobility} & ManiSkill v1 / ManiSkill2, GAPartNet, RoboGen, RoboTwin 2.0 \\
\pIIrowrule
\textbf{AKB-48} & GAPartNet \\
\pIIrowrule
\textbf{Objaverse} & RoboGen, Holodeck v1, RoboCasa, RoboTwin 2.0 \\
\pIIrowrule
\textbf{YCB} & ManiSkill2, DexCanvas-\allowbreak{}v0 (unseen-\allowbreak{}object test) \\
\pIIrowrule
\textbf{Object\allowbreak{}Folder 2.0 / Omni\allowbreak{}Object3D} & ToucHD-Sim \\
\pIIendguard
\end{longtable}\endgroup

\pIILead{(2) Independent datasets and shared foundations.} ALFRED, GAPartNet, RoboGen, NVIDIA SingleArm, DexCanvas-v0~\cite{r176}, ToucHD-Sim, World-SimReady-Home~\cite{r196}, and Humanoid World show no direct dependency on other datasets in this group, so Figure 33 draws no links for them. But Table 23 shows that they often share upstream foundations: PartNet-Mobility supports ManiSkill v1/2, GAPartNet, RoboGen, and RoboTwin 2.0. Objaverse supports RoboGen, Holodeck v1, RoboCasa, and RoboTwin 2.0, and AI2-THOR hosts ALFRED, ProcTHOR, and Holodeck v1. In addition, RoboGen and GenSim v1 were released close together (2023.10 to 2023.11) and both use GPT-4 to propose tasks automatically. Neither release documents a transfer of its generated tasks to the other.

\pIILead{(3) Changes in what is generated.} Planners and RL experts feature prominently in 2019-2023. Human-seed augmentation appears from 2023, alongside work in 2023-2026 that generates task or solver code and checks it in simulation. RoboCasa, RoboTwin and Holodeck v2 use generative 3D assets, while Humanoid World and World-\allowbreak{}Sim\allowbreak{}Ready-\allowbreak{}Home reconstruct scenes or add physics to CAD objects. Soft bodies, fluids, granular media and touch require different dynamics from rigid-body manipulation. SDG-\allowbreak{}Robot\allowbreak{}Sim supplies data for world models as well as policy learning across a broader range of bodies, from arms and dexterous hands to humanoids and quadrupeds.

\FloatBarrier
\subsubsection{From asset physicalization to expert demonstration generation}\label{sec:3.2.3}

\begin{figure}[!htbp]
\centering
\includegraphics[width=\linewidth,height=.72\textheight,keepaspectratio]{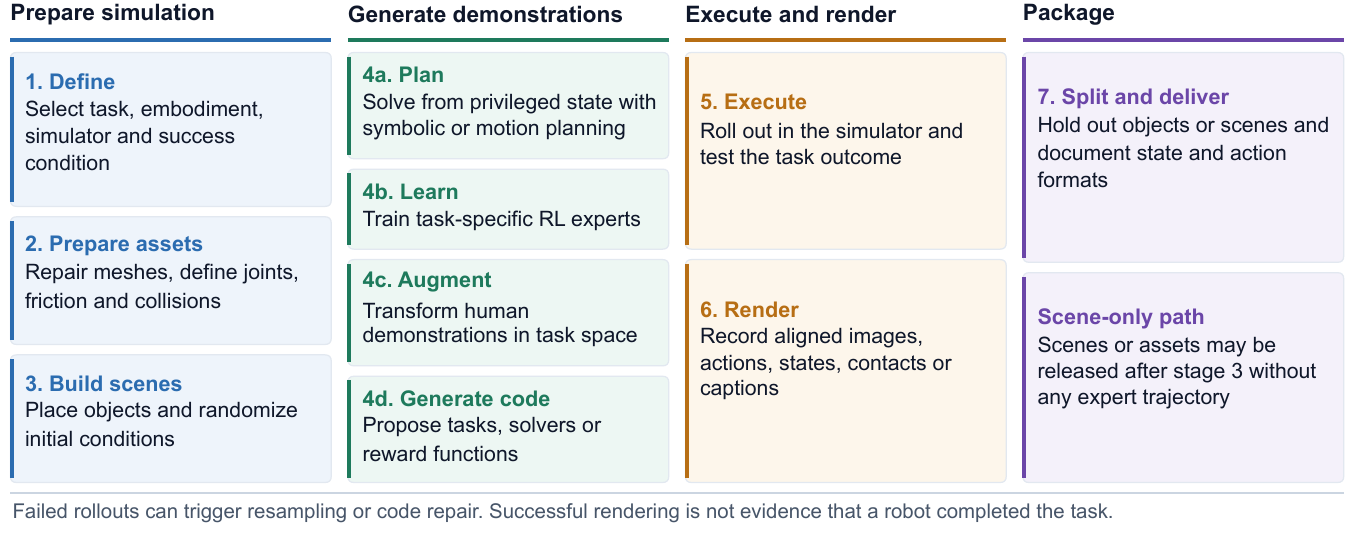}
\caption*{\textbf{Figure 34.}\enspace Simulation and synthetic data: construction workflow.}
\end{figure}

Figure 34 traces seven construction stages for the 24 entries in Table 22. Stages 2 to 5 cover asset preparation, scene construction, demonstration generation and execution checks. A scene-only release can stop after scene construction.

\pIILead{(1) Task and platform definition.} Household navigation and interaction often use AI2-THOR. Manipulation collections use SAPIEN, MuJoCo/\allowbreak{}robosuite, Isaac Sim or PyBullet, sometimes adding MPM or IMPM solvers for soft bodies and touch. ALFRED defines 7 compositional chores, ManiSkill v1~\cite{r187} has 4 articulated tasks, and RoboCasa distinguishes atomic and composite tasks. The platform determines which observations, discrete moves, end-\allowbreak{}effector displacements or joint actions are available, and which state predicate can be checked after execution.

\pIILead{(2) Assets and physical properties.} Part\allowbreak{}Net-\allowbreak{}Mobility, Objaverse, YCB and AKB-48 supply curated assets. Other projects generate assets from text or a single image, use models such as Hunyuan3D, reconstruct scenes with LiDAR and 3DGS, or add dynamics to industrial CAD models. Before simulation, meshes may require repair and convex collision bodies from VHACD or CoACD. Mass, friction and damping determine the simulated response. Sizes, part structure, contact points, category labels and placement priors constrain subsequent layout and motion planning.

\pIILead{(3) Scene construction and randomization.} Assets are organized into interactive scenes by procedural rules such as ProcTHOR's multi-stage conditional sampling, by passing LLM-generated spatial constraints to a solver, as Holodeck does with DFS or MILP, or by manual assembly and review, as in World-SimReady-Home. Domain randomization of initial poses, instances, textures, lighting, table heights, and distractors varies which conditions a policy encounters in simulation. Transfer to physical scenes remains a separate test. Layout construction need not produce an action trajectory. Yang et al.~\cite{r286} derived addition and removal instructions for LLplace from complete and reduced versions of the same 3D-FRONT room. OptiScene~\cite{r285} combined 7,306 3D-FRONT layouts with 9,360 curated Holodeck layouts. Its preference training used 2,200 human-approved positive layouts and, in a second stage, negative examples with objects outside the floor boundary or overlapping another object. A room layout, an editing instruction and a preference pair count different units.

\pIILead{(4) Expert demonstration generation.} This core stage embodies the synthetic nature of the data, with four main approaches: (a) \textbf{symbolic/\allowbreak{}motion planning}, solving collision-free trajectories directly from privileged simulator state (PDDL, TAMP, RRT-Connect, cuRobo), (b) \textbf{privileged-state RL}, training expert policies for contact-rich tasks that are hard to model analytically and then sampling at scale, (c) \textbf{human seeds + transform augmentation}, using a few teleoperated or motion-captured demonstrations as templates and transferring them to new scenes via SE(3) transforms or residual RL, and (d) \textbf{LLM/\allowbreak{}agent code generation}, with large models writing task environments, reward functions, or solver code. Many datasets mix these methods by task.

\pIILead{(5) Simulated execution and verification.} Generated trajectories or code must run in closed loop in the simulator, with the success checker verifying the final state. Failures are discarded and retried in new randomized scenes. Newer datasets add multi-level checks: funnel filtering from syntax to runtime to demonstration completion (GenSim v1), VLM visual review (GenSim v2, SDG-RobotSim, Humanoid World), and self-repair loops feeding error logs and renderings back to the code generator (RoboTwin 2.0, Humanoid World). Code-as-Room~\cite{r287} provides a useful contrast. A top-down image is parsed into scene elements and compiled into Blender code. Rendered feedback guides layout revision, and geometric checks can detect overlap or a placement beyond the room boundary. The 41 scenes form an evaluation suite, not a corpus of 41 robot demonstrations. A program that renders successfully need not support successful navigation or manipulation.

\pIILead{(6) Multimodal rendering and annotation.} For verified trajectories, multi-view RGB-D, point clouds, segmentation masks, proprioceptive states, and action sequences are recorded or re-rendered, together with metadata such as language instructions, subtask stages, contact forces, and camera parameters. Some datasets store only physical states and defer rendering to use time (ManiSkill2, RoboCasa, ManiSkill3~\cite{r193}).

\pIILead{(7) Packaging, splitting, and release.} Data are finally packaged as HDF5, LeRobot (Parquet + MP4), RLDS-compatible structures, WebDataset shards, or JSON/\allowbreak{}USD scene descriptions, split by seen/\allowbreak{}unseen scenes, objects, categories, or styles into training sets and benchmarks. For datasets whose main outputs are assets or scenes, including ProcTHOR, GAPartNet, Holodeck, World-SimReady-Home, the pipeline can go straight to packaging after stage (3) (the scene-only path in Figure 34), and trajectories are generated by downstream users.

\FloatBarrier
\subsubsection{How simulated demonstrations are generated and checked}\label{sec:3.2.4}

\begingroup\surveyTableType
\setlength{\tabcolsep}{3.4pt}\setlength{\pIIAvailable}{\dimexpr\linewidth-4\tabcolsep\relax}
\setlength{\emergencystretch}{2em}\renewcommand{\arraystretch}{1.10}
\begin{longtable}{@{}>{\RaggedRight\arraybackslash}p{0.15\pIIAvailable}>{\RaggedRight\arraybackslash}p{0.50\pIIAvailable}>{\RaggedRight\arraybackslash}p{0.35\pIIAvailable}@{}}
\pIIcaption{3}{Table 24.}{Simulation and synthetic data: construction choices and trade-offs}\\[3pt]
\toprule\rowcolor{surveytablehead}
{\bfseries \textbf{Dataset / date}} & {\bfseries \textbf{Specific modifications}} & {\bfseries \textbf{Problems addressed}} \\
\midrule\endfirsthead
\pIIcaption{3}{Table 24.}{Simulation and synthetic data: construction choices and trade-offs (continued)}\\[2pt]
\toprule\rowcolor{surveytablehead}
{\bfseries \textbf{Dataset / date}} & {\bfseries \textbf{Specific modifications}} & {\bfseries \textbf{Problems addressed}} \\
\midrule\endhead
\endfoot\bottomrule\endlastfoot
\textbf{ALFRED}\par 2019.12 \cite{r173}\label{pair-en-24-1-0} & \pIICircled{1} Encodes object poses, the navigation mesh and states such as isOpened, isHeated and isSliced in PDDL. A classical planner such as Fast Forward finds a shortest action sequence for deterministic replay in AI2-THOR & \pIICircled{1} A recorded planner rollout can be replayed without a human operator. Its outcome is measured in simulation \\
\pIIPairDivider{0.15}{pair-en-24-1-0}{pair-en-24-1-1}
\pIICarry{pair-en-24-1-0}{pair-en-24-1-1}{\textbf{ALFRED}}{(continued)} & \pIICircled{2} 7 types of compositional household tasks requiring multi-step planning and state changes such as heating, cooling, cleaning and slicing & \pIICircled{2} Fills the lack of aligned data between language and long-\allowbreak{}horizon multi-step visual actions, supporting hierarchical planning \\
\pIIPairDivider{0.15}{pair-en-24-1-1}{pair-en-24-1-2}
\pIICarry{pair-en-24-1-1}{pair-en-24-1-2}{\textbf{ALFRED}}{(continued)} & \pIICircled{3} Interaction actions must output pixel-level interaction masks of target objects rather than class labels & \pIICircled{3} Pixel-level masks approximate the visual grounding needed for real interaction \\
\pIIPairDivider{0.15}{pair-en-24-1-2}{pair-en-24-1-3}
\pIICarry{pair-en-24-1-2}{pair-en-24-1-3}{\textbf{ALFRED}}{(continued)} & \pIICircled{4} Cuts videos at the high-level PDDL subgoals. At least 3 people per trajectory describe the overall goal and individual steps. The instructions are checked for spelling, length and alignment to the video & \pIICircled{4} Whole-\allowbreak{}trajectory descriptions miss details. Subgoal segmentation aligns language and action segments precisely \\
\pIIPairDivider{0.15}{pair-en-24-1-3}{pair-en-24-1-4}
\pIICarry{pair-en-24-1-3}{pair-en-24-1-4}{\textbf{ALFRED}}{(continued)} & \pIICircled{5} Strict scene isolation: Valid/Test Unseen use 12 rooms never seen in training, and Seen sets resample placement, appearance, and task combinations & \pIICircled{5} Enables objective evaluation of zero-shot generalization to new object combinations \mbox{and unseen environments} \\
\pIIrowrule
\textbf{ManiSkill v1}\par 2021.07 \cite{r187}\label{pair-en-24-2-0} & \pIICircled{1} Hand-selects 162 articulated Part\allowbreak{}Net-\allowbreak{}Mobility assets, including cabinets, chairs and buckets. Repairs the collision meshes and sets joint \mbox{damping and friction in SAPIEN} & \pIICircled{1} Repaired physical assets avoid interpenetration, jamming, and \mbox{other simulation artifacts} \\
\pIIPairDivider{0.15}{pair-en-24-2-0}{pair-en-24-2-1}
\pIICarry{pair-en-24-2-0}{pair-en-24-2-1}{\textbf{ManiSkill v1}}{(continued)} & \pIICircled{2} Defines four task families with distinct kinematic constraints (rotating doors, sliding drawers, pushing chairs, moving buckets) and holds out unseen objects for testing & \pIICircled{2} Provides training data and benchmarks for generalizing manipulation across objects of the same category \mbox{with different geometry/\allowbreak{}topology} \\
\pIIPairDivider{0.15}{pair-en-24-2-1}{pair-en-24-2-2}
\pIICarry{pair-en-24-2-1}{pair-en-24-2-2}{\textbf{ManiSkill v1}}{(continued)} & \pIICircled{3} Divide-\allowbreak{}and-\allowbreak{}conquer expert generation: a privileged-\allowbreak{}state RL expert is trained separately for each training object instance with staged dense rewards for distance, contact quality, joint progress, and stability & \pIICircled{3} Object-specific experts need not learn every object at once, and teleoperation \mbox{of articulated objects is costly} \\
\pIIPairDivider{0.15}{pair-en-24-2-2}{pair-en-24-2-3}
\pIICarry{pair-en-24-2-2}{pair-en-24-2-3}{\textbf{ManiSkill v1}}{(continued)} & \pIICircled{4} Binary success filtering keeps about 300 successful trajectories per object, with a movable panoramic camera outputting robot-\allowbreak{}centric point clouds, RGB-D, and robot/target/background masks & \pIICircled{4} Discards failed rollouts and supplies multimodal robot-centric 3D observations \\
\pIIrowrule
\textbf{Proc\allowbreak{}THOR-\allowbreak{}10K}\par 2022.06 \cite{r180}\label{pair-en-24-3-0} & \pIICircled{1} 16 predefined house-\allowbreak{}structure specifications with room-\allowbreak{}topology connectivity constraints & \pIICircled{1} Hand-built scenes are few and costly to expand. Procedural generation scales to \mbox{tens of thousands} \\
\pIIPairDivider{0.15}{pair-en-24-3-0}{pair-en-24-3-1}
\pIICarry{pair-en-24-3-0}{pair-en-24-3-1}{\textbf{Proc\allowbreak{}THOR-\allowbreak{}10K}}{(continued)} & \pIICircled{2} 1,633 manually labeled interactive assets grouped into 18 semantic asset groups such as a dining table and chairs, split with zero overlap across train/\allowbreak{}val/\allowbreak{}test & \pIICircled{2} Semantic groups support coherent furniture combinations, while held-out assets prevent evaluation leakage \\
\pIIPairDivider{0.15}{pair-en-24-3-1}{pair-en-24-3-2}
\pIICarry{pair-en-24-3-1}{pair-en-24-3-2}{\textbf{Proc\allowbreak{}THOR-\allowbreak{}10K}}{(continued)} & \pIICircled{3} Samples a floor plan, partitions it recursively and adds walls, doors, windows and lighting. Object placement proceeds in three layers. Checks cover reachability \mbox{and connectivity across the house}. & \pIICircled{3} Random placement produces implausible or blocked layouts. Layered rules and path checks keep layouts \mbox{reasonable and navigable} \\
\pIIPairDivider{0.15}{pair-en-24-3-2}{pair-en-24-3-3}
\pIICarry{pair-en-24-3-2}{pair-en-24-3-3}{\textbf{Proc\allowbreak{}THOR-\allowbreak{}10K}}{(continued)} & \pIICircled{4} Lightweight JSON scene descriptions replace static meshes. 10,000 training houses are generated in about 1 hour on 4 A5000 GPUs and rendered in real time in AI2-THOR with RGB, depth, segmentation, and physical state & \pIICircled{4} Cuts storage and generation overhead for large-scale 3D scenes \\
\pIIrowrule
\textbf{GAPartNet}\par 2022.11 \cite{r186}\label{pair-en-24-4-0} & \pIICircled{1} Proposes the concept of generalizable and actionable parts (GAParts), distilling 9 cross-\allowbreak{}category part classes by geometric similarity + consistent actionability & \pIICircled{1} Breaks perception and manipulation barriers between object categories so part-level knowledge transfers across categories \\
\pIIPairDivider{0.15}{pair-en-24-4-0}{pair-en-24-4-1}
\pIICarry{pair-en-24-4-0}{pair-en-24-4-1}{\textbf{GAPartNet}}{(continued)} & \pIICircled{2} Defines part-local frames and boxes uniformly in normalized part coordinate space (NPCS), with symmetry rules for symmetric parts such as knobs and round handles & \pIICircled{2} Resolves rotational ambiguity of symmetric parts in a shared \mbox{part coordinate frame} \\
\pIIPairDivider{0.15}{pair-en-24-4-1}{pair-en-24-4-2}
\pIICarry{pair-en-24-4-1}{pair-en-24-4-2}{\textbf{GAPartNet}}{(continued)} & \pIICircled{3} Integrates Part\allowbreak{}Net-\allowbreak{}Mobility and AKB-48, removes incomplete models, and re-\allowbreak{}segments/\allowbreak{}merges part meshes to \mbox{match GAPart boundaries} & \pIICircled{3} Fixes inconsistent part granularity, broken meshes, and wrong \mbox{joint axes in source datasets} \\
\pIIPairDivider{0.15}{pair-en-24-4-2}{pair-en-24-4-3}
\pIICarry{pair-en-24-4-2}{pair-en-24-4-3}{\textbf{GAPartNet}}{(continued)} & \pIICircled{4} Labels OBB and 6D pose from URDF joint parameters and manual calibration, and renders noisy multi-view RGB-D and point clouds at random joint states & \pIICircled{4} Improves perception robustness under occlusion \mbox{and sensor noise} \\
\pIIPairDivider{0.15}{pair-en-24-4-3}{pair-en-24-4-4}
\pIICarry{pair-en-24-4-3}{pair-en-24-4-4}{\textbf{GAPartNet}}{(continued)} & \pIICircled{5} Holds out object categories while distributing each part class across multiple training and test categories (8.8 on average), supporting part segmentation, pose estimation, and cross-category manipulation benchmarks & \pIICircled{5} Provides a standard benchmark \mbox{for cross-\allowbreak{}category generalization} \\
\pIIrowrule
\textbf{ManiSkill2}\par 2023.02 \cite{r179}\label{pair-en-24-5-0} & \pIICircled{1} Heterogeneous mixed experts: motion planning using RRT-Connect with privileged poses for geometry-\allowbreak{}dominated tasks, TAMP for multi-stage long-\allowbreak{}horizon tasks, and improved single-\allowbreak{}object privileged RL \mbox{for contact-\allowbreak{}rich tasks} & \pIICircled{1} The expert generator can differ by task, especially for long-horizon contact and deformable objects where one RL \mbox{policy may struggle} \\
\pIIPairDivider{0.15}{pair-en-24-5-0}{pair-en-24-5-1}
\pIICarry{pair-en-24-5-0}{pair-en-24-5-1}{\textbf{ManiSkill2}}{(continued)} & \pIICircled{2} Integrates an MPM soft-body simulator in SAPIEN (kneading, scooping, pouring) and expands to 20 task families and 2,000+ objects across rigid, articulated, soft, and mobile tasks (incl. YCB and assembly) & \pIICircled{2} Adds varied objects and nonrigid interactions rather than repeating rigid-body tasks \\
\pIIPairDivider{0.15}{pair-en-24-5-1}{pair-en-24-5-2}
\pIICarry{pair-en-24-5-1}{pair-en-24-5-2}{\textbf{ManiSkill2}}{(continued)} & \pIICircled{3} Applies VHACD or CoACD to decompose complex meshes into convex parts and optimizes the solver for \mbox{short simulation steps} & \pIICircled{3} Concavities such as bucket interiors, sockets and faucet handles can otherwise cause interpenetration or jamming \\
\pIIPairDivider{0.15}{pair-en-24-5-2}{pair-en-24-5-3}
\pIICarry{pair-en-24-5-2}{pair-en-24-5-3}{\textbf{ManiSkill2}}{(continued)} & \pIICircled{4} Stores only lightweight physical-\allowbreak{}state trajectories, re-rendered on demand by official scripts at different resolutions and views as RGB-D, point clouds, and masks & \pIICircled{4} Avoids storing duplicate multi-view renders that can be regenerated from state \\
\pIIPairDivider{0.15}{pair-en-24-5-3}{pair-en-24-5-4}
\pIICarry{pair-en-24-5-3}{pair-en-24-5-4}{\textbf{ManiSkill2}}{(continued)} & \pIICircled{5} Unified action-\allowbreak{}space conversion tools losslessly convert end-\allowbreak{}effector poses into joint positions, joint velocities, \mbox{or delta EE} & \pIICircled{5} Adapts to policy learning with \mbox{different control architectures} \\
\pIIrowrule
\textbf{LIBERO}\par 2023.06 \cite{r188}\label{pair-en-24-6-0} & \pIICircled{1} Procedural task generation: ``verb + object'' behavior templates extracted from Ego4D human videos & \pIICircled{1} Designing tasks by hand is costly and unscalable, yet generated tasks must stay close to real household semantics \\
\pIIPairDivider{0.15}{pair-en-24-6-0}{pair-en-24-6-1}
\pIICarry{pair-en-24-6-0}{pair-en-24-6-1}{\textbf{LIBERO}}{(continued)} & \pIICircled{2} Combines behavior templates with the objects in a scene to generate instructions tied to the intended task & \pIICircled{2} Instructions and scenes must correspond one to one \\
\pIIPairDivider{0.15}{pair-en-24-6-1}{pair-en-24-6-2}
\pIICarry{pair-en-24-6-1}{pair-en-24-6-2}{\textbf{LIBERO}}{(continued)} & \pIICircled{3} BDDL task files are compiled automatically, describing objects and layout, initial-\allowbreak{}state regions, and goal predicates & \pIICircled{3} Checks task solvability after reset and evaluates outcomes across \mbox{different spatial arrangements} \\
\pIIPairDivider{0.15}{pair-en-24-6-2}{pair-en-24-6-3}
\pIICarry{pair-en-24-6-2}{pair-en-24-6-3}{\textbf{LIBERO}}{(continued)} & \pIICircled{4} Four suites designed by controlled variables (LIBERO-\allowbreak{}Spatial/\allowbreak{}Object/\allowbreak{}Goal/\allowbreak{}100), with 130 tasks in total & \pIICircled{4} Tests transfer separately for spatial relations, object categories and task goals \\
\pIIPairDivider{0.15}{pair-en-24-6-3}{pair-en-24-6-4}
\pIICarry{pair-en-24-6-3}{pair-en-24-6-4}{\textbf{LIBERO}}{(continued)} & \pIICircled{5} A fixed set of initial states (init\_states) is stored \mbox{for each task} & \pIICircled{5} Repeated evaluations can start from the same stored simulator states \\
\pIIPairDivider{0.15}{pair-en-24-6-4}{pair-en-24-6-5}
\pIICarry{pair-en-24-6-4}{pair-en-24-6-5}{\textbf{LIBERO}}{(continued)} & \pIICircled{6} BDDL goal predicates automatically judge whether teleoperated trajectories succeed, removing failed \mbox{or stalled ones} & \pIICircled{6} The BDDL task predicate filters failed or stalled rollouts without manual review \mbox{of every demonstration} \\
\pIIrowrule
\textbf{MimicGen}\par 2023.10 \cite{r175}\label{pair-en-24-7-0} & \pIICircled{1} Augments about 200 human demonstrations, roughly 10 per task. Generation assumes delta end-\allowbreak{}effector actions, known object-centered subtask sequences and \mbox{observable object poses} & \pIICircled{1} Human teleoperation scales linearly with demand at high cost. About 200 demonstrations synthesize 50,000+ trajectories \\
\pIIPairDivider{0.15}{pair-en-24-7-0}{pair-en-24-7-1}
\pIICarry{pair-en-24-7-0}{pair-en-24-7-1}{\textbf{MimicGen}}{(continued)} & \pIICircled{2} Preprocessing injects DatagenInfo (object poses, target EE poses, subtask completion) and cuts trajectories into an object-\allowbreak{}centric segment library by TaskSpec boundaries & \pIICircled{2} Turns continuous demonstrations into reusable object-relative motion segments \\
\pIIPairDivider{0.15}{pair-en-24-7-1}{pair-en-24-7-2}
\pIICarry{pair-en-24-7-1}{pair-en-24-7-2}{\textbf{MimicGen}}{(continued)} & \pIICircled{3} Maps reference segments to new object poses via SE(3) rigid transforms with interpolation, expanding initial distributions ($D_0 \to D_1/D_2$), object instances, and arms (Panda \ensuremath{\rightarrow} Sawyer/IIWA/UR5e) & \pIICircled{3} Reuses source motions across objects and arm kinematics \mbox{beyond the original initial states} \\
\pIIPairDivider{0.15}{pair-en-24-7-2}{pair-en-24-7-3}
\pIICarry{pair-en-24-7-2}{pair-en-24-7-3}{\textbf{MimicGen}}{(continued)} & \pIICircled{4} Closed-loop execution keeps \mbox{only successful trajectories} & \pIICircled{4} Rollouts with singular configurations, collisions or tracking failures are excluded \\
\pIIrowrule
\textbf{GenSim v1}\par 2023.10 \cite{r189}\label{pair-en-24-8-0} & \pIICircled{1} GPT-4 expands 10 hand-designed Ravens/\allowbreak{}CLIPort seed tasks into about 120 tabletop tasks. Each includes environment code, language instructions \mbox{and expert demonstrations} & \pIICircled{1} Authoring tasks one at a time limits the range of skills available \mbox{for multi-task training} \\
\pIIPairDivider{0.15}{pair-en-24-8-0}{pair-en-24-8-1}
\pIICarry{pair-en-24-8-0}{pair-en-24-8-1}{\textbf{GenSim v1}}{(continued)} & \pIICircled{2} Exploratory and goal-directed (CoT curriculum) expansion paired with a multi-stage prompt chain: task ideas at temperature 1.0 \ensuremath{\rightarrow} RAG retrieval of 4 related tasks \ensuremath{\rightarrow} code synthesis at temperature 0.0 & \pIICircled{2} Reduces task duplication and improves consistency of generated task code \\
\pIIPairDivider{0.15}{pair-en-24-8-1}{pair-en-24-8-2}
\pIICarry{pair-en-24-8-1}{pair-en-24-8-2}{\textbf{GenSim v1}}{(continued)} & \pIICircled{3} Four-layer funnel verification: syntax check \ensuremath{\rightarrow} PyBullet runtime check \ensuremath{\rightarrow} oracle demonstration must achieve full reward \ensuremath{\rightarrow} 3 parallel GPT reflections on novelty and code-language alignment plus \textasciitilde{}10 \mbox{s manual video spot check} & \pIICircled{3} Catches code hallucinations such as nonexistent URDFs, mismatched dimensions, and actions \mbox{diverging from instructions} \\
\pIIPairDivider{0.15}{pair-en-24-8-2}{pair-en-24-8-3}
\pIICarry{pair-en-24-8-2}{pair-en-24-8-3}{\textbf{GenSim v1}}{(continued)} & \pIICircled{4} Verified tasks are written back to the growing library, and 112 high-quality tasks are packaged as a ``task name + prompt \ensuremath{\rightarrow} full task code'' corpus & \pIICircled{4} Verified task programs can be reused rather than regenerated from scratch \\
\pIIrowrule
\textbf{RoboGen}\par 2023.11 \cite{r177}\label{pair-en-24-9-0} & \pIICircled{1} A ``propose-generate-learn'' loop that automatically generates tasks, scenes, and training supervision from scratch & \pIICircled{1} Scenes, tasks, and rewards depend on manual design and cannot scale. Continual generation expands skill demonstrations \\
\pIIPairDivider{0.15}{pair-en-24-9-0}{pair-en-24-9-1}
\pIICarry{pair-en-24-9-0}{pair-en-24-9-1}{\textbf{RoboGen}}{(continued)} & \pIICircled{2} Joint types, axes and link semantics guide GPT-4 task and layout generation. BLIP-2 alignment and box sizes \mbox{check the proposals} & \pIICircled{2} Keeps tasks consistent with object affordances and filters abnormal scenes with wrong scale or semantics \\
\pIIPairDivider{0.15}{pair-en-24-9-1}{pair-en-24-9-2}
\pIICarry{pair-en-24-9-1}{pair-en-24-9-2}{\textbf{RoboGen}}{(continued)} & \pIICircled{3} Retrieves assets from Objaverse and PartNet-Mobility, fills gaps with Point-E/Shap-E, and generates soft bodies and fluids, covering rigid, articulated, elastoplastic, cloth, fluid, \mbox{and legged locomotion} & \pIICircled{3} Adds missing assets and includes physical behavior beyond rigid bodies \mbox{and a few articulated objects} \\
\pIIPairDivider{0.15}{pair-en-24-9-2}{pair-en-24-9-3}
\pIICarry{pair-en-24-9-2}{pair-en-24-9-3}{\textbf{RoboGen}}{(continued)} & \pIICircled{4} Selects a solver per subtask: BIT* or OMPL for motion planning, SAC for RL, or Adam with differentiable physics, with GPT-4 writing the rewards or losses & \pIICircled{4} Subtasks with different physics are hard to solve with a single solver \\
\pIIrowrule
\textbf{Holodeck v1}\par 2023.12 \cite{r190}\label{pair-en-24-10-0} & \pIICircled{1} Automatically generates interactive 3D environments from natural-\allowbreak{}language prompts, covering 52+ open indoor scene types with fine-\allowbreak{}grained style customization & \pIICircled{1} Traditional procedural generation is limited to a few household templates with uniform scene types and styles \\
\pIIPairDivider{0.15}{pair-en-24-10-0}{pair-en-24-10-1}
\pIICarry{pair-en-24-10-0}{pair-en-24-10-1}{\textbf{Holodeck v1}}{(continued)} & \pIICircled{2} GPT-4V annotates 51,464 assets from four views with category, WordNet synset, size, mass, orientation and placement priors, followed by decimation, visibility points, convex collision bodies and texture compression & \pIICircled{2} Converting raw Objaverse models for simulation reduces manual \mbox{labeling across large 3D libraries} \\
\pIIPairDivider{0.15}{pair-en-24-10-1}{pair-en-24-10-2}
\pIICarry{pair-en-24-10-1}{pair-en-24-10-2}{\textbf{Holodeck v1}}{(continued)} & \pIICircled{3} Four-module pipeline (floor/walls \ensuremath{\rightarrow} doors/windows \ensuremath{\rightarrow} object selection \ensuremath{\rightarrow} layout) scoring object candidates by CLIP visual similarity + Sentence-BERT text similarity minus \mbox{a size-\allowbreak{}mismatch penalty} & \pIICircled{3} Reduces cross-category retrieval errors and objects of the wrong scale \\
\pIIPairDivider{0.15}{pair-en-24-10-2}{pair-en-24-10-3}
\pIICarry{pair-en-24-10-2}{pair-en-24-10-3}{\textbf{Holodeck v1}}{(continued)} & \pIICircled{4} ``LLM-\allowbreak{}generated symbolic spatial constraints + numerical solver'': soft constraints on position, distance, direction, alignment, and orientation plus hard no-collision and in-bounds constraints solved by DFS or MILP & \pIICircled{4} LLMs predicting numerical coordinates directly cause interpenetration \mbox{and out-\allowbreak{}of-\allowbreak{}bounds placement} \\
\pIIPairDivider{0.15}{pair-en-24-10-3}{pair-en-24-10-4}
\pIICarry{pair-en-24-10-3}{pair-en-24-10-4}{\textbf{Holodeck v1}}{(continued)} & \pIICircled{5} Artists built the NoveltyTHOR evaluation set with 5 new scene types and 92 new object categories & \pIICircled{5} Evaluates novel-scene generalization, where reported zero-shot ObjectNav success rose from \mbox{4.11\% to 20.40\%} \\
\pIIrowrule
\textbf{RoboCasa}\par 2024.06 \cite{r191}\label{pair-en-24-11-0} & \pIICircled{1} 10 kitchen layouts × 12 styles combined orthogonally \mbox{into 120 scenes} & \pIICircled{1} Traditional simulation environments are uniform, and real data are expensive \\
\pIIPairDivider{0.15}{pair-en-24-11-0}{pair-en-24-11-1}
\pIICarry{pair-en-24-11-0}{pair-en-24-11-1}{\textbf{RoboCasa}}{(continued)} & \pIICircled{2} Text-\allowbreak{}to-\allowbreak{}image models generate 100 swappable textures each for walls, floors, counters, and cabinets, paired with 2,509 object assets in 153 categories (1,592 via Text-to-3D, appliances with real joint constraints) & \pIICircled{2} Insufficient diversity of 3D assets and textures harms visual generalization \\
\pIIPairDivider{0.15}{pair-en-24-11-1}{pair-en-24-11-2}
\pIICarry{pair-en-24-11-1}{pair-en-24-11-2}{\textbf{RoboCasa}}{(continued)} & \pIICircled{3} 25 atomic tasks covering 8 basic skills + 75 composite tasks whose blueprints are generated by GPT-4 / Gemini 1.5 from household activity statistics, then filtered and \mbox{coded by humans} & \pIICircled{3} Reduces the manual effort of designing long-\allowbreak{}horizon composite chores \\
\pIIPairDivider{0.15}{pair-en-24-11-2}{pair-en-24-11-3}
\pIICarry{pair-en-24-11-2}{pair-en-24-11-3}{\textbf{RoboCasa}}{(continued)} & \pIICircled{4} 1,250 SpaceMouse seed demonstrations expanded to 100k+ trajectories with MimicGen, stored as low-footprint state HDF5 and re-rendered on demand across mobile, humanoid, and quadruped-with-arm embodiments & \pIICircled{4} Generates household trajectories at scale with limited human work and storage \\
\pIIrowrule
\textbf{GenSim v2}\par 2024.10 \cite{r185}\label{pair-en-24-12-0} & \pIICircled{1} Multi-view renderings and part-\allowbreak{}segmentation images of assets are fed to GPT-4V to understand physical structure before proposing long-\allowbreak{}horizon tasks. Environment code is RAG-\allowbreak{}generated, and rewards and criteria are based \mbox{on joint states} & \pIICircled{1} Text-only LLMs lack spatial grounding of 3D asset orientation, handle positions, \mbox{and joint axes} \\
\pIIPairDivider{0.15}{pair-en-24-12-0}{pair-en-24-12-1}
\pIICarry{pair-en-24-12-0}{pair-en-24-12-1}{\textbf{GenSim v2}}{(continued)} & \pIICircled{2} A reasoning model (OpenAI o1) writes category-\allowbreak{}level generic solvers: category-\allowbreak{}level keypoints defined on semantic parts are solved by the kPAM keypoint planner into collision-\allowbreak{}free 6-DoF trajectories & \pIICircled{2} Large size and structure variation within categories prevents hard-coded coordinates from generalizing across instances \\
\pIIPairDivider{0.15}{pair-en-24-12-1}{pair-en-24-12-2}
\pIICarry{pair-en-24-12-1}{pair-en-24-12-2}{\textbf{GenSim v2}}{(continued)} & \pIICircled{3} Hybrid planning + RL solves contact-\allowbreak{}rich fine motions & \pIICircled{3} Heuristic pick/place primitives cannot perform constrained continuous \mbox{rotation or sliding} \\
\pIIPairDivider{0.15}{pair-en-24-12-2}{pair-en-24-12-3}
\pIICarry{pair-en-24-12-2}{pair-en-24-12-3}{\textbf{GenSim v2}}{(continued)} & \pIICircled{4} Two-stage closed-loop verification: success statistics over multiple random seeds plus a VLM critic reviewing execution frames to filter trajectories completed by brute-force collisions or abnormal grasps, with errors fed \mbox{back for repair} & \pIICircled{4} Low-quality trajectories that meet numerical criteria but behave unreasonably \\
\pIIPairDivider{0.15}{pair-en-24-12-3}{pair-en-24-12-4}
\pIICarry{pair-en-24-12-3}{pair-en-24-12-4}{\textbf{GenSim v2}}{(continued)} & \pIICircled{5} Observations switch to 3D point clouds with depth-noise and occlusion augmentation across 35 categories, 200+ articulated instances, and 100+ tasks (incl. \mbox{50 long-horizon tasks}) & \pIICircled{5} 2D RGB is sensitive to lighting and texture. Point clouds improve sim-to-real transfer (supporting zero-shot real deployment) \\
\pIIrowrule
\textbf{DexMimicGen}\par 2024.10 \cite{r192}\label{pair-en-24-13-0} & \pIICircled{1} Expands 60 human demonstrations into 21,000 trajectories. Seed collection uses iPhone RoboTurk for dual arms with parallel grippers, Vision Pro and OmniH2O retargeting for dexterous hands, and whole-body IK for GR-1. & \pIICircled{1} Dexterous teleoperation is burdensome and yields very few seed demonstrations \\
\pIIPairDivider{0.15}{pair-en-24-13-0}{pair-en-24-13-1}
\pIICarry{pair-en-24-13-0}{pair-en-24-13-1}{\textbf{DexMimicGen}}{(continued)} & \pIICircled{2} Bimanual subtasks are classified as parallel / coordinated / sequential, handled by asynchronous execution, step synchronization, and ordering constraints & \pIICircled{2} The two arms have both independent motions and strict spatiotemporal coupling, so single-arm MimicGen assumptions do \mbox{not apply directly} \\
\pIIPairDivider{0.15}{pair-en-24-13-1}{pair-en-24-13-2}
\pIICarry{pair-en-24-13-1}{pair-en-24-13-2}{\textbf{DexMimicGen}}{(continued)} & \pIICircled{3} Two synthesis strategies: SE(3) relative-\allowbreak{}pose transforms with finger actions adapted in local frames and direct replay of source trajectories for tasks sensitive to workspace and arm geometry such as a mid-air handover & \pIICircled{3} Rigid transforms can push poses outside the arm's kinematic reach \\
\pIIPairDivider{0.15}{pair-en-24-13-2}{pair-en-24-13-3}
\pIICarry{pair-en-24-13-2}{pair-en-24-13-3}{\textbf{DexMimicGen}}{(continued)} & \pIICircled{4} Closed-loop execution with action noise plus real-\allowbreak{}to-\allowbreak{}sim-\allowbreak{}to-\allowbreak{}real via Grounding\allowbreak{}DINO and mean depth, expanding 4 real demonstrations into 40 simulated trajectories & \pIICircled{4} With scarce real data, success on the GR-1 can-sorting task rose from 0\% to 90\% in \mbox{the reported comparison} \\
\pIIrowrule
\textbf{ManiSkill3}\par 2024.10 \cite{r193}\label{pair-en-24-14-0} & \pIICircled{1} Fully GPU-\allowbreak{}parallel physics + parallel rendering on SAPIEN 3, with stepping, rendering, and tensor conversion done zero-copy in GPU memory, reaching 30,000+ FPS of visual collection on one GPU & \pIICircled{1} Throughput bottleneck of CPU physics plus offline re-\allowbreak{}rendering \\
\pIIPairDivider{0.15}{pair-en-24-14-0}{pair-en-24-14-1}
\pIICarry{pair-en-24-14-0}{pair-en-24-14-1}{\textbf{ManiSkill3}}{(continued)} & \pIICircled{2} Heterogeneous parallel simulation: hundreds or thousands of environments in one parallel rollout can load entirely different layouts, categories, and geometric instances & \pIICircled{2} Traditional GPU parallel simulation requires identical meshes across environments, so cross-\allowbreak{}instance data must be collected \mbox{object by object} \\
\pIIPairDivider{0.15}{pair-en-24-14-1}{pair-en-24-14-2}
\pIICarry{pair-en-24-14-1}{pair-en-24-14-2}{\textbf{ManiSkill3}}{(continued)} & \pIICircled{3} Stores three trajectory sources in one format: GPU-\allowbreak{}parallel online motion planning, visual or state-based RL experts that converge in minutes, and human demonstrations collected with VR or low-cost Koch \mbox{and UMI hardware} & \pIICircled{3} Cuts slow RL expert training time and unifies \mbox{heterogeneous demonstration sources} \\
\pIIPairDivider{0.15}{pair-en-24-14-2}{pair-en-24-14-3}
\pIICarry{pair-en-24-14-2}{pair-en-24-14-3}{\textbf{ManiSkill3}}{(continued)} & \pIICircled{4} Covers 12 task domains, including humanoids, quadrupeds, dexterous hands, multi-agent and visuotactile tasks. Built-in settings vary lighting, materials and cameras or replace \mbox{a green-\allowbreak{}screen background} & \pIICircled{4} Reduces visual differences between simulated and real \mbox{scenes for zero-shot visual policies} \\
\pIIPairDivider{0.15}{pair-en-24-14-3}{pair-en-24-14-4}
\pIICarry{pair-en-24-14-3}{pair-en-24-14-4}{\textbf{ManiSkill3}}{(continued)} & \pIICircled{5} Record\allowbreak{}Episode records states and actions uniformly, exportable on demand as point clouds, voxels, RGB-D, \mbox{or LeRobot format} & \pIICircled{5} Removes format mismatch with downstream training frameworks \\
\pIIrowrule
\textbf{NVIDIA Physical\allowbreak{}AI-\allowbreak{}Robotics-\allowbreak{}Manipulation-\allowbreak{}Single\allowbreak{}Arm}\par 2025.03 \cite{r174}\label{pair-en-24-15-0} & \pIICircled{1} scene\_\allowbreak{}synthesizer procedurally generates random-\allowbreak{}height platforms, blocks, and cabinets/\allowbreak{}drawers with varied sizes, handles, and opening directions in Isaac Sim & \pIICircled{1} Teleoperation is costly. The dataset requires zero human labeling for 38,386 trajectories and 3.33M frames \\
\pIIPairDivider{0.15}{pair-en-24-15-0}{pair-en-24-15-1}
\pIICarry{pair-en-24-15-0}{pair-en-24-15-1}{\textbf{NVIDIA Physical\allowbreak{}AI-\allowbreak{}Robotics-\allowbreak{}Manipulation-\allowbreak{}Single\allowbreak{}Arm}}{(continued)} & \pIICircled{2} Fully automatic TAMP: PDDLStream for high-level symbolic planning and grasp/place sampling, cuRobo for GPU-\allowbreak{}accelerated collision-\allowbreak{}free motion planning, with no RL trial-\allowbreak{}and-\allowbreak{}error or human demonstration & \pIICircled{2} Automatic sampling of valid grasp/place poses and collision-\allowbreak{}free path solving \mbox{in long-\allowbreak{}horizon manipulation} \\
\pIIPairDivider{0.15}{pair-en-24-15-1}{pair-en-24-15-2}
\pIICarry{pair-en-24-15-1}{pair-en-24-15-2}{\textbf{NVIDIA Physical\allowbreak{}AI-\allowbreak{}Robotics-\allowbreak{}Manipulation-\allowbreak{}Single\allowbreak{}Arm}}{(continued)} & \pIICircled{3} A texture-\allowbreak{}augmented subset procedurally replaces table, background, and object textures & \pIICircled{3} Makes the simulated view closer to the camera images recorded on hardware \\
\pIIPairDivider{0.15}{pair-en-24-15-2}{pair-en-24-15-3}
\pIICarry{pair-en-24-15-2}{pair-en-24-15-3}{\textbf{NVIDIA Physical\allowbreak{}AI-\allowbreak{}Robotics-\allowbreak{}Manipulation-\allowbreak{}Single\allowbreak{}Arm}}{(continued)} & \pIICircled{4} Converts two-view 512×512 RGB, 53/81-dimensional states, 7D end-effector deltas and 8D joint actions to LeRobot. Some subsets include linearly mapped depth from 0 to 6 m. Six curriculum subsets progress from easy to hard. & \pIICircled{4} Adapts to different control architectures and supports curriculum learning \\
\pIIrowrule
\textbf{RoboTwin 1.0}\par 2025.04 \cite{r194}\label{pair-en-24-16-0} & \pIICircled{1} \textbf{Sim-real hardware alignment}: with the COBOT Magic dual-arm platform as the standard, the intrinsics, FOV, and mounting poses of 4 RealSense cameras are strictly aligned in SAPIEN, and real teleoperation data are collected as a baseline & \pIICircled{1} Reduces discrepancies in hardware and visual \mbox{sensing between simulation and deployment} \\
\pIIPairDivider{0.15}{pair-en-24-16-0}{pair-en-24-16-1}
\pIICarry{pair-en-24-16-0}{pair-en-24-16-1}{\textbf{RoboTwin 1.0}}{(continued)} & \pIICircled{2} \textbf{Generative digital-\allowbreak{}twin assets}: a VLM expands appearance descriptions \ensuremath{\rightarrow} image generation expands visual variants \ensuremath{\rightarrow} a 3D generative foundation model reconstructs meshes, normals, and textures from single images, filtered by UCLIP-I and verified by GPT-4V & \pIICircled{2} Traditional 3D scanning is costly and \mbox{lacks asset diversity} \\
\pIIPairDivider{0.15}{pair-en-24-16-1}{pair-en-24-16-2}
\pIICarry{pair-en-24-16-1}{pair-en-24-16-2}{\textbf{RoboTwin 1.0}}{(continued)} & \pIICircled{3} Functional/\allowbreak{}contact points are labeled on assets, with functional, approach, and lateral axes defined & \pIICircled{3} Without explicit contact geometry an LLM cannot tell how to grasp and manipulate a generated 3D object \\
\pIIPairDivider{0.15}{pair-en-24-16-2}{pair-en-24-16-3}
\pIICarry{pair-en-24-16-2}{pair-en-24-16-3}{\textbf{RoboTwin 1.0}}{(continued)} & \pIICircled{4} \textbf{Spatial-\allowbreak{}relation-\allowbreak{}aware LLM code generation}: infers end-\allowbreak{}effector-object-table constraints from functional axes, calls IK and collision APIs, runs randomized rollouts filtered by geometric checks, and exports HDF5 or LeRobot & \pIICircled{4} Coordinated bimanual demonstrations require expensive expert teleoperation \\
\pIIrowrule
\textbf{RoboTwin 2.0}\par 2025.06 \cite{r184}\label{pair-en-24-17-0} & \pIICircled{1} RoboTwin-OD contains 731 objects in 147 categories (Rodin RGB-to-3D, Objaverse distractors, Part\allowbreak{}Net-\allowbreak{}Mobility articulated objects), with 15 human-verified descriptions at varying detail levels per object & \pIICircled{1} Varies objects and instructions to address limited language transfer \mbox{in VLA models} \\
\pIIPairDivider{0.15}{pair-en-24-17-0}{pair-en-24-17-1}
\pIICarry{pair-en-24-17-0}{pair-en-24-17-1}{\textbf{RoboTwin 2.0}}{(continued)} & \pIICircled{2} \textbf{Simulation-\allowbreak{}in-\allowbreak{}the-\allowbreak{}loop MLLM code repair}: runs the code in SAPIEN and returns logs and keyframes of collisions, IK failures and unmet goals to the MLLM for revision. Reported expert-program success rose by 10.9\% and \mbox{peaked at 71.3\%} & \pIICircled{2} One-shot LLM code generation in 1.0 \mbox{had limited success} \\
\pIIPairDivider{0.15}{pair-en-24-17-1}{pair-en-24-17-2}
\pIICarry{pair-en-24-17-1}{pair-en-24-17-2}{\textbf{RoboTwin 2.0}}{(continued)} & \pIICircled{3} \textbf{Cross-\allowbreak{}embodiment adaptive synthesis}: grasp offsets and path planning adapt automatically to the DoF, workspace, and gripper geometry of 5 dual-arm platforms & \pIICircled{3} Limitations of a \mbox{single hardware platform} \\
\pIIPairDivider{0.15}{pair-en-24-17-2}{pair-en-24-17-3}
\pIICarry{pair-en-24-17-2}{pair-en-24-17-3}{\textbf{RoboTwin 2.0}}{(continued)} & \pIICircled{4} \textbf{Five-\allowbreak{}dimensional strong domain randomization}: clutter, lighting, background and surface materials, table height, and rewritten language instructions & \pIICircled{4} Addresses idealized simulation and prevents policies from cheating through collisions or memorizing joint angles at \mbox{a fixed height} \\
\pIIPairDivider{0.15}{pair-en-24-17-3}{pair-en-24-17-4}
\pIICarry{pair-en-24-17-3}{pair-en-24-17-4}{\textbf{RoboTwin 2.0}}{(continued)} & \pIICircled{5} Each task has clean/\allowbreak{}randomized subsets, in native and LeRobot v3.0 formats across 50 tasks and more \mbox{than 100k trajectories} & \pIICircled{5} Provides training cases and two levels of difficulty for evaluation \\
\pIIrowrule
\textbf{Holodeck v2}\par 2025.08 \cite{r195}\label{pair-en-24-18-0} & \pIICircled{1} Assets switch from retrieval to on-demand generation: GPT-Image-1 generates a global reference image in the target style to fix lighting and art style, then transparent-\allowbreak{}background front views converted by local Hunyuan3D 2.1 into glb \mbox{with PBR materials} & \pIICircled{1} A fixed library offers few rare objects and can combine objects whose visual styles \mbox{do not match} \\
\pIIPairDivider{0.15}{pair-en-24-18-0}{pair-en-24-18-1}
\pIICarry{pair-en-24-18-0}{pair-en-24-18-1}{\textbf{Holodeck v2}}{(continued)} & \pIICircled{2} GPT-o3 parses text and reference images into object lists, a VLM checks generated images for redundant sub-parts, continuous floor textures are extracted, and assets are rescaled to predicted physical heights & \pIICircled{2} Reduces occlusion artifacts from image segmentation and fixes object scale errors \\
\pIIPairDivider{0.15}{pair-en-24-18-1}{pair-en-24-18-2}
\pIICarry{pair-en-24-18-1}{pair-en-24-18-2}{\textbf{Holodeck v2}}{(continued)} & \pIICircled{3} DAG constraints + mesh-level collision DFS + solver-\allowbreak{}conflict feedback: 10 spatial primitives with safety margins, acyclic dependency and grounding rules, topological placement, and conflict feedback to GPT-o3 & \pIICircled{3} The reported collision-free rate on open-domain scenes rose from 37.14\% to 97.14\%. \\
\pIIPairDivider{0.15}{pair-en-24-18-2}{pair-en-24-18-3}
\pIICarry{pair-en-24-18-2}{pair-en-24-18-3}{\textbf{Holodeck v2}}{(continued)} & \pIICircled{4} Natural-\allowbreak{}language editing at layout and asset levels to move, delete, restyle or add objects & \pIICircled{4} Enables interactive \mbox{editing after generation} \\
\pIIPairDivider{0.15}{pair-en-24-18-3}{pair-en-24-18-4}
\pIICarry{pair-en-24-18-3}{pair-en-24-18-4}{\textbf{Holodeck v2}}{(continued)} & \pIICircled{5} Covers indoor and open domains in multiple art styles, exportable to Blender and UE 5.6 & \pIICircled{5} Expands beyond indoor-only scenes tied to a single simulator \\
\pIIrowrule
\textbf{DexCanvas-\allowbreak{}v0}\par 2025.10 \cite{r176}\label{pair-en-24-19-0} & \pIICircled{1} 21 manipulation modes designed per the Cutkosky grasp taxonomy, covering 22 object geometries and \mbox{8 hand sizes} & \pIICircled{1} Unconstrained collection can overrepresent the skills an operator \mbox{repeats most often} \\
\pIIPairDivider{0.15}{pair-en-24-19-0}{pair-en-24-19-1}
\pIICarry{pair-en-24-19-0}{pair-en-24-19-1}{\textbf{DexCanvas-\allowbreak{}v0}}{(continued)} & \pIICircled{2} Fits a MANO hand model to 120 Hz hybrid mocap synchronized with RGB-D (70 h), then trains a PPO residual policy in Isaac Gym to reproduce physical object motion in closed loop (87.5\% reported success) & \pIICircled{2} Open-loop replay of mocap in simulation causes interpenetration, slipping, and floating from noise \mbox{and soft-tissue deformation} \\
\pIIPairDivider{0.15}{pair-en-24-19-1}{pair-en-24-19-2}
\pIICarry{pair-en-24-19-1}{pair-en-24-19-2}{\textbf{DexCanvas-\allowbreak{}v0}}{(continued)} & \pIICircled{3} After a successful replay, the solver exports contact points and 3D forces and torques at each frame & \pIICircled{3} Human hand videos and mocap lack physical consistency \mbox{and contact-\allowbreak{}force labels} \\
\pIIPairDivider{0.15}{pair-en-24-19-2}{pair-en-24-19-3}
\pIICarry{pair-en-24-19-2}{pair-en-24-19-3}{\textbf{DexCanvas-\allowbreak{}v0}}{(continued)} & \pIICircled{4} Perturbation (80.9\% success) and unseen YCB objects (72.5\%) expand the data 100× to 7,000 h, with contact-\allowbreak{}based cross-\allowbreak{}morphology retargeting to \mbox{robot hands refined by RL} & \pIICircled{4} Human dexterous data are limited in scale and hard to transfer to robots \\
\pIIrowrule
\textbf{ToucHD-Sim}\par 2026.02 \cite{r158}\label{pair-en-24-20-0} & \pIICircled{1} Converts 1,043 objects from Object\allowbreak{}Folder 2.0 and Omni\allowbreak{}Object3D to point clouds and uses an improved material point method (IMPM) to simulate nonlinear large deformation and slip on elastic silicone skins & \pIICircled{1} Structured tactile data of dynamic contact are scarce and costly to collect \\
\pIIPairDivider{0.15}{pair-en-24-20-0}{pair-en-24-20-1}
\pIICarry{pair-en-24-20-0}{pair-en-24-20-1}{\textbf{ToucHD-Sim}}{(continued)} & \pIICircled{2} Aligns objects tangent to the elastomer before pressing, runs 4 atomic contact actions (30 deformed-mesh frames each), and rotates left/right translations into up/down to \mbox{obtain 6 actions} & \pIICircled{2} Reduces idle travel and covers multi-directional tangential slip \\
\pIIPairDivider{0.15}{pair-en-24-20-1}{pair-en-24-20-2}
\pIICarry{pair-en-24-20-1}{pair-en-24-20-2}{\textbf{ToucHD-Sim}}{(continued)} & \pIICircled{3} Renders the same deformed meshes in Blender for 5 optical sensors (GelSight, DIGIT, GelSight Mini, GelSlim, DuraGel), matching each sensor's \mbox{textures, markers, and LED illumination} & \pIICircled{3} Supplies cross-sensor paired data and physically consistent marker displacements without manual labeling \\
\pIIPairDivider{0.15}{pair-en-24-20-2}{pair-en-24-20-3}
\pIICarry{pair-en-24-20-2}{pair-en-24-20-3}{\textbf{ToucHD-Sim}}{(continued)} & \pIICircled{4} Laplacian variance filters static redundant frames (leaving about 252k samples) & \pIICircled{4} Removes redundancy from tiny deformation between consecutive frames \\
\pIIrowrule
\textbf{RoboCasa365}\par 2026.03 \cite{r183}\label{pair-en-24-21-0} & \pIICircled{1} 50 kitchen layouts × 50 styles from real U.S. homes drawn from Zillow listings form 2,500 pretraining scenes, plus 10 target scenes with fully isolated styles & \pIICircled{1} Bridges the gap with real home layouts and holds out scene styles to test transfer \\
\pIIPairDivider{0.15}{pair-en-24-21-0}{pair-en-24-21-1}
\pIICarry{pair-en-24-21-0}{pair-en-24-21-1}{\textbf{RoboCasa365}}{(continued)} & \pIICircled{2} Adds 57 designer-made asset categories and uses a two-stage LLM workflow to build 65 atomic and 300 composite tasks (220 requiring mobile manipulation) & \pIICircled{2} Lowers the manual design cost of scaling assets and composite tasks \\
\pIIPairDivider{0.15}{pair-en-24-21-1}{pair-en-24-21-2}
\pIICarry{pair-en-24-21-1}{pair-en-24-21-2}{\textbf{RoboCasa365}}{(continued)} & \pIICircled{3} Unified Omron base + Panda embodiment (20 fps, 3-view RGB) with a Pretrain/Target split combining 612 h of human teleoperation and 100× MimicGen augmentation of 60 atomic tasks (1,615 h total) & \pIICircled{3} Provides uniform large-scale trajectories for multi-task policy pretraining \\
\pIIPairDivider{0.15}{pair-en-24-21-2}{pair-en-24-21-3}
\pIICarry{pair-en-24-21-2}{pair-en-24-21-3}{\textbf{RoboCasa365}}{(continued)} & \pIICircled{4} Reads simulator state to auto-label subtask index, skill name, stage, and sub-\allowbreak{}instruction across 300 composite tasks, then exports LeRobot v3.0 & \pIICircled{4} Avoids costly manual stage labeling needed by hierarchical policies \mbox{and world models} \\
\pIIrowrule
\textbf{SDG-\allowbreak{}Robot\allowbreak{}Sim}\par 2026.05 \cite{r182}\label{pair-en-24-22-0} & \pIICircled{1} Uses OpenUSD, with Isaac Sim for simulation and rendering and Omniverse for scene orchestration. Scene assets come from SAGE-10k, SceneSmith and MolmoSpaces. Poly Haven and ambientCG HDRIs vary the lighting & \pIICircled{1} Rare contacts and unusual or long-horizon scenes are expensive to record \mbox{on real systems} \\
\pIIPairDivider{0.15}{pair-en-24-22-0}{pair-en-24-22-1}
\pIICarry{pair-en-24-22-0}{pair-en-24-22-1}{\textbf{SDG-\allowbreak{}Robot\allowbreak{}Sim}}{(continued)} & \pIICircled{2} Pairs wheeled, quadruped, fixed-arm, dual-arm and humanoid robots and dexterous hands with six parallel pipelines: Isaac Lab collisions, MobilityGen, MimicGen/DexMimicGen, DreamZero, Simulario, and BONES SEED with SOMA. & \pIICircled{2} Supplies cross-embodiment collision, navigation, manipulation, and whole-body motion examples for world models \mbox{and policy training} \\
\pIIPairDivider{0.15}{pair-en-24-22-1}{pair-en-24-22-2}
\pIICarry{pair-en-24-22-1}{pair-en-24-22-2}{\textbf{SDG-\allowbreak{}Robot\allowbreak{}Sim}}{(continued)} & \pIICircled{3} Releases simulator poses, joints, contacts and success labels alongside JSON and automatic captions. The pipeline applies rule and sidecar checks, deduplicates records and uses a VLM to review artifacts. & \pIICircled{3} Supplies state and contact checks beyond video and flags interpenetration, floating objects, and distorted joints \\
\pIIPairDivider{0.15}{pair-en-24-22-2}{pair-en-24-22-3}
\pIICarry{pair-en-24-22-2}{pair-en-24-22-3}{\textbf{SDG-\allowbreak{}Robot\allowbreak{}Sim}}{(continued)} & \pIICircled{4} Video-\allowbreak{}centric output packed into 377 WebDataset shards with a global index for streaming training over 373,703 clips & \pIICircled{4} A common shard format and index support distributed reading across generators \\
\pIIrowrule
\textbf{Yootta/\allowbreak{}World-\allowbreak{}Sim\allowbreak{}Ready-\allowbreak{}Home}\par 2026.09 \cite{r196}\label{pair-en-24-23-0} & \pIICircled{1} Real home-design CAD models cleaned, aligned, and fitted with collision boxes, PBR textures, roughness, metalness, mass, density, friction, and restitution & \pIICircled{1} Objects in generic asset libraries lack real physical properties and \mbox{real interior logic} \\
\pIIPairDivider{0.15}{pair-en-24-23-0}{pair-en-24-23-1}
\pIICarry{pair-en-24-23-0}{pair-en-24-23-1}{\textbf{Yootta/\allowbreak{}World-\allowbreak{}Sim\allowbreak{}Ready-\allowbreak{}Home}}{(continued)} & \pIICircled{2} Builds 500 complete residences (4,462 rooms, 31,711 object placements) from real designs with per-scene \mbox{manual physical review} & \pIICircled{2} Screens generated scenes for floating objects, interpenetration and collider errors \\
\pIIPairDivider{0.15}{pair-en-24-23-1}{pair-en-24-23-2}
\pIICarry{pair-en-24-23-1}{pair-en-24-23-2}{\textbf{Yootta/\allowbreak{}World-\allowbreak{}Sim\allowbreak{}Ready-\allowbreak{}Home}}{(continued)} & \pIICircled{3} Packaged in OpenUSD as usdz files with native RGB, depth, and semantic rendering & \pIICircled{3} Narrows the domain gap between simulated rendering and real vision \\
\pIIPairDivider{0.15}{pair-en-24-23-2}{pair-en-24-23-3}
\pIICarry{pair-en-24-23-2}{pair-en-24-23-3}{\textbf{Yootta/\allowbreak{}World-\allowbreak{}Sim\allowbreak{}Ready-\allowbreak{}Home}}{(continued)} & \pIICircled{4} An extensible task-\allowbreak{}generation framework records 30 Hz 640×480 RGB-D trajectories, with scenes and tasks stored separately under an RLDS-like index & \pIICircled{4} Lowers the engineering barrier for embodied models to use household scene data \\
\pIIrowrule
\textbf{Humanoid World}\par 2026.12 \cite{r178}\label{pair-en-24-24-0} & \pIICircled{1} Geometry-appearance dual-\allowbreak{}modality real-scene reconstruction: Hesai Kosmo One captures LiDAR and multi-view RGB synchronously. LiDAR provides millimeter-\allowbreak{}level collision geometry and 3DGS photorealistic appearance, registered in one metric frame across 50 real scenes & \pIICircled{1} Registers visible appearance to collision geometry in the same frame \\
\pIIPairDivider{0.15}{pair-en-24-24-0}{pair-en-24-24-1}
\pIICarry{pair-en-24-24-0}{pair-en-24-24-1}{\textbf{Humanoid World}}{(continued)} & \pIICircled{2} The Newton physics engine, with 1K assets generated automatically by a coding agent covering rigid, articulated, deformable, granular, and liquid objects, each passing geometric alignment, dynamics calibration, \mbox{and task-level execution tests} & \pIICircled{2} Includes nonrigid physics and tests generated assets for geometric \mbox{or numerical failures} \\
\pIIPairDivider{0.15}{pair-en-24-24-1}{pair-en-24-24-2}
\pIICarry{pair-en-24-24-1}{pair-en-24-24-2}{\textbf{Humanoid World}}{(continued)} & \pIICircled{3} Defines 100 tasks in three tiers through object goal states and stage predicates, not a fixed joint trajectory. The tasks can be instantiated on G1 with 6-DoF hands or H2 \mbox{with 22-DoF hands} & \pIICircled{3} Goal predicates separate task completion from a specific set of joint trajectories \\
\pIIPairDivider{0.15}{pair-en-24-24-2}{pair-en-24-24-3}
\pIICarry{pair-en-24-24-2}{pair-en-24-24-3}{\textbf{Humanoid World}}{(continued)} & \pIICircled{4} Humanoid Composer self-\allowbreak{}evolving data engine: an LLM agent decomposes tasks and retrieves, rewrites, or composes skills from a Markdown skill library, writing code for missing skills with reference to \mbox{first/\allowbreak{}third-\allowbreak{}person human videos} & \pIICircled{4} The authors report less than two hours of human effort per task with skill \mbox{retrieval and synthesis} \\
\pIIPairDivider{0.15}{pair-en-24-24-3}{pair-en-24-24-4}
\pIICarry{pair-en-24-24-3}{pair-en-24-24-4}{\textbf{Humanoid World}}{(continued)} & \pIICircled{5} Two-level simulation checks of stage completion and transitions plus VLM keyframe review. Failures trigger automatic code repair, and new skills that pass are written back \mbox{to the library} & \pIICircled{5} Failed stage predicates can identify where the generated skill needs repair \\
\pIIPairDivider{0.15}{pair-en-24-24-4}{pair-en-24-24-5}
\pIICarry{pair-en-24-24-4}{pair-en-24-24-5}{\textbf{Humanoid World}}{(continued)} & \pIICircled{6} Runs domain-randomized rollouts in parallel. About 10\% pass the filters & \pIICircled{6} A rollout that fails the filters is not counted as an accepted demonstration \\
\pIIPairDivider{0.15}{pair-en-24-24-5}{pair-en-24-24-6}
\pIICarry{pair-en-24-24-5}{pair-en-24-24-6}{\textbf{Humanoid World}}{(continued)} & \pIICircled{7} Evaluates on the same scene, across scenes and from simulation to hardware. A real G1 runs the \mbox{closed-loop hardware tests} & \pIICircled{7} On basic tasks, the paper reports a Pearson correlation of 0.910 between simulated and real success rates \\
\pIIendguard
\end{longtable}\endgroup

\pIIsummary{\textbf{Summary.} Simulation can retain the state used to generate a demonstration and replay the action against a task predicate. A planner, an RL expert, a transformed human demonstration and generated solver code each define a different source for that action. Generated assets and scans broaden the available scenes. Soft-body and contact models determine which forces are credible. Passing a simulator check can verify the goal in that model, but transfer to hardware still depends on the geometry, dynamics and sensors that the model approximates.}

\FloatBarrier
\subsection{Human Egocentric and Hand-Object Interaction Data}\label{sec:3.3}

\FloatBarrier
\subsubsection{Human hands as proxies: form and roles in training}\label{sec:3.3.1}

A camera worn on the head, chest or wrist can record hand-object interaction without a robot on site. Some rigs also record synchronized depth, inertial measurements (IMU), gaze, audio or touch. The view can resemble that of a robot wrist camera, but the actions are still human. EPIC-\allowbreak{}KITCHENS-\allowbreak{}100~\cite{r197} reports 100 h and Egocentric-\allowbreak{}10K~\cite{r198} reports 10,000 h. HubEgo-100K~\cite{r199} lists 30,120 h cumulatively. EgoSuite-\allowbreak{}Open100K~\cite{r200} describes a planned release of 100,000 h, not 100,000 h already distributed in its first batch.

Unscripted collection extends from kitchens to factories, shops, pharmacies, hotels and outdoor sites, often with long bimanual tasks. Lab studies can use motion capture and 3D scans to fit hand and body parameters, articulation, object pose and contact at millimeter scale. ARCTIC~\cite{r201} contains 339 sequences and OakInk2~\cite{r202} contains 627. In the field, smartphones, headsets and wearable cameras allow longer recordings but require estimates of camera motion, hand pose, depth or semantic labels. Estimates from SLAM and vision models do not have the same error characteristics as laboratory measurements.

Verb-noun labels and narration describe the activity. A task, subtask and atomic-action hierarchy can also identify its component steps. Camera trajectories in 6 DoF, depth, point clouds and 3D poses instead describe the geometry. A human hand and a robot gripper make different contacts. Occlusion can hide those contacts, and RGB or pose alone seldom supplies a force measurement.

Egocentric video supplies observations of how people handle objects for representation and world-model training. A reconstructed wrist or finger trajectory can act as a proxy for a robot action, but it is not a command sent to a robot. VITRA-1M~\cite{r203} converts about 1.22 million atomic action segments into image, language and action triples in a robot-training format. Those segments add proxy supervision without adding \mbox{new episodes on hardware}.

Hierarchical language labels and long-horizon task structure help models learn task decomposition and planning, while contact, touch, and depth provide supervision for physical interaction in fine manipulation. In addition, datasets provide cross-subject, unseen-environment, and unseen-object splits and benchmarks such as action recognition and anticipation, hand-object pose estimation, and intent understanding, so performance can be tested on people, objects or settings absent from training.

\FloatBarrier
\subsubsection{From action understanding to robot-oriented data at 100k hours}\label{sec:3.3.2}

\begingroup\surveyTableType
\setlength{\tabcolsep}{3.4pt}\setlength{\pIIAvailable}{\dimexpr\linewidth-8\tabcolsep\relax}
\setlength{\emergencystretch}{2em}\renewcommand{\arraystretch}{1.10}
\begin{longtable}{@{}>{\RaggedRight\arraybackslash}p{0.2\pIIAvailable}>{\RaggedRight\arraybackslash}p{0.2\pIIAvailable}>{\RaggedRight\arraybackslash}p{0.2\pIIAvailable}>{\RaggedRight\arraybackslash}p{0.2\pIIAvailable}>{\RaggedRight\arraybackslash}p{0.2\pIIAvailable}@{}}
\pIIcaption{5}{Table 25.}{Egocentric hand-object interaction: sources and scale}\\[3pt]
\toprule\rowcolor{surveytablehead}
{\bfseries \textbf{Dataset / date}} & {\bfseries \textbf{Capture device}} & {\bfseries \textbf{Scenes / tasks}} & {\bfseries \textbf{Scale}} & {\bfseries \textbf{Key labels}} \\
\midrule\endfirsthead
\pIIcaption{5}{Table 25.}{Egocentric hand-object interaction: sources and scale (continued)}\\[2pt]
\toprule\rowcolor{surveytablehead}
{\bfseries \textbf{Dataset / date}} & {\bfseries \textbf{Capture device}} & {\bfseries \textbf{Scenes / tasks}} & {\bfseries \textbf{Scale}} & {\bfseries \textbf{Key labels}} \\
\midrule\endhead
\endfoot\bottomrule\endlastfoot
\textbf{MIME}\par 2018.10 \cite{r204} & Head-\allowbreak{}mounted Kinect and Baxter arm & 20 tabletop tasks using one or both arms & 8,260 demonstrations pairing human \mbox{and robot actions} & Egocentric RGB-D \mbox{and joint trajectories} \\
\pIIrowrule
\textbf{EPIC-\allowbreak{}KITCHENS-\allowbreak{}100}\par 2020.06 \cite{r197} & Head-\allowbreak{}mounted camera & Unscripted activity in 45 home kitchens & 89,977 action segments in 100 h & Verb/noun classes \mbox{and object boxes} \\
\pIIrowrule
\textbf{Ego4D}\par 2021.10 \cite{r205} & 14 wearable devices & 136 scenarios across 74 cities in 9 countries & 3,670 h, 931 wearers & Dense narrations \mbox{and five benchmarks} \\
\pIIrowrule
\textbf{HOI4D}\par 2022.03 \cite{r206} & Helmet with \mbox{two RGB-D cameras} & Interaction tasks at two levels of complexity & 800 object instances \mbox{in 16 categories} & 4D panoptic seg + MANO + 6D poses \\
\pIIrowrule
\textbf{ARCTIC}\par 2022.04 \cite{r201} & 54 Vicon cameras and nine RGB cameras & Bimanual manipulation \mbox{of articulated objects} & 339 sequences & SMPL-X + articulation + dense contact \\
\pIIrowrule
\textbf{MECCANO Multimodal}\par 2022.09 \cite{r207} & A helmet with RGB-D and eye tracking & Toy motorbike assembly as a proxy \mbox{for industrial assembly} & 20 subjects, 20 synchronized RGB-D \mbox{and gaze videos} & Active / next-active objects and gaze \\
\pIIrowrule
\textbf{Ego-Exo4D}\par 2023.11 \cite{r208} & Project Aria with four or five GoPro cameras & 8 categories \mbox{of skilled activities} & 1,286 h, 740 participants, 123 \mbox{scenes, 5,035 takes} & Expert commentary, 3D poses and \mbox{ratings of skill} \\
\pIIrowrule
\textbf{OakInk2}\par 2024.03 \cite{r202} & Four RGB cameras and 12 OptiTrack cameras & Extended tasks requiring both hands & 627 sequences (363 + 264), 75 objects & MANO and SMPL-X with tasks labeled \mbox{at three levels} \\
\pIIrowrule
\textbf{HOT3D}\par 2024.06 \cite{r209} & OptiTrack with Project Aria or Quest 3 & Four scenarios \mbox{from daily life} & 33 objects, 19 subjects & UmeTrack/\allowbreak{}MANO + object 6D poses \\
\pIIrowrule
\textbf{EgoDex}\par 2025.05 \cite{r210} & Apple Vision Pro & Reversible / \mbox{reset-free / reset tasks} & 829 h & SE(3) poses \mbox{of 68 joints} \\
\pIIrowrule
\textbf{VITRA-1M / VITRA-\allowbreak{}Tele\allowbreak{}Data}\par 2025.10 \cite{r203} & Existing video and teleoperation using leader arms and gloves & Manipulation with \mbox{the human hand} & 1,222,918 segments \mbox{of atomic actions} & Triples of image, language \mbox{and 3D action} \\
\pIIrowrule
\textbf{Egocentric-\allowbreak{}10K}\par 2025.11 \cite{r198} & A custom wide-angle camera worn \mbox{on the head} & 85 real factories & 10,000 h recorded from 2,138 workers & Fisheye camera intrinsics and checks \mbox{of hand visibility} \\
\pIIrowrule
\textbf{WIYH}\par 2025.12 \cite{r211} & Capture with the \mbox{Oracle Suite kit} & Ten types of workplace & A high-confidence core of 600 h & Vision, language and touch \mbox{paired with actions} \\
\pIIrowrule
\textbf{Dream\allowbreak{}Dojo-\allowbreak{}HV}\par 2026.02 \cite{r212} & Crowdsourced first-person video with no device details reported & Manipulation with or without locomotion in homes, factories, shops, \mbox{schools and offices} & 43,827 h, 1.135M trajectories, \mbox{about 6,015 skills} & Per-episode text and continuous latent actions as \mbox{a common proxy} \\
\pIIrowrule
\textbf{Xperience-\allowbreak{}10M}\par 2026.03 \cite{r213} & HOMIE worn \mbox{on the head} & Recordings in homes, factories, hospitals \mbox{and outdoor spaces} & \textasciitilde{}720M depth frames, 16M label sentences & 4D experience structure + \mbox{five semantic levels} \\
\pIIrowrule
\textbf{EgoLive}\par 2026.04 \cite{r214} & JoyEgoCam worn as \mbox{a stereo headset} & Home service, retail work, pharmacies \mbox{and logistics settings} & 1,680 h, 65,866 episodes, 346 tasks & Atomic subtasks, depth and \mbox{MANO hand poses} \\
\pIIrowrule
\textbf{EgoTouch\_\allowbreak{}hdf5}\par 2026.05 \cite{r215} & Wearable cameras paired with gloves \mbox{that sense pressure} & Manipulation involving contact between a hand and an object & 1,891 episodes \mbox{covering 208 tasks} & 256-cell \mbox{touch per hand} \\
\pIIrowrule
\textbf{Open-AoE}\par 2026.07 \cite{r216} & Contributor phones & Four levels: domain, scene, task and object & 500+ contributors, \mbox{400+ phone models} & Metric trajectories, MANO hands and text \mbox{in two languages} \\
\pIIrowrule
\textbf{EgoSuite-\allowbreak{}Open100K}\par 2026.08 \cite{r200} & EgoStandard and EgoPro capture headsets & 7 environment categories, 128 scene types & Planned 100k h in two parts: 90k h and 10k h & 3D poses of 21 hand joints and \mbox{a bad-frame flag} \\
\pIIrowrule
\textbf{Xperience 2}\par 2026.11 \cite{r217} & HOMIE Headset 2 and a handheld LiDAR & Records tasks and \mbox{scans the scene} & 1,589 metric 3D scans, 4,230 recordings (131 \mbox{h, 74 tasks)} & Cross-modal registration of \mbox{3D scene assets} \\
\pIIrowrule
\textbf{HEIR}\par 2026.11 \cite{r218} & Pupil Neon glasses + Galaxea R1 Lite & Extended interactions in home service tasks & NR & Intent + subtask \mbox{layers + robot actions} \\
\pIIrowrule
\textbf{Physical\allowbreak{}AI-\allowbreak{}Human-\allowbreak{}1M-\allowbreak{}100K}\par 2026.11 \cite{r219} & Stereo head cameras with \mbox{optional wrist cameras} & 9 environment types, in the wild \mbox{and in studios} & 3.406M episodes and 100k h open, from about 1M h in \mbox{the full collection} & T1/T2 language + 6-DoF head + 21 keypoints per hand \\
\pIIrowrule
\textbf{Open-\allowbreak{}Human\allowbreak{}WAM-\allowbreak{}50K}\par 2026.11 \cite{r220} & Reuses existing video without a capture rig & First-person video from \mbox{five public datasets} & 31.39M physical segments over 50,000 h & 3D wrist pose, a 16-D hand action vector \mbox{and nested subsets} \\
\pIIrowrule
\textbf{HubEgo-100K}\par 2026.11 \cite{r199} & Head-worn phones & About 83\% \mbox{in real workplaces} & 30,120 h cumulative, 72,754 \mbox{episodes, 56 task types} & Occupational categories with instructions \mbox{for each step} \\
\pIIendguard
\end{longtable}\endgroup

\begin{figure}[!htbp]
\centering
\includegraphics[width=\linewidth,height=.72\textheight,keepaspectratio]{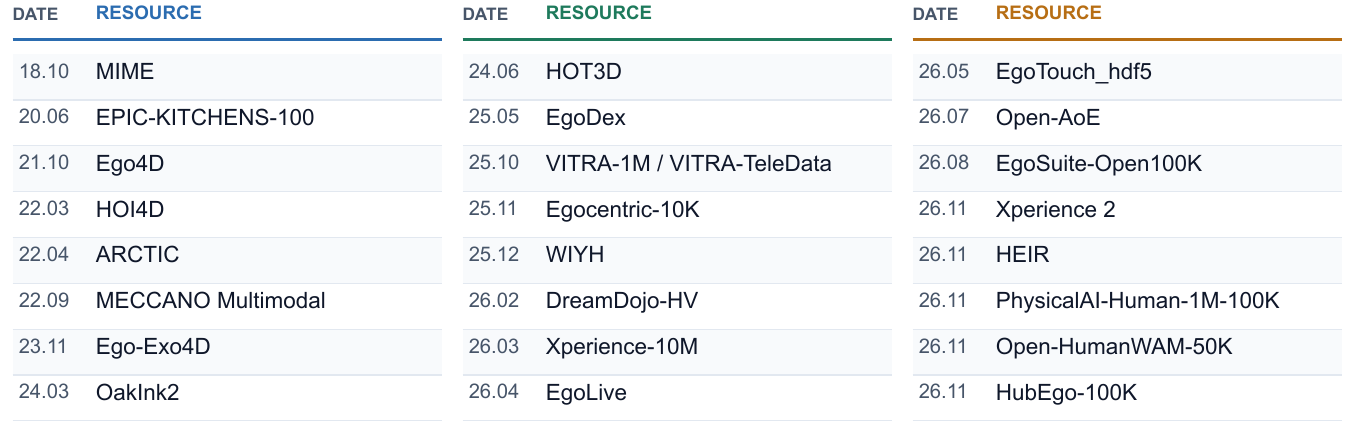}
\caption*{\textbf{Figure 35.}\enspace Egocentric hand-object interaction: release chronology.}
\end{figure}

\noindent Figure 35 dates the egocentric releases. The discussion distinguishes three uses of the recordings: recognizing actions, reconstructing 3D interactions and training robot policies.

\pIILead{(1) Beginnings (2018-2021).} MIME~\cite{r204} recorded human demonstrations with a head-mounted Kinect strictly paired with robot kinesthetic teaching, first linking egocentric human video to robot trajectories. EPIC-KITCHENS-100 and Ego4D~\cite{r205} targeted video understanding, centered on unscripted long videos, dense narration, and action-class labels, laying the foundation for egocentric semantic understanding.

\pIILead{(2) 3D interaction (2022-2024).} HOI4D~\cite{r206}, ARCTIC, OakInk2 and HOT3D~\cite{r209} went beyond action labels. RGB-D cameras, optical motion capture and 3D scanning supplied precise references for MANO hand parameters, 6D object poses, articulation states and contact. MECCANO Multimodal~\cite{r207} records gaze during industrial assembly. Ego-Exo4D~\cite{r208} synchronizes views from first- and third-person cameras.

\pIILead{(3) Robot-oriented capture (2025-2026).} Starting with EgoDex~\cite{r210}, datasets explicitly target robots and VLA pretraining. Capture shifts to consumer headsets, smartphones, and custom wearable kits, reaching tens to hundreds of thousands of hours. Labeling shifts to fully or semi-automatic pipelines of SLAM, hand reconstruction, stereo depth, and vision-language models. Modalities expand to touch (WIYH~\cite{r211}, EgoTouch\_hdf5~\cite{r215}), 3D scene scans (Xperience 2~\cite{r217}), and human-robot interaction intent (HEIR~\cite{r218}), with storage moving to embodied-training formats such as HDF5, LeRobot, and MCAP.

Dream\allowbreak{}Dojo-\allowbreak{}HV~\cite{r212} reports about 44,000 h of human video. Physical\allowbreak{}AI-\allowbreak{}Human-\allowbreak{}1M-\allowbreak{}100K~\cite{r219} distinguishes 100,000 open hours from approximately 1M h in the full collection. Both target pretraining for embodied models. Section 3.1 instead covers dexterous-\allowbreak{}hand teleoperation on hardware, including SharpaDex v1.0~\cite{r171}.

Figure 36 separates successive releases, reuse of video for new training segments, sampling for evaluation, and reuse of a method or specification. A shared method alone does not establish that a recording was copied.

The EPIC-KITCHENS source version is not specified for VITRA-1M. Egocentric-10K sampled frames for comparison, not as evidence that the entire training corpus was inherited.

DreamDojo-HV and PhysicalAI-Human-1M-100K report new recordings. DreamDojo trains its world model on both DreamDojo-HV and EgoDex. That is a training mixture, not evidence of shared source video.

\par\addvspace{6pt}\noindent\begin{minipage}{\linewidth}
\centering
\includegraphics[width=\linewidth,height=.72\textheight,keepaspectratio]{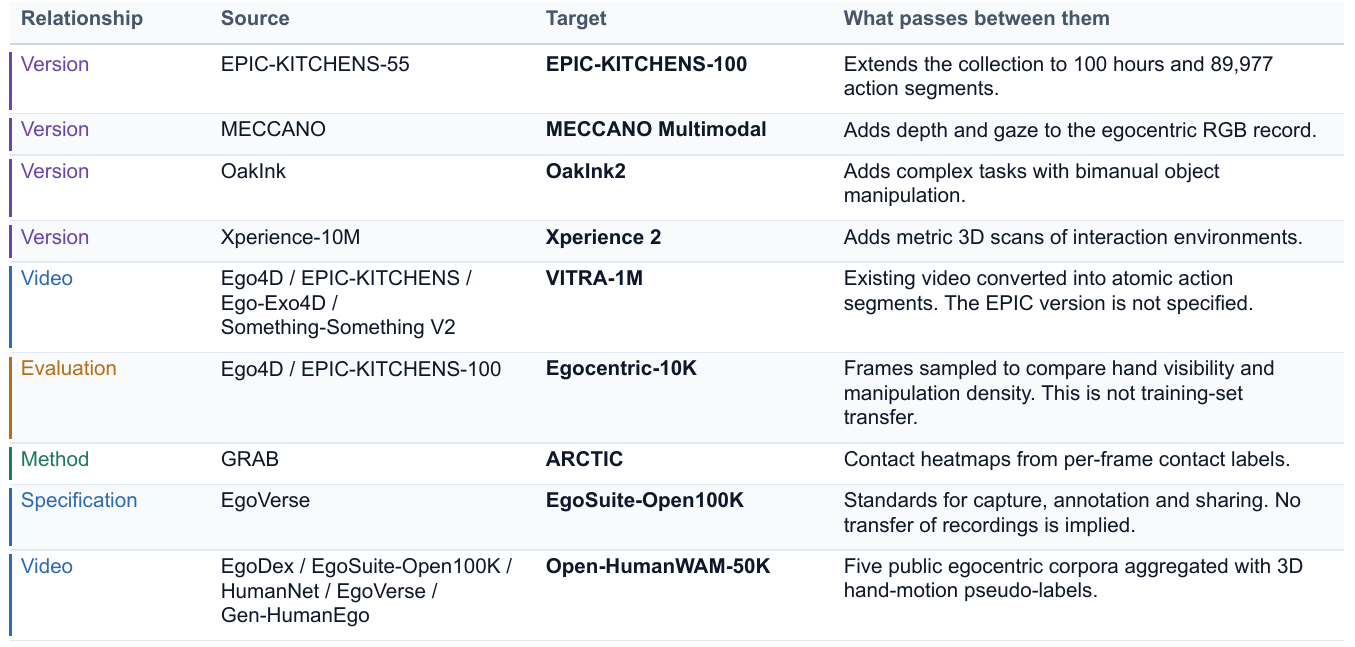}
\captionof*{figure}{\textbf{Figure 36.}\enspace Egocentric hand-object interaction: source and method relationships.}
\end{minipage}\par\addvspace{6pt}

\begin{pIIBranches}
\item \textbf{Version iteration}: EPIC-KITCHENS-100 extends EPIC-KITCHENS-55 to 100 hours and 89,977 action segments and uses a Faster R-CNN fine-tuned on EPIC-55 to generate object boxes for all frames automatically. MECCANO Multimodal adds depth and gaze to the RGB-only MECCANO (WACV 2021). OakInk2 extends its predecessor OakInk from single-hand, short single actions to bimanual long-horizon complex tasks. Xperience 2 adds metric-scale 3D scene scans and Scan-HOMIE cross-modal registration on top of Xperience-10M~\cite{r213}'s egocentric behavior records, with both generations captured by Ropedia's HOMIE headset.
\item \textbf{Data reuse}: two entries in this category collect no new video and instead perform secondary construction over public egocentric corpora. VITRA-1M converts raw videos from four public datasets (Ego4D, EPIC-KITCHENS without a specified release version, Ego-Exo4D, and Something-Something V2) into 1,222,918 atomic action segments. Open-HumanWAM-50K~\cite{r220} aggregates five public egocentric corpora (including EgoDex and EgoSuite-Open100K from this section alongside HumanNet, EgoVerse, and Gen-HumanEgo, totaling 104,289 raw hours) and retains 50,000 filtered hours with 3D hand-motion pseudo-labels.
\item \textbf{Evaluation reference}: when building its evaluation set, Egocentric-10K randomly samples 10,000 frames each from Ego4D and EPIC-KITCHENS-100 to compare hand visibility and active-manipulation density. These frames are reused for evaluation, not as a source of training segments.
\item \textbf{Method/\allowbreak{}specification reference}: ARCTIC follows GRAB when constructing contact heatmaps from per-frame contact labels~\cite{r201}. Lightwheel~\cite{r200} reports aligning EgoSuite-Open100K with EgoVerse guidelines for capture, annotation and sharing.
\end{pIIBranches}

\pIILead{Datasets without explicit dependency:} MIME, HOI4D, HOT3D, WIYH, EgoLive~\cite{r214}, EgoTouch\_hdf5, Open-AoE~\cite{r216}, HEIR, and HubEgo-100K show no data or version dependency on other datasets in this category, so they are not drawn in Figure 36. Ego-Exo4D and Ego4D are both led by Meta FAIR, but no data inheritance between them is documented, so no link is drawn. VITRA-1M and Open-AoE both use HaWoR for hand reconstruction, and Open-AoE's training converters natively support VLA policies such as VITRA. These are shared tools or compatible model interfaces rather than dataset dependencies.

\FloatBarrier
\subsubsection{Lab precision versus in-the-wild scale}\label{sec:3.3.3}

\begin{figure}[!htbp]
\centering
\includegraphics[width=\linewidth,height=.72\textheight,keepaspectratio]{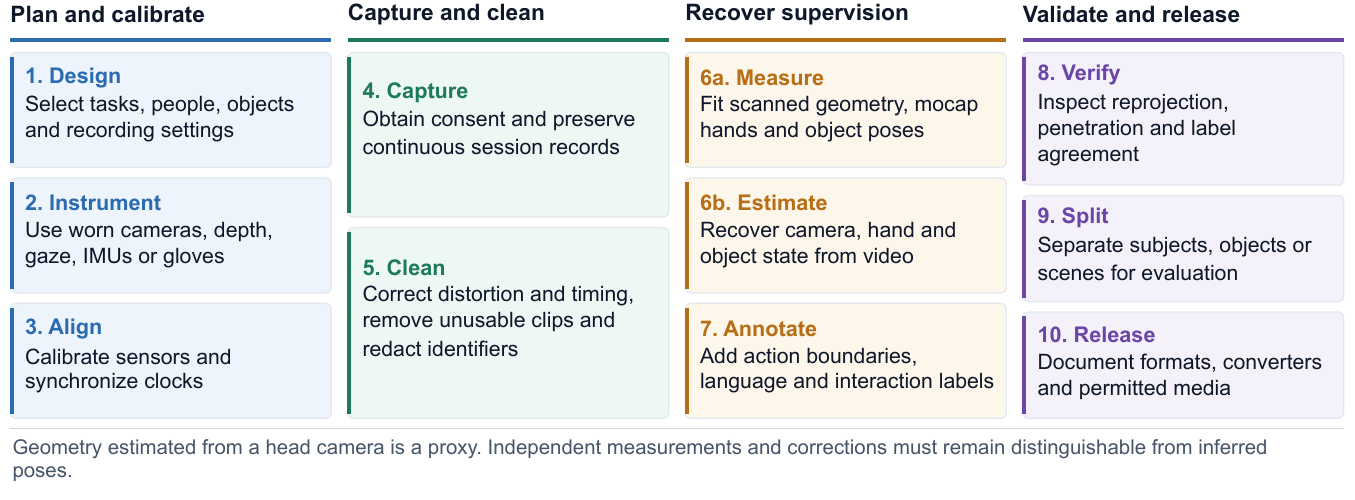}
\caption*{\textbf{Figure 37.}\enspace Egocentric hand-object interaction: construction workflow.}
\end{figure}

Figure 37 compares ten decisions in egocentric capture, from choosing the task and camera to releasing labels with their calibration and timing information.

\pIILead{(1) Task and scene planning:} EPIC-KITCHENS-100 records activity from entering to leaving the kitchen without prescribing a task. MIME specifies 20 tabletop tasks and HOI4D defines 54 interaction tasks. Larger collections can track coverage by environment, scene and task instead of relying on a single total.

\pIILead{(2) Capture system setup:} the core is an egocentric camera worn on the head (or chest), such as action cameras, RGB-D cameras, AR/\allowbreak{}VR headsets, smartphones, or custom headsets. Depending on research goals, wrist cameras (to compensate for occlusion), depth or stereo cameras, IMUs, eye trackers, microphones, data or tactile gloves, and external optical motion capture may be added.

\pIILead{(3) Calibration and spatiotemporal synchronization:} camera intrinsics and mutual extrinsics are calibrated, and heterogeneous streams are aligned to a unified timeline via hardware triggers, timecode, audio alignment, or software clocks, laying the foundation for 3D reconstruction and multimodal fusion.

\pIILead{(4) Raw data capture:} collectors are recruited with informed consent and record in real or controlled environments, usually continuously for long periods, organized by session or segment.

\pIILead{(5) Preprocessing and cleaning:} correct lens distortion, realign clocks and divide long videos into clips. Projects reject unusable views, including missing hands, blur, overexposure and non-egocentric footage. Faces, license plates and identifying screen text may need redaction.

\pIILead{(6) Geometric and motion annotation:} laboratory capture fits scanned subject and object templates to motion-capture trajectories to estimate MANO or SMPL-X parameters, 6D object poses, articulation and contact. Field pipelines estimate camera motion with SLAM and depth with stereo or monocular models. Tools such as HaMeR and HaWoR then estimate 3D hand pose. A fitted or inferred contact is not a direct force measurement.

\pIILead{(7) Semantic annotation:} action or subtask boundaries are segmented on the timeline, labeled with verb-noun classes or natural-language descriptions, and supplemented as needed with hand and active-object boxes, segmentation masks, and hierarchical task structure. Labeling has evolved from crowdsourcing and collectors' spoken narration to a human-machine mode of ``VLM pre-labeling + human verification + LLM rewriting and expansion''.

\pIILead{(8) Quality control:} annotator agreement tests consistency, reprojection checks estimated 3D geometry, and hand-object penetration checks physical plausibility. A model review may flag additional cases. Projects can correct or remove samples that fail the relevant check.

\pIILead{(9) Splits and benchmark construction:} training, validation, and test sets are split disjointly by subject, scene, object, or environment, with benchmark tasks designed to evaluate generalization.

\pIILead{(10) Packaging and release:} formats include HDF5, WebDataset, LeRobot and MCAP. Download, visualization and conversion tools specify how to access and interpret the accompanying labels.

\FloatBarrier
\subsubsection{Which hand, object and contact labels can be recovered?}\label{sec:3.3.4}

Table 26 identifies which recordings support claims about hand motion, contact or intent.

\begingroup\surveyTableType
\setlength{\tabcolsep}{3.4pt}\setlength{\pIIAvailable}{\dimexpr\linewidth-4\tabcolsep\relax}
\setlength{\emergencystretch}{2em}\renewcommand{\arraystretch}{1.10}
\begin{longtable}{@{}>{\RaggedRight\arraybackslash}p{0.15\pIIAvailable}>{\RaggedRight\arraybackslash}p{0.5\pIIAvailable}>{\RaggedRight\arraybackslash}p{0.35\pIIAvailable}@{}}
\pIIcaption{3}{Table 26.}{Egocentric hand-object interaction: construction choices and trade-offs}\\[3pt]
\toprule\rowcolor{surveytablehead}
{\bfseries \textbf{Dataset / date}} & {\bfseries \textbf{Specific modifications}} & {\bfseries \textbf{Problems addressed}} \\
\midrule\endfirsthead
\pIIcaption{3}{Table 26.}{Egocentric hand-object interaction: construction choices and trade-offs (continued)}\\[2pt]
\toprule\rowcolor{surveytablehead}
{\bfseries \textbf{Dataset / date}} & {\bfseries \textbf{Specific modifications}} & {\bfseries \textbf{Problems addressed}} \\
\midrule\endhead
\endfoot\bottomrule\endlastfoot
\textbf{MIME}\par 2018.10 \cite{r204}\label{pairmap-en-26-1-1} & \pIICircled{1} Pairs each human demonstration with kinesthetic teaching on Baxter. A head-mounted Kinect records the human task in RGB-D. The scene is reset before the arm is guided in gravity-compensation mode through the same task. The release contains 8,260 paired sets & \pIICircled{1} Lack of cross-\allowbreak{}morphology paired supervision for the same scene and task makes it hard to learn mappings from human video to \mbox{robot joint trajectories} \\
\pIIPairDivider{0.15}{pairmap-en-26-1-1}{pairmap-en-26-1-2}
\pIICarry{pairmap-en-26-1-1}{pairmap-en-26-1-2}{\textbf{MIME}}{(continued)} & \pIICircled{2} 3 RGB-D cameras on the robot side, one overhead and two at the wrists, with synchronized joint-angle time series & \pIICircled{2} The camera views and joint angles record \mbox{the robot motion} \\
\pIIPairDivider{0.15}{pairmap-en-26-1-2}{pairmap-en-26-1-3}
\pIICarry{pairmap-en-26-1-2}{pairmap-en-26-1-3}{\textbf{MIME}}{(continued)} & \pIICircled{3} 20 everyday task types covering single-arm and bimanual collaboration, each with objects of various \mbox{appearances and sizes} & \pIICircled{3} Earlier collections often captured only grasping or pushing \mbox{rather than several everyday tasks} \\
\pIIrowrule
\textbf{EPIC-\allowbreak{}KITCHENS-\allowbreak{}100}\par 2020.06 \cite{r197}\label{pairmap-en-26-2-1} & \pIICircled{1} Fully unscripted multi-day kitchen recording with the camera screen off so participants do not change habits. Some participants re-record years later for a cross-time domain-\allowbreak{}adaptation benchmark. Participants may delete private segments before upload & \pIICircled{1} Unscripted recordings preserve everyday routines, and repeat visits support comparison over time. \\
\pIIPairDivider{0.15}{pairmap-en-26-2-1}{pairmap-en-26-2-2}
\pIICarry{pairmap-en-26-2-1}{pairmap-en-26-2-2}{\textbf{EPIC-\allowbreak{}KITCHENS-\allowbreak{}100}}{(continued)} & \pIICircled{2} \textbf{Pause-\allowbreak{}and-\allowbreak{}Talk narration}: the wearer pauses the video while memory is fresh and narrates actions, keeping narration timestamps. 5 native languages are supported, transcribed by ASR drafts and manually corrected or \mbox{translated into English} & \pIICircled{2}\pIICircled{3} Egocentric actions are dense and overlapping, making it hard for third-party annotators to judge true intent \\
\pIIPairDivider{0.15}{pairmap-en-26-2-2}{pairmap-en-26-2-3}
\pIICarry{pairmap-en-26-2-2}{pairmap-en-26-2-3}{\textbf{EPIC-\allowbreak{}KITCHENS-\allowbreak{}100}}{(continued)} & \pIICircled{3} \textbf{Two-stage temporal boundaries}: candidate intervals from narration timestamps plus temporal localization, then refined by AMT crowd workers. At least 3 annotators per segment, outliers removed by tIoU and the median \mbox{taken, with temporal overlap allowed}\par \pIIInsideMethod{}\pIICircled{4} Faster R-CNN and the 100DOH hand-object detector automatically generate hand contact states and interacting-\allowbreak{}object boxes for all \textasciitilde{}20M frames & \pIICircled{3}\pIICircled{4} Drawing boxes and setting boundaries on every frame is \mbox{costly and inconsistent across annotators} \\
\pIIPairDivider{0.15}{pairmap-en-26-2-3}{pairmap-en-26-2-5}
\pIICarry{pairmap-en-26-2-3}{pairmap-en-26-2-5}{\textbf{EPIC-\allowbreak{}KITCHENS-\allowbreak{}100}}{(continued)} & \pIICircled{5} spaCy dependency parsing extracts verbs and nouns while preserving phrasal verbs, then experts cluster them into 97 verb classes, 300 noun classes, and \mbox{4,053 action classes} & \pIICircled{5} Free narration cannot serve directly \mbox{as structured labels} \\
\pIIPairDivider{0.15}{pairmap-en-26-2-5}{pairmap-en-26-2-6}
\pIICarry{pairmap-en-26-2-5}{pairmap-en-26-2-6}{\textbf{EPIC-\allowbreak{}KITCHENS-\allowbreak{}100}}{(continued)} & \pIICircled{6} Separate ``unseen kitchens'' and ``tail classes'' evaluations on a hidden test set & \pIICircled{6} Frequent actions can dominate the score and hide failures on \mbox{rare actions or unseen kitchens} \\
\pIIrowrule
\textbf{Ego4D}\par 2021.10 \cite{r205}\label{pairmap-en-26-3-1} & \pIICircled{1} Decentralized global collection: 14 teams in 74 cities across 9 countries recruited independently, 931 wearers recorded 3,670 hours in 136 scenarios with 14 device types & \pIICircled{1} Earlier collections often covered one setting, such as a kitchen, with \mbox{little geographic or demographic variation} \\
\pIIPairDivider{0.15}{pairmap-en-26-3-1}{pairmap-en-26-3-2}
\pIICarry{pairmap-en-26-3-1}{pairmap-en-26-3-2}{\textbf{Ego4D}}{(continued)} & \pIICircled{2} Some subsets also capture audio, IMU, synchronized multi-view video, 3D environment scans, stereo \mbox{video, and gaze} & \pIICircled{2} Only subsets with the additional sensors provide \mbox{gaze, geometry or motion measurements} \\
\pIIPairDivider{0.15}{pairmap-en-26-3-2}{pairmap-en-26-3-3}
\pIICarry{pairmap-en-26-3-2}{pairmap-en-26-3-3}{\textbf{Ego4D}}{(continued)} & \pIICircled{3} Multi-layer privacy processing: consent standards per local regulations, automatic blurring of faces, license plates, and other PII with manual spot checks. A 612-hour social subset with unblurred faces kept \mbox{under explicit authorization} & \pIICircled{3} Large-scale public recording poses privacy risks, while social research needs faces \\
\pIIPairDivider{0.15}{pairmap-en-26-3-3}{pairmap-en-26-3-4}
\pIICarry{pairmap-en-26-3-3}{pairmap-en-26-3-4}{\textbf{Ego4D}}{(continued)} & \pIICircled{4} Indexes all videos with 3.85 million time-\allowbreak{}stamped narration sentences, about 13-15 per minute, \mbox{for downstream retrieval and sampling} & \pIICircled{4} Thousands of hours of untrimmed video lack fine-\allowbreak{}grained semantic indices for \mbox{diverse downstream tasks} \\
\pIIPairDivider{0.15}{pairmap-en-26-3-4}{pairmap-en-26-3-5}
\pIICarry{pairmap-en-26-3-4}{pairmap-en-26-3-5}{\textbf{Ego4D}}{(continued)} & \pIICircled{5} Five benchmarks cover episodic memory, hand-object interaction, AV diarization, social interaction and forecasting. The interaction task includes Pre/PNR/Post keyframes, while LAM and TTM specify the social tasks & \pIICircled{5} A common egocentric benchmark was missing for tasks at different time horizons \\
\pIIPairDivider{0.15}{pairmap-en-26-3-5}{pairmap-en-26-3-6}
\pIICarry{pairmap-en-26-3-5}{pairmap-en-26-3-6}{\textbf{Ego4D}}{(continued)} & \pIICircled{6} Supplies command-line download tools, lower-resolution videos and features extracted in advance & \pIICircled{6} Lower-resolution video and precomputed features offer alternatives to retrieving all full-resolution footage. \\
\pIIrowrule
\textbf{HOI4D}\par 2022.03 \cite{r206}\label{pairmap-en-26-4-1} & \pIICircled{1} A Kinect v2 and a RealSense D455 fixed on a helmet form a dual RGB-D rig whose depth measurements complement each other at near and mid-far range & \pIICircled{1} A single depth sensor \mbox{has noise and blind spots} \\
\pIIPairDivider{0.15}{pairmap-en-26-4-1}{pairmap-en-26-4-2}
\pIICarry{pairmap-en-26-4-1}{pairmap-en-26-4-2}{\textbf{HOI4D}}{(continued)} & \pIICircled{2} The CAD library covers 800 object instances in 16 categories, 7 rigid and 9 articulated. Part kinematic trees describe how the articulated pieces move\par \pIIInsideMethod{}\pIICircled{3} The simple tier uses pick-\allowbreak{}and-\allowbreak{}place on an uncluttered background. The complex tier places 10-20 objects in clutter and requires functional interaction & \pIICircled{2}\pIICircled{3}\pIICircled{4} Few egocentric corpora provide 4D interactions across object categories, especially articulated objects \\
\pIIPairDivider{0.15}{pairmap-en-26-4-2}{pairmap-en-26-4-4}
\pIICarry{pairmap-en-26-4-2}{pairmap-en-26-4-4}{\textbf{HOI4D}}{(continued)} & \pIICircled{4} Four-branch 4D annotation: 2D motion masks + 3D panoptic segmentation of static background point clouds projected and fused into 4D labels, 2D keypoints with depth alignment, temporal smoothing, and collision constraints optimized into MANO parameters. Model-free 3D boxes refined by ICP with CAD models for object 6D poses and 1-DoF part states. \mbox{Fine-\allowbreak{}grained action segmentation} & \pIICircled{4} Frame-level 4D panoptic segmentation and pose labeling at million-\allowbreak{}frame scale \mbox{is too costly} \\
\pIIPairDivider{0.15}{pairmap-en-26-4-4}{pairmap-en-26-4-5}
\pIICarry{pairmap-en-26-4-4}{pairmap-en-26-4-5}{\textbf{HOI4D}}{(continued)} & \pIICircled{5} Test split by unseen object instances & \pIICircled{5} Generalization to unseen object instances must be evaluated \\
\pIIrowrule
\textbf{ARCTIC}\par 2022.04 \cite{r201}\label{pairmap-en-26-5-1} & \pIICircled{1} 3D templates first: a 3dMD scanner creates a personal SMPL-X template per subject. An Artec handheld scanner scans objects, split in Blender into base and movable parts & \pIICircled{1}\pIICircled{3}\pIICircled{6} Self-, inter-hand, and hand-object occlusion during bimanual manipulation of articulated objects is extreme. Consumer RGB-D \mbox{cannot provide reliable ground truth} \\
\pIIPairDivider{0.15}{pairmap-en-26-5-1}{pairmap-en-26-5-2}
\pIICarry{pairmap-en-26-5-1}{pairmap-en-26-5-2}{\textbf{ARCTIC}}{(continued)} & \pIICircled{2} Two-step calibration of articulation axes: initialization by fitting circular marker trajectories, then global nonlinear optimization jointly solving axes and per-frame angles & \pIICircled{2}\pIICircled{6} Kinematic parameters of articulated objects are hard to obtain precisely \\
\pIIMethodRow{0.15}{0.5}{pairmap-en-26-5-2}{pairmap-en-26-5-3}\pIICarry{pairmap-en-26-5-2}{pairmap-en-26-5-3}{\textbf{ARCTIC}}{(continued)} & \pIICircled{3} Hardware-synchronizes 54 Vicon infrared motion-capture cameras with 9 high-resolution RGB cameras. Eight RGB views are external and one is egocentric &  \\
\pIIPairDivider{0.15}{pairmap-en-26-5-3}{pairmap-en-26-5-4}
\pIICarry{pairmap-en-26-5-3}{pairmap-en-26-5-4}{\textbf{ARCTIC}}{(continued)} & \pIICircled{4} Micro hemispherical markers of only 1.5 mm radius on the back of hands and object surfaces & \pIICircled{4} Standard reflective balls hinder natural grasps and spoil RGB realism \\
\pIIPairDivider{0.15}{pairmap-en-26-5-4}{pairmap-en-26-5-5}
\pIICarry{pairmap-en-26-5-4}{pairmap-en-26-5-5}{\textbf{ARCTIC}}{(continued)} & \pIICircled{5} Two interaction modes: ``use'' and ``grasp'' & \pIICircled{5} The recordings distinguish manipulating an object for use from simply grasping it. \\
\pIIMethodRow{0.15}{0.5}{pairmap-en-26-5-5}{pairmap-en-26-5-6}\pIICarry{pairmap-en-26-5-5}{pairmap-en-26-5-6}{\textbf{ARCTIC}}{(continued)} & \pIICircled{6} MoSh++ fits the full body to recover wrist degrees of freedom not available from MANO alone. The object's 7 DoF comprise a 6D base pose and 1D articulation, estimated from the median rotation of its markers &  \\
\pIIPairDivider{0.15}{pairmap-en-26-5-6}{pairmap-en-26-5-7}
\pIICarry{pairmap-en-26-5-6}{pairmap-en-26-5-7}{\textbf{ARCTIC}}{(continued)} & \pIICircled{7} Labels contact at mesh vertices and supplies a dense field describing the interaction & \pIICircled{7} Binary contact labels cannot describe ``near but not yet touching'' states \\
\pIIPairDivider{0.15}{pairmap-en-26-5-7}{pairmap-en-26-5-8}
\pIICarry{pairmap-en-26-5-7}{pairmap-en-26-5-8}{\textbf{ARCTIC}}{(continued)} & \pIICircled{8} Split by subject with gender balance, with egocentric and third-\allowbreak{}person evaluation protocols & \pIICircled{8} Held-out subjects test transfer to new people in both first- and third-person views \\
\pIIrowrule
\textbf{MECCANO \mbox{Multimodal}}\par 2022.09 \cite{r207}\label{pairmap-en-26-6-1} & \pIICircled{1} A toy-\allowbreak{}motorbike assembly experiment simulates industrial settings with small parts, tool use, and strong temporal dependencies. Parts differing only in size are merged \mbox{into one class} & \pIICircled{1} Factory confidentiality and participant privacy restrict \mbox{collection of industrial egocentric footage} \\
\pIIPairDivider{0.15}{pairmap-en-26-6-1}{pairmap-en-26-6-2}
\pIICarry{pairmap-en-26-6-1}{pairmap-en-26-6-2}{\textbf{MECCANO Multimodal}}{(continued)} & \pIICircled{2} A custom helmet integrates a RealSense SR300 (RGB + depth) and a Pupil Core eye tracker. Collected in Italy and the UK on two table colors\par \pIIInsideMethod{}\pIICircled{3} Cross-\allowbreak{}sensor alignment: corrects a fixed 0.4 s offset between depth and RGB. Gaze points with confidence below 0.6 are filtered, then matched frame by frame \mbox{by nearest timestamp} & \pIICircled{2}\pIICircled{3} Separate devices do not inherently align gaze, RGB and depth in space or time \\
\pIIPairDivider{0.15}{pairmap-en-26-6-2}{pairmap-en-26-6-4}
\pIICarry{pairmap-en-26-6-2}{pairmap-en-26-6-4}{\textbf{MECCANO Multimodal}}{(continued)} & \pIICircled{4} Conceptually distinguishes actions from interactions at the moment of physical contact. For take/\allowbreak{}put/\allowbreak{}align, the start frame is 0.5 s before contact & \pIICircled{4} Fuzzy semantic boundaries of actions make start/end labeling inconsistent \\
\pIIPairDivider{0.15}{pairmap-en-26-6-4}{pairmap-en-26-6-5}
\pIICarry{pairmap-en-26-6-4}{pairmap-en-26-6-5}{\textbf{MECCANO Multimodal}}{(continued)} & \pIICircled{5} Active-\allowbreak{}object boxes labeled every 0.2 s, recording estimated centers under heavy occlusion, EHOI formalized as one verb with multiple active objects & \pIICircled{5}\pIICircled{6} Supports predicting the next action or the object the person will touch next \\
\pIIPairDivider{0.15}{pairmap-en-26-6-5}{pairmap-en-26-6-6}
\pIICarry{pairmap-en-26-6-5}{pairmap-en-26-6-6}{\textbf{MECCANO Multimodal}}{(continued)} & \pIICircled{6} Next active objects (NAO) are labeled up to 3 s before contact. When picking from a pile, the whole pile is boxed & \pIICircled{6} Before contact, several parts may be plausible next targets \\
\pIIPairDivider{0.15}{pairmap-en-26-6-6}{pairmap-en-26-6-7}
\pIICarry{pairmap-en-26-6-6}{pairmap-en-26-6-7}{\textbf{MECCANO Multimodal}}{(continued)} & \pIICircled{7} Hand boxes by detector pre-\allowbreak{}labeling + manual refinement & \pIICircled{7} Reviewed hand boxes identify the hands separately from the active-object boxes. \\
\pIIPairDivider{0.15}{pairmap-en-26-6-7}{pairmap-en-26-6-8}
\pIICarry{pairmap-en-26-6-7}{pairmap-en-26-6-8}{\textbf{MECCANO Multimodal}}{(continued)} & \pIICircled{8} Splits balance country and table-color distributions & \pIICircled{8} Balancing country and table color limits differences in these conditions across splits. \\
\pIIrowrule
\textbf{Ego-Exo4D}\par 2023.11 \cite{r208}\label{pairmap-en-26-7-1} & \pIICircled{1} Synchronizes Project Aria RGB, grayscale SLAM cameras, microphones, IMU and gaze with 4-5 fixed GoPros. Participants of different skill levels perform activities \mbox{in 8 categories} & \pIICircled{1}\pIICircled{3} Synchronized recordings are needed to link the wearer's moving view \mbox{to a fixed external view} \\
\pIIPairDivider{0.15}{pairmap-en-26-7-1}{pairmap-en-26-7-2}
\pIICarry{pairmap-en-26-7-1}{pairmap-en-26-7-2}{\textbf{Ego-Exo4D}}{(continued)} & \pIICircled{2} About 10\% of recordings use a ``talk while doing'' mode & \pIICircled{2} Concurrent narration records the wearer's account during the action \\
\pIIMethodRow{0.15}{0.5}{pairmap-en-26-7-2}{pairmap-en-26-7-3}\pIICarry{pairmap-en-26-7-2}{pairmap-en-26-7-3}{\textbf{Ego-Exo4D}}{(continued)} & \pIICircled{3} Time synchronization via audio and timecode. Aria MPS solves 6DoF poses and semi-dense point clouds, and all GoPros are registered into a gravity-\allowbreak{}aligned \mbox{metric world frame} &  \\
\pIIPairDivider{0.15}{pairmap-en-26-7-3}{pairmap-en-26-7-4}
\pIICarry{pairmap-en-26-7-3}{pairmap-en-26-7-4}{\textbf{Ego-Exo4D}}{(continued)} & \pIICircled{4} Three tracks of video-language annotation: expert commentary with skill ratings from 52 domain coaches, participant narration, and third-party atomic action descriptions & \pIICircled{4}\pIICircled{7} Existing data record what was done but \mbox{not how well} \\
\pIIPairDivider{0.15}{pairmap-en-26-7-4}{pairmap-en-26-7-5}
\pIICarry{pairmap-en-26-7-4}{pairmap-en-26-7-5}{\textbf{Ego-Exo4D}}{(continued)} & \pIICircled{5} 3D poses from manual 2D keypoints + multi-view triangulation, with Auto-GT expanding body and hand 3D pseudo ground truth about 25× and 60× & \pIICircled{5} Manual multi-view 3D pose annotation is costly and limited in scale \\
\pIIPairDivider{0.15}{pairmap-en-26-7-5}{pairmap-en-26-7-6}
\pIICarry{pairmap-en-26-7-5}{pairmap-en-26-7-6}{\textbf{Ego-Exo4D}}{(continued)} & \pIICircled{6} Transfers masks of the same object \mbox{from egocentric to external views} & \pIICircled{6} Mask transfer connects the same object across egocentric and external views. \\
\pIIMethodRow{0.15}{0.5}{pairmap-en-26-7-6}{pairmap-en-26-7-7}\pIICarry{pairmap-en-26-7-6}{pairmap-en-26-7-7}{\textbf{Ego-Exo4D}}{(continued)} & \pIICircled{7} Hierarchical keystep taxonomies and step dependency graphs, plus four proficiency levels &  \\
\pIIPairDivider{0.15}{pairmap-en-26-7-7}{pairmap-en-26-7-8}
\pIICarry{pairmap-en-26-7-7}{pairmap-en-26-7-8}{\textbf{Ego-Exo4D}}{(continued)} & \pIICircled{8} Participant- and scene-\allowbreak{}disjoint splits & \pIICircled{8} Held-out people and scenes test transfer beyond the training participants and settings \\
\pIIrowrule
\textbf{OakInk2}\par 2024.03 \cite{r202}\label{pairmap-en-26-8-1} & \pIICircled{1} \textbf{Object-\allowbreak{}centric three-level task abstraction}: 39 affordances underpin 60 primitive and 150 complex tasks. A primitive dependency graph (PDG) specifies \mbox{ordering and preconditions} & \pIICircled{1}\pIICircled{5} Long activities lack structured task decomposition and dependencies \\
\pIIPairDivider{0.15}{pairmap-en-26-8-1}{pairmap-en-26-8-2}
\pIICarry{pairmap-en-26-8-1}{pairmap-en-26-8-2}{\textbf{OakInk2}}{(continued)} & \pIICircled{2} 4 RGB cameras, one egocentric and three exocentric at 30 Hz, synchronized with 12 OptiTrack cameras at 120 Hz. Markers cover the upper body, both hands, and \mbox{every part of articulated objects} & \pIICircled{2} Time-aligned cameras and markers provide a common reference for both hands and articulated parts. \\
\pIIPairDivider{0.15}{pairmap-en-26-8-2}{pairmap-en-26-8-3}
\pIICarry{pairmap-en-26-8-2}{pairmap-en-26-8-3}{\textbf{OakInk2}}{(continued)} & \pIICircled{3} \textbf{Dual-track collection}: 363 standalone primitive sequences + 264 complete complex-\allowbreak{}task sequences & \pIICircled{1}\pIICircled{3} Existing HOI data such as OakInk favor single-hand short actions and lack long-\allowbreak{}horizon, multi-step bimanual tasks \\
\pIIPairDivider{0.15}{pairmap-en-26-8-3}{pairmap-en-26-8-4}
\pIICarry{pairmap-en-26-8-3}{pairmap-en-26-8-4}{\textbf{OakInk2}}{(continued)} & \pIICircled{4} 75 objects scanned and mesh-\allowbreak{}repaired with calibrated articulation, MANO and SMPL-X fitted & \pIICircled{4}\pIICircled{6} Mocap fitting may produce penetration, floating, and other physical anomalies \\
\pIIMethodRow{0.15}{0.5}{pairmap-en-26-8-4}{pairmap-en-26-8-5}\pIICarry{pairmap-en-26-8-4}{pairmap-en-26-8-5}{\textbf{OakInk2}}{(continued)} & \pIICircled{5} \textbf{Task-\allowbreak{}specification labels}: initial state, recipe, execution path, and expert commentary &  \\
\pIIMethodRow{0.15}{0.5}{pairmap-en-26-8-5}{pairmap-en-26-8-6}\pIICarry{pairmap-en-26-8-5}{pairmap-en-26-8-6}{\textbf{OakInk2}}{(continued)} & \pIICircled{6} \textbf{Dual QC}: reprojection cross-\allowbreak{}validation with an independent 3D hand reconstruction model, plus checks of hand-object penetration and contact continuity &  \\
\pIIrowrule
\textbf{HOT3D}\par 2024.06 \cite{r209}\label{pairmap-en-26-9-1} & \pIICircled{1} High-\allowbreak{}precision 3D meshes and PBR materials for 33 rigid objects. Personalized UmeTrack hand models calibrated for 19 subjects, convertible to MANO & \pIICircled{1}\pIICircled{3} Hands and objects can hide one another, making egocentric 3D reference poses difficult to measure \\
\pIIPairDivider{0.15}{pairmap-en-26-9-1}{pairmap-en-26-9-2}
\pIICarry{pairmap-en-26-9-1}{pairmap-en-26-9-2}{\textbf{HOT3D}}{(continued)} & \pIICircled{2} Captured with both Project Aria and Meta Quest 3, covering AR glasses and VR headsets\par \pIIInsideMethod{}\pIICircled{3} SMPTE timecode and hardware triggers align headset camera streams with external OptiTrack. Light \mbox{diffusers simulate different lighting} & \pIICircled{2}\pIICircled{3} Few headset datasets track hands and objects in \mbox{3D from multiple egocentric views} \\
\pIIPairDivider{0.15}{pairmap-en-26-9-2}{pairmap-en-26-9-4}
\pIICarry{pairmap-en-26-9-2}{pairmap-en-26-9-4}{\textbf{HOT3D}}{(continued)} & \pIICircled{4} Micro markers only 3 mm in diameter & \pIICircled{4} Markers spoil visual appearance \\
\pIIPairDivider{0.15}{pairmap-en-26-9-4}{pairmap-en-26-9-5}
\pIICarry{pairmap-en-26-9-4}{pairmap-en-26-9-5}{\textbf{HOT3D}}{(continued)} & \pIICircled{5} Four everyday scenarios, each recording approximately 2 minutes with up to 6 objects. Furniture, decor, \mbox{and lighting are periodically randomized}\par \pIIInsideMethod{}\pIICircled{6} Additional object onboarding sequences with a static orbit and a handheld 360° rotation & \pIICircled{5}\pIICircled{6} Earlier data focus on static grasps and lack natural continuous interaction, as well as reference data for model-free object \mbox{tracking and reconstruction} \\
\pIIPairDivider{0.15}{pairmap-en-26-9-5}{pairmap-en-26-9-7}
\pIICarry{pairmap-en-26-9-5}{pairmap-en-26-9-7}{\textbf{HOT3D}}{(continued)} & \pIICircled{7} Automatic filtering plus manual frame-\allowbreak{}by-\allowbreak{}frame checks extract curated HOT3D-Clips. Split by subject \mbox{with hidden test ground truth} & \pIICircled{7} Reviewed clips and hidden test labels support evaluation on held-out subjects. \\
\pIIrowrule
\textbf{EgoDex}\par 2025.05 \cite{r210}\label{pairmap-en-26-10-1} & \pIICircled{1} Captured solely with Apple Vision Pro, without gloves or markers. Zero-\allowbreak{}parallax passthrough keeps the camera view consistent with the eyes\par \pIIInsideMethod{}\pIICircled{2} On-device SLAM and ARKit solve SE(3) poses of 68 upper-body and hand joints, including 25 per hand, in real time with per-joint confidence & \pIICircled{1}\pIICircled{2} Teleoperation is slow, while ordinary egocentric video supplies \mbox{no precise 3D hand poses} \\
\pIIPairDivider{0.15}{pairmap-en-26-10-1}{pairmap-en-26-10-3}
\pIICarry{pairmap-en-26-10-1}{pairmap-en-26-10-3}{\textbf{EgoDex}}{(continued)} & \pIICircled{3} Tasks classified as reversible pairs, reset-free, and reset-\allowbreak{}required to raise the share of effective manipulation \mbox{per unit time} & \pIICircled{3} Repeated \mbox{manual resets reduce recording time} \\
\pIIPairDivider{0.15}{pairmap-en-26-10-3}{pairmap-en-26-10-4}
\pIICarry{pairmap-en-26-10-3}{pairmap-en-26-10-4}{\textbf{EgoDex}}{(continued)} & \pIICircled{4} Continuous 10-15-minute sessions, with clip boundaries marked automatically by the app's pause/\allowbreak{}resume button & \pIICircled{4} Pause and resume events provide clip boundaries within a continuous session. \\
\pIIPairDivider{0.15}{pairmap-en-26-10-4}{pairmap-en-26-10-5}
\pIICarry{pairmap-en-26-10-4}{pairmap-en-26-10-5}{\textbf{EgoDex}}{(continued)} & \pIICircled{5} GPT-4 rewrites short \mbox{collector notes as structured instructions} & \pIICircled{5} On-site metadata are brief and noisy \\
\pIIPairDivider{0.15}{pairmap-en-26-10-5}{pairmap-en-26-10-6}
\pIICarry{pairmap-en-26-10-5}{pairmap-en-26-10-6}{\textbf{EgoDex}}{(continued)} & \pIICircled{6} Approximately 500 TB of raw data compressed to 2.0 TB, packaged as paired mp4 and hdf5 with on-demand decoding via torchcodec. A 48-dim bimanual \mbox{dexterous action space is distilled} & \pIICircled{6} Compression reduces the data users must transfer and store \\
\pIIrowrule
\textbf{VITRA-1M / VITRA-\allowbreak{}Tele\allowbreak{}Data}\par 2025.10 \cite{r203}\label{pairmap-en-26-11-1} & \pIICircled{1} VITRA-1M collects nothing new: raw egocentric videos of 4 public datasets are converted fully automatically into image-instruction-3D action triples without human labels & \pIICircled{1}\pIICircled{3}\pIICircled{5} Unlabeled human videos lack the 3D actions and instructions required to train these VLAs directly \\
\pIIPairDivider{0.15}{pairmap-en-26-11-1}{pairmap-en-26-11-2}
\pIICarry{pairmap-en-26-11-1}{pairmap-en-26-11-2}{\textbf{VITRA-1M / VITRA-\allowbreak{}Tele\allowbreak{}Data}}{(continued)} & \pIICircled{2} Background optical flow decides whether the camera is static or moving, using DroidCalib or DeepCalib + MoGe-2 for intrinsics and undistortion\par \pIIInsideMethod{}\pIICircled{3} HaWoR without its interpolation module reconstructs MANO hands. An improved MegaSAM using MoGe-2 depth priors estimates metric camera poses, transformed to world coordinates and spline-\allowbreak{}smoothed & \pIICircled{2}\pIICircled{3} Unknown camera parameters, distortion, and scale ambiguity in wild video \\
\pIIPairDivider{0.15}{pairmap-en-26-11-2}{pairmap-en-26-11-4}
\pIICarry{pairmap-en-26-11-2}{pairmap-en-26-11-4}{\textbf{VITRA-1M / VITRA-\allowbreak{}Tele\allowbreak{}Data}}{(continued)} & \pIICircled{4} Single-hand atomic actions are segmented at local minima of wrist velocity in world \mbox{coordinates, without predefined action classes} & \pIICircled{4} Manual action segmentation depends on predefined classes and is costly \\
\pIIMethodRow{0.15}{0.5}{pairmap-en-26-11-4}{pairmap-en-26-11-5}\pIICarry{pairmap-en-26-11-4}{pairmap-en-26-11-5}{\textbf{VITRA-1M / VITRA-\allowbreak{}Tele\allowbreak{}Data}}{(continued)} & \pIICircled{5} Future 3D palm trajectories projected onto sampled frames serve as visual prompts for GPT-4.1 to write imperative instructions, filter meaningless actions, and produce 5 paraphrases per instruction &  \\
\pIIPairDivider{0.15}{pairmap-en-26-11-5}{pairmap-en-26-11-6}
\pIICarry{pairmap-en-26-11-5}{pairmap-en-26-11-6}{\textbf{VITRA-1M / VITRA-\allowbreak{}Tele\allowbreak{}Data}}{(continued)} & \pIICircled{6} VITRA-\allowbreak{}Tele\allowbreak{}Data teleoperates XHand dexterous hands with isomorphic leader arms and MANUS gloves, retargeting hands by DexPilot-\allowbreak{}style vector optimization \mbox{plus linear mapping}\par \pIIInsideMethod{}\pIICircled{7} Dexterous-\allowbreak{}hand frames are aligned to MANO and head-camera frames. A 45-dim MANO action space serves as a superset, with unmapped dimensions masked & \pIICircled{6}\pIICircled{7} Human hands and robot dexterous hands differ in morphology, frames, and action \mbox{spaces, hindering transfer} \\
\pIIrowrule
\textbf{Egocentric-\allowbreak{}10K}\par 2025.11 \cite{r198}\label{pairmap-en-26-12-1} & \pIICircled{1} Records 2,138 frontline workers carrying out ordinary production work in 85 factories rather than \mbox{staging the tasks} & \pIICircled{1} Captures the worker's view during actual industrial tasks rather than staged activities \\
\pIIPairDivider{0.15}{pairmap-en-26-12-1}{pairmap-en-26-12-2}
\pIICarry{pairmap-en-26-12-1}{pairmap-en-26-12-2}{\textbf{Egocentric-\allowbreak{}10K}}{(continued)} & \pIICircled{2} Custom Build AI Gen 1 head-\allowbreak{}mounted monocular wide-angle camera with 128° horizontal and 67° vertical fields of view keeping both hands and the workbench in frame\par \pIIInsideMethod{}\pIICircled{3} Per-device intrinsics calibration with the Kannala-\allowbreak{}Brandt fisheye model, provided as intrinsics.\allowbreak{}json & \pIICircled{2}\pIICircled{3}\pIICircled{6} Wild datasets such as Ego4D contain much walking and idle footage, with \mbox{inconsistent sensor parameters} \\
\pIIPairDivider{0.15}{pairmap-en-26-12-2}{pairmap-en-26-12-4}
\pIICarry{pairmap-en-26-12-2}{pairmap-en-26-12-4}{\textbf{Egocentric-\allowbreak{}10K}}{(continued)} & \pIICircled{4} Removes audio and encodes all video as H.265 at 1080p and 30 fps & \pIICircled{4} Factory footage raises privacy issues and \mbox{large storage volumes} \\
\pIIPairDivider{0.15}{pairmap-en-26-12-4}{pairmap-en-26-12-5}
\pIICarry{pairmap-en-26-12-4}{pairmap-en-26-12-5}{\textbf{Egocentric-\allowbreak{}10K}}{(continued)} & \pIICircled{5} Divides the recordings into 192,900 clips with a median length of 3 minutes. WebDataset TAR shards group clips by factory and worker\par \pIIInsideMethod{}\pIICircled{6} Gemini 2.5 Flash with structured schemas quantifies hand visibility and active-\allowbreak{}manipulation density on a 30,000-frame cross-\allowbreak{}dataset evaluation set & \pIICircled{5}\pIICircled{6} Streaming 10,000 h of video and measuring the benefit per unit of training data \mbox{are different problems} \\
\pIIrowrule
\textbf{World In Your Hands (WIYH)}\par 2025.12 \cite{r211}\label{pairmap-en-26-13-1} & \pIICircled{1} Oracle Suite combines a chest unit, gloves and a backpack computer. The chest unit has 2 fisheye, 2 pinhole and 4 infrared lenses. Each glove has 6 IMUs, 5 pressure sensors \mbox{and 3 fisheye cameras} & \pIICircled{1}\pIICircled{7} Egocentric data generally lack touch \mbox{and contact force} \\
\pIIPairDivider{0.15}{pairmap-en-26-13-1}{pairmap-en-26-13-2}
\pIICarry{pairmap-en-26-13-1}{pairmap-en-26-13-2}{\textbf{World In Your Hands (WIYH)}}{(continued)} & \pIICircled{2} Skilled practitioners work through real workflows in 10 real settings such as factories, hotels, \mbox{laundries, supermarkets, and logistics centers} & \pIICircled{1}\pIICircled{2}\pIICircled{3} Traditional mocap depends on fixed labs and cannot enter real workplaces \\
\pIIPairDivider{0.15}{pairmap-en-26-13-2}{pairmap-en-26-13-3}
\pIICarry{pairmap-en-26-13-2}{pairmap-en-26-13-3}{\textbf{World In Your Hands (WIYH)}}{(continued)} & \pIICircled{3} Without external mocap, infrared, RGB, and IMU are fused to solve chest 6D pose, bilateral wrist 6D trajectories with error below 5 mm in controlled settings, \mbox{and 75-dim hand joint angles}\par \pIIInsideMethod{}\pIICircled{4} Projects the 3D hand skeleton into the image and flags segments that agree poorly with the hand mask & \pIICircled{3}\pIICircled{4} Field recordings lack external motion-capture measurements against which to check the estimated 3D action labels \\
\pIIPairDivider{0.15}{pairmap-en-26-13-3}{pairmap-en-26-13-5}
\pIICarry{pairmap-en-26-13-3}{pairmap-en-26-13-5}{\textbf{World In Your Hands (WIYH)}}{(continued)} & \pIICircled{5} Qwen2.\allowbreak{}5-\allowbreak{}VL-\allowbreak{}72B pre-\allowbreak{}segments atomic actions. Humans verify boundaries, target objects, and success/\allowbreak{}failure, then an LLM expands instructions, SAM generates masks and Foundation\allowbreak{}Stereo estimates depth and point clouds\par \pIIInsideMethod{}\pIICircled{6} Provides labels for spatial references, subtask prediction, completion checks and reasoning traces & \pIICircled{5}\pIICircled{6} Lack of higher-\allowbreak{}order reasoning supervision for planning and reflection \\
\pIIMethodRow{0.15}{0.5}{pairmap-en-26-13-5}{pairmap-en-26-13-7}\pIICarry{pairmap-en-26-13-5}{pairmap-en-26-13-7}{\textbf{World In Your Hands (WIYH)}}{(continued)} & \pIICircled{7} A 600-hour high-\allowbreak{}confidence core subset. Four modalities, namely vision, language, touch and action, packaged in HDF5 with a devkit &  \\
\pIIrowrule
\textbf{Dream\allowbreak{}Dojo-\allowbreak{}HV}\par 2026.02 \cite{r212}\label{pairmap-en-26-14-1} & \pIICircled{1} Crowdsourced egocentric human video totaling 43,827 h and 1.135M trajectories across homes, industry, retail, education, and offices, dominated by long-\allowbreak{}horizon, multi-step manipulation and loco-\allowbreak{}manipulation & \pIICircled{1}\pIICircled{2} Against the largest earlier world-model dataset used in its comparison, the project reports roughly 15× the hours, 96× the skills and 2,000× the scenes \\
\pIIPairDivider{0.15}{pairmap-en-26-14-1}{pairmap-en-26-14-2}
\pIICarry{pairmap-en-26-14-1}{pairmap-en-26-14-2}{\textbf{Dream\allowbreak{}Dojo-\allowbreak{}HV}}{(continued)} & \pIICircled{2} Each clip has a task text description, from which about 6,015 skills, 43,237 objects, and 9,869+ scenes are counted & \pIICircled{2} Task labels allow users to retrieve examples and count them by activity \\
\pIIPairDivider{0.15}{pairmap-en-26-14-2}{pairmap-en-26-14-3}
\pIICarry{pairmap-en-26-14-2}{pairmap-en-26-14-3}{\textbf{Dream\allowbreak{}Dojo-\allowbreak{}HV}}{(continued)} & \pIICircled{3} No explicit action labels are required. Continuous latent actions learned by an information-\allowbreak{}bottleneck VAE serve as a unified action proxy & \pIICircled{3} Human video lacks action labels, and action formats differ across sources \\
\pIIPairDivider{0.15}{pairmap-en-26-14-3}{pairmap-en-26-14-4}
\pIICarry{pairmap-en-26-14-3}{pairmap-en-26-14-4}{\textbf{Dream\allowbreak{}Dojo-\allowbreak{}HV}}{(continued)} & \pIICircled{4} Mixed with in-lab data spanning 55 h and EgoDex spanning 829 h at 10:1:2 for robot world-model pretraining & \pIICircled{4} Adds laboratory and EgoDex examples to the egocentric collection \mbox{during world-model training} \\
\pIIrowrule
\textbf{Xperience-\allowbreak{}10M}\par 2026.03 \cite{r213}\label{pairmap-en-26-15-1} & \pIICircled{1} Defines ``experience'' as a 4D structured record of space + action + interaction + consequence & \pIICircled{1}\pIICircled{3} Passive first-person video need not identify 3D space, \mbox{actions, interactions or their consequences} \\
\pIIPairDivider{0.15}{pairmap-en-26-15-1}{pairmap-en-26-15-2}
\pIICarry{pairmap-en-26-15-1}{pairmap-en-26-15-2}{\textbf{Xperience-\allowbreak{}10M}}{(continued)} & \pIICircled{2} A custom HOMIE head-\allowbreak{}mounted platform: 4 fisheye cameras for near-360° coverage + 2 stereo cameras + spatial microphone array + IMU, all synchronized \mbox{at microsecond level in hardware} & \pIICircled{2} Fixed motion-capture studios cannot follow workers into homes, factories, hospitals or outdoor settings \\
\pIIPairDivider{0.15}{pairmap-en-26-15-2}{pairmap-en-26-15-3}
\pIICarry{pairmap-en-26-15-2}{pairmap-en-26-15-3}{\textbf{Xperience-\allowbreak{}10M}}{(continued)} & \pIICircled{3} Fully automatic reconstruction on the Foundry platform: stereo dense depth over about 720 million frames, visual-\allowbreak{}inertial SLAM trajectories and point clouds, MANO bimanual motion, 52-keypoint full-body motion, \mbox{and hand/foot contact states} & \pIICircled{2}\pIICircled{3} Post-hoc alignment of multi-\allowbreak{}source \mbox{data drifts easily} \\
\pIIPairDivider{0.15}{pairmap-en-26-15-3}{pairmap-en-26-15-4}
\pIICarry{pairmap-en-26-15-3}{pairmap-en-26-15-4}{\textbf{Xperience-\allowbreak{}10M}}{(continued)} & \pIICircled{4} The release contains 16 million sentences labeled at five levels: task, subtask, action, interaction and object & \pIICircled{4} A continuous motion track does not identify \mbox{the boundaries between named subtasks} \\
\pIIPairDivider{0.15}{pairmap-en-26-15-4}{pairmap-en-26-15-5}
\pIICarry{pairmap-en-26-15-4}{pairmap-en-26-15-5}{\textbf{Xperience-\allowbreak{}10M}}{(continued)} & \pIICircled{5} All labels packaged into a single annotation.\allowbreak{}hdf5, with HOMIE-\allowbreak{}toolkit and Rerun visualization & \pIICircled{5} The common file and toolkit expose the reconstructed signals together \\
\pIIrowrule
\textbf{EgoLive}\par 2026.04 \cite{r214}\label{pairmap-en-26-16-1} & \pIICircled{1} JoyEgoCam leaves the face and hands free. It records stereo RGB at 2160×2160 per eye and 60 Hz over a 130°×130° field of view, alongside \mbox{a 200 Hz IMU} & \pIICircled{1} VR headsets or hand-worn devices are intrusive and affect natural motion \\
\pIIPairDivider{0.15}{pairmap-en-26-16-1}{pairmap-en-26-16-2}
\pIICarry{pairmap-en-26-16-1}{pairmap-en-26-16-2}{\textbf{EgoLive}}{(continued)} & \pIICircled{2} Captures medium- to long-\allowbreak{}horizon manipulation in home service, retail, pharmacy, logistics, and cleaning & \pIICircled{2} Teleoperation scales poorly, and lab data \mbox{lack ecological validity} \\*
\pIIPairDivider{0.15}{pairmap-en-26-16-2}{pairmap-en-26-16-3}
\pIICarry{pairmap-en-26-16-2}{pairmap-en-26-16-3}{\textbf{EgoLive}}{(continued)} & \pIICircled{3} ORB-SLAM3 fuses stereo and IMU for head 6-DoF trajectories. Hand poses are solved in two stages: HaMeR regresses MANO in monocular frames, then stereo geometric constraints refine them jointly\par \pIIInsideMethod{}\pIICircled{4} Foundation\allowbreak{}Stereo generates 1152×1152 depth maps back-\allowbreak{}projected into point clouds & \pIICircled{3}\pIICircled{4} Monocular hand estimation suffers depth ambiguity and wrist drift \\
\pIIPairDivider{0.15}{pairmap-en-26-16-3}{pairmap-en-26-16-5}
\pIICarry{pairmap-en-26-16-3}{pairmap-en-26-16-5}{\textbf{EgoLive}}{(continued)} & \pIICircled{5} Detector + BoT-SORT tracking + SAM2 generate hand-object masks. Atomic subtasks of 1-20 s are segmented automatically from contact states and trajectory changes & \pIICircled{5} Contact and changes in motion help locate the boundaries of \mbox{a manipulation step} \\
\pIIPairDivider{0.15}{pairmap-en-26-16-5}{pairmap-en-26-16-6}
\pIICarry{pairmap-en-26-16-5}{pairmap-en-26-16-6}{\textbf{EgoLive}}{(continued)} & \pIICircled{6} A fine-tuned Qwen3-\allowbreak{}VL-\allowbreak{}32B generates structured instructions in multiple stages & \pIICircled{6} Structured instructions attach language to the recorded manipulation rather than replacing its motion labels. \\
\pIIPairDivider{0.15}{pairmap-en-26-16-6}{pairmap-en-26-16-7}
\pIICarry{pairmap-en-26-16-6}{pairmap-en-26-16-7}{\textbf{EgoLive}}{(continued)} & \pIICircled{7} Calibration-board tests give a mean depth error of about 3 mm at 0.5-0.7 m. The pipeline also checks hand reprojection and uses an LLM to score four quality dimensions & \pIICircled{7} Accuracy of fully automatic labels \mbox{lacked quantitative validation} \\
\pIIrowrule
\textbf{EgoTouch\_\allowbreak{}hdf5}\par 2026.05 \cite{r215}\label{pairmap-en-26-17-1} & \pIICircled{1} A wearable multimodal system: 1 chest/head egocentric camera + 2 wrist fisheye cameras, 3 Vive Trackers, Rokoko mocap gloves with assistance from WiLoR estimates, and custom pressure gloves with 256 cells per hand & \pIICircled{1} Hand-object contact regions are heavily occluded in egocentric views, and tactile perception is missing \\
\pIIPairDivider{0.15}{pairmap-en-26-17-1}{pairmap-en-26-17-2}
\pIICarry{pairmap-en-26-17-1}{pairmap-en-26-17-2}{\textbf{EgoTouch\_\allowbreak{}hdf5}}{(continued)} & \pIICircled{2} Software synchronization: each sensor thread updates its latest snapshot, and a 30 Hz timer samples and packages them. MP4 and JSON Lines are streamed to disk \mbox{in the background} & \pIICircled{2}\pIICircled{5} Heterogeneous sensors differ in sampling \mbox{rates and latency} \\
\pIIPairDivider{0.15}{pairmap-en-26-17-2}{pairmap-en-26-17-3}
\pIICarry{pairmap-en-26-17-2}{pairmap-en-26-17-3}{\textbf{EgoTouch\_\allowbreak{}hdf5}}{(continued)} & \pIICircled{3} Tactile channels remapped from 256 dims to a 21×21 hand-shaped grid with NaN outside the contour. The right hand is mirrored so both hands share a canonical frame\par \pIIInsideMethod{}\pIICircled{4} Subtracts the first-frame baseline and repairs faulty sensor columns. Normalization is performed \mbox{separately for pressure and deformation} & \pIICircled{3}\pIICircled{4} Raw tactile signals are irregularly laid out with zero drift, dead cells, \mbox{and bending crosstalk} \\
\pIIMethodRow{0.15}{0.5}{pairmap-en-26-17-3}{pairmap-en-26-17-5}\pIICarry{pairmap-en-26-17-3}{pairmap-en-26-17-5}{\textbf{EgoTouch\_\allowbreak{}hdf5}}{(continued)} & \pIICircled{5} Truncates three videos to the shortest length for 1:1 indexing of visual and tactile frames. HDF5 packaging uses 64 parallel processes and flags issues such as duplicate frames. Equal lengths alone do not verify synchronization &  \\
\pIIPairDivider{0.15}{pairmap-en-26-17-5}{pairmap-en-26-17-6}
\pIICarry{pairmap-en-26-17-5}{pairmap-en-26-17-6}{\textbf{EgoTouch\_\allowbreak{}hdf5}}{(continued)} & \pIICircled{6} The test set is split into seen and unseen objects & \pIICircled{6} Tests previously seen objects separately from objects absent from the training set \\
\pIIrowrule
\textbf{Open-AoE}\par 2026.07 \cite{r216}\label{pairmap-en-26-18-1} & \pIICircled{1} Crowdsourced with consumer smartphones: 500+ contributors and 400+ phone models, whose differences act \mbox{as sensor-\allowbreak{}domain randomization} & \pIICircled{1} Professional capture devices are costly and cannot be crowdsourced at scale \\
\pIIPairDivider{0.15}{pairmap-en-26-18-1}{pairmap-en-26-18-2}
\pIICarry{pairmap-en-26-18-1}{pairmap-en-26-18-2}{\textbf{Open-AoE}}{(continued)} & \pIICircled{2} QC moved to the device: lightweight hand detection starts recording when hands enter the frame and stops when they leave. Voice prompts correct out-\allowbreak{}of-\allowbreak{}bounds, occlusion, and viewpoint deviation. Automatic fill light with locked frame rate and intrinsics\par \pIIInsideMethod{}\pIICircled{3} A three-layer quality funnel: on-device gating \ensuremath{\rightarrow} rule/model screening with privacy redaction \ensuremath{\rightarrow} LLM semantic review, automatically building a four-level domain-scene-task-object label tree & \pIICircled{2}\pIICircled{3} Ordinary phone recordings contain many invalid segments, wasting \mbox{storage and bandwidth} \\
\pIIPairDivider{0.15}{pairmap-en-26-18-2}{pairmap-en-26-18-4}
\pIICarry{pairmap-en-26-18-2}{pairmap-en-26-18-4}{\textbf{Open-AoE}}{(continued)} & \pIICircled{4} DROID-W + SLAM + global bundle adjustment reconstruct metric camera trajectories. HaWoR reconstructs MANO, saved in both camera and world frames & \pIICircled{4}\pIICircled{7} Format and embodiment gaps between human video and robot policies \\
\pIIPairDivider{0.15}{pairmap-en-26-18-4}{pairmap-en-26-18-5}
\pIICarry{pairmap-en-26-18-4}{pairmap-en-26-18-5}{\textbf{Open-AoE}}{(continued)} & \pIICircled{5} Atomic actions with Chinese-English descriptions across 175 verb classes, manually reviewed \mbox{to correct hallucinations} & \pIICircled{5} Human reviewers check the bilingual action labels for \mbox{details unsupported by the recordings} \\
\pIIPairDivider{0.15}{pairmap-en-26-18-5}{pairmap-en-26-18-6}
\pIICarry{pairmap-en-26-18-5}{pairmap-en-26-18-6}{\textbf{Open-AoE}}{(continued)} & \pIICircled{6} Checks completeness, correctness and consistency separately. Correctness includes smoothness and IK failures when retargeting to a 28-DoF robot. Consistency uses Idefics2 scores and manual review of a sample & \pIICircled{6} Quality of automatic labels lacked \mbox{quantifiable acceptance criteria} \\
\pIIMethodRow{0.15}{0.5}{pairmap-en-26-18-6}{pairmap-en-26-18-7}\pIICarry{pairmap-en-26-18-6}{pairmap-en-26-18-7}{\textbf{Open-AoE}}{(continued)} & \pIICircled{7} Supplies visualization, 4D reconstruction and cross-embodiment retargeting \mbox{tools, plus conversion to LeRobot} &  \\
\pIIrowrule
\textbf{EgoSuite-\allowbreak{}Open100K}\par 2026.08 \cite{r200}\label{pairmap-en-26-19-1} & \pIICircled{1} ``Diversity by design'': a three-level system of 7 environments \ensuremath{\rightarrow} 128 scene types \ensuremath{\rightarrow} 18 task types is built first, then coverage of 15,000+ scenes and 15,000+ tasks is planned and tracked, executed in a \mbox{distributed manner worldwide} & \pIICircled{1} More hours alone need not increase the variety of environments in the collection \\
\pIIPairDivider{0.15}{pairmap-en-26-19-1}{pairmap-en-26-19-2}
\pIICarry{pairmap-en-26-19-1}{pairmap-en-26-19-2}{\textbf{EgoSuite-\allowbreak{}Open100K}}{(continued)} & \pIICircled{2} EgoStandard plans 90,000 h with head-\allowbreak{}mounted stereo. EgoPro plans 10,000 h with additional left and right wrist cameras. EgoDemo supplies 50 h across all modalities & \pIICircled{2} Arms or objects can block the head camera's view of contact \\
\pIIPairDivider{0.15}{pairmap-en-26-19-2}{pairmap-en-26-19-3}
\pIICarry{pairmap-en-26-19-2}{pairmap-en-26-19-3}{\textbf{EgoSuite-\allowbreak{}Open100K}}{(continued)} & \pIICircled{3} Outputs 21 hand joints in 3D in a shared world frame for every recording, with depth and camera calibration. Selected subsets add full-body poses and event labels & \pIICircled{3} A common world frame makes hand coordinates comparable even when optional body or semantic labels are absent. \\
\pIIPairDivider{0.15}{pairmap-en-26-19-3}{pairmap-en-26-19-4}
\pIICarry{pairmap-en-26-19-3}{pairmap-en-26-19-4}{\textbf{EgoSuite-\allowbreak{}Open100K}}{(continued)} & \pIICircled{4} Per-\allowbreak{}dimension bad-frame quality channels (bad\_frame) \mbox{and statistics files} & \pIICircled{4} Users can filter bad frames separately for hand, body and camera measurements \\
\pIIPairDivider{0.15}{pairmap-en-26-19-4}{pairmap-en-26-19-5}
\pIICarry{pairmap-en-26-19-4}{pairmap-en-26-19-5}{\textbf{EgoSuite-\allowbreak{}Open100K}}{(continued)} & \pIICircled{5} Specifications aligned with the EgoVerse consortium\par \pIIInsideMethod{}\pIICircled{6} The same data exported in both LeRobot v3 and MCAP with a DevKit & \pIICircled{5}\pIICircled{6} Field alignment is costly when mixing egocentric datasets, and training and engineering debugging need different formats \\
\pIIrowrule
\textbf{Xperience 2}\par 2026.11 \cite{r217}\label{pairmap-en-26-20-1} & \pIICircled{1} A two-stage single-\allowbreak{}person protocol: the environment is scanned with a handheld LiDAR first, then tasks are recorded with HOMIE Headset 2. One scan \mbox{serves multiple recordings} & \pIICircled{1} A head-mounted camera cannot observe every part of the surrounding scene \\
\pIIPairDivider{0.15}{pairmap-en-26-20-1}{pairmap-en-26-20-2}
\pIICarry{pairmap-en-26-20-1}{pairmap-en-26-20-2}{\textbf{Xperience 2}}{(continued)} & \pIICircled{2} HOMIE Headset 2 pairs 4 global-\allowbreak{}shutter 160° fisheye cameras with a 200 Hz IMU and 4-channel spatial audio. Reported cross-\allowbreak{}sensor synchronization error is below 50 $\mu$s & \pIICircled{2} Hardware synchronization ties images, inertial measurements and spatial audio to a common time reference. \\
\pIIPairDivider{0.15}{pairmap-en-26-20-2}{pairmap-en-26-20-3}
\pIICarry{pairmap-en-26-20-2}{pairmap-en-26-20-3}{\textbf{Xperience 2}}{(continued)} & \pIICircled{3} Gravity aligns the meshes and 3D Gaussian splats in one metric frame. Camera pose from SLAM and IMU has position MAE of 1.02 cm, and stereo ranging error stays below 2.5\%\par \pIIInsideMethod{}\pIICircled{4} Scan-HOMIE cross-modal registration localizes recording frames in the scanned scene and automatically checks reprojection error, gravity direction, and depth-mesh agreement, grading pass / weak pass / fail & \pIICircled{3}\pIICircled{4} Coordinates of egocentric recordings and 3D environment structure are disconnected, so human-robot-environment cannot \mbox{be represented jointly} \\
\pIIPairDivider{0.15}{pairmap-en-26-20-3}{pairmap-en-26-20-5}
\pIICarry{pairmap-en-26-20-3}{pairmap-en-26-20-5}{\textbf{Xperience 2}}{(continued)} & \pIICircled{5} Four extension paths: real-to-sim scene reconstruction, human-\allowbreak{}to-\allowbreak{}robot motion retargeting, virtual teleoperation, and automatic long-\allowbreak{}horizon trajectory generation & \pIICircled{5} Real captured data cannot be turned directly into interactive simulation environments. Expanding data usually requires additional on-site collection at high cost \\
\pIIrowrule
\textbf{HEIR}\par 2026.11 \cite{r218}\label{pairmap-en-26-21-1} & \pIICircled{1} A three-level nested structure ``session-request round-subtask'' preserving environment-\allowbreak{}state changes and context dependencies across requests. Navigation and bimanual manipulation interleave. Deictic pronouns and targets visible only to the human are introduced deliberately & \pIICircled{1} Single-turn, short instructions do not reflect long-\allowbreak{}horizon interleaved navigation and manipulation in real home service \\
\pIIPairDivider{0.15}{pairmap-en-26-21-1}{pairmap-en-26-21-2}
\pIICarry{pairmap-en-26-21-1}{pairmap-en-26-21-2}{\textbf{HEIR}}{(continued)} & \pIICircled{2} Pupil Labs Neon glasses record first-\allowbreak{}person video, gaze and speech. The Galaxea R1 Lite supplies four camera streams, robot states and actions in LeRobot v2.1. Millisecond alignment links the human and robot records\par \pIIInsideMethod{}\pIICircled{3} People label the intended task, target object, destination and nominal plan. For each subtask they record its type, completion condition and outcome. VLMs add detail \mbox{to those labels} & \pIICircled{2}\pIICircled{3} Robots must use human gaze, speech, and history to understand ambiguous intent, and existing datasets lack such \mbox{coupled human-robot data} \\
\pIIPairDivider{0.15}{pairmap-en-26-21-2}{pairmap-en-26-21-4}
\pIICarry{pairmap-en-26-21-2}{pairmap-en-26-21-4}{\textbf{HEIR}}{(continued)} & \pIICircled{4} External VIVE Trackers validate reconstructed navigation trajectories with global RMSE of 8.55 cm & \pIICircled{4} Mobile navigation requires a reference for the movement of the robot base \\
\pIIPairDivider{0.15}{pairmap-en-26-21-4}{pairmap-en-26-21-5}
\pIICarry{pairmap-en-26-21-4}{pairmap-en-26-21-5}{\textbf{HEIR}}{(continued)} & \pIICircled{5} Evaluates four successive tasks: intent understanding, subtask planning, vision-language navigation and manipulation with both arms & \pIICircled{5} Errors accumulating across levels in long interactions must be evaluated \\
\pIIrowrule
\textbf{Physical\allowbreak{}AI-\allowbreak{}Human-\allowbreak{}1M-\allowbreak{}100K}\par 2026.11 \cite{r219}\label{pairmap-en-26-22-1} & \pIICircled{1} Human-1M totals about 1M hours, with a 100k-hour open subset of 3,405,573 episodes, 406,815 task clusters, 41,288 collectors, 81,557 scenes, and 9 environment types, combining in-the-wild and studio collection & \pIICircled{1} Physical AI lacks collections of human activity on the scale \mbox{of image and text corpora} \\
\pIIPairDivider{0.15}{pairmap-en-26-22-1}{pairmap-en-26-22-2}
\pIICarry{pairmap-en-26-22-1}{pairmap-en-26-22-2}{\textbf{Physical\allowbreak{}AI-\allowbreak{}Human-\allowbreak{}1M-\allowbreak{}100K}}{(continued)} & \pIICircled{2} The episode is the atomic unit: a proficient demonstrator performs economically valuable work toward a measurable goal typically lasting 5-10 minutes. Videos require at least 30 FPS / 480p, unaltered speed, visible hands and objects, and hands in frame for at least 95\% of the episode & \pIICircled{2} Much egocentric video has invisible hands or content unrelated to manipulation \\
\pIIPairDivider{0.15}{pairmap-en-26-22-2}{pairmap-en-26-22-3}
\pIICarry{pairmap-en-26-22-2}{pairmap-en-26-22-3}{\textbf{Physical\allowbreak{}AI-\allowbreak{}Human-\allowbreak{}1M-\allowbreak{}100K}}{(continued)} & \pIICircled{3} Two-level language: T1 is a 1-2-sentence goal summary, and T2 is a contiguous sequence of 1-10-s action segments, each specifying hand laterality, \mbox{precise verbs, and unambiguous objects} & \pIICircled{3} A video-level description does not tell when each action occurred \\
\pIIPairDivider{0.15}{pairmap-en-26-22-3}{pairmap-en-26-22-4}
\pIICarry{pairmap-en-26-22-3}{pairmap-en-26-22-4}{\textbf{Physical\allowbreak{}AI-\allowbreak{}Human-\allowbreak{}1M-\allowbreak{}100K}}{(continued)} & \pIICircled{4} Motion labels include 6-DoF head-camera pose and 21 keypoints per hand with tracking masks and confidence, plus stereo 3D reconstruction and robot motion retargeting & \pIICircled{4} Video alone lacks motion signals usable \mbox{for robot learning} \\
\pIIPairDivider{0.15}{pairmap-en-26-22-4}{pairmap-en-26-22-5}
\pIICarry{pairmap-en-26-22-4}{pairmap-en-26-22-5}{\textbf{Physical\allowbreak{}AI-\allowbreak{}Human-\allowbreak{}1M-\allowbreak{}100K}}{(continued)} & \pIICircled{5} Tests annotations, task execution, diversity and 3D tracking separately. Diversity covers tasks, scenes, collectors and environments. Tracking checks alignment, bone-length consistency and smoothness. Across 25 delivery weeks, 561k h were accepted and 461k submitted \mbox{hours were rejected} & \pIICircled{5} Deliveries from different providers need not meet the same acceptance criteria \\
\pIIPairDivider{0.15}{pairmap-en-26-22-5}{pairmap-en-26-22-6}
\pIICarry{pairmap-en-26-22-5}{pairmap-en-26-22-6}{\textbf{Physical\allowbreak{}AI-\allowbreak{}Human-\allowbreak{}1M-\allowbreak{}100K}}{(continued)} & \pIICircled{6} Organized by vendor-batch-version as LeRobot v3.0 under CC BY 4.0, usable commercially & \pIICircled{6} Eases integration with robot training frameworks and allows commercial use \\
\pIIrowrule
\textbf{Open-\allowbreak{}Human\allowbreak{}WAM-\allowbreak{}50K}\par 2026.11 \cite{r220}\label{pairmap-en-26-23-1} & \pIICircled{1} Combines 5 public egocentric video datasets (EgoDex, EgoSuite-Open100K, HumanNet, EgoVerse, and Gen-HumanEgo) totaling 104,289 h. Internet video from HumanNet supplies about 81\% of the material & \pIICircled{1} Breaks the scale ceiling of dedicated capture hardware and exploits the scene and object diversity of Internet video \\
\pIIPairDivider{0.15}{pairmap-en-26-23-1}{pairmap-en-26-23-2}
\pIICarry{pairmap-en-26-23-1}{pairmap-en-26-23-2}{\textbf{Open-\allowbreak{}Human\allowbreak{}WAM-\allowbreak{}50K}}{(continued)} & \pIICircled{2} For videos without sensor ground truth, vision models pseudo-\allowbreak{}label 3D wrist poses, camera motion, \mbox{and language descriptions} & \pIICircled{2} Internet videos lack action labels \\
\pIIPairDivider{0.15}{pairmap-en-26-23-2}{pairmap-en-26-23-3}
\pIICarry{pairmap-en-26-23-2}{pairmap-en-26-23-3}{\textbf{Open-\allowbreak{}Human\allowbreak{}WAM-\allowbreak{}50K}}{(continued)} & \pIICircled{3} Triple filtering: hand visibility, motion stability, \mbox{and active-\allowbreak{}window slicing} & \pIICircled{3} Removes segments with missing hands, camera shake or long idle periods \\
\pIIPairDivider{0.15}{pairmap-en-26-23-3}{pairmap-en-26-23-4}
\pIICarry{pairmap-en-26-23-3}{pairmap-en-26-23-4}{\textbf{Open-\allowbreak{}Human\allowbreak{}WAM-\allowbreak{}50K}}{(continued)} & \pIICircled{4} Unified into the current frame's egocentric camera coordinates. Wrist local axes redefined to match gripper grasp direction. Thumb-index distance normalized as opening & \pIICircled{4} Removes differences in frames and hand definitions across devices and bridges the action-\allowbreak{}space gap between human hands \mbox{and robot grippers} \\
\pIIPairDivider{0.15}{pairmap-en-26-23-4}{pairmap-en-26-23-5}
\pIICarry{pairmap-en-26-23-4}{pairmap-en-26-23-5}{\textbf{Open-\allowbreak{}Human\allowbreak{}WAM-\allowbreak{}50K}}{(continued)} & \pIICircled{5} The 16-dimensional bimanual action encodes each hand's 3D position, orientation quaternion and opening & \pIICircled{5} The release supplies a common action representation. A robot still needs a mapping to executable commands \\
\pIIPairDivider{0.15}{pairmap-en-26-23-5}{pairmap-en-26-23-6}
\pIICarry{pairmap-en-26-23-5}{pairmap-en-26-23-6}{\textbf{Open-\allowbreak{}Human\allowbreak{}WAM-\allowbreak{}50K}}{(continued)} & \pIICircled{6} Indices of 7 strictly nested subsets from 100 h \mbox{to 50,000 h} & \pIICircled{6} The smaller subsets are contained in the larger ones, allowing comparisons at \mbox{different training durations} \\
\pIIrowrule
\textbf{HubLabs/\allowbreak{}Hub\allowbreak{}Ego-\allowbreak{}100K}\par 2026.11 \cite{r199}\label{pairmap-en-26-24-1} & \pIICircled{1} Tens of thousands of paid contributors use head-\allowbreak{}mounted phones to record skilled work. About 83\% of the hours come from workplaces, and 99.1\% of the clips \mbox{use ultra-wide lenses} & \pIICircled{1} Head-mounted phones record paid contributors doing workplace tasks rather than only staged demonstrations. \\
\pIIPairDivider{0.15}{pairmap-en-26-24-1}{pairmap-en-26-24-2}
\pIICarry{pairmap-en-26-24-1}{pairmap-en-26-24-2}{\textbf{HubLabs/\allowbreak{}Hub\allowbreak{}Ego-\allowbreak{}100K}}{(continued)} & \pIICircled{2} A nine-stage automated pipeline in which human review takes precedence: head-mount verification to remove handheld or fixed shots. Dense VLM temporal segmentation keeping only on-task segments and recording task-focus ratio. A two-VLM panel judging hand visibility at 1 fps as a gate. Detection of children, other faces, and sensitive text, cut with 5-s buffers, and removal of audio, GPS, and device IDs. Lossless stream copy for 30 fps and re-encoding for 60 fps, splitting clips over 30 minutes evenly. Frame-\allowbreak{}interval integrity checks converting IMU timestamps to nanosecond offsets from the first frame. Duration-\allowbreak{}based rebalancing of the task distribution & \pIICircled{2} Wild recordings contain much idle, walking, and preparation footage and many clips without hands in view. Crowdsourcing involves privacy risks of children, passersby, and documents. Frame rates and sensor clocks differ across phones, with dropped frames and drift. Frequently repeated tasks can dominate the collection even when many tasks are listed \\
\pIIPairDivider{0.15}{pairmap-en-26-24-2}{pairmap-en-26-24-3}
\pIICarry{pairmap-en-26-24-2}{pairmap-en-26-24-3}{\textbf{HubLabs/\allowbreak{}Hub\allowbreak{}Ego-\allowbreak{}100K}}{(continued)} & \pIICircled{3} A VLM assigns global descriptions, step instructions and taxonomy labels across 30 job categories, 56 task types, 35 action families, 18 skill groups, 11 environments and \mbox{3 difficulty levels} & \pIICircled{3} Structured labels index skills and work settings instead of leaving clips identifiable only by filename. \\
\pIIPairDivider{0.15}{pairmap-en-26-24-3}{pairmap-en-26-24-4}
\pIICarry{pairmap-en-26-24-3}{pairmap-en-26-24-4}{\textbf{HubLabs/\allowbreak{}Hub\allowbreak{}Ego-\allowbreak{}100K}}{(continued)} & \pIICircled{4} Output in both LeRobot v3 and MCAP. Catalog.\allowbreak{}parquet records byte offsets for on-demand HTTP \mbox{Range retrieval of single clips} & \pIICircled{4} Selective retrieval avoids downloading tens of terabytes \\
\pIIendguard
\end{longtable}\endgroup

\pIIsummary{\textbf{Summary.} An egocentric camera can record how a person approaches an object without requiring a robot on site. In a lab, motion capture and scanning can supply millimeter-scale references. Field collections instead estimate camera and hand motion from video and inertial sensors, sometimes over tens or hundreds of thousands of hours. Touch sensing and scene scans add evidence not present in RGB alone. Neither a reconstructed human grasp nor its conversion into a robot training format establishes that a particular gripper can execute it.}

\FloatBarrier
\subsection{Cross-Embodiment Aggregated Data}\label{sec:3.4}

\FloatBarrier
\subsubsection{Unifying many embodiments: form and roles in training}\label{sec:3.4.1}

Cross-embodiment aggregated data are resources formed by collecting, aligning, and packaging manipulation trajectories from many robot embodiments (and sometimes human hands) under unified specifications.

\pIILead{Embodiment coverage.} The number of embodiments has grown from 7 arms in RoboNet~\cite{r221} and 22 in Open X-Embodiment~\cite{r222} (OXE~\cite{r222}) to more than 46 in lerobot/\allowbreak{}community\_dataset\_v3. Morphologies include single arms, dual arms, wheeled mobile manipulators, humanoids, multi-fingered dexterous hands, surgical robots, and human hands captured with wearables.

\pIILead{Sources.} Data may come from real teleoperation, unattended self-supervised exploration, paired human demonstrations, simulation, or format conversion of existing open datasets. Most large datasets combine several.

\pIILead{Scale and sensing.} OXE reports more than a million trajectories. ARIO reports 3,033,188 episodes~\cite{r223}. DexForce reports over two million human and robot data samples for Aligned DexWorld~\cite{r224}, not two million robot trajectories. Alongside RGB and proprioception, individual collections may include depth, point clouds, six-axis force and torque, fingertip touch, contact sound or ultrasound.

\pIILead{Action conventions.} An absolute pose and a displacement can have the same dimensions but command different motions. Pooling records requires identifying the coordinate frame, control frequency, physical units and gripper sign convention, as well as mapping fields between storage formats.

\pIILead{Uneven quality.} Community submissions differ in smoothness and success rate. OXE reports positive transfer across embodiments and a reduced need for target-hardware data in its adaptation experiments. Other uses need different records. VISTA~\cite{r225} interleaves subtask descriptions with visual goals for hierarchical world models. CoMaR contact maps and the human-robot grasp pairs in HRDexDB~\cite{r226} support contact representations. AnyBody~\cite{r227} tests transfer to unseen embodiments rather than simply pooling more trajectories for training.

\FloatBarrier
\subsubsection{Aggregation and re-integration centered on OXE}\label{sec:3.4.2}

\begingroup\surveyTableType
\setlength{\tabcolsep}{3.4pt}\setlength{\pIIAvailable}{\dimexpr\linewidth-8\tabcolsep\relax}
\setlength{\emergencystretch}{2em}\renewcommand{\arraystretch}{1.10}
\begin{longtable}{@{}>{\RaggedRight\arraybackslash}p{0.2\pIIAvailable}>{\RaggedRight\arraybackslash}p{0.2\pIIAvailable}>{\RaggedRight\arraybackslash}p{0.2\pIIAvailable}>{\RaggedRight\arraybackslash}p{0.2\pIIAvailable}>{\RaggedRight\arraybackslash}p{0.2\pIIAvailable}@{}}
\pIIcaption{5}{Table 27.}{Cross-embodiment aggregation: sources and scale}\\[3pt]
\toprule\rowcolor{surveytablehead}
{\bfseries \textbf{Dataset / date}} & {\bfseries \textbf{Embodiments}} & {\bfseries \textbf{Sources}} & {\bfseries \textbf{Scale}} & {\bfseries \textbf{Distinctive features}} \\
\midrule\endfirsthead
\pIIcaption{5}{Table 27.}{Cross-embodiment aggregation: sources and scale (continued)}\\[2pt]
\toprule\rowcolor{surveytablehead}
{\bfseries \textbf{Dataset / date}} & {\bfseries \textbf{Embodiments}} & {\bfseries \textbf{Sources}} & {\bfseries \textbf{Scale}} & {\bfseries \textbf{Distinctive features}} \\
\midrule\endhead
\endfoot\bottomrule\endlastfoot
\textbf{RoboNet}\par 2019.10 \cite{r221} & 7 robot arms & Unattended self-\allowbreak{}supervised exploration + early public data & 4 labs, 113 viewpoints. Incl. 56k Google R3 and 5,000 Fetch & Public data to which contributors \mbox{can add records} \\
\pIIrowrule
\textbf{RH20T}\par 2023.07 \cite{r228} & 7 hardware configs from 4 arms \mbox{and 4 grippers} & Force-\allowbreak{}feedback teleoperation + \mbox{paired human demos} & 147 tasks, \textasciitilde{}40 TB raw & Records force, \mbox{touch and sound} \\
\pIIrowrule
\textbf{Open X-\allowbreak{}Embodiment}\par 2023.10 \cite{r222} & 22 embodiments & Pools 60 existing collections \mbox{from physical robots} & Over 1M trajectories across 527 skills & A common format based on RLDS \\
\pIIrowrule
\textbf{DROID}\par 2024.03 \cite{r229} & Standardized Franka Panda platform \mbox{with 18 units} & Teleoperation across real collection sites & 1,417 third-person viewpoints in \mbox{564 real scenes} & Multiple people independently \mbox{describe each episode} \\
\pIIrowrule
\textbf{ARIO}\par 2024.08 \cite{r223} & Platforms include mobile dual-arm \mbox{robots and humanoids} & Real recordings, simulation and conversion from open data & About 3.03M episodes: 3,662 from real collection, 703,088 from simulation and 2,326,438 from other datasets & Five types \mbox{of sensor signal} \\
\pIIrowrule
\textbf{GR00T-\allowbreak{}X-\allowbreak{}Embodiment-\allowbreak{}Sim}\par 2025.03 \cite{r230} & Panda, GR-1, \mbox{Unitree G1, etc.} & Automatically extrapolates from a small \mbox{set of demonstrations} & 780k trajectories in about 11 h & Corresponding records for \mbox{different robot bodies} \\
\pIIrowrule
\textbf{AnyBody}\par 2025.05 \cite{r227} & 18 embodiment classes & Samples trajectories during \mbox{RL in simulation} & 1,280 environments \mbox{run in parallel} & Benchmark for transfer to \mbox{a new embodiment} \\
\pIIrowrule
\textbf{community\_\allowbreak{}dataset\_\allowbreak{}v3}\par 2025.06 \cite{r231} & At least 46 embodiments, mainly \mbox{SO-100 and SO-101} & Teleoperation by contributors \mbox{around the world} & 235 developers and \mbox{791 component datasets} & Streaming data with LeRobot v3.0 \\
\pIIrowrule
\textbf{Fast\allowbreak{}UMI-\allowbreak{}100K}\par 2025.10 \cite{r232} & Single/dual-arm FastUMI (T265 + GoPro) & Handheld \mbox{capture without a robot} & Over 100k trajectories in about 600 h & See Section 3.5 \\
\pIIrowrule
\textbf{RoboMIND 2.0}\par 2025.12 \cite{r152} & 6 dual-arm platforms & Hierarchical teleoperation on different \mbox{kinds of robot} & 310k+ trajectories, 12k tactile, 20k sim & Negative \mbox{labels on failures} \\
\pIIrowrule
\textbf{VISTA}\par 2026.02 \cite{r225} & 14 embodiments & OXE + AgiBot World Beta + own data & 1.2M+ trajectories, 15.2B tokens & Subtasks interleaved with \mbox{visual goal states} \\
\pIIrowrule
\textbf{Open-\allowbreak{}H-\allowbreak{}Embodiment}\par 2026.04 \cite{r233} & 20 platforms \mbox{for medical robotics} & Crowdsourced \mbox{by 50 institutions} & 119 subsets. Of the 780 h of paired video and kinematics, about 500 h concern human surgery & Endoscopy \mbox{and ultrasound scans} \\
\pIIrowrule
\textbf{HRDexDB}\par 2026.04 \cite{r226} & Human hand + \mbox{4 robot end-\allowbreak{}effectors} & Markerless capture \mbox{with multiple cameras} & 3.2K grasp trials cover 100 objects and 5 embodiments, including 1.34K pairs across them & 4D reconstruction \mbox{and contact maps} \\
\pIIrowrule
\textbf{VTouch++}\par 2026.04 \cite{r234} & 4 two-arm setups. Humanoid and handheld rigs are among them & Teleoperation and recording \mbox{with handheld devices} & 380+ tasks & Cameras and touch at the fingertips \\
\pIIrowrule
\textbf{Aligned DexWorld}\par 2026.07 \cite{r224} & Human hands and several robot bodies & 3D alignment of \mbox{named source datasets} & Over 2M human \mbox{and robot samples} & Aligns space, actions and time in \mbox{a bird's-eye frame} \\
\pIIrowrule
\textbf{Brain\allowbreak{}Co-\allowbreak{}Co\allowbreak{}Ma\allowbreak{}R-\allowbreak{}Revo\allowbreak{}Human}\par 2026.12 \cite{r235} & Cross-embodiment contact data \mbox{from human hands} & Exoskeleton + full-finger tactile gloves & 42 DoF for both hands, 241 taxels per hand & Contact represented \mbox{by CoMaR maps} \\
\pIIendguard
\end{longtable}\endgroup

\pIITableNote{FastUMI-100K is a robot-free handheld dataset discussed in detail in Section 3.5.}

\begin{figure}[!htbp]
\centering
\includegraphics[width=\linewidth,height=.72\textheight,keepaspectratio]{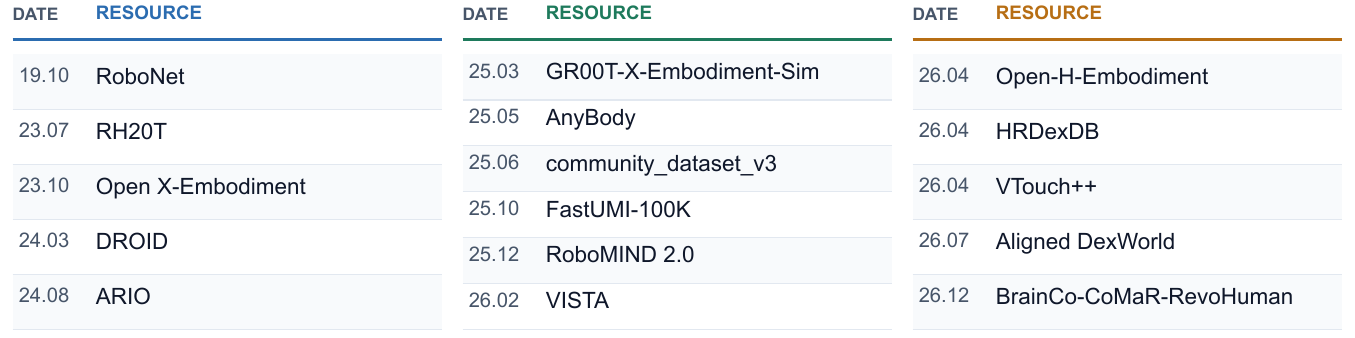}
\caption*{\textbf{Figure 38.}\enspace Cross-embodiment aggregation: release chronology.}
\end{figure}

\noindent Figure 38 dates the cross-embodiment collections. The four periods below distinguish early data pooling, larger aggregations, common formats and new training targets.

\pIILead{(1) Exploration (2019).} RoboNet first built a unified database of 7 robot arms through cross-institution distributed self-supervised collection. It also included early public Google Robot (R3) and Fetch data, which are outside the scope of this survey and therefore not drawn in Figure 39.

\pIILead{(2) Large-scale aggregation (2023).} RH20T~\cite{r228} extended cross-embodiment data toward contact-rich, multimodal, and human-robot paired data. OXE pooled 60 existing datasets into more than 1 million trajectories through ``cross-institution crowdsourced aggregation + unified RLDS format + coarse alignment''. Most subsequent work uses OXE as a source or reference.

\pIILead{(3) Standardization (2024).} DROID~\cite{r229} unified the hardware platform and moved to real uncontrolled scenes. ARIO first defined a unified data standard and then aggregated data from real recordings, simulation and existing open datasets converted to the ARIO specification.

\pIILead{(4) New uses (2025-2026).} GR00T-\allowbreak{}X-\allowbreak{}Embodiment-\allowbreak{}Sim~\cite{r230} augments demonstrations in simulation. AnyBody compares embodiments, and community\_dataset\_v3~\cite{r231} collects demonstrations through a low-cost hardware community. RoboMIND 2.0~\cite{r152} covers long bimanual tasks on mobile robots, while Open-\allowbreak{}H-\allowbreak{}Embodiment~\cite{r233} covers medical platforms. HRDexDB pairs human and robot grasps, and VTouch++~\cite{r234} records bimanual vision and touch. VISTA (distinct from the handheld VQA paper of the same name in Section 3.5~\cite{r250}) reorganizes subtasks for world models. Aligned DexWorld aligns records in 3D, and Brain\allowbreak{}Co-\allowbreak{}Co\allowbreak{}Ma\allowbreak{}R-\allowbreak{}Revo\allowbreak{}Human~\cite{r235} \mbox{represents contact across the human fingers}.

Figure 39 shows only the dependencies explicitly documented in the cited sources.

\noindent \textbf{AgiBot World Beta} is a shared external source used by both VISTA and Aligned DexWorld.

\begin{pIIBranches}
\item \textbf{Data reuse versus a collection method.} ARIO's open-data conversion pipeline maps ``the single-arm and navigation datasets of the Open X-Embodiment family'' into the ARIO specification. VISTA uses OXE as one of its three sources. Open-H-Embodiment borrows OXE's community collection model rather than its episodes.
\item \textbf{Format compatibility.} RH20T provides a converter for the TFDS training interface used by OXE. DROID publishes an RLDS release. Compatible serialization makes records easier to load together but does not establish that either corpus contains the other's episodes.
\item \textbf{Aligned DexWorld.} DexForce names DROID, RH20T, AgiBotWorld-Beta and RoboMIND among its robot sources, LIBERO and RoboTwin for simulation, and VITRA for first-person human demonstrations~\cite{r224}. Figure 39 groups the sources by what was recorded. The source licenses still apply. Some underlying records must be obtained from their original providers.
\end{pIIBranches}

\par\addvspace{6pt}\noindent\begin{minipage}{\linewidth}
\centering
\includegraphics[width=\linewidth,height=.72\textheight,keepaspectratio]{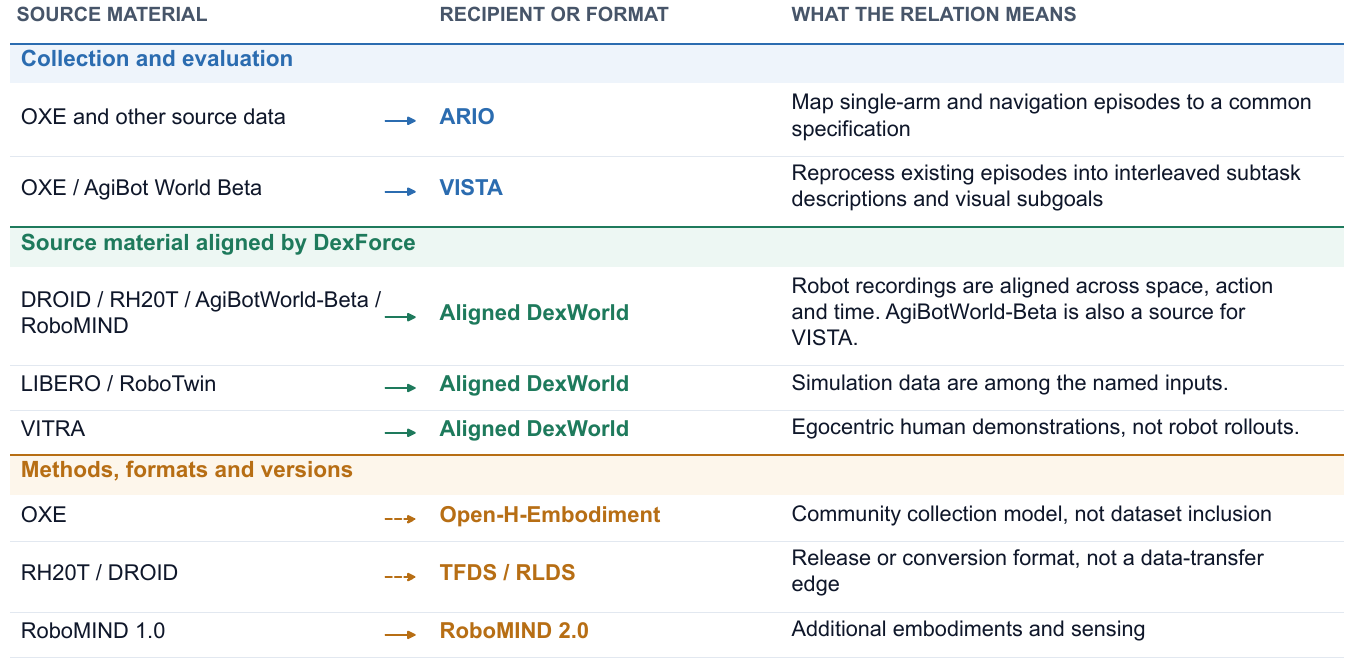}
\captionof*{figure}{\textbf{Figure 39.}\enspace Cross-embodiment aggregation: source and method relationships.}
\end{minipage}\par\addvspace{6pt}

A shared storage format or simulator does not establish that trajectories moved between two collections. RoboNet, AnyBody, FastUMI-100K, HRDexDB, VTouch++ and other separately listed resources need not have a direct edge.

\pIILead{Datasets without dependency.} RoboNet, AnyBody, community\_dataset\_v3, FastUMI-100K~\cite{r232}, HRDexDB, VTouch++, and BrainCo-CoMaR-RevoHuman show no documented data or method dependency on the other datasets, so no links are drawn. GR00T-X-Embodiment-Sim depends on simulation assets and algorithms such as RoboCasa, Isaac Lab, and DexMimicGen, which are not datasets in this section. GR00T-X-Embodiment-Sim, community\_dataset\_v3, Open-H-Embodiment, and VTouch++ all use LeRobot-family formats, which is a shared storage format rather than a data dependency.

\FloatBarrier
\subsubsection{Specification, alignment, and tiered release}\label{sec:3.4.3}

\begin{figure}[!htbp]
\centering
\includegraphics[width=\linewidth,height=.72\textheight,keepaspectratio]{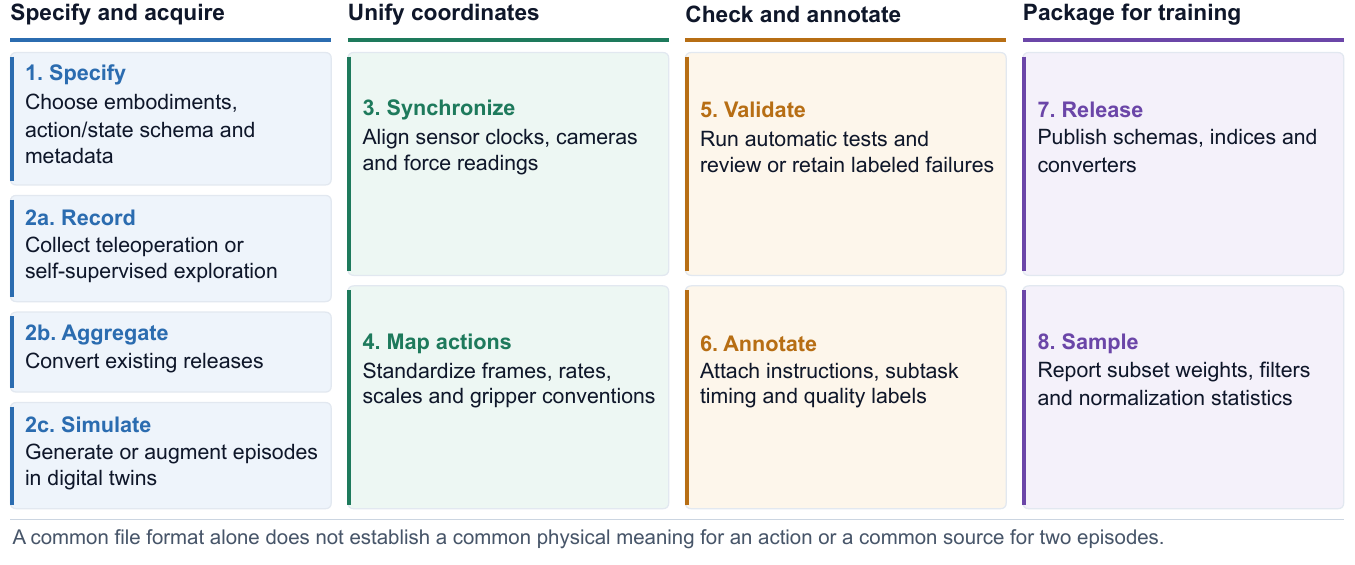}
\caption*{\textbf{Figure 40.}\enspace Cross-embodiment aggregation: construction workflow.}
\end{figure}

Figure 40 distinguishes eight decisions in pooling cross-\allowbreak{}embodiment data, including which fields to retain, which frames and clocks to align, and how to distribute the converted records.

\pIILead{(1) Goal and data specification.} RoboNet and OXE use Cartesian end-effector coordinates to describe motion across different arms. Storage is a separate decision: OXE uses episodes and steps in RLDS, while ARIO uses a four-level directory structure. Robot identity, control frequency, action semantics and camera parameters determine how to interpret the stored numbers.

\pIILead{(2) Multi-source data acquisition.} The sources fall into three groups.

\begin{pIIBranches}
\item \textbf{New recordings.} Sources include teleoperation with leader-follower arms, VR or force-feedback devices and motion-capture suits, unattended self-supervised exploration with random actions, and human demonstrations paired with robot trajectories.
\item \textbf{Existing open data.} Participating institutions contribute existing datasets for conversion to a shared format.
\item \textbf{Simulation.} Physics simulators produce variants of seed demonstrations and trajectories for settings that are seldom represented in recorded data.
\end{pIIBranches}

Collection teams vary the embodiment, end-effector, camera viewpoint, scene, object, and lighting.

\pIILead{(3) Multimodal synchronization and calibration.} Sensors sample at different rates, e.g., 10-30 Hz for vision and 100-200 Hz for proprioception and force/\allowbreak{}touch. Builders align streams by hardware triggers or global timestamps and calibrate camera intrinsics/\allowbreak{}extrinsics and force-sensor zero points, providing the basis for later geometric alignment.

\pIILead{(4) Cross-embodiment alignment.} A common action vector requires both a dimension map and a coordinate frame. Missing dimensions can be padded with zeros, but a displacement in the camera frame is not the same command as one in the robot base or a top-down frame. Streams recorded at different rates also need resampling to a common frequency. Per-dataset means, variances and quantiles of states and actions can then be used to \mbox{normalize differences in workspace scale}.

\pIILead{(5) Quality control.} File checks catch missing fields, invalid tensor shapes, unstable frame rates and nonmonotonic timestamps. Replay and frame-level inspection can expose a calibration error even in a readable file. Some projects repair or discard failed records. Others retain valid recordings of failure or collision and label the outcome as negative.

\pIILead{(6) Semantic annotation.} Natural-language instructions are added to trajectories. More and more datasets also segment subtasks temporally with success/\allowbreak{}failure labels or quality scores. Labeling has shifted from manual or crowdsourced writing to ``kinematic heuristic segmentation + automatic LLM labeling + manual refinement''.

\pIILead{(7) Packaging and release.} Formats include RLDS with TFRecord, HDF5, LeRobot with Parquet and MP4, and MCAP. Metadata indices, readers and visualization tools make the records accessible. A release can offer different resolutions or modalities without counting those views as new episodes.

\pIILead{(8) Training integration.} Downstream users filter compatible subsets by metadata, set non-uniform sampling weights by data quality, task diversity, and relevance to the target platform to prevent a single large subset from dominating, and normalize and denormalize with per-subset statistics.

\FloatBarrier
\subsubsection{What must be aligned before pooling robot data?}\label{sec:3.4.4}

Two robots can store action vectors of the same length and interpret them differently. Comparing their records requires the reference frame, control frequency, units and gripper convention, not just a common file format.

\begingroup\surveyTableType
\setlength{\tabcolsep}{3.4pt}\setlength{\pIIAvailable}{\dimexpr\linewidth-4\tabcolsep\relax}
\setlength{\emergencystretch}{2em}\renewcommand{\arraystretch}{1.10}
\begin{longtable}{@{}>{\RaggedRight\arraybackslash}p{0.15\pIIAvailable}>{\RaggedRight\arraybackslash}p{0.50\pIIAvailable}>{\RaggedRight\arraybackslash}p{0.35\pIIAvailable}@{}}
\pIIcaption{3}{Table 28.}{Cross-embodiment aggregation: construction choices and trade-offs}\\[3pt]
\toprule\rowcolor{surveytablehead}
{\bfseries \textbf{Dataset / date}} & {\bfseries \textbf{Specific modifications}} & {\bfseries \textbf{Problems addressed}} \\
\midrule\endfirsthead
\pIIcaption{3}{Table 28.}{Cross-embodiment aggregation: construction choices and trade-offs (continued)}\\[2pt]
\toprule\rowcolor{surveytablehead}
{\bfseries \textbf{Dataset / date}} & {\bfseries \textbf{Specific modifications}} & {\bfseries \textbf{Problems addressed}} \\
\midrule\endhead
\endfoot\bottomrule\endlastfoot
\textbf{RoboNet}\par 2019.10 \cite{r221}\label{pair-en-28-1-0} & \pIICircled{1} Unattended self-\allowbreak{}supervised random interaction: delta actions sampled per dimension from diagonal Gaussians with hand-tuned variances. Humans \mbox{only periodically change tabletop objects} & \pIICircled{1} Human demonstration is costly and \mbox{hard to scale} \\
\pIIPairDivider{0.15}{pair-en-28-1-0}{pair-en-28-1-1}
\pIICarry{pair-en-28-1-0}{pair-en-28-1-1}{\textbf{RoboNet}}{(continued)} & \pIICircled{2} Heuristic grasp primitives: the gripper's closing probability rises sharply when the end-\allowbreak{}effector is below a height threshold, and it opens automatically when lifted beyond \mbox{a height without holding anything} & \pIICircled{2} Random exploration seldom produces a grasp, so pick-and-place examples are rare \\
\pIIPairDivider{0.15}{pair-en-28-1-1}{pair-en-28-1-2}
\pIICarry{pair-en-28-1-1}{pair-en-28-1-2}{\textbf{RoboNet}}{(continued)} & \pIICircled{3} Calibration-\allowbreak{}free design: actions are expressed in the robot base-link frame without calibrating camera-base extrinsics, leaving downstream models to infer \mbox{geometry implicitly from context frames} & \pIICircled{3} High calibration burden in multi-\allowbreak{}institution, multi-view deployment \\
\pIIPairDivider{0.15}{pair-en-28-1-2}{pair-en-28-1-3}
\pIICarry{pair-en-28-1-2}{pair-en-28-1-3}{\textbf{RoboNet}}{(continued)} & \pIICircled{4} Safety bounds + blocking control with timeouts: the next action is computed only after the robot reaches the target and comes to rest & \pIICircled{4} Different hardware control frequencies cause inconsistent real-time behavior \\
\pIIPairDivider{0.15}{pair-en-28-1-3}{pair-en-28-1-4}
\pIICarry{pair-en-28-1-3}{pair-en-28-1-4}{\textbf{RoboNet}}{(continued)} & \pIICircled{5} Uses a common 5-dimensional Cartesian end-\allowbreak{}effector state: XYZ, yaw and gripper state. Actions are displacements with a binary gripper command & \pIICircled{5} Robots with different DoF cannot share \mbox{an action interface} \\
\pIIPairDivider{0.15}{pair-en-28-1-4}{pair-en-28-1-5}
\pIICarry{pair-en-28-1-4}{pair-en-28-1-5}{\textbf{RoboNet}}{(continued)} & \pIICircled{6} Loose specifications that inject diversity: 4 institutions, 113 camera viewpoints, 6 grippers plus 10 3D-printed finger sleeves, and 10 tabletop inserts & \pIICircled{6} Models overfit a single lab's background, lighting, and viewpoints \\
\pIIPairDivider{0.15}{pair-en-28-1-5}{pair-en-28-1-6}
\pIICarry{pair-en-28-1-5}{pair-en-28-1-6}{\textbf{RoboNet}}{(continued)} & \pIICircled{7} Converts 56k Google R3 and 5,000 Fetch \mbox{trajectories to the common format} & \pIICircled{7} Limited scale of newly collected data \\
\pIIPairDivider{0.15}{pair-en-28-1-6}{pair-en-28-1-7}
\pIICarry{pair-en-28-1-6}{pair-en-28-1-7}{\textbf{RoboNet}}{(continued)} & \pIICircled{8} The database accepts community submissions and exposes structured metadata through a Pandas API. Manual admission checks cover the arm's share of the image, action dimensions and image resolution & \pIICircled{8} Accepting external contributions requires metadata checks that a fixed release \mbox{would not need} \\
\pIIrowrule
\textbf{RH20T}\par 2023.07 \cite{r228}\label{pair-en-28-2-0} & \pIICircled{1} 7 hardware configurations: 4 arms × 4 grippers × 3 six-axis F/T sensors, with uSkin fingertip tactile \mbox{sensors in Cfg 7} & \pIICircled{1} Limitations of a single embodiment \\
\pIIPairDivider{0.15}{pair-en-28-2-0}{pair-en-28-2-1}
\pIICarry{pair-en-28-2-0}{pair-en-28-2-1}{\textbf{RH20T}}{(continued)} & \pIICircled{2} Multimodal multi-rate capture: 8-10 global RGB-D cameras across about 70 viewpoints + 1-2 wrist cameras + 2 microphones. Vision at 10 Hz, audio at 30 Hz, pose and force at 100 Hz, touch at 200 Hz & \pIICircled{1}\pIICircled{2} Contact-\allowbreak{}rich manipulation lacks physical-\allowbreak{}interaction signals such as force, touch, and acoustics \\
\pIIPairDivider{0.15}{pair-en-28-2-1}{pair-en-28-2-2}
\pIICarry{pair-en-28-2-1}{pair-en-28-2-2}{\textbf{RH20T}}{(continued)} & \pIICircled{3} Force-\allowbreak{}feedback teleoperation lets operators feel end-\allowbreak{}effector forces in real time, with under 1 hour of training & \pIICircled{3} 3D mice or joysticks easily cause rigid collisions and emergency stops \\
\pIIPairDivider{0.15}{pair-en-28-2-2}{pair-en-28-2-3}
\pIICarry{pair-en-28-2-2}{pair-en-28-2-3}{\textbf{RH20T}}{(continued)} & \pIICircled{4} Paired human demonstrations of the same task recorded on the same platform and scene with \mbox{egocentric and global cameras} & \pIICircled{4}\pIICircled{5} One-\allowbreak{}/\allowbreak{}few-\allowbreak{}shot imitation lacks \mbox{paired human-robot data} \\
\pIIPairDivider{0.15}{pair-en-28-2-3}{pair-en-28-2-4}
\pIICarry{pair-en-28-2-3}{pair-en-28-2-4}{\textbf{RH20T}}{(continued)} & \pIICircled{5} Tree-\allowbreak{}structured hierarchy within tasks organized by variation factors such as object, background, viewpoint, and embodiment, combining millions of <human demo, robot manipulation> training pairs & \pIICircled{5} Tasks treated as isolated labels make pure task semantics hard to extract \\
\pIIPairDivider{0.15}{pair-en-28-2-4}{pair-en-28-2-5}
\pIICarry{pair-en-28-2-4}{pair-en-28-2-5}{\textbf{RH20T}}{(continued)} & \pIICircled{6} Mixed task sources: 48 RLBench tasks, 29 MetaWorld tasks, and 70 self-\allowbreak{}designed contact-\allowbreak{}rich real tasks & \pIICircled{6} Allows \mbox{comparison with academic benchmarks} \\
\pIIPairDivider{0.15}{pair-en-28-2-5}{pair-en-28-2-6}
\pIICarry{pair-en-28-2-5}{pair-en-28-2-6}{\textbf{RH20T}}{(continued)} & \pIICircled{7} Online 0-9 quality scores, keeping failure/\allowbreak{}emergency-\allowbreak{}stop samples at a success-to-failure ratio of about 10:1 & \pIICircled{7} Anomaly detection and safety policies \mbox{lack negative samples} \\
\pIIPairDivider{0.15}{pair-en-28-2-6}{pair-en-28-2-7}
\pIICarry{pair-en-28-2-6}{pair-en-28-2-7}{\textbf{RH20T}}{(continued)} & \pIICircled{8} Gravity compensation and taring of force sensors. End-\allowbreak{}effector poses and force vectors mapped into each camera's local frame. Manual visual verification of \mbox{calibration reprojection errors} & \pIICircled{8} Gripper weight disturbs force measurement, and vision and action are hard \mbox{to align spatially} \\
\pIIPairDivider{0.15}{pair-en-28-2-7}{pair-en-28-2-8}
\pIICarry{pair-en-28-2-7}{pair-en-28-2-8}{\textbf{RH20T}}{(continued)} & \pIICircled{9} Raw and lightweight 640×360 versions with rh20t\_api & \pIICircled{9} Approximately 40 TB of raw data raises the barrier to use \\
\pIIrowrule
\textbf{Open X-\allowbreak{}Embodiment}\par 2023.10 \cite{r222}\label{pair-en-28-3-0} & \pIICircled{1} No new collection but cross-\allowbreak{}institution crowdsourced aggregation: 34 labs at 21 institutions pooled 60 existing real-robot datasets across 22 embodiments, more than 1M trajectories and 527 skills\par \pIIInsideMethod{}\pIICircled{2} Unified conversion into two-level RLDS with episode and step levels, serialized with TFDS/\allowbreak{}TFRecord and generated in parallel by Apache Beam as \mbox{versioned immutable shards}\par \pIIInsideMethod{}\pIICircled{3} Task descriptions map to language\_\allowbreak{}instruction. Common rules populate is\_first, is\_last, is\_terminal and reward & \pIICircled{1}\pIICircled{2}\pIICircled{3} ROS bags, HDF5 and NumPy store records differently. Combining laboratories' data requires a common interpretation of the fields, not just readable files \\
\pIIPairDivider{0.15}{pair-en-28-3-0}{pair-en-28-3-1}
\pIICarry{pair-en-28-3-0}{pair-en-28-3-1}{\textbf{Open X-\allowbreak{}Embodiment}}{(continued)} & \pIICircled{4} Engineering ``coarse alignment'' instead of strict dynamics calibration: a canonical view is chosen per subset with unified resolution. Actions are projected to a 7-dim end-\allowbreak{}effector control vector, zero-\allowbreak{}padding missing dimensions & \pIICircled{4} 22 embodiments differ in camera count, resolution, and DoF \\
\pIIPairDivider{0.15}{pair-en-28-3-1}{pair-en-28-3-2}
\pIICarry{pair-en-28-3-1}{pair-en-28-3-2}{\textbf{Open X-\allowbreak{}Embodiment}}{(continued)} & \pIICircled{5} Per-subset statistical normalization, then discretization into integer tokens in [0, 255], denormalized with the target robot's statistics at inference & \pIICircled{5} Large differences in workspace scale and control step make actions hard for Transformers/\allowbreak{}VLMs to predict directly as tokens \\
\pIIPairDivider{0.15}{pair-en-28-3-2}{pair-en-28-3-3}
\pIICarry{pair-en-28-3-2}{pair-en-28-3-3}{\textbf{Open X-\allowbreak{}Embodiment}}{(continued)} & \pIICircled{6} Non-uniform mixture weights set manually by quality, diversity, and relevance to the target platform & \pIICircled{6} unbalanced subset sizes let a single \mbox{large dataset dominate} \\
\pIIPairDivider{0.15}{pair-en-28-3-3}{pair-en-28-3-4}
\pIICarry{pair-en-28-3-3}{pair-en-28-3-4}{\textbf{Open X-\allowbreak{}Embodiment}}{(continued)} & \pIICircled{7} Each subset ships with a dataset card and metadata table covering control frequency, delta or \mbox{absolute actions, and camera types} & \pIICircled{7} Downstream users cannot easily identify and filter incompatible subsets \\
\pIIrowrule
\textbf{DROID}\par 2024.03 \cite{r229}\label{pair-en-28-4-0} & \pIICircled{1} Replicates 18 identical rigs across 13 institutions. Each uses a Franka Panda, a Robotiq 2F-85 gripper, 2 external ZED 2 cameras and a ZED-Mini wrist camera & \pIICircled{1} Cross-\allowbreak{}institution data with inconsistent embodiments are hard to compare \\
\pIIPairDivider{0.15}{pair-en-28-4-0}{pair-en-28-4-1}
\pIICarry{pair-en-28-4-0}{pair-en-28-4-1}{\textbf{DROID}}{(continued)} & \pIICircled{2} Mobile collection stations: equipment on height-\allowbreak{}adjustable standing desks with wheels, needing only \mbox{one power cable} & \pIICircled{2} Collection equipment cannot easily \mbox{enter real rooms} \\
\pIIPairDivider{0.15}{pair-en-28-4-1}{pair-en-28-4-2}
\pIICarry{pair-en-28-4-1}{pair-en-28-4-2}{\textbf{DROID}}{(continued)} & \pIICircled{3} Distributed in-the-wild collection: 50 collectors over 12 months in 564 uncontrolled real scenes across North America, Asia, and Europe, improvising tasks with objects found on site & \pIICircled{3} Fixed laboratory \mbox{tabletops cover few real settings} \\
\pIIPairDivider{0.15}{pair-en-28-4-2}{pair-en-28-4-3}
\pIICarry{pair-en-28-4-2}{pair-en-28-4-3}{\textbf{DROID}}{(continued)} & \pIICircled{4} Recalibrates stereo whenever the scene changes, across 1,417 third-\allowbreak{}person viewpoints. A second extrinsic recalibration selects about 36k episodes aligned to the robot \mbox{base in 3D} & \pIICircled{4} Moving a stereo camera can invalidate its previous 3D calibration \\
\pIIPairDivider{0.15}{pair-en-28-4-3}{pair-en-28-4-4}
\pIICarry{pair-en-28-4-3}{pair-en-28-4-4}{\textbf{DROID}}{(continued)} & \pIICircled{5} 6D teleoperation with Meta Quest 2 VR. Polymetis records joint-space and end-\allowbreak{}effector actions synchronously at 15 Hz & \pIICircled{5} A missing or late command can be paired with the wrong observation \\
\pIIPairDivider{0.15}{pair-en-28-4-4}{pair-en-28-4-5}
\pIICarry{pair-en-28-4-4}{pair-en-28-4-5}{\textbf{DROID}}{(continued)} & \pIICircled{6} Independent multi-\allowbreak{}annotator crowdsourced language: via tasq.ai, each trajectory has instructions written independently by up to 3 annotators & \pIICircled{6} Language supervision is monotonous in vocabulary, syntax, and granularity \\
\pIIPairDivider{0.15}{pair-en-28-4-5}{pair-en-28-4-6}
\pIICarry{pair-en-28-4-5}{pair-en-28-4-6}{\textbf{DROID}}{(continued)} & \pIICircled{7} Releases full RLDS at 1.7 TB, the droid\_100 debug subset, full raw data at 8.7 TB and a 5.6 TB \mbox{lite version without raw stereo} & \pIICircled{7} Users differ in compute, storage, \mbox{and resolution needs} \\
\pIIrowrule
\textbf{ARIO}\par 2024.08 \cite{r223}\label{pair-en-28-5-0} & \pIICircled{1} A unified data standard defined before acquisition: a four-level tree Collection \ensuremath{\rightarrow} Series \ensuremath{\rightarrow} Task \ensuremath{\rightarrow} Episode\par \pIIInsideMethod{}\pIICircled{2} The Series level records scenes, sensor extrinsics, and robot kinematics in information.\allowbreak{}yaml and calibration files. The Task level records instructions in description.\allowbreak{}yaml & \pIICircled{1}\pIICircled{2} Embodied data formats are inconsistent and hard to make compatible with single-arm, dual-arm, humanoid, quadruped, \mbox{and mobile-base morphologies} \\
\pIIPairDivider{0.15}{pair-en-28-5-0}{pair-en-28-5-1}
\pIICarry{pair-en-28-5-0}{pair-en-28-5-1}{\textbf{ARIO}}{(continued)} & \pIICircled{3} Native storage of five sensory modalities: 2D vision, 3D vision from depth maps and LiDAR point \mbox{clouds, text, sound, and touch} & \pIICircled{3} Limited modalities \\
\pIIPairDivider{0.15}{pair-en-28-5-1}{pair-en-28-5-2}
\pIICarry{pair-en-28-5-1}{pair-en-28-5-2}{\textbf{ARIO}}{(continued)} & \pIICircled{4} Three parallel pipelines: real collection, simulation, and open-data conversion, with 3,662, 703,088, and \mbox{2,326,438 trajectories, respectively}\par \pIIInsideMethod{}\pIICircled{5} Real recordings include the Cobot Magic mobile dual-arm platform and the Cloud Ginger XR-1 humanoid. The Cobot Magic tasks have easy, medium and hard labels & \pIICircled{4}\pIICircled{5} Real data under-cover long-tail scenes, hindering cross-\allowbreak{}embodiment generalization \\
\pIIPairDivider{0.15}{pair-en-28-5-2}{pair-en-28-5-3}
\pIICarry{pair-en-28-5-2}{pair-en-28-5-3}{\textbf{ARIO}}{(continued)} & \pIICircled{6} Hardware-\allowbreak{}level global timestamps via ario-tools: files named by millisecond timestamps enable cross-rate alignment of 30 Hz cameras, 10 Hz LiDAR, 100 Hz \mbox{touch, and 200 Hz proprioception} & \pIICircled{6} Sensors with different rates are hard \mbox{to align precisely} \\
\pIIPairDivider{0.15}{pair-en-28-5-3}{pair-en-28-5-4}
\pIICarry{pair-en-28-5-3}{pair-en-28-5-4}{\textbf{ARIO}}{(continued)} & \pIICircled{7} Preserves primary data in formats such as PNG, PLY, TXT/YAML and AAC and provides conversion scripts for HDF5 and NPZ & \pIICircled{7} I/O bottlenecks in training while raw fidelity must be preserved \\
\pIIrowrule
\textbf{GR00T-\allowbreak{}X-\allowbreak{}Embodiment-\allowbreak{}Sim}\par 2025.03 \cite{r230}\label{pair-en-28-6-0} & \pIICircled{1} An industrialized synthesis pipeline of ``a few human teleoperated seeds + automatic trajectory extrapolation + physical validation + format standardization'' & \pIICircled{1}\pIICircled{3}\pIICircled{5} The developers report generating 780k trajectories in about 11 hours. They estimate about 6,500 hours of teleoperation for comparable volume, not 6,500 hours of observed human work \\
\pIIPairDivider{0.15}{pair-en-28-6-0}{pair-en-28-6-1}
\pIICarry{pair-en-28-6-0}{pair-en-28-6-1}{\textbf{GR00T-\allowbreak{}X-\allowbreak{}Embodiment-\allowbreak{}Sim}}{(continued)} & \pIICircled{2} Integrates RoboCasa procedural kitchen assets with high-\allowbreak{}fidelity Isaac Lab physics, building unified URDF/USD digital twins and IK/\allowbreak{}whole-\allowbreak{}body control interfaces for single/\allowbreak{}dual-\allowbreak{}arm Panda, GR-1 and \mbox{Unitree G1, among others}\par \pIIInsideMethod{}\pIICircled{3} Seed demonstrations collected in digital twins with devices such as Apple Vision Pro with only 10-20 demonstrations per task, recording object 6D poses & \pIICircled{2} Multiple embodiments need unified physics and control interfaces \\
\pIIPairDivider{0.15}{pair-en-28-6-1}{pair-en-28-6-2}
\pIICarry{pair-en-28-6-1}{pair-en-28-6-2}{\textbf{GR00T-\allowbreak{}X-\allowbreak{}Embodiment-\allowbreak{}Sim}}{(continued)} & \pIICircled{4} A Motion Annotator splits demonstrations into object-\allowbreak{}centric subtask segments\par \pIIInsideMethod{}\pIICircled{5} DexMimic\allowbreak{}Gen/\allowbreak{}GR00T-\allowbreak{}Mimic extrapolation: domain randomization of object poses, sizes, and backgrounds. Local action segments are remapped to new target frames by SE(3) transforms, and motion planners \mbox{generate connecting trajectories} & \pIICircled{4} Long demonstrations are hard to reuse directly via spatial transforms \\
\pIIPairDivider{0.15}{pair-en-28-6-2}{pair-en-28-6-3}
\pIICarry{pair-en-28-6-2}{pair-en-28-6-3}{\textbf{GR00T-\allowbreak{}X-\allowbreak{}Embodiment-\allowbreak{}Sim}}{(continued)} & \pIICircled{6} Cross-\allowbreak{}embodiment adaptation: the same task logic is transferred to arms and dexterous hands with different kinematics, producing parallel cross-\allowbreak{}embodiment data & \pIICircled{6} Limitations of single-\allowbreak{}embodiment data and large sample needs when transferring \mbox{to new hardware} \\
\pIIPairDivider{0.15}{pair-en-28-6-3}{pair-en-28-6-4}
\pIICarry{pair-en-28-6-3}{pair-en-28-6-4}{\textbf{GR00T-\allowbreak{}X-\allowbreak{}Embodiment-\allowbreak{}Sim}}{(continued)} & \pIICircled{7} Parallel closed-loop simulated replay + task success checkers keep only successful trajectories without interpenetration or violent collisions & \pIICircled{7} Replay checks whether a simulated rollout completes the task without the specified collision or contact errors \\
\pIIPairDivider{0.15}{pair-en-28-6-4}{pair-en-28-6-5}
\pIICarry{pair-en-28-6-4}{pair-en-28-6-5}{\textbf{GR00T-\allowbreak{}X-\allowbreak{}Embodiment-\allowbreak{}Sim}}{(continued)} & \pIICircled{8} Multi-view rendering packaged in an extended LeRobot format using MP4 and Parquet supporting sparse checkout, with downsampled versions & \pIICircled{8} Large data volumes make loading \mbox{and checkout inconvenient} \\
\pIIrowrule
\textbf{AnyBody}\par 2025.05 \cite{r227}\label{pair-en-28-7-0} & \pIICircled{1} Samples interactions online through parallel multi-task RL rather than storing a fixed trajectory corpus & \pIICircled{1} Static offline trajectories cannot support online multi-task cross-embodiment RL \\
\pIIPairDivider{0.15}{pair-en-28-7-0}{align-en-28-7-item2}
\pIICarry{pair-en-28-7-0}{align-en-28-7-item2}{\textbf{AnyBody}}{(continued)} & \pIICircled{2} The library has 18 embodiment classes: 10 real robot models and 8 procedural classes that vary link dimensions, link count, geometric primitives and end-\allowbreak{}effectors & \pIICircled{2} Training can favor familiar 7-DoF arms \\
\pIIPairDivider{0.15}{align-en-28-7-item2}{pair-en-28-7-1}
\pIICarry{align-en-28-7-item2}{pair-en-28-7-1}{\textbf{AnyBody}}{(continued)} & \pIICircled{3} Trimesh fits complex meshes of real robots with Box, Sphere, or Cylinder primitives of minimal volume error & \pIICircled{3} Different mesh structures are hard \mbox{to encode uniformly} \\
\pIIPairDivider{0.15}{pair-en-28-7-1}{pair-en-28-7-2}
\pIICarry{pair-en-28-7-1}{pair-en-28-7-2}{\textbf{AnyBody}}{(continued)} & \pIICircled{4} Three generalization axes split by morphological cosine similarity: interpolation, composition, and extrapolation & \pIICircled{4} No systematic way to evaluate zero-shot generalization to unseen embodiments \\
\pIIPairDivider{0.15}{pair-en-28-7-2}{pair-en-28-7-3}
\pIICarry{pair-en-28-7-2}{pair-en-28-7-3}{\textbf{AnyBody}}{(continued)} & \pIICircled{5} Encodes each link for the MDP as a 48-dimensional vector with its index and parent, end flag, geometry, link and joint poses, joint type and sine-\allowbreak{}encoded joint angles\par \pIIInsideMethod{}\pIICircled{6} Joint-space delta actions with action masks: fixed joints are masked, supporting continuous actions or zero-\allowbreak{}centered exponentially binned discrete actions & \pIICircled{5}\pIICircled{6} Robots with different joint counts and topologies are difficult \mbox{to control with one policy} \\
\pIIPairDivider{0.15}{pair-en-28-7-3}{pair-en-28-7-4}
\pIICarry{pair-en-28-7-3}{pair-en-28-7-4}{\textbf{AnyBody}}{(continued)} & \pIICircled{7} Task design: Reach pre-samples 100 valid goals with fixed steps and no early termination. Push uses curriculum learning to raise goal thresholds gradually & \pIICircled{7} End-\allowbreak{}effectors sweep past goals at high speed in Reach, and \mbox{rewards are sparse in Push} \\
\pIIPairDivider{0.15}{pair-en-28-7-4}{pair-en-28-7-5}
\pIICarry{pair-en-28-7-4}{pair-en-28-7-5}{\textbf{AnyBody}}{(continued)} & \pIICircled{8} Extends Isaac Sim and SKRL to run 1,280 environments in parallel, divided evenly among embodiments & \pIICircled{8} Native Isaac Lab lacks wrappers for heterogeneous multi-robot parallel training \\
\pIIrowrule
\textbf{community\_\allowbreak{}dataset\_\allowbreak{}v3}\par 2025.06 \cite{r231}\label{pair-en-28-8-0} & \pIICircled{1} Global community-\allowbreak{}crowdsourced real teleoperation: 235 developers collected with the open LeRobot framework, mainly low-cost leader-follower arms such as SO-\allowbreak{}100/\allowbreak{}SO-\allowbreak{}101, covering 46+ hardware forms and \mbox{12 action-\allowbreak{}dimension configurations} & \pIICircled{1} Lab collection hardly covers the low-cost tabletop arm community \\
\pIIPairDivider{0.15}{pair-en-28-8-0}{pair-en-28-8-1}
\pIICarry{pair-en-28-8-0}{pair-en-28-8-1}{\textbf{community\_\allowbreak{}dataset\_\allowbreak{}v3}}{(continued)} & \pIICircled{2} Systematic cleaning: from 851 raw datasets, those with missing or corrupted video or state files and abnormal tensor shapes or dtypes are removed. 16 subsets that failed format migration are repaired manually. 791 are kept & \pIICircled{2} Crowdsourced data suffer corrupted files and format incompatibility \\
\pIIPairDivider{0.15}{pair-en-28-8-1}{pair-en-28-8-2}
\pIICarry{pair-en-28-8-1}{pair-en-28-8-2}{\textbf{community\_\allowbreak{}dataset\_\allowbreak{}v3}}{(continued)} & \pIICircled{3} Valid data at non-\allowbreak{}standard frame rates other than 30 FPS are deliberately kept to reflect real collection diversity & \pIICircled{3} A shared schema can obscure \mbox{how individual sources were recorded} \\
\pIIPairDivider{0.15}{pair-en-28-8-2}{pair-en-28-8-3}
\pIICarry{pair-en-28-8-2}{pair-en-28-8-3}{\textbf{community\_\allowbreak{}dataset\_\allowbreak{}v3}}{(continued)} & \pIICircled{4} LeRobotDataset v3.0 groups episodes in Parquet and MP4 files. The meta/episodes index stores time and frame bounds so Streaming\allowbreak{}Le\allowbreak{}Robot\allowbreak{}Dataset can read each episode by range & \pIICircled{4} Earlier packaging required downloading nearly 1 TB at once. Separate episode files add filesystem overhead \\
\pIIPairDivider{0.15}{pair-en-28-8-3}{pair-en-28-8-4}
\pIICarry{pair-en-28-8-3}{pair-en-28-8-4}{\textbf{community\_\allowbreak{}dataset\_\allowbreak{}v3}}{(continued)} & \pIICircled{5} Organized as contributor\_\allowbreak{}name/\allowbreak{}dataset\_\allowbreak{}name, with comma-\allowbreak{}separated subset paths for mixed training & \pIICircled{5} A single loader must sample across subsets rather than \mbox{treating them as independent corpora} \\
\pIIPairDivider{0.15}{pair-en-28-8-4}{pair-en-28-8-5}
\pIICarry{pair-en-28-8-4}{pair-en-28-8-5}{\textbf{community\_\allowbreak{}dataset\_\allowbreak{}v3}}{(continued)} & \pIICircled{6} Apache 2.0 license & \pIICircled{6} License restrictions on commercial use \\
\pIIrowrule
\textbf{Fast\allowbreak{}UMI-\allowbreak{}100K}\par 2025.10 \cite{r232} & \pIICircled{1} A robot-free handheld dataset. Its construction is detailed in Section 3.5. & \pIICircled{1} NR \\
\pIIrowrule
\textbf{RoboMIND 2.0}\par 2025.12 \cite{r152}\label{pair-en-28-10-0} & \pIICircled{1} Uses separate interfaces for 6 dual-arm platforms. HACTS uses Dynamixel servos and 3D printing for a Franka/UR5e leader-follower setup costing under US\$300. AgileX operators guide bilateral arms and push the base to record its linear and angular velocity. ARX uses VR controllers, Tiangong uses motion capture, and Tianyi uses two operators, one for the arms and one for the base & \pIICircled{1} Moving from fixed single-arm manipulation to bimanual and long-\allowbreak{}horizon mobile manipulation makes it hard to keep teleoperation natural and mobile trajectories \mbox{realistic across configurations} \\
\pIIPairDivider{0.15}{pair-en-28-10-0}{pair-en-28-10-1}
\pIICarry{pair-en-28-10-0}{pair-en-28-10-1}{\textbf{RoboMIND 2.0}}{(continued)} & \pIICircled{2} High-\allowbreak{}resolution Tashan tactile sensors in 12,000 trajectories recording normal force, tangential force, \mbox{and its direction} & \pIICircled{2} Contact-\allowbreak{}rich tasks lack tactile sensing \\
\pIIPairDivider{0.15}{pair-en-28-10-1}{pair-en-28-10-2}
\pIICarry{pair-en-28-10-1}{pair-en-28-10-2}{\textbf{RoboMIND 2.0}}{(continued)} & \pIICircled{3} Operators rotate, take rest breaks and complete a structured report each day\par \pIIInsideMethod{}\pIICircled{4} Screens for technical faults, then checks frames against 12 anomaly criteria in four groups: collision and contact, motion control, task specification and sensing. Reviewers record timestamps and descriptions before accepting a correction, discarding a record or collecting it again & \pIICircled{3}\pIICircled{4} Fatigue and distraction in long teleoperation introduce noise \\
\pIIPairDivider{0.15}{pair-en-28-10-2}{pair-en-28-10-3}
\pIICarry{pair-en-28-10-2}{pair-en-28-10-3}{\textbf{RoboMIND 2.0}}{(continued)} & \pIICircled{5} Keeps usable recordings of failed attempts and labels the outcome as negative & \pIICircled{5} Policy learning lacks negative supervision from erroneous actions \\
\pIIPairDivider{0.15}{pair-en-28-10-3}{pair-en-28-10-4}
\pIICarry{pair-en-28-10-3}{pair-en-28-10-4}{\textbf{RoboMIND 2.0}}{(continued)} & \pIICircled{6} Navigation-manipulation state transitions as subtask boundaries: navigation instructions templated as ``Go to [location]'' or ``Stop in front of [object]'', with manipulation between two navigations merged into one subtask unit & \pIICircled{6} A single global instruction cannot guide low-level control in long mobile tasks \\
\pIIPairDivider{0.15}{pair-en-28-10-4}{pair-en-28-10-5}
\pIICarry{pair-en-28-10-4}{pair-en-28-10-5}{\textbf{RoboMIND 2.0}}{(continued)} & \pIICircled{7} Gemini 2.5 Pro with a few human examples auto-\allowbreak{}segments and labels, followed by manual refinement & \pIICircled{7} Manual segmentation is costly \mbox{and stylistically inconsistent} \\
\pIIPairDivider{0.15}{pair-en-28-10-5}{pair-en-28-10-6}
\pIICarry{pair-en-28-10-5}{pair-en-28-10-6}{\textbf{RoboMIND 2.0}}{(continued)} & \pIICircled{8} Robo\allowbreak{}MIND-\allowbreak{}Sim high-\allowbreak{}fidelity digital twins: three-level assets at assembly, module and mesh levels per ArtVIP, with convex decomposition, position-\allowbreak{}dependent stiffness, and velocity-\allowbreak{}dependent damping/\allowbreak{}friction, dynamics calibrated by 0.1 mm optical mocap, 20,000 sim-real aligned trajectories over 60 twin tasks for mixed training & \pIICircled{8} Real collection is costly, and a \mbox{sim-to-real gap exists} \\
\pIIrowrule
\textbf{VISTA}\par 2026.02 \cite{r225}\label{pair-en-28-14-0} & \pIICircled{1} Pools OXE, AgiBot World Beta and newly collected Mobile ALOHA recordings across 14 embodiments with several camera views. Replaces broad AgiBot task \mbox{categories with more specific instructions} & \pIICircled{1} A broad instruction may leave the immediate subtask unspecified \\
\pIIPairDivider{0.15}{pair-en-28-14-0}{pair-en-28-14-1}
\pIICarry{pair-en-28-14-0}{pair-en-28-14-1}{\textbf{VISTA}}{(continued)} & \pIICircled{2} Mixes in about 15 billion tokens of general X-to-image data for tasks such as image editing and \mbox{view conversion for joint training} & \pIICircled{2} World models trained on robot data tend to lose general physical common sense \mbox{and semantic understanding} \\
\pIIPairDivider{0.15}{pair-en-28-14-1}{pair-en-28-14-2}
\pIICarry{pair-en-28-14-1}{pair-en-28-14-2}{\textbf{VISTA}}{(continued)} & \pIICircled{3} A three-stage fully automatic milestone labeling engine: Qwen3 clusters action verbs into a library of about 50 atomic skills. Gripper-\allowbreak{}state jumps and RDP trajectory simplification detect candidate physical boundaries. Qwen2.\allowbreak{}5-\allowbreak{}VL-\allowbreak{}72B generates subtask descriptions, using each stage's last \mbox{frame as the visual subgoal} & \pIICircled{3} Aggregated raw data have only global instructions without intermediate subtasks, and manual segmentation is costly \\
\pIIPairDivider{0.15}{pair-en-28-14-2}{pair-en-28-14-3}
\pIICarry{pair-en-28-14-2}{pair-en-28-14-3}{\textbf{VISTA}}{(continued)} & \pIICircled{4} Merging over-\allowbreak{}segmentation: adjacent segments with the same atomic skill are merged automatically & \pIICircled{4} Motion jitter causes over-\allowbreak{}segmentation \\
\pIIPairDivider{0.15}{pair-en-28-14-3}{pair-en-28-14-4}
\pIICarry{pair-en-28-14-3}{pair-en-28-14-4}{\textbf{VISTA}}{(continued)} & \pIICircled{5} Training targets changed from instruction-action to interleaved ``subtask description-visual goal image'' sequences: 1.2M+ raw trajectories converted \mbox{into 15.2B tokens} & \pIICircled{5} Hierarchical policies need predictable language and visual subgoals \\
\pIIPairDivider{0.15}{pair-en-28-14-4}{pair-en-28-14-5}
\pIICarry{pair-en-28-14-4}{pair-en-28-14-5}{\textbf{VISTA}}{(continued)} & \pIICircled{6} Unified discrete tokenization: images resized to 512×512 and encoded into 1,024 tokens by IBQ-\allowbreak{}Tokenizer. Text by the Qwen3 tokenizer, forming a unified vocabulary of 282,926 & \pIICircled{6} Cross-\allowbreak{}embodiment multimodal data need a unified representation \mbox{for autoregressive prediction} \\
\pIIPairDivider{0.15}{pair-en-28-14-5}{pair-en-28-14-6}
\pIICarry{pair-en-28-14-5}{pair-en-28-14-6}{\textbf{VISTA}}{(continued)} & \pIICircled{7} Multi-view images at the same time step packed \mbox{in fixed order} & \pIICircled{7} Multi-view geometric consistency is \mbox{hard to constrain} \\
\pIIPairDivider{0.15}{pair-en-28-14-6}{pair-en-28-14-7}
\pIICarry{pair-en-28-14-6}{pair-en-28-14-7}{\textbf{VISTA}}{(continued)} & \pIICircled{8} Dynamic sliding-\allowbreak{}window sampling: start frames drawn randomly within 1 s around target milestones, with sequences of up to 16,384 tokens & \pIICircled{8} Closed-loop planning can visit states absent from the recorded trajectories \\
\pIIrowrule
\textbf{Open-\allowbreak{}H-\allowbreak{}Embodiment}\par 2026.04 \cite{r233}\label{pair-en-28-11-0} & \pIICircled{1} Adapts OXE's community collection model to medicine. The 50 participating hospitals, universities and companies contribute 119 subsets (780 h paired video and kinematics) across 20 platforms. The five classes cover surgical robots, industrial arms adapted for medicine, flexible endoscopic robots, simulated robots and handheld instruments & \pIICircled{1} Pools medical robot recordings without treating \mbox{their action spaces as interchangeable} \\
\pIIPairDivider{0.15}{pair-en-28-11-0}{pair-en-28-11-1}
\pIICarry{pair-en-28-11-0}{pair-en-28-11-1}{\textbf{Open-\allowbreak{}H-\allowbreak{}Embodiment}}{(continued)} & \pIICircled{2} Across 33 task families, the five settings range from simulation and benchtop phantoms through ex vivo tissue and in vivo animals to real clinical surgery. The clinical surgery recordings total nearly 500 hours & \pIICircled{2} Clinical data are scarce, and single-\allowbreak{}fidelity data cannot cover the spectrum from \mbox{training to clinic} \\
\pIIPairDivider{0.15}{pair-en-28-11-1}{pair-en-28-11-2}
\pIICarry{pair-en-28-11-1}{pair-en-28-11-2}{\textbf{Open-\allowbreak{}H-\allowbreak{}Embodiment}}{(continued)} & \pIICircled{3} Temporal calibration script temp\_\allowbreak{}cali.\allowbreak{}py: before collection, periodic vertical presses on a phantom are tracked via ultrasound feature points or ArUco markers and cross-\allowbreak{}correlated with end-\allowbreak{}effector pose curves to remove latency & \pIICircled{3} Endoscopy, ultrasound and kinematic streams can have \mbox{different hardware and software delays} \\
\pIIPairDivider{0.15}{pair-en-28-11-2}{pair-en-28-11-3}
\pIICarry{pair-en-28-11-2}{pair-en-28-11-3}{\textbf{Open-\allowbreak{}H-\allowbreak{}Embodiment}}{(continued)} & \pIICircled{4} Clinical privacy redaction removing patient identifiers (PHI) and surgery-\allowbreak{}irrelevant background footage & \pIICircled{4} Privacy and compliance requirements \mbox{of clinical data} \\
\pIIPairDivider{0.15}{pair-en-28-11-3}{pair-en-28-11-4}
\pIICarry{pair-en-28-11-3}{pair-en-28-11-4}{\textbf{Open-\allowbreak{}H-\allowbreak{}Embodiment}}{(continued)} & \pIICircled{5} A medical extension of LeRobot: states and actions in Parquet, endoscopic, ultrasound, and wrist videos in MP4, using up to 98\% less storage than RLDS/HDF5. Meta extended with ultrasound acquisition parameters, surgical \mbox{phase, and active instrument type} & \pIICircled{5} Storing 4.5 TB in legacy formats is too costly and lacks medical context \\
\pIIPairDivider{0.15}{pair-en-28-11-4}{pair-en-28-11-5}
\pIICarry{pair-en-28-11-4}{pair-en-28-11-5}{\textbf{Open-\allowbreak{}H-\allowbreak{}Embodiment}}{(continued)} & \pIICircled{6} Official validation scripts with ERROR/\allowbreak{}WARNING levels checking schema completeness and dimensions, frame-rate stability, bad frames, timestamp monotonicity, and lag between visual streams and kinematics & \pIICircled{6} Records from 50 institutions can differ in how they were collected and checked \\
\pIIPairDivider{0.15}{pair-en-28-11-5}{pair-en-28-11-6}
\pIICarry{pair-en-28-11-5}{pair-en-28-11-6}{\textbf{Open-\allowbreak{}H-\allowbreak{}Embodiment}}{(continued)} & \pIICircled{7} Computes kinematic statistics for each subset and writes them to stats.json & \pIICircled{7} Heterogeneous medical robots are hard to co-train in one action space \\
\pIIrowrule
\textbf{HRDexDB}\par 2026.04 \cite{r226}\label{pair-en-28-12-0} & \pIICircled{1} \textbf{Markerless capture}: Ethernet shutter signals trigger 21 external high-\allowbreak{}resolution cameras and 2 egocentric stereo cameras. All 23 are time-\allowbreak{}aligned to the robot states & \pIICircled{1} Markers worn on the hand can change how a person grasps an object \\
\pIIPairDivider{0.15}{pair-en-28-12-0}{pair-en-28-12-1}
\pIICarry{pair-en-28-12-0}{pair-en-28-12-1}{\textbf{HRDexDB}}{(continued)} & \pIICircled{2} Human hands and 4 robot end-\allowbreak{}effectors captured on one platform: Allegro V5 Plus, tactile Inspire RH56DFTP, Inspire RH56F1, and Robotiq 2F-85, all mounted \mbox{on an xArm6} & \pIICircled{2} Grasp data of human hands and different robot hands are isolated and incomparable \\
\pIIPairDivider{0.15}{pair-en-28-12-1}{pair-en-28-12-2}
\pIICarry{pair-en-28-12-1}{pair-en-28-12-2}{\textbf{HRDexDB}}{(continued)} & \pIICircled{3} A reference-\allowbreak{}based, intent-\allowbreak{}aligned paired protocol: natural human grasps are captured first, then teleoperators using an Xsens suit and MANUS gloves reproduce the same grasp intent under robot kinematic constraints, forming 3.2K grasping trials and 1.34K cross-\allowbreak{}embodiment pairs & \pIICircled{3} Cross-\allowbreak{}embodiment grasping lacks intent-\allowbreak{}aligned paired supervision \\
\pIIPairDivider{0.15}{pair-en-28-12-2}{pair-en-28-12-3}
\pIICarry{pair-en-28-12-2}{pair-en-28-12-3}{\textbf{HRDexDB}}{(continued)} & \pIICircled{4} 100 shared everyday objects pre-modeled by high-\allowbreak{}precision 3D scanning as geometric priors \mbox{for pose tracking} & \pIICircled{1}\pIICircled{4}\pIICircled{5} Object poses are hard to track under severe finger occlusion \\
\pIIPairDivider{0.15}{pair-en-28-12-3}{pair-en-28-12-4}
\pIICarry{pair-en-28-12-3}{pair-en-28-12-4}{\textbf{HRDexDB}}{(continued)} & \pIICircled{5} Joint 4D reconstruction in a unified world frame: joint multi-\allowbreak{}camera calibration. Multi-view MANO optimization for hand meshes, URDF forward kinematics for sub-\allowbreak{}millimeter robot-hand meshes. Multi-view joint optimization of object 6D poses. Contact maps and part-level contact labels from surface distance fields & \pIICircled{5} Lack of 4D geometry and fine contact labels in a unified frame \\
\pIIPairDivider{0.15}{pair-en-28-12-4}{pair-en-28-12-5}
\pIICarry{pair-en-28-12-4}{pair-en-28-12-5}{\textbf{HRDexDB}}{(continued)} & \pIICircled{6} Bidirectional manual success/\allowbreak{}failure labels & \pIICircled{6} Lack of real physical failure cases for fault tolerance and contact analysis \\
\pIIrowrule
\textbf{VTouch++}\par 2026.04 \cite{r234}\label{pair-en-28-13-0} & \pIICircled{1} Multi-\allowbreak{}configuration dual-arm platforms with a unified hardware abstraction: a biped humanoid called Qinglong, a wheeled humanoid, fixed dual arms, and a UMI-style handheld device, semantically aligned at state, action, \mbox{and perception levels} & \pIICircled{1} The same task label can describe different movements on different bodies \\
\pIIPairDivider{0.15}{pair-en-28-13-0}{align-en-28-14-item2}
\pIICarry{pair-en-28-13-0}{align-en-28-14-item2}{\textbf{VTouch++}}{(continued)} & \pIICircled{2} 4 GelSight-\allowbreak{}style visuo-\allowbreak{}tactile sensors mounted modularly on fingertips and calibrated to the robot frame\par \pIIInsideMethod{}\pIICircled{3} Unified hardware triggering for sub-\allowbreak{}millisecond synchronization with a ROS 2 multimodal pipeline that checks consistency at collection time & \pIICircled{2}\pIICircled{3} Contact-\allowbreak{}rich bimanual tasks lack synchronized vision-touch-proprioception data \\
\pIIPairDivider{0.15}{align-en-28-14-item2}{pair-en-28-13-1}
\pIICarry{align-en-28-14-item2}{pair-en-28-13-1}{\textbf{VTouch++}}{(continued)} & \pIICircled{4} Trajectories reviewed and filtered by physically accurate replay after demonstration & \pIICircled{4} Low-quality demonstrations are \mbox{hard to detect} \\
\pIIPairDivider{0.15}{pair-en-28-13-1}{pair-en-28-13-2}
\pIICarry{pair-en-28-13-1}{pair-en-28-13-2}{\textbf{VTouch++}}{(continued)} & \pIICircled{5} Describes tasks along six axes: coordination, atomic action, contact, object geometry, sensor requirements and composition. More than 380 tasks are represented by over 100 combinations of atomic actions & \pIICircled{5} A task list alone defines neither subtask boundaries nor a reproducible way \mbox{to locate them} \\
\pIIPairDivider{0.15}{pair-en-28-13-2}{pair-en-28-13-3}
\pIICarry{pair-en-28-13-2}{pair-en-28-13-3}{\textbf{VTouch++}}{(continued)} & \pIICircled{6} Event-level weak labels with cross-modal cross-\allowbreak{}validation: sliding-\allowbreak{}window statistics and physics-\allowbreak{}inspired rules automatically mark contact onsets, \mbox{abnormal interactions, and failed demonstrations}\par \pIIInsideMethod{}\pIICircled{7} Channel-\allowbreak{}level n-\ensuremath{\sigma} anomaly detection from sliding-\allowbreak{}window means and variances & \pIICircled{6}\pIICircled{7} Anomalies hard to detect from \mbox{a single modality} \\
\pIIPairDivider{0.15}{pair-en-28-13-3}{pair-en-28-13-4}
\pIICarry{pair-en-28-13-3}{pair-en-28-13-4}{\textbf{VTouch++}}{(continued)} & \pIICircled{8} Unified to 30 Hz on the ROS 2 control loop as reference timeline: proprioception linearly interpolated or zero-order held by physical semantics, control commands \mbox{strictly zero-order held} & \pIICircled{8} Multi-rate alignment must preserve the piecewise-\allowbreak{}constant nature \mbox{of control commands} \\
\pIIPairDivider{0.15}{pair-en-28-13-4}{pair-en-28-13-5}
\pIICarry{pair-en-28-13-4}{pair-en-28-13-5}{\textbf{VTouch++}}{(continued)} & \pIICircled{9} Checks contrastive agreement across vision, touch and pose. Before deployment, validation proceeds through four levels within the training distribution & \pIICircled{9} Without a measurable check, data \mbox{usability is hard to assess} \\
\pIIrowrule
\textbf{Aligned \mbox{DexWorld}}\par 2026.07 \cite{r224}\label{pair-en-28-15-0} & \pIICircled{1} ``Alignment before volume'' as the guiding principle, with Dex-BEV as the underlying method\par \pIIInsideMethod{}\pIICircled{2} Bridges human demonstration, simulation, and real teleoperation: integrates DROID, AgiBot\allowbreak{}World-\allowbreak{}Beta, RoboMIND, RH20T, LIBERO, RoboTwin and VITRA among its sources, with over two \mbox{million human and robot samples} & \pIICircled{1}\pIICircled{2} Naively mixing heterogeneous data causes negative transfer \\
\pIIPairDivider{0.15}{pair-en-28-15-0}{pair-en-28-15-1}
\pIICarry{pair-en-28-15-0}{pair-en-28-15-1}{\textbf{Aligned DexWorld}}{(continued)} & \pIICircled{3} \textbf{Spatial alignment}: all camera observations are back-\allowbreak{}projected into 3D vertex maps and transformed into a canonical BEV frame to synthesize view-\allowbreak{}invariant BEV images and height maps, RGB-only views use linear-\allowbreak{}increasing discretization (LID) to generate ``vertex spectra'' \mbox{that supply 3D positional encoding} & \pIICircled{3} Datasets differ in camera intrinsics, extrinsics, and viewpoints, leaving 2D images without geometric correspondence \\
\pIIPairDivider{0.15}{pair-en-28-15-1}{pair-en-28-15-2}
\pIICarry{pair-en-28-15-1}{pair-en-28-15-2}{\textbf{Aligned DexWorld}}{(continued)} & \pIICircled{4} \textbf{Action alignment}: defines the tool center at the fingertips for a parallel gripper and at the wrist for a dexterous hand. Forward kinematics maps both to absolute SE(3) \mbox{poses in the BEV frame} & \pIICircled{4} Joint angles depend on embodiment, and world frames and gripper definitions of end-\allowbreak{}effector poses are inconsistent \\
\pIIPairDivider{0.15}{pair-en-28-15-2}{pair-en-28-15-3}
\pIICarry{pair-en-28-15-2}{pair-en-28-15-3}{\textbf{Aligned DexWorld}}{(continued)} & \pIICircled{5} \textbf{Temporal alignment}: exploiting the quasi-\allowbreak{}static nature of manipulation, speed normalization recomputes physical time steps as \ensuremath{\Delta}\ensuremath{\tau} = max(\ensuremath{\Delta}L/v\_std, \ensuremath{\Delta}\ensuremath{\theta}/\ensuremath{\omega}\_std), removes idle frames, and resamples by cubic splines & \pIICircled{5} The same task takes different numbers of samples at 10-30 Hz and different amounts of time for different operators \\
\pIIPairDivider{0.15}{pair-en-28-15-3}{pair-en-28-15-4}
\pIICarry{pair-en-28-15-3}{pair-en-28-15-4}{\textbf{Aligned DexWorld}}{(continued)} & \pIICircled{6} Camera parameters unified to OpenCV format. A 3D calibration GUI with manual keypoint matching and ICP point-cloud registration corrects extrinsic drift \mbox{in public datasets} & \pIICircled{6} Extrinsic drift in raw public data \\
\pIIPairDivider{0.15}{pair-en-28-15-4}{pair-en-28-15-5}
\pIICarry{pair-en-28-15-4}{pair-en-28-15-5}{\textbf{Aligned DexWorld}}{(continued)} & \pIICircled{7} Completing missing depth: replayable trajectories are re-rendered in simulation. Real data without depth are completed by Depth\allowbreak{}Anything V3 and Foundation\allowbreak{}Stereo & \pIICircled{7} Some data lack depth \\
\pIIPairDivider{0.15}{pair-en-28-15-5}{pair-en-28-15-6}
\pIICarry{pair-en-28-15-5}{pair-en-28-15-6}{\textbf{Aligned DexWorld}}{(continued)} & \pIICircled{8} Each embodiment's URDF is registered into the shared 3D observation space, verifying overlap between rendered silhouettes and observations\par \pIIInsideMethod{}\pIICircled{9} Traceable manual verification: URDF and end-\allowbreak{}effector trajectory projections overlaid on BEV images and point clouds make each alignment transform \mbox{traceable and reproducible} & \pIICircled{8}\pIICircled{9} Correctness of cross-\allowbreak{}embodiment kinematic remapping is hard to verify \\
\pIIPairDivider{0.15}{pair-en-28-15-6}{pair-en-28-15-7}
\pIICarry{pair-en-28-15-6}{pair-en-28-15-7}{\textbf{Aligned DexWorld}}{(continued)} & \pIICircled{10} Two-stage fully automatic segmentation and labeling: candidate segments cut at velocity inflections and gripper/\allowbreak{}contact changes, then a VLM merges over-\allowbreak{}fragmented segments and writes subtask instructions & \pIICircled{10} Manual inspection of every frame is costly for long trajectories \\
\pIIrowrule
\textbf{Brain\allowbreak{}Co-\allowbreak{}Co\allowbreak{}Ma\allowbreak{}R-\allowbreak{}Revo\allowbreak{}Human}\par 2026.12 \cite{r235}\label{pair-en-28-16-0} & \pIICircled{1} The CoMaR contact map as a cross-\allowbreak{}embodiment representation: the 3D position p, surface normal n, and normal contact force f of every taxel are recorded synchronously in the head-camera frame, without binding to hand skeletons or depending on object 6D poses & \pIICircled{1} Differences in finger length, degrees of freedom and joint limits restrict \mbox{direct skeletal retargeting}. 6D poses cannot be estimated for deformable objects such as towels, clothes, \mbox{and plastic bags} \\
\pIIPairDivider{0.15}{pair-en-28-16-0}{pair-en-28-16-1}
\pIICarry{pair-en-28-16-0}{pair-en-28-16-1}{\textbf{Brain\allowbreak{}Co-\allowbreak{}Co\allowbreak{}Ma\allowbreak{}R-\allowbreak{}Revo\allowbreak{}Human}}{(continued)} & \pIICircled{2} The RevoHuman PTVE1 kit leaves palms and finger pads exposed. Its side-\allowbreak{}mounted magnetic-\allowbreak{}encoder exoskeleton is about 5 mm thick and measures 42 DoF across both hands at 200 Hz. The gloves record 241 taxels per \mbox{hand at about 215 Hz} & \pIICircled{2} Wearables can occlude the hands or alter movement. The project reports a 98.5\% collection success rate and 4.4× the efficiency of teleoperation under its protocol \\
\pIIPairDivider{0.15}{pair-en-28-16-1}{pair-en-28-16-2}
\pIICarry{pair-en-28-16-1}{pair-en-28-16-2}{\textbf{Brain\allowbreak{}Co-\allowbreak{}Co\allowbreak{}Ma\allowbreak{}R-\allowbreak{}Revo\allowbreak{}Human}}{(continued)} & \pIICircled{3} 3 Vive Trackers provide 6-DoF poses and IMU data of wrists and head, with a 190° stereo fisheye head camera and 172° wide-angle wrist cameras & \pIICircled{3} Global spatial localization of egocentric views and hands \\
\pIIPairDivider{0.15}{pair-en-28-16-2}{pair-en-28-16-3}
\pIICarry{pair-en-28-16-2}{pair-en-28-16-3}{\textbf{Brain\allowbreak{}Co-\allowbreak{}Co\allowbreak{}Ma\allowbreak{}R-\allowbreak{}Revo\allowbreak{}Human}}{(continued)} & \pIICircled{4} A unified zero-based nanosecond timeline: for rolling-\allowbreak{}shutter wrist cameras, metadata explicitly record center-row exposure timestamps and row-offset formulas & \pIICircled{4} Rolling shutters and independently timed sensors can attach measurements to \mbox{the wrong frame} \\
\pIIPairDivider{0.15}{pair-en-28-16-3}{pair-en-28-16-4}
\pIICarry{pair-en-28-16-3}{pair-en-28-16-4}{\textbf{Brain\allowbreak{}Co-\allowbreak{}Co\allowbreak{}Ma\allowbreak{}R-\allowbreak{}Revo\allowbreak{}Human}}{(continued)} & \pIICircled{5} Twelve static TF chains and URDF forward kinematics locate 241 taxels in the palm, world and head-camera frames in real time. Static fingertip contact locations have mean error 5.26 mm & \pIICircled{5} Touch measurements \mbox{need a common coordinate frame} \\
\pIIPairDivider{0.15}{pair-en-28-16-4}{pair-en-28-16-5}
\pIICarry{pair-en-28-16-4}{pair-en-28-16-5}{\textbf{Brain\allowbreak{}Co-\allowbreak{}Co\allowbreak{}Ma\allowbreak{}R-\allowbreak{}Revo\allowbreak{}Human}}{(continued)} & \pIICircled{6} Task labels specify the instruction and success criteria. Subtasks follow vocab.json and have non-\allowbreak{}overlapping time and frame ranges, with non-task actions marked ``other''. Atomic skills use a fixed vocabulary of 52 verbs and a \mbox{left, right or bimanual label} & \pIICircled{6} One label for a long task does not identify the sequence of decisions within it \\
\pIIPairDivider{0.15}{pair-en-28-16-5}{pair-en-28-16-6}
\pIICarry{pair-en-28-16-5}{pair-en-28-16-6}{\textbf{Brain\allowbreak{}Co-\allowbreak{}Co\allowbreak{}Ma\allowbreak{}R-\allowbreak{}Revo\allowbreak{}Human}}{(continued)} & \pIICircled{7} Automatic checks of sequence order and duration flag needs\_\allowbreak{}review when deviating from standard procedures, and mcap\_sha256 binds labels to data files & \pIICircled{7} Labeling bias and label-data mismatch \\
\pIIPairDivider{0.15}{pair-en-28-16-6}{pair-en-28-16-7}
\pIICarry{pair-en-28-16-6}{pair-en-28-16-7}{\textbf{Brain\allowbreak{}Co-\allowbreak{}Co\allowbreak{}Ma\allowbreak{}R-\allowbreak{}Revo\allowbreak{}Human}}{(continued)} & \pIICircled{8} Self-\allowbreak{}contained ROS 2 MCAP packaging embedding all message schemas, bimanual URDFs, 46 STL meshes, and taxel layouts, viewable in Foxglove without installing ROS, plus a global episodes.\allowbreak{}parquet index & \pIICircled{8} Dependence on ROS raises the \mbox{barrier to use} \\
\pIIendguard
\end{longtable}\endgroup

\pIIsummary{\textbf{Summary.} OXE pools existing collections with coarse alignment. DROID standardizes acquisition hardware, while ARIO specifies how to represent and convert records. Medical, tactile and contact datasets retain signals that a common image-action schema might omit. Three-dimensional BEV alignment addresses spatial differences but does not establish that the underlying tasks or dynamics are equivalent.}

\FloatBarrier
\subsection{Robot-Free Handheld Data}\label{sec:3.5}

\FloatBarrier
\subsubsection{Isomorphic capture and deployment: form and roles in training}\label{sec:3.5.1}

Robot-free handheld demonstrations record people completing tasks without powering or teleoperating a robot. UMI-style tools, YUBI and the Gen DAS Gripper approximate the target gripper geometry. DexUMI~\cite{r236} uses an exoskeleton instead. Project Aria glasses and tracked headsets provide egocentric views. Wrist or head cameras, 6-DoF end-\allowbreak{}effector poses and gripper opening may be accompanied by contact sound, visuotactile images or six-axis force signals. The carrier and the signals it measures should therefore be specified separately.

\pIILead{Collection cost and throughput.} Collection is free from robot hardware and teleoperation latency. EgoMimic~\cite{r237} collects about 1,400 human demonstrations per hour versus about 135 by robot teleoperation. DexUMI's throughput is 3.2× that of conventional teleoperation. FreeTacMan~\cite{r238}'s completion rate per unit time is 5.05× that of ALOHA teleoperation. YUBI's 3D-printed parts cost under US\$200, and UMI-Live~\cite{r239}'s full bimanual bill of materials is about US\$1,930.

\pIILead{Scale and location.} Portable rigs can leave the laboratory. 10Kh-\allowbreak{}Real\allowbreak{}Omin-\allowbreak{}Open\allowbreak{}Data~\cite{r240} covers more than 10,000 homes, CAP~\cite{r241} covers 424 environments, and SROI records on strawberry farms. ManiWAV~\cite{r242} counts hundreds of demonstrations per task. Other releases count hours: over 13,000 for 10Kh-\allowbreak{}Real\allowbreak{}Omin-\allowbreak{}Open\allowbreak{}Data, 16,151 for AIRoA-0~\cite{r243} and about 50,000 for 50,000-Hours UMI~\cite{r244}. These measures cannot be compared without knowing the length of each demonstration.

\pIILead{Action representation.} Without a real arm, actions are usually represented as SE(3) transforms relative to the current end-effector pose plus normalized opening, rather than a robot's joint angles. Deployment reuses the same gripper, camera, and mounting pose to keep observation and action spaces consistent, enabling transfer to UR5, Franka, Piper, Galaxea R1, and other platforms.

\pIILead{Additional sensors.} Contact microphones (ManiWAV), visuo-tactile sensors (FreeTacMan, ToucHD-Mani~\cite{r158}, RUMI~\cite{r246}), or six-axis force/\allowbreak{}torque sensors (Hoi!~\cite{r247}, RUMI) can be added to fingertips or wrists to supply contact information hard to obtain from vision alone.

\pIILead{What the rig cannot measure.} Handheld collection does not record robot joint proprioception. SROI V2~\cite{r248} deliberately omits observation.state. RUMI reports a 32\% joint-limit violation rate without AR constraints: the operator can demonstrate motion outside the arm's range. SLAM, VIO and other trackers can drift, and human hands or exoskeletons change both the view and the sounds seen at deployment. Matching the hardware reduces some of these differences but cannot recover an unmeasured joint state.

\pIILead{Role in training.} These data are used mainly for pretraining (including large-scale mid-training), in three main ways:

\begin{pIIBranches}
\item \textbf{Learning cross-embodiment action priors.} As large-scale policy pretraining corpora, they let models learn general spatial motion priors and long-horizon manipulation structure across embodiments. For example, AIRoA-0 is built entirely from human handheld demonstrations with 0 hours of robot teleoperation. HiFi-UMI-2K~\cite{r249} aims to show that deployable policies can be trained without teleoperation reference data, and CAP achieves zero-shot generalization across environments and embodiments with only 23.1 hours of demonstrations.
\item \textbf{Co-training.} EgoMimic combines handheld demonstrations with a small amount of robot data to broaden the distribution of states and scenes.
\item \textbf{Multimodal representation pretraining.} FreeTacMan pretrains tactile encoders with temporally aware visuo-tactile contrastive learning. ToucHD-Mani serves AnyTouch 2's dynamic tactile representation pretraining. UMI-VQA-8M~\cite{r250} is co-trained with discrete action tokens in the first stage of the handheld fisheye policy VISTA~\cite{r250} (distinct from the cross-embodiment world model VISTA in Section 3.4~\cite{r225}) so the VLM backbone adapts to wrist fisheye distortion in advance.
\end{pIIBranches}

\FloatBarrier
\subsubsection{The UMI, FastUMI, and YUBI hardware lineages}\label{sec:3.5.2}

\begingroup\surveyTableType
\setlength{\tabcolsep}{3.4pt}\setlength{\pIIAvailable}{\dimexpr\linewidth-6\tabcolsep\relax}
\setlength{\emergencystretch}{2em}\renewcommand{\arraystretch}{1.10}
\begin{longtable}{@{}>{\RaggedRight\arraybackslash}p{0.2\pIIAvailable}>{\RaggedRight\arraybackslash}p{0.2\pIIAvailable}>{\RaggedRight\arraybackslash}p{0.3\pIIAvailable}>{\RaggedRight\arraybackslash}p{0.3\pIIAvailable}@{}}
\pIIcaption{4}{Table 29.}{Robot-free handheld collection: sources and scale}\\[3pt]
\toprule\rowcolor{surveytablehead}
{\bfseries \textbf{Dataset / date}} & {\bfseries \textbf{Main institutions}} & {\bfseries \textbf{Capture form}} & {\bfseries \textbf{Scale (as reported)}} \\
\midrule\endfirsthead
\pIIcaption{4}{Table 29.}{Robot-free handheld collection: sources and scale (continued)}\\[2pt]
\toprule\rowcolor{surveytablehead}
{\bfseries \textbf{Dataset / date}} & {\bfseries \textbf{Main institutions}} & {\bfseries \textbf{Capture form}} & {\bfseries \textbf{Scale (as reported)}} \\
\midrule\endhead
\endfoot\bottomrule\endlastfoot
\textbf{ManiWAV}\par 2024.06 \cite{r242} & \mbox{Stanford, Columbia, TRI} & Single handheld gripper + \mbox{fingertip contact microphone} & Four tasks, usually 145-274 demonstrations each. Whiteboard wiping \mbox{has several hundred} \\
\pIIrowrule
\textbf{EgoMimic}\par 2024.10 \cite{r237} & Georgia Tech, Stanford & Aria glasses + 3D hand tracking plus \mbox{robot teleoperation data} & 3 open task subsets, \textasciitilde{}243 GB HDF5 \\
\pIIrowrule
\textbf{SROI V1}\par 2025.01 \cite{r251} & Zhejiang University AgRobotics\allowbreak{}Research & Handheld strawberry picker with two distinct stereo cameras & Field collection in two strawberry farms, count not reported \\
\pIIrowrule
\textbf{DexUMI}\par 2025.05 \cite{r236} & Stanford et al. & Wearable exoskeleton isomorphic \mbox{to dexterous hands} & 2 hands, 4 tasks, \textasciitilde{}1,755 \mbox{demos in total} \\
\pIIrowrule
\textbf{FreeTacMan}\par 2025.06 \cite{r238} & HKU, Shanghai Innovation Institute, \mbox{SJTU, et al.} & In-situ fingertip visuo-\allowbreak{}tactile \mbox{gripper + optical mocap} & 50 tasks, 10,000+ trajectories, 3M+ visuo-\allowbreak{}tactile image pairs \\
\pIIrowrule
\textbf{Fast\allowbreak{}UMI-\allowbreak{}100K}\par 2025.10 \cite{r232} & Shanghai AI Lab, NWPU, SJTU, et al. & Dedicated-tracker FastUMI with a T265 and a GoPro, single/dual arm & 100k+ trajectories, \textasciitilde{}600 h, 54 tasks \\
\pIIrowrule
\textbf{Hoi!}\par 2025.12 \cite{r247} & ETH Zurich, TUM, University of \mbox{Freiburg, et al.} & Four carriers for human manipulation and a Spot teleoperation subset, with a gripper that senses \mbox{touch and force} & 3,048 sequences, \textasciitilde{}48 hours, 38 scenes, 381 articulated parts \\
\pIIrowrule
\textbf{Contact-\allowbreak{}Anchored Policies (CAP)}\par 2026.02 \cite{r241} & NYU, UC Berkeley, UCSD, \mbox{Ai2 and UWaterloo} & An iPhone mounted rigidly on \mbox{the handheld gripper} & 20,365 trajectories covering 424 environments in 23.1 h \\
\pIIrowrule
\textbf{ToucHD-Mani}\par 2026.02 \cite{r158} & GeWu-Lab (Renmin University), BAAI & Modified FastUMI + several \mbox{optical tactile sensors} & 46 tasks, 584,842 tactile frames \\
\pIIrowrule
\textbf{Daimon-\allowbreak{}Infinity}\par 2026.04 \cite{r252} & Daimon Robotics & Distributed handheld collection with a tactile UMI gripper and \mbox{tactile exoskeleton glove} & Millions of trajectories, exact \mbox{count not reported} \\
\pIIrowrule
\textbf{10Kh-\allowbreak{}Real\allowbreak{}Omin-\allowbreak{}Open\allowbreak{}Data}\par 2026.04 \cite{r240} & GenRobot & People record with Gen \mbox{DAS two-handed grippers} & Over 13,000 h from more than 3,000 collectors in over 10,000 homes \\
\pIIrowrule
\textbf{UMI-VQA-8M}\par 2026.06 \cite{r250} & TeleAI, China Telecom AI Research Institute & VQA derived from \mbox{UMI fisheye demonstrations} & 8M QA pairs: 3M real and 5M converted to fisheye from RefSpatial \\
\pIIrowrule
\textbf{HiFi-UMI-2K}\par 2026.07 \cite{r249} & Simple AI / \mbox{Simple World Lab} & Head stereo + bimanual handheld grippers, \mbox{6 fisheye streams} & 2,000 hours, \textasciitilde{}482k episodes, 192M frames, 16 TB \\
\pIIrowrule
\textbf{Grabette}\par 2026.07 \cite{r253} & Pollen Robotics, Hugging Face community & Low-cost open handheld gripper with offline visual SLAM & Open system and toolchain, no \mbox{fixed scale reported} \\
\pIIrowrule
\textbf{SROI V2}\par 2026.08 \cite{r248} & AgRobotics\allowbreak{}Research & A handheld picking gripper with a D405 stereo camera & 1,459 training + 100 test trajectories \\
\pIIrowrule
\textbf{50,000-Hours UMI}\par 2026.08 \cite{r244} & Nexdata & uDAS 1.0: tracked headset + bimanual grippers, 6 cameras & \textasciitilde{}50,000 hours, 934k trajectories, 19.2M subtask segments \\
\pIIrowrule
\textbf{UMI-Live}\par 2026.10 \cite{r239} & Yale, CMU, AfterQuery, \mbox{UPenn and Harvard} & Self-contained bimanual grippers \mbox{with LiDAR-inertial tracking} & 3,255 episodes, about 39.7 h, 4,288,182 frames \\
\pIIrowrule
\textbf{Robot-\allowbreak{}Matched Soft Fingers UMI}\par 2026.11 \cite{r254} & Lute team & Soft-YUBI compliant-\allowbreak{}finger gripper + Quest 3S tracking & 99.7 h, 51,000+ episodes, 53 objects \\
\pIIrowrule
\textbf{RUMI}\par 2026.11 \cite{r246} & Siemens, TH Nürnberg, TUM, et al. & Handheld Robotiq 2F-85 replica + AR digital shadow & Validation: about 100 demonstrations for each task \\
\pIIrowrule
\textbf{AIRoA-0 (A-0)}\par 2026.11 \cite{r243} & AI Robot Association (AIRoA), Toyota \mbox{Future Creation Center} & YUBI finger-\allowbreak{}driven \mbox{bimanual handheld grippers} & 16,151 h, 10.65M subtask segments, 1.74B time steps \\
\pIIendguard
\end{longtable}\endgroup

\begin{figure}[!htbp]
\centering
\includegraphics[width=\linewidth,height=.72\textheight,keepaspectratio]{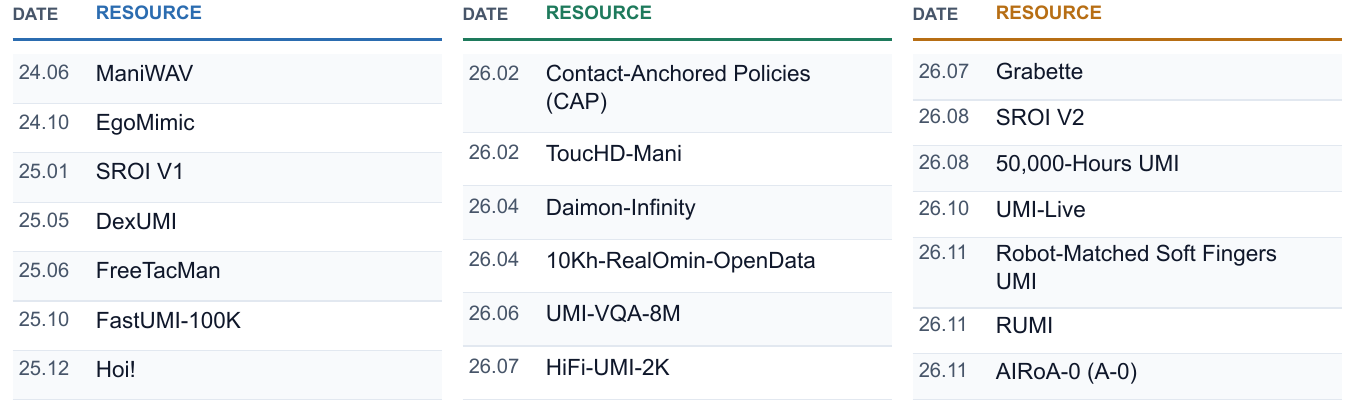}
\caption*{\textbf{Figure 41.}\enspace Robot-free handheld collection: release chronology.}
\end{figure}

\noindent Figure 41 lists the 20 handheld resources by release date. The three periods below trace changes in capture hardware, sensing and collection scale.

\pIILead{(1) Beginnings in 2024.} ManiWAV adds contact audio to the UMI handheld gripper, while EgoMimic replaces handheld grippers with egocentric glasses and 3D hand tracking. Both verify the feasibility of training real-robot policies from data collected without robots. Data in this period are on the order of hundreds of demonstrations per task.

\pIILead{(2) Sensing and new end-effectors in 2025.} SROI V1~\cite{r251} adapts handheld collection to agriculture. DexUMI uses exoskeletons to capture motion across the joints of a dexterous hand. FreeTacMan records fingertip visuotactile measurements in situ. Hoi! combines visuotactile sensing with six-axis force measurements. Their pose references differ as well: FreeTacMan uses optical motion capture, SROI V1 stereo-inertial SLAM, and Hoi! laser-scan registration. FastUMI-100K~\cite{r232} reports more than 100,000 trajectories, including bimanual configurations, \mbox{under a standardized quality-control procedure}.

\pIILead{(3) Scale and standardization in 2026.} 10Kh-RealOmin-OpenData reports over 13,000 hours, AIRoA-0 reports 16,151, and 50,000-Hours UMI reports about 50,000. HiFi-UMI-2K and 50,000-Hours UMI include bimanual, long-horizon tasks with head-mounted views. UMI-Live combines LiDAR and inertial odometry. Robot-\allowbreak{}Matched Soft Fingers UMI~\cite{r254}, RUMI and AIRoA-0 use VR controllers for tracking. HiFi-UMI-2K uses hardware-triggered cameras. These alternatives to visual SLAM do not yield interchangeable pose measurements.

HiFi-UMI-2K, Grabette~\cite{r253}, SROI V2, UMI-Live, Robot-Matched Soft Fingers UMI and AIRoA-0 use the LeRobot v3 format. Format alone says nothing about executability. Inverse kinematics tests whether a pose is reachable. Replay can reveal an invalid trajectory, and frame-validity masks can locate a failure without discarding the episode. UMI-VQA-8M instead derives visual-alignment questions for VLMs from trajectories rather \mbox{than adding new trajectories}.

Figure 42 identifies the source, target and object of each documented transfer, distinguishing reuse of a capture rig or its software from reuse of recorded images. A gripper design can be reused without transferring a single recording, whereas an image transformed for a different embodiment still has an identifiable source.

\begin{figure}[!htbp]
\centering
\includegraphics[width=\linewidth,height=.72\textheight,keepaspectratio]{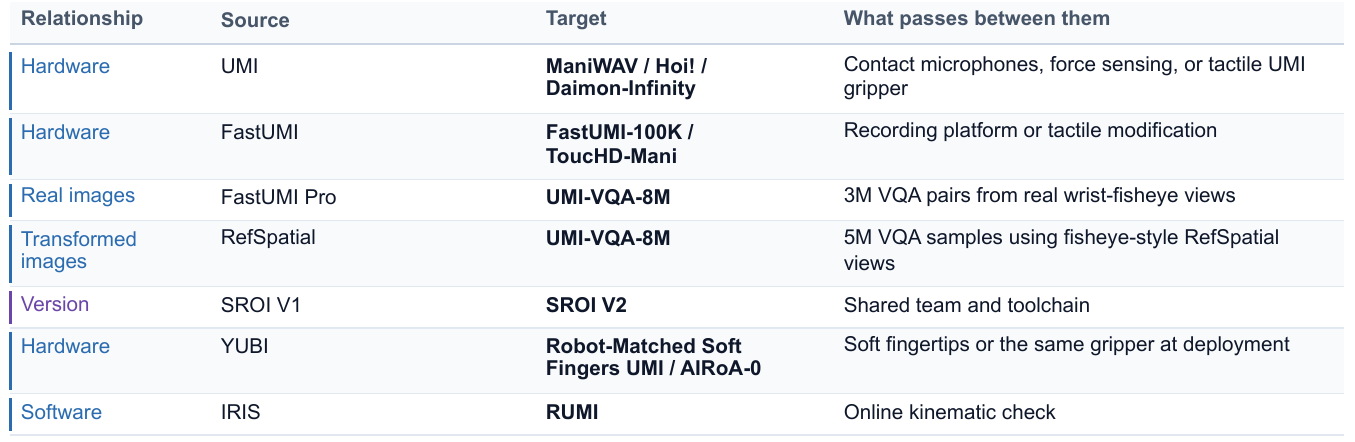}
\caption*{\textbf{Figure 42.}\enspace Robot-free handheld collection: source and method relationships.}
\end{figure}

\noindent The documented dependencies fall into four groups.

\begin{pIIBranches}
\item \textbf{The UMI hardware lineage.} ManiWAV modifies UMI fingertips directly and embeds contact microphones. Hoi! uses the standard UMI gripper as one of four manipulation carriers, contrasted with its own Hoi! gripper. Daimon-Infinity~\cite{r252} adapts the UMI handheld form into the rigid direct-drive tactile gripper DM-DataClaw alongside its tactile exoskeleton glove.
\item \textbf{The FastUMI hardware lineage.} FastUMI-100K is collected with the FastUMI system. ToucHD-Mani modifies the FastUMI gripper tip to fit several optical tactile sensors. The real-camera subset of UMI-VQA-8M contains 3M question-answer pairs built from FastUMI Pro bimanual fisheye demonstrations.
\item \textbf{The YUBI hardware lineage.} Robot-Matched Soft Fingers UMI~\cite{r254} swaps compliant fingertips onto the open YUBI interface. AIRoA-0 uses YUBI as the isomorphic gripper shared by collection and deployment.
\item \textbf{Version iteration and data derivation.} SROI V2 is the same team's iteration of SROI V1, reusing the sroi\_dataprocess toolchain. The other 5M UMI-VQA examples use fisheye-style views adapted from RefSpatial for spatial diversity. These are VQA samples, not a count of distinct images or robot trajectories. RUMI extends the IRIS augmented-reality system for online kinematic checking.
\end{pIIBranches}

Figure 42 does not draw a direct transfer for nine other entries: EgoMimic, DexUMI, FreeTacMan, Contact-Anchored Policies~\cite{r241}, 10Kh-RealOmin-OpenData~\cite{r240}, HiFi-UMI-2K, Grabette, 50,000-Hours UMI, and UMI-Live. A comparison with the original UMI is not evidence of hardware or data transfer. AIRoA-0 and RUMI do appear in the figure, but for different reasons: AIRoA-0 uses the YUBI gripper, and RUMI extends the IRIS software.

\FloatBarrier
\subsubsection{Six stages from calibration to executability checks}\label{sec:3.5.3}

\begin{figure}[!htbp]
\centering
\includegraphics[width=\linewidth,height=.72\textheight,keepaspectratio]{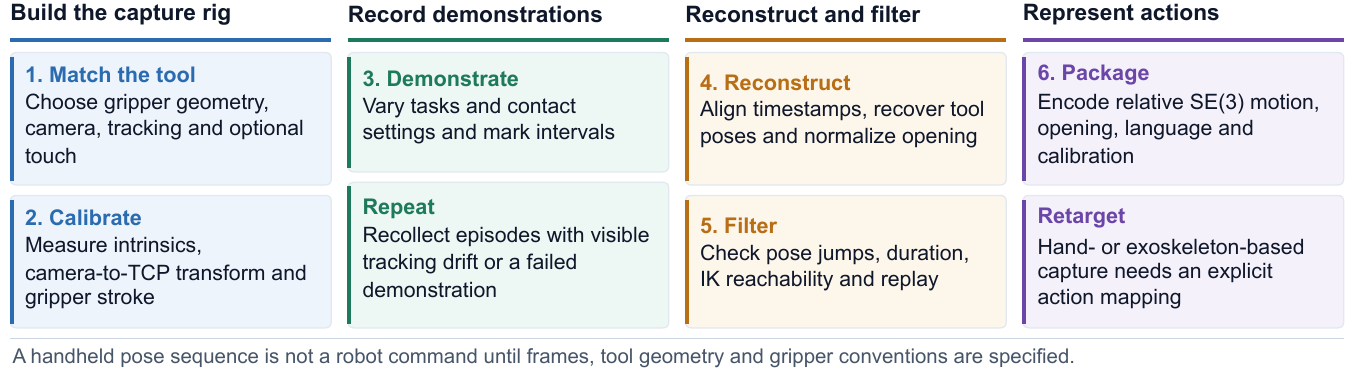}
\caption*{\textbf{Figure 43.}\enspace Robot-free handheld collection: construction workflow.}
\end{figure}

Figure 43 follows the 20 handheld collections from capture hardware and calibration through pose recovery, checks and release. The operator demonstrates the motion without teleoperating a powered robot.

\pIILead{(1) Capture hardware and embodiment alignment.} ManiWAV, CAP, SROI V2 and AIRoA-0 keep the fingertip, camera and mounting geometry consistent between the handheld device and the robot. A wide-angle or fisheye wrist camera can supply both the policy observation and features for motion tracking. Pose estimates may come from GoPro visual-inertial SLAM, T265 tracking cameras, ARKit, VR controllers, LiDAR-IMU or optical motion capture. Gripper opening can be read from magnetic or resistive encoders or estimated from AprilTag or ArUco markers. Fingertip and wrist sensors can also record contact sound, visuotactile images or six-axis force and torque. Those signals are optional and depend on the task.

\pIILead{(2) Calibration and synchronization.} Before recording, teams calibrate camera intrinsics and lens distortion, particularly for fisheye cameras. Extrinsic calibration locates the sensors relative to one another and the camera relative to the tool center point (TCP). Measuring the gripper stroke supplies the range used later to normalize opening. The time reference can be established in three ways:

\begin{pIIBranches}
\item \textbf{Recording or hardware timing.} Audio and video may share timestamps in one MP4 container, or devices may receive a common GPIO trigger.
\item \textbf{Software clocks.} Examples include ROS or ROS 2 clocks, Chrony and gPTP.
\item \textbf{Visible timestamps.} Cameras can film a dynamic QR code that encodes time.
\end{pIIBranches}

\pIILead{(3) Demonstration collection.} Teams check task feasibility and train operators before varying the scenes, objects and contact positions. Operators carry the devices through tasks in real environments. Buttons, foot pedals or QR codes can mark boundaries for later automatic segmentation. Status screens, dashboards or visualization tools can reveal dropped frames or localization drift while the operator can still repeat the recording.

\pIILead{(4) Offline processing and trajectory reconstruction.} Shared timestamps put streams on a common clock before resampling, often at 20 to 30 Hz for training. SLAM or VIO recovers a 6-DoF camera trajectory, or the pipeline reads poses from a tracker. Masking the gripper can prevent its motion from interfering with SLAM. A rigid camera-to-TCP transform expresses end-effector poses in a common frame. Gripper opening is recovered from encoders or visual markers. Missing frames are filled and opening is normalized to [0, 1].

\pIILead{(5) Quality control and filtering.} Tracking loss can produce a jump in pose, velocity or angular velocity. Filters also screen for long idle intervals, invalid short segments, failed tasks, grippers that do not close and frozen encoder readings. Some datasets use inverse kinematics to check reachability or replay trajectories on hardware or in simulation to exclude motions outside the target robot's kinematic range.

\pIILead{(6) Representation, labeling and release.} Actions can be stored as SE(3) deltas or as chunks relative to the current TCP pose, with normalized gripper opening and rotations often encoded in rot6d. This representation does not require the joint coordinates of a particular arm. Task and subtask descriptions supply language targets for policies and mark the structure of long demonstrations. Releases package these signals for pretraining in formats such as LeRobot, HDF5, Zarr or MCAP. EgoMimic and some Hoi! devices record the human hand directly. DexUMI uses an exoskeleton. For either route, stages 4 to 6 must account for differences between the human hand and the robot in both action space and visual appearance. UMI-VQA-8M adds QA labels to fisheye images, not new trajectories.

\FloatBarrier
\subsubsection{How handheld demonstrations map to a robot}\label{sec:3.5.4}

\begingroup\surveyTableType
\setlength{\tabcolsep}{3.4pt}\setlength{\pIIAvailable}{\dimexpr\linewidth-4\tabcolsep\relax}
\setlength{\emergencystretch}{2em}\renewcommand{\arraystretch}{1.10}
\begin{longtable}{@{}>{\RaggedRight\arraybackslash}p{0.15\pIIAvailable}>{\RaggedRight\arraybackslash}p{0.5\pIIAvailable}>{\RaggedRight\arraybackslash}p{0.35\pIIAvailable}@{}}
\pIIcaption{3}{Table 30.}{Robot-free handheld collection: construction choices and trade-offs}\\[3pt]
\toprule\rowcolor{surveytablehead}
{\bfseries \textbf{Dataset / date}} & {\bfseries \textbf{Specific modifications}} & {\bfseries \textbf{Problems addressed}} \\
\midrule\endfirsthead
\pIIcaption{3}{Table 30.}{Robot-free handheld collection: construction choices and trade-offs (continued)}\\[2pt]
\toprule\rowcolor{surveytablehead}
{\bfseries \textbf{Dataset / date}} & {\bfseries \textbf{Specific modifications}} & {\bfseries \textbf{Problems addressed}} \\
\midrule\endhead
\endfoot\bottomrule\endlastfoot
\textbf{ManiWAV}\par 2024.06 \cite{r242}\label{pair-en-30-1-0} & \pIICircled{1} ``Ear-in-hand'' design: piezoelectric contact microphones embedded in 3D-printed compliant fingertips add \mbox{a contact-\allowbreak{}audio modality} & \pIICircled{1} Vision alone struggles to judge contact state, friction, residue in cups, \mbox{and material differences} \\
\pIIPairDivider{0.15}{pair-en-30-1-0}{pair-en-30-1-1}
\pIICarry{pair-en-30-1-0}{pair-en-30-1-1}{\textbf{ManiWAV}}{(continued)} & \pIICircled{2} The microphone connects via a 3.5 mm cable to a GoPro Media Mod, which natively muxes 48 kHz contact audio and 60 Hz fisheye images into one MP4, \mbox{synchronizing at the physical layer} & \pIICircled{2} Avoids a separate timing and latency calibration step between sensors \\
\pIIPairDivider{0.15}{pair-en-30-1-1}{pair-en-30-1-2}
\pIICarry{pair-en-30-1-1}{pair-en-30-1-2}{\textbf{ManiWAV}}{(continued)} & \pIICircled{3} Instead of removing noise at test time, augments training audio with idle motor noise recorded on the target UR5 and environmental noise from ESC-50 & \pIICircled{3} Bridges the acoustic gap between quiet human collection and noisy robot deployment while avoiding loss of useful \mbox{signal from denoising} \\
\pIIPairDivider{0.15}{pair-en-30-1-2}{pair-en-30-1-3}
\pIICarry{pair-en-30-1-2}{pair-en-30-1-3}{\textbf{ManiWAV}}{(continued)} & \pIICircled{4} Deployment reuses identical fingertips, microphone, and GoPro, streaming audio-\allowbreak{}visual signals via \mbox{a capture card} & \pIICircled{4} Reusing the camera, microphone and fingertips preserves their mounting \mbox{geometry at deployment} \\
\pIIPairDivider{0.15}{pair-en-30-1-3}{pair-en-30-1-4}
\pIICarry{pair-en-30-1-3}{pair-en-30-1-4}{\textbf{ManiWAV}}{(continued)} & \pIICircled{5} Tasks are chosen where vision is occluded or contact force/\allowbreak{}material is hard to perceive, including whiteboard wiping, bagel flipping, dice pouring and Velcro tying & \pIICircled{5} The tasks test contact audio where occlusion or ambiguity in \mbox{force or material limits vision} \\
\pIIrowrule
\textbf{EgoMimic}\par 2024.10 \cite{r237}\label{pair-en-30-2-0} & \pIICircled{1} Instead of a handheld gripper, operators wear 75 g Project Aria glasses whose machine perception services provide device SLAM and 3D hand keypoints. Side monochrome cameras keep tracking when hands leave the main view & \pIICircled{1} The study reports about 1,400 demonstrations per hour with human recording and about 135 with robot teleoperation \\
\pIIPairDivider{0.15}{pair-en-30-2-0}{pair-en-30-2-1}
\pIICarry{pair-en-30-2-0}{pair-en-30-2-1}{\textbf{EgoMimic}}{(continued)} & \pIICircled{2} The robot wears identical Aria glasses atop its torso as its main visual sensor, aligning FOV, exposure, and dynamic range at the hardware level & \pIICircled{2} Removes the sensor domain gap between humans and robots \\
\pIIPairDivider{0.15}{pair-en-30-2-1}{pair-en-30-2-2}
\pIICarry{pair-en-30-2-1}{pair-en-30-2-2}{\textbf{EgoMimic}}{(continued)} & \pIICircled{3} Camera-\allowbreak{}centric reprojection: SLAM trajectories project future human hand poses into the current frame's camera coordinates, and robot end-\allowbreak{}effector poses \mbox{are converted likewise} & \pIICircled{3} Frequent human head rotation makes action frames inconsistent. Policies need not predict head motion \\
\pIIPairDivider{0.15}{pair-en-30-2-2}{pair-en-30-2-3}
\pIICarry{pair-en-30-2-2}{pair-en-30-2-3}{\textbf{EgoMimic}}{(continued)} & \pIICircled{4} Resamples and normalizes \mbox{human-hand and robot actions separately} & \pIICircled{4} Mitigates differences in speed, amplitude, and frequency between human \mbox{and robot actions} \\
\pIIPairDivider{0.15}{pair-en-30-2-3}{pair-en-30-2-4}
\pIICarry{pair-en-30-2-3}{pair-en-30-2-4}{\textbf{EgoMimic}}{(continued)} & \pIICircled{5} Masks human and robot arms in the images & \pIICircled{5} Avoids visual-\allowbreak{}encoder domain shift caused by appearance differences between hands \mbox{and robot arms} \\
\pIIPairDivider{0.15}{pair-en-30-2-4}{pair-en-30-2-5}
\pIICarry{pair-en-30-2-4}{pair-en-30-2-5}{\textbf{EgoMimic}}{(continued)} & \pIICircled{6} Human and robot data are organized in task pairs in human and robot HDF5 files for co-training & \pIICircled{6} Human-robot co-training expands state and scene coverage with limited robot data \\
\pIIrowrule
\textbf{SROI V1}\par 2025.01 \cite{r251}\label{pair-en-30-3-0} & \pIICircled{1} A compact handheld terminal (125 × 60 × 27 mm) and a modular cut-\allowbreak{}and-\allowbreak{}hold gripper for strawberry picking that cuts the stem with a blade while holding the fruit & \pIICircled{1} Devices can hardly reach dense foliage and mutually occluded fruit \\
\pIIPairDivider{0.15}{pair-en-30-3-0}{pair-en-30-3-1}
\pIICarry{pair-en-30-3-0}{pair-en-30-3-1}{\textbf{SROI V1}}{(continued)} & \pIICircled{2} A portable host: Raspberry Pi 5 + UPS battery lasting about 4 h + e-ink screen + physical buttons, running ROS1 in Docker and recording bag files & \pIICircled{2} Adapts to field conditions without fixed power or workstations \\
\pIIPairDivider{0.15}{pair-en-30-3-1}{pair-en-30-3-2}
\pIICarry{pair-en-30-3-1}{pair-en-30-3-2}{\textbf{SROI V1}}{(continued)} & \pIICircled{3} Button-\allowbreak{}based marking: long press starts/\allowbreak{}stops recording, short press marks start/end of each demonstration, later auto-\allowbreak{}segmented by rosbag\_\allowbreak{}segment.\allowbreak{}py & \pIICircled{3} Button presses mark demonstration boundaries in long recordings. \\
\pIIPairDivider{0.15}{pair-en-30-3-2}{pair-en-30-3-3}
\pIICarry{pair-en-30-3-2}{pair-en-30-3-3}{\textbf{SROI V1}}{(continued)} & \pIICircled{4} Two heterogeneous stereo cameras, OAK-D-SR and RealSense D435i, record simultaneously & \pIICircled{4} Simultaneous capture makes it possible to compare two camera models on \mbox{the same action} \\
\pIIPairDivider{0.15}{pair-en-30-3-3}{pair-en-30-3-4}
\pIICarry{pair-en-30-3-3}{pair-en-30-3-4}{\textbf{SROI V1}}{(continued)} & \pIICircled{5} Non-\allowbreak{}destructive ``approach without cutting'' sampling: the same strawberry is approached repeatedly from different start poses and detours, then retreated & \pIICircled{5} Multiplies valid trajectories with limited fruit while protecting the fruit \\
\pIIPairDivider{0.15}{pair-en-30-3-4}{pair-en-30-3-5}
\pIICarry{pair-en-30-3-4}{pair-en-30-3-5}{\textbf{SROI V1}}{(continued)} & \pIICircled{6} Stereo-inertial ORB-SLAM3 recovers metric scale without a prior map. Translation RMSE is 7.90 mm & \pIICircled{6} Monocular SLAM scale ambiguity and changing outdoor vegetation preclude prior mapping. Localization error is smaller \mbox{than one strawberry} \\
\pIIPairDivider{0.15}{pair-en-30-3-5}{pair-en-30-3-6}
\pIICarry{pair-en-30-3-5}{pair-en-30-3-6}{\textbf{SROI V1}}{(continued)} & \pIICircled{7} Gripper opening inferred from the distance between two AprilTags on the slider & \pIICircled{7} Recovers gripper opening from wrist images without an extra encoder \\
\pIIrowrule
\textbf{DexUMI}\par 2025.05 \cite{r236}\label{pair-en-30-4-0} & \pIICircled{1} Extends end-\allowbreak{}effectors from two-finger grippers to multi-DoF dexterous hands: isomorphic wearable exoskeletons customized for Inspire Hand / XHand with encoders on each joint, and per-joint regression models mapping \mbox{encoder values to motor commands} & \pIICircled{1} Bridges kinematic differences between human hands and multi-DoF dexterous hands and compensates nonlinear errors from joint friction and motor backlash \\
\pIIPairDivider{0.15}{pair-en-30-4-0}{pair-en-30-4-1}
\pIICarry{pair-en-30-4-0}{pair-en-30-4-1}{\textbf{DexUMI}}{(continued)} & \pIICircled{2} An iPhone fixed on the wrist tracks 6-DoF via ARKit. An OAK-1 wide-angle camera is mounted exactly \mbox{as at deployment} & \pIICircled{2} The wrist camera occupies the same position on the gripper during \mbox{collection and deployment} \\
\pIIPairDivider{0.15}{pair-en-30-4-1}{pair-en-30-4-2}
\pIICarry{pair-en-30-4-1}{pair-en-30-4-2}{\textbf{DexUMI}}{(continued)} & \pIICircled{3} Fingertips carry tactile sensors of the same model as the target robot hand & \pIICircled{3} Retains the tactile sensing setup used when the gripper is mounted on the robot \\
\pIIPairDivider{0.15}{pair-en-30-4-2}{pair-en-30-4-3}
\pIICarry{pair-en-30-4-2}{pair-en-30-4-3}{\textbf{DexUMI}}{(continued)} & \pIICircled{4} Camera latency is measured by filming scrolling system-time QR codes on a screen, and encoder latency is fine-tuned by overlay comparison & \pIICircled{4} Different sensor delays can shift the apparent order of two events \\
\pIIPairDivider{0.15}{pair-en-30-4-3}{pair-en-30-4-4}
\pIICarry{pair-en-30-4-3}{pair-en-30-4-4}{\textbf{DexUMI}}{(continued)} & \pIICircled{5} Mapped motor actions are replayed offline on the real dexterous hand, recording its appearance with \mbox{the same camera} & \pIICircled{5} Records the robot hand's appearance from the deployment camera view at the time of each action \\
\pIIPairDivider{0.15}{pair-en-30-4-4}{pair-en-30-4-5}
\pIICarry{pair-en-30-4-4}{pair-en-30-4-5}{\textbf{DexUMI}}{(continued)} & \pIICircled{6} A software visual inpainting pipeline: SAM2 segments the exoskeleton and hand \ensuremath{\rightarrow} ProPainter inpaints the background \ensuremath{\rightarrow} the intersection of exoskeleton and robot-hand masks determines visible regions \ensuremath{\rightarrow} robot-hand \mbox{images are composited} & \pIICircled{6} Removes the visual gap between ``hand + exoskeleton'' appearance in training and robot-hand appearance in deployment while preserving real hand-object occlusion \\
\pIIrowrule
\textbf{FreeTacMan}\par 2025.06 \cite{r238}\label{pair-en-30-5-0} & \pIICircled{1} The fingertip sensor's elastic gel sits directly between skin and object, so contact passes through a \mbox{single sensing surface} & \pIICircled{1} Force-\allowbreak{}feedback attenuation and delay from UMI-style multi-link transmission \\
\pIIPairDivider{0.15}{pair-en-30-5-0}{pair-en-30-5-1}
\pIICarry{pair-en-30-5-0}{pair-en-30-5-1}{\textbf{FreeTacMan}}{(continued)} & \pIICircled{2} Chrome-\allowbreak{}plated steel shafts, linear bearings, and an inverted slider-\allowbreak{}crank convert finger opening into precise linear motion at efficiency above 90\% & \pIICircled{2} Improves opening transmission precision \\
\pIIPairDivider{0.15}{pair-en-30-5-1}{pair-en-30-5-2}
\pIICarry{pair-en-30-5-1}{pair-en-30-5-2}{\textbf{FreeTacMan}}{(continued)} & \pIICircled{3} Modular MC-Tac visuotactile sensors cost about US\$30 each and have a spatial resolution of 15-20 $\mu$m & \pIICircled{3} Reduces the cost of recording touch and vision in the same interaction \\
\pIIPairDivider{0.15}{pair-en-30-5-2}{pair-en-30-5-3}
\pIICarry{pair-en-30-5-2}{pair-en-30-5-3}{\textbf{FreeTacMan}}{(continued)} & \pIICircled{4} Quick-\allowbreak{}release sensing modules transfer directly \mbox{to Piper / Franka} & \pIICircled{4} Moving the same sensor module to the robot preserves its viewpoint and \mbox{tactile contact surface} \\
\pIIPairDivider{0.15}{pair-en-30-5-3}{pair-en-30-5-4}
\pIICarry{pair-en-30-5-3}{pair-en-30-5-4}{\textbf{FreeTacMan}}{(continued)} & \pIICircled{5} Replaces SLAM/IMU fusion with NOKOV optical motion capture at 240 Hz. Reported mean error \mbox{is 0.118 mm} & \pIICircled{5} External motion capture provides a pose reference that does not accumulate visual-inertial tracking drift \\
\pIIPairDivider{0.15}{pair-en-30-5-4}{pair-en-30-5-5}
\pIICarry{pair-en-30-5-4}{pair-en-30-5-5}{\textbf{FreeTacMan}}{(continued)} & \pIICircled{6} A URDF-\allowbreak{}aligned local frame at the TCP. Downstream IKPy maps poses to joint angles & \pIICircled{6} Maps embodiment-\allowbreak{}agnostic trajectories \mbox{to specific arms} \\
\pIIPairDivider{0.15}{pair-en-30-5-5}{pair-en-30-5-6}
\pIICarry{pair-en-30-5-5}{pair-en-30-5-6}{\textbf{FreeTacMan}}{(continued)} & \pIICircled{7} Every trajectory is validated by replay & \pIICircled{7} Replay tests each recorded trajectory rather than only a sample from the release \\
\pIIPairDivider{0.15}{pair-en-30-5-6}{pair-en-30-5-7}
\pIICarry{pair-en-30-5-6}{pair-en-30-5-7}{\textbf{FreeTacMan}}{(continued)} & \pIICircled{8} Varies four tactile demands across tasks: fine force control, combined force and position control, \mbox{high-acuity sensing and dynamic response} & \pIICircled{8} Fills the lack of systematic visuo-\allowbreak{}tactile data for contact-\allowbreak{}rich tasks \\
\pIIPairDivider{0.15}{pair-en-30-5-7}{pair-en-30-5-8}
\pIICarry{pair-en-30-5-7}{pair-en-30-5-8}{\textbf{FreeTacMan}}{(continued)} & \pIICircled{9} Temporally aware CLIP visuo-\allowbreak{}tactile pretraining using next-step visual features as secondary positives & \pIICircled{9} In the reported contact-\allowbreak{}rich tasks, average success rose from 21\% to 71\% with \mbox{the tactile representation} \\
\pIIrowrule
\textbf{Fast\allowbreak{}UMI-\allowbreak{}100K}\par 2025.10 \cite{r232}\label{pair-en-30-6-0} & \pIICircled{1} Dedicated tracking hardware: a RealSense T265 tracking camera at 200 Hz outputs 6-DoF TCP poses in real time, replacing GoPro VIO + offline SLAM, while the wrist keeps a GoPro fisheye camera at 60 Hz & \pIICircled{1} Offline SLAM is slow, and teleoperation is costly with latency \\
\pIIPairDivider{0.15}{pair-en-30-6-0}{pair-en-30-6-1}
\pIICarry{pair-en-30-6-0}{pair-en-30-6-1}{\textbf{Fast\allowbreak{}UMI-\allowbreak{}100K}}{(continued)} & \pIICircled{2} Plug-\allowbreak{}and-\allowbreak{}play standardized fingertip attachments aligned with arms such as xArm6 and Flexiv Rizon4 & \pIICircled{2} Achieves physical and visual consistency across robot embodiments \\
\pIIPairDivider{0.15}{pair-en-30-6-1}{pair-en-30-6-2}
\pIICarry{pair-en-30-6-1}{pair-en-30-6-2}{\textbf{Fast\allowbreak{}UMI-\allowbreak{}100K}}{(continued)} & \pIICircled{3} A bimanual FastUMI system (2 × T265 + 2 × GoPro) & \pIICircled{3} Supports bimanual collection with precise relative positions throughout \\
\pIIPairDivider{0.15}{pair-en-30-6-2}{pair-en-30-6-3}
\pIICarry{pair-en-30-6-2}{pair-en-30-6-3}{\textbf{Fast\allowbreak{}UMI-\allowbreak{}100K}}{(continued)} & \pIICircled{4} A three-stage standardized process: task validation, training videos, and staging before collection, 3D-printed docking slots as T265 origins during collection with fixed spacing for bimanual collection, with voice guidance and live visualization. Automatic QC afterwards & \pIICircled{4} Lets a 10-person team collect at scale and in a standardized way across 5 scenes \\
\pIIPairDivider{0.15}{pair-en-30-6-3}{pair-en-30-6-4}
\pIICarry{pair-en-30-6-3}{pair-en-30-6-4}{\textbf{Fast\allowbreak{}UMI-\allowbreak{}100K}}{(continued)} & \pIICircled{5} Linear and angular velocities are computed, and jumps beyond normal human ranges are automatically judged invalid and re-\allowbreak{}collected immediately & \pIICircled{5} Removes corrupted data caused by T265 trajectory jumps and scale distortion \\
\pIIPairDivider{0.15}{pair-en-30-6-4}{pair-en-30-6-5}
\pIICarry{pair-en-30-6-4}{pair-en-30-6-5}{\textbf{Fast\allowbreak{}UMI-\allowbreak{}100K}}{(continued)} & \pIICircled{6} A unified ROS clock + approximate time synchronizer, with left/right GoPro alignment error \ensuremath{\leq} 1/120 s & \pIICircled{6} Aligns multi-rate heterogeneous sensors \\
\pIIPairDivider{0.15}{pair-en-30-6-5}{pair-en-30-6-6}
\pIICarry{pair-en-30-6-5}{pair-en-30-6-6}{\textbf{Fast\allowbreak{}UMI-\allowbreak{}100K}}{(continued)} & \pIICircled{7} Two-level text labels: subtask level by GPT-4o pre-\allowbreak{}segmentation + GUI refinement with object-\allowbreak{}centric descriptions. Action level automatically generated from 3D pose changes in an RT-H style & \pIICircled{7} Language labels condition the policy, and wrist views distinguish left from right \\
\pIIPairDivider{0.15}{pair-en-30-6-6}{pair-en-30-6-7}
\pIICarry{pair-en-30-6-6}{pair-en-30-6-7}{\textbf{Fast\allowbreak{}UMI-\allowbreak{}100K}}{(continued)} & \pIICircled{8} 3D bounding boxes of target-arm workspaces \mbox{filter unreachable trajectories} & \pIICircled{8} Human trajectories beyond arm reach. Enables cross-\allowbreak{}platform transfer \\
\pIIrowrule
\textbf{Hoi!}\par 2025.12 \cite{r247}\label{pair-en-30-7-0} & \pIICircled{1} Multi-\allowbreak{}carrier comparison: the same articulated object is manipulated by bare hands, hands + wrist camera, a UMI gripper, and the Hoi! gripper, plus a Spot \mbox{quadruped teleoperation subset} & \pIICircled{1} Provides same-object, same-scene comparison data for cross-\allowbreak{}carrier skill transfer \\
\pIIPairDivider{0.15}{pair-en-30-7-0}{pair-en-30-7-1}
\pIICarry{pair-en-30-7-0}{pair-en-30-7-1}{\textbf{Hoi!}}{(continued)} & \pIICircled{2} A custom ``gripper-\allowbreak{}on-\allowbreak{}a-\allowbreak{}stick'' Hoi! gripper integrating GelSight Digit visuo-\allowbreak{}tactile, a Bota six-axis F/T sensor, a Dynamixel motor, and a load-cell force-\allowbreak{}control handle & \pIICircled{2} Records grip force and external contact force alongside images and actions \\
\pIIPairDivider{0.15}{pair-en-30-7-1}{pair-en-30-7-2}
\pIICarry{pair-en-30-7-1}{pair-en-30-7-2}{\textbf{Hoi!}}{(continued)} & \pIICircled{3} Aria supplies the egocentric view. Two iPhone 13 Pro devices record external views with 4K RGB \mbox{and LiDAR depth} & \pIICircled{3} Supplies complementary first- and third-person RGB-D views to mitigate occlusion \\
\pIIPairDivider{0.15}{pair-en-30-7-2}{pair-en-30-7-3}
\pIICarry{pair-en-30-7-2}{pair-en-30-7-3}{\textbf{Hoi!}}{(continued)} & \pIICircled{4} Uses point clouds from Leica RTC360 laser scans as a global coordinate frame and a geometric reference & \pIICircled{4} Establishes a common high-accuracy metric spatial reference \\
\pIIPairDivider{0.15}{pair-en-30-7-3}{pair-en-30-7-4}
\pIICarry{pair-en-30-7-3}{pair-en-30-7-4}{\textbf{Hoi!}}{(continued)} & \pIICircled{5} Four physical calibrations: motor grip-force modeling, Kalibr multi-\allowbreak{}sensor extrinsics, gravity and zero-offset compensation, and fourth-\allowbreak{}order Butterworth filtering & \pIICircled{5} Removes gravity components, static offsets, and multi-sensor extrinsic errors \\
\pIIPairDivider{0.15}{pair-en-30-7-4}{pair-en-30-7-5}
\pIICarry{pair-en-30-7-4}{pair-en-30-7-5}{\textbf{Hoi!}}{(continued)} & \pIICircled{6} 25 Hz dynamic Unix-\allowbreak{}timestamp QR codes synchronize clocks across devices to within 10-25 ms, and static QR codes mark action segments & \pIICircled{6} Reconciles independent device clocks and simplifies segment marking \\
\pIIPairDivider{0.15}{pair-en-30-7-5}{pair-en-30-7-6}
\pIICarry{pair-en-30-7-5}{pair-en-30-7-6}{\textbf{Hoi!}}{(continued)} & \pIICircled{7} Registers 2D views against 3D geometry using DINOv2 farthest-\allowbreak{}point keyframes and hloc with RANSAC PnP. Reported position RMSE is 5-6 mm & \pIICircled{7} Unifies 6-DoF trajectories of different carriers and views in one physical space \\
\pIIPairDivider{0.15}{pair-en-30-7-6}{pair-en-30-7-7}
\pIICarry{pair-en-30-7-6}{pair-en-30-7-7}{\textbf{Hoi!}}{(continued)} & \pIICircled{8} Multi-level labels: articulation type and axis, 3D part masks back-\allowbreak{}projected from SAM 2, language instructions, and open/close progress & \pIICircled{8} Supports downstream tasks such as articulation estimation, force prediction, and impedance-force hybrid control \\
\pIIrowrule
\textbf{Contact-\allowbreak{}Anchored \mbox{Policies}}\par 2026.02 \cite{r241}\label{pair-en-30-8-0} & \pIICircled{1} An iPhone 13 Pro rigidly mounted on the gripper chassis serves as the shared sensor for collection and inference. The same gripper module is trigger-\allowbreak{}driven during collection and servo-\allowbreak{}driven at deployment & \pIICircled{1} Matches collection and deployment hardware to reduce \mbox{observation and kinematic differences} \\
\pIIPairDivider{0.15}{pair-en-30-8-0}{pair-en-30-8-1}
\pIICarry{pair-en-30-8-0}{pair-en-30-8-1}{\textbf{Contact-\allowbreak{}Anchored Policies}}{(continued)} & \pIICircled{2} The AnySense app records RGB-D and ARKit VIO poses synchronously at 30 Hz & \pIICircled{2} Lowers hardware cost \\
\pIIPairDivider{0.15}{pair-en-30-8-1}{pair-en-30-8-2}
\pIICarry{pair-en-30-8-1}{pair-en-30-8-2}{\textbf{Contact-\allowbreak{}Anchored Policies}}{(continued)} & \pIICircled{3} SAM2 segments left/right fingertip masks, and the pixel distance between mask centroids \mbox{estimates opening without extra sensors} & \pIICircled{3} Eliminates an opening sensor on \mbox{the handheld side} \\
\pIIPairDivider{0.15}{pair-en-30-8-2}{pair-en-30-8-3}
\pIICarry{pair-en-30-8-2}{pair-en-30-8-3}{\textbf{Contact-\allowbreak{}Anchored Policies}}{(continued)} & \pIICircled{4} \textbf{Static-\allowbreak{}frame filtering}: new frames are kept only when cumulative translation > 0.3 cm, rotation > 0.1 rad, or opening change > 0.05 & \pIICircled{4} Removes meaningless pauses after grasping, avoiding insufficient lift at deployment \\
\pIIPairDivider{0.15}{pair-en-30-8-3}{pair-en-30-8-4}
\pIICarry{pair-en-30-8-3}{pair-en-30-8-4}{\textbf{Contact-\allowbreak{}Anchored Policies}}{(continued)} & \pIICircled{5} Mirrors images and poses together to augment the Open and Close tasks & \pIICircled{5} Lets policies generalize to symmetric left- and right-\allowbreak{}opening cabinet doors \\
\pIIPairDivider{0.15}{pair-en-30-8-4}{pair-en-30-8-5}
\pIICarry{pair-en-30-8-4}{pair-en-30-8-5}{\textbf{Contact-\allowbreak{}Anchored Policies}}{(continued)} & \pIICircled{6} \textbf{Post-hoc contact-\allowbreak{}anchor labels}: contact frames are detected automatically and the 3D point between the fingertips serves as the anchor. Before contact the anchor is back-\allowbreak{}projected into each frame by camera poses, and after contact it stays fixed, replacing natural language as \mbox{the policy condition} & \pIICircled{6} Solves spatial ambiguity of natural-\allowbreak{}language instructions and avoids manual frame-\allowbreak{}by-\allowbreak{}frame 3D labels \\
\pIIPairDivider{0.15}{pair-en-30-8-5}{pair-en-30-8-6}
\pIICarry{pair-en-30-8-5}{pair-en-30-8-6}{\textbf{Contact-\allowbreak{}Anchored Policies}}{(continued)} & \pIICircled{7} EgoGym uses MuJoCo with 915 Objaverse assets for closed-loop simulation. Analysis of simulated failures informs filters applied to the real recordings & \pIICircled{7} Validation loss does not reflect \mbox{real deployment success} \\
\pIIrowrule
\textbf{ToucHD-Mani}\par 2026.02 \cite{r158}\label{pair-en-30-9-0} & \pIICircled{1} The authors classify the collection as Tier 2 of their tactile dynamics pyramid because it records \mbox{real manipulation tasks} & \pIICircled{1} Existing tactile datasets lack task-driven, high-order dynamic contact data \\
\pIIPairDivider{0.15}{pair-en-30-9-0}{pair-en-30-9-1}
\pIICarry{pair-en-30-9-0}{pair-en-30-9-1}{\textbf{ToucHD-Mani}}{(continued)} & \pIICircled{2} Modifies the FastUMI gripper tip to fit several commercial optical tactile sensors\par \pIIInsideMethod{}\pIICircled{3} Two sensor pairs collected in parallel: GelSight Mini with markers + DIGIT, and GelSight Mini without markers + DM-Tac W, each completing all 46 tasks & \pIICircled{2}\pIICircled{3} Interchangeable sensor pairs allow recordings of comparable interactions across different tactile imagers \\
\pIIPairDivider{0.15}{pair-en-30-9-1}{pair-en-30-9-2}
\pIICarry{pair-en-30-9-1}{pair-en-30-9-2}{\textbf{ToucHD-Mani}}{(continued)} & \pIICircled{4} A cooperative mode of one modified FastUMI side plus human-hand assistance on the other side & \pIICircled{4} Mitigates added weight from dual tactile sensors that makes bimanual fine tasks hard \\
\pIIPairDivider{0.15}{pair-en-30-9-2}{pair-en-30-9-3}
\pIICarry{pair-en-30-9-2}{pair-en-30-9-3}{\textbf{ToucHD-Mani}}{(continued)} & \pIICircled{5} Each task is repeated 4-10 times, varying the contact position each time & \pIICircled{5} Increases contact-\allowbreak{}geometry diversity \\
\pIIPairDivider{0.15}{pair-en-30-9-3}{pair-en-30-9-4}
\pIICarry{pair-en-30-9-3}{pair-en-30-9-4}{\textbf{ToucHD-Mani}}{(continued)} & \pIICircled{6} Background frames without contact are subtracted & \pIICircled{6} Strips hardware appearance differences so models focus on contact deformation \\
\pIIPairDivider{0.15}{pair-en-30-9-4}{pair-en-30-9-5}
\pIICarry{pair-en-30-9-4}{pair-en-30-9-5}{\textbf{ToucHD-Mani}}{(continued)} & \pIICircled{7} Laplacian variance selects keyframes, followed by interval sampling, reducing about 585k frames to about 182k & \pIICircled{7} Removes redundant static frames \mbox{for efficient pretraining} \\
\pIIPairDivider{0.15}{pair-en-30-9-5}{pair-en-30-9-6}
\pIICarry{pair-en-30-9-5}{pair-en-30-9-6}{\textbf{ToucHD-Mani}}{(continued)} & \pIICircled{8} Matches the sampling stride to each sensor: every other frame at 30 Hz and consecutive frames at \mbox{approximately 18 Hz} & \pIICircled{8} Keeps dynamic changes consistent over the same physical time span across \mbox{sensor frame rates} \\
\pIIrowrule
\textbf{10Kh-\allowbreak{}Real\allowbreak{}Omin-\allowbreak{}Open\allowbreak{}Data}\par 2026.04 \cite{r240}\label{pair-en-30-10-0} & \pIICircled{1} The Gen DAS bimanual grippers pair a fisheye camera with an automotive IMU and a magnetic encoder spanning 0-0.103 m. The camera uses a custom ISP and CMOS sensor and records 1600×1296 frames at 30 fps & \pIICircled{1} Removes lab workbenches and real robots, entering many homes directly \\
\pIIPairDivider{0.15}{pair-en-30-10-0}{pair-en-30-10-1}
\pIICarry{pair-en-30-10-0}{pair-en-30-10-1}{\textbf{10Kh-\allowbreak{}Real\allowbreak{}Omin-\allowbreak{}Open\allowbreak{}Data}}{(continued)} & \pIICircled{2} Low-level hardware triggering and IMU clock sync keep left/right heterogeneous sensor timing error < 1 ms & \pIICircled{2} A common clock links the two hands at each recorded step \\
\pIIPairDivider{0.15}{pair-en-30-10-1}{pair-en-30-10-2}
\pIICarry{pair-en-30-10-1}{pair-en-30-10-2}{\textbf{10Kh-\allowbreak{}Real\allowbreak{}Omin-\allowbreak{}Open\allowbreak{}Data}}{(continued)} & \pIICircled{3} On-device real-time H.264 hardware encoding compresses data to about 2\% of raw size for minute-\allowbreak{}level \mbox{upload to the cloud} & \pIICircled{3} On-device compression reduces the bandwidth and storage needed for \mbox{the sensor streams} \\
\pIIPairDivider{0.15}{pair-en-30-10-2}{pair-en-30-10-3}
\pIICarry{pair-en-30-10-2}{pair-en-30-10-3}{\textbf{10Kh-\allowbreak{}Real\allowbreak{}Omin-\allowbreak{}Open\allowbreak{}Data}}{(continued)} & \pIICircled{4} Cloud 3D visual reconstruction and global loop closure with high-\allowbreak{}precision IMU improve trajectory accuracy from centimeter level on device to sub-\allowbreak{}centimeter & \pIICircled{4} Meets pose-\allowbreak{}accuracy requirements of \mbox{fine manipulation policies} \\
\pIIPairDivider{0.15}{pair-en-30-10-3}{pair-en-30-10-4}
\pIICarry{pair-en-30-10-3}{pair-en-30-10-4}{\textbf{10Kh-\allowbreak{}Real\allowbreak{}Omin-\allowbreak{}Open\allowbreak{}Data}}{(continued)} & \pIICircled{5} More than 3,000 collectors recorded in over 10,000 homes. Long-\allowbreak{}horizon bimanual tasks account for 99.2\%, and an episode lasts 1 min 37 s on average & \pIICircled{5} Naturally introduces diversity of lighting, background, object appearance, and habits, avoiding overfitting to lab backgrounds and covering complete causal chains from initial \mbox{to completed states} \\
\pIIPairDivider{0.15}{pair-en-30-10-4}{pair-en-30-10-5}
\pIICarry{pair-en-30-10-4}{pair-en-30-10-5}{\textbf{10Kh-\allowbreak{}Real\allowbreak{}Omin-\allowbreak{}Open\allowbreak{}Data}}{(continued)} & \pIICircled{6} MCAP + Protobuf storage with gripper URDFs, the das-datakit converter, and an online visualization \mbox{and monitoring platform} & \pIICircled{6} Eases downstream conversion, real-robot alignment, and quality checks \\
\pIIrowrule
\textbf{Daimon-\allowbreak{}Infinity}\par 2026.04 \cite{r252}\label{pair-en-30-11-0} & \pIICircled{1} DM-DataClaw is a rigid direct-\allowbreak{}drive tactile UMI gripper. Its force threshold is 11.6 gf versus 49.8 gf for trigger-\allowbreak{}style UMI. The integrated DM-Tac X measures deformation, slip and depth. DM-DataDex supplies a second capture device, a tactile exoskeleton glove & \pIICircled{1} Avoids costly, scene-\allowbreak{}limited teleoperation while preserving tactile force fidelity for fine manipulation \\
\pIIPairDivider{0.15}{pair-en-30-11-0}{pair-en-30-11-1}
\pIICarry{pair-en-30-11-0}{pair-en-30-11-1}{\textbf{Daimon-\allowbreak{}Infinity}}{(continued)} & \pIICircled{2} Fiducial markers and a head-\allowbreak{}mounted first-\allowbreak{}person camera register left/\allowbreak{}right-\allowbreak{}hand frames and the global \mbox{view into one reference frame} & \pIICircled{2} Places camera views of both hands and the global view in a shared spatial reference \\
\pIIPairDivider{0.15}{pair-en-30-11-1}{pair-en-30-11-2}
\pIICarry{pair-en-30-11-1}{pair-en-30-11-2}{\textbf{Daimon-\allowbreak{}Infinity}}{(continued)} & \pIICircled{3} Distributed collection at 20+ institutions, 50+ sites, and 80+ scenes worldwide, combining a standardized shared task catalog with open tasks defined by collectors & \pIICircled{3} Covers both frequent skills and \mbox{real long-tail interactions} \\
\pIIPairDivider{0.15}{pair-en-30-11-2}{pair-en-30-11-3}
\pIICarry{pair-en-30-11-2}{pair-en-30-11-3}{\textbf{Daimon-\allowbreak{}Infinity}}{(continued)} & \pIICircled{4} VIO recovers TCP trajectories in the target robot base frames. IK-FK checks require position error below 5 mm and rotation error below 3°. The manipulability filter removes segments with $\eta<0.04$ & \pIICircled{4} Out-of-workspace poses, jitter and near-singular configurations limit transfer. Filtering screens trajectories before deployment on another robot \\
\pIIPairDivider{0.15}{pair-en-30-11-3}{pair-en-30-11-4}
\pIICarry{pair-en-30-11-3}{pair-en-30-11-4}{\textbf{Daimon-\allowbreak{}Infinity}}{(continued)} & \pIICircled{5} Three-level automatic labeling centered on tactile contact: ASFormer four-stage temporal segmentation, Qwen3-\allowbreak{}VL-\allowbreak{}Plus subtask descriptions with a 5\% manual spot check, and URDF contact points projected in 3D to prompt SAM3 segmentation and tracking with 98.5\% coverage & \pIICircled{5} Long manipulation videos lack fine temporal, semantic, and spatial supervision, and manual labeling is costly \\
\pIIPairDivider{0.15}{pair-en-30-11-4}{pair-en-30-11-5}
\pIICarry{pair-en-30-11-4}{pair-en-30-11-5}{\textbf{Daimon-\allowbreak{}Infinity}}{(continued)} & \pIICircled{6} Saves tactile video losslessly as uint16 in .mov files & \pIICircled{6} Preserves micron-\allowbreak{}level physical interaction detail while controlling storage cost \\
\pIIrowrule
\textbf{UMI-VQA-8M}\par 2026.06 \cite{r250}\label{pair-en-30-12-0} & \pIICircled{1} Releases embodied visual questions and answers from a wrist fisheye viewpoint, not robot action trajectories & \pIICircled{1} Visual distribution shift between general VLMs pretrained on pinhole, third-\allowbreak{}person images and wrist fisheye images with radial distortion, non-uniform \mbox{resolution, and self-\allowbreak{}occlusion} \\
\pIIPairDivider{0.15}{pair-en-30-12-0}{pair-en-30-12-1}
\pIICarry{pair-en-30-12-0}{pair-en-30-12-1}{\textbf{UMI-VQA-8M}}{(continued)} & \pIICircled{2} Samples frames at random across the views in FastUMI Pro bimanual fisheye recordings and \mbox{filters out near-duplicates} & \pIICircled{2} Sampling across views and removing near-duplicates limits repeated visual states \\
\pIIPairDivider{0.15}{pair-en-30-12-1}{pair-en-30-12-2}
\pIICarry{pair-en-30-12-1}{pair-en-30-12-2}{\textbf{UMI-VQA-8M}}{(continued)} & \pIICircled{3} Qwen3-\allowbreak{}VL-\allowbreak{}235B with 5 custom prompt sets semi-\allowbreak{}automatically generates five QA types: scene description, scene-state understanding, object grounding (bbox), interaction-\allowbreak{}point grounding (point), and spatial reasoning, with original task instructions only as weak references & \pIICircled{3} Covers five core perception abilities needed for wrist manipulation and reduces the influence of noisy task names \\
\pIIPairDivider{0.15}{pair-en-30-12-2}{pair-en-30-12-3}
\pIICarry{pair-en-30-12-2}{pair-en-30-12-3}{\textbf{UMI-VQA-8M}}{(continued)} & \pIICircled{4} JSON outputs are format-\allowbreak{}checked and deduplicated, followed by light manual spot checks & \pIICircled{4} Format checks detect malformed records. Only the manually reviewed sample is directly checked for content errors \\
\pIIPairDivider{0.15}{pair-en-30-12-3}{pair-en-30-12-4}
\pIICarry{pair-en-30-12-3}{pair-en-30-12-4}{\textbf{UMI-VQA-8M}}{(continued)} & \pIICircled{5} FLUX.2-dev performs semantics-\allowbreak{}aware image editing that converts RefSpatial pinhole images into about 150° fisheye images, plausibly completing content \mbox{outside the frustum} & \pIICircled{5} Compensates for limited diversity of real UMI scenes and avoids edge stretching and black borders of purely geometric mapping \\
\pIIPairDivider{0.15}{pair-en-30-12-4}{pair-en-30-12-5}
\pIICarry{pair-en-30-12-4}{pair-en-30-12-5}{\textbf{UMI-VQA-8M}}{(continued)} & \pIICircled{6} All converted samples whose answers contain explicit 2D pixel coordinates are discarded & \pIICircled{6} Adjusts image coordinates after fisheye conversion so that spatial labels still refer to the intended location \\
\pIIPairDivider{0.15}{pair-en-30-12-5}{pair-en-30-12-6}
\pIICarry{pair-en-30-12-5}{pair-en-30-12-6}{\textbf{UMI-VQA-8M}}{(continued)} & \pIICircled{7} Mixed with UMI discrete action tokens (FAST) for autoregressive co-training in VISTA's first stage & \pIICircled{7} Aligns the VLM backbone with fisheye geometry and egocentric representations \mbox{before learning actions} \\
\pIIrowrule
\textbf{HiFi-UMI-2K}\par 2026.07 \cite{r249}\label{pair-en-30-13-0} & \pIICircled{1} Six ultra-wide visual streams: a stereo pair on the head and two non-\allowbreak{}parallel fisheye cameras on each handheld device with about 200° field of view per hand & \pIICircled{1} The gripper and object can obscure the part of a scene nearest the camera \\
\pIIPairDivider{0.15}{pair-en-30-13-0}{pair-en-30-13-1}
\pIICarry{pair-en-30-13-0}{pair-en-30-13-1}{\textbf{HiFi-UMI-2K}}{(continued)} & \pIICircled{2} All cameras and IMUs triggered uniformly by GPIO hardware, with time offset < 40 \ensuremath{\mu}s and frame drops < \mbox{2 per hour} & \pIICircled{2} Strict cross-\allowbreak{}sensor synchronization \\
\pIIPairDivider{0.15}{pair-en-30-13-1}{pair-en-30-13-2}
\pIICarry{pair-en-30-13-1}{pair-en-30-13-2}{\textbf{HiFi-UMI-2K}}{(continued)} & \pIICircled{3} A full-palm glove-style gripper with encoder opening-\allowbreak{}angle error < 0.1° & \pIICircled{3} Tracks the gripper opening while the \mbox{operator moves the tool freely} \\
\pIIPairDivider{0.15}{pair-en-30-13-2}{pair-en-30-13-3}
\pIICarry{pair-en-30-13-2}{pair-en-30-13-3}{\textbf{HiFi-UMI-2K}}{(continued)} & \pIICircled{4} Built-in real-time quality monitoring on the collection side, with online marking of task descriptions \mbox{and subtask boundaries} & \pIICircled{4} Moves QC forward to collection \\
\pIIPairDivider{0.15}{pair-en-30-13-3}{pair-en-30-13-4}
\pIICarry{pair-en-30-13-3}{pair-en-30-13-4}{\textbf{HiFi-UMI-2K}}{(continued)} & \pIICircled{5} Head-\allowbreak{}mounted stereo-\allowbreak{}inertial SLAM builds a local world frame with gravity as +Z, with end-\allowbreak{}effector localization accuracy of about 3 mm & \pIICircled{5} High-\allowbreak{}precision localization without external optical mocap \\
\pIIPairDivider{0.15}{pair-en-30-13-4}{pair-en-30-13-5}
\pIICarry{pair-en-30-13-4}{pair-en-30-13-5}{\textbf{HiFi-UMI-2K}}{(continued)} & \pIICircled{6} Native relative poses between the two grippers and between hands and eyes are solved directly instead of subtracting two absolute hand poses & \pIICircled{6} Limits relative pose error between hands in tasks such as insertion and folding \\
\pIIPairDivider{0.15}{pair-en-30-13-5}{pair-en-30-13-6}
\pIICarry{pair-en-30-13-5}{pair-en-30-13-6}{\textbf{HiFi-UMI-2K}}{(continued)} & \pIICircled{7} Trajectories are retargeted to a virtual robot and replayed with whole-body control (WBC) simulation to check reachability, singularities, and self-\allowbreak{}collision & \pIICircled{7} Confirms human trajectories are \mbox{executable by robots} \\
\pIIPairDivider{0.15}{pair-en-30-13-6}{pair-en-30-13-7}
\pIICarry{pair-en-30-13-6}{pair-en-30-13-7}{\textbf{HiFi-UMI-2K}}{(continued)} & \pIICircled{8} Keeps rejected frames and sets valid.frame to false & \pIICircled{8} Keeps strict index alignment among Parquet, MP4, and timestamps \\
\pIIPairDivider{0.15}{pair-en-30-13-7}{pair-en-30-13-8}
\pIICarry{pair-en-30-13-7}{pair-en-30-13-8}{\textbf{HiFi-UMI-2K}}{(continued)} & \pIICircled{9} Task and scene distributions are balanced, faces automatically anonymized, 2,000 h selected from more than 20,000 h of raw footage & \pIICircled{9} Balances quality, distribution, and privacy compliance to test the hypothesis that teleoperation anchor data are unnecessary \\
\pIIrowrule
\textbf{Grabette}\par 2026.07 \cite{r253}\label{pair-en-30-14-0} & \pIICircled{1} Fully open 3D-printed structure + Raspberry Pi 4 running custom grabetteos + PiSugar battery, in left- \mbox{and right-hand versions} & \pIICircled{1} Uses hardware that other collection teams can reproduce at lower cost \\
\pIIPairDivider{0.15}{pair-en-30-14-0}{pair-en-30-14-1}
\pIICarry{pair-en-30-14-0}{pair-en-30-14-1}{\textbf{Grabette}}{(continued)} & \pIICircled{2} \textbf{Dual vision}: OAK-D SR with RGB-D and a built-in IMU + Arducam fisheye, AS5600 magnetic encoder for opening. A tactile version integrates 6×6 / \mbox{4×8 tactile arrays} & \pIICircled{2} Provides wider manipulation views and depth, extensible to touch \\
\pIIPairDivider{0.15}{pair-en-30-14-1}{pair-en-30-14-2}
\pIICarry{pair-en-30-14-1}{pair-en-30-14-2}{\textbf{Grabette}}{(continued)} & \pIICircled{3} Recording sessions managed from a browser console over WebSocket or HTTP & \pIICircled{3} Enables wireless standalone recording \\
\pIIPairDivider{0.15}{pair-en-30-14-2}{pair-en-30-14-3}
\pIICarry{pair-en-30-14-2}{pair-en-30-14-3}{\textbf{Grabette}}{(continued)} & \pIICircled{4} IMU data deduplicated and resampled to 200 Hz, with device self-\allowbreak{}occlusion masks (slam\_mask) generated & \pIICircled{4} Fixes uneven IMU timestamps and prevents the moving gripper from \mbox{disturbing SLAM features} \\
\pIIPairDivider{0.15}{pair-en-30-14-3}{pair-en-30-14-4}
\pIICarry{pair-en-30-14-3}{pair-en-30-14-4}{\textbf{Grabette}}{(continued)} & \pIICircled{5} \textbf{Two-stage RTAB-Map SLAM}: the environment is mapped first, then all episodes are batch-\allowbreak{}relocalized in the same map with a unified Z-up frame & \pIICircled{5} Places trajectories of multiple episodes in a consistent global frame \\
\pIIPairDivider{0.15}{pair-en-30-14-4}{pair-en-30-14-5}
\pIICarry{pair-en-30-14-4}{pair-en-30-14-5}{\textbf{Grabette}}{(continued)} & \pIICircled{6} check\_sync / check\_\allowbreak{}trajectory automatically check sync offsets, trajectory jumps, and tracking loss & \pIICircled{6} Automatically \mbox{flags and removes abnormal episodes} \\
\pIIPairDivider{0.15}{pair-en-30-14-5}{pair-en-30-14-6}
\pIICarry{pair-en-30-14-5}{pair-en-30-14-6}{\textbf{Grabette}}{(continued)} & \pIICircled{7} 8-DoF axis-angle relative actions referenced to the camera frame, exported to LeRobot v3 and uploaded to the Hugging Face Hub in one click & \pIICircled{7} Relative actions use the camera frame. LeRobot export makes the files readable \mbox{by compatible loaders} \\
\pIIPairDivider{0.15}{pair-en-30-14-6}{pair-en-30-14-7}
\pIICarry{pair-en-30-14-6}{pair-en-30-14-7}{\textbf{Grabette}}{(continued)} & \pIICircled{8} A Gripette electric gripper with consistent sensor geometry is provided for deployment & \pIICircled{8} The deployment gripper retains the geometry of the collection sensors \\
\pIIrowrule
\textbf{SROI V2}\par 2026.08 \cite{r248}\label{pair-en-30-15-0} & \pIICircled{1} Uniformly uses the close-range RealSense D405 stereo camera, recording MP4 with lightweight scripts and decoding to lossless PNG for processing & \pIICircled{1} Escapes the heavy workflow of ROS1 bags and manual marking in V1 \\
\pIIPairDivider{0.15}{pair-en-30-15-0}{pair-en-30-15-1}
\pIICarry{pair-en-30-15-0}{pair-en-30-15-1}{\textbf{SROI V2}}{(continued)} & \pIICircled{2} Dynamic gripper polygon masks including the fixed occluded rows at the bottom are generated on stereo images from geometric calibration files before \mbox{running ORB-SLAM3 in stereo mode} & \pIICircled{2} Frequent gripper opening and closing in the foreground disturbs SLAM motion estimation. Improves localization robustness \\
\pIIPairDivider{0.15}{pair-en-30-15-1}{pair-en-30-15-2}
\pIICarry{pair-en-30-15-1}{pair-en-30-15-2}{\textbf{SROI V2}}{(continued)} & \pIICircled{3} Extrinsics convert camera optical-\allowbreak{}center trajectories into end-\allowbreak{}effector 6D poses & \pIICircled{3} Obtains metric end-\allowbreak{}effector trajectories \\
\pIIPairDivider{0.15}{pair-en-30-15-2}{pair-en-30-15-3}
\pIICarry{pair-en-30-15-2}{pair-en-30-15-3}{\textbf{SROI V2}}{(continued)} & \pIICircled{4} AprilTags detected on unmasked images, with \mbox{optional median filtering} & \pIICircled{4} Removes single-\allowbreak{}frame detection jitter \\
\pIIPairDivider{0.15}{pair-en-30-15-3}{pair-en-30-15-4}
\pIICarry{pair-en-30-15-3}{pair-en-30-15-4}{\textbf{SROI V2}}{(continued)} & \pIICircled{5} All subsets reuse the global robust extremes of a reference subset for opening normalization, saving gripper\_\allowbreak{}normalization.\allowbreak{}json for traceability & \pIICircled{5} Keeps the physical meaning of opening consistent across batches for \mbox{merging and traceability} \\
\pIIPairDivider{0.15}{pair-en-30-15-4}{pair-en-30-15-5}
\pIICarry{pair-en-30-15-4}{pair-en-30-15-5}{\textbf{SROI V2}}{(continued)} & \pIICircled{6} QC scripts produce triptych visualization reports and automatically remove static trajectories and those \mbox{ending with an unclosed gripper} & \pIICircled{6} Removes failed demonstrations \\
\pIIPairDivider{0.15}{pair-en-30-15-5}{pair-en-30-15-6}
\pIICarry{pair-en-30-15-5}{pair-en-30-15-6}{\textbf{SROI V2}}{(continued)} & \pIICircled{7} Uses the deployed Piper URDF and the placo solver offline to detect joint-limit violations, unreachable poses and jumps between solution branches & \pIICircled{7} Rejects trajectories that fail the robot's specified executability checks \\
\pIIPairDivider{0.15}{pair-en-30-15-6}{pair-en-30-15-7}
\pIICarry{pair-en-30-15-6}{pair-en-30-15-7}{\textbf{SROI V2}}{(continued)} & \pIICircled{8} LeRobot v3.0 packaging stores next-step absolute target poses on disk and deliberately omits observation.\allowbreak{}state. Training converts them into 10-dim relative actions (rot6d) under the same reference & \pIICircled{8} Handheld collection has no joint feedback. Separates stored data from prediction stride and removes rotation discontinuities \\
\pIIPairDivider{0.15}{pair-en-30-15-7}{pair-en-30-15-8}
\pIICarry{pair-en-30-15-7}{pair-en-30-15-8}{\textbf{SROI V2}}{(continued)} & \pIICircled{9} 100 independent test trajectories & \pIICircled{9} Withheld trajectories provide a \mbox{separate test set} \\
\pIIrowrule
\textbf{50,000-Hours UMI}\par 2026.08 \cite{r244}\label{pair-en-30-16-0} & \pIICircled{1} The uDAS 1.0 system: collectors wear a tracked headset and hold a UMI gripper in each hand & \pIICircled{1} Escapes lab-bound arm teleoperation and deploys at scale in real homes \\
\pIIPairDivider{0.15}{pair-en-30-16-0}{pair-en-30-16-1}
\pIICarry{pair-en-30-16-0}{pair-en-30-16-1}{\textbf{50,000-Hours UMI}}{(continued)} & \pIICircled{2} Six hardware-\allowbreak{}synchronized cameras: head main/\allowbreak{}auxiliary stereo at 1408 × 1280 and one main/\allowbreak{}auxiliary stereo pair per wrist at 640 × 480, all at 30 fps & \pIICircled{2} The stereo pair permits depth estimation and tests that withhold one view \\
\pIIPairDivider{0.15}{pair-en-30-16-1}{pair-en-30-16-2}
\pIICarry{pair-en-30-16-1}{pair-en-30-16-2}{\textbf{50,000-Hours UMI}}{(continued)} & \pIICircled{3} Besides bimanual end-\allowbreak{}effector poses and opening, the collector's torso pose is also recorded & \pIICircled{3} The recorded torso pose supplies a reference for motion of the whole body \\
\pIIPairDivider{0.15}{pair-en-30-16-2}{pair-en-30-16-3}
\pIICarry{pair-en-30-16-2}{pair-en-30-16-3}{\textbf{50,000-Hours UMI}}{(continued)} & \pIICircled{4} Long-\allowbreak{}horizon tasks in real homes: about 3.2 minutes and about 20 subtasks per episode on average & \pIICircled{4} Covers the full long-\allowbreak{}horizon structure \mbox{of complex chores} \\
\pIIPairDivider{0.15}{pair-en-30-16-3}{pair-en-30-16-4}
\pIICarry{pair-en-30-16-3}{pair-en-30-16-4}{\textbf{50,000-Hours UMI}}{(continued)} & \pIICircled{5} Multiple rounds of automatic + manual QC, including checking consistency between gripper signals and on-screen grasps with reported labeling accuracy of 98\% & \pIICircled{5} Review compares recorded gripper signals with visible grasps and checks for breaks \mbox{in the trajectory} \\
\pIIPairDivider{0.15}{pair-en-30-16-4}{pair-en-30-16-5}
\pIICarry{pair-en-30-16-4}{pair-en-30-16-5}{\textbf{50,000-Hours UMI}}{(continued)} & \pIICircled{6} Records a high-level task and a subtask timeline. Labels also distinguish 8 scene classes, 13 object classes and \mbox{30 action classes} & \pIICircled{6} Supports long-\allowbreak{}horizon planning and independent test splits along any dimension to quantify generalization across environments, objects, and actions \\
\pIIPairDivider{0.15}{pair-en-30-16-5}{pair-en-30-16-6}
\pIICarry{pair-en-30-16-5}{pair-en-30-16-6}{\textbf{50,000-Hours UMI}}{(continued)} & \pIICircled{7} Releases LeRobot v2.1 data and \mbox{a separate commercial delivery format} & \pIICircled{7} Plugs into mainstream training frameworks without rewriting data loaders \\
\pIIrowrule
\textbf{UMI-Live}\par 2026.10 \cite{r239}\label{pair-en-30-17-0} & \pIICircled{1} Both grippers carry their own sensors, Raspberry Pi 5, rear display, one-touch button and detachable power. Neither a backpack computer nor external motion \mbox{capture is needed} & \pIICircled{1} Allows field collection without an external motion-capture system or a computer worn \mbox{in a backpack} \\
\pIIPairDivider{0.15}{pair-en-30-17-0}{pair-en-30-17-1}
\pIICarry{pair-en-30-17-0}{pair-en-30-17-1}{\textbf{UMI-Live}}{(continued)} & \pIICircled{2} Global-\allowbreak{}shutter fisheye camera + RoboSense Airy LiDAR at 10 Hz + built-in IMU at 200 Hz & \pIICircled{2} Reconstructs 6-DoF trajectories \mbox{without environment calibration} \\
\pIIPairDivider{0.15}{pair-en-30-17-1}{pair-en-30-17-2}
\pIICarry{pair-en-30-17-1}{pair-en-30-17-2}{\textbf{UMI-Live}}{(continued)} & \pIICircled{3} Bearing-\allowbreak{}supported trigger with sector-\allowbreak{}gear-\allowbreak{}and-\allowbreak{}rack linear guides. Fingertips with rigid PLA+ bases \mbox{and compliant TPU contact surfaces} & \pIICircled{3} Reduces transmission backlash while balancing rigid force application and conformity to irregular objects \\
\pIIPairDivider{0.15}{pair-en-30-17-2}{pair-en-30-17-3}
\pIICarry{pair-en-30-17-2}{pair-en-30-17-3}{\textbf{UMI-Live}}{(continued)} & \pIICircled{4} Physical gripper width computed from ArUco markers back-\allowbreak{}projected with the fisheye model & \pIICircled{4} Reads \mbox{gripper opening from wrist images} \\
\pIIPairDivider{0.15}{pair-en-30-17-3}{pair-en-30-17-4}
\pIICarry{pair-en-30-17-3}{pair-en-30-17-4}{\textbf{UMI-Live}}{(continued)} & \pIICircled{5} Hierarchical clock synchronization: Chrony between Raspberry Pis, gPTP between Pi and LiDAR, and camera exposure timestamps mapped to host time & \pIICircled{5} Relates camera exposure times to the clocks used by the other devices \\
\pIIPairDivider{0.15}{pair-en-30-17-4}{pair-en-30-17-5}
\pIICarry{pair-en-30-17-4}{pair-en-30-17-5}{\textbf{UMI-Live}}{(continued)} & \pIICircled{6} A dependency graph schedules up to 5 resumable background jobs while collection continues & \pIICircled{6} Background processing frees the operator to record the next episode \\
\pIIPairDivider{0.15}{pair-en-30-17-5}{pair-en-30-17-6}
\pIICarry{pair-en-30-17-5}{pair-en-30-17-6}{\textbf{UMI-Live}}{(continued)} & \pIICircled{7} Rejects episodes whose devices differ by more than 5 ms and applies an affine time mapping to \mbox{correct transmission jitter} & \pIICircled{7} Drops poorly synchronized episodes and suppresses clock jitter \\
\pIIPairDivider{0.15}{pair-en-30-17-6}{pair-en-30-17-7}
\pIICarry{pair-en-30-17-6}{pair-en-30-17-7}{\textbf{UMI-Live}}{(continued)} & \pIICircled{8} GPU-\allowbreak{}accelerated GLIM LiDAR-\allowbreak{}inertial SLAM & \pIICircled{8} Recovers 6-DoF trajectories reliably even in outdoor or low-texture scenes \\
\pIIPairDivider{0.15}{pair-en-30-17-7}{pair-en-30-17-8}
\pIICarry{pair-en-30-17-7}{pair-en-30-17-8}{\textbf{UMI-Live}}{(continued)} & \pIICircled{9} The main camera as time base, with linear interpolation of positions and SLERP of orientations & \pIICircled{9} Precisely aligns multiple streams \\
\pIIPairDivider{0.15}{pair-en-30-17-8}{pair-en-30-17-9}
\pIICarry{pair-en-30-17-8}{pair-en-30-17-9}{\textbf{UMI-Live}}{(continued)} & \pIICircled{10} States use the TCP at frame 0 of each episode as origin. Action stores the current state, and action chunks relative to the current frame are computed dynamically at load time & \pIICircled{10} Keeps stored data independent of action-\allowbreak{}chunk length and training frameworks \\
\pIIrowrule
\textbf{Robot-\allowbreak{}Matched Soft Fingers UMI}\par 2026.11 \cite{r254}\label{pair-en-30-18-0} & \pIICircled{1} On the open YUBI interface, rigid fingertips are replaced by 1.5× longer compliant TPU fingertips with a maximum opening of 90°, whose deformation under load serves as a visual proxy for grip force & \pIICircled{1} Rigid fingertips cannot reflect contact force, and parallel grippers struggle to \mbox{wrap irregular objects} \\
\pIIPairDivider{0.15}{pair-en-30-18-0}{pair-en-30-18-1}
\pIICarry{pair-en-30-18-0}{pair-en-30-18-1}{\textbf{Robot-\allowbreak{}Matched Soft Fingers UMI}}{(continued)} & \pIICircled{2} The opening encoder is replaced by the more \mbox{readily available AS5048A} & \pIICircled{2} Lowers hardware reproduction difficulty \\
\pIIPairDivider{0.15}{pair-en-30-18-1}{pair-en-30-18-2}
\pIICarry{pair-en-30-18-1}{pair-en-30-18-2}{\textbf{Robot-\allowbreak{}Matched Soft Fingers UMI}}{(continued)} & \pIICircled{3} A custom 450 g aluminum robot gripper built with steel gears and a Dynamixel XM430 matches the handheld side one-to-one in geometry, fingertips, and camera position & \pIICircled{3} Maps demonstrations directly to \mbox{the real robot} \\
\pIIPairDivider{0.15}{pair-en-30-18-2}{pair-en-30-18-3}
\pIICarry{pair-en-30-18-2}{pair-en-30-18-3}{\textbf{Robot-\allowbreak{}Matched Soft Fingers UMI}}{(continued)} & \pIICircled{4} Meta Quest 3S controllers with a neck-hung headset provide 6-DoF tracking without external base stations for approximately 19 h per charge. A top-view camera \mbox{is added to the headset} & \pIICircled{4} Adds a top camera rather than relying only on the original UMI view and external tracking stations. The reported success rate increases by 13 points with the top camera \\
\pIIPairDivider{0.15}{pair-en-30-18-3}{pair-en-30-18-4}
\pIICarry{pair-en-30-18-3}{pair-en-30-18-4}{\textbf{Robot-\allowbreak{}Matched Soft Fingers UMI}}{(continued)} & \pIICircled{5} Uniform resampling to 30 Hz with automatic removal of long operator pauses & \pIICircled{5} Removes invalid frames \\
\pIIPairDivider{0.15}{pair-en-30-18-4}{pair-en-30-18-5}
\pIICarry{pair-en-30-18-4}{pair-en-30-18-5}{\textbf{Robot-\allowbreak{}Matched Soft Fingers UMI}}{(continued)} & \pIICircled{6} No absolute world frame: a 20-dim state of relative poses, gravity-\allowbreak{}aligned absolute roll/pitch, and opening. Actions are chunks of the next 30 \mbox{relative end-\allowbreak{}effector poses} & \pIICircled{6} Headset tracking origins and yaw are uncertain at each startup. Deployment needs no hand-eye or \mbox{base calibration for specific arms} \\
\pIIPairDivider{0.15}{pair-en-30-18-5}{pair-en-30-18-6}
\pIICarry{pair-en-30-18-5}{pair-en-30-18-6}{\textbf{Robot-\allowbreak{}Matched Soft Fingers UMI}}{(continued)} & \pIICircled{7} Split by object: a 92-h mid-\allowbreak{}training set covering 49 objects and a 7.7-h unseen-\allowbreak{}object subset covering 4 objects & \pIICircled{7} Trains on multiple tasks at scale and tests transfer to unfamiliar objects \\
\pIIrowrule
\textbf{RUMI}\par 2026.11 \cite{r246}\label{pair-en-30-19-0} & \pIICircled{1} Replicates the nonlinear scissor linkage of the Robotiq 2F-85 one-to-one from official CAD, reading opening \mbox{with an AS5600} & \pIICircled{1} A linear opening measurement need not match the motion of a gripper with \mbox{a nonlinear linkage} \\
\pIIPairDivider{0.15}{pair-en-30-19-0}{pair-en-30-19-1}
\pIICarry{pair-en-30-19-0}{pair-en-30-19-1}{\textbf{RUMI}}{(continued)} & \pIICircled{2} Interchangeable fingertips: stock fingertips, CoinFT six-axis force sensors at 200 Hz, or DIGIT visuo-\allowbreak{}tactile. Another CoinFT on the index-\allowbreak{}finger pad \mbox{measures human-\allowbreak{}applied force} & \pIICircled{2} Adds force and tactile sensing \\
\pIIPairDivider{0.15}{pair-en-30-19-1}{pair-en-30-19-2}
\pIICarry{pair-en-30-19-1}{pair-en-30-19-2}{\textbf{RUMI}}{(continued)} & \pIICircled{3} A Teensy 4.0 synchronizes encoder and CoinFT data, while DIGIT connects directly to the host for bandwidth & \pIICircled{3} Balances synchronization precision \mbox{and high bandwidth} \\
\pIIPairDivider{0.15}{pair-en-30-19-2}{pair-en-30-19-3}
\pIICarry{pair-en-30-19-2}{pair-en-30-19-3}{\textbf{RUMI}}{(continued)} & \pIICircled{4} Extends the IRIS augmented-\allowbreak{}reality system: the robot base is registered by QR codes plus headset depth-plane fitting, and a MuJoCo ``digital shadow'' of the arm and IK configurations are rendered in Quest 3 in real time & \pIICircled{4} Robot-free collection lacks kinematic-\allowbreak{}constraint feedback: joint-limit violations drop from 32\% to 6\% and average manipulability rises by 19.6\% \\
\pIIPairDivider{0.15}{pair-en-30-19-3}{pair-en-30-19-4}
\pIICarry{pair-en-30-19-3}{pair-en-30-19-4}{\textbf{RUMI}}{(continued)} & \pIICircled{5} Catch-\allowbreak{}to-\allowbreak{}Teleop: before each trajectory, the handheld device is aligned with the virtual end-\allowbreak{}effector & \pIICircled{5} Starts each demonstration from a comparable initial pose \\
\pIIPairDivider{0.15}{pair-en-30-19-4}{pair-en-30-19-5}
\pIICarry{pair-en-30-19-4}{pair-en-30-19-5}{\textbf{RUMI}}{(continued)} & \pIICircled{6} A 9 g servo operates the mechanical lock. The same hardware supports field collection in mixed reality, simulated teleoperation and real teleoperation. During simulated contact, locking the linkage gives \mbox{the operator resistance} & \pIICircled{6} Provides selective force feedback and unifies real, simulated, and teleoperated sources in one data structure \\
\pIIPairDivider{0.15}{pair-en-30-19-5}{pair-en-30-19-6}
\pIICarry{pair-en-30-19-5}{pair-en-30-19-6}{\textbf{RUMI}}{(continued)} & \pIICircled{7} Poses stored in the AR-\allowbreak{}registered robot base frame, with IK joint-angle sequences exportable & \pIICircled{7} Exports training targets in Cartesian coordinates or in joint space \\
\pIIrowrule
\textbf{AIRoA-0 (A-0)}\par 2026.11 \cite{r243}\label{pair-en-30-20-0} & \pIICircled{1} The YUBI finger-\allowbreak{}driven compliant gripper: the thumb drives one side and the index and middle fingers the other. Approximately 319 g, 3D-printed parts under US\$200. Fingertip tactile feedback is kept, and operators \mbox{are guided toward top-down grasps} & \pIICircled{1} Conventional pistol-grip UMI devices weigh 780-900 g or more. A large mechanical offset at the fingertip increases the risk of colliding with the table when the motion is transferred to the robot \\
\pIIPairDivider{0.15}{pair-en-30-20-0}{pair-en-30-20-1}
\pIICarry{pair-en-30-20-0}{pair-en-30-20-1}{\textbf{AIRoA-0 (A-0)}}{(continued)} & \pIICircled{2} Three tracking streams: wrist fisheye camera at 100 Hz, magnetic encoder at 100 Hz, and Quest 3S \mbox{controllers at 80 Hz} & \pIICircled{2} Uses VR tracking instead of accumulating pose error through visual SLAM \\
\pIIPairDivider{0.15}{pair-en-30-20-1}{pair-en-30-20-2}
\pIICarry{pair-en-30-20-1}{pair-en-30-20-2}{\textbf{AIRoA-0 (A-0)}}{(continued)} & \pIICircled{3} At the fixed station the headset sits on a gantry, a top-mounted D435 is used only for QC, and a foot pedal marks subtask boundaries. In mobile use, the operator wears the headset on the chest and marks \mbox{boundaries by double-clicking the gripper} & \pIICircled{3} Avoids operator neck fatigue, supports 24/7 collection, and covers home scenes \mbox{requiring whole-body movement} \\
\pIIPairDivider{0.15}{pair-en-30-20-2}{pair-en-30-20-3}
\pIICarry{pair-en-30-20-2}{pair-en-30-20-3}{\textbf{AIRoA-0 (A-0)}}{(continued)} & \pIICircled{4} 22 stations and 179 operators collect in parallel, recording rosbag2 on a shared ROS 2 clock, uploading to S3, and monitoring on a live web dashboard & \pIICircled{4} Enables ten-\allowbreak{}thousand-\allowbreak{}hour parallel collection and catches device failures promptly \\
\pIIPairDivider{0.15}{pair-en-30-20-3}{pair-en-30-20-4}
\pIICarry{pair-en-30-20-3}{pair-en-30-20-4}{\textbf{AIRoA-0 (A-0)}}{(continued)} & \pIICircled{5} A ChArUco board fixed on the table unifies world coordinates across stations & \pIICircled{5} Aligns trajectories from different batches and tables to a unified spatial reference \\
\pIIPairDivider{0.15}{pair-en-30-20-4}{pair-en-30-20-5}
\pIICarry{pair-en-30-20-4}{pair-en-30-20-5}{\textbf{AIRoA-0 (A-0)}}{(continued)} & \pIICircled{6} Four cascaded filters written in Rust: duration filtering, signal-\allowbreak{}freeze detection, kinematic plausibility, and VR tracking quality/\allowbreak{}occlusion removal & \pIICircled{6} Removes false triggers, hardware freezes, velocity jumps, and tracking drift \mbox{from infrared occlusion} \\
\pIIPairDivider{0.15}{pair-en-30-20-5}{pair-en-30-20-6}
\pIICarry{pair-en-30-20-5}{pair-en-30-20-6}{\textbf{AIRoA-0 (A-0)}}{(continued)} & \pIICircled{7} Anchored relative actions: 20-dim action chunks relative to the current TCP and an 11-dim state of the relative pose between hands and both openings & \pIICircled{7} Removes dependence on specific arm kinematics, transferable to Franka, TX-G2, OpenArm, UR, and other platforms \\
\pIIPairDivider{0.15}{pair-en-30-20-6}{pair-en-30-20-7}
\pIICarry{pair-en-30-20-6}{pair-en-30-20-7}{\textbf{AIRoA-0 (A-0)}}{(continued)} & \pIICircled{8} Two levels of language instructions: task level + subtask level with about 5.5 s per segment & \pIICircled{8} Lets a policy distinguish the current stage of a longer task \\
\pIIendguard
\end{longtable}\endgroup

\pIIsummary{\textbf{Summary.} Handheld grippers allow demonstrations in homes, farms and workplaces without moving a robot arm to each site. Pose estimates can come from visual SLAM, LiDAR-inertial tracking, VR trackers or synchronized cameras. Relative actions are meaningful only if the deployment frame is known. An inverse-kinematics check tests reachability, while replay tests the recorded motion under particular assumptions. Neither recovers joint feedback from a robot that was absent during collection. Counts have grown from hundreds of demonstrations per task to tens of thousands of recorded hours within two years, but the two units describe different quantities.}

\FloatBarrier
\subsection{Navigation and High-Level Task Planning Data}\label{sec:3.6}

\FloatBarrier
\subsubsection{Observation-instruction-decision: form and roles in training}\label{sec:3.6.1}

Navigation records link an observation, an instruction and a decision sequence. An observation may come from an indoor scan in Matterport3D, HM3D or Gibson, from an interactive AI2-THOR or ProcTHOR scene, from a Lower Manhattan street panorama, or from first-\allowbreak{}person video in EPIC-\allowbreak{}KITCHENS-\allowbreak{}100 and Ego4D. R2R~\cite{r255} and RxR~\cite{r256} give route instructions. FAO~\cite{r257}, HM3D-\allowbreak{}Auto\allowbreak{}VLN~\cite{r258} and NavRAG~\cite{r259} instead describe a goal or need. Octo\allowbreak{}Nav-\allowbreak{}Bench~\cite{r260} can combine text, reference images and 3D coordinates. Targets range from graph hops and continuous control to symbolic actions or reasoning traces. Examples include NavCoT~\cite{r261}, OctoNav's TBA-CoT~\cite{r260} and causal explanations in Causal-\allowbreak{}Plan-\allowbreak{}1M~\cite{r262}. These targets concern where to go and in what order, not \mbox{the force at contact}.

R2R provides about 22,000 crowdsourced instructions. ScaleVLN~\cite{r263} reports about 4.94 million instruction-trajectory pairs and NavRAG more than 10 million trajectories. The latter counts are not counts of new human instructions. The increase draws on larger 3D scene collections and on speaker models or LLMs that generate descriptions. VLN-CE~\cite{r264} moves from discrete viewpoints to continuous navigation. The VLN-PE subset of InternData-N1~\cite{r265} introduces robot dynamics in simulation. Known topology, obstacle avoidance and localization are separate assumptions, not properties that disappear together.

RxR varies the instruction language, and Octo\allowbreak{}Nav-\allowbreak{}Bench varies the input modality. Holding out entire buildings tests unfamiliar layouts, not just unfamiliar instructions. PREVALENT~\cite{r266} constructs about 6.58 million image-text-action triples for masked language modeling and next-action prediction. ALFWorld~\cite{r267} supplies symbolic expert actions, TaPA~\cite{r268} constrains actions to the scene, and Causal-\allowbreak{}Plan-\allowbreak{}1M asks about preconditions and effects. These records support different decisions, including exploration, recovery from a wrong turn and subtask planning. Uni-NaVid~\cite{r269} also mixes in open-world video QA to retain general semantic understanding during navigation training.

\FloatBarrier
\subsubsection{Three evolution chains centered on R2R}\label{sec:3.6.2}

Table 31 summarizes the 16 datasets of this section by release date.

\begingroup\surveyTableType
\setlength{\tabcolsep}{3.4pt}\setlength{\pIIAvailable}{\dimexpr\linewidth-6\tabcolsep\relax}
\setlength{\emergencystretch}{2em}\renewcommand{\arraystretch}{1.10}
\begin{longtable}{@{}>{\RaggedRight\arraybackslash}p{0.2\pIIAvailable}>{\RaggedRight\arraybackslash}p{0.3\pIIAvailable}>{\RaggedRight\arraybackslash}p{0.25\pIIAvailable}>{\RaggedRight\arraybackslash}p{0.25\pIIAvailable}@{}}
\pIIcaption{4}{Table 31.}{Navigation and task planning: sources and scale}\\[3pt]
\toprule\rowcolor{surveytablehead}
{\bfseries \textbf{Dataset / date}} & {\bfseries \textbf{Environment / data source}} & {\bfseries \textbf{Main scale}} & {\bfseries \textbf{Language \& label source}} \\
\midrule\endfirsthead
\pIIcaption{4}{Table 31.}{Navigation and task planning: sources and scale (continued)}\\[2pt]
\toprule\rowcolor{surveytablehead}
{\bfseries \textbf{Dataset / date}} & {\bfseries \textbf{Environment / data source}} & {\bfseries \textbf{Main scale}} & {\bfseries \textbf{Language \& label source}} \\
\midrule\endhead
\endfoot\bottomrule\endlastfoot
\textbf{R2R}\par 2017.11 \cite{r255} & A discrete navigation \mbox{graph in 90 Matterport3D buildings} & 7,189 routes paired with \mbox{21,567 written instructions} & AMT contributors \\
\pIIrowrule
\textbf{Touchdown}\par 2018.11 \cite{r270} & 29,641 street-view \mbox{panoramas of Lower Manhattan} & 27,575 SDR instances and \mbox{9,326 task samples} & Four-stage AMT crowdsourcing for the treasure hunt \\
\pIIrowrule
\textbf{PREVALENT}\par 2020.04 \cite{r266} & Uses 61 Matterport3D \mbox{scenes for training} & about 1.03M instructions, 6.582M triples & Combines human R2R instructions with descriptions from \mbox{a speaker model} \\
\pIIrowrule
\textbf{VLN-CE}\par 2020.04 \cite{r264} & Continuous navigation using Habitat \mbox{with Matterport3D meshes} & 5,611 traversable trajectories, 10,819 train episodes, \mbox{146,304 EnvDrop episodes} & Reuses R2R instructions \\
\pIIrowrule
\textbf{RxR}\par 2020.10 \cite{r256} & Matterport3D & 126,069 instructions in English, Hindi and Telugu & Guide narration + native transcription + forced alignment \\
\pIIrowrule
\textbf{ALFWorld}\par 2020.10 \cite{r267} & Pairs TextWorld \mbox{with ALFRED on AI2-THOR} & 3,553 training task instances & PDDL-\allowbreak{}generated text games + symbolic expert planner \\
\pIIrowrule
\textbf{FAO (SOON)}\par 2021.03 \cite{r257} & Matterport3D, 90 buildings & Over 30k trajectories and \mbox{3,848 instruction sets} & Human descriptions with five levels of detail \\
\pIIrowrule
\textbf{HM3D-\allowbreak{}Auto\allowbreak{}VLN}\par 2022.08 \cite{r258} & 900 buildings from \mbox{HM3D without labels} & 217,703 triples of objects, instructions and trajectories & 3D pseudo-labels and a \mbox{GPT-2 speaker model} \\
\pIIrowrule
\textbf{ScaleVLN}\par 2023.07 \cite{r263} & Gibson supplies 491 scenes and HM3D supplies 800 & 4,941,710 pairs of a route \mbox{and its instruction} & EnvDrop speaker \\
\pIIrowrule
\textbf{TaPA}\par 2023.07 \cite{r268} & AI2-THOR, 80 training scenes expanded \mbox{to 6,400 configurations} & 15,000 training samples & Constrained GPT-3.5 synthesis \\
\pIIrowrule
\textbf{NavCoT}\par 2024.03 \cite{r261} & Reuses R2R, RxR, \mbox{R4R and REVERIE} & NR & BLIP, ChatGPT and CLIP generate reasoning traces \\
\pIIrowrule
\textbf{Uni-NaVid}\par 2024.12 \cite{r269} & Habitat with 861 HM3D and MP3D scenes + real videos & 5.9M samples: 3.6M for navigation and 2.3M for video \mbox{QA or captioning} & Reuses benchmarks and rewrites the \mbox{text with ChatGPT} \\
\pIIrowrule
\textbf{NavRAG}\par 2025.02 \cite{r259} & 800 HM3D + \mbox{61 MP3D scenes} & More than 10M trajectories with 2,115,019 instructions & Uses RAG and role simulation with a tree \mbox{describing the scene} \\
\pIIrowrule
\textbf{Octo\allowbreak{}Nav-\allowbreak{}Bench}\par 2025.06 \cite{r260} & MP3D, HM3D, Gibson, ProcTHOR & Over 45k instruction-trajectory pairs and over \mbox{10k TBA-CoT examples} & Fills GPT-generated templates, then uses \mbox{Qwen-VL and DeepSeek-R1} \\
\pIIrowrule
\textbf{Intern\allowbreak{}Data-\allowbreak{}N1}\par 2025.07 \cite{r265} & 3,000+ 3D scenes from HM3D, MP3D, Replica \mbox{and other collections} & 830k+ VLN samples, 4,839+ \mbox{km in total} & Text generation and rewriting by vision-language \mbox{or language models} \\
\pIIrowrule
\textbf{Causal-\allowbreak{}Plan-\allowbreak{}1M}\par 2026.06 \cite{r262} & 8 egocentric/\allowbreak{}robot video libraries, 22,201 clips & 1,000,000 QA samples & Four GPT-5.4 extraction stages, GPT-5.4 Pro traces and expert guidelines \\
\pIIendguard
\end{longtable}\endgroup

\begin{figure}[!htbp]
\centering
\includegraphics[width=\linewidth,height=.72\textheight,keepaspectratio]{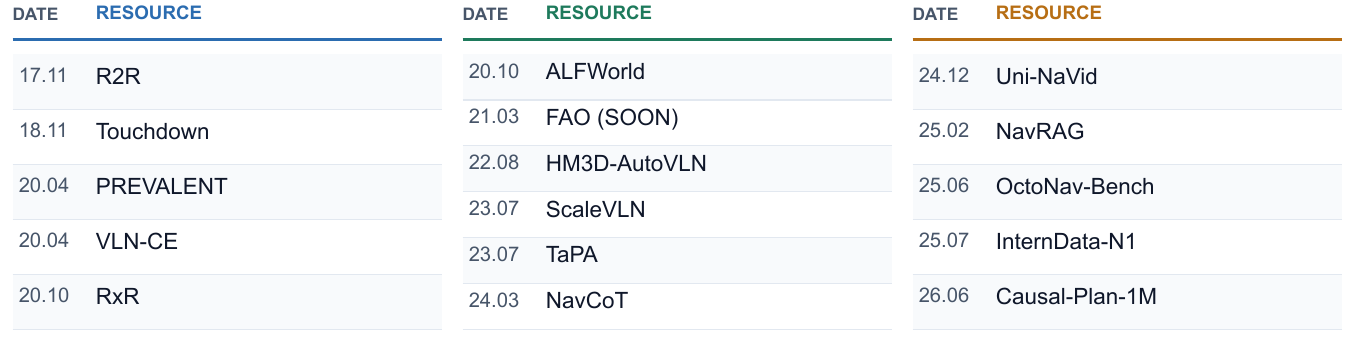}
\caption*{\textbf{Figure 44.}\enspace Navigation and task planning: release chronology.}
\end{figure}

Figure 44 orders the navigation releases by date. Figure 45 distinguishes inherited trajectories and instructions from trained speaker models, route-generation methods and evaluation references. A missing link does not establish that the underlying scene assets are disjoint.

Touchdown, ALFWorld, TaPA, OctoNav-Bench and Causal-Plan-1M remain in Table 31. Shared scenes or a comparison against a previous benchmark are not evidence of trajectory reuse.

\pIILead{(1) A radial structure centered on R2R.} R2R is the most depended-upon dataset in the lineage, inherited in several ways: PREVALENT uses R2R training trajectories and human instructions as seeds and trains a speaker on them to synthesize about 1.02 million pseudo-instructions. VLN-CE re-annotates no language but ports R2R trajectories fully to Habitat continuous environments via node projection, reachability filtering, and shortest-path recomputation. RxR redesigns the collection protocol to address R2R's shortest-path bias, English-only language, and lack of fine-grained alignment, a comparison of collection methods rather than evidence of shared trajectories. ScaleVLN uses an EnvDrop speaker trained on R2R to generate instructions for large-scale trajectories, and NavCoT directly converts expert trajectories and instructions from R2R, RxR, R4R and REVERIE into reasoning samples usable by LLMs.

\begin{figure}[!htb]
\centering
\includegraphics[width=\linewidth,height=.72\textheight,keepaspectratio]{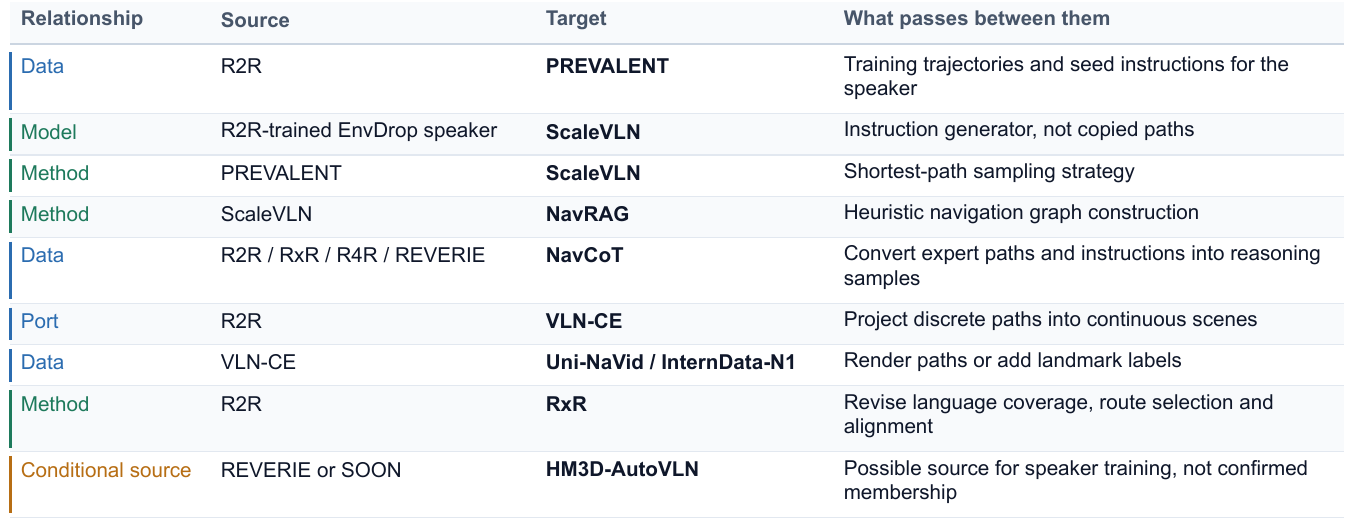}
\caption*{\textbf{Figure 45.}\enspace Navigation and task planning: source and method relationships.}
\end{figure}

\pIILead{(2) Three paths of reuse.} The paths in Figure 45 differ in what the later project takes from the earlier one.
\begin{pIIBranches}
\item \textbf{Synthetic instruction scaling.} R2R \ensuremath{\rightarrow} PREVALENT \ensuremath{\rightarrow} ScaleVLN \ensuremath{\rightarrow} NavRAG. PREVALENT first expanded data with speaker-synthesized instructions. ScaleVLN follows its shortest-path sampling and extends to 1,291 unlabeled scenes. NavRAG follows ScaleVLN's heuristic graph construction while changing instruction generation from ``trajectory \ensuremath{\rightarrow} description'' to ``need \ensuremath{\rightarrow} retrieval \ensuremath{\rightarrow} goal''.
\item \textbf{Continuous environments.} R2R \ensuremath{\rightarrow} VLN-CE \ensuremath{\rightarrow} Uni-NaVid / InternData-N1. VLN-CE provides trajectories and low-level action ground truth in continuous environments. Uni-NaVid renders ground-truth trajectories on its R2R and RxR training sets and performs DAgger correction sampling. InternData-N1 rebuilds a VLN-CE subset with pixel-level landmark labels on existing continuous benchmarks.
\item \textbf{Goal-oriented instructions.} FAO (SOON) \ensuremath{\rightarrow} HM3D-AutoVLN, whose GPT-2 speaker is trained on human-labeled data such as REVERIE or SOON to generate goal-oriented referring instructions. The source gives alternatives rather than claiming both sets were used.
\end{pIIBranches}

\pIILead{(3) Relatively independent datasets.} Touchdown~\cite{r270} uses outdoor street views collected independently of R2R, which serves only as a statistical comparison. ALFWorld uses ALFRED and AI2-THOR. TaPA uses GPT-3.5 in AI2-THOR scenes and compares its method with ALFRED. Octo\allowbreak{}Nav-\allowbreak{}Bench draws on MP3D, HM3D, Gibson and ProcTHOR. Causal-\allowbreak{}Plan-\allowbreak{}1M uses real egocentric and robot video. Common assets alone do not imply shared examples: NavRAG and Uni-NaVid can both use 861 HM3D and MP3D scenes without sharing their routes or instructions.

\FloatBarrier
\subsubsection{Pipeline under the human and automatic language routes}\label{sec:3.6.3}

\begin{figure}[!htbp]
\centering
\includegraphics[width=\linewidth,height=.72\textheight,keepaspectratio]{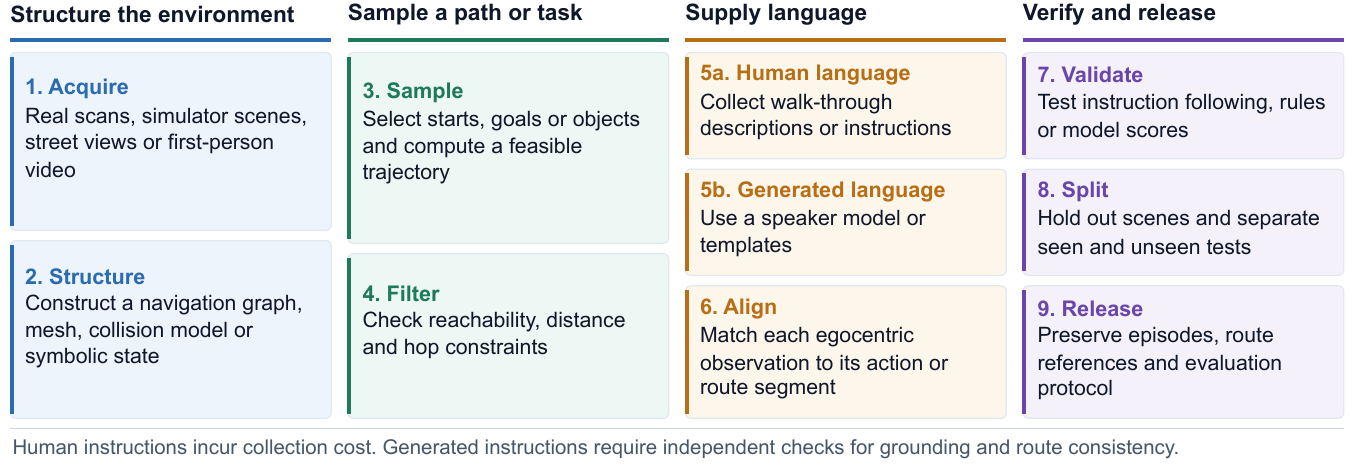}
\caption*{\textbf{Figure 46.}\enspace Navigation and task planning: construction workflow.}
\end{figure}

Figure 46 traces how the 16 navigation and planning resources turn a scene, a route and a description into supervision for a decision.

\pIILead{(1) Environments and assets.} R2R, RxR and FAO use Matterport3D panoramas and graphs. Touchdown uses outdoor street views. ALFWorld and TaPA need an interactive simulator such as AI2-THOR. HM3D-\allowbreak{}Auto\allowbreak{}VLN, ScaleVLN and NavRAG build on larger sets of unlabeled scans from HM3D and Gibson, while Causal-\allowbreak{}Plan-\allowbreak{}1M uses \mbox{real first-person video}.

\pIILead{(2) Environment structure.} The Matterport3D simulator supplies 10,800 panoramic viewpoints across 90 buildings. R2R samples routes on the building-specific navigation graphs. Touchdown instead uses a street graph with 29,641 panorama nodes. Nodes and edges define the available moves in each case. VLN-CE builds a navigation mesh and collision volumes for continuous control. ALFWorld and TaPA serialize scene metadata as PDDL states or object lists for symbolic planning.

\pIILead{(3) Task and trajectory sampling.} Start/\allowbreak{}goal points or target objects are sampled in the structured environment, and reference trajectories are generated by shortest-path algorithms, symbolic planners, or exploration policies. Shortest-path sampling is most common (R2R, PREVALENT, ScaleVLN, NavRAG), while some work uses random walks or expert exploration models for path diversity.

\pIILead{(4) Trajectory filtering.} Constraints on length, hop count, and reachability remove trajectories that are too short, too long, or untraversable. E.g., R2R requires a geodesic distance of at least 5 m and 4-6 edges, and VLN-CE removes trajectories crossing mesh gaps.

\pIILead{(5) Task description acquisition.} Human annotators write instructions after watching a walkthrough or navigating the route. An automatic pipeline instead uses a speaker model trained on human descriptions, or prompts a language or multimodal model. Only the human route directly observes how a person chose to phrase the instruction.

\pIILead{(6) Observation-action alignment.} Egocentric observations (36-view panoramas or monocular RGB-D) are rendered along trajectories, visual features extracted, spatial moves mapped to discrete action labels, and trajectories sliced into step- or segment-level samples as training requires.

\pIILead{(7) Quality control.} In R2R, Touchdown and RxR a second annotator follows the instruction without seeing the intended route. Automatic checks can test whether an object exists or a path is reachable. A failed check can trigger exclusion or relabeling. Model scores flag other candidates but do not replace following the instruction.

\pIILead{(8) Seen and unseen environments.} R2R holds out instructions within training buildings for seen validation. Its unseen validation and test sets instead hold out entire buildings. Only the latter splits test transfer to an environment \mbox{absent from training}.

\pIILead{(9) Packaging and release.} Projects release triples, episodes or LeRobot directories with metadata indices. Platforms such as EvalAI evaluate submissions against hidden test references.

Figure 46 separates route filtering from instruction validation. Step (4) checks the path against distance, hop-count and reachability constraints. Step (5) obtains the instruction from a person or a generator. Step (7) checks whether the instruction describes a route that a follower can recover. Changing the scenes at steps (1) and (2), or the sampled paths at step (3), changes the task distribution even with the same language generator.

\FloatBarrier
\subsubsection{Comparing routes, instructions and planning targets}\label{sec:3.6.4}

\begingroup\surveyTableType
\setlength{\tabcolsep}{3.4pt}\setlength{\pIIAvailable}{\dimexpr\linewidth-4\tabcolsep\relax}
\setlength{\emergencystretch}{2em}\renewcommand{\arraystretch}{1.10}
\begin{longtable}{@{}>{\RaggedRight\arraybackslash}p{0.15\pIIAvailable}>{\RaggedRight\arraybackslash}p{0.5\pIIAvailable}>{\RaggedRight\arraybackslash}p{0.35\pIIAvailable}@{}}
\pIIcaption{3}{Table 32.}{Navigation and task planning: construction choices and trade-offs}\\[3pt]
\toprule\rowcolor{surveytablehead}
{\bfseries \textbf{Dataset / date}} & {\bfseries \textbf{Specific modifications}} & {\bfseries \textbf{Problems addressed}} \\
\midrule\endfirsthead
\pIIcaption{3}{Table 32.}{Navigation and task planning: construction choices and trade-offs (continued)}\\[2pt]
\toprule\rowcolor{surveytablehead}
{\bfseries \textbf{Dataset / date}} & {\bfseries \textbf{Specific modifications}} & {\bfseries \textbf{Problems addressed}} \\
\midrule\endhead
\endfoot\bottomrule\endlastfoot
\textbf{R2R}\par 2017.11 \cite{r255}\label{pair-en-32-1-0} & \pIICircled{1} Matterport3D scans of 90 buildings supply 10,800 panoramic viewpoints. The simulator links adjacent viewpoints only where the path is unobstructed and directly traversable, forming a connected, undirected graph & \pIICircled{1} The buildings were scanned, but the instruction-following task takes place \mbox{in the simulator} \\
\pIIPairDivider{0.15}{pair-en-32-1-0}{pair-en-32-1-1}
\pIICarry{pair-en-32-1-0}{pair-en-32-1-1}{\textbf{R2R}}{(continued)} & \pIICircled{2} Randomly samples start and end points with shortest paths, filtered by geodesic distance \ensuremath{\geq} 5 m and 4-6 edges, yielding 7,189 cross-room trajectories & \pIICircled{2} Path constraints keep tasks challenging across rooms while avoiding overly long paths that distort descriptions \\
\pIIPairDivider{0.15}{pair-en-32-1-1}{pair-en-32-1-2}
\pIICarry{pair-en-32-1-1}{pair-en-32-1-2}{\textbf{R2R}}{(continued)} & \pIICircled{3} An egocentric walkthrough interface with pause, replay, and 360° look-around asks annotators to ``give directions to a first-time visitor'' describing visual landmarks, collecting 3 instructions per trajectory & \pIICircled{3} Annotators use visible first-person landmarks to write alternative route descriptions \\
\pIIPairDivider{0.15}{pair-en-32-1-2}{pair-en-32-1-3}
\pIICarry{pair-en-32-1-2}{pair-en-32-1-3}{\textbf{R2R}}{(continued)} & \pIICircled{4} Human followers succeed on about 86\% of routes. The final navigation error must be less than 3 m & \pIICircled{4} Human followers test whether the instructions can be followed and provide a reference level of performance \\
\pIIPairDivider{0.15}{pair-en-32-1-3}{pair-en-32-1-4}
\pIICarry{pair-en-32-1-3}{pair-en-32-1-4}{\textbf{R2R}}{(continued)} & \pIICircled{5} Seen validation holds out instructions in training buildings. Unseen validation and hidden-label testing \mbox{use held-out buildings} & \pIICircled{5} Scene-\allowbreak{}isolated splits make unseen-\allowbreak{}environment generalization measurable \\
\pIIrowrule
\textbf{Touchdown}\par 2018.11 \cite{r270}\label{pair-en-32-2-0} & \pIICircled{1} Extends environments from indoors to real city streets, building a directed connected graph of 29,641 nodes on StreetLearn, with paths averaging 35.2 panoramas and multiple intersection turns & \pIICircled{1} Tests instructions for long outdoor routes rather than movement through rooms \mbox{in a building} \\
\pIIPairDivider{0.15}{pair-en-32-2-0}{pair-en-32-2-1}
\pIICarry{pair-en-32-2-0}{pair-en-32-2-1}{\textbf{Touchdown}}{(continued)} & \pIICircled{2} A treasure-\allowbreak{}hunt crowdsourcing design: the Leader places a virtual ``Touchdown bear'' in the final view, and instructions contain both navigation and target localization & \pIICircled{2} Pairs long street \mbox{routes with precise target localization} \\
\pIIPairDivider{0.15}{pair-en-32-2-1}{pair-en-32-2-2}
\pIICarry{pair-en-32-2-1}{pair-en-32-2-2}{\textbf{Touchdown}}{(continued)} & \pIICircled{3} Annotators see first-person street \mbox{views but no overhead map} & \pIICircled{3} Annotators use visible landmarks rather than street names because no map is shown. Instructions give egocentric and allocentric relations. The mean number of entities is 10.7, versus 3.7 for R2R \\
\pIIPairDivider{0.15}{pair-en-32-2-2}{pair-en-32-2-3}
\pIICarry{pair-en-32-2-2}{pair-en-32-2-3}{\textbf{Touchdown}}{(continued)} & \pIICircled{4} A ``target propagation across panoramas'' stage re-\allowbreak{}annotates target coordinates in adjacent panoramas and perspective crops, yielding 27,575 spatial description resolution (SDR) instances & \pIICircled{4} Target propagation avoids harsh single-\allowbreak{}point penalties for stopping at an adjacent position from which the target is visible \\
\pIIPairDivider{0.15}{pair-en-32-2-3}{pair-en-32-2-4}
\pIICarry{pair-en-32-2-3}{pair-en-32-2-4}{\textbf{Touchdown}}{(continued)} & \pIICircled{5} Blind Follower validation: 5 clicks, passing if within a 90-pixel radius. Samples failed by two consecutive Followers are discarded, and both parties receive \mbox{bonuses after validation} & \pIICircled{5} Two-person blind tests and bonuses filter ambiguous instructions and motivate careful writing and execution \\
\pIIPairDivider{0.15}{pair-en-32-2-4}{pair-en-32-2-5}
\pIICarry{pair-en-32-2-4}{pair-en-32-2-5}{\textbf{Touchdown}}{(continued)} & \pIICircled{6} Marks the route and target-description parts of an instruction separately and permits the two spans to overlap & \pIICircled{6} Separate instruction segments allow independent training and \mbox{evaluation of VLN and SDR} \\
\pIIPairDivider{0.15}{pair-en-32-2-5}{pair-en-32-2-6}
\pIICarry{pair-en-32-2-5}{pair-en-32-2-6}{\textbf{Touchdown}}{(continued)} & \pIICircled{7} PII detection on panoramas before later release, blurring faces and license plates & \pIICircled{7} Privacy processing allows raw images to \mbox{be released compliantly} \\
\pIIrowrule
\textbf{PREVALENT}\par 2020.04 \cite{r266}\label{pair-en-32-3-0} & \pIICircled{1} Single-step slicing: under an i.i.d. assumption, each length-T trajectory is split into T single-step ``panoramic observation-full instruction-next action'' triples & \pIICircled{1} Single-step samples increase the example count \mbox{and permit parallel Transformer pretraining} \\
\pIIPairDivider{0.15}{pair-en-32-3-0}{pair-en-32-3-1}
\pIICarry{pair-en-32-3-0}{pair-en-32-3-1}{\textbf{PREVALENT}}{(continued)} & \pIICircled{2} An autoregressive speaker trained on R2R synthesizes about 1.02 million pseudo-\allowbreak{}instructions for 340k+ shortest paths sampled in 61 training scenes, \mbox{replacing human annotation} & \pIICircled{2} R2R has about 14k human training instructions. Synthetic instructions relieve annotation scarcity in early VLN \\
\pIIPairDivider{0.15}{pair-en-32-3-1}{pair-en-32-3-2}
\pIICarry{pair-en-32-3-1}{pair-en-32-3-2}{\textbf{PREVALENT}}{(continued)} & \pIICircled{3} Samples only training scenes, \mbox{excluding validation and test environments} & \pIICircled{3} Isolates unseen buildings to prevent leakage during pretraining \\
\pIIPairDivider{0.15}{pair-en-32-3-2}{pair-en-32-3-3}
\pIICarry{pair-en-32-3-2}{pair-en-32-3-3}{\textbf{PREVALENT}}{(continued)} & \pIICircled{4} At each node, extracts ResNet features with orientation encodings from 36 views: 12 headings at each of 3 elevations. Turns are mapped to discrete actions such as STOP & \pIICircled{4} Pairs panoramic images and heading features in a standard \mbox{format with discrete action targets} \\
\pIIPairDivider{0.15}{pair-en-32-3-3}{pair-en-32-3-4}
\pIICarry{pair-en-32-3-3}{pair-en-32-3-4}{\textbf{PREVALENT}}{(continued)} & \pIICircled{5} Uses masked language modeling with attention and next-action prediction. The two objectives draw on 6.582 million triples, about 98.42\% of which are synthetic & \pIICircled{5} Masked language modeling aligns landmark words with visual features and action prediction builds single-step decision priors, improving unseen success and transfer to CVDN and HANNA \\
\pIIrowrule
\textbf{VLN-CE}\par 2020.04 \cite{r264}\label{pair-en-32-4-0} & \pIICircled{1} No language re-\allowbreak{}annotation: R2R is ported from discrete graphs to Habitat continuous meshes, generating a NavMesh and zero-\allowbreak{}turning-\allowbreak{}radius robot collision \mbox{volume per scene} & \pIICircled{1} Breaks three assumptions of discrete VLN detached from real robots: known topology, perfect short-range avoidance, \mbox{and exact localization} \\
\pIIPairDivider{0.15}{pair-en-32-4-0}{pair-en-32-4-1}
\pIICarry{pair-en-32-4-0}{pair-en-32-4-1}{\textbf{VLN-CE}}{(continued)} & \pIICircled{2} 3D coordinates of discrete nodes are projected and snapped to the NavMesh surface, removing unstandable points above furniture or at mesh holes. About 98.3\% \mbox{of nodes become valid waypoints}\par \pIIInsideMethod{}\pIICircled{3} Continuous reachability checks remove trajectories with invalid nodes or crossing mesh gaps, keeping about 77-78\%, or 5,611 in total & \pIICircled{2}\pIICircled{3} Tests waypoint and path reachability on the navigation mesh so migrated routes are traversable in simulation \\
\pIIPairDivider{0.15}{pair-en-32-4-1}{pair-en-32-4-2}
\pIICarry{pair-en-32-4-1}{pair-en-32-4-2}{\textbf{VLN-CE}}{(continued)} & \pIICircled{4} A geodesic shortest-\allowbreak{}path follower connects adjacent waypoints into low-level expert action sequences of ``forward 0.25 m / turn left 15° / turn right 15° / stop'' with 55.88 \mbox{steps on average}\par \pIIInsideMethod{}\pIICircled{5} Observations become forward monocular RGB-D at 256×256 with a 90° field of view & \pIICircled{4}\pIICircled{5} Low-level actions and forward monocular RGB-D move continuous navigation closer to real robot control \\
\pIIPairDivider{0.15}{pair-en-32-4-2}{pair-en-32-4-3}
\pIICarry{pair-en-32-4-2}{pair-en-32-4-3}{\textbf{VLN-CE}}{(continued)} & \pIICircled{6} The same pipeline converts the R2R-EnvDrop augmentation set into a continuous version with 146,304 episodes & \pIICircled{6} Existing instructions and augmentations supply the continuous benchmark and large training set without new labels \\
\pIIrowrule
\textbf{RxR}\par 2020.10 \cite{r256}\label{pair-en-32-5-0} & \pIICircled{1} Weighted random walks replace shortest-\allowbreak{}path sampling, with paths of 5-24 nodes and 10-30 m, limiting node revisits and balancing sampling across scenes & \pIICircled{1} Removes R2R's shortest-\allowbreak{}path bias, forcing models to understand landmark descriptions rather than take shortcuts \\
\pIIPairDivider{0.15}{pair-en-32-5-0}{pair-en-32-5-1}
\pIICarry{pair-en-32-5-0}{pair-en-32-5-1}{\textbf{RxR}}{(continued)} & \pIICircled{2} ``Act first, speak while walking'': guides navigate along paths in a WebGL interface while narrating directions in their native language, with per-frame position, camera orientation, and audio timestamps recorded at high frequency & \pIICircled{2} Produces longer, richer first-person instructions averaging 78 words rather than detached high-level summaries \\
\pIIPairDivider{0.15}{pair-en-32-5-1}{pair-en-32-5-2}
\pIICarry{pair-en-32-5-1}{pair-en-32-5-2}{\textbf{RxR}}{(continued)} & \pIICircled{3} Native annotators transcribe verbatim, then forced alignment binds each word to millisecond timestamps, building Pose Traces of ``word \ensuremath{\leftrightarrow} audio time \ensuremath{\leftrightarrow} 3D \mbox{position and view''} & \pIICircled{3} Word-to-frame alignments supervise subgoal prediction and spoken navigation \\
\pIIPairDivider{0.15}{pair-en-32-5-2}{pair-en-32-5-3}
\pIICarry{pair-en-32-5-2}{pair-en-32-5-3}{\textbf{RxR}}{(continued)} & \pIICircled{4} About 42,000 instructions each in English, Hindi, and Telugu, recorded natively rather than translated & \pIICircled{4} Overcomes monolinguality and preserves real spatial expressions across \mbox{languages and cultures} \\
\pIIPairDivider{0.15}{pair-en-32-5-3}{pair-en-32-5-4}
\pIICarry{pair-en-32-5-3}{pair-en-32-5-4}{\textbf{RxR}}{(continued)} & \pIICircled{5} Followers navigate from text alone. The pipeline screens deviations with nDTW and SPL, compares speech with text, and checks the guide's field of view to reject recordings where the guide never looked \mbox{at the named landmarks} & \pIICircled{5} Screens out off-path and perfunctory annotations by checking the \mbox{route and its visible landmarks} \\
\pIIrowrule
\textbf{ALFWorld}\par 2020.10 \cite{r267}\label{pair-en-32-6-0} & \pIICircled{1} Selects 6 household task types from ALFRED, removing tasks such as slicing and moving portable containers that break symbolic-\allowbreak{}state rigor, with 3,553 \mbox{training task instances} & \pIICircled{1} The paper reports that text-only interaction trains about seven times faster than rendering the 3D environment \\
\pIIPairDivider{0.15}{pair-en-32-6-0}{pair-en-32-6-1}
\pIICarry{pair-en-32-6-0}{pair-en-32-6-1}{\textbf{ALFWorld}}{(continued)} & \pIICircled{2} PDDL as a bridge: AI2-THOR scene metadata are serialized into symbolic state files with shared domain rules defining preconditions and transitions, synchronizing text and 3D environments 1:1 & \pIICircled{2} Shared predicates let a policy learned in text be tested in the visual simulator, not on \mbox{a physical robot} \\
\pIIPairDivider{0.15}{pair-en-32-6-1}{pair-en-32-6-2}
\pIICarry{pair-en-32-6-1}{pair-en-32-6-2}{\textbf{ALFWorld}}{(continued)} & \pIICircled{3} Globally unique IDs for all entities remove ambiguity among same-class objects & \pIICircled{3} Object IDs distinguish different instances of the same class \\
\pIIPairDivider{0.15}{pair-en-32-6-2}{pair-en-32-6-3}
\pIICarry{pair-en-32-6-2}{pair-en-32-6-3}{\textbf{ALFWorld}}{(continued)} & \pIICircled{4} TextWorld generates high-level action templates and partially observable text. For example, a container's contents appear only after the agent approaches and opens it & \pIICircled{4} The agent cannot read the contents of a container without reaching and opening it \\
\pIIPairDivider{0.15}{pair-en-32-6-3}{pair-en-32-6-4}
\pIICarry{pair-en-32-6-3}{pair-en-32-6-4}{\textbf{ALFWorld}}{(continued)} & \pIICircled{5} A built-in symbolic-\allowbreak{}search expert planner gives optimal high-level actions from any state in real time as an \mbox{online correction oracle} & \pIICircled{5} An expert can supply corrective action labels after deviations, including \mbox{during DAgger training} \\
\pIIPairDivider{0.15}{pair-en-32-6-4}{pair-en-32-6-5}
\pIICarry{pair-en-32-6-4}{pair-en-32-6-5}{\textbf{ALFWorld}}{(continued)} & \pIICircled{6} The companion BUTLER interface: Mask R-CNN converts visual frames into text observations, and A* planning decomposes text instructions into \mbox{low-level motion primitives} & \pIICircled{6} BUTLER connects symbolic instructions to visual observations and low-level motion \mbox{in the simulator} \\
\pIIrowrule
\textbf{FAO (SOON)}\par 2021.03 \cite{r257}\label{pair-en-32-7-0} & \pIICircled{1} Panoramic annotations contain 6,326 boxes for 3,923 objects. The records also identify every viewpoint from which the target is visible & \pIICircled{1} Breaks R2R's fixed-start, step-\allowbreak{}by-\allowbreak{}step route mode, supporting target search \mbox{from any position} \\
\pIIPairDivider{0.15}{pair-en-32-7-0}{pair-en-32-7-1}
\pIICarry{pair-en-32-7-0}{pair-en-32-7-1}{\textbf{FAO (SOON)}}{(continued)} & \pIICircled{2} Box centers are converted into polar angle differences relative to the camera ray in heading and \mbox{elevation as continuous localization labels} & \pIICircled{2} Polar labels avoid object truncation and projection distortion from cutting \mbox{2D planar views} \\
\pIIPairDivider{0.15}{pair-en-32-7-1}{pair-en-32-7-2}
\pIICarry{pair-en-32-7-1}{pair-en-32-7-2}{\textbf{FAO (SOON)}}{(continued)} & \pIICircled{3} Annotators first describe the target and its relations to at least 2 reference objects. They then describe the enclosing region and its neighbors and rewrite the result as an instruction of at most three sentences & \pIICircled{3} Coarse-\allowbreak{}to-\allowbreak{}fine descriptions remove ambiguity among same-class objects while balancing informativeness and naturalness \\
\pIIPairDivider{0.15}{pair-en-32-7-2}{pair-en-32-7-3}
\pIICarry{pair-en-32-7-2}{pair-en-32-7-3}{\textbf{FAO (SOON)}}{(continued)} & \pIICircled{4} With target-\allowbreak{}observable nodes fixed and start points sampled randomly, Dijkstra shortest paths must exceed 18 m. After 5 consecutive failures the threshold is multiplied by 0.8, generating 30k+ long trajectories & \pIICircled{4} Dynamic threshold reduction balances long-\allowbreak{}horizon difficulty with samplability in small and medium houses \\
\pIIPairDivider{0.15}{pair-en-32-7-3}{pair-en-32-7-4}
\pIICarry{pair-en-32-7-3}{pair-en-32-7-4}{\textbf{FAO (SOON)}}{(continued)} & \pIICircled{5} Val Seen Instruction changes the start location but keeps the houses and instructions fixed & \pIICircled{5} The new split tests generalization \mbox{to start-point changes} \\
\pIIrowrule
\textbf{HM3D-\allowbreak{}Auto\allowbreak{}VLN}\par 2022.08 \cite{r258}\label{pair-en-32-8-0} & \pIICircled{1} 900 HM3D buildings without semantic labels. Nodes are sampled automatically on the NavMesh and connected into a navigation graph of 36,562 nodes & \pIICircled{1} Traditional VLN data depend on human labels and fewer than 60 buildings, generalizing poorly. Environments and samples scale up by an order of magnitude \\
\pIIPairDivider{0.15}{pair-en-32-8-0}{pair-en-32-8-1}
\pIICarry{pair-en-32-8-0}{pair-en-32-8-1}{\textbf{HM3D-\allowbreak{}Auto\allowbreak{}VLN}}{(continued)} & \pIICircled{2} 2D\ensuremath{\rightarrow}3D pseudo object labels: Mask2Former panoptic segmentation \ensuremath{\rightarrow} back-\allowbreak{}projection with depth and poses and 0.1 m voxelization \ensuremath{\rightarrow} aggregation of class probabilities across views and clustering into instances, cleaning isolated 2D false detections, yielding about \mbox{172k pseudo-\allowbreak{}labeled objects} & \pIICircled{2} Cross-view 3D fusion compensates for HM3D's missing object labels, raising semantic accuracy from 37.4\% to 58.3\% \\
\pIIPairDivider{0.15}{pair-en-32-8-1}{pair-en-32-8-2}
\pIICarry{pair-en-32-8-1}{pair-en-32-8-2}{\textbf{HM3D-\allowbreak{}Auto\allowbreak{}VLN}}{(continued)} & \pIICircled{3} A GPT-2-based speaker prompted with pseudo classes, room context, and visual features generates \mbox{goal-\allowbreak{}oriented referring instructions} & \pIICircled{3} Prompt-\allowbreak{}based generation with pretrained language models narrows the cross-modal gap between visual scenes \mbox{and natural-\allowbreak{}language instructions} \\
\pIIPairDivider{0.15}{pair-en-32-8-2}{pair-en-32-8-3}
\pIICarry{pair-en-32-8-2}{pair-en-32-8-3}{\textbf{HM3D-\allowbreak{}Auto\allowbreak{}VLN}}{(continued)} & \pIICircled{4} Shortest paths between target-\allowbreak{}visible endpoints and random starts form 217,703 object-instruction-trajectory triples without any human labeling & \pIICircled{4} Generates goal-directed navigation targets at scale without new manual labels \\
\pIIrowrule
\textbf{ScaleVLN}\par 2023.07 \cite{r263}\label{pair-en-32-9-0} & \pIICircled{1} Pools 800 scenes from HM3D and 491 from Gibson for a total of 1,291 scenes & \pIICircled{1} The paper reports about 352× as many instruction-trajectory pairs as R2R and 4.62× as many as augmented PREVALENT. Those ratios describe training scale, \mbox{not transfer accuracy} \\
\pIIPairDivider{0.15}{pair-en-32-9-0}{pair-en-32-9-1}
\pIICarry{pair-en-32-9-0}{pair-en-32-9-1}{\textbf{ScaleVLN}}{(continued)} & \pIICircled{2} Automatic graph building: dense NavMesh sampling \ensuremath{\rightarrow} agglomerative clustering at 1.0 m pushing nodes toward open-space centers \ensuremath{\rightarrow} random edges within 5.0 m with node degree \ensuremath{\leq} 5 \ensuremath{\rightarrow} graph refinement removing wall-\allowbreak{}crossing edges, yielding fully connected, \mbox{fully traversable graphs} & \pIICircled{2} Automatic graph building solves the absence of predefined discrete \mbox{viewpoints in HM3D/Gibson} \\
\pIIPairDivider{0.15}{pair-en-32-9-1}{pair-en-32-9-2}
\pIICarry{pair-en-32-9-1}{pair-en-32-9-2}{\textbf{ScaleVLN}}{(continued)} & \pIICircled{3} Co-Mod GAN trained on MP3D real-photo-rendering pairs repairs rendered images: 512×1024 panoramas are rendered, four overlapping 512×512 views cropped and repaired in tiles, and 36 standard views extracted & \pIICircled{3} Image repair removes holes, tears, and missing textures from mesh reconstruction, reducing the domain gap between rendered and real images \\
\pIIPairDivider{0.15}{pair-en-32-9-2}{pair-en-32-9-3}
\pIICarry{pair-en-32-9-2}{pair-en-32-9-3}{\textbf{ScaleVLN}}{(continued)} & \pIICircled{4} All shortest paths with 3-5 intermediate nodes are sampled. Ablations select the EnvDrop speaker over GPT-2 for instructions, yielding 4,941,710 instruction-trajectory pairs & \pIICircled{4} The lightweight speaker's instruction structure better fits navigation logic with high throughput, matching or beating large models downstream and narrowing the seen-unseen gap to within 1\% \\
\pIIrowrule
\textbf{TaPA}\par 2023.07 \cite{r268}\label{pair-en-32-10-0} & \pIICircled{1} Training data use AI2-THOR ground-\allowbreak{}truth classes to generate deduplicated object lists as scene representations & \pIICircled{1} Ground-\allowbreak{}truth lists shield planning from visual detection errors \\
\pIIPairDivider{0.15}{pair-en-32-10-0}{pair-en-32-10-1}
\pIICarry{pair-en-32-10-0}{pair-en-32-10-1}{\textbf{TaPA}}{(continued)} & \pIICircled{2} Object pools by room type allow random substitution under plausibility constraints, expanding 80 training scenes into 6,400 scene configurations & \pIICircled{2} Room-specific object pools vary the layout while excluding substitutions such as a microwave in a bathroom \\
\pIIPairDivider{0.15}{pair-en-32-10-1}{pair-en-32-10-2}
\pIICarry{pair-en-32-10-1}{pair-en-32-10-2}{\textbf{TaPA}}{(continued)} & \pIICircled{3} Structured prompts cast GPT-3.5 as an indoor service robot generating instructions in various moods (requests, commands, questions), building plans from only 11 \mbox{atomic actions within 15 steps} & \pIICircled{3} LLM synthesis reduces the cost of writing labels for long tasks such as making sandwiches or cleaning bathrooms. The resulting action sequences are longer and more complex than those in ALFRED \\
\pIIPairDivider{0.15}{pair-en-32-10-2}{pair-en-32-10-3}
\pIICarry{pair-en-32-10-2}{pair-en-32-10-3}{\textbf{TaPA}}{(continued)} & \pIICircled{4} Manipulated objects must come from the object list. When items are missing, the model is guided to find substitutes by function or synonymy & \pIICircled{4} Object constraints, substitution reasoning, and Target checks together address LLMs' lack of scene awareness and hallucinated manipulation of nonexistent objects \\
\pIIPairDivider{0.15}{pair-en-32-10-3}{pair-en-32-10-4}
\pIICarry{pair-en-32-10-3}{pair-en-32-10-4}{\textbf{TaPA}}{(continued)} & \pIICircled{5} Each step carries a ``Target'' tag, checked line by line by scripts against the object list to filter hallucinated samples, packaged uniformly as Instruction / Input / Response & \pIICircled{5} Checks each target line for nonexistent objects \mbox{and standardizes the instruction records} \\
\pIIPairDivider{0.15}{pair-en-32-10-4}{pair-en-32-10-5}
\pIICarry{pair-en-32-10-4}{pair-en-32-10-5}{\textbf{TaPA}}{(continued)} & \pIICircled{6} At test time, partitions a 0.75 m grid with K-means and rotates by 120° at the centers. Detic processes about 23.1 images on average to generate object lists in real time & \pIICircled{6} The test-time perception pipeline achieves high scene coverage at low image cost, matching real robot deployment \\
\pIIrowrule
\textbf{NavCoT}\par 2024.03 \cite{r261}\label{pair-en-32-11-0} & \pIICircled{1} Collects no new scenes but converts expert trajectories of R2R, RxR in its English subset, R4R, and REVERIE into samples for text-only LLMs & \pIICircled{1} Text-only LLMs cannot process \mbox{visual observations directly} \\
\pIIPairDivider{0.15}{pair-en-32-11-0}{pair-en-32-11-1}
\pIICarry{pair-en-32-11-0}{pair-en-32-11-1}{\textbf{NavCoT}}{(continued)} & \pIICircled{2} Vision to text: BLIP captions candidate viewpoint images, heading/\allowbreak{}elevation angles are mapped to 6 direction words, candidates get letter options, and only the \mbox{previous step's history is kept} & \pIICircled{2} Omitting exact angles and all but the previous step limits \mbox{decision noise and context length} \\
\pIIPairDivider{0.15}{pair-en-32-11-1}{pair-en-32-11-2}
\pIICarry{pair-en-32-11-1}{pair-en-32-11-2}{\textbf{NavCoT}}{(continued)} & \pIICircled{3} Each decision is split into ``future imagination \ensuremath{\rightarrow} visual information filtering \ensuremath{\rightarrow} action prediction'' with automatically collected ground truth: ChatGPT extracts landmarks from instructions, CLIP computes similarity between the true next observation and each landmark and takes the maximum as imagination ground truth using only landmarks mentioned in the instruction, and filtering and action ground truth come from the expert action & \pIICircled{3} Automatic CoT construction avoids the cost of hand-\allowbreak{}writing reasoning per frame \\
\pIIPairDivider{0.15}{pair-en-32-11-2}{pair-en-32-11-3}
\pIICarry{pair-en-32-11-2}{pair-en-32-11-3}{\textbf{NavCoT}}{(continued)} & \pIICircled{4} Two sample forms: single-task samples supervising each of the three subtasks separately, and samples chaining the full three-step chain of thought & \pIICircled{4} Fixed templates and a landmark vocabulary constrain the form of reasoning in zero-shot LLM navigation. In manual checks, about 73\% of CLIP matches were correct \\
\pIIrowrule
\textbf{Uni-NaVid}\par 2024.12 \cite{r269}\label{pair-en-32-13-0} & \pIICircled{1} A unified data protocol for VLN, ObjectNav, EQA, and person following: input is the monocular RGB history video up to now plus the instruction, output is the next \mbox{4 discrete actions} & \pIICircled{1} Heterogeneous inputs and outputs across navigation tasks prevent unified modeling \\
\pIIPairDivider{0.15}{pair-en-32-13-0}{pair-en-32-13-1}
\pIICarry{pair-en-32-13-0}{pair-en-32-13-1}{\textbf{Uni-NaVid}}{(continued)} & \pIICircled{2} Agent height varies between 0.88 and 1.25 m and radius between 0.1 and 0.6 m during collection & \pIICircled{2} Varying the embodiment reduces reliance on \mbox{viewpoints from one hardware configuration} \\
\pIIPairDivider{0.15}{pair-en-32-13-1}{pair-en-32-13-2}
\pIICarry{pair-en-32-13-1}{pair-en-32-13-2}{\textbf{Uni-NaVid}}{(continued)} & \pIICircled{3} VLN data include ground-\allowbreak{}truth trajectory rendering plus policy rollouts with DAgger correction sampling by a Fast Marching Method planner (1.69M), and 70k low-level instruction samples such as ``go forward 4 steps \mbox{then turn right 3 steps''} & \pIICircled{3} DAgger rollouts supply off-route recovery examples. The low-level subset trains responses to basic motion commands \\
\pIIPairDivider{0.15}{pair-en-32-13-2}{pair-en-32-13-3}
\pIICarry{pair-en-32-13-2}{pair-en-32-13-3}{\textbf{Uni-NaVid}}{(continued)} & \pIICircled{4} ObjectNav uses the L3MVN exploration model rather than shortest paths, keeping only successful trajectories & \pIICircled{4} Shortest-path training encourages direct movement rather than exploration. The reported shortest-\allowbreak{}path condition \mbox{achieves 30.1\% success} \\
\pIIPairDivider{0.15}{pair-en-32-13-3}{pair-en-32-13-4}
\pIICarry{pair-en-32-13-3}{pair-en-32-13-4}{\textbf{Uni-NaVid}}{(continued)} & \pIICircled{5} EQA is split into navigation samples with questions as instructions and QA samples & \pIICircled{5} A question can be used as a navigation instruction or paired with an answer, separating exploration from answer generation \\
\pIIPairDivider{0.15}{pair-en-32-13-4}{pair-en-32-13-5}
\pIICarry{pair-en-32-13-4}{pair-en-32-13-5}{\textbf{Uni-NaVid}}{(continued)} & \pIICircled{6} Uses Habitat 3.0 with HM3D for language-\allowbreak{}guided person following. Scenes include 8 avatar appearances and 2-6 pedestrians, including distractors, with \mbox{dynamic obstacle avoidance} & \pIICircled{6} Adds language describing a target person's \mbox{appearance in crowded following scenes} \\
\pIIPairDivider{0.15}{pair-en-32-13-5}{pair-en-32-13-6}
\pIICarry{pair-en-32-13-5}{pair-en-32-13-6}{\textbf{Uni-NaVid}}{(continued)} & \pIICircled{7} ChatGPT rewrites original instructions & \pIICircled{7} Rewrites vary instruction phrasing so the model does not rely on fixed templates. Reported success rises by 2.31\% on VLN and 3.7\% on ObjectNav \\
\pIIPairDivider{0.15}{pair-en-32-13-6}{pair-en-32-13-7}
\pIICarry{pair-en-32-13-6}{pair-en-32-13-7}{\textbf{Uni-NaVid}}{(continued)} & \pIICircled{8} 2.3M real video QA and captioning samples at 1 FPS are mixed in, distinguished by whether a <NAV> \mbox{token is added} & \pIICircled{8} Real video prevents catastrophic forgetting, retains open-\allowbreak{}vocabulary understanding, and improves real-world generalization \\
\pIIrowrule
\textbf{NavRAG}\par 2025.02 \cite{r259}\label{pair-en-32-12-0} & \pIICircled{1} Follows ScaleVLN's heuristic graph building, covering 800 HM3D + 61 MP3D scenes & \pIICircled{1} Builds navigable graphs across 861 large-scale indoor scans \\
\pIIPairDivider{0.15}{pair-en-32-12-0}{pair-en-32-12-1}
\pIICarry{pair-en-32-12-0}{pair-en-32-12-1}{\textbf{NavRAG}}{(continued)} & \pIICircled{2} A five-level scene description tree built bottom-up: GPT-4o-mini parses 6 views per viewpoint into instance- and view-level descriptions, summarized level by level into viewpoint-, region-, and scene-level descriptions & \pIICircled{2} Replaces local path-to-text translation with global multi-level scene context \\
\pIIPairDivider{0.15}{pair-en-32-12-1}{pair-en-32-12-2}
\pIICarry{pair-en-32-12-1}{pair-en-32-12-2}{\textbf{NavRAG}}{(continued)} & \pIICircled{3} Joint semantic-topological region partitioning: starting from the most connected viewpoint and expanding greedily by topological adjacency, an LLM judges whether candidates belong to the same region \mbox{semantically and functionally} & \pIICircled{3} Joint partitioning avoids merging two rooms that are close but separated by a wall, as purely spatial clustering would \\
\pIIPairDivider{0.15}{pair-en-32-12-2}{pair-en-32-12-3}
\pIICarry{pair-en-32-12-2}{pair-en-32-12-3}{\textbf{NavRAG}}{(continued)} & \pIICircled{4} 20 user personas simulate a day of activities with scene overviews, generating 50 coarse need-\allowbreak{}oriented \mbox{instructions each time} & \pIICircled{4} Role-play elicits requests that resemble how people describe destinations or needs \\
\pIIPairDivider{0.15}{pair-en-32-12-3}{pair-en-32-12-4}
\pIICarry{pair-en-32-12-3}{pair-en-32-12-4}{\textbf{NavRAG}}{(continued)} & \pIICircled{5} Top-down hierarchical retrieval locates targets along region \ensuremath{\rightarrow} viewpoint \ensuremath{\rightarrow} view \ensuremath{\rightarrow} instance, injecting multi-\allowbreak{}granular environment details into prompts to rewrite coarse instructions into refined ones & \pIICircled{5} Hierarchical retrieval supplies precise target references for coarse needs, making instructions unambiguous with 29.11 \mbox{words on average} \\
\pIIPairDivider{0.15}{pair-en-32-12-4}{pair-en-32-12-5}
\pIICarry{pair-en-32-12-4}{pair-en-32-12-5}{\textbf{NavRAG}}{(continued)} & \pIICircled{6} Each instruction samples 5 random starts for shortest paths, yielding 2.11M+ instructions and 10M+ trajectories & \pIICircled{6} Large-scale training achieves strong unseen REVERIE performance without \mbox{object bounding-\allowbreak{}box features} \\
\pIIrowrule
\textbf{Octo\allowbreak{}Nav-\allowbreak{}Bench}\par 2025.06 \cite{r260}\label{pair-en-32-14-0} & \pIICircled{1} Combines MP3D, HM3D, Gibson and ProcTHOR in continuous environments, with more than 400 training scenes and over 40 unseen test scenes & \pIICircled{1} Combines indoor scenes from several sources for \mbox{continuous navigation and online training} \\
\pIIPairDivider{0.15}{pair-en-32-14-0}{pair-en-32-14-1}
\pIICarry{pair-en-32-14-0}{pair-en-32-14-1}{\textbf{Octo\allowbreak{}Nav-\allowbreak{}Bench}}{(continued)} & \pIICircled{2} Samples navigation capabilities in the desired proportions, including ObjNav, PointNav, ImgNav, Ins-ImgNav and VLN. GPT then writes instruction templates with placeholders for the selected capabilities & \pIICircled{2} Allows text, images and coordinates to be combined within an instruction instead of separating ObjNav, ImgNav \mbox{and VLN by goal modality} \\
\pIIPairDivider{0.15}{pair-en-32-14-1}{pair-en-32-14-2}
\pIICarry{pair-en-32-14-1}{pair-en-32-14-2}{\textbf{Octo\allowbreak{}Nav-\allowbreak{}Bench}}{(continued)} & \pIICircled{3} Multi-stage subgoal expert trajectories are sampled, and keyframe images, 3D coordinates, and object classes extracted along them fill the placeholders, \mbox{instantiating multimodal instructions} & \pIICircled{3} Fills each multimodal instruction's placeholders from the associated trajectory \\
\pIIPairDivider{0.15}{pair-en-32-14-2}{pair-en-32-14-3}
\pIICarry{pair-en-32-14-2}{pair-en-32-14-3}{\textbf{Octo\allowbreak{}Nav-\allowbreak{}Bench}}{(continued)} & \pIICircled{4} LLMs expand instructions with semantic equivalents, combined with rule filtering on reachability and modality alignment and manual spot checks & \pIICircled{4} Expansion improves generalization to free-form expressions, and QC removes contradictory or unexecutable samples \\
\pIIPairDivider{0.15}{pair-en-32-14-3}{pair-en-32-14-4}
\pIICarry{pair-en-32-14-3}{pair-en-32-14-4}{\textbf{Octo\allowbreak{}Nav-\allowbreak{}Bench}}{(continued)} & \pIICircled{5} TBA-CoT data: Qwen-VL structurally describes current observations, history frames, and reference images and summarizes past paths, then DeepSeek-R1 back-infers step-\allowbreak{}by-\allowbreak{}step spatial reasoning from expert actions, packaged as <Think>…</Think><Action>…</Action> & \pIICircled{5} TBA-CoT addresses VLA models mapping images directly to actions without \mbox{explicit spatial reasoning} \\
\pIIrowrule
\textbf{Intern\allowbreak{}Data-\allowbreak{}N1}\par 2025.07 \cite{r265}\label{pair-en-32-15-0} & \pIICircled{1} Three subsets by capability need, each with its own pipeline: VLN-N1 for locomotion execution and avoidance, VLN-CE for long-range spatial reasoning, \mbox{and VLN-PE for physical realism} & \pIICircled{1} Provides matching supervision for the different data needs of high-level spatial reasoning and low-level avoidance control \\
\pIIPairDivider{0.15}{pair-en-32-15-0}{pair-en-32-15-1}
\pIICarry{pair-en-32-15-0}{pair-en-32-15-1}{\textbf{Intern\allowbreak{}Data-\allowbreak{}N1}}{(continued)} & \pIICircled{2} \textbf{VLN-N1}: collision-\allowbreak{}free planning and waypoint smoothing on ESDF safety-\allowbreak{}distance fields, RGB and depth rendered by BlenderProc with randomized camera views and lighting, and instructions generated and rewritten multi-\allowbreak{}dimensionally by models such as LLaVA-\allowbreak{}One\allowbreak{}Vision \mbox{and Qwen3-72B from videos} & \pIICircled{2} Domain-\allowbreak{}randomized rendering and diverse scenes improve adaptation to complex real scenes, supporting \mbox{zero-shot real-robot generalization} \\
\pIIPairDivider{0.15}{pair-en-32-15-1}{pair-en-32-15-2}
\pIICarry{pair-en-32-15-1}{pair-en-32-15-2}{\textbf{Intern\allowbreak{}Data-\allowbreak{}N1}}{(continued)} & \pIICircled{3} \textbf{VLN-CE}: routes rerun and smoothed with Shortest\allowbreak{}Path\allowbreak{}Follower, segmented by visibility, and 3D coordinates of distant landmarks projected onto images as \mbox{pixel-level target labels} & \pIICircled{3} Pixel-level landmark labels indicate where the named landmark appears \\
\pIIPairDivider{0.15}{pair-en-32-15-2}{pair-en-32-15-3}
\pIICarry{pair-en-32-15-2}{pair-en-32-15-3}{\textbf{Intern\allowbreak{}Data-\allowbreak{}N1}}{(continued)} & \pIICircled{4} \textbf{VLN-PE}: data collected in the in-house physics simulator Intern\allowbreak{}Utopia with quadruped, humanoid, and wheeled robots and their controllers, actively excluding \mbox{high-risk terrain such as stairs} & \pIICircled{4} Robot dynamics and cross-embodiment data relax simulator assumptions. Transfer still needs a test on the physical robot \\
\pIIPairDivider{0.15}{pair-en-32-15-3}{pair-en-32-15-4}
\pIICarry{pair-en-32-15-3}{pair-en-32-15-4}{\textbf{Intern\allowbreak{}Data-\allowbreak{}N1}}{(continued)} & \pIICircled{5} A filtering funnel of LLM evaluation plus rules removes samples with too few references or vague instructions, all packaged uniformly in LeRobot v2.1 & \pIICircled{5} A unified format lowers the barrier to joint training and community reuse \\
\pIIrowrule
\textbf{Causal-\allowbreak{}Plan-\allowbreak{}1M}\par 2026.06 \cite{r262}\label{pair-en-32-16-0} & \pIICircled{1} Data sources switch from simulation to 8 egocentric/\allowbreak{}robot video libraries. Brightness detection and optical-\allowbreak{}flow analysis remove exposure anomalies and violent shaking, keeping 22,201 clips totaling over 770 hours & \pIICircled{1} Real video gives planning data real physical state changes rather than symbolic \mbox{or templated environments} \\
\pIIPairDivider{0.15}{pair-en-32-16-0}{pair-en-32-16-1}
\pIICarry{pair-en-32-16-0}{pair-en-32-16-1}{\textbf{Causal-\allowbreak{}Plan-\allowbreak{}1M}}{(continued)} & \pIICircled{2} GPT-5.4 first extracts the goal, substeps, preconditions, effects and dependencies. SAM3 masks and YOLO-Hand check the timing of hand-object interactions, with about 60\% passing. For each step the model records agent and patient, affordances before and after the action, 2 keyframes, counterfactual questions, failure causes and recovery strategies. It then decomposes the step \mbox{into atomic actions} & \pIICircled{2} Visual checks tie the extracted hierarchical causal labels to the evidence and add examples of \mbox{counterfactuals and recovery from failure} \\
\pIIPairDivider{0.15}{pair-en-32-16-1}{pair-en-32-16-2}
\pIICarry{pair-en-32-16-1}{pair-en-32-16-2}{\textbf{Causal-\allowbreak{}Plan-\allowbreak{}1M}}{(continued)} & \pIICircled{3} 20 task families along executability, action effects, long-\allowbreak{}horizon composition, and robustness, matched with single keyframes, single-step clips, or paired/\allowbreak{}prefix \mbox{videos as needed} & \pIICircled{3} Controls the visible frames for each task family, testing four aspects of physical causal \mbox{reasoning without revealing later steps} \\
\pIIPairDivider{0.15}{pair-en-32-16-2}{pair-en-32-16-3}
\pIICarry{pair-en-32-16-2}{pair-en-32-16-3}{\textbf{Causal-\allowbreak{}Plan-\allowbreak{}1M}}{(continued)} & \pIICircled{4} Template-\allowbreak{}extracted fields are rewritten into natural QA for about 2 million candidates, and reasoning guidelines from 10 experts guide GPT-5.4 Pro to generate step-\allowbreak{}by-\allowbreak{}step causal reasoning traces averaging 466.2-550.6 tokens & \pIICircled{4} Dense step-by-step reasoning traces provide far more causal supervision than final answers alone \\
\pIIPairDivider{0.15}{pair-en-32-16-3}{pair-en-32-16-4}
\pIICarry{pair-en-32-16-3}{pair-en-32-16-4}{\textbf{Causal-\allowbreak{}Plan-\allowbreak{}1M}}{(continued)} & \pIICircled{5} Qwen3.\allowbreak{}5-\allowbreak{}397B-\allowbreak{}A17B scores samples. After removing all derivatives related to evaluation sets at the source-\allowbreak{}video level, the top 1 million by quality are kept and split as a curriculum into single-step local interactions at 31.4\% and multi-step long-\allowbreak{}horizon trajectories at 68.6\% & \pIICircled{5} Source-\allowbreak{}video-\allowbreak{}level isolation eliminates train-test leakage, and curriculum splits support progressive learning from local causal priors to long-\allowbreak{}horizon planning \\
\pIIendguard
\end{longtable}\endgroup

\textbf{Summary of the table.} Work in \textbf{2017-2021} varied what a person had to describe: an outdoor treasure hunt, a multilingual route, a sequence of goals or navigation in continuous space. In \textbf{2022-2023}, automatic graph building, 3D pseudo-labels, rendering repair and constrained object substitution made unlabeled scenes usable. Work \textbf{after 2024} includes instructions phrased as needs, retrieval over scene descriptions and explicit reasoning traces. Other releases vary the embodiment, retain corrective trajectories or mix real video with simulated interaction. These changes affect different parts of the record and need not occur together.

\pIIsummary{\textbf{Summary.} Navigation supervision relates an observation and an instruction to a decision or sequence of decisions. R2R derivatives change the route distribution, synthesize new instructions or transfer discrete routes into continuous environments. A goal description does not identify the path taken, and an explanation is not an action executed by a robot. Holding out whole buildings tests transfer to unseen layouts. Evaluating a policy on hardware requires evidence beyond success in a scan or simulator.}

\FloatBarrier
\subsection*{Chapter Summary}\phantomsection\addcontentsline{toc}{subsection}{Chapter Summary}

The six embodied categories are best compared by asking who produced the action and what response was observed. Teleoperation records a physical robot. Simulation supplies state and outcomes under a dynamics model. Egocentric video and handheld tools record human motion that still needs to be mapped to the target robot. Aggregation can reconcile units and coordinate frames without making those records independent. Navigation adds instructions and high-level decisions. A file in LeRobot or RLDS format tells the reader how to load an episode, not whether its action was demonstrated, inferred or executed successfully. Retaining failure labels, contact measurements and the type of replay or hardware check makes that distinction explicit.

\FloatBarrier
\section{Conclusion and Outlook}\label{sec:4}

\FloatBarrier
\subsection{Cross-Category Patterns}\label{sec:4.1}

Yin et al.~\cite{r1} distinguished corpus size from the evidence available to an individual prediction. Table 33 applies that distinction to three different records: an utterance, a synchronized audio-visual segment and an action paired with the observation available when the robot acted.

\pIILead{What a label resolves.} TIMIT included phone boundaries before the release of clip-level descriptions in AudioCaps and Clotho in 2019. Finer labels are not a universal historical stage. A timestamp can separate two events in the same clip, just as a 6D pose can distinguish two grasps that share a task label. Both are useful only to the extent that the annotation is aligned to the evidence.

\pIILead{What the source can supply.} A studio, an anechoic chamber and a teleoperation rig each allow different controls. Web videos and audiobooks cover settings that are costly to reproduce, but their captions need not describe what is audible. Mixing and simulation provide targets by construction. Some releases combine these routes: human demonstrations seed synthetic trajectories, and manually checked test items calibrate evaluation on weak training labels.

\pIILead{What a quality score establishes.} ASR rescoring, DNSMOS, synchronization scores and inverse-kinematics checks test different properties. A release that retains the score, rejection reason, frame-validity mask or failure label lets downstream users change the filter. HiFiTTS-2, AVSET-10M, HiFi-UMI-2K and EmiliaDuplex illustrate different forms of such metadata.

\pIILead{What is reused.} LibriVox and LibriSpeech recur in speech datasets. AudioSet, VGGSound and the VoxCeleb and LRS series recur in audio-visual work. R2R, Open X-Embodiment, MimicGen and UMI recur in embodied data. Reusing a recording can carry evaluation overlap and licensing conditions into a new release. Reusing a collection tool need not transfer any recordings.

\pIILead{What must be held out.} The split unit may be a speaker, session, program, video, room, building, object or subject. Sharing a release format such as Kaldi, ESPnet, WebDataset, RLDS, LeRobot or MCAP does not itself enforce that split. A metadata-and-scripts release still needs stable source identifiers when the underlying media cannot be redistributed.

\begingroup\surveyTableType
\setlength{\tabcolsep}{3.4pt}\setlength{\pIIAvailable}{\dimexpr\linewidth-6\tabcolsep\relax}
\setlength{\emergencystretch}{2em}\renewcommand{\arraystretch}{1.10}
\begin{longtable}{@{}>{\RaggedRight\arraybackslash}p{0.15994\pIIAvailable}>{\RaggedRight\arraybackslash}p{0.28002\pIIAvailable}>{\RaggedRight\arraybackslash}p{0.28002\pIIAvailable}>{\RaggedRight\arraybackslash}p{0.28002\pIIAvailable}@{}}
\pIIcaption{4}{Table 33.}{Sampling, supervision and verification across data families}\\[3pt]
\toprule\rowcolor{surveytablehead}
{\bfseries \textbf{Dimension}} & {\bfseries \textbf{Speech (Ch. 1)}} & {\bfseries \textbf{Audio-\allowbreak{}visual (Ch. 2)}} & {\bfseries \textbf{Embodied (Ch. 3)}} \\
\midrule\endfirsthead
\pIIcaption{4}{Table 33.}{Sampling, supervision and verification across data families (continued)}\\[2pt]
\toprule\rowcolor{surveytablehead}
{\bfseries \textbf{Dimension}} & {\bfseries \textbf{Speech (Ch. 1)}} & {\bfseries \textbf{Audio-\allowbreak{}visual (Ch. 2)}} & {\bfseries \textbf{Embodied (Ch. 3)}} \\
\midrule\endhead
\endfoot\bottomrule\endlastfoot
\textbf{Basic sample} & Audio paired with text, labels or a clean reference waveform & Video frames with synchronized audio and, in some tasks, text & Trajectories pairing observations, language and actions \\
\pIIrowrule
\textbf{Core supervision} & Text transcripts, translated text, attribute labels, spoken instructions or target audio & Temporal sync, source localization, events, captions & Robot-specific actions, subtask labels and task outcomes \\
\pIIrowrule
\textbf{Main sources} & Studio or field recordings, audiobooks, podcasts, web video and synthesized speech or sound & Recordings made under controlled conditions, mined web video and synthetic audio-visual material & Teleoperation, simulation, human demonstrations \mbox{and aggregated records} \\
\pIIrowrule
\textbf{Key alignment} & Voice activity detection, forced alignment and speaker diarization & Shot cuts, face tracking, SyncNet & Align sensor clocks, calibrate sensors and map action spaces \\
\pIIrowrule
\textbf{Typical QC} & Confidence bands, ASR rescoring and DNSMOS quality estimates & Manual review, synchrony scores and audio-visual similarity & Failure labels, trajectory replay and kinematic reachability checks \\
\pIIrowrule
\textbf{Isolated splits} & Speaker / text / session & Speaker / video / program / room & Scene / building / object / subject \\
\pIIrowrule
\textbf{Typical scale} & From hundreds of hours to millions of hours of audio & From thousands of clips up to \mbox{tens of millions} & Thousands to millions of trajectories, or tens of thousands \mbox{of recorded hours} \\
\pIIrowrule
\textbf{Main bottlenecks} & Labeling cost, copyright, privacy & Off-screen sources, mismatched signals and copyright restrictions & Cost of collection and transfer across simulators and robot bodies \\
\pIIendguard
\end{longtable}\endgroup

\FloatBarrier
\subsection{Open Problems}\label{sec:4.2}

\pIILead{Does synthesis add independent evidence?} A caption or question can repeat a generator's assumptions without using the recording. Emilia2 screens web material for synthesized speech. AudioMCQ replaces the input with silence to test whether a question requires audio. GenAV-1.5M distinguishes shared audio-visual elements from ones available in only one modality. These tests address different shortcuts and do not turn synthetic labels into independent observations.

\pIILead{Evaluation overlap.} Training and test sets can inherit the same material from LibriSpeech, AudioSet, VGGSound or OXE under different item names. Causal-Plan-1M isolates source video recordings, SPGISpeech 2.0 uses chronology, and JoVA checks overlap with benchmarks. None of these checks alone rules out overlap through every other corpus in a mixture.

\pIILead{Rights and privacy.} Public access does not establish permission to redistribute faces, voiceprints or egocentric recordings. People's Speech excludes platforms that prohibit scraping. SeniorTalk and HubEgo-100K address consent and redaction during collection. A release of metadata and download scripts avoids redistributing the media but does not by itself protect subjects or bystanders.

\pIILead{Transfer to physical systems.} Rendered images can resemble a real scene even when friction or contact forces are wrong. Human hands and robot grippers also differ in geometry, degrees of freedom and available sensing. Digital twins, domain randomization, isomorphic tools and reachability checks each reduce part of this gap. Claims about the deployed policy require closed-loop tests on the target embodiment.

\pIILead{Long-tail coverage.} FLEURS and VSRo-200 target gaps in language or recording conditions. SeniorTalk and Open-H-Embodiment target different gaps in subjects or interactions. Counts by language, age group, setting and task are more informative than a single total when the deployment population is unevenly represented.

\FloatBarrier
\subsection{Outlook}\label{sec:4.3}

Yin et al.~\cite{r1} asked whether additional samples supply new evidence, whether benchmarks overlap training data, which material can be redistributed and how much of it reaches the model. For speech, audio-visual and embodied data, each question depends on the temporal unit and the sensor or simulator that produced the observation.

\pIILead{Measuring training utility.} An hour of audio, an hour of egocentric video and a robot episode are not interchangeable measures of supervision. Video at 30 fps stores 30 frames per second, while a 50 Hz action log stores 50 samples per second. Frame selection, encoding and action chunking change the exposure at training time. Comparisons such as the real and synthetic mixtures in GenSim v2 and RoboCasa365 should report the retained units and mixture weights under matched initialization, training budget and evaluation.

\pIILead{Verifying supervision.} An alignment score is not an execution trace. SyncNet estimates lip-speech synchrony, and forced alignment checks a proposed transcript against audio. Daimon-Infinity checks kinematic reachability with position error below 5 mm and rotation error below 3 degrees, together with a manipulability filter. Simulator replay and tactile measurements test different claims. Synthetic captions commonly require listening, visual review or a model judgment. Some synthetic questions do admit executable checks: Zhang et al.~\cite{r288} retained the source state of spatial tasks, recomputed answers with an independent executor and tested whether relevant and irrelevant edits changed the expected fields. This validates the answer against that state, not a robot action in a physical scene. Recording which test each sample passed preserves the distinction.

\pIILead{Iterative data construction.} GenSim, RoboTwin and SDG-RobotSim combine task programs, solvers and simulator checks. MimicGen and DexMimicGen transform a smaller set of demonstrations. AGIBOT WORLD 2026 and PrimeBot also collect corrections or interventions during deployment. To test whether another round adds information rather than repeating the preferences of the generator and verifier, hold out speakers, source videos, scenes or embodiments outside the loop.

\pIILead{What to retain.} For speech, preserve the segment, its source and the evidence for the transcript or attribute. For audio-visual data, retain the observations that establish timing or source identity. For trajectories, retain the observation, action convention and outcome check. Independent real-world evaluation and explicit permissions remain necessary even when the training records are traceable.

\FloatBarrier
\addtolength{\bibsep}{-1.32pt}

\end{document}